%% file: main.tex
\pdfoutput=1
\RequirePackage{fix-cm}
\documentclass{article}
\PassOptionsToPackage{hyperfootnotes=false}{hyperref}
\usepackage{microtype,graphicx,subcaption,booktabs,hyperref}

\makeatletter
\def\input@path{{AirDive/Styles/}{AirDive/}}
\AddToHook{file/icml2027.sty/before}{\let\@currpath\@empty}
\AddToHook{file/fancyhdr.sty/before}{\let\@currpath\@empty}
\AddToHook{file/algorithm.sty/before}{\let\@currpath\@empty}
\AddToHook{file/algorithmic.sty/before}{\let\@currpath\@empty}
\makeatother
\usepackage[preprint]{icml2027}
\graphicspath{{AirDive/}{AirDive/AirDive68/}{AirDive/AirDive64/}}
\usepackage[T1]{fontenc}
\usepackage{amsmath,amssymb,mathtools,amsthm}
\usepackage{xcolor}
\usepackage{colortbl}
\definecolor{gainbg}{rgb}{.97295,.94,.94}
\definecolor{primarybg}{rgb}{.97295,.94,.94}
\definecolor{tabold}{rgb}{.34903,.4,.45882}
\definecolor{tabnew}{rgb}{.54903,0,0}
\definecolor{tabink}{rgb}{0,0,0}
\newcommand{\tabbase}[1]{{\itshape\color{tabold}#1}}
\newcommand{\tabalt}[1]{{\itshape\color{tabnew}#1}}

\usepackage{listings}
\usepackage[capitalize,noabbrev]{cleveref}
\crefname{listing}{Listing}{Listings}
\newtheorem{audittheorem}{Theorem}\crefname{audittheorem}{Theorem}{Theorems}
\definecolor{airnavy}{HTML}{181C62}
\definecolor{airteal}{HTML}{007473}
\definecolor{airred}{HTML}{C92A50}
\definecolor{airpanel}{HTML}{EAF0FD}
\definecolor{airslate}{HTML}{515D7D}
\newcommand{\codetitle}[2]{\par\medskip\noindent\begin{minipage}{\linewidth}\captionsetup{type=listing,hypcap=false}\caption{#1}\label{#2}\end{minipage}\par\nobreak}
\ifdefined\DeclareCaptionType\DeclareCaptionType{listing}[Listing]\else\newcounter{listing}\renewcommand{\codetitle}[2]{\par\medskip\refstepcounter{listing}\noindent\textbf{Listing \thelisting.} #1\label{#2}\par}\fi
\icmltitlerunning{AirDive: Selective Corrections for Frozen Robot Policies}
\newcommand{\wideplate}[3]{\begin{minipage}{\textwidth}\centering
\includegraphics[width=\linewidth]{AirDive/#1.pdf}\par
\captionsetup{type=figure,hypcap=false}\caption{#2}\label{#3}\end{minipage}\par\medskip}
\newcommand{\plate}[3]{\begin{figure*}[t]\centering\includegraphics[width=\linewidth]{AirDive/#1.pdf}\caption{#2}\label{#3}\end{figure*}}

\newenvironment{briefresults}[2]{\begin{table}[!htb]\caption{#1}\label{#2}\centering\small\renewcommand{\arraystretch}{1}}{\end{table}}

\newcommand{\na}{\textemdash}
\renewcommand{\toptitlebar}{\hrule height1pt\vskip 7.5pt}
\renewcommand{\bottomtitlebar}{\vskip 7.5pt\hrule height1pt\vskip 8pt}
\hypersetup{pdfsubject={Preprint on robot manipulation and evaluation},
  pdfkeywords={Robot manipulation, active perception, value of information, embodied agents}}
\begin{document}
\twocolumn[
\icmltitle{AirDive: Selective Corrections for Frozen Robot Policies}
\icmlsetsymbol{ntuEqual}{1,*}
\icmlsetsymbol{shlabEqual}{2,*}
\icmlsetsymbol{dlut}{3}
\icmlsetsymbol{ntu}{1}
\icmlsetsymbol{psibot}{4}
\icmlsetsymbol{bjtu}{5}
\icmlsetsymbol{ntuCorresponding}{1,\textdagger}
{\begin{icmlauthorlist}
\icmlauthor{Ziying Song}{ntuEqual}\hspace{1.1em}%
\icmlauthor{Wanshui Gan}{shlabEqual}\hspace{1.1em}%
\icmlauthor{Lei Yang}{ntuEqual}\hspace{1.1em}%
\icmlauthor{Lin Liu}{dlut}\\[1.5pt]
\icmlauthor{Zirui Li}{ntu}\hspace{1.1em}%
\icmlauthor{Zhuoran Xu}{psibot}\hspace{1.1em}%
\icmlauthor{Caiyan Jia}{bjtu}\hspace{1.1em}%
\icmlauthor{Chen Lv}{ntuCorresponding}\\[4pt]
{\small
\textsuperscript{1}\,Nanyang Technological University, Singapore\qquad%
\textsuperscript{2}\,Shanghai Artificial Intelligence Laboratory\\[.3pt]
\textsuperscript{3}\,Dalian University of Technology\qquad%
\textsuperscript{4}\,PsiBot\qquad%
\textsuperscript{5}\,Beijing Jiaotong University\\[1.7pt]
{\sffamily\bfseries
\href{https://modaxiansheng.github.io/AirDive/}{\textcolor{airnavy}{Project page}}\quad{\color{airslate}\textperiodcentered}\quad%
\href{https://github.com/modaxiansheng/AirDive}{\textcolor{airnavy}{GitHub}}\quad{\color{airslate}\textperiodcentered}\quad%
\href{https://www.modelscope.ai/models/songziying/AirDive}{\textcolor{airnavy}{ModelScope}}\par}}
\end{icmlauthorlist}}
\icmlkeywords{Robot manipulation, active perception, value of information, embodied agents}
\smallskip
{\wideplate{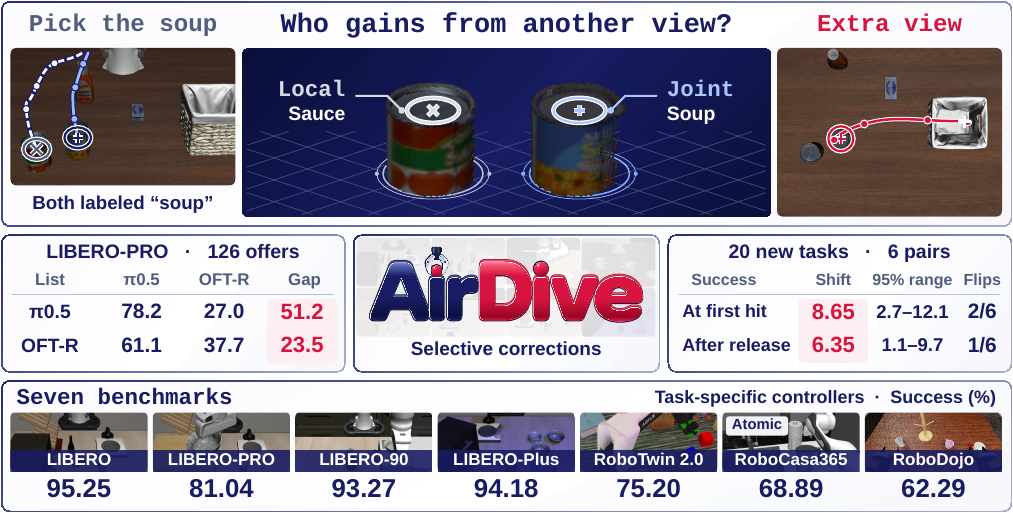}{\textbf{Who gains from another view?} Local picks the sauce. Joint finds the soup. On PRO, $\pi_{0.5}$ and OpenVLA-OFT (OFT-R) get the same seven tasks per row (126 offers each). Switching rows more than doubles the gap. On 20 new tasks four policies share every start. Swapping equal-length lists shifts the margin by 8.65 points on average, or 6.35 through release. Ranges cover 95\% of refits on resampled data, with means 7.07 and 5.07. Flips count pairs that change order (\cref{tab:jointdraw72}). Bottom, task-specific controllers (\cref{tab:seven77}).}{fig:first}}

]
\begingroup
\makeatletter
\ifdefined\icml@noticeprintedtrue\global\icml@noticeprintedtrue\fi
\renewcommand{\@makefntext}[1]{\noindent\raggedright#1}
\makeatother
\renewcommand{\thefootnote}{}
\footnotetext{\textsuperscript{*}\,These authors contributed equally.\\
  \textsuperscript{\textdagger}\,Corresponding author Chen Lv (\href{mailto:lyuchen@ntu.edu.sg}{lyuchen@ntu.edu.sg}).}
\endgroup

\begin{abstract}
A second view or a reach toward the target can rescue a frozen robot policy on one task and disrupt it on another. Which tasks deserve help also depends on the policy, so a list fitted to one policy can decide how it compares with another. We introduce \textbf{AirDive}, a training-free protocol that finds where a correction helps each policy and how this choice shapes a comparison. Our idea is to run each policy with and without the correction from the same start, rank tasks by rescues minus disruptions, and score every policy under its own list, a peer's and a shared one. On LIBERO-PRO, helping $\pi_{0.5}$ on seven of 27 tasks raises success from 57.8\% to \textbf{78.2\%}, above the 71.4\% from helping on all 27. Its lead over OpenVLA-OFT is 23.5 points when both use OpenVLA-OFT's list and 51.2 when both use its own. The shift recurs from shared starts with new seeds. On 20 new tasks, swapping equal-length lists shifts the margin by 8.65 points on average. The motion matters too: a return home outscores a reach to the target on some tasks and trails it on others.
\end{abstract}

\section{Introduction}
\plate{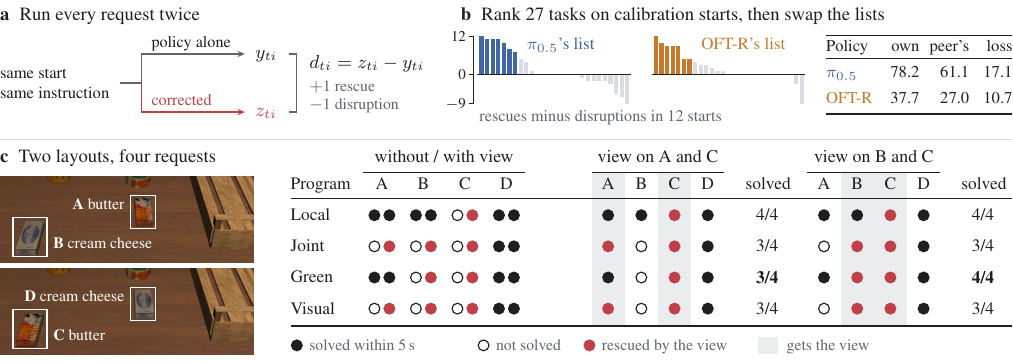}{\textbf{AirDive identifies which requests benefit.} \textbf{a}, Each request runs with and without the correction from the same start. \textbf{b}, On LIBERO-PRO, each policy gets help on the seven tasks where it gained most in calibration. The table gives test success (\%). \textbf{c}, Each program gets two views for four requests. Paired dots show the outcome without and with the view. Moving a view from A to B keeps Local at 4/4 and lifts Green from 3/4 to 4/4 (\cref{tab:allbits}).}{fig:pipe}
Robots can get help at test time: a second view \citep{bohg16,breyer2022view,see26}, or a check followed by a retry or repair \citep{si2026lean,checkvla26}. We study scripted help of this kind, a \emph{correction}, for frozen vision-language-action policies. A correction costs time. It can also leave the hand in a new pose \citep{geng26}, so it can rescue one start and disrupt the next. Its value depends on who receives it. In \cref{fig:first} a detector labels two cans as soup. One program, Local, picks the largest region with that label. Another, Joint, compares the two lids. In 48 requests, a second view rescues 32 failures for Local and four for Joint. Just three benefit under both.

Benchmarks compare policies on fixed tasks, scenes and instructions \citep{liu2023libero,zhou2025pro,fei2025plus}. Some evaluations also let particular policies shape the test. RoboRecover takes many of its starts from failed rollouts of named policies \citep{roborecover26}, red teaming refines instructions on one model's failures \citep{ert24}, and a hard driving split keeps one planner's lowest-scoring scenarios \citep{cheng24}. In language, filtering items against one model can lower the rank of models that share its pretrained network \citep{phang22}. Help can also be fitted to one policy or model, as with failure monitors \citep{ogam26,reap26} and skill libraries. In one study, robot code by GPT-5.6-sol beats Kimi-k3's by 46.9\% to 30.1\% without a library and loses by 42.4\% to 51.9\% when each model uses its own. With Kimi-k3's library it reaches 55.7\% \citep{sear26}.

What happens when one policy's outcomes decide which tasks receive help? If a budget covers only a few tasks, someone must pick them, and the best picks for one policy need not suit another. Giving both policies the same list looks fair. It equalizes the number and identity of the interventions, yet it can still favor the policy whose failures shaped the list. One score per policy hides this effect.

We propose \textbf{AirDive}, a protocol that makes the effect measurable (\cref{fig:pipe}, \cref{alg:protocol}). Our idea is to treat the benefit of a correction as a property of the policy and the task together. For each policy, we restore the same simulated start, run with and without the correction, and count rescues and disruptions. Calibration starts then give a \emph{correction schedule}, or list, of the groups of requests where rescues win. On separate test starts we score every policy under its own list, a peer's list and a list shared by all. Reading across policies shows who leads under a given list. Reading across lists shows what each policy gains or loses when the list changes. For a new policy we can fit it on the others alone.

The choice of list can reshape a comparison. On LIBERO-PRO, $\pi_{0.5}$ leads OpenVLA-OFT by 23.5 points when both get help on the seven tasks chosen for OpenVLA-OFT, and by 51.2 on the seven chosen for $\pi_{0.5}$. The shift is exactly the sum of what each policy loses on the other's list (\cref{eq:margin71}). It recurs from shared starts (\cref{app:second76}) and on 20 new tasks, where swapping equal-length lists moves the margin by 8.65 points on average over pairs of four policies.

A single list can still serve several policies. Fitted to four policies together on LIBERO-Plus Goal and Long, it scores 68.7\%, close to the 69.9\% from separate lists. The motion matters as well. On the same tasks, returning the hand home on every start reaches 75.8\%. On LIBERO-PRO and the new tasks, reaching toward the target wins. Past gains did not tell us which policies would repay their own calibration runs on the new tasks.

We make three contributions.
\begin{itemize}\setlength{\itemsep}{2pt}\setlength{\parskip}{0pt}\setlength{\topsep}{2pt}\setlength{\partopsep}{0pt}
\item \textbf{Evaluation.} We give a protocol that scores both policies under both schedules and traces each shift to individual successes and failures (\cref{sec:learned,sec:five,sec:families65}).
\item \textbf{Allocation.} We characterize when one schedule is optimal for several policies and derive the largest loss from copying an optimal schedule (\cref{sec:transfer61}).
\item \textbf{Transfer.} We show that a return home can outscore a reach to the target, and choose a policy for calibration before running 20 new tasks (\cref{sec:neutral71,sec:future71}).
\end{itemize}

\section{Related Work}
\paragraph{Evaluating robot policies.}
Manipulation benchmarks vary the task, scene and instruction \citep{liu2023libero,zhou2025pro,fei2025plus}. Initial states, language and the number of actions executed between observations can change policy comparisons \citep{ide26}. Active evaluation and sequential tests allocate trials to resolve uncertain rankings \citep{anwar25,snyder25,anyrank26}. We hold the trials fixed and vary which requests get a correction.

\paragraph{Active perception and recovery.}
Robots choose views to locate objects or plan contact \citep{bohg16,breyer2022view,ace23,see26}. PyRUA-Lean composes actions and checks locally, returning selected images to its planner \citep{si2026lean}. Viewpoint changes can also leave the hand in an unfamiliar pose \citep{geng26}. CheckVLA and RESCUE compare continuations of a common prefix to measure the value of intervening \citep{checkvla26,rescue26}. We ask whether the same requests benefit when the policy changes.

\paragraph{Allocating a limited budget.}
Treatment rules rank cases by expected gain \citep{kitagawa18,yad21}. A cap leads to a threshold with randomization at ties \citep{luedtke16}. Robust selection measures regret across scenarios \citep{kasperski13}. Related work asks how much variable importance can vary among good predictors \citep{fisher19}. We ask how much a second policy's score can vary among schedules that maximize the first policy's score.

\section{AirDive}\label{sec:method}

\subsection{Two runs per request}
A request consists of an instruction and a simulated start.
For each policy we restore that start and run both branches (\cref{fig:pipe}a). The first runs the policy directly. In the second a script can take a view, move the hand or restart an attempt. We keep the checkpoint frozen. Every scripted action counts against the same limit as a policy action.

Let $y_{ti}$ and $z_{ti}$ be the outcomes without and with the correction for policy $t$ on request $i$.
The gain $d_{ti}=z_{ti}-y_{ti}$ is $+1$ for a rescue, $-1$ for a disruption and zero otherwise. For a schedule $S$ selecting at most $b$ of $n$ requests, the score is
\begin{equation}\label{eq:benefit}
 H_t(S)=\sum_i y_{ti}+\sum_{i\in S}d_{ti}.
\end{equation}

\paragraph{Which requests compete for a slot?}
For learned policies, $i$ indexes a known task and perturbation label, such as an altered initial arm pose. A slot offers the correction on every start in a group. We use group success rates in \cref{eq:benefit} and report $100H_t/n$. An offer may use no extra image. A policy can finish before a scheduled restart. We count offers and, where logged, actual views.

\paragraph{Choosing the schedule.}
On calibration starts we rank groups by rescues minus disruptions per start. We choose up to $b$ with positive gains, splitting remaining slots uniformly at a tie. On held-out starts the group label determines the offer. We run both branches to evaluate alternative schedules offline. No test outcome enters a fitted schedule.

\begin{algorithm}[t]
\caption{AirDive: comparing policies under a capped correction}\label{alg:protocol}
\begin{algorithmic}[1]\small
\STATE \textbf{Input:} frozen policies, one correction, groups of requests, a cap of $b$ groups, disjoint calibration and test starts.
\STATE \textbf{Pair.} For each policy and start, restore the start and run once without and once with the correction.
\STATE \textbf{Rank.} On calibration starts, score each group by rescues minus disruptions per start.
\STATE \textbf{Fit.} \emph{Own}: a policy's top $b$ groups with positive gain. \emph{Shared}: the top $b$ with positive mean gain over all policies. \emph{Pool}: the same without the recipient.
\STATE \textbf{Exchange.} On test starts, score each policy under every list with \cref{eq:benefit}. \emph{Borrowed} is a peer's Own list.
\STATE \textbf{Report.} Each policy under Own, Borrowed and Shared, with offers, views, rescues and disruptions. Each margin under both lists (\cref{eq:margin71}). References without a list: no correction, the correction on every start and, where run, a neutral move with as many commands (\cref{sec:neutral71}).
\end{algorithmic}
\end{algorithm}

\begin{table*}[t]\centering
\caption{\textbf{The same policy, with and without AirDive.} Each of 4,552 pairs compares Direct (baseline) and Look. Look on all applies it on every start and AirDive on selected groups. Headers give test starts per policy. Rates average groups equally. Gain in percentage points equals rescues minus disruptions per 100 starts. Intervals resample tasks (\cref{tab:direct72}).}\label{tab:frozen72}
{\fontsize{8.95}{10.45}\selectfont\setlength{\tabcolsep}{1.75pt}\setlength{\arrayrulewidth}{.32pt}
\begin{tabular*}{\linewidth}{@{\extracolsep{\fill}}l|cc|ccccc|cccc@{}}
\specialrule{.82pt}{0pt}{1.2pt}
&\multicolumn{2}{c|}{\sffamily\textbf{PRO} (486)} & \multicolumn{5}{c|}{\sffamily\textbf{Plus, Spatial and Object} (400)} & \multicolumn{4}{c}{\sffamily\textbf{Plus, Goal and Long} (395)}\\
Policy & \makebox[35.1pt]{$\pi_{0.5}$} & \makebox[35.1pt]{OFT-R} & \makebox[35.1pt]{$\pi_{0.5}$} & \makebox[35.1pt]{OFT-R} & \makebox[35.1pt]{OFT-S} & \makebox[35.1pt]{X-VLA} & \makebox[35.1pt]{SmolVLA} & \makebox[35.1pt]{$\pi_{0.5}$} & \makebox[35.1pt]{OFT-S} & \makebox[35.1pt]{X-VLA} & \makebox[35.1pt]{SmolVLA}\\
\hline
\tabbase{Baseline} & 57.82 & 20.16 & 78.25 & 51.00 & 54.00 & 81.75 & 66.75 & 69.25 & 48.00 & 75.00 & 52.50\\
\tabbase{Look on all} & 71.40 & 36.21 & 84.25 & 67.25 & 66.75 & 75.75 & 51.75 & 62.00 & 52.00 & 66.50 & 43.75\\
{\sffamily\bfseries\color{tabnew}+ AirDive} & \textbf{78.19} & \textbf{37.65} & \textbf{87.15} & \textbf{69.83} & \textbf{74.75} & \textbf{82.50} & \textbf{70.50} & \textbf{74.00} & \textbf{66.75} & \textbf{78.45} & \textbf{60.50}\\
\textbf{Gain} & \cellcolor{gainbg}{\boldmath$+20.37$} & \cellcolor{gainbg}{$+17.49$} & \cellcolor{gainbg}{$+8.90$} & \cellcolor{gainbg}{$+18.83$} & \cellcolor{gainbg}{\boldmath$+20.75$} & \cellcolor{gainbg}{$+0.75$} & \cellcolor{gainbg}{$+3.75$} & \cellcolor{gainbg}{$+4.75$} & \cellcolor{gainbg}{\boldmath$+18.75$} & \cellcolor{gainbg}{$+3.45$} & \cellcolor{gainbg}{$+8.00$}\\
95\% CI & {\fontsize{7.9}{9.6}\selectfont [7.6,\,35.0]} & {\fontsize{7.9}{9.6}\selectfont [6.2,\,30.2]} & {\fontsize{7.9}{9.6}\selectfont [4.7,\,13.7]} & {\fontsize{7.9}{9.6}\selectfont [9.6,\,28.8]} & {\fontsize{7.9}{9.6}\selectfont [12.1,\,29.5]} & {\fontsize{7.9}{9.6}\selectfont [$-$1.8,\,3.5]} & {\fontsize{7.9}{9.6}\selectfont [$-$1.4,\,10.8]} & {\fontsize{7.9}{9.6}\selectfont [1.0,\,9.3]} & {\fontsize{7.9}{9.6}\selectfont [10.3,\,27.3]} & {\fontsize{7.9}{9.6}\selectfont [0.6,\,7.3]} & {\fontsize{7.9}{9.6}\selectfont [2.8,\,14.0]}\\
\hline
Selected & 7/27 & 7/27 & 10/40 & 10/40 & 10/40 & 9/40 & 10/40 & 10/40 & 10/40 & 10/40 & 9/40\\
Rescues & 20.37 & 18.11 & 9.15 & 19.33 & 20.88 & 1.75 & 6.25 & 6.25 & 18.75 & 3.95 & 8.75\\
Disruptions & 0.00 & 0.62 & 0.25 & 0.50 & 0.13 & 1.00 & 2.50 & 1.50 & 0.00 & 0.50 & 0.75\\
\specialrule{.82pt}{1pt}{0pt}
\end{tabular*}\par}
\end{table*}

\begin{table*}[t]\centering
\caption{\textbf{AirDive on seven benchmarks.} Success (\%) of our task-specific controllers and one published system each. PRO uses 800 shared start IDs, where the two differ by one win, and LIBERO-90 one start per task. All RoboTwin starts informed development. \Cref{fig:first} counts every run. Higher published rates exist on all seven (\cref{tab:seven71}).}\label{tab:seven77}
{\fontsize{8.95}{10.45}\selectfont\setlength{\tabcolsep}{2.3pt}\setlength{\arrayrulewidth}{.32pt}
\begin{tabular*}{\linewidth}{@{\extracolsep{\fill}}l|cccc|c|c|c@{}}
\specialrule{.82pt}{0pt}{1pt}
 &\multicolumn{4}{c|}{\sffamily\textbf{LIBERO}}&\textsf{\textbf{RoboTwin}}&\textsf{\textbf{RoboCasa365}}&\textsf{\textbf{RoboDojo}}\\
Setting & \makebox[53.3pt]{Base} & \makebox[53.3pt]{PRO} & \makebox[53.3pt]{90} & \makebox[53.3pt]{Plus} & \makebox[53.3pt]{2.0 Rand.} & \makebox[53.3pt]{Atomic} & \makebox[53.3pt]{5 abilities}\\
\hline
System & {\fontsize{8.55}{10}\selectfont\hyperlink{cite.eva26}{\tabbase{EVA}}} & {\fontsize{8.55}{10}\selectfont\hyperlink{cite.coder26}{\tabbase{PyRUA-Coder}}} & {\fontsize{8.55}{10}\selectfont\hyperlink{cite.racap26}{\tabbase{RACaP}}} & {\fontsize{8.55}{10}\selectfont\hyperlink{cite.rally26}{\tabbase{RALLY-Bob}}} & {\fontsize{8.55}{10}\selectfont\hyperlink{cite.si2026lean}{\tabbase{PyRUA-Lean}}} & {\fontsize{8.55}{10}\selectfont\hyperlink{cite.si2026lean}{\tabbase{PyRUA-Lean}}} & {\fontsize{8.55}{10}\selectfont\hyperlink{cite.reportrgbd}{\tabbase{PyRUA-Lean}}}\\
Variant & \tabbase{Stereo} & \tabbase{1.0} & \tabbase{Phase 2} & \tabbase{+ Alice} & \tabbase{No VLA} & \tabbase{No VLA} & \tabbase{RGB-D}\\
\tabbase{Published} & 89.75 & 80.625 & 54.44 & 90.50 & 68.80 & 65.60 & 52.91\\
{\sffamily\bfseries\color{tabnew}AirDive} & \textbf{95.25} & \textbf{80.750} & \textbf{92.22} & \textbf{94.18} & \textbf{75.20} & \textbf{68.89} & \textbf{62.29}\\
\textbf{Gap} & \cellcolor{gainbg}{\boldmath$+5.50$} & \cellcolor{gainbg}{\boldmath$+0.125$} & \cellcolor{gainbg}{\boldmath$+37.78$} & \cellcolor{gainbg}{\boldmath$+3.68$} & \cellcolor{gainbg}{\boldmath$+6.40$} & \cellcolor{gainbg}{\boldmath$+3.29$} & \cellcolor{gainbg}{\boldmath$+9.38$}\\
\specialrule{.82pt}{1pt}{0pt}
\end{tabular*}\par}
\end{table*}

\subsection{Whose schedule sets the margin?}\label{sec:recipe}
The evaluator fits $S_s$ to the calibration records of policy $s$, the source.
The loss when $t$ borrows it is $L_{st}=H_t(S_t)-H_t(S_s)$. The margin when both use $S$ is $M_{st}(S)=H_s(S)-H_t(S)$. Subtracting gives
\begin{equation}\label{eq:margin71}
 M_{st}(S_s)-M_{st}(S_t)=L_{st}+L_{ts}.
\end{equation}
This identity holds on any fixed record and in expectation over ties. On test starts either can gain from borrowing.

\paragraph{Copying versus fitting together.}
Suppose two policies have gains $(1,0,1-\delta)$ and $(0,1,1-\delta)$ for $0<\delta<1/2$. With one slot, copying the other's best schedule costs each policy one success. Giving both the third slot costs each only $\delta$.

Let $h_b(d)$ sum up to $b$ largest positive entries of $d$. A joint fit ranks groups by the sum of their gains. For $m$ equally weighted policies its average loss per 100 against separate optima is
\[
 J_b=\frac{100}{mn}\left[\sum_t h_b(d_t)-h_b\!\left(\sum_t d_t\right)\right].
\]
Each policy's loss on the fitted record is nonnegative. Thus $J_b=0$ exactly when one schedule maximizes all scores. Preserving the mean and preserving a particular margin can call for different schedules (\cref{app:balance69}).

\subsection{When does a schedule transfer?}\label{sec:transfer61}
Let $\mathcal M_t(b)$ be the set of maximizers of $H_t$ under $|S|\le b$. The threshold $\tau_t$ is the larger of zero and policy $t$'s $b$-th largest gain. Write
\[
 R_t=\{i:d_{ti}>\tau_t\},\qquad A_t=\{i:d_{ti}\ge\tau_t\}.
\]
\begin{audittheorem}[Sharing a schedule]\label{thm:share}
Let $1\le b\le n$. A schedule $S$ with $|S|\le b$ is best for policy $t$ exactly when $R_t\subseteq S\subseteq A_t$ and, if $\tau_t>0$, $|S|=b$. Policies share a best schedule exactly when
\[
 \textstyle\bigcup_tR_t\subseteq\bigcap_tA_t,\qquad \bigl|\bigcup_tR_t\bigr|\le b,
\]
and $|\bigcap_tA_t|\ge b$ if any $\tau_t>0$. If the gains of two policies differ by at most $\varepsilon$ on every request, a best schedule of one loses at most $2b\varepsilon$ on the other. Equality is attainable for $n=2b$ and $0\le\varepsilon\le1$.
\end{audittheorem}
The proof subtracts the threshold. For every schedule within budget,
\[
 \sum_{i\in S}d_{ti}\le\sum_i\max(d_{ti}-\tau_t,0)+b\,\tau_t ,
\]
with equality precisely under the stated conditions (\cref{app:random62}). The bound also applies if each estimated gain is within $\varepsilon$ of its true value.

\paragraph{One schedule can serve all.}
In \cref{fig:pipe}c, Local needs C and Green needs both B and C to reach their best scores at a budget of two. Giving the views to B and C maximizes all four scores. Yet A and C also maximize Local's score and cost Green a success (\cref{tab:example63}).

\paragraph{How large can this loss be?}
For binary outcomes, let $P_t$ and $L_t$ be the sets of rescues and disruptions. For a source $s$ and a recipient $t$, write
\[
 D_{st}(b)=\max_{|T|\le b}H_t(T)-\min_{S\in\mathcal M_s(b)}H_t(S).
\]
\begin{audittheorem}[Worst transfer loss]\label{thm:loss}
For binary outcomes, let $q=|P_s\setminus P_t|$ and $d=|P_s\cap L_t|$. Over all caps, the largest loss $\max_b D_{st}(b)$ is
\[
 \max\left\{\min(q,|P_t|)+d,\,
 |P_t\setminus P_s|+|L_t\setminus L_s|\right\}.
\]
Every optimum transfers both ways at every cap exactly when $P_s=P_t$ and $L_s=L_t$.
\end{audittheorem}
Spending $q$ slots on rescues specific to the source attains the first term. At $b=n$, taking $P_s\cup(L_t\setminus L_s)$ attains the second (\cref{app:loss58}).
The worst case allows a source to assign unused slots to requests with zero gain. Our learned policies spend only on positive gains. With known binary outcomes, all such optima transfer in both directions for every budget exactly when rescue sets coincide (\cref{app:positive69}).

\section{Experiments}\label{sec:experiments}
\paragraph{Gains over direct control.}
On PRO, AirDive keeps all 281 successes of $\pi_{0.5}$ and adds 99 in 486 starts. OFT-R gains 85 wins. A second run adds 100 and 81, and loses one (\cref{app:second76}). On Plus, OFT-S rises from 54.00\% to 74.75\% on Spatial and Object and from 48.00\% to 66.75\% on Goal and Long (\cref{tab:frozen72}). Look on every start trails AirDive in all eleven columns and Direct in five. On the 20 new tasks Look on every start beats our lists, 28.25\% to 25.26\% (\cref{tab:cross72}).

\paragraph{Paired tests.}
Ten of eleven gains stay positive after dropping any one task (\cref{tab:influence72}). We study corrections in 47,848 branch executions (\cref{tab:who}).

\paragraph{Policies.}
We use RLinf's $\pi_{0.5}$ and OpenVLA-OFT (OFT-R) checkpoints \citep{pi05,oft25,rlinf25}, the original OFT (OFT-S), X-VLA \citep{xvla25} and SmolVLA \citep{smol25}. OFT-S adds a wrist view and proprioception (\cref{tab:pol62,tab:revisions65}). We also test task-specific controllers, some with frozen Qwen models, on seven benchmarks (\cref{tab:seven77,app:coverage}).

\paragraph{Corrections.}
\emph{Direct} hands control to the policy immediately. \emph{Look} clears the view, locates the target with an extra simulated overhead RGB-D camera of known pose, and aims 10\,cm above it. On a miss it aims for its initial position. The policy takes over where the hand stops. Only the script sees the extra image. \emph{Restart} opens the gripper and returns toward home partway through an attempt.

\paragraph{Scoring.}
We average success rates at the command limit over groups and transfer losses over ordered pairs. Our paired 95\% intervals resample tasks 10,000 times with schedules fixed, keeping variants, policies and branches together. We also refit on resampled starts (\cref{app:resample69}). We fixed the rules, analysis and test starts of the primary comparisons on PRO and both Plus panels before their test runs (\cref{tab:fixed}). Later analyses, including the joint fit, the equal-length swap, the return-home study and the ranking by type, are post hoc. We planned the second run after seeing these results. On Spatial and Object we fixed 330 and 420 steps and tabulate the usual 220 and 280. Borrowing Look lists costs 2.6 points at both (\cref{tab:five62c}).

\plate{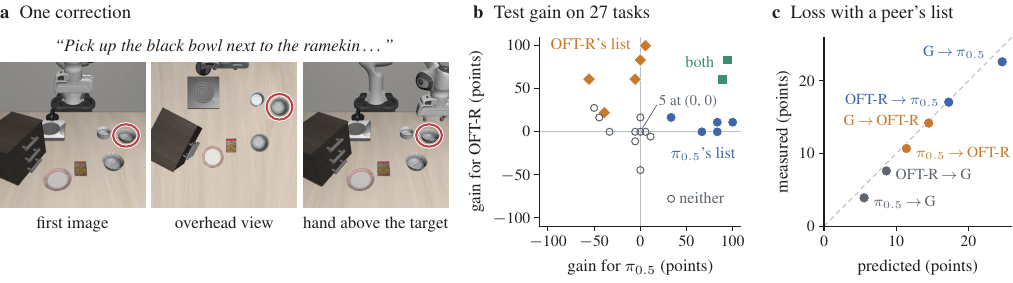}{\textbf{The policies benefit on different tasks.} \textbf{a}, Look finds the requested bowl (circled) in the overhead view and moves the hand above it. \textbf{b}, Each marker is one task. Its style shows whose calibration list includes the task. \textbf{c}, Loss from using a peer's list, predicted from calibration starts and measured on test starts. Arrows point from the list's owner to the policy that used it. On the dashed line the two are equal. G is Geometry, a scripted program.}{fig:learned62}
\subsection{Who chooses the seven tasks?}\label{sec:learned}
Whoever chooses the tasks shapes the comparison (\cref{fig:learned62}). On 27 LIBERO-PRO tasks \citep{zhou2025pro}, we use 12 starts per task to select seven tasks and 18 to test. Direct and Look share the start in all 1,620 pairs. Each policy has its own resets (\cref{app:reset69}).

\begin{briefresults}{\textbf{Who chooses the tasks on PRO?} Success (\%). Even offers Look with probability $7/27$. Geometry (G) is a scripted program that replans its grasp. Gain compares a learned policy's own list with the other's. Bold marks the best selector in each row.}{tab:vla}
\fontsize{8.50}{10.4}\selectfont\setlength{\tabcolsep}{1.4pt}\setlength{\arrayrulewidth}{.3pt}
\begin{tabular*}{\linewidth}{@{\extracolsep{\fill}}l|rrr|rrr|r@{}}
\specialrule{.78pt}{0pt}{1pt}
& \multicolumn{3}{c|}{Reference} & \multicolumn{3}{c|}{Selector} & \\
Policy & \tabbase{Never} & \tabbase{Even} & \tabbase{All} & \tabalt{G} & \tabalt{$\pi_{0.5}$} & \tabalt{OFT-R} & Gain\\
\hline
Geometry & 68.3 & 70.4 & 76.3 & \textbf{75.9} & 72.0 & 68.3 & \na\\
$\pi_{0.5}$ & 57.8 & 61.3 & 71.4 & 55.6 & \textbf{78.2} & 61.1 & \cellcolor{gainbg}$+17.1$\\
OFT-R & 20.2 & 24.3 & 36.2 & 23.5 & 27.0 & \textbf{37.7} & \cellcolor{gainbg}$+10.7$\\
\specialrule{.78pt}{1pt}{0pt}
\end{tabular*}
\end{briefresults}

\paragraph{Changing which object to grasp.}
Two random lists move the lead by 5.59 points on average, against 27.78 for ours (\cref{fig:prostress72}). The 14 tasks that change the object account for 12.8 of the 13.9 points lost to borrowing. In 40 Direct runs on Spatial, the hand closed nearer the original bowl in all 27 failures and nearer the requested bowl in all 13 successes.

\paragraph{Can a shared list match both?}
Our lists raise the total from 379 to 563 hits in 972 policy--start pairs. Given the test outcomes, a shared list of seven allows at most 145 extra wins, even if each policy may skip tasks. Two lists of seven covering eleven tasks allow 183. Our lists cover twelve, the minimum for their gain of 184 (\cref{deep71:certificate}).

\paragraph{Which starts matter?}
The shift recurs from shared starts. A second run starts both policies from one set of states with new seeds. There the shift is 27.57 points (13.37 to 42.39, \cref{app:second76}). Refitted on the first run without the 405 indices of an earlier study, borrowing still costs 11.88 points (5.50 to 19.01). Our lead over the shared ceiling is 4.01 points on all starts and 0.20 here, or 2.03 when ranked by rates (\cref{app:proindex67,deep71:subsets}).

\begin{table*}[!t]
\centering
\caption{\textbf{Who chooses when to intervene?} Named rows average policies, with their highest rate and Own gains in bold. Parentheses give test starts per policy. Look always intervenes. Pool fits on all peers. Shared adds the recipient. Borrow copies one random peer. Own uses the recipient. PRO and Spatial/Object use 220/280 commands, Goal/Long 300/520 and Provision/Clear 300. Offers count expected starts. The last panel uses eight pairs per group, including three recovered runs (\cref{tab:loader72}).}\label{tab:cross72}

\setlength{\tabcolsep}{2.85pt}\setlength{\arrayrulewidth}{.32pt}
\fontsize{8.9}{10.6}\selectfont\renewcommand{\arraystretch}{1.04}
\begin{tabular*}{\linewidth}{@{\extracolsep{\fill}}l|rrr|rrr|rr|rr|rr@{}}
\specialrule{.82pt}{0pt}{1pt}
&\multicolumn{3}{c|}{Every start (\%)} & \multicolumn{3}{c|}{Several policies (\%)} & \multicolumn{2}{c|}{One policy (\%)} & \multicolumn{2}{c|}{Own gain over} & \multicolumn{2}{c}{Offers}\\
Policy & \tabbase{Direct} & \tabalt{Look} & $\Delta$ & \tabbase{Pool} & \tabalt{Shared} & $\Delta$ & \tabbase{Borrow} & \tabalt{Own} & Direct & Borrow & \tabbase{Borrow} & \tabalt{Own}\\
\hline
\textsf{\bfseries\color{tabink}PRO}\;\normalfont(486) & 38.99 & 53.81 & \cellcolor{gainbg}$+14.81$ & 44.03 & 53.29 & \cellcolor{gainbg}$+9.26$ & 44.03 & \textcolor{tabink}{\textbf{57.92}} & \cellcolor{gainbg}{\boldmath$+18.93$} & \cellcolor{gainbg}{\boldmath$+13.89$} & 126 & 126\\
\quad $\pi_{0.5}$ & 57.82 & 71.40 & \cellcolor{gainbg}$+13.58$ & 61.11 & 75.93 & \cellcolor{gainbg}$+14.81$ & 61.11 & 78.19 & \cellcolor{gainbg}$+20.37$ & \cellcolor{gainbg}$+17.08$ & 126 & 126\\
\quad OFT-R & 20.16 & 36.21 & \cellcolor{gainbg}$+16.05$ & 26.95 & 30.66 & \cellcolor{gainbg}$+3.70$ & 26.95 & 37.65 & \cellcolor{gainbg}$+17.49$ & \cellcolor{gainbg}$+10.70$ & 126 & 126\\
\hline
\textsf{\bfseries\color{tabink}Spatial / Object}\;\normalfont(400) & 66.35 & 69.15 & \cellcolor{gainbg}$+2.80$ & 77.60 & \textcolor{tabink}{\textbf{78.00}} & \cellcolor{gainbg}$+0.40$ & 74.30 & 76.95 & \cellcolor{gainbg}{\boldmath$+10.60$} & \cellcolor{gainbg}{\boldmath$+2.65$} & 98 & 98\\
\quad $\pi_{0.5}$ & 78.25 & 84.25 & \cellcolor{gainbg}$+6.00$ & 88.25 & 88.50 & \cellcolor{gainbg}$+0.25$ & 86.08 & 87.15 & \cellcolor{gainbg}$+8.90$ & \cellcolor{gainbg}$+1.07$ & 97.5 & 100\\
\quad OFT-R & 51.00 & 67.25 & \cellcolor{gainbg}$+16.25$ & 68.75 & 71.00 & \cellcolor{gainbg}$+2.25$ & 65.41 & 69.83 & \cellcolor{gainbg}$+18.83$ & \cellcolor{gainbg}$+4.43$ & 97.5 & 100\\
\quad OFT-S & 54.00 & 66.75 & \cellcolor{gainbg}$+12.75$ & 75.00 & 75.00 & \cellcolor{gainbg}$0.00$ & 67.28 & 74.75 & \cellcolor{gainbg}$+20.75$ & \cellcolor{gainbg}$+7.47$ & 97.5 & 100\\
\quad X-VLA & 81.75 & 75.75 & \cellcolor{gainbg}$-6.00$ & 83.75 & 83.75 & \cellcolor{gainbg}$0.00$ & 83.58 & 82.50 & \cellcolor{gainbg}$+0.75$ & \cellcolor{gainbg}$-1.08$ & 100 & 90\\
\quad SmolVLA & 66.75 & 51.75 & \cellcolor{gainbg}$-15.00$ & 72.25 & 71.75 & \cellcolor{gainbg}$-0.50$ & 69.16 & 70.50 & \cellcolor{gainbg}$+3.75$ & \cellcolor{gainbg}$+1.34$ & 97.5 & 100\\
\hline
\textsf{\bfseries\color{tabink}Goal / Long}\;\normalfont(395) & 61.19 & 56.06 & \cellcolor{gainbg}$-5.13$ & 65.78 & 68.69 & \cellcolor{gainbg}$+2.91$ & 63.32 & \textcolor{tabink}{\textbf{69.93}} & \cellcolor{gainbg}{\boldmath$+8.74$} & \cellcolor{gainbg}{\boldmath$+6.60$} & 97.5 & 97.5\\
\quad $\pi_{0.5}$ & 69.25 & 62.00 & \cellcolor{gainbg}$-7.25$ & 74.50 & 74.50 & \cellcolor{gainbg}$0.00$ & 71.62 & 74.00 & \cellcolor{gainbg}$+4.75$ & \cellcolor{gainbg}$+2.38$ & 96.7 & 100\\
\quad OFT-S & 48.00 & 52.00 & \cellcolor{gainbg}$+4.00$ & 57.50 & 65.00 & \cellcolor{gainbg}$+7.50$ & 52.27 & 66.75 & \cellcolor{gainbg}$+18.75$ & \cellcolor{gainbg}$+14.48$ & 96.7 & 100\\
\quad X-VLA & 75.00 & 66.50 & \cellcolor{gainbg}$-8.50$ & 75.75 & 78.00 & \cellcolor{gainbg}$+2.25$ & 75.58 & 78.45 & \cellcolor{gainbg}$+3.45$ & \cellcolor{gainbg}$+2.87$ & 96.7 & 100\\
\quad SmolVLA & 52.50 & 43.75 & \cellcolor{gainbg}$-8.75$ & 55.38 & 57.25 & \cellcolor{gainbg}$+1.88$ & 53.82 & 60.50 & \cellcolor{gainbg}$+8.00$ & \cellcolor{gainbg}$+6.68$ & 100 & 90\\
\hline
\textsf{\bfseries\color{tabink}Provision / Clear}\;\normalfont(400) & 17.56 & \textcolor{tabink}{\textbf{28.25}} & \cellcolor{gainbg}$+10.69$ & 20.99 & 23.28 & \cellcolor{gainbg}$+2.29$ & 19.91 & 25.26 & \cellcolor{gainbg}{\boldmath$+7.70$} & \cellcolor{gainbg}{\boldmath$+5.35$} & 82.5 & 82.5\\
\quad $\pi_{0.5}$ & 55.75 & 77.50 & \cellcolor{gainbg}$+21.75$ & 60.58 & 65.88 & \cellcolor{gainbg}$+5.29$ & 60.67 & 67.79 & \cellcolor{gainbg}$+12.04$ & \cellcolor{gainbg}$+7.12$ & 76.7 & 100\\
\quad OFT-S & 6.25 & 14.50 & \cellcolor{gainbg}$+8.25$ & 11.00 & 13.00 & \cellcolor{gainbg}$+2.00$ & 7.98 & 14.75 & \cellcolor{gainbg}$+8.50$ & \cellcolor{gainbg}$+6.77$ & 80 & 90\\
\quad X-VLA & 4.75 & 12.50 & \cellcolor{gainbg}$+7.75$ & 7.13 & 8.88 & \cellcolor{gainbg}$+1.75$ & 6.61 & 11.50 & \cellcolor{gainbg}$+6.75$ & \cellcolor{gainbg}$+4.89$ & 83.3 & 80\\
\quad SmolVLA & 3.50 & 8.50 & \cellcolor{gainbg}$+5.00$ & 5.25 & 5.38 & \cellcolor{gainbg}$+0.13$ & 4.39 & 7.00 & \cellcolor{gainbg}$+3.50$ & \cellcolor{gainbg}$+2.61$ & 90 & 60\\
\specialrule{.82pt}{1pt}{0pt}
\end{tabular*}
\end{table*}

\subsection{Which failures are worth correcting?}\label{sec:five}
Next we keep instructions fixed \citep{ide26} and vary arm pose and layout on 20 LIBERO-Plus Spatial and Object tasks \citep{fei2025plus}. Each policy uses eight starts per group to select up to ten of 40 groups. We test on ten more (\cref{tab:cross72}).

\paragraph{Shared or separate?}
The joint fit scores 78.00\% against 76.95\% for separate lists. The 1.05-point lead has a paired interval of $-0.61$ to 2.83. Both exceed ranking by Direct failures (\cref{tab:quality72}).

\paragraph{Time to recover.}
Restart begins at step 150 or 190. Borrowing costs 2.6 points for Look and $-0.1$ for Restart at 220 or 280 steps. At 330 or 420, the losses are 2.6 and 2.9. There a restart on every start beats the chosen groups by 4.6. We refit at each limit (\cref{app:five62}).

\paragraph{Donor diversity.}
At the longer limits, borrowing Look assignments from X-VLA costs 8.2 points. Sampling two pairs from each of four donors per group gains 1.95 (0.72 to 3.38) over taking eight from one (\cref{app:pool64}).

\subsection{When is one schedule enough?}\label{sec:families65}
One list can serve several policies when it is fitted to all of them. We test this on Goal and Long with four policies and limits of 300 and 520 commands. We use 320 calibration and 395 test starts. A different controller had already run on all 715 variants with another seed (\cref{app:families65}).

\paragraph{Two tasks of equal difficulty.}
X-VLA fails on four of eight calibration starts both when packing a basket and when putting a mug in a microwave. Look fixes every basket failure and spoils every microwave success. On ten fresh arm poses per task it raises basket success from four to ten and drops microwave success from seven to zero. AirDive selects only the basket (\cref{tab:pubexample}).

\paragraph{When should we intervene?}
AirDive scores 69.93\% with a separate schedule for each policy, versus 61.19\% for Direct and 56.06\% for Look on all. Copying one peer costs 6.60 points (4.06 to 9.12) with the same 384 expected views. Per 100 requests we lose 3.69 rescues and incur 2.91 more disruptions. The loss is 11.03 on arm changes and 2.18 on layouts. Matching views within each exchange leaves 6.42 points (\cref{tab:own65}).

\paragraph{One policy pays the cost.}
$\pi_{0.5}$ scores 74.00 with either its own schedule or OFT-S's. In reverse, OFT-S drops from 66.75 to 53.75 despite receiving one more view.

\paragraph{Pooling.}
Fitting on the other three policies cuts the loss to 4.14 points (1.28 to 7.21). Fitting on all four, the recipient included, cuts it to 1.24 ($-0.54$ to 3.11, \cref{fig:five}). The strongest calibration donor, OFT-S, comes close at the same 392 views, scoring 68.50 against 68.69 for the joint fit, a gap of 0.19 ($-0.38$ to 0.94, \cref{tab:pick68}).

\paragraph{Rankings.}
Sharing $\pi_{0.5}$'s schedule puts it 0.75 points ahead of X-VLA. Sharing X-VLA's puts it 11.10 behind. At the usual limits, 3 of 17 pairs switch order. For each pair at least one margin interval contains zero (\cref{tab:primary72}).

\begin{figure*}[t]\centering
\includegraphics[width=\textwidth]{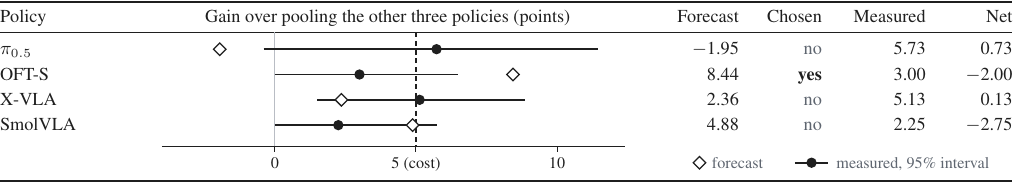}
\caption{\textbf{Which policy should get 320 calibration runs?} From Goal and Long we forecast each policy's gain over pooling the other three, in percentage points. Only OFT-S was forecast to gain more than the five-point cost, so we chose it. Circles show the gains measured later on Provision and Clear, with paired 95\% intervals from resampling instructions. Net is the measured gain minus five.}\label{fig:prospect72}
\end{figure*}
\subsection{Does the hand need a target?}\label{sec:neutral71}
With the same lists, reaching from the first image (\emph{Front}) accounts for 5.91 of the 6.60 points lost to borrowing. Switching to overhead adds 0.69 ($-0.73$ to 2.18, \cref{app:fixed67}).

\paragraph{Match the number of commands.}
We repeat both views for four policies on all 395 test starts. After clearing the view, \emph{Target} uses $m$ commands to approach the object or return on a miss. We reset, replay the clearance and give \emph{Neutral} $m$ commands to move toward home. Neutral takes its duration from Target, so command counts match.

\begin{briefresults}{\textbf{Where should the hand go?} Success (\%) on Goal and Long. Target and Neutral get the same number of commands. Both are new runs with the assignments of \cref{tab:cross72}, where Own scored 69.93. All covers every start. $\Delta$ subtracts Neutral from Target.}{tab:neutral72}
\setlength{\tabcolsep}{1.65pt}\fontsize{8.55}{10.3}\selectfont
\setlength{\arrayrulewidth}{.3pt}
\begin{tabular*}{\linewidth}{@{\extracolsep{\fill}}ll|rr|r@{}}
\specialrule{.78pt}{0pt}{1pt}
View & Rule & \tabbase{Neutral} & \tabalt{Target} & $\Delta$ [95\%]\\
\hline
Look & All & 75.81 & 56.75 & \cellcolor{gainbg}$-$19.06 [$-$29.69, $-$9.00]\\
 & Borrow & 67.14 & 63.47 & \cellcolor{gainbg}$-$3.67 [$-$6.00, $-$1.55]\\
 & Own & 70.06 & 69.84 & \cellcolor{gainbg}$-$0.23 [$-$1.19, 0.78]\\
\hline
Front & All & 75.56 & 52.25 & \cellcolor{gainbg}$-$23.31 [$-$34.75, $-$12.88]\\
 & Borrow & 66.99 & 62.79 & \cellcolor{gainbg}$-$4.20 [$-$7.07, $-$1.64]\\
 & Own & 70.09 & 68.70 & \cellcolor{gainbg}$-$1.39 [$-$3.13, 0.13]\\
\specialrule{.78pt}{1pt}{0pt}
\end{tabular*}
\end{briefresults}

\paragraph{Borrowing exposes costly moves.}
Returning home on every start scores 75.81\%, 14.6 points above Direct and 6.0 above Target under Own, with four times the scripted commands and views. On fresh Look runs, Neutral alone wins 369 of 1,580 pairs and Target alone wins 60. Under Own the two destinations score within 0.23 points (\cref{tab:neutral72}). Borrowing widens the difference by 3.45 points (1.47 to 5.60). On PRO and the new tasks the reach wins, by 17.80 (7.00 to 28.81) and 7.44 points (3.31 to 11.63) on every start at equal command counts (\cref{app:second76}).

\paragraph{Can a simple rule match it?}
On Goal and Long, we rank altered arm poses by Direct failures. At equal offers, Neutral scores 70.11\% and Target 65.04\%. Neutral comes within 0.27 points of Target with Own ($-2.46$ to 3.09, \cref{tab:arm72}).

\subsection{Which policy merits new runs?}\label{sec:future71}
We consider four handoffs. Each assumes 1,920 runs from the other three policies. Four new pairs per group cost 320 runs for one recipient, or five points at one trial per extra success over 6,400 requests.

Only OFT-S cleared five points on Goal and Long ($+8.44$). We chose it before testing 20 new tasks built with LIBERO assets (\cref{fig:prospect72}). Provision puts food on surfaces. Clear moves items into containers. We froze the lists before testing all policies on the same 400 starts.

\begin{briefresults}{\textbf{Who gets 320 calibration runs?} Random picks one policy uniformly. Views count expected extra images on 1,600 test pairs. Net is mean success minus Pool minus five points per policy recalibrated, averaged over four policies.}{tab:future71}
\fontsize{8.5}{10.55}\selectfont\setlength{\tabcolsep}{1.6pt}\setlength{\arrayrulewidth}{.32pt}
\begin{tabular*}{\linewidth}{@{\extracolsep{\fill}}l|rrr|r@{}}
\specialrule{.8pt}{0pt}{1pt}
Choice & Runs & Views & Score (\%) & Net [95\% CI]\\\hline
\tabbase{Pool} & 0 & 385.7 & 20.99 & 0.00\\
\tabbase{Random} & 320 & 367.1 & 22.00 & $-$0.24 [$-$0.73, 0.22]\\
\textsf{\bfseries\color{tabnew}OFT-S} & 320 & 365.7 & 21.74 & $-$0.50 [$-$1.25, 0.38]\\
All four & 1,280 & 311.3 & 25.02 & $-$0.97 [$-$2.91, 0.90]\\
\hline
\multicolumn{4}{l|}{\textbf{OFT-S minus Random}} & \cellcolor{gainbg}$-$0.26 [$-$1.01, 0.62]\\
\specialrule{.8pt}{1pt}{0pt}
\end{tabular*}
\end{briefresults}

\paragraph{Did the trials pay off?}
OFT-S does gain, by 3.00 points over Pool, yet less than its five-point price. Averaged over four policies the net change is $-0.50$ versus Pool and $-0.26$ versus Random, and both intervals include zero (\cref{tab:future71}).

\begin{briefresults}{\textbf{Does the lead survive release?} We fit lists on eight pairs per group for OFT-S (A) and X-VLA (B). Trim uniformly keeps eight or six of A's nine and B's eight groups. Top takes the best six. Views are expected counts. Gaps are A minus B in points at 300 steps and after 50 release checks on 400 resets.}{tab:matched72}
\fontsize{8.55}{10.55}\selectfont\setlength{\tabcolsep}{1.35pt}\setlength{\arrayrulewidth}{.32pt}
\renewcommand{\arraystretch}{1.10}
\begin{tabular*}{\linewidth}{@{\extracolsep{\fill}}ll|r|rr|rr@{}}
\specialrule{.8pt}{0pt}{1pt}
Offers & List & Views & A & B & Gap & Gap$_{50}$\\\hline
Trim 80 & \tabbase{A} & 75.6 & 13.81 & 6.97 & \cellcolor{gainbg}\textbf{$+$6.83} & $+$6.92\\
 & \tabalt{B} & 79.0 & 8.50 & 11.50 & \cellcolor{gainbg}\textbf{$-$3.00} & $-$0.75\\
\hline
Trim 60 & \tabbase{A} & 56.7 & 11.92 & 6.42 & \cellcolor{gainbg}\textbf{$+$5.50} & $+$5.75\\
 & \tabalt{B} & 59.3 & 7.94 & 9.81 & \cellcolor{gainbg}\textbf{$-$1.88} & 0.00\\
\hline
Top 60 & \tabbase{A} & 56.0 & 14.25 & 6.75 & \cellcolor{gainbg}\textbf{$+$7.50} & $+$7.25\\
 & \tabalt{B} & 59.0 & 8.75 & 10.00 & \cellcolor{gainbg}\textbf{$-$1.25} & $+$1.25\\
\specialrule{.8pt}{1pt}{0pt}
\end{tabular*}
\end{briefresults}

\paragraph{What survives release?}
In 1,600 pairs, Look rescues 221 starts and disrupts 50. After a hit we hold for 20 steps, then open the hand for 50 and test the goal at every step. With 50 uninterrupted release checks the net gain falls from 171 to 118 (\cref{tab:hits72}).

\subsection{Which object does it grasp?}\label{sec:paired}
Both branches first move the arm aside to clear the camera. One then replans its grasp from the overhead image. On 12 LIBERO-90 resets we swap two cans and ask for soup or sauce. Choosing the largest matching region (Local) solves 12 of 48 requests. Assigning soup to the redder lid (Joint) solves 40. Overhead replanning solves 44. A post hoc rule on green intensity (Green) solves the same 44 without the extra view (\cref{app:can-protocol}). With one view per four requests, ranking by first-image cues gains 0.46 points over a uniform draw ($-0.80$ to 1.71, \cref{app:camera61}).

\subsection{Which outcomes guide the ranking?}
We run Look on half the starts and Direct on the same half (Paired) or the other half (Disjoint). Mean scores differ by at most 0.22 points and all four intervals include zero, though the two fits can pick different winners for a pair (page~\pageref{app:closemeans75}). Against ranking by Look hits at equal runs, Paired gains 0.89 to 9.38 points (\cref{tab:order72,tab:calibruns72}).

\section{Discussion}
\paragraph{A later start, a shorter episode.}
On Goal and Long, AirDive adds 11 scripted commands and saves 27 policy commands on average. Policy motion starts later, yet mean duration falls from 26.51 to 23.77\,s (\cref{tab:pubtime}).

\paragraph{Which comparisons change?}
On 400 resets, we uniformly trim the longer list in each pair. The swap moves the margin by 8.65 points on average. Resampling tasks and starts in both splits and refitting gives 2.66 to 12.14 (\cref{tab:jointdraw72}). A second run gives 9.28. $\pi_{0.5}$ stays first. In both runs X-VLA trades places with OFT-S and with SmolVLA. These reversals recur in 59.72\% and 43.81\% of first-run draws.

With lists cut to 60 offers, neither reversal lasts through release under Trim or Top. With the top six, the mean shift falls from 8.57 to 5.73 points (\cref{tab:matched72,tab:capall72}). At 80 offers OFT-S and X-VLA still switch. Matching overhead image counts can erase this switch (\cref{fig:frameequal72}).

\paragraph{When does selection matter?}
A list matters when help can hurt or is capped. On Goal and Long, Look on every start loses 5.13 points to Direct, selection gains 8.74 and a return home on every start 14.6. On Provision and Clear, where Direct solves 17.56\%, Look on every start gains 10.69 and our lists keep 72\% of that with a fifth of the offers.

\paragraph{What does a score measure?}
Once an evaluation adds a retry, a reach or an extra view, its score belongs to the policy and the list together. When three studies swap harnesses or prompts, the margin moves toward the model that shaped the help in 21 of 22 comparisons, and the leader changes in six (\cref{app:public78}). Two reports can use the same checkpoints and offer counts and still report different margins.

\paragraph{Which list should a comparison use?}
Report each policy under both lists first. A peer's list alone costs the borrower points on every panel on average (\cref{tab:cross72}). For mean success under a common cap, a shared list is a candidate. It scores within 2 points of separate lists on three panels and 4.63 below them on PRO, with offer counts that can differ (\cref{tab:joint72}). Without a cap, first try the correction on every start and a neutral move. Our scorer returns all three lists from paired records on shared starts (\cref{app:score67}).

\paragraph{Claims and limitations.}
Copying a peer's list costs 2.65 to 13.89 points across four panels. These results come from simulation with known group labels, 640 to 648 calibration runs per policy on the tasks they score and, for Look, a calibrated overhead RGB-D camera. Which pairs switch depends on the task mix (\cref{fig:selectionmix72}).

\section{Conclusion}
Two tasks that a policy fails equally often can call for opposite decisions. By comparing two runs from the same start, AirDive finds tasks where a correction helps. On PRO, seven tasks give $\pi_{0.5}$ more successes than intervening on all 27. On Goal and Long, a return home on every start beats a selective reach. On PRO and the new tasks the reach wins.

The choice also shapes what we learn about a policy. Changing who picks seven tasks more than doubles the lead of $\pi_{0.5}$ over OFT-R. Which policies repay their own calibration runs remains open.

\clearpage
\section*{AI Disclosure Statement}
OpenAI Codex and Anthropic Claude assisted with the literature review, hypotheses, study and task design, theorem statements, proofs, experimental code, robot skill programs, analysis, interpretation of results, figures, tables and writing. Codex and Claude agents also ran simulations and reviewed drafts. Checks included comparing citations with original reports, tracing table entries to execution records and exhaustively testing the binary results on 597,870 pairs of ternary gain vectors. Separate scripts recomputed schedule weights from paired outcomes and compared reset states, camera inputs and execution prefixes (\cref{app:art65,app:neutral71,app:future71}). The vision and language models used by the robots are specified separately in \cref{app:motion58,app:coverage,act71:protocol,tab:pubsource}.

\section*{Impact Statement}
Giving help on selected tasks can favor one robot policy. Reporting this choice makes comparisons easier to audit. Physical corrections can disturb a grasp or collide with a person. Our tests use simulation. A real robot needs independent safety sensing and limits on speed and contact force, regardless of any budget for task observations.

\bibliography{AirDive/AirDive68/references68}
\bibliographystyle{AirDive/Styles/icml2027}
\appendix
\makeatletter
\let\apx@add\addcontentsline
\def\apx@toc{toc}
\newcommand{\apx@write}[2]{\protected@write\@auxout{\let\label\@gobble\let\index\@gobble}{\string\@writefile{apx}{\protect\contentsline{#1}{#2}{\thepage}{\@currentHref}}}}
\def\addcontentsline#1#2#3{\apx@add{#1}{#2}{#3}\edef\apx@a{#1}\ifx\apx@a\apx@toc\apx@write{#2}{#3}\fi}
\newcommand{\apxpart}[1]{\addtocontents{apx}{\protect\apxgroup{#1}}}
\newcommand{\apxgroup}[1]{\par\addvspace{3pt}\pagebreak[2]{\noindent\sffamily\bfseries\color{airnavy}#1\par}\nobreak\vspace{1.5pt}{\color{airnavy}\hrule height .5pt}\nobreak\vspace{2pt}}
\newcommand{\apx@line}[5]{\par{\leftskip #1\relax\rightskip 1.5em\parfillskip -\rightskip\parindent 0pt\interlinepenalty\@M\leavevmode
  \advance\leftskip #2\relax\hskip-\leftskip\hskip #1\relax\@tempdima #2\relax#3#4\nobreak\leaders\hbox{$\m@th\mkern 3mu\hbox{.}\mkern 3mu$}\hfill\nobreak\hb@xt@1.5em{\hss\normalfont\color{airslate}#5}\par}}
\newcommand{\apxcontents}{\section*{Contents of the Appendix}\begingroup
  \hypersetup{linktoc=all,linkcolor=black}\fontsize{8.1}{9.42}\selectfont\parskip\z@
  \def\numberline##1{\hb@xt@\@tempdima{##1\hfil}}%
  \def\l@section##1##2{\addvspace{.8pt}\apx@line{0pt}{1.35em}{\bfseries}{##1}{##2}}%
  \def\l@subsection##1##2{\apx@line{1.3em}{2.15em}{\normalfont}{##1}{##2}}%
  \def\l@subsubsection##1##2{}%
  \@starttoc{apx}\endgroup}
\makeatother
\paragraph{Numerical supplement.}
In the supplement, \texttt{verify.py} recomputes the main tables and \texttt{scorer/} evaluates new policies.
\apxcontents
\newcommand{\sheetplate}[4]{\begin{figure}[!htbp]\centering\includegraphics[width=\linewidth]{AirDive/pages/#1-#2.pdf}\caption{#3}\label{#4}\end{figure}}
\onecolumn\raggedbottom
\makeatletter\setlength{\@fptop}{0pt}\makeatother\renewcommand{\floatpagefraction}{.93}
\renewcommand{\wideplate}[3]{\begin{figure}[!htbp]\centering\includegraphics[width=\linewidth]{AirDive/#1.pdf}\caption{#2}\label{#3}\end{figure}}
\input{AirDive/AirDive69/appendix69.tex}

\input{AirDive/AirDive_SkillTests71.tex}
\input{AirDive/AirDive_Schedules71.tex}

\input{AirDive/AirDive_DoJoTiming71.tex}

\input{AirDive/AirDive_Lists71.tex}
\input{AirDive/AirDive_Actuation71.tex}

\input{AirDive/AirDive_TaskClocks71.tex}
\input{AirDive/AirDive_Coverage72.tex}

\input{AirDive/AirDive_Motion72.tex}
\input{AirDive/AirDive_Neutral72.tex}

\input{AirDive/AirDive_Second76.tex}
\input{AirDive/AirDive_Prospect72.tex}
\input{AirDive/AirDive_Comparisons72.tex}
\input{AirDive/AirDive_Public78.tex}
\input{AirDive/AirDive_Exchange72.tex}
\end{document}

%% file: AirDive/AirDive69/appendix69.tex
\apxpart{Replays and proofs}
\section{Look and Restart in two paired replays}\label{app:episode63}
\wideplate{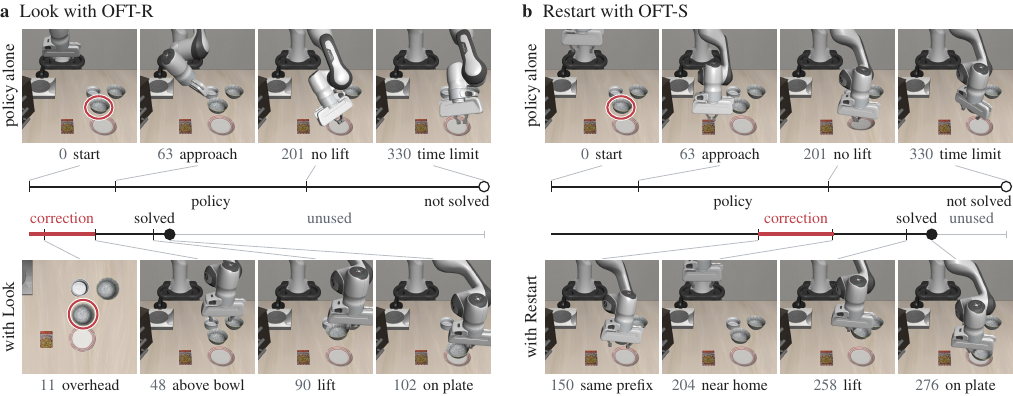}{\textbf{A better approach and a second attempt.} \textbf{a}, Look guides the gripper above the requested bowl (circled). \textbf{b}, After 150 shared steps, Restart opens the gripper and returns it near home before the policy tries again. Numbers are action steps, and thin lines locate each frame on the timeline.}{fig:episode63}

\noindent These panels replay recorded commands. We brighten dark images for display in \cref{fig:pipe,fig:learned62,fig:rim57,fig:episode63}. The four replays reproduce the recorded trajectories and outcomes. Only one initial RGB image matches its original byte for byte. We use the original evaluation logs for scoring.
\paragraph{The code that ran.}
\cref{lst:look,lst:target,lst:restart} show the two steps and the rule that finds the target. The lines are those of the program that ran the study in \cref{sec:five}. The mark \texttt{[...]} stands for omitted code, which keeps records or handles errors. Positions are in meters, and \texttt{1.} or \texttt{-1.} in a move opens the gripper. \cref{tab:uses63} sums up what each part reads and does. The two-policy study in \cref{sec:learned} uses the same moves, limits and target rule.

\codetitle{\textbf{Look.} The arm uncovers the scene, takes one overhead image, finds the target and stops 10\,cm above it. Without a target it returns to where it began.}{lst:look}
\begin{lstlisting}
def look(w,save=None):
    [...]moves=[];first=w.steps;env=Bridge(w);obs=env.observe();origin=obs.arms['right'].xyz.copy();servo=evaluate.Continuation(env,t0,moves)
    [...]
    try:
        servo.move('right',np.r_[-.315,origin[1],obs.table_z+.29],1.,0.,'uncover',limit=20,tolerance=.015)
        top=view.overhead(env,obs)[...]
        try:goal,info=target(top,origin)[...]
        [...]
        if goal is None:
            servo.move('right',np.r_[origin[:2],max(origin[2],obs.table_z+TRAVEL)],1.,0.,'back',limit=40,tolerance=.02)
            servo.move('right',origin,1.,0.,'back to start',limit=20,tolerance=.01)
        else:
            z=goal[2]+ABOVE;[...]
            servo.move('right',np.r_[goal[:2],max(z,obs.table_z+TRAVEL)],1.,0.,'over target',limit=40,tolerance=.02)
            servo.move('right',np.r_[goal[:2],z],1.,0.,'10 cm above',limit=20,tolerance=.01)
    [...]
\end{lstlisting}
\codetitle{\textbf{The target rule.} For a bowl it resolves the place named in the command. For a product it takes the candidate that the lid colors assign to that name.}{lst:target}
\begin{lstlisting}
def target(top,origin):
    [...]
    text=' '.join(top.instruction.strip(' .').lower().split())
    if 'bowl' in text:
        bank=rim.library(top,origin);src=bank['source']
        return (None if src is None else np.array(src,dtype=float)),dict(kind='plate',rims=len(bank['rims']))
    name=groceries.items(text)[0];rec,_=skill.library(top,name,'basket',None);p=rec['plans']['K']
    [...]
    return (None if p['pick'] is None else np.r_[p['pick'],top.table_z+p['height']]),d
\end{lstlisting}
\codetitle{\textbf{Restart.} The hand opens where it is, goes straight up, across and down to its usual start.}{lst:restart}
\begin{lstlisting}
def restart(w):
    [...]h=np.asarray(HOME[w.suite]);home,R=h[:3],Rotation.from_rotvec(h[3:]).as_matrix()[...]
    [...]
    for i in range(12):                                  # at least 4 steps, then until the fingers are open
        if w.done or (i>=4 and w.opening()>.95):break
        w.step(np.r_[np.zeros(6),-1.])
    [...]
    p=w.pose()[0];high=home[2]+CLEAR
    if p[2]<high-.02:servo(w,np.r_[p[:2],high],R,'lift',moves,40,.02)
    servo(w,np.r_[home[:2],max(high,p[2])],R,'across',moves,40,.02);servo(w,home,R,'home',moves,40,.005,.03)
    [...]
\end{lstlisting}

\begin{table}[!htbp]\centering
\caption{\textbf{What each part of a step uses.} All moves count toward the episode limit.}\label{tab:uses63}
\small
\begin{tabular}{@{}p{0.17\linewidth}p{0.36\linewidth}p{0.41\linewidth}@{}}
\toprule
Part & Reads & Does\\\midrule
Look & One overhead RGB-D image, the hand position, the camera pose & At most 20 steps to uncover, 40 to cross the scene 29\,cm above the table and 20 to come down to 10\,cm above the target\\\addlinespace
Target rule & The overhead image, its depth and the command & Returns the horizontal position and the highest surface of the named object, or nothing\\\addlinespace
Restart & The robot's joint angles and hand pose & At step 150 (Spatial) or 190 (Object): opens for at most 12 steps, then lifts, crosses 4\,cm above the start pose and comes down, at most 40 steps each\\\addlinespace
After either step & The current images and state & The policy starts afresh with the same command. Actions planned before the step are dropped\\\bottomrule
\end{tabular}
\end{table}

\subsection{Scoring another policy from paired records}\label{app:score67}
In the review supplement, run \verb|python3 -B verify.py| to reconstruct Tables~\ref{tab:frozen72}--\ref{tab:matched72}, \ref{tab:pro76}, \ref{tab:new76}, \ref{tab:order72} and~\ref{tab:seven71}. Use \texttt{recipe/} for task definitions and paired execution, then \texttt{scorer/} for validation and scoring. The commands below use a separate research archive.

Fix the groups, starts and budget. Check both resets, seeds, sensor interface and horizon against the manifest. Retain failures, including corrections that end before camera exposure. Resolve missing records separately. The scorer checks paired coverage but cannot detect a group missing from every policy.

In \texttt{review-controls/starter/}, run \verb|python3 -B score_pairs.py --goal-long --cap 10| for Direct, Borrowed, Shared and Own in \cref{tab:own65} plus Always (1,280 calibration and 1,580 test pairs). From the archive root, run \verb|python3 -B check.py --only handoff| for the full table, including the matched column. See the GL, usual rows in \texttt{review-controls/compare/tables/decision.csv}. For new data, replace \verb|--goal-long| with \verb|--csv FILE| and set the cap. Each row gives policy, group, start, split, state and scene digests, two binary outcomes and an extra-view indicator. The synthetic \texttt{toy.csv} at cap one scores 100 for Own, 75 for Shared and 50 for Borrowed. The example scorer requires matching initial states across policies. Use the separate PRO check below for policy-specific resets.

The archive includes an audit of two Goal and Long starts. Run \verb|python3 -B audit_sample.py| in the extracted folder to check the planned branches, reset digests, native success step, replayed prefix and view charge. Pass \verb|--all| for all 11,440 runs. For PRO, \verb|python3 -B check_pro.py| joins the additional reset fields to the original outcomes. The files verify scores from recorded executions. Repeating physics and policy calls also needs the simulator, licensed assets, weights, adapters and renderer. See \texttt{REPRODUCIBILITY.md} for coverage and dependencies.

\subsection{Running a policy in the simulator}\label{app:sim70}
The \texttt{native/} directory replays two Geometry requests from \cref{app:motion58}. We chose them to illustrate a stop and a change after release. With the simulator and versions in the package guide, run \verb|python3 -B replay.py| from that directory with the two source paths. Restore the saved start, settle for ten steps and check the camera digest. Recompute each seven-dimensional action from the recorded waypoint and live gripper pose. Read the simulator's success flag after every step. The known poses let us test control without rerunning the visual planner.

The four runs reproduced the initial and selected images, 439 actions through success or stop and 150 withdrawal steps. On \texttt{s01} the first-image plan succeeded at step 160. The overhead planner had found no proposal and stopped at 20. On \texttt{s09} the plans succeeded at 130 and 129. After the latter success the predicate was false for two steps, then true for 48. Only the first plan sustained success throughout. Neither request contributes a new score. For a new policy, \texttt{policy.py} calls a fresh controller after clearing. It supplies the instruction, the selected RGB-D image, its calibration, the current gripper pose, finger positions and the step budget. The controller returns a seven-dimensional command or stops. A stop scores zero and an execution error remains missing. The example callback stopped on both views of \texttt{s01} after 24 commands. We keep these interface tests separate from the archived results. See \texttt{native/POLICY.md}.

\section{Proofs}\label{app:proofs63}
\subsection{Sharing a schedule}\label{app:random62}
We prove \cref{thm:share} for real gains $d_{ti}\in[-1,1]$. Fix a policy, drop its index and let $\tau=\max(0,d_{(b)})$, where $d_{(b)}$ is the $b$-th largest gain. Write $x_+=\max(x,0)$.

\begin{proof}
For every schedule $S$ with $|S|\le b$,
\[
 \sum_{i\in S}d_i=\sum_{i\in S}(d_i-\tau)+\tau|S|\le\sum_{i=1}^n(d_i-\tau)_++\tau b .
\]
Equality holds exactly when $S$ contains every $i$ with $d_i>\tau$, contains none with $d_i<\tau$, and has $|S|=b$ or $\tau=0$. These are the stated conditions. Some schedule meets them. Fewer than $b$ gains exceed $d_{(b)}$, so $|R|<b$. If $\tau>0$, at least $b$ gains are at least $\tau$, so $R$ extends to $b$ allowed requests. If $\tau=0$, $R$ itself works. The bound is therefore the maximum, and the conditions describe all best schedules.

A schedule is best for all policies exactly when it meets all their conditions, that is $\bigcup_tR_t\subseteq S\subseteq\bigcap_tA_t$ and $|S|\le b$, with $|S|=b$ if any $\tau_t>0$. Such an $S$ exists exactly under the conditions of the theorem.

For the loss, let $S$ be best for the source $s$ and $T$ for the target $t$. Then
\[
 \sum_{T}d_t-\sum_{S}d_t=\Bigl(\sum_{T}d_s-\sum_{S}d_s\Bigr)+\sum_{T}(d_t-d_s)+\sum_{S}(d_s-d_t)\le 0+b\varepsilon+b\varepsilon .
\]
Nothing here requires $d_s$ to be the true gains of a policy, so the bound covers a schedule that is best for estimates within $\varepsilon$ of $d_t$. For $0\le\varepsilon\le1$ it is attained with $n=2b$ requests, $d_s=0$ everywhere, and $d_t=-\varepsilon$ on half of them and $\varepsilon$ on the other half. The first half is then a best schedule of the source.
\end{proof}

\paragraph{The cost of sharing.}
For $m$ policies on $n$ equally weighted groups, the mean regret of one schedule $S$ per 100 requests is
\[
 \frac{100}{mn}\sum_{t=1}^m\left(h_b(d_t)-\sum_{i\in S}d_{ti}\right).
\]
Minimizing over $S$ selects the largest positive entries of $\sum_t d_t$ up to the cap, giving $J_b$. Each term is nonnegative, so $J_b=0$ exactly when a common optimum exists. This argument uses the same gains to fit and score. The held-out difference can have either sign (\cref{app:shared67}).

\paragraph{Noisy gains.}
If $S$ maximizes estimated gains $\hat d$ with $|\hat d_i-d_i|\le\varepsilon$ everywhere, take $d_s=\hat d$ and $d_t=d$ above. Terms in $S\cap T$ cancel, so the loss is at most $\varepsilon|S\mathbin{\triangle}T|\le 2b\varepsilon$. If the true source and target gains differ by at most $\delta$ per group, estimating the source within $\varepsilon$ gives a bound of $2b(\delta+\varepsilon)$. Neither result guarantees small estimation errors from a given number of calibration starts.

\paragraph{Checks.}
We compared the theorem with full enumeration on 78,150 cases, all pairs of gain vectors of length up to three on a grid with ties and 30,000 random draws of up to five requests and three policies. For ternary gains the common optimum criterion also agrees with enumeration for all 3,512,493 pairs of vectors and positive caps through length six.

\subsection{The worst loss in closed form}\label{app:loss58}
This result requires one binary outcome per branch and request. For fractional group gains, \cref{thm:share} still applies. Write $D_{st}=\max_{0\le b\le n}D_{st}(b)$ as in \cref{thm:loss} and $q=|P_s\setminus P_t|$. At least one of the following schedules attains the worst loss.
\[
\begin{array}{lll}
 b=q & S=P_s\setminus P_t & D_{st}(q)=\min(q,|P_t|)+|P_s\cap L_t|,\\
 b=n & S=P_s\cup(L_t\setminus L_s) & D_{st}(n)=|P_t\setminus P_s|+|L_t\setminus L_s|.
\end{array}
\]
The first spends a scarce budget on gains specific to the source. The second can omit all target gains that leave the source indifferent while including every target loss the source tolerates.

\begin{proof}
Let $a=|P_s|$, $p=|P_t|$, $d=|P_s\cap L_t|$, $c=|P_s\cap P_t|$ and $z=|L_t\setminus(P_s\cup L_s)|$. For $b\le a$, every source optimum takes $b$ source gains. To minimize target performance, take target losses first, then neutral requests and finally gains. Thus
\[
 D_{st}(b)=\min(b,p)+\min(b,d)-(b-q)_+ .
\]
Since $d\le q$, this is nondecreasing up to $q$ and nonincreasing thereafter. For $b\ge a$, all source gains must be selected. Only source-neutral requests may be added. An adversarial choice adds up to $b-a$ target losses, so
\[
 D_{st}(b)=\min(b,p)-c+d+\min(b-a,z).
\]
This is nondecreasing and attains the second expression at $n$. The two regimes meet at $a$. With independently specified block caps, sum the fixed-cap expressions over blocks.
\end{proof}

\paragraph{Equivalence.}
Thus $D_{st}=D_{ts}=0$ exactly when the two view-increment vectors agree entry by entry. Necessity follows by applying the second expression both ways, forcing equality of both gain and loss sets. Sufficiency follows because the scores differ by a constant on every allocation. The characterization uses an upper limit on views. If all $n$ views were compulsory at cap $n$, there would be only one schedule at that cap.

\paragraph{Tests.}
We enumerated all subsets at every cap for all 597,870 ordered pairs of ternary vectors of lengths one through six. Both formulas and the equivalence agree with the 4,110,363 checks, including cap zero. On the 48 starts of \cref{app:motion58}, with $V$ for Vision and $G$ for Geometry, pooling all requests gives $D_{VG}=6$ and $D_{GV}=4$. At the common per-block caps 1, 2, 3 and 4 the sums are $(3,4,6,6)$ and $(2,2,0,0)$. Thus every three-view optimum of Geometry transfers to Vision, even though using a Vision optimum for Geometry can cost six successes. Every block admits some shared optimum at every one of these caps.

\paragraph{Selecting only strictly positive gains.}\label{app:positive69}
Fix a common set of requests with binary outcomes. Each policy has its own gains in $\{-1,0,1\}$. Use the same records to select and score schedules. Write $a=|P_s|$, $p=|P_t|$, $c=|P_s\cap P_t|$ and $d=|P_s\cap L_t|$. If the source draws $\min(b,a)$ rescues uniformly without replacement, every source rescue has inclusion probability $\min(b,a)/a$ for $a>0$. Its expected loss on the target is
\[
 \min(b,p)-\min(b,a)\frac{c-d}{a},
\]
where the subtracted term is zero for $a=0$. At $b=n$, zero loss requires that the source include all target rescues and no target disruptions. Imposing zero loss in both directions therefore requires $P_s=P_t$. This equality suffices at every cap. For example, gains $(1,0)$ and $(1,-1)$ have the same rescue. At cap two the positive rule transfers exactly, whereas one source optimum also takes the second item and loses one on the target.

This calculation, the worst case in \cref{thm:loss}, and the fixed quotas in \cref{sec:ranking} answer different questions. The calculation concerns a particular randomized rule. The worst case permits every optimal use of up to $b$ slots, including zero gains. The ranking test restricts attention to optima filling every quota. Our learned policies have fractional group gains. We fit on calibration outcomes and score the resulting weights on separate starts. Neither binary transfer criterion predicts that difference without assumptions on the gains.

\subsection{Both winners from a partial record}\label{app:both63}
Suppose both reference branches and the rival's initial outcomes are known. At least one schedule must attain the reference maximum $M$ while filling every quota. Over these schedules let $L(z)$ and $U(z)$ be the lowest and highest rival scores for corrected outcomes $z$. Assume every binary completion of unread entries is feasible. Let $z^-$ and $z^+$ fill them with zeros and ones, respectively.
\begin{audittheorem}[Both winners from a partial record]\label{thm:both}
Every completion permits both strict winners on different reference-optimal schedules if and only if
\[
 L(z^+)<M<U(z^-).
\]
\end{audittheorem}
\begin{proof}[Proof of \cref{thm:both}]
Fix the eligible schedules $\mathcal A$, those that attain the maximum $M$ of the reference at the given quotas. For $S\in\mathcal A$ the rival scores $H(S;z)=\sum_iy_i+\sum_{i\in S}(z_i-y_i)$, where $y$ are its first outcomes and $z$ its overhead outcomes. This never falls when an entry of $z$ rises from 0 to 1. So $L(z)=\min_{S\in\mathcal A}H(S;z)$ and $U(z)=\max_{S\in\mathcal A}H(S;z)$ never fall either, and every completion $z$ satisfies $L(z)\le L(z^+)$ and $U(z)\ge U(z^-)$.

If $L(z^+)<M<U(z^-)$, every completion has a schedule on which the rival scores below $M$ and one on which it scores above $M$. Conversely, let every completion allow both winners. The completion $z^+$ allows the reference to win, so $L(z^+)<M$. The completion $z^-$ allows the rival to win, so $U(z^-)>M$.
\end{proof}

Constraints across entries can invalidate necessity. Suppose every choice of two out of four gives the reference one success. The rival fails on all initial images and succeeds on exactly two overhead images, at unknown positions. Every feasible record lets the rival score zero or two. Neither extreme completion is feasible.

\paragraph{Counting the schedules.}
For each block $j$ let $\mathcal A_j$ hold the schedules that use its quota and attain the reference maximum, and let $m_j(S)$ be the reference score minus the rival score. The number of allocations with margin $k$ is the coefficient of $x^k$ in $\prod_j\sum_{S\in\mathcal A_j}x^{m_j(S)}$. This gives the shares of wins, ties and losses in \cref{sec:ranking} without listing the schedules. The number with a positive margin can only fall as a rival outcome rises, so its values at $z^-$ and $z^+$ bound it for every completion.

\subsection{A small worked example}\label{app:example63}
\Cref{tab:example63} uses the four requests in \cref{fig:pipe}. At a budget of two, Local needs C. Green can use only B and C. Joint can use any two of A, B and C. Thus B and C work for all three, but A and C cost Green one success. The loss is directional. For example, Local can cost Joint two successes over all budgets while Joint can cost Local at most one.

\begin{table}[!htbp]\centering
\caption{\textbf{One common optimum, several ways to lose.} The center shows the sets in \cref{thm:share}. Right, the largest loss over all budgets for the column policy when it copies an optimum of the row policy (\cref{thm:loss}).}\label{tab:example63}
\small
\begin{tabular*}{\linewidth}{@{\extracolsep{\fill}}lcccccllccc@{}}
\toprule
& \multicolumn{4}{c}{Gain} & & \multicolumn{2}{c}{Budget two} & \multicolumn{3}{c}{Worst loss for}\\\cmidrule(lr){2-5}\cmidrule(lr){7-8}\cmidrule(l){9-11}
Policy & A & B & C & D & $\tau$ & Required & Allowed & Local & Green & Joint\\\midrule
Local & 0 & 0 & 1 & 0 & 0 & C & A, B, C, D & \na & 1 & 2\\
Green & 0 & 1 & 1 & 0 & 1 & none & B, C & 1 & \na & 1\\
Joint & 1 & 1 & 1 & 0 & 1 & none & A, B, C & 1 & 1 & \na\\\bottomrule
\end{tabular*}
\end{table}

\apxpart{Learned policies under exchanged lists}
\section{Two learned policies on LIBERO-PRO}\label{app:vla61}
\begin{table}[!htbp]\centering\small\caption{\textbf{Experiments with frozen policies.} Calibration and test counts give starts per policy. $B$ counts branches. Each study compares schedules on a common record. The motion control repeats the same test starts with new trajectories and keeps the original Look schedules. Provision and Clear include three technical completions in calibration (\cref{tab:loader72}). The second run repeats the test starts of two studies with four branches and the first lists (\cref{app:second76}).}\label{tab:who}
\setlength{\tabcolsep}{2.0pt}
\begin{tabular*}{\linewidth}{@{\extracolsep{\fill}}lrrrrr@{}}
\toprule
Study & Policies & Cal. & Test & $B$ & Runs\\\midrule
PRO & 2 & 324 & 486 & 2 & 3,240\\
Spatial, Object & 5 & 320 & 400 & 3 & 10,800\\
Goal, Long & 4 & 320 & 395 & 4 & 11,440\\
Goal, Long (motion control) & 4 & 0 & 395 & 4 & 6,320\\
Provision, Clear & 4 & 320 & 400 & 2 & 5,760\\
PRO (second run) & 2 & 0 & 486 & 4 & 3,888\\
Provision, Clear (second run) & 4 & 0 & 400 & 4 & 6,400\\\bottomrule
\end{tabular*}
\end{table}

For PRO, each policy picks tasks on calibration starts and we score that choice on other starts. We fixed the starts, correction, budget and decision criteria before the comparison (\cref{tab:set61}).

\begin{table}[!htbp]\centering
\caption{\textbf{Settings of the two-policy study.}}\label{tab:set61}
\small
\begin{tabular}{@{}p{0.2\linewidth}p{0.75\linewidth}@{}}
\toprule
Learned policies & $\pi_{0.5}$ and OpenVLA-OFT, public weights trained by RLinf on LIBERO-130 \citep{pi05,oft25,rlinf25}\\
Program & Geometry, which replans its grasp from the overhead image\\
Tasks & 27 LIBERO-PRO tasks. Ten Position and ten Task variants of Spatial, three Position and four Task variants of Object\\
Episode limit & 220 steps on Spatial, 280 on Object, moves of the step included\\
Mean step cost & For the learned policies, 47 of 220 commands on Spatial (range 31--70) and 51 of 280 on Object (39--74)\\
Starts per task & 30 drawn from the 50 official ones, without the five used in development. 12 for calibration, 18 held out\\
Budget & At most seven of 27 tasks, never a task without a positive count\\
Even spread & Every task gets 7/27 of the step\\
Executions & 7,440, each once, none missing\\
Intervals & 10,000 resamples of the 27 tasks, schedules held fixed\\\bottomrule
\end{tabular}
\end{table}

\paragraph{Policies and tasks.}
Position variants move the objects. Task variants name a different object in the command. The seven Object variants are those that contain both the requested product and its partner, which Geometry needs to tell the two apart. The learned policies share the correction and simulator code. Each uses the environment's task description and its own RLinf reset settings across both branches. OFT-R explicitly disables the open-gripper reset and the environment depth channel.

\paragraph{What matches on PRO?}\label{app:reset69}
We recovered the 7,440 source records and joined the 3,240 main executions of the two learned policies to their original outcome rows. We keep the 810 official indices, the split and the scores unchanged. Within a policy, Direct and Look agree on the instruction, furniture placement and initial state digest for all 1,620 pairs. The first main RGB image matches in 1,441 of 1,620 pairs. On the 486 test indices, the counts are 441 for $\pi_{0.5}$ and 431 for OFT-R. Every recorded Look took a shot, including 648 on calibration and 972 on test. Thus both schedules in \cref{fig:first} use 126 extra images per policy on test.

Between policies, instructions and furniture agree on all 810 indices. Neither the full initial state digest nor the first main image matches on any index. For Look the recorded initial hand positions differ by less than $10^{-6}$\,mm. Planar object centers from the simulator differ on 24 indices by at most 0.020\,mm. The visual estimates differ on 225 by at most 0.562\,mm. After clearing the view, the gripper of $\pi_{0.5}$ is wider in all 810 comparisons, by 0.926 to 1.387\,mm. That later reading cannot identify the initial finger positions or explain every state difference. Exchanging schedules leaves the two recorded branches of each recipient fixed. It compares complete systems under their own resets. For the same reset state across policies, see \cref{app:second76} on these tasks and \cref{app:families65} on others.

\paragraph{Matching initial images.}\label{app:rgb70}
On 401 of 486 test indices, Direct and Look have identical first main RGB images within \emph{each} policy. This post hoc subset retains 8 to 18 starts per task. Keep the calibration schedules and average within each task before averaging all 27 tasks. The leads of $\pi_{0.5}$ under its own and OFT-R's schedules are 51.70 and 23.45 points. Their unrounded difference is 28.24 [13.65, 43.77], up 0.46 [$-$0.46, 1.56] from the full sample. We resample all contrasts on the same 10,000 draws of 27 tasks. Filtering leaves 106 and 104 overhead images per policy under the two schedules, down from 126 each. This checks sensitivity to rendering within each policy. See \texttt{review-controls/pro-matches/}.

\paragraph{The scheduled step.}
The arm clears the camera, takes one overhead image, and our rule locates the object named in the command from depth and camera pose. For the learned policies the open gripper then moves to 10\,cm above the target and the policy starts afresh. Without the step a learned policy starts from the official state. Geometry replans its grasp from the overhead image. The step therefore differs between the program and the learned policies, as do their simulator versions and renderers. We report the learned pair first. They share the correction script and environment code. Reset settings can differ across checkpoints.

\Cref{fig:PolicyPairs77d} shows one test start of each learned policy with Direct and with Look.

\sheetplate{AirDive_Runs77}{12}{\textbf{After Look, both policies set the named bowl on the plate.} One LIBERO-PRO test start for $\pi_{0.5}$ and one for OFT-R, both from Spatial under Position, with indices counted from zero. With Direct the policy controls every step. With Look a script takes an overhead view and moves the hand above the named bowl before the policy takes over. The word under each frame of Look says which of the two moves the arm. Frames are in time order, evenly spaced from the start to the first success or the limit of 220 steps, then cropped at the bottom and brightened. Alone, $\pi_{0.5}$ carries the named bowl onto the other bowl and OFT-R leaves it next to the plate. For each policy we show the first Spatial test start in the run list that only Look solves. Over the 18 test starts of each task, Look rescues one and disrupts seven for $\pi_{0.5}$ on task 1, and rescues seven and disrupts three for OFT-R on task 8. We made the frames by replaying the recorded commands.}{fig:PolicyPairs77d}

\paragraph{Schedules and scores.}
We rank tasks by rescues minus new failures on calibration starts. Each policy selects up to seven tasks with positive gains. Both learned policies select seven with no tie across the cutoff. Geometry selects five. Value compares a policy's own schedule with an even spread. Loss compares it with another policy's schedule.

\begin{table}[!htbp]\centering
\caption{\textbf{What the step does on 486 held-out starts per policy.} Rescued and broken count starts whose outcome the step changes. The change compares always with never, per 100 requests.}\label{tab:vla61a}
\small
\begin{tabular*}{\linewidth}{@{\extracolsep{\fill}}lrrrrrr@{}}
\toprule
Policy & Never & Always & Rescued & Broken & Change [95\%] & Tasks chosen\\\midrule
Geometry & 332 & 371 & 47 & 8 & 8.0 [0.0, 19.1] & 5\\
$\pi_{0.5}$ & 281 & 347 & 121 & 55 & 13.6 [$-$2.9, 30.9] & 7\\
OpenVLA-OFT & 98 & 176 & 112 & 34 & 16.0 [2.1, 30.4] & 7\\\bottomrule
\end{tabular*}
\end{table}

\begin{table}[!htbp]\centering
\caption{\textbf{How much is each PRO schedule worth?} Value compares Own with Even. Loss compares Own with the borrowed schedule. Entries are points with 95\% task intervals. Each row in the lower block gives both directions.}\label{tab:vla61b}
\fontsize{9.0}{10.75}\selectfont\setlength{\tabcolsep}{2.5pt}\setlength{\arrayrulewidth}{.3pt}
\begin{tabular*}{\linewidth}{@{\extracolsep{\fill}}lrlr@{}}
\specialrule{.8pt}{0pt}{1pt}
\tabbase{Recipient} & Value & \tabbase{Schedule exchange} & Loss \\\hline
All three policies & 11.9 [6.9, 17.4] & All six exchanges & 12.7 [7.6, 17.8]\\
Geometry & 5.5 [$-$0.3, 13.8] & Between learned policies & \cellcolor{gainbg}\textbf{13.9} [6.8, 21.4]\\
$\pi_{0.5}$ & 16.8 [7.6, 27.3] & Geometry $\to$ learned & 18.4 [10.0, 28.0]\\
OFT-R & 13.3 [4.9, 23.0] & Learned $\to$ Geometry & 5.8 [$-$0.2, 14.8]\\\hline
\tabbase{Donor $\to$ recipient} & Loss & \tabalt{Reverse exchange} & Loss\\\hline
OFT-R $\to\pi_{0.5}$ & \cellcolor{gainbg}\textbf{17.1} [6.0, 29.4] & $\pi_{0.5}\to$ OFT-R & \cellcolor{gainbg}\textbf{10.7} [0.8, 22.6]\\
Geometry $\to\pi_{0.5}$ & 22.6 [10.5, 36.4] & $\pi_{0.5}\to$ Geometry & 3.9 [$-$0.6, 11.9]\\
Geometry $\to$ OFT-R & 14.2 [3.3, 27.2] & OFT-R $\to$ Geometry & 7.6 [$-$0.2, 18.7]\\
\specialrule{.8pt}{1pt}{0pt}
\end{tabular*}
\end{table}

\paragraph{Reading the result.}
\cref{tab:vla61a,tab:vla61b} give the results. By the fixed criteria, schedules cannot be exchanged freely between these two learned policies. For Geometry alone the intervals of the value and of both losses include zero. A borrowed schedule is worth about as much as an even spread ($-$0.8 [$-$3.0, 1.6]), so the loss is a missed gain. The step also breaks successes, and for $\pi_{0.5}$ taking it everywhere has no clear benefit. Whole tasks change together. Across 252 held-out policy--start cases the two selected schedules raised successes from 19 to 203. The seven tasks per policy overlap on two, leaving 216 distinct official indices. Our comparisons span 27 simulated tasks.

\Cref{fig:ProTasks77} shows the rescues and disruptions on each of the 27 tasks.

\sheetplate{AirDive_Charts77}{2}{\textbf{The two policies select mostly different tasks.} Bars count the test starts, out of 18 per task, on which Look succeeds and Direct fails (rescue, filled) or Direct succeeds and Look fails (disruption, open). Position moves the objects and Task names a different object in the command. A task without a bar has the same outcome under Look and Direct on all 18 starts. Color marks the seven tasks that each policy selects from 12 separate calibration starts per task. On its selected tasks $\pi_{0.5}$ has 99 rescues and no disruption, and OFT-R has 88 rescues and three disruptions. The two lists share only tasks 0 and 2 under Spatial, Task.}{fig:ProTasks77}

\paragraph{Does the step need a new image?}
For both learned policies on the same 120 held-out starts across all tasks, we also run the step with the target located in the first image, without a new one (\cref{tab:vla61c}). In the 65 cases where the policy schedules the step, no step solves three, the first image 47 and the overhead image 52. Across the 240 policy and start combinations the overhead image adds 21 successes and removes 16, a net increase of 2.1 per 100 [$-$4.2, 8.4]. We credit the step as a whole, which joins our rule for the target, the move and the fresh start of the policy. A second run changes only the destination. On PRO, moving home with the same number of commands scores 17.80 points below the reach (\cref{app:second76}). In one Object task the first image places the target 15\,cm off on all five starts, so the new image can still matter. We made the comparison of losses after seeing the results.

\begin{briefresults}{\textbf{Most of the gain needs no new image.} Successes on 120 held-out starts per policy. The loss is between the two learned policies, per 100 requests, with 95\% intervals.}{tab:vla61c}
\begin{tabular*}{\linewidth}{@{\extracolsep{\fill}}lrrr@{}}
\toprule
& & \multicolumn{2}{c}{Target located in}\\\cmidrule(l){3-4}
& No step & First image & Overhead image\\\midrule
$\pi_{0.5}$ & 68 & 81 & 81\\
OpenVLA-OFT & 23 & 43 & 48\\
Both, of 240 & 91 & 124 & 129\\\midrule
Exchange loss & & 13.8 [6.1, 22.5] & 15.2 [7.3, 24.0]\\\bottomrule
\end{tabular*}
\end{briefresults}

\paragraph{Which mistakes does it correct?}
Task variants supply 12.8 of the 13.9 points lost between the learned policies. On these 14 tasks alone the loss is 24.6 [13.5, 35.5], and on the 13 Position tasks 2.4 [0.0, 7.1], where taking the step everywhere costs $\pi_{0.5}$ 12.4 [2.1, 23.9]. We made this split after seeing the results. Traces show why. We read 40 executions without the step on the Task variants of Spatial, two starts for each task and learned policy. In all 27 failures the gripper first closes nearer the bowl of the original task than the requested one. In all 13 successes it closes on the requested bowl. The step puts the gripper above the object that the command names.

\paragraph{Robustness.}
Resampling the calibration starts as well gives a loss between the learned policies of 6.1 to 21.8. Resampling the 14 scenes that these tasks share, instead of the tasks, gives 7.5 to 21.1. Leaving out any one task leaves at least 12.2. Repeating 60 starts twice changes 5.6\% of the outcomes of either learned policy without the step, and 21.1\% ($\pi_{0.5}$) and 14.4\% (OpenVLA-OFT) with it. Over all 486 test starts with new seeds, $\pi_{0.5}$ changes on 7.00\% without and 16.26\% with it (\cref{app:second76}). Geometry repeats exactly. With and without motion feedback, Geometry selects the same five tasks. The schedules coincide.

\paragraph{Predicting the loss from past starts.}
After seeing the results we scored every schedule with the calibration gains in \cref{eq:benefit}. \cref{tab:vla62} compares the losses with those on the held-out starts. The tasks are the same and the starts differ, so this tests whether 12 starts estimate the gains well enough, not transfer to new tasks. Schedules are chosen on the same starts that predict the loss, which favors a high prediction, and all six are slightly high. With a budget of seven tasks the thresholds are 0.58 for $\pi_{0.5}$ and 0.42 for OpenVLA-OFT on calibration starts, and 0.33 and 0.28 on held-out starts. These are point estimates.

\begin{briefresults}{\textbf{Twelve past starts per task predict the loss.} Successes lost per 100 requests, with 95\% intervals over tasks. An arrow points from the policy that supplies the schedule to the one that uses it.}{tab:vla62}
\begin{tabular*}{\linewidth}{@{\extracolsep{\fill}}lrr@{}}
\toprule
Exchange & Predicted & Held out\\\midrule
OpenVLA-OFT $\to\pi_{0.5}$ & 17.3 & 17.1 [6.0, 29.4]\\
$\pi_{0.5}\to$ OpenVLA-OFT & 11.4 & 10.7 [0.8, 22.6]\\\midrule
Geometry $\to\pi_{0.5}$ & 24.7 & 22.6 [10.5, 36.4]\\
Geometry $\to$ OpenVLA-OFT & 14.5 & 14.2 [3.3, 27.2]\\
OpenVLA-OFT $\to$ Geometry & 8.6 & 7.6 [$-$0.2, 18.7]\\
$\pi_{0.5}\to$ Geometry & 5.6 & 3.9 [$-$0.6, 11.9]\\\bottomrule
\end{tabular*}
\end{briefresults}

\paragraph{One schedule for both learned policies.}
We rank tasks by the sum of the two calibration gains and give the step to the first seven. No ties arose at the last place. Six of these tasks are in the schedule of $\pi_{0.5}$ and three in that of OpenVLA-OFT. On held-out starts the compromise loses 4.6 [0.3, 9.8] successes per 100 requests against separate schedules, 2.3 [$-$0.6, 7.4] for $\pi_{0.5}$ and 7.0 [$-$0.6, 16.3] for OpenVLA-OFT. The calibration starts predict 5.1. It beats an even spread by 10.5 [3.6, 18.4], against 15.1 [8.5, 22.4] for separate schedules. This analysis was made after seeing the results.

\paragraph{The same policy against itself.}
For each of 2,000 draws we split the 30 starts of every task into 12, 12 and 6. We fit one schedule on each of the first two parts and score both on the third. \cref{tab:vla62null} gives the results. The draws reuse the same executions, so the ranges describe the split and not new tasks.
\begin{table}[!htbp]\centering
\caption{\textbf{The loss separates policies, the exact condition alone does not.} Share of draws in which the conditions of \cref{thm:share} fail on the two samples, and loss per 100 requests with the central 95\% of draws.}\label{tab:vla62null}
\small
\begin{tabular*}{\linewidth}{@{\extracolsep{\fill}}llrr@{}}
\toprule
Schedule from & Used by & Conditions fail & Loss\\\midrule
$\pi_{0.5}$ & $\pi_{0.5}$ & 57\% & 0.0 [$-$2.2, 1.9]\\
OpenVLA-OFT & OpenVLA-OFT & 74\% & 0.0 [$-$1.9, 1.9]\\
OpenVLA-OFT & $\pi_{0.5}$ & 100\% & 16.5 [11.7, 20.7]\\
$\pi_{0.5}$ & OpenVLA-OFT & 100\% & 12.0 [8.0, 16.7]\\\bottomrule
\end{tabular*}
\end{table}

\paragraph{Other budgets and a simpler ranking.}
\cref{tab:vla62budget} repeats the main analysis for other budgets. $\pi_{0.5}$ has ten tasks with a positive calibration gain and OpenVLA-OFT 13, so larger budgets change nothing. Ranking tasks by failures without the step on the same calibration starts needs no run of the step. At seven tasks it is worth 5.7 [1.7, 10.1] over an even spread, against 15.1 [8.5, 22.4] for ranking by gain. The difference is 6.9 [1.4, 15.7] for $\pi_{0.5}$ and 11.9 [3.4, 21.7] for OpenVLA-OFT. Many tasks fail on all 12 starts, and ties share the remaining places equally.
\begin{table}[!htbp]\centering
\caption{\textbf{The loss holds across budgets.} Successes per 100 requests on held-out starts, averaged over the two learned policies, with 95\% intervals over tasks. The even spread here uses as many steps as each policy's own schedule. The compromise gives the step to the tasks with the largest summed calibration gain.}\label{tab:vla62budget}
\small
\begin{tabular*}{\linewidth}{@{\extracolsep{\fill}}lrrr@{}}
\toprule
Task cap & Loss from borrowing & Own over even spread & Loss from pooling\\\midrule
1 & 2.0 [0.0, 5.7] & 3.1 [$-$0.5, 8.2] & 0.3 [$-$4.6, 5.6]\\
3 & 7.0 [2.5, 12.4] & 8.1 [3.0, 14.2] & 2.0 [$-$5.7, 9.7]\\
5 & 11.7 [4.9, 19.4] & 12.8 [6.1, 20.5] & 3.7 [$-$1.5, 9.7]\\
7 & 13.9 [6.7, 21.6] & 15.1 [8.5, 22.4] & 4.6 [0.3, 9.8]\\
9 & 16.0 [8.5, 24.0] & 15.5 [9.6, 21.9] & 3.6 [0.5, 7.4]\\
11 & 16.6 [8.8, 24.8] & 14.9 [9.4, 20.8] & 2.5 [0.1, 5.6]\\
No cap & 14.8 [7.4, 23.0] & 14.3 [8.9, 20.1] & 2.7 [0.3, 5.9]\\\bottomrule
\end{tabular*}
\end{table}
The intervals here use new random draws and can differ by a few tenths from \cref{tab:vla61b}. We made all analyses of this and the previous paragraph after seeing the results.

\subsection{Which official starts had appeared before?}\label{app:proindex67}
We excluded 816 development trials seen before fixing the rules. Geometry ran on CPUs before either learned policy ran on the two NVIDIA A800 servers. We added the second server, with PCIe cards, driver 525 and a copied system library, after fixing the rules. Both servers returned identical simulator states on the 162 development resets we compared.

We matched the 600 PRO indices in \cref{app:camera61} by suite, task and official start index, ignoring split and outcome. The overlap covers 165 of 324 calibration indices and 240 of 486 test indices in the later study. The earlier study used environment seed 2026 and the later one used the start index. The state digests matched on 180 of 405 resets. No joint digest of RGB, depth, intrinsics and camera transform matched. This comparison cannot locate or quantify the differences. Geometry's outcomes agreed on 395 first-image and 399 overhead trials.

Removing all 405 indices left 159 calibration and 246 test starts per policy across all 27 tasks. We refitted by net success count as in the original analysis, with 1--12 calibration and 2--18 test starts per task. Across three policies the gain over even allocation was 8.96 [4.36, 14.06] per 100 and the exchange loss was 10.15 [5.81, 14.83]. A post hoc check restricted to the two learned policies gave a loss of 11.88 [5.50, 19.01]. A further post hoc ranking by net success rate gave losses of 10.87 [6.36, 15.62] and 12.05 [5.47, 18.98], respectively. We resampled tasks with the refitted schedules fixed. The index mapping is in \texttt{review-controls/inputs/pro\_q.csv}.

\section{Five learned policies and two steps on LIBERO-Plus}\label{app:five62}
\begin{figure}[!htbp]\centering
\includegraphics[width=\linewidth]{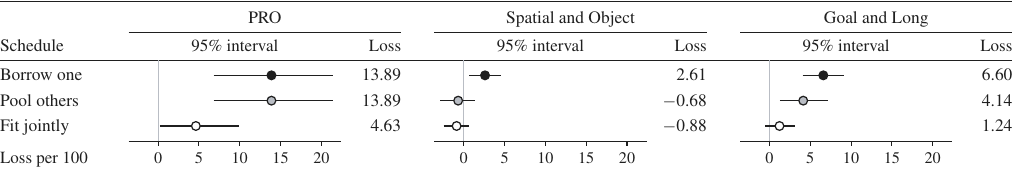}
\caption{\textbf{Fitting together reduces the cost of sharing.} Loss against separate Look schedules per 100. Spatial and Object use five policies at 330 or 420 commands. Borrow takes one other policy at random. Pool fits to all other policies. A joint fit includes the recipient. PRO has only one other policy. Bars give paired 95\% task intervals. The pooled and joint comparisons are retrospective (\cref{tab:legacy69,tab:shared67}).}\label{fig:five}
\end{figure}

We fixed the tasks, starts, steps, budget, analysis and decision criteria before the first counted run, and the criteria before the trial. \Cref{tab:set62,tab:pol62} list the settings. \Cref{tab:five} gives the five-policy scores and \cref{tab:shared67} compares the three Look studies in \cref{fig:five}.

\begin{table}[!htbp]\centering
\caption{\textbf{Settings of the five-policy study.}}\label{tab:set62}
\small
\begin{tabular}{@{}p{0.2\linewidth}p{0.75\linewidth}@{}}
\toprule
Tasks & Ten Spatial and ten Object tasks of LIBERO-Plus \citep{fei2025plus}\\
Changes & Robot start states and object layouts. The command never changes\\
Groups & 40, each task under each change\\
Starts per group & 18 official variants, drawn once by a seeded generator. Eight for calibration, ten held out\\
Episode limit & 330 steps on Spatial, 420 on Object, 1.5 times the usual 220 and 280. Every control step counts, including the correction\\
Steps & Look at the start. Restart after step 150 on Spatial or 190 on Object\\
Budget & At most ten of 40 groups, never a group without a positive count\\
Runs & Five policies, 720 starts, three branches, 10,800 in all. None is missing\\
Intervals & 10,000 resamples of the 20 tasks, both changes of a task together, schedules held fixed\\\bottomrule
\end{tabular}
\end{table}

\begin{table}[!htbp]\centering
\caption{\textbf{What each policy uses on LIBERO-Plus.} After ten settling commands, the simulator supplies scene and wrist RGB at $256\times256$ each. Side lengths in pixels refer to each policy's resize and padding or center crop. Commands give the maximum executed per call. Checks use original LIBERO starts.}\label{tab:pol62}
\small\setlength{\tabcolsep}{3pt}
\begin{tabular*}{\linewidth}{@{\extracolsep{\fill}}lllllr@{}}
\toprule
Policy & RGB used & Processing & Robot state & Commands & Check\\\midrule
$\pi_{0.5}$ & Scene and wrist & Resize with padding, 224 & Pose and gripper & 5 relative & Connection\\
OFT-R & Scene only & Center crop, 224 & None & 8 relative & Connection\\
OFT-S & Scene and wrist & Center crop, 224 & Pose and gripper & 8 relative & 60/60\\
X-VLA & Scene and wrist & Resize with padding, 224 & Pose & 30 absolute & 59/60\\
SmolVLA & Scene and wrist & Resize with padding, 512 & Pose and gripper & 10 relative & 55/60\\
\bottomrule
\end{tabular*}
\end{table}

\begin{table}[!htbp]\centering
\caption{\textbf{Success under each schedule.} Successes per 100 requests on 400 held-out starts per policy. Borrowed averages the schedules of the other four policies, used one at a time. Pooled is one schedule from their summed past gains.}\label{tab:five}
\small\setlength{\tabcolsep}{4pt}
\begin{tabular*}{\linewidth}{@{\extracolsep{\fill}}lrrrrrrrrr@{}}
\toprule
& & \multicolumn{4}{c}{Look} & \multicolumn{4}{c}{Restart}\\\cmidrule(lr){3-6}\cmidrule(l){7-10}
Policy & Never & Own & Borrowed & Pooled & Always & Own & Borrowed & Pooled & Always\\\midrule
$\pi_{0.5}$ & 81.3 & 89.5 & 88.4 & 90.6 & 88.5 & 87.2 & 85.6 & 87.0 & 88.8\\
OpenVLA-OFT & 52.3 & 70.5 & 66.5 & 70.3 & 68.3 & 67.6 & 63.0 & 66.1 & 78.5\\
OFT-S & 55.0 & 75.4 & 68.3 & 75.4 & 69.3 & 72.0 & 65.3 & 69.3 & 82.0\\
X-VLA & 83.0 & 83.5 & 84.7 & 84.8 & 77.8 & 83.5 & 82.7 & 83.0 & 82.3\\
SmolVLA & 69.3 & 73.0 & 71.0 & 74.3 & 54.5 & 72.1 & 71.5 & 72.2 & 74.0\\\bottomrule
\end{tabular*}
\end{table}

\paragraph{What stays fixed.}
The two Plus studies run at 20 simulator commands per second. Within a start, the recipient keeps its checkpoint, image processing, normalization, base instruction and queue length across branches. A restart discards pending actions. The visual correction script uses separate RGB-D images. Its motion changes what the policy sees at handoff. Borrowing changes only which recorded branch we score for that recipient.

\paragraph{What differs across policies.}
The two RLinf policies also appear in PRO. $\pi_{0.5}$ uses its checkpoint statistics. OFT-R uses the LIBERO-130 action statistics. The original OFT-S release uses suite-specific statistics for its eight-dimensional state and actions. Across Goal and Long, the two implementations of its lookup agree on all 20 instructions. In LeRobot, X-VLA \citep{xvla25} keeps the raw wrist orientation and uses unnormalized pose. SmolVLA \citep{smol25} rotates the wrist image by $180^\circ$ and standardizes the state. We checked ten original starts per RLinf policy and 30 per suite on Spatial and Object for each other policy. The comparison measures the cost of changing policy systems. It cannot isolate an architecture effect.

\begin{table}[!htbp]\centering
\caption{\textbf{Frozen checkpoints.} The last column gives the first 12 characters of each model repository revision. The OFT-S release explicitly includes Spatial, Object, Goal and Long in its training mix.}\label{tab:revisions65}
\small
\begin{tabular*}{\linewidth}{@{\extracolsep{\fill}}llr@{}}
\toprule
Policy & Repository & Revision\\\midrule
$\pi_{0.5}$ & \href{https://huggingface.co/RLinf/RLinf-Pi05-LIBERO-130-fullshot-SFT/tree/6222623f635769bfc73c9472e29fab9b7fd8e027}{\texttt{RLinf/RLinf-Pi05-LIBERO-130-fullshot-SFT}} & \texttt{6222623f6357}\\
OFT-R & \href{https://huggingface.co/RLinf/RLinf-OpenVLAOFT-LIBERO-130/tree/473954241c8148bc9a1bf9ed547a74523e4a7d41}{\texttt{RLinf/RLinf-OpenVLAOFT-LIBERO-130}} & \texttt{473954241c81}\\
OFT-S & \href{https://huggingface.co/moojink/openvla-7b-oft-finetuned-libero-spatial-object-goal-10/tree/638918f3d1c2e43a39a8a20772bdb8b91835e4b7}{\texttt{moojink/openvla-7b-oft-finetuned-libero-spatial-object-goal-10}} & \texttt{638918f3d1c2}\\
X-VLA & \href{https://huggingface.co/lerobot/xvla-libero/tree/8e6aeef01f634f5d3b5be4340328f19cc2c25a65}{\texttt{lerobot/xvla-libero}} & \texttt{8e6aeef01f63}\\
SmolVLA & \href{https://huggingface.co/lerobot/smolvla_libero/tree/1611e7bf8e0769ca05e39c7604fdee32a96dd82d}{\texttt{lerobot/smolvla\_libero}} & \texttt{1611e7bf8e07}\\
\bottomrule
\end{tabular*}
\end{table}

\paragraph{Tasks and starts.}
In the released code the command of such a variant is read from its file name and carries the suffix of the variant. We send every policy the command of the original task instead.

\paragraph{The two steps.}
\cref{app:episode63} gives both procedures. Restart acts only if the policy has yet to succeed at the scheduled step. The renderer does not repeat images exactly, so two runs from one start can drift apart. The restart branch therefore replays the recorded commands of the run without a step until the restart, and both branches are the same run until then. Look cannot be protected in this way, and its rescued and broken counts include some rerun noise. As a guide to its size, we repeated 40 trial starts per policy without a step and with new random seeds for the policy, and 15 of 200 outcomes changed. The Look procedure finds the target within 3\,cm on 673 of 720 starts. In both milk groups it almost always takes the orange juice for the milk. We knew this from development starts and kept the groups.

\paragraph{Schedules, scores and criteria.}
A policy ranks groups by rescued minus broken calibration starts. We select at most ten groups with positive gains. Groups tied at the cutoff share the remaining probability mass equally. Value and loss are defined as in \cref{app:vla61}, averaged over five policies and 20 ordered pairs. Intervals resample the 20 tasks 10,000 times, with both changes of a task kept together and the schedules held fixed. The loss counts as shown for a step when the 95\% intervals of value and loss lie above zero, and for one step alone the 97.5\% intervals had to do so. Both steps also meet the stricter rule, with losses of 2.6 [0.4, 4.9] and 2.9 [0.7, 5.1].

\paragraph{Trial.}
We first ran 720 executions on 48 development starts. The study was to go on if at least three policies solved 20 to 85\% of the starts without a step and gained at least five rescues from one of the steps. Four did. X-VLA solved 88\% and did not. It stays in all averages, as fixed in advance. All 10,800 counted executions finished at the first attempt.

\begin{table}[!htbp]\centering
\caption{\textbf{What the two steps do on 400 held-out starts per policy.} Rescued and broken count starts whose outcome the step changes.}\label{tab:five62a}
\small
\begin{tabular*}{\linewidth}{@{\extracolsep{\fill}}lrrrrrrr@{}}
\toprule
& & \multicolumn{3}{c}{Look} & \multicolumn{3}{c}{Restart}\\\cmidrule(lr){3-5}\cmidrule(l){6-8}
Policy & Never & Always & Rescued & Broken & Always & Rescued & Broken\\\midrule
$\pi_{0.5}$ & 325 & 354 & 64 & 35 & 355 & 41 & 11\\
OpenVLA-OFT & 209 & 273 & 134 & 70 & 314 & 110 & 5\\
OFT-S & 220 & 277 & 129 & 72 & 328 & 115 & 7\\
X-VLA & 332 & 311 & 21 & 42 & 329 & 10 & 13\\
SmolVLA & 277 & 218 & 47 & 106 & 296 & 31 & 12\\\bottomrule
\end{tabular*}
\end{table}

\begin{table}[!htbp]\centering
\caption{\textbf{Value and loss for each policy.} Successes per 100 requests on held-out starts with 95\% intervals over tasks. As user averages the loss of a policy under the schedules of the other four. As source averages the loss that its schedule causes to the other four.}\label{tab:five62b}
\small
\begin{tabular*}{\linewidth}{@{\extracolsep{\fill}}llrrr@{}}
\toprule
Step & Policy & Value of own schedule & Loss as user & Loss as source\\\midrule
Look & $\pi_{0.5}$ & 6.4 [3.2, 10.0] & 1.1 [$-$1.7, 3.7] & 2.9 [$-$0.7, 7.1]\\
 & OpenVLA-OFT & 14.3 [6.7, 22.2] & 4.0 [$-$2.9, 10.9] & 0.7 [$-$2.1, 3.7]\\
 & OFT-S & 16.8 [11.4, 22.3] & 7.1 [2.0, 12.3] & $-$0.7 [$-$2.8, 1.6]\\
 & X-VLA & 1.8 [$-$0.9, 4.7] & $-$1.2 [$-$3.7, 1.4] & 8.2 [1.6, 14.8]\\
 & SmolVLA & 7.4 [3.7, 11.8] & 2.0 [$-$1.5, 6.2] & 2.0 [$-$1.4, 5.4]\\
 & All & 9.4 [6.6, 12.1] & \multicolumn{2}{c}{2.6 [0.7, 4.6]}\\\midrule
Restart & $\pi_{0.5}$ & 4.1 [1.1, 7.6] & 1.6 [$-$0.2, 3.6] & 2.0 [$-$1.0, 5.1]\\
 & OpenVLA-OFT & 8.8 [2.6, 15.2] & 4.6 [$-$0.5, 9.9] & 0.2 [$-$2.3, 2.5]\\
 & OFT-S & 10.3 [3.1, 17.3] & 6.7 [$-$0.7, 14.3] & 0.4 [$-$1.6, 2.5]\\
 & X-VLA & 0.7 [$-$0.2, 1.8] & 0.8 [$-$0.5, 2.0] & 8.2 [3.1, 13.5]\\
 & SmolVLA & 1.7 [$-$0.6, 4.5] & 0.6 [$-$1.4, 2.5] & 3.5 [$-$0.8, 7.9]\\
 & All & 5.1 [2.3, 8.1] & \multicolumn{2}{c}{2.9 [0.9, 4.8]}\\\bottomrule
\end{tabular*}
\end{table}

\begin{table}[!htbp]\centering
\caption{\textbf{Where the loss holds and what avoids it.} Successes per 100 requests on held-out starts with 95\% intervals over tasks. A negative loss means that the alternative does better than the own schedule.}\label{tab:five62c}
\small
\begin{tabular*}{\linewidth}{@{\extracolsep{\fill}}lrr@{}}
\toprule
Loss from a borrowed schedule & Look & Restart\\\midrule
All 20 exchanges & 2.6 [0.7, 4.6] & 2.9 [0.9, 4.8]\\
Without X-VLA, 12 exchanges & 2.0 [0.1, 3.9] & 1.8 [$-$0.1, 3.8]\\
Different sources of weights, 18 & 2.7 [0.6, 4.7] & 3.1 [1.1, 5.1]\\
Robot start states & 4.9 [1.3, 8.7] & 5.8 [2.2, 9.5]\\
Object layouts & 0.3 [$-$0.7, 1.4] & $-$0.1 [$-$0.7, 0.4]\\
Spatial tasks & 2.0 [0.1, 4.4] & 0.6 [$-$1.2, 2.6]\\
Object tasks & 3.2 [$-$0.3, 6.5] & 5.1 [2.1, 7.8]\\
Usual limits of 220 and 280 steps & 2.6 [0.9, 4.4] & $-$0.1 [$-$0.4, 0.2]\\
At most 5 groups & 1.4 [$-$0.5, 3.3] & 1.4 [$-$0.2, 2.9]\\
At most 15 groups & 4.2 [2.4, 5.9] & 4.3 [2.6, 5.9]\\
At most 20 groups & 4.6 [2.8, 6.4] & 5.1 [3.7, 6.6]\\
Every group with a positive gain & 4.6 [2.8, 6.4] & 5.3 [3.9, 6.7]\\
\midrule
Loss against the own schedule\\\midrule
One schedule from all five policies & $-$0.9 [$-$2.5, 0.7] & 0.4 [$-$1.6, 2.4]\\
One schedule from the other four & $-$0.7 [$-$2.9, 1.4] & 1.0 [$-$1.2, 3.4]\\
Ranking by own failures & 3.8 [2.3, 5.3] & 1.3 [$-$0.8, 3.5]\\
Same policy, calibration starts redrawn & 0.5 [$-$0.2, 1.4] & 0.4 [$-$0.2, 1.0]\\\bottomrule
\end{tabular*}
\end{table}

\begin{table}[!htbp]\centering
\caption{\textbf{All 20 exchanges.} Each row gives a recipient's loss per 100 when it uses the schedule of the column policy. A negative entry favors borrowing. Bold marks a 95\% interval excluding zero, without adjusting for multiple comparisons.}\label{tab:pairs63}
\small\setlength{\tabcolsep}{3pt}
\begin{tabular*}{\linewidth}{@{\extracolsep{\fill}}lrrrrrrrrrr@{}}
\toprule
& \multicolumn{5}{c}{Look, schedule of} & \multicolumn{5}{c}{Restart, schedule of}\\\cmidrule(lr){2-6}\cmidrule(l){7-11}
Recipient & $\pi_{0.5}$ & OFT & OFT-S & X-VLA & Smol & $\pi_{0.5}$ & OFT & OFT-S & X-VLA & Smol\\\midrule
$\pi_{0.5}$ & \na & 0.0 & $-$0.5 & 4.5 & 0.4 & \na & $-$1.5 & 1.0 & \textbf{4.5} & 2.5\\
OpenVLA-OFT & 4.3 & \na & $-$0.5 & 8.8 & 3.5 & 3.1 & \na & $-$0.9 & \textbf{12.4} & 4.0\\
OFT-S & 5.8 & 3.6 & \na & \textbf{13.9} & 5.2 & 5.1 & 1.9 & \na & \textbf{14.0} & 5.8\\
X-VLA & \textbf{$-$1.7} & $-$0.8 & $-$1.1 & \na & $-$1.2 & 0.5 & 0.4 & 0.8 & \na & \textbf{1.5}\\
SmolVLA & 3.4 & $-$0.3 & $-$0.6 & 5.5 & \na & $-$0.6 & 0.0 & 0.9 & 2.1 & \na\\
\bottomrule
\end{tabular*}
\end{table}

\begin{table}[!htbp]\centering
\caption{\textbf{Cost and the usual limits.} Episode counts all actions to success or the extended limit. Step counts actions in the correction, conditional on firing. Reached gives the fraction that restart. Right, successes on 400 held-out starts when only the first 220 or 280 steps count.}\label{tab:cost63}
\small\setlength{\tabcolsep}{4pt}
\begin{tabular*}{\linewidth}{@{\extracolsep{\fill}}lrrrrrrrrr@{}}
\toprule
& None & \multicolumn{2}{c}{Look} & \multicolumn{3}{c}{Restart} & \multicolumn{3}{c}{Success at the usual limit}\\\cmidrule(lr){3-4}\cmidrule(lr){5-7}\cmidrule(l){8-10}
Policy & Episode & Episode & Step & Episode & Step & Reached & None & Look & Restart\\\midrule
$\pi_{0.5}$ & 181.4 & 179.3 & 51.4 & 182.8 & 48.5 & 29.3\% & 313 & 337 & 301\\
OpenVLA-OFT & 246.7 & 217.6 & 51.4 & 238.0 & 56.3 & 51.0\% & 204 & 269 & 201\\
OFT-S & 240.3 & 214.4 & 51.4 & 230.1 & 49.5 & 49.0\% & 216 & 267 & 212\\
X-VLA & 173.7 & 201.8 & 51.4 & 179.1 & 45.3 & 23.0\% & 327 & 303 & 312\\
SmolVLA & 210.2 & 259.8 & 51.4 & 212.5 & 48.6 & 40.0\% & 267 & 207 & 256\\
\bottomrule
\end{tabular*}
\end{table}

\wideplate{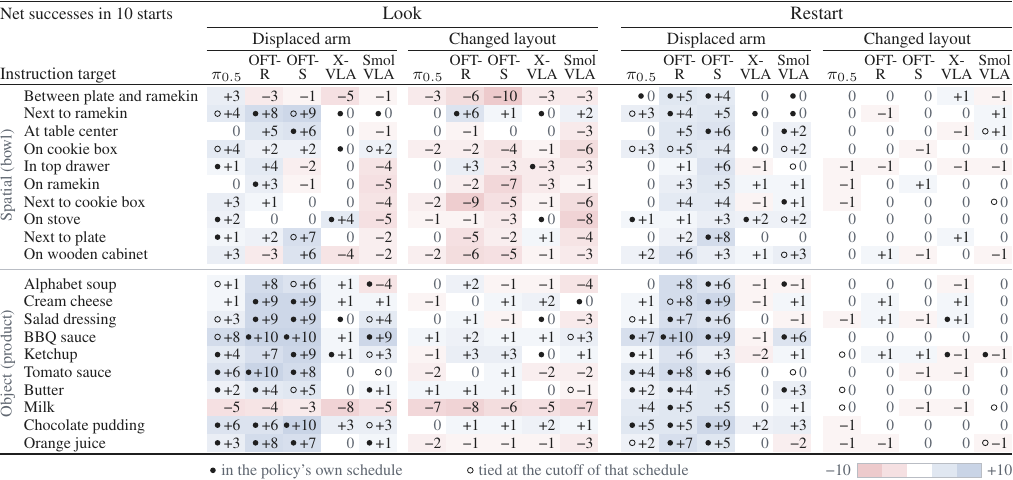}{\textbf{What each step adds in each group.} Successes with the step minus successes without it on ten held-out starts, for five policies, two steps and 40 groups. The groups are the ten Spatial and ten Object tasks, each with displaced arms and with changed layouts. Filled marks show selection and open marks a tie at the cutoff.}{fig:gains63}

\paragraph{Reading the result.}
\cref{fig:gains63,tab:five62a} show what each step does, and \cref{tab:five62b,tab:five62c} the value and the loss of the schedules. By the fixed criteria the loss from a borrowed schedule holds for both steps. It is small, and three facts limit it. X-VLA, a policy near its ceiling, supplies the most harmful schedules. The loss comes from displaced arms and not from changed layouts. \cref{tab:cost63} gives the cost of each step. For Restart the value nearly vanishes and no loss is seen at the usual limits. Within 220 and 280 steps, restarting lowers the successes of all five policies, for example from 313 to 301 for $\pi_{0.5}$. Across all five policies, 304 of the 307 rescues occur after the usual limit. With the longer limit, restarting everywhere beats the policies' own ten groups by 4.6 [2.7, 6.5]. Drawing the past starts again, for all five policies, gives 95\% intervals for the loss of 0.8 to 5.0 for Look and 1.1 to 4.8 for Restart. Redrawing them for one policy costs it 0.5 and 0.4 against its own schedule.

\paragraph{How much the needs overlap.}
A borrowed schedule beats an even spread by 6.7 [4.6, 9.0] for Look and 2.2 [0.5, 4.2] for Restart. $\pi_{0.5}$ and OpenVLA-OFT lost 13.9 on the tasks of \cref{app:vla61}. Here they lose 2.2 [$-$0.8, 5.6] with Look and 0.8 [$-$1.2, 2.6] with Restart. X-VLA is the only source whose loss has an interval above zero. With schedules fitted inside one of the two changes, no loss does. OpenVLA-OFT and OFT-S are releases of the same model, so the five policies are not independent.

\paragraph{Schedule sizes.}
All five policies fill their ten places for Look, so the loss there comes from where the steps go. For Restart X-VLA has only five groups with a positive count and the others fill ten. If its five empty places are shared among the groups with a count of zero, its loss as a source falls from 8.2 to 6.2 [1.3, 11.4] and the average over all exchanges from 2.9 to 2.4 [0.5, 4.4]. We made this comparison after seeing the results.

\paragraph{Pooled schedules.}\label{app:pool64}

The complete matrix in \cref{fig:matrix71} gives each directed exchange behind \cref{fig:five}.

\wideplate{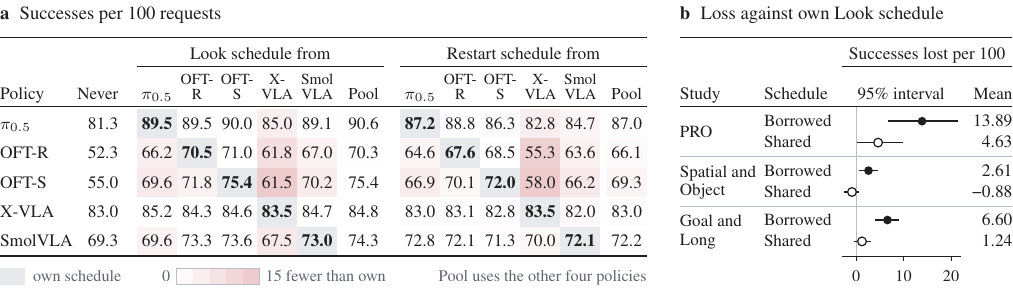}{\textbf{The full schedule exchange.} \textbf{a}, Scores per 100 on Spatial and Object at 330 or 420 steps. Rows receive schedules from columns. \textbf{b}, Loss against separate Look schedules for two, five and four policies, from top to bottom. Borrowed averages over the other policies' schedules. Shared fits one to all policies including the recipient (post hoc). Runs use 330/420 steps for Spatial and Object and the usual limits elsewhere (\cref{tab:shared67}).}{fig:matrix71}

A pooled schedule ranks groups by the summed calibration gains of several policies. Built from all five it is worth 10.2 [7.0, 13.6] over an even spread for Look and 4.7 [1.5, 8.2] for Restart. Built from the other four it is worth 10.0 [6.8, 13.4] and 4.1 [0.9, 7.6]. The intervals against the own schedule reach a loss of 1.4 and 3.4, so a small loss is possible.

Pooling the other four policies uses four times as many calibration runs as one source. To match the cost we sample two of eight calibration starts per group without replacement for each source independently. This uses eight paired runs per group across four sources. A start can recur across sources. We reconstruct the schedule on each of 400 draws, average the paired gains, then resample the 20 tasks 10,000 times, keeping the two perturbations together. The gain over borrowing is 1.95 [0.72, 3.38] for Look and 1.65 [0.78, 2.58] for Restart. As a sensitivity check, we partition the eight starts among the four sources so that each physical start appears once. The corresponding gains are 2.12 [0.86, 3.61] and 1.63 [0.77, 2.56].

A pool without policies from the same maker or of the same model as the user loses 0.4 [$-$1.8, 2.8] and 2.3 [$-$0.7, 5.4] against the own schedule. Without X-VLA among the policies the pool beats borrowing by 2.6 [1.0, 4.3] and 1.0 [$-$0.9, 2.9]. The evidence for pooling is therefore stronger for Look than for Restart. The comparison of the four-policy pool with the own schedule was planned without a criterion. We made the others after seeing the results.

\paragraph{Predicting the loss.}
The past gains order the 20 exchanges well, with a rank correlation of 0.81 with the held-out losses for Look and 0.76 for Restart. They overstate the size by about a factor of two, 5.4 against 2.6 and 4.7 against 2.9, because the schedules are chosen on the same starts. The 20 exchanges share policies and starts, so we give no test.

\subsection{Which checkpoints contribute to the loss?}\label{app:checkpoint65}
We repeated the exchange calculation after omitting each checkpoint and after omitting both OpenVLA-OFT variants together (\cref{tab:checkpoint65}). We chose these checks after seeing the aggregate results. We keep the starts, the rule for choosing up to ten groups and the equal weights of ordered pairs. At each step limit we estimate gains and select schedules anew from the calibration starts. In 10,000 draws we resample the 20 tasks together with both changes and keep the schedules fixed. Intervals describe variation across tasks for the retained policies. They do not quantify variation over possible checkpoints. The seven subsets overlap and the intervals are unadjusted.

\begin{table}[!htbp]\centering
\caption{\textbf{Loss from borrowing after omitting checkpoints.} Entries give successes per 100 requests with 95\% task intervals. An exchange is an ordered pair of distinct checkpoints. The first row uses all five. All rows use the same 400 test starts.}\label{tab:checkpoint65}
\small
\begin{tabular*}{\linewidth}{@{\extracolsep{\fill}}lcrrrr@{}}
\toprule
&&\multicolumn{2}{c}{Usual limit}&\multicolumn{2}{c}{$1.5\times$ limit}\\
\cmidrule(lr){3-4}\cmidrule(lr){5-6}
Omitted & Pairs & Look & Restart & Look & Restart\\\midrule
None & 20 & 2.65 [0.89, 4.39] & $-$0.08 [$-$0.36, 0.16] & 2.61 [0.66, 4.58] & 2.86 [0.92, 4.83]\\
OFT-R & 12 & 3.01 [1.11, 4.85] & $-$0.06 [$-$0.44, 0.25] & 2.79 [0.57, 5.02] & 3.17 [0.98, 5.32]\\
OFT-S & 12 & 2.14 [0.08, 4.14] & $-$0.10 [$-$0.44, 0.13] & 2.20 [$-$0.15, 4.53] & 2.39 [0.59, 4.27]\\
$\pi_{0.5}$ & 12 & 2.94 [0.79, 5.05] & $-$0.21 [$-$0.63, 0.04] & 2.99 [0.50, 5.47] & 3.57 [1.15, 6.05]\\
SmolVLA & 12 & 2.91 [0.99, 4.94] & 0.15 [$-$0.06, 0.40] & 3.02 [1.00, 5.05] & 3.42 [1.32, 5.50]\\
X-VLA & 12 & 2.23 [0.13, 4.18] & $-$0.15 [$-$0.48, 0.17] & 2.02 [0.11, 3.93] & 1.77 [$-$0.13, 3.84]\\
Both OFTs & 6 & 1.83 [$-$0.14, 4.01] & $-$0.08 [$-$0.58, 0.29] & 1.82 [$-$0.49, 4.56] & 1.74 [0.41, 3.29]\\
\bottomrule
\end{tabular*}
\end{table}

At the usual limit the Look loss stays positive after each single omission. The interval includes zero when both OFT checkpoints are omitted. This comparison changes the mix of policies and reduces the number of exchanges from 20 to six. It cannot isolate the effect of architecture.

\section{Four architectures on Goal and Long}\label{app:families65}
\begin{table}[!htbp]\centering
\caption{\textbf{Reusing records on Goal and Long.} Peers counts other policies. Runs and images count new calibration trials and extra views per recipient. Test views sum over 1,580 cases. Scores weight 40 groups equally. Matched is the loss against Own at equal expected views within each pair.}\label{tab:own65}
\small\setlength{\tabcolsep}{4pt}
\begin{tabular*}{\linewidth}{@{\extracolsep{\fill}}lrrrrrr@{}}
\toprule
& & \multicolumn{2}{c}{Calibration} & \multicolumn{3}{c}{Test}\\
\cmidrule(lr){3-4}\cmidrule(l){5-7}
Rule & Peers & Runs & Images & Views & Score & Matched\\\midrule
Direct & 0 & 0 & 0 & 0 & 61.19 & \na\\
Borrowed & 1 & 0 & 0 & 384 & 63.32 & 6.42\\
Best donor & 3 & 0 & 0 & 383 & 64.56 & 4.98\\
Pool peers & 3 & 0 & 0 & 392 & 65.78 & 4.20\\\midrule
Front & 0 & 160 & 0 & 0 & 69.05 & \na\\
Pick & 3 & 640 & 315 & 392 & 68.50 & 1.48\\
Shared & 3 & 640 & 315 & 392 & 68.69 & 1.33\\
Own & 0 & 640 & 315 & 384 & 69.93 & 0.00\\
\bottomrule
\end{tabular*}
\end{table}

\paragraph{What was held out.}
The earlier paired study used Spatial and Object. We fixed the families, starts, corrections and primary comparison before the counted runs on Goal and Long. We used one frozen checkpoint each from $\pi_{0.5}$, OFT-S, X-VLA and SmolVLA. OFT-S training included all four task families (\cref{tab:revisions65}). A different controller had already run on all 715 variants with a different environment seed. The main comparison holds out starts within known groups. \Cref{app:transfer65} separately withholds calibration outcomes from both target families.

\paragraph{Starts.}
We take all ten tasks from each family and cross them with changes to the arm start and object layout. In suite, task and change order, we sample from the sorted official variant identifiers without replacement (Python \texttt{Random}, seed 2026122765). We reserve four variants for checking the interfaces. The original OFT-S adapter lacked the normalization lookup for these two families. Before the counted runs we linked the adapter to the suite statistics in the checkpoint. We exclude every setup attempt. These comprise 34 initial attempts on the visual branches and a complete check of all 16 combinations on each of the four reserved starts. One layout group, placing soup and cream cheese in a basket, has only 13 variants. Its eight calibration starts leave five tests. All other groups have eight calibration and ten test starts. The environment seed is the variant identifier within a suite. We use the base command and the same policy seed across branches of a start. For the policy, the simulator supplies a scene image and a wrist image of $256{\times}256$ pixels after ten settling commands.

\paragraph{Four branches.}
The control runs the policy directly. Front and Look both start from calibrated front RGB-D at $384{\times}384$ pixels and move the open hand aside. Front projects this first observation onto a $768{\times}512$ overhead grid with a two-pixel fill. For Look we enable an extra simulated RGB-D camera 1.08\,m above the table. Its depth and pose come from the simulator. It observes the scene at the same grid resolution after the hand moves. These interventions extend the usual sensor interface. Each visual branch runs the same target selector and aims the hand 10\,cm above its estimate. When detection fails, the hand attempts to return to its initial position. If a move stalls, the policy proceeds from the pose reached. Replacing Front with Look changes the viewpoint, the time of observation and the projection error. It can change the motion that follows.

\paragraph{Task knowledge.}
The scheduler reads the task and the type of change from the evaluation manifest. The policy receives the base instruction. The visual routine uses the calibrated input to choose a target and moves the arm before handing control to the policy. The learned policy itself never receives the overhead image.

\paragraph{Matched starts and rendered images.}
For every Goal and Long test pair, Direct and Look share the reset state, scene, seeds and instruction. The initial scene and wrist RGB digests agree in 808 of 1,580 pairs. A digest difference does not measure its visual size. Keeping the same schedules and full denominators, the 808 matches contribute 3.27 points [1.55, 5.30] of the 6.60 loss. The other 772 contribute 3.33 [1.23, 5.64]. These are additive contributions, not success rates on two subsets. Twenty of the 160 policy and group cells contain no matching pair. Dropping unmatched records would change the comparison.
We extend the geometric program in \cref{lst:target} to choose the first manipulation named by the instruction. The program recognizes handles, the stove knob, packaged goods, bowls, plates, bottles, books, mugs and moka pots. For a command to turn on the stove and place a pot on it, the target is the knob. The program uses calibrated images, the instruction and proprioception. It has no access to simulator labels, object poses or success flags for choosing a target.

\paragraph{Restart.}
The fourth branch replays the control commands in the simulator until success or the gate at step 200 on Goal and 350 on Long. If the task remains unsolved, the controller opens the gripper and tries to return the hand to the nominal pose computed by forward kinematics. Unless the task ends during this move, the policy resumes from the pose reached with a fresh history and the next call index. We keep starts that finish before the gate. All motions count toward the limit of 300 or 520 steps. We continue to 450 or 780 to score both limits from one execution.

\paragraph{Primary comparison.}
For each checkpoint, we ranked the 40 groups by rescues minus new failures under Look relative to direct control on eight calibration starts. We allocated up to ten places to positive gains. If $k$ places remain for $r$ tied groups, drawing $k$ without replacement gives each group probability $k/r$ and respects the cap in every draw. We score this distribution exactly. We count individual rescues and failures before weighting. We average the test loss over groups, giving the five-start group full weight, then over the 12 ordered exchanges. The primary endpoint uses the usual limit. Each row in \cref{tab:cross65} has its own calibration. The 95\% percentile intervals resample 20 tasks 10,000 times using PCG64 with seed 20261227. Each draw keeps both changes, all checkpoints and all branches of a task together and holds assignments fixed. Restart also had a separate protocol. Other contrasts are descriptive.

\begin{figure}[tbp]\centering
\includegraphics[width=\linewidth]{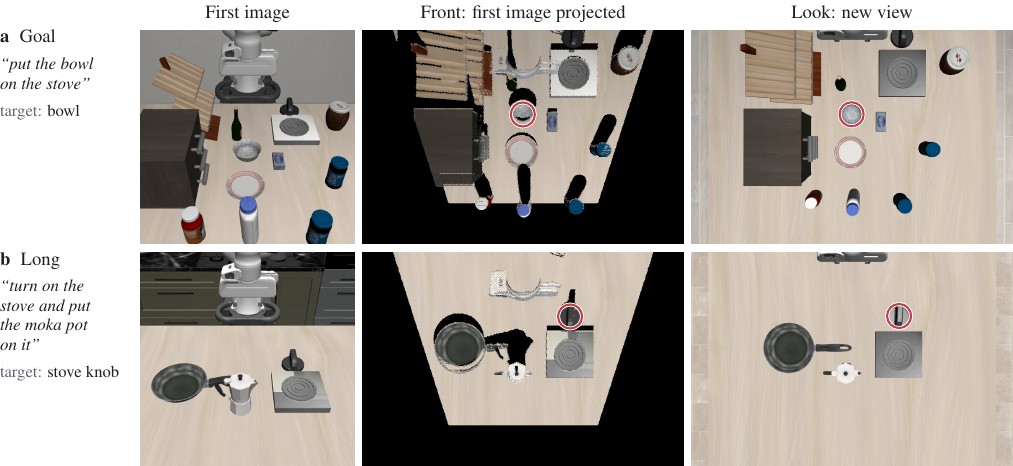}
\caption{\textbf{The front image can locate the same target.} Front projects the initial depth image into an overhead view. Black regions have no projected data. Look moves the hand aside and acquires a fresh view. Circles mark the predicted targets.}\label{fig:sensing65}
\end{figure}

\begin{table}[!htbp]\centering
\caption{\textbf{What changes in 1,580 test cases?} Each row compares a step to direct control except Look vs.\ Front, which replaces the projected image by a new view. Fix and Break count individual cases when all receive the step. All, Own and Donor give gains per 100 with equal weight per group. Loss is Own minus Donor, with a 95\% interval over tasks.}\label{tab:cross65}
\small
\begin{tabular*}{\linewidth}{@{\extracolsep{\fill}}llrrrrrr@{}}
\toprule
Limit & Correction & Fix & Break & All & Own & Donor & Loss\\\midrule
Usual & Look & 237 & 320 & $-$5.13 & 8.74 & 2.13 & 6.60 [4.06, 9.12]\\
 & Front & 228 & 375 & $-$9.50 & 7.76 & 2.22 & 5.54 [3.03, 8.06]\\
 & Look vs.\ Front & 156 & 92 & 4.38 & 5.07 & 3.76 & 1.31 [0.07, 2.54]\\
 & Restart & 18 & 65 & $-$3.06 & 0.62 & 0.31 & 0.31 [$-$0.15, 0.98]\\
\midrule
$1.5\times$ & Look & 237 & 305 & $-$4.19 & 8.88 & 2.33 & 6.55 [4.14, 8.94]\\
 & Front & 228 & 363 & $-$8.75 & 8.07 & 2.20 & 5.88 [3.65, 8.13]\\
 & Look vs.\ Front & 160 & 93 & 4.56 & 4.97 & 3.36 & 1.61 [0.01, 3.35]\\
 & Restart & 146 & 55 & 5.69 & 4.71 & 2.75 & 1.96 [0.84, 3.09]\\
\bottomrule
\end{tabular*}
\end{table}

\begin{table}[!htbp]\centering
\caption{\textbf{Loss by suite and checkpoint subset.} The top two rows keep all four checkpoints and split the 40 groups by suite. Each remaining row averages over the six directed exchanges left after removing one checkpoint. Intervals resample whole tasks within the displayed set.}\label{tab:sensitivity65}
\small
\begin{tabular*}{\linewidth}{@{\extracolsep{\fill}}lrrrr@{}}
\toprule
Subset & Look & Restart & Look $1.5\times$ & Restart $1.5\times$\\\midrule
Goal & 8.1 [4.7, 11.2] & $-$0.2 [$-$0.5, 0.0] & 7.8 [4.7, 10.6] & 3.1 [1.6, 4.7]\\
Long & 5.1 [1.5, 9.0] & 0.8 [0.1, 2.0] & 5.3 [1.9, 9.2] & 0.8 [$-$0.5, 2.0]\\
\midrule
Omit $\pi_{0.5}$ & 7.9 [4.6, 11.2] & 0.4 [$-$0.3, 1.2] & 7.7 [4.4, 11.0] & 1.9 [0.5, 3.6]\\
Omit OFT-S & 5.0 [2.2, 8.0] & 0.5 [0.0, 1.1] & 5.2 [2.6, 8.0] & 1.3 [0.1, 2.6]\\
Omit X-VLA & 6.8 [3.8, 10.0] & 0.2 [$-$0.3, 1.0] & 6.6 [3.8, 9.5] & 2.4 [0.9, 3.9]\\
Omit SmolVLA & 6.7 [4.0, 9.4] & 0.2 [$-$0.3, 0.9] & 6.7 [4.3, 9.1] & 2.2 [0.7, 3.8]\\
\bottomrule
\end{tabular*}
\end{table}

\paragraph{Where the difference comes from.}
Direct, Front and Look solved 968, 821 and 885 of the 1,580 test cases. Replacing the projection by a new view rescued 156 cases and broke 92. With equal weight per group, this change on every start gained 4.38 per 100 [$-$1.31, 11.00]. The losses in \cref{tab:cross65} use separate calibrations and need not add up.

The largest loss for a recipient in \cref{tab:recipients69} is 14.5 for OFT-S. As a donor, OFT-S costs the other three policies only 1.9 on average. The reverse exchange need not have the same cost. Across the two changes the mean loss is 11.0 (6.3 to 15.9) for arm starts and 2.2 ($-$0.1 to 5.0) for layouts. Both families contribute to the overall difference (\cref{tab:sensitivity65}).

\subsection{The cost of sharing across three studies}\label{app:shared67}
In a post hoc comparison, Own and Shared used the same complete set of calibration records. Own fitted a schedule per policy. Shared ranked groups by summed gains across all policies, including the recipient. Borrowed averaged scores from the other schedules, one donor at a time. Each loan excludes the recipient's data, whereas choosing a common schedule uses them. The donor pools in \cref{tab:five,tab:cal65} also exclude the recipient and can differ across recipients.

\begin{table}[!htbp]\centering
\caption{\textbf{Sharing and borrowing a Look schedule.} $J_b$ is the minimum cost of sharing on calibration. The last two columns give held-out differences per 100 requests, with 95\% task intervals. Spatial and Object use 330/420 steps here. For 220/280, see \cref{tab:joint72}. Offers count expected assignments across all test starts and recipients, first for Own and Borrowed, then for Shared.}\label{tab:shared67}
\small
\begin{tabular*}{\linewidth}{@{\extracolsep{\fill}}lrrrrr@{}}
\toprule
Study & Policies & Offers & $J_b$ & Own $-$ Borrowed & Own $-$ Shared\\\midrule
PRO & 2 & 252 / 252 & 5.09 & 13.89 [6.79, 21.40] & 4.63 [0.21, 9.88]\\
Spatial and Object & 5 & 500 / 500 & 1.44 & 2.61 [0.66, 4.58] & $-$0.88 [$-$2.46, 0.68]\\
Goal and Long & 4 & 390 / 400 & 3.52 & 6.60 [4.06, 9.12] & 1.24 [$-$0.54, 3.11]\\
\bottomrule
\end{tabular*}
\end{table}

Shared beat Borrowed by 9.26 [3.40, 16.15] on PRO, 3.48 [1.53, 5.63] at 330/420 steps on Spatial and Object and 5.37 [3.40, 7.28] on Goal and Long. All contrasts in each study use the same task draws, explaining the slight change in the PRO interval from \cref{tab:vla62budget}. We verified the PRO exposures separately (\cref{app:reset69}). Spatial and Object lack exposure counts. Against Shared, Own had 5 wins, 6 ties and 9 losses on Spatial and Object, versus 9 wins, 5 ties and 6 losses on Goal and Long. Neither interval in \cref{tab:shared67} establishes equivalence.

\begin{table}[!htbp]\centering
\caption{\textbf{Who gains on Goal and Long?} Test scores per 100 at the usual limits for the four recipients of \cref{tab:own65}. The last two rows sum expected corrections offered and overhead images taken over all recipients.}\label{tab:recipients69}
\small
\begin{tabular*}{\linewidth}{@{\extracolsep{\fill}}lrrrrrrr@{}}
\toprule
Recipient & Direct & Borrowed & Best donor & Pool peers & Pick & Shared & Own\\\midrule
$\pi_{0.5}$ & 69.25 & 71.62 & 74.00 & 74.50 & 74.00 & 74.50 & 74.00\\
OFT-S & 48.00 & 52.27 & 51.00 & 57.50 & 66.75 & 65.00 & 66.75\\
X-VLA & 75.00 & 75.58 & 78.00 & 75.75 & 78.00 & 78.00 & 78.45\\
SmolVLA & 52.50 & 53.82 & 55.25 & 55.38 & 55.25 & 57.25 & 60.50\\
\midrule
Offers & 0 & 390 & 390 & 400 & 400 & 400 & 390\\
Views & 0 & 384 & 383 & 392 & 392 & 392 & 384\\\bottomrule
\end{tabular*}
\end{table}

\paragraph{Do we need a new schedule?}
We compared three ways to use all calibration records. Random draws one of the $m$ policies' schedules uniformly for everyone. Its expected score is
\[
 \mathrm{Random} = \frac{\mathrm{Own}+(m-1)\mathrm{Borrowed}}{m}.
\]
This follows by averaging the diagonal and off-diagonal entries of the score matrix. On calibration, Shared maximizes the average score, so $0\le J_b\le (m-1)(\mathrm{Own}-\mathrm{Borrowed})/m$ in points. On test we estimate the contrasts directly.

Pick takes the schedule of the policy that gained most from its own schedule over Direct on calibration. We retain all cutoff probabilities. A second rule selects the existing schedule with the largest average gain across policies. Both rules chose the same source in all three primary studies. These rules require the recipients' results. The comparisons are exploratory.

\begin{table}[!htbp]\centering
\caption{\textbf{Selecting one existing schedule versus fitting one to all policies.} Each policy uses the same choice. The difference is Shared minus Pick. Wins, ties and losses compare these two on each task, averaging over policies and both perturbations where applicable.}\label{tab:pick68}
\small
\begin{tabular*}{\linewidth}{@{\extracolsep{\fill}}llrrrrr@{}}
\toprule
Study & Picked source & Random & Pick & Shared & Difference [95\%] & W/T/L\\\midrule
PRO & $\pi_{0.5}$ & 50.98 & 52.57 & 53.29 & 0.72 [$-$3.70, 5.86] & 1/25/1\\
Spatial and Object & OFT-S & 76.29 & 78.93 & 79.25 & 0.33 [$-$1.20, 1.88] & 2/17/1\\
Goal and Long & OFT-S & 64.97 & 68.50 & 68.69 & 0.19 [$-$0.38, 0.94] & 1/18/1\\
\bottomrule
\end{tabular*}
\end{table}

Shared beat Random by 2.31 [$-$1.85, 6.74], 2.96 [1.26, 4.81] and 3.72 [2.14, 5.25] points respectively. Against Pick the gains were smaller. In every study, Shared and Pick used the same number of offers and their inclusion probabilities differed by two in $\ell_1$ distance, equivalent to moving one slot. On Goal and Long they used 392 extra images apiece and 18,216 versus 18,372 scripted commands. Their small differences leave the sign uncertain. Sharing also has uneven effects. Relative to Own, Shared gained 0.50 for $\pi_{0.5}$ but lost 3.25 for SmolVLA.

\paragraph{Choosing without recipient data.}
For each recipient we remove its calibration outcomes. Borrowed draws uniformly from the other policies. Best donor takes the existing schedule whose owner gained most on its own calibration starts. Pool peers fits a schedule to the summed gains of all other policies. All three rules use the same target groups as the test. They need no new recipient runs. The number of available other policies changes with the study. Each peer contributes 648 executions on PRO and 640 on either Plus panel. In contrast, Pick and Shared in \cref{tab:pick68} use the complete records of every policy, including the recipient.

\begin{table}[!htbp]\centering
\caption{\textbf{How much would fitting for the recipient gain?} Own minus three ways to reuse peer records, in successes per 100. Brackets vary the task mix. Selection uses calibration only. We designed these comparisons after inspecting the studies.}\label{tab:legacy69}
\small
\begin{tabular*}{\linewidth}{@{\extracolsep{\fill}}llrrr@{}}
\toprule
Study & Peers & Borrowed & Best donor & Pool peers\\\midrule
PRO & 1 & 13.89 [6.79, 21.40] & 13.89 [6.79, 21.40] & 13.89 [6.79, 21.40]\\
Spatial and Object & 4 & 2.61 [0.66, 4.58] & 0.18 [$-$1.09, 1.44] & $-$0.68 [$-$2.89, 1.42]\\
Goal and Long & 3 & 6.60 [4.06, 9.12] & 5.36 [2.44, 8.45] & 4.14 [1.28, 7.21]\\
\bottomrule
\end{tabular*}
\end{table}

On Spatial and Object, four recipients used OFT-S. OFT-S used OFT-R. Matching script commands separately within each comparison left 0.29 points for Own minus Best donor. On Goal and Long, all recipients except OFT-S used OFT-S. OFT-S used SmolVLA. Matching views or commands left 4.98 or 4.69 points. On this panel Best donor selected exactly the same donors as the following rule. The two results are one comparison.
In a separate post hoc check, for each recipient we used Spatial and Object to select the donor whose schedule cost the two remaining policies least on average. We excluded the recipient throughout selection and fitted the donor's schedule on its own Goal and Long calibration starts. At the usual limits, Own led by 5.36 [2.44, 8.45], conditional on the selected donors. \Cref{app:transfer65} also removes calibration on Goal and Long.

\subsection{How much of the exchange loss survives with the first image?}\label{app:fixed67}
We held both assignments fixed after fitting Look against direct control. For policy $t$, let $w_t$ be its own vector of assignment probabilities and $u_t$ the mean of the other three vectors. For held-out group success rates $p^D,p^F,p^L$ under Direct, Front and Look, define the gap on a contrast $v$ as
\[
 C(v)=\frac{100}{4\cdot40}\sum_t (w_t-u_t)^\top v_t.
\]
Then $C(p^L-p^D)=C(p^F-p^D)+C(p^L-p^F)$ on the recorded starts. The post hoc decomposition in \cref{tab:fixed67} uses paired task draws to estimate each interval separately.

\begin{table}[!htbp]\centering\caption{\textbf{Changing the camera at fixed assignments.} Gains per 100 requests on Goal and Long using fixed Look assignments. The last column subtracts Borrowed from Own before rounding. Brackets give paired 95\% task intervals.}\label{tab:fixed67}
\small\setlength{\tabcolsep}{4pt}
\begin{tabular*}{\linewidth}{@{\extracolsep{\fill}}lrrr@{}}
\toprule
Change & Own & Borrowed & Difference\\\midrule
Front $-$ Direct & 7.26 & 1.35 & 5.91 [3.34, 8.48]\\
Look $-$ Front & 1.48 & 0.78 & 0.69 [$-$0.73, 2.18]\\
Look $-$ Direct & 8.74 & 2.13 & 6.60 [4.06, 9.12]\\\bottomrule
\end{tabular*}
\end{table}
Switching from Front to Look adds 1.48 points under Own and 0.78 under Borrowed. The extra view can change both the target and the time to handoff. In a separate check on 120 PRO indices, the two policies solved 91 of 240 cases directly, 124 with Front and 129 with Look. Switching views rescued 21 cases and broke 16, a net 2.1 points by case ($-4.2$ to 8.4, \cref{tab:vla61c}).

For OFT-S, 13.87 of the 14.48 points lost under borrowing remained with Front. At the longer limits the mean loss across policies was 6.546, with 6.324 [4.068, 8.639] from Front and 0.222 [$-$1.190, 1.656] from switching to Look. The switch changes sensing time, localization and subsequent motion, preventing attribution to the image alone.

\paragraph{Matching the original camera input.}
Front and Look start from the same recorded state and apply identical clearing commands. Of the 1,580 test pairs, 1,009 also match on the digest of the initial $384\times384$ RGB-D render, intrinsics and pose. This is a different camera from the policy images compared in \cref{app:families65}. All 160 policy--group cells retain at least one match, some only one. With the original weights and full denominators, the matches contribute $+0.85$ and the other 571 pairs $-0.15$ points to the unrounded 0.69 for Look minus Front. Normalizing within each cell using only matches changes this contrast to 1.92 [0.32, 3.78]. Requiring identical initial policy images as well leaves 718 pairs in just 110 cells. The subset choice changes the estimate. Neither comparison isolates the causal effect of the added image. The archive gives every cell count in \texttt{camera\_support.csv}.

\subsection{How much calibration and sensing do the schedules use?}\label{app:cheap67}
On Goal and Long, three policies assign Look to ten groups and SmolVLA to nine. Each offer applies to one start in a selected group. For a group with $n_i$ test starts and $a_{ti}$ recorded exposures under Look, assignment probability $w_{ti}$ contributes $w_{ti}n_i$ expected offers and $w_{ti}a_{ti}$ expected exposures. These counts preserve group sizes. The score gives every group equal weight.

We tested a cheaper calibration rule post hoc. For each policy, we ranked only the 20 groups with a displaced arm by the number of successes in one corrected branch, with eight calibration starts per group. We assigned that branch to the top ten, sharing cutoff ties, and used Direct elsewhere. This requires 160 calibration executions per policy against 640 for paired Look calibration in all 40 groups. Both methods use the recipient's data and the perturbation labels.

\begin{table}[!htbp]\centering
\caption{\textbf{Test cost of each rule on Goal and Long.} Expected totals over 1,580 policy and start combinations at the usual limits. Views count additional overhead images. Steps count scripted commands, rounded to the nearest whole command. The last column compares each score with Own using paired 95\% task intervals.}\label{tab:spend67}
\small
\begin{tabular*}{\linewidth}{@{\extracolsep{\fill}}lrrrrr@{}}
\toprule
Rule & Offers & Views & Steps & Score & Own $-$ rule\\\midrule
Own & 390 & 384 & 17,718 & 69.93 & \na\\
Borrowed & 390 & 384 & 17,718 & 63.32 & 6.60 [4.06, 9.12]\\
Shared & 400 & 392 & 18,216 & 68.69 & 1.24 [$-$0.54, 3.11]\\
Shared, nine or ten groups & 390 & 382 & 17,780 & 68.56 & 1.36 [$-$0.36, 3.18]\\\midrule
Rank by Look successes & 400 & 396.32 & 18,360 & 69.15 & 0.77 [$-$0.51, 2.41]\\
Rank by Front successes & 400 & 0 & 18,528 & 69.05 & 0.87 [$-$0.69, 2.74]\\
Front, matched offers & 390 & 0 & 18,062 & 68.85 & 1.07 [$-$0.43, 2.91]\\
Look, task only & 385 & 382.75 & 17,226 & 65.86 & 4.07 [1.42, 6.84]\\
\bottomrule
\end{tabular*}
\end{table}

To match expected offers in \cref{tab:spend67}, we used the shared top ten with probability $3/4$ and the top nine otherwise. For Front we scaled each policy's weights to its own Look allocation. This check also needs the paired schedule sizes. Neither adjustment matches all action costs. Front still uses calibrated depth and moves the arm. Borrowing another policy's Front success ranking cost 2.32 [0.42, 4.32] points relative to fitting that ranking separately.

The cheaper Look rule trailed Own by 0.17 [$-$1.27, 1.83] on Spatial and Object at the longer limits. On PRO, ranking only the 14 Task variants by Look successes (168 calibration runs per policy) cost 8.32 [2.02, 15.90]. We chose both priority classes after inspecting the data.

\paragraph{Without the perturbation label.}
We merged both changes for each task during calibration, ranked by net Look gains and selected up to five of 20 tasks. Each selected task received Look under both changes. On Goal and Long this reduced the own gain over Direct from 8.74 to 4.67 [1.48, 8.56]. Borrowing cost 4.23 [1.31, 7.68]. On Spatial and Object at the longer limits it cost 1.29 [$-$0.11, 2.70]. These post hoc rules still require a task identifier.

\paragraph{Changing usage within each exchange.}
Scaling both Look schedules to the smaller expected number of assigned groups gave a loss of 6.41 [3.95, 8.83] on Goal and Long. Filling all ten places even at nonpositive gains gave 6.64. Aggregate usage in \cref{tab:spend67} can hide differences within individual exchanges.

\subsection{Restart and calibration sensitivity}
\paragraph{The same restarts at two limits.}
The direct and restart branches had a separate plan covering both limits. We recovered identical scores from these branches in the joint analysis. Using the original resampling seed 2026122766, borrowing costs 0.31 per 100 ($-$0.15 to 1.00) at the usual limit and 1.96 (0.87 to 3.05) at the longer limit. Both estimates include starts that finish before the restart.

Offering a restart everywhere triggers 702 restarts in 1,580 test cases. At the usual limit the offer reduces successes from 968 to 921. With more time it raises them from 994 to 1,085. We traced this change in the recorded outcomes. Of the cases where both branches failed at the usual limit, 130 later succeed only with the restart and 13 only without it. Of the 65 cases that only direct control solved, 23 become successes on both branches. Direct control also catches up in two of the 18 cases that only the restart solved. The net change from extending the limit is $130-13+23-2=138$ cases.

\paragraph{Testing on both sides of the threshold.}
We count policy pairs that share an optimum on calibration and, separately, on test. These can be different pairs. For each ordered exchange we also bound the test loss over all schedules optimal for the donor on calibration. We hold the recipient's fitted schedule fixed and use the target test outcomes only to compute the two extremes. Each direction allows its own tie choice and can include zero gains when places remain. A usable tie rule cannot consult test outcomes.

For a second bound we require each policy to use just one schedule, whether acting for itself or lending to others. Write $g_s$ for its vector of test gains and $w_s$ for a schedule optimal on calibration. Summing the losses over all 12 directions gives $\sum_s w_s^\top(4g_s-\sum_t g_t)$ before scaling. To bound the mean we can therefore break each policy's calibration ties by this coefficient, once in either order. We report the range both allowing and excluding zero calibration gains. These are sensitivity checks that use test outcomes in hindsight.

\paragraph{Equal calibration cost.}
The three donors supply 24 pairs per group. To match one donor's eight, we cycle through donors in the fixed order of starts, giving each start to one donor. We average over all six orders, each splitting eight pairs as 3, 3 and 2. A cheaper ranking uses only the recipient's failures under the reference branch (Front for Look vs.\ Front, Direct otherwise). We also compare two fits of four pairs each on the same test starts, averaging the absolute difference over all 35 complementary splits.

In a post hoc check we used four Look and four Direct runs per group, totaling 320 calibration executions per policy. Across all 70 choices of four Look starts, using those same starts for Direct instead of the other four gained 0.21 [$-$0.05, 0.47] points. Pairing identifies individual rescues and failures. Its advantage for ranking groups alone remains uncertain.

\begin{table}[!htbp]\centering
\caption{\textbf{Calibration and transfer.} Fit is the loss on calibration. Pairs counts policy pairs with a common optimum on calibration and test, out of six each. Refit is the central 95\% range after resampling starts. Split is the absolute difference for two estimates from four starts each. Fail is the advantage over ranking by failures. Pool is the gain over borrowing at eight donor pairs per group, with a 95\% task interval. Score differences are per 100.}\label{tab:cal65}
\small
\begin{tabular*}{\linewidth}{@{\extracolsep{\fill}}llrrrrrr@{}}
\toprule
Limit & Correction & Fit & Pairs & Refit & Split & Fail & Pool\\\midrule
Usual & Look & 8.89 & 0 / 0 & [4.96, 7.42] & 1.28 & 6.29 & 1.73 [0.45, 3.19]\\
 & Front & 8.66 & 0 / 0 & [4.10, 6.57] & 1.21 & 7.70 & 1.66 [0.22, 3.14]\\
 & Look vs.\ Front & 3.13 & 1 / 0 & [0.29, 2.32] & 1.08 & 1.02 & 0.72 [$-$0.06, 1.63]\\
 & Restart & 1.51 & 1 / 3 & [0.02, 0.69] & 0.16 & 0.82 & 0.24 [$-$0.02, 0.72]\\
\midrule
$1.5\times$ & Look & 8.76 & 0 / 0 & [5.12, 7.54] & 1.18 & 6.62 & 1.36 [0.15, 2.71]\\
 & Front & 8.25 & 0 / 0 & [4.31, 6.74] & 1.18 & 8.25 & 1.49 [0.14, 2.88]\\
 & Look vs.\ Front & 3.58 & 0 / 0 & [0.61, 2.74] & 1.17 & 1.22 & 0.86 [$-$0.05, 2.16]\\
 & Restart & 4.28 & 0 / 0 & [0.97, 2.96] & 0.88 & 2.53 & 0.78 [0.20, 1.43]\\
\bottomrule
\end{tabular*}
\end{table}

\paragraph{Sensitivity to the calibration sample.}
No pair shares an optimum for Look on either split (\cref{tab:cal65}). Allowing a separate choice of cutoff ties in each direction gives a mean loss between 6.07 and 6.97. Requiring one schedule per policy gives 6.19 to 6.96 for strictly positive gains, or 6.15 to 7.10 when zero gains are allowed. These ranges answer different questions because the second also varies each recipient's own schedule.

We also resampled starts within each group and split, sharing each draw across policies and branches. We refitted the schedules on 10,000 draws with PCG64 seed 20261258, holding the 40 groups fixed. The middle 95\% of the losses for Look lie between 4.96 and 7.42. The main interval instead holds the schedules fixed and resamples tasks. Pooling donors at a common cost of eight calibration pairs improves on a single donor by 1.73 (0.45 to 3.19). Separate calibration for the recipient still gains 4.87 (2.16 to 7.70) over this pool.

In a post hoc sensitivity check, we resampled starts within each split and group, then drew whole tasks with replacement and refitted all schedules. Across 10,000 draws the central 95\% range of Own minus Borrowed was 5.97 to 20.37 on PRO and 3.23 to 8.62 on Goal and Long. On Goal and Long the range for Own minus Shared was $-$1.45 to 3.29. These draws vary the task mix and can repeat a group at the cutoff. They keep the checkpoints fixed.

\paragraph{Which observations vary?}\label{app:resample69}
Goal and Long cover all 20 tasks in the two suites. The primary interval measures sensitivity to the mix of those tasks. We keep the fitted schedules and each task's measured effect fixed. If we count repeated tasks again, the assigned mass exceeds ten groups in 41.65\%, 40.82\%, 46.59\% and 27.47\% of draws for $\pi_{0.5}$, OFT-S, X-VLA and SmolVLA. Each original schedule respects the cap.

\begin{table}[!htbp]\centering
\caption{\textbf{Three ways to vary the Goal and Long sample.} Look at the usual limits, in successes per 100. Each range covers the middle 95\% of 10,000 draws with replacement. All draws keep the four checkpoints fixed.}\label{tab:glranges69}
\small
\begin{tabular*}{\linewidth}{@{\extracolsep{\fill}}llrr@{}}
\toprule
Resampled units & Schedules & Own $-$ Borrowed & Own $-$ Shared\\\midrule
Observed sample & Original & 6.60 & 1.24\\
Tasks & Fixed & [4.06, 9.12] & [$-$0.54, 3.11]\\
Test starts within each group & Fixed & [5.78, 7.45] & [0.30, 2.20]\\
Calibration and test starts, then tasks & Refitted & [3.23, 8.62] & [$-$1.45, 3.29]\\
\bottomrule
\end{tabular*}
\end{table}

The two post hoc checks in \cref{tab:glranges69} resample physical starts jointly across policies and branches within each group and split. The first keeps every group and resamples only test starts, without a finite population correction. The second also resamples calibration starts and tasks, then reapplies the ten-group cap. Repeated copies of a task share sampled starts and can occupy separate positions at the cutoff. All three ranges for Own minus Borrowed lie above zero. The advantage over Shared depends on what varies.

\subsection{What can we choose without outcomes from Goal or Long?}\label{app:transfer65}
The source consists of the eight calibration starts per group on Spatial and Object. We use the same four checkpoints. Each step and horizon has a separate schedule. First we predict by the type of change alone, averaging over the 20 source tasks. A positive preference for one change assigns probability $1/2$ to each of its 20 groups. An exact positive tie assigns $1/4$ to each of 40. Nonpositive predictions receive no offer. All active sources agree whenever both choose to act. Equalizing their usage therefore leaves no difference to test.

We added a second comparison during collection after finding this degeneracy in the source data. We froze the assignments before comparing outcomes on the new families. For each target instruction we find the source instruction with the largest Jaccard similarity between sets of lowercase alphanumeric words. We keep the type of change fixed and average source gains over tied neighbors. Thirteen commands have a unique nearest neighbor, five have two and two have three. No command matches exactly. The 20 commands select only eight distinct sets of neighbors. This simple rule can assign the same priorities to different objects.

\begin{table}[!htbp]\centering
\caption{\textbf{Schedules from Spatial and Object only.} Change uses the perturbation type. Words also uses the instruction. Active counts ordered exchanges in which both schedules offer a step. Differ counts those with different weights. Own is the gain over no step. Loss measures the cost of borrowing. Scaled compares active schedules at the lower offer mass. Ten forces both to use ten places, even for nonpositive predictions.}\label{tab:transport65}
\small
\begin{tabular*}{\linewidth}{@{\extracolsep{\fill}}lllrrrrrr@{}}
\toprule
Rule & Limit & Step & Active & Differ & Own & Loss & Scaled & Ten\\\midrule
Change & Usual & Look & 2 & 0 & 2.38 & 1.65 [0.54, 2.79] & 0.00 & 0.85\\
 & Usual & Restart & 0 & 0 & $-$0.28 & 0.07 [$-$0.19, 0.38] & \na & $-$0.11\\
 & $1.5\times$ & Look & 6 & 0 & 2.56 & 1.04 [0.25, 1.85] & 0.00 & 0.00\\
 & $1.5\times$ & Restart & 12 & 0 & 3.47 & 0.00 [0.00, 0.00] & 0.00 & 0.00\\
\midrule
Words & Usual & Look & 12 & 12 & 2.02 & 0.56 [$-$1.70, 2.92] & 0.37 & 0.24\\
 & Usual & Restart & 2 & 2 & $-$0.19 & $-$0.08 [$-$0.21, 0.00] & $-$0.04 & 0.13\\
 & $1.5\times$ & Look & 12 & 12 & 1.96 & 0.36 [$-$1.95, 2.79] & 0.22 & $-$0.08\\
 & $1.5\times$ & Restart & 12 & 12 & 2.91 & $-$0.10 [$-$1.81, 1.69] & $-$0.29 & $-$0.15\\
\bottomrule
\end{tabular*}
\end{table}

\begin{table}[!htbp]\centering
\caption{\textbf{Holding out both the recipient policy and the target families.} Only other policies on Spatial and Object supply calibration outcomes. One averages over three choices of a single donor. Pool ranks by the mean predicted gain of all three. Slots gives the mean number of groups offered a correction. Gain compares with direct control. Over even compares with a uniform allocation of the same expected size, with a 95\% interval over tasks. Units are successes per 100 requests.}\label{tab:blind65}
\small
\begin{tabular*}{\linewidth}{@{\extracolsep{\fill}}lllrrrrrr@{}}
\toprule
& & & \multicolumn{3}{c}{One donor} & \multicolumn{3}{c}{Pool}\\
\cmidrule(lr){4-6}\cmidrule(lr){7-9}
Rule & Limit & Step & Slots & Gain & Over even & Slots & Gain & Over even\\\midrule
Change & Usual & Look & 5.0 & 0.73 & 1.5 [1.0, 2.1] & 10.0 & 2.28 & 3.6 [2.5, 4.6]\\
 &  & Restart & 2.5 & $-$0.35 & $-$0.2 [$-$0.3, 0.0] & 0.0 & 0.00 & 0.0 [0.0, 0.0]\\
 & $1.5\times$ & Look & 7.5 & 1.52 & 2.3 [1.6, 3.1] & 10.0 & 2.38 & 3.4 [2.4, 4.4]\\
 &  & Restart & 10.0 & 3.47 & 2.0 [1.6, 2.5] & 10.0 & 3.47 & 2.0 [1.6, 2.5]\\
\midrule
Words & Usual & Look & 8.5 & 1.47 & 2.6 [0.8, 4.6] & 9.2 & 1.77 & 2.9 [0.4, 5.8]\\
 &  & Restart & 1.2 & $-$0.10 & 0.0 [$-$0.4, 0.2] & 2.8 & $-$0.19 & 0.0 [$-$0.8, 0.6]\\
 & $1.5\times$ & Look & 8.5 & 1.60 & 2.5 [0.8, 4.6] & 9.5 & 2.19 & 3.2 [0.4, 6.3]\\
 &  & Restart & 9.5 & 3.01 & 1.7 [0.8, 2.7] & 10.0 & 3.56 & 2.1 [0.7, 3.7]\\
\bottomrule
\end{tabular*}
\end{table}

\paragraph{Choosing a schedule for a new checkpoint and family.}
\Cref{tab:transport65} compares two sources on the source tasks, the recipient itself and one other checkpoint. Under Change, only two of the 12 Look exchanges have two active schedules at the usual limit. Their weights agree. The reported loss of 1.65 reflects whether a schedule offers any correction. Words assigns different weights in all 12 directions, but its loss of 0.56 ($-$1.70 to 2.92) is uncertain.

\Cref{tab:blind65} excludes the recipient's calibration results as well. For each recipient we pool the gains of the three other checkpoints on Spatial and Object before ranking, or take one donor at a time. The pooled Change rule offers Look with probability $1/2$ on changes in arm start and never on changes in layout. It gains 3.56 over an even spread of ten places, and 2.28 over direct control ($-$1.03 to 5.34). The comparison with an even spread measures where to spend the budget. The comparison with direct control also asks whether it is worth spending. For Restart the pool offers nothing at the usual limit. With more time it chooses the arm starts and gains 3.47 (2.16 to 4.72) over direct control.

\paragraph{States, observations and motion.}
All 11,440 executions matched the plan. Each of the 715 starts has 16 branches with the same settled state, scene, instruction and seeds. No state and scene pair occurs in both splits. Every one of the 2,860 restart prefixes matches the control in commands and recorded state. The two initial policy images agree exactly across all branches on 288 starts. The largest differences are 1 of 255 for the scene and 2 of 255 for the wrist. The initial depth and camera matrices agree across the visual branches. Keeping only exact matches of the policy images would retain 808 of 1,580 Look and control pairs and leave 20 of 160 policy and group combinations empty. We keep all pairs.

Front and Look use identical clearing commands in all 2,860 comparisons. Across the 5,720 visual executions, 292 corrective motions raise a movement warning. We keep the terminal pose and continue. Of 1,580 test cases per branch, eight in each branch fail to reach the sensor step. On 1,380 cases both views yield a target, with a median horizontal difference of 1.27\,mm. On 168 only one does. Look acquires 1,572 extra views and completes the move above a detected target in 1,352 cases.

\paragraph{When does the policy move the hand?}
We measure elapsed time on one host with eight A800 GPUs, including queueing. We set a limit of three to six simulation clients per policy server, depending on the session. We start the clock at the settled observation. A second clock adds the recorded time to open and reset the environment. Both exclude loading the checkpoint. We use only the 4,740 online test executions for these timings. The restart branch replays commands and supplies no independent latency estimate.

We observed every event in \cref{tab:speed65,tab:dispatch65} in all 4,740 runs. In both visual branches the hand first moves while clearing the scene. Across all policies, the 95th percentile time from settling to a 1\,mm translation after handoff is 1.27\,s for direct control, 2.18\,s for Front and 2.42\,s for Look. Including environment setup raises these to 8.89, 9.45 and 9.77\,s. These are measurements under concurrent load.

\paragraph{How long do the two schedules take?}
In a post hoc check, we weight each recorded time by the probability that the schedule assigns that branch, as in \cref{tab:own65}. Each group has equal weight. The 95th percentile is the first time the weighted fraction reaches 95\%. From settling to 1\,mm of motion after handoff, it is 1.98\,s with the policy's own schedule and 1.99\,s with borrowed schedules. Including setup gives 8.92 and 8.94\,s. With setup, 28.8\% and 24.3\% of requests, respectively, meet both criteria of motion within five seconds and success by the step limit. These estimates reuse the observed queues. Running the schedules online could change the load. Hand motion can include drift and need not advance the task.

\begin{table}[!htbp]\centering
\caption{\textbf{Time to move 1\,mm on the 395 test starts, in seconds.} The first three columns give 95th percentiles from the settled observation. The next three include environment setup. Control runs the policy directly. For Look, Views counts extra exposures and Reached counts completed moves above a detected target. The initial move for Front and Look clears the scene. It precedes the first policy call.}\label{tab:speed65}
\small
\begin{tabular*}{\linewidth}{@{\extracolsep{\fill}}lrrrrrrrr@{}}
\toprule
& \multicolumn{3}{c}{After settling} & \multicolumn{3}{c}{Including setup} & \multicolumn{2}{c}{Look}\\
\cmidrule(lr){2-4}\cmidrule(lr){5-7}\cmidrule(lr){8-9}
Policy & Control & Front & Look & Control & Front & Look & Views & Reached\\\midrule
$\pi_{0.5}$ & 1.21 & 0.03 & 0.03 & 8.70 & 7.52 & 8.03 & 393 & 338\\
OFT-S & 0.57 & 0.03 & 0.03 & 8.40 & 7.66 & 7.94 & 393 & 338\\
X-VLA & 1.18 & 0.03 & 0.03 & 9.06 & 8.06 & 8.08 & 393 & 338\\
SmolVLA & 1.49 & 0.03 & 0.03 & 9.06 & 7.26 & 7.62 & 393 & 338\\
\bottomrule
\end{tabular*}
\end{table}

\begin{table}[!htbp]\centering
\caption{\textbf{When does the learned policy act?} Times are 95th percentiles in seconds from the settled observation to the first completed policy command and to the first 1\,mm translation from the pose at handoff. Each clock includes any scripted motion before the handoff. Early counts trials in which the initial 1\,mm motion precedes the first learned command, including any trials completed without calling the policy.}\label{tab:dispatch65}
\small
\begin{tabular*}{\linewidth}{@{\extracolsep{\fill}}lrrrrrrrr@{}}
\toprule
& \multicolumn{3}{c}{First command} & \multicolumn{3}{c}{Motion after handoff} & \multicolumn{2}{c}{Early}\\
\cmidrule(lr){2-4}\cmidrule(lr){5-7}\cmidrule(lr){8-9}
Policy & Control & Front & Look & Control & Front & Look & Front & Look\\\midrule
$\pi_{0.5}$ & 1.20 & 2.19 & 2.51 & 1.21 & 2.21 & 2.51 & 395 & 395\\
OFT-S & 0.56 & 1.57 & 2.01 & 0.57 & 1.59 & 2.02 & 395 & 395\\
X-VLA & 1.17 & 1.81 & 2.23 & 1.18 & 1.81 & 2.24 & 395 & 395\\
SmolVLA & 1.46 & 2.53 & 2.57 & 1.49 & 2.67 & 2.67 & 395 & 395\\
\bottomrule
\end{tabular*}
\end{table}

\paragraph{Same seeds in a fresh session.}
During collection we fixed one test start per group by a hash of the suite and variant. We repeated the control and Look online for all four policies, using the original seeds and no replayed commands. This check measures sensitivity across sessions. It cannot separate differences in rendering from inference and other runtime effects. We reuse the original calibration assignments and keep these 320 executions out of the main counts.

The initial $\pi_{0.5}$ server for this check failed before serving a request. We restored its local tokenizer from the main experiment, verified the file against both originals and started a fresh session. All 320 repeats matched the recorded scene and state. The initial scene and wrist images matched exactly on 157 repeats. Among the 150 with identical images on every recorded initial channel, three outcomes changed at the usual limit. Later images and commands can still differ. A fixed initial state alone does not make a closed-loop trajectory deterministic.

The control and Look together give 160 policy--start pairs per session. At the usual limit, always applying Look costs six successes in the first run and five in the repeat. The gain changes on 11 of the 160 pairs. At the longer limit, the total cost stays at one success, but 18 pairs change (\cref{tab:repeat65}). No individual pair moves directly from rescue to harm or vice versa. Task averages can still change sign. On one drawer task at the longer limit, Look goes from costing one success to adding one over eight cases.

\begin{table}[!htbp]\centering
\caption{\textbf{A fresh run of both branches on 40 test starts.} Control and Look count individual outcomes that flip. Changed counts changes in the paired gain. Opposite counts a change from rescue to harm or vice versa. Original and Repeat give the average gain per 100 from always applying Look on these starts.}\label{tab:repeat65}
\small
\begin{tabular*}{\linewidth}{@{\extracolsep{\fill}}llrrrrrrr@{}}
\toprule
Limit & Policy & Pairs & Control & Look & Changed & Opposite & Original & Repeat\\\midrule
Usual & $\pi_{0.5}$ & 40 & 3 & 1 & 4 & 0 & 0.0 & 0.0\\
 & OFT-S & 40 & 1 & 1 & 2 & 0 & 5.0 & 10.0\\
 & X-VLA & 40 & 1 & 1 & 0 & 0 & $-$7.5 & $-$7.5\\
 & SmolVLA & 40 & 3 & 2 & 5 & 0 & $-$12.5 & $-$15.0\\
 & All & 160 & 8 & 5 & 11 & 0 & $-$3.8 & $-$3.1\\
\midrule
$1.5\times$ & $\pi_{0.5}$ & 40 & 4 & 2 & 6 & 0 & 2.5 & 2.5\\
 & OFT-S & 40 & 2 & 1 & 3 & 0 & 5.0 & 7.5\\
 & X-VLA & 40 & 1 & 1 & 2 & 0 & $-$2.5 & $-$2.5\\
 & SmolVLA & 40 & 3 & 4 & 7 & 0 & $-$7.5 & $-$10.0\\
 & All & 160 & 10 & 8 & 18 & 0 & $-$0.6 & $-$0.6\\
\bottomrule
\end{tabular*}
\end{table}

With the original calibration fixed, the mean loss from borrowing on these 40 starts is 6.17 in the first run and 6.38 in the repeat. At the longer limit the corresponding losses are 5.60 and 6.74. Both comparisons reuse the same starts and checkpoints.

\paragraph{Same-branch checks across sessions.}
On the 40 repeated starts we multiplied each repeat-minus-original outcome by the original Own minus Borrowed assignment weight for that checkpoint and group. The mean per 100 was 0.00 [$-$1.25, 1.25] for Direct and 0.21 [$-$1.04, 1.25] for Look. Their paired difference, Look minus Direct, gives the change in borrowing loss from 6.17 to 6.38, or 0.21 [$-$1.46, 2.08]. The intervals vary the task mix. Direct originally ran on card IDs 0--3 and Look on 4--7. Both used 0--3 in the repeat, with matching IDs in 134 of 160 policy--start pairs. These descriptive checks cannot separate hardware, concurrency and rendering effects or establish online latency.

\subsection{Which comparison changes when the source changes?}\label{app:margin68}
For two policies $a,b$, both first use the schedule of $a$, then both use that of $b$. We hold the recipient's branches fixed. Subtracting the second margin from the first gives the sum of the two directed losses. Taking the mean over unordered pairs gives twice the mean directed loss. For the three primary Look studies, the mean shifts were 27.78, 5.21 and 13.21 points. This analysis was prompted by the observed losses.

\begin{table}[!htbp]\centering
\caption{\textbf{Who supplies the schedule for a comparison?} Each margin gives the score of $a$ minus that of $b$ per 100. The first two columns of numbers use a common schedule within each comparison. Shift compares the two margins using the same task draws. These are pointwise 95\% intervals, conditional on the fitted schedules. Each pair reuses policies and tasks.}\label{tab:margins68}
\small\setlength{\tabcolsep}{2pt}
\begin{tabular*}{\linewidth}{@{\extracolsep{\fill}}lllrrr@{}}
\toprule
Study & $a$ & $b$ & Both use $a$ & Both use $b$ & Shift\\\midrule
PRO & $\pi_{0.5}$ & OFT-R & 51.23 [34.57, 66.87] & 23.46 [9.47, 38.27] & 27.78 [13.58, 42.80]\\\midrule
S/O & $\pi_{0.5}$ & OFT-R & 23.30 [16.85, 30.10] & 19.00 [12.50, 26.25] & 4.30 [$-$1.60, 11.20]\\
 & $\pi_{0.5}$ & OFT-S & 19.90 [14.55, 25.85] & 14.63 [10.50, 19.00] & 5.28 [0.35, 10.95]\\
 & $\pi_{0.5}$ & X-VLA & 4.30 [$-$3.05, 11.75] & 1.50 [$-$5.25, 8.75] & 2.80 [$-$1.45, 7.30]\\
 & $\pi_{0.5}$ & SmolVLA & 19.90 [10.45, 29.70] & 16.07 [8.32, 23.75] & 3.83 [$-$0.74, 8.99]\\
 & OFT-R & OFT-S & $-$1.25 [$-$7.00, 4.75] & $-$4.38 [$-$9.63, 0.75] & 3.13 [0.25, 6.50]\\
 & OFT-R & X-VLA & $-$13.75 [$-$24.00, $-$4.25] & $-$21.75 [$-$29.75, $-$12.50] & 8.00 [$-$2.50, 18.25]\\
 & OFT-R & SmolVLA & $-$2.75 [$-$11.00, 5.25] & $-$5.96 [$-$13.43, 1.57] & 3.21 [$-$5.86, 11.68]\\
 & OFT-S & X-VLA & $-$9.25 [$-$20.00, 1.13] & $-$22.00 [$-$30.75, $-$11.75] & 12.75 [3.75, 21.25]\\
 & OFT-S & SmolVLA & 1.75 [$-$7.63, 10.63] & $-$2.79 [$-$12.86, 7.18] & 4.54 [$-$2.16, 11.18]\\
 & X-VLA & SmolVLA & 16.00 [5.75, 28.50] & 11.71 [5.43, 18.93] & 4.29 [$-$3.82, 15.18]\\\midrule
G/L & $\pi_{0.5}$ & OFT-S & 20.25 [8.25, 31.50] & 7.25 [$-$1.75, 16.00] & 13.00 [5.00, 21.75]\\
 & $\pi_{0.5}$ & X-VLA & 0.75 [$-$8.25, 10.00] & $-$11.10 [$-$20.35, $-$1.75] & 11.85 [4.00, 20.85]\\
 & $\pi_{0.5}$ & SmolVLA & 20.00 [7.49, 31.75] & 13.00 [2.50, 22.75] & 7.00 [0.75, 13.25]\\
 & OFT-S & X-VLA & $-$11.25 [$-$21.50, $-$1.50] & $-$26.40 [$-$37.60, $-$14.65] & 15.15 [7.10, 23.85]\\
 & OFT-S & SmolVLA & 11.50 [$-$0.76, 23.25] & $-$9.50 [$-$20.50, 1.50] & 21.00 [10.50, 32.50]\\
 & X-VLA & SmolVLA & 26.25 [15.85, 37.10] & 15.00 [6.25, 22.75] & 11.25 [3.35, 20.25]\\\bottomrule
\end{tabular*}
\end{table}

S/O denotes Spatial and Object at the longer limits. G/L denotes Goal and Long at the usual limits. The signs of the two point estimates differed for zero of one, one of ten and two of six pairs. No pair had both marginal intervals strictly on opposite sides of zero. For $\pi_{0.5}$ and X-VLA on G/L, both schedules made 100 offers per policy. They used 99 and 98 new images, respectively. Their margin shift of 11.85 points measures sensitivity to the source. It does not establish a change of the population winner.

\paragraph{Varying one resource at a time.}
For each recipient and donor, let $c_1,c_2$ be the expected costs of Own and the borrowed schedule. On each side with positive cost, multiply every assignment probability by $\min(c_1,c_2)/c_j$ for that side $j$. Keep the original probabilities on a zero-cost side. This mixture with Direct respects the cap. On G/L the average loss was 6.41 [3.95, 8.83] when matching offers, 6.42 [3.96, 8.84] when matching views and 6.27 [3.87, 8.62] when matching scripted commands. These offline checks use measured costs. Matching Shared to each recipient in \cref{tab:own65} can give recipients different schedules.

\paragraph{Which outcomes changed under borrowing?}
Compared with Borrowed, Own rescued 12.35 more failures and disrupted 1.54 fewer successes per 100 on PRO. The corresponding contributions were 2.19 and 0.41 on Spatial and Object, and 3.69 and 2.91 on Goal and Long. We weight each group's paired changes by the difference in offer probabilities. These changes include variation across runs.

On Goal and Long, the $\pi_{0.5}$ and OFT-S schedules each made 100 offers per recipient. They used 99 and 98 views and 4,576 and 4,593 scripted commands, respectively. Borrowing the OFT-S schedule left $\pi_{0.5}$ at 74.00. Rescues fell from 25 to 20 and disruptions from six to one. In reverse, OFT-S fell from 66.75 to 53.75 despite one more view. Rescues fell from 75 to 35 and disruptions rose from zero to 12.

\paragraph{Do similar means preserve policy margins?}
In \cref{tab:pick68} we fit Pick and Shared on the same calibration records. Each is a single schedule for all policies in a study. \Cref{tab:practical69} uses precisely those schedules. The largest absolute changes are 5.97, 0.75 and 3.75 points on PRO, Spatial and Object, and Goal and Long, respectively. All 17 intervals for the changes include zero. The assignment vectors differ in two, three and two groups, respectively, with $\ell_1$ distance two in each study. A task resample can omit all such groups.

\begin{table}[!htbp]\centering
\caption{\textbf{A team average can hide a pairwise change.} Each margin subtracts the score of $b$ from that of $a$. The last column subtracts the two margins on the same task draws. These post hoc 95\% ranges condition on the selected schedules. Each policy received 126 offers on PRO, 100 on S/O and 100 on G/L under either rule. On G/L each received 98 extra images.}\label{tab:practical69}
\small\setlength{\tabcolsep}{2pt}
\begin{tabular*}{\linewidth}{@{\extracolsep{\fill}}lllrrr@{}}
\toprule
Study & $a$ & $b$ & Pick & Shared & Pick $-$ Shared\\\midrule
PRO & $\pi_{0.5}$ & OFT-R & 51.23 [34.57, 66.87] & 45.27 [28.19, 61.52] & 5.97 [0.00, 14.40]\\
\midrule
S/O & $\pi_{0.5}$ & OFT-R & 19.00 [13.00, 25.50] & 19.50 [14.00, 25.50] & $-$0.50 [$-$3.50, 1.75]\\
 & $\pi_{0.5}$ & OFT-S & 14.63 [10.50, 19.00] & 15.13 [10.88, 19.75] & $-$0.50 [$-$4.13, 2.25]\\
 & $\pi_{0.5}$ & X-VLA & 5.38 [$-$2.75, 13.50] & 6.13 [$-$2.13, 14.13] & $-$0.75 [$-$2.00, 0.00]\\
 & $\pi_{0.5}$ & SmolVLA & 16.38 [8.63, 23.88] & 16.75 [9.13, 24.25] & $-$0.38 [$-$1.63, 0.50]\\
 & OFT-R & OFT-S & $-$4.38 [$-$9.63, 0.75] & $-$4.38 [$-$9.75, 0.88] & 0.00 [$-$0.63, 0.50]\\
 & OFT-R & X-VLA & $-$13.63 [$-$25.13, $-$3.25] & $-$13.38 [$-$24.25, $-$3.50] & $-$0.25 [$-$3.50, 3.25]\\
 & OFT-R & SmolVLA & $-$2.63 [$-$11.38, 5.63] & $-$2.75 [$-$10.00, 4.50] & 0.13 [$-$3.38, 4.13]\\
 & OFT-S & X-VLA & $-$9.25 [$-$20.00, 1.13] & $-$9.00 [$-$19.75, 1.50] & $-$0.25 [$-$4.00, 3.88]\\
 & OFT-S & SmolVLA & 1.75 [$-$7.63, 10.63] & 1.63 [$-$7.63, 10.50] & 0.13 [$-$3.88, 4.75]\\
 & X-VLA & SmolVLA & 11.00 [4.25, 18.63] & 10.63 [4.00, 18.13] & 0.38 [0.00, 1.00]\\
\midrule
G/L & $\pi_{0.5}$ & OFT-S & 7.25 [$-$1.75, 16.00] & 9.50 [0.25, 18.25] & $-$2.25 [$-$6.25, 0.00]\\
 & $\pi_{0.5}$ & X-VLA & $-$4.00 [$-$12.50, 4.00] & $-$3.50 [$-$12.25, 4.75] & $-$0.50 [$-$1.50, 0.00]\\
 & $\pi_{0.5}$ & SmolVLA & 18.75 [6.50, 30.26] & 17.25 [5.25, 28.75] & 1.50 [0.00, 4.25]\\
 & OFT-S & X-VLA & $-$11.25 [$-$21.50, $-$1.50] & $-$13.00 [$-$23.25, $-$3.00] & 1.75 [0.00, 5.25]\\
 & OFT-S & SmolVLA & 11.50 [$-$0.76, 23.25] & 7.75 [$-$4.25, 19.00] & 3.75 [0.00, 10.50]\\
 & X-VLA & SmolVLA & 22.75 [13.50, 32.00] & 20.75 [11.49, 30.25] & 2.00 [0.00, 5.25]\\
\bottomrule
\end{tabular*}
\end{table}

\paragraph{Preserving a comparison or preserving the mean.}\label{app:balance69}
Suppose a benchmark usually compares the separately fitted systems. It now requires both policies to follow one common schedule. Take the original margin $H_s(S_s)-H_t(S_t)$ as the reference. This is a choice of estimand. A benchmark rewarding the best joint score would use a different criterion.

On calibration, let $a=H_s(S_s)-H_s(S_t)$ and $c=H_t(S_t)-H_t(S_s)$. Both are nonnegative. Give both policies $S_s$ with probability $\lambda$ and $S_t$ otherwise, using the same draw for both. Relative to the reference, the expected margin shifts by $\lambda c-(1-\lambda)a$. Hence $\lambda=a/(a+c)$ keeps the margin unchanged and costs both policies $ac/(a+c)$. If $a+c=0$ a fair coin suffices. This balances expected losses over draws. A particular draw can still move the margin.

\paragraph{The least costly way to balance two policies.}
We can also design a new schedule. Write $u$ and $v$ for the two calibration gain vectors. Let $h_b$ be the capped sum in \cref{sec:recipe}. The least common loss among random schedules preserving the calibration margin, before conversion to a percentage, is
\[
 \max_{0\le q\le 1} F(q),\qquad
 F(q)=q h_b(u)+(1-q)h_b(v)-h_b(qu+(1-q)v).
\]
Indeed, each $F(q)$ is the minimum weighted loss for the two policies, hence a lower bound on any equal loss. To attain the bound, take a maximizing $q$. The function is the lower envelope of the affine weighted losses of feasible schedules. At an interior maximum the active slopes bracket zero. A slope is the first loss minus the second, so mixing two active schedules to attain zero slope equalizes the two losses. If the maximum is zero, $F(1/2)=0$ and \cref{thm:share} gives a common optimum. For any distribution over schedules, the larger expected loss is at least the weighted average and hence at least $F(q)$. This proves optimality for the maximum of the two expected calibration losses as well. The guarantee uses the recorded calibration gains alone.

We evaluate $F$ at both endpoints and every crossing of two weighted group gains, including crossings with zero. Between crossings the order and signs are fixed, so $F$ is affine. We use the midpoint of the maximizing interval. We break ties by $u-v$ and by $v-u$ to obtain the extreme slopes. An unused slot has both scores zero. A group with weighted gain zero can beat that slot on the secondary score. If both scores vanish we leave the slot empty. We split any remaining cutoff ties uniformly. This constructs a distribution over feasible schedules without ever exceeding the cap.

\begin{table}[!htbp]\centering
\caption{\textbf{Two aims for a common schedule.} Each entry shows the absolute shift of the expected test margin and the mean loss in score against separate fits, both in points. We average after taking absolute values over one, ten and six policy pairs. Coin draws either member's schedule equally. Reweight changes its probability to preserve the calibration margin. Pair fit maximizes the pair average. Balance minimizes the larger calibration loss. The last two rules fit a schedule for each pair.}\label{tab:balance69}
\small
\begin{tabular*}{\linewidth}{@{\extracolsep{\fill}}lrrrr@{}}
\toprule
Study & Coin & Reweight & Pair fit & Balance\\\midrule
PRO & 3.19 / 6.94 & 0.35 / 6.62 & 4.73 / 4.63 & 0.26 / 4.63\\
Spatial and Object & 3.23 / 1.30 & 2.03 / 0.55 & 0.96 / $-$0.61 & 1.55 / $-$0.28\\
Goal and Long & 4.21 / 3.30 & 1.93 / 2.38 & 0.84 / 0.69 & 2.01 / 1.29\\
\bottomrule
\end{tabular*}
\end{table}

On both Plus panels Pair fit moved expected margins less and scored higher on average than Balance. Pairs share policies and test tasks. At the same cap on Goal and Long, Coin, Reweight, Pair fit and Balance used an expected 96.00, 95.87, 96.71 and 98.50 extra views per policy, averaged across pairs.

\paragraph{One draw.}
Let $\Delta$ be the test margin under a common draw minus the expected margin under separate fits. On PRO, Balance fixes six tasks and picks Object Task 0 or 2 with probabilities $17/21$ and $4/21$. The lead changes from 197 successes out of 486 to 190 or 220. Thus $\Delta$ is $-1.44$ or $+4.73$ points. \Cref{tab:balance69} reports $|\mathbb{E}\Delta|=0.26$. A benchmark drawing one schedule incurs $\mathbb{E}|\Delta|=2.07$ on average. For Reweight these values are 0.35 and 13.24. The archive enumerates the draws in \texttt{review-controls/compare/draws.py}.

\subsection{What to measure when calibration is costly}\label{app:budget68}
We reranked the same 14 Task groups on PRO and 20 displaced-arm groups on each Plus panel. All test groups remained in the score. The priority classes were chosen post hoc. Pooling calibration gains on Spatial and Object alone also favors arm changes for Goal and Long. Across the four common checkpoints at the usual limits, Look gained 91 successes on 640 arm pairs and lost 118 on 640 layout pairs. Ranking within that class still requires the recipient's Goal and Long data.

\Cref{fig:CalCost77} shows the success of each ranking at equal calibration cost and what further calibration runs add.

\sheetplate{AirDive_Charts77}{11}{\textbf{Which calibration runs pay off?} \textbf{a}, Success when groups are ranked by Direct failures, Look successes or Look minus Direct on matched starts (filled marks, \cref{tab:equalcal68}). These three rankings use the same number of calibration runs and rank only the 14 Task groups on PRO or the 20 groups with a displaced arm on Plus. Pool peers ranks all groups from the other policies' records and needs no new runs from the recipient. It scores highest on Spatial and Object, where the limits are 330 and 420 steps. \textbf{b}, Success of the first choice in each heading minus the second. The first two blocks calibrate every group and spend more runs on the recipient (\cref{tab:cost69}). The last three keep the number of runs fixed (\cref{tab:equalcal68,tab:cal65}). Lines are 95\% intervals over tasks. Filled marks in \textbf{b} have intervals above zero. On PRO, four pairs per group add 12.99 points over Pool peers. The next four add 0.56, and that interval includes zero.}{fig:CalCost77}

\begin{table}[!htbp]\centering
\caption{\textbf{Equal calibration executions per policy.} We rank by Direct failures (D), Look successes (L), or Look minus Direct successes on the same half of the starts (Paired) or complementary halves (Split). D and L each use every start once. All rules fill seven groups on PRO or ten on Plus except Positive, which retains only positive paired gains. Scores are successes per 100 at each study's primary limit. Brackets give conditional 95\% task intervals.}\label{tab:equalcal68}
\small\setlength{\tabcolsep}{3pt}
\begin{tabular*}{\linewidth}{@{\extracolsep{\fill}}lrrrrrrr@{}}
\toprule
Study & Runs & D & L & Paired & Paired $-$ L & Paired $-$ Split & Positive\\\midrule
PRO & 168 & 54.43 & 49.60 & 57.62 & 8.02 [1.93, 15.51] & 0.01 [$-$0.06, 0.10] & 57.62\\
Spatial and Object & 160 & 75.02 & 78.20 & 78.27 & 0.07 [$-$1.04, 1.31] & 0.03 [$-$0.06, 0.11] & 78.10\\
Goal and Long & 160 & 65.48 & 69.15 & 69.72 & 0.56 [$-$0.38, 1.86] & 0.04 [$-$0.11, 0.19] & 69.56\\
\bottomrule
\end{tabular*}
\end{table}

We averaged schedules over all 924 choices of six of twelve starts on PRO and all 70 choices of four of eight on Plus, using the same numerical ranks across groups and policies. On identical paired records, switching from Look successes to net gain raised the PRO score by 7.38 [2.48, 13.25]. The comparison with Split leaves the benefit of matching starts for ranking uncertain. Pairing is needed here to count individual rescues and disruptions.

On Goal and Long, L and Paired used 620 and 310 expected calibration views across four policies. Both made 400 test offers, yielding 396.32 and 394.22 views. Positive made 299.43 offers and used 294.28 views. Matching execution counts leaves image use and elapsed time free to vary.

\paragraph{When is target calibration worth the runs?}
Pooling all other policies' calibration records scored 44.03 on PRO, 79.06 on S/O and 65.78 on G/L. We take those records as given. For one recipient, suppose we expect $N$ future requests spread evenly across groups and would spend up to $v$ calibration runs per extra success. Adding $k$ Direct--Look pairs in each of $G$ groups costs $C=2Gk$ runs. The expected gain over the current schedule must exceed $100C/(Nv)$ successes per 100 to justify that cost. This comparison ignores differences in time and image use.

\Cref{tab:cost69} illustrates the calculation with held-out gains averaged over samples without replacement. Each new schedule uses only the recipient pairs in its row. A decision before collection needs an independent forecast. On PRO, doubling the sample from four to eight pairs cost another 216 runs. The gain interval includes zero, so even a large workload may fail to cover that cost.

\begin{table}[!htbp]\centering
\caption{\textbf{Break-even $Nv$ at the observed gains.} Policies and groups receive equal weight. We divide $100C$ by the unrounded gain where positive. Brackets give conditional 95\% intervals from resampling whole tasks.}\label{tab:cost69}
\small
\begin{tabular*}{\linewidth}{@{\extracolsep{\fill}}llrrr@{}}
\toprule
Study & Change in pairs per group & New runs $C$ & Gain per 100 & Break-even $Nv$\\\midrule
PRO & Pool to 4 & 216 & 12.99 [5.85, 20.48] & 1,663\\
S/O & Pool to 4 & 320 & $-$1.32 [$-$3.35, 0.66] & \textemdash\\
G/L & Pool to 4 & 320 & 3.47 [0.55, 6.56] & 9,216\\
PRO & 4 to 8 & 216 & 0.56 [$-$0.02, 1.22] & 38,370\\
\bottomrule
\end{tabular*}
\end{table}

We used 10,000 draws per study, coupling the sampled starts across policies and branches within each group. We averaged the assignment probabilities before computing conditional task intervals. The policies can leave slots unused. For example on G/L the four-pair schedules made 373.63 expected offers against 400 for pooling. The archive reports all calibration sizes, calls, offers and available view counts in \texttt{review-controls/handoff/tables/depth\_scores.csv}. These draws quantify sensitivity within the original samples.

\paragraph{An illustrative replacement decision.}
Suppose a team has both sets of calibration records. Replacing a schedule costs the equivalent of $c$ successes per 100. For each group we sort calibration identifiers as strings. In fold $j$ we withhold start $j$ in every group, fit the two schedules on the rest, then score borrowing on those omitted starts. If the mean loss exceeds $c$, choose Own. Otherwise keep the donor's schedule. We refit on all calibration starts before scoring on the original test set. A realized loss equal to $c$ favors keeping the schedule by convention.

\begin{table}[!htbp]\centering
\caption{\textbf{Replacing an inherited schedule.} We give equal weight to the 34 directed exchanges of \cref{tab:margins68}. A replacement pays when the measured test loss exceeds $c$. Net gain subtracts $c$ for each replacement and compares with keeping every schedule. In-sample chooses by loss on the same calibration starts used for fitting.}\label{tab:decision68}
\small
\begin{tabular*}{\linewidth}{@{\extracolsep{\fill}}rrrrrrrr@{}}
\toprule
& & \multicolumn{3}{c}{Leave one out} & \multicolumn{3}{c}{Net gain per 100}\\
\cmidrule(lr){3-5}\cmidrule(l){6-8}
$c$ & Would pay & Chosen & Missed & Unneeded & Leave one out & In-sample & Replace all\\\midrule
0 & 24 & 31 & 0 & 7 & 4.71 & 4.68 & 4.68\\
5 & 15 & 15 & 1 & 1 & 1.96 & 1.72 & $-$0.32\\
10 & 6 & 7 & 0 & 1 & 0.70 & 0.70 & $-$5.32\\
\bottomrule
\end{tabular*}
\end{table}

The prices illustrate choices after viewing these studies. They are not measured deployment costs. At $c=5$, 19 of 34 task intervals for the directed losses contained five. In 1,000 repetitions with the starts permuted independently within groups, three decisions varied and 916 permutations changed at least one decision. The mean number missed rose to 2.37 and the mean net gain fell to 1.90. The reordering tests fold sensitivity. It supplies no independent tasks. Full results for both limits and both corrections on Plus are in the accompanying tables.

\subsection{Retrospective forecasts from Spatial and Object}\label{app:price70}
Can earlier gains tell us whether to collect data for a new task family? We use the four checkpoints common to both panels at the usual limits. We fixed the rule after seeing aggregate results and recorded its decisions before computing these contrasts.

\paragraph{What the team has.}
For each recipient we have eight Direct--Look pairs per group from each of its three peers on Goal and Long (1,920 runs). Pool their gains or collect four pairs per group from the recipient (320 runs). Offer Look to at most ten positive groups, splitting cutoff ties. We average over all 70 choices of four ranks out of eight, using the same ranks across groups. Sampling ranks separately per group in \cref{tab:cost69} gives a mean gain of 3.47 instead of 3.43.

\begin{figure}[!htbp]\centering
\includegraphics[width=\linewidth]{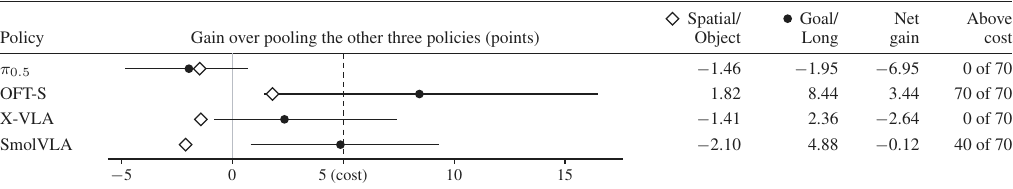}
\caption{\textbf{Earlier tasks underestimate the gain for OFT-S.} Diamonds give the gain of four policies on Spatial and Object at 220 or 280 commands. Circles give it on Goal and Long, with 95\% intervals over tasks. Net gain subtracts the illustrative five-point cost. The last column counts how many of the 70 choices of calibration starts clear that cost at fixed test starts across both families.}\label{fig:price70}
\end{figure}

\paragraph{What the team predicts.}
Predict the gain over pooling from 5,760 runs on Spatial and Object. Buy calibration only if this forecast exceeds $c=32{,}000/(Nv)$. Collecting this archive just for these decisions would add 1,440 runs each. Both options use target tasks. Only the purchase decision transfers.

\paragraph{What happened.}
At $c=5$ ($Nv=6{,}400$) all four Spatial and Object forecasts favor pooling. \Cref{fig:price70} contrasts these forecasts with the gains measured on Goal and Long. Pooling scores 65.78. Refitting all four scores 69.21, a net change of $-1.57$ [$-4.50,1.50$] after cost. Intervals use 10,000 paired draws of 20 tasks, holding forecasts, schedules and checkpoints fixed.

OFT-S gained 18.92 on Goal but lost 2.04 on Long. At fixed test starts its gain across both families exceeded five for all 70 fits (6.83 to 9.25). SmolVLA exceeded five for 40 fits despite a mean of 4.88. Neither other policy exceeded five. These overlapping fits measure sensitivity to calibration.

Only OFT-S has a positive forecast from Spatial and Object (\cref{tab:returns71}). For $0\le c<71{,}181/39{,}200\approx1.816$ we buy it alone. It scores 67.89 across policies against 66.64 for one random purchase, a difference of 1.25 [$-0.11,2.79$]. Both cost 320 runs and 157.5 expected calibration views. Test views total 392.42 and 385.83 in expectation.

\begin{table}[!htbp]\centering
\caption{\textbf{What would 320 runs buy?} Four overlapping Goal and Long comparisons. Runs sum new executions across recipients. Net is mean score minus Pool minus $5\,{\times}\,\mathrm{Runs}/1{,}280$. Paired gain compares the two 320-run choices.}\label{tab:returns71}
\small\setlength{\tabcolsep}{5pt}
\begin{tabular*}{\linewidth}{@{\extracolsep{\fill}}lrrr@{}}
\toprule
Recalibrate & Runs & Score & Net [95\%]\\\midrule
None (Pool) & 0 & 65.78 & 0.00\\
\hline\tabbase{One at random} & 320 & 66.64 & $-$0.39 [$-$1.12, 0.38]\\
\tabalt{OFT-S only} & 320 & 67.89 & 0.86 [$-$0.89, 2.88]\\
\textbf{Paired gain} & 0 & $+1.25$ & \cellcolor{gainbg}$+1.25$ [$-$0.11, 2.79]\\\hline
Arm only (post hoc) & 640 & 69.56 & 1.28 [$-$1.57, 4.33]\\
All groups & 1,280 & 69.21 & $-$1.57 [$-$4.50, 1.50]\\\bottomrule
\end{tabular*}
\end{table}

\paragraph{Calibrating fewer groups.}
At the same price per run, Positive in \cref{tab:equalcal68} spends 2.5 points on 160 runs per policy and scores 69.56. The comparison with all groups uses 294.28 versus 367.32 expected test views. Subtracting just the success rates gives 0.35 [$-0.04$, 0.72] with the same paired task draws. After cost it gains 1.28 [$-1.57,4.33$] over pooling and 2.85 [2.46,3.22] over refitting all groups. We chose the arm groups post hoc. The price excludes test views and time. To verify forecasts alone run \verb|python3 -B check.py --source-only| in \texttt{review-controls/handoff-cost/}.

\section{When the robot finishes before a restart}\label{app:art65}
\paragraph{Selection.}
We screened all 90 LIBERO-90 commands for a single open, close or turn action, excluding compound instructions. This gives six drawer tasks, two microwave tasks and three stove tasks in ten kitchens. Both checkpoints were trained on LIBERO-130. Earlier testing used these tasks with another controller. We take 18 of the 50 released starts per task in a fixed hash order, eight for calibration and ten for testing. Each start has two checkpoints, $\pi_{0.5}$ and OFT-R, and three branches. One runs without correction. The two others replay the control in the simulator and restart if unsolved after 350 steps or, as a diagnostic, after 65. After ten settling commands we count every command, including replay and return motions. We record the first native success and score the same trajectory at 520 and 780 steps. Each schedule takes up to three tasks with positive calibration gains and splits cutoff ties. Intervals resample the ten kitchens 10,000 times, keeping the tasks in each kitchen together.

\paragraph{A reversal on one drawer.}
On 110 shared test starts the two checkpoints solved 213 of 220 cases by step 350. At 520 steps neither fitted schedule selects a late restart. Offering one on every case triggers only seven restarts (\cref{tab:art65}). At 780 steps the loss from borrowing is 0.45 per 100 (0.00 to 1.50). For the early gate at step 65 and the usual limit, borrowing wins 216 cases against 211, a gain of 2.27 per 100 (0.00 to 5.77). All of the difference comes from opening the bottom drawer in one kitchen. On calibration, restarting raises $\pi_{0.5}$ from 7/8 to 8/8 and leaves OFT-R at 7/8. On the ten test starts it lowers $\pi_{0.5}$ from 10 to 7 and raises OFT-R from 8 to 10. Both policies reach the gate on all ten starts. Borrowing thus avoids three failures and adds two successes.

\paragraph{Integrity and timing.}
The 198 starts matched across all six branches in scene and state. The 792 replayed prefixes matched in commands, proprioception and success checks. All six image digests agreed on 152 starts. We kept all 198. Before the first completed trajectory, two calibration starts failed to load assets. We kept the four technical records, fixed the resource paths and ran the original list. Omitting both affected starts leaves the mean losses at 520 steps unchanged. Each online control used one of two A800 GPUs with five concurrent clients per checkpoint. Across all 198 direct runs per checkpoint, including calibration, the 95th percentile time to move 1\,mm after settling was 0.88\,s for $\pi_{0.5}$ and 0.24\,s for OFT-R. Including environment setup raises the times to 5.79 and 5.16\,s. Both clocks include queueing and exclude loading the model. All controls moved. We exclude the replayed branches from these latency estimates.

\begin{table}[!htbp]\centering
\caption{\textbf{When does a restart get a chance?} Each row covers 110 test starts. We offer a restart on every start and count actual triggers and successes. A restart fires only if the task remains unsolved at its gate. Base runs without a restart. Late and Early restart at steps 350 and 65. The additional starts come from outside the official filtered set.}\label{tab:art65}
\small
\begin{tabular*}{\linewidth}{@{\extracolsep{\fill}}llrrrrrrrr@{}}
\toprule
& & \multicolumn{2}{c}{Restarts} & \multicolumn{3}{c}{Successes at 520} & \multicolumn{3}{c}{Successes at 780}\\
\cmidrule(lr){3-4}\cmidrule(lr){5-7}\cmidrule(lr){8-10}
Starts & Policy & 350 & 65 & Base & Late & Early & Base & Late & Early\\\midrule
Official & $\pi_{0.5}$ & 2 & 90 & 108 & 109 & 103 & 108 & 110 & 103\\
 & OFT-R & 5 & 79 & 106 & 106 & 106 & 106 & 107 & 107\\
\midrule
Additional & $\pi_{0.5}$ & 5 & 91 & 106 & 107 & 106 & 107 & 109 & 106\\
 & OFT-R & 0 & 81 & 110 & 110 & 104 & 110 & 110 & 106\\
\bottomrule
\end{tabular*}
\end{table}

\paragraph{Other physical starts.}
The original files contain 100 states per task, 50 of which match the official filtered states exactly. In a separate diagnostic we selected ten of the other 50 per task by a fixed hash order. We made no replacements. All 110 resets were valid and distinct from the 198 original resets after settling. All six branches ran on each. Commands and proprioception matched across all 440 replayed prefixes. All six initial images matched on 82 starts. On the bottom drawer, the early restart now raises $\pi_{0.5}$ from 9/10 to 10/10 and lowers OFT-R from 10/10 to 9/10. This check of the specific drawer is retrospective. It illustrates the uncertainty of choosing a schedule from a few examples.

\paragraph{Holding out a mechanism during calibration.}
For each checkpoint we used only the calibration starts of two mechanisms to choose a single restart time for the third. We took the better of the two gates when it had positive gain, sharing positive ties. The choice for drawers used 40 starts, the choice for microwaves 72 and the choice for stoves 64. At 520 steps all six choices leave the policy alone. At 780 steps, on the 220 additional test cases, direct control solves 217, the recipient's choice solves 218 and the other checkpoint's choice solves 219. Both rules assign 140 cases to a gate. Borrowing triggers five restarts instead of two and rescues one more case for $\pi_{0.5}$, on the top drawer. The loss is $-$0.45 per 100 ($-$1.15 to 0.00). Requiring a gate even for nonpositive gains leaves both choices at 219. Assigning a gate does not ensure the robot reaches it.

\section{What was fixed before the outcomes}\label{app:fixed}
\Cref{tab:fixed} lists the studies behind \cref{sec:experiments}. The archived digests check the integrity of local records. They supply no independent timestamp. The comparisons in \cref{app:shared67,app:fixed67,app:cheap67,app:ties67} reuse these records after inspection of the results. Their intervals describe individual contrasts without adjustment for multiple comparisons.

\begin{table}[!htbp]\centering
\caption{\textbf{Studies, rules and results.} Requests count starts with one instruction. A dash marks a study without a fixed rule, whose results are exploratory.}\label{tab:fixed}
\small
\begin{tabular*}{\linewidth}{@{\extracolsep{\fill}}lrllr@{}}
\toprule
Study & Requests & Fixed in advance & Result & Details\\\midrule
Two learned policies & 810 & Rules and analysis, test on 486 & Own schedule wins & \ref{app:vla61}\\
Five policies, two steps & 720 & Rules and analysis, test on 400 & Both lose at $1.5\times$ & \ref{app:five62}\\\midrule
Goal and Long & 715 & Rules and analysis, test on 395 & \cref{tab:cross65} & \ref{app:families65}\\
Repeat sessions & 40 & One test start per group & \cref{tab:repeat65} & \ref{app:families65}\\
Second run & 886 & Plan and analysis, first results known & \cref{tab:pro76,tab:new76} & \ref{app:second76}\\
Articulated objects & 198 & Two gates, test on 110 & Few late restarts & \ref{app:art65}\\
Other initial states & 110 & Same source rules & \cref{tab:art65} & \ref{app:art65}\\\midrule
Swapped cans & 48 & \na & 32 rescues against four & \ref{app:can-protocol}\\
Bowl rims & 40 & Starts and plans & One grasp solves all 40 & \ref{app:rim57}\\
Missing depth & 72 pairs & Threshold, for the last 16 & 85 views saved & \ref{app:depth-protocol}\\
Two selectors & 48 & Order of the trials only & Some tied schedules lose & \ref{app:motion58}\\
First image & 1,200 & Rule and analysis, test on 600 & No clear gain over even & \ref{app:camera61}\\\midrule
Reversals in four studies & 160 & \na & Five of 34 ordered pairs & \ref{app:rankproof}\\
Local against Green & 16 & Pair and quotas & No reversal & \ref{app:repeat56}\\\bottomrule
\end{tabular*}
\end{table}

\apxpart{Grasp choice and tied schedules}
\section{Cans and bowls}\label{app:cans63}
The archive gives can and bowl records in \texttt{review-controls/examples/} and depth records in \texttt{review-controls/depth/}.
\subsection{Exchanging the cans and changing the instruction}\label{app:can-protocol}
\paragraph{Starts.}
Two LIBERO-90 scenes give six resets each. For each reset we exchange only the planar positions of the alphabet soup and tomato sauce cans before settling and keep the orientations and all other objects. We request each product on both layouts, which gives 24 images and 48 requests. The exchange moves objects outside their usual sampling regions. We keep every layout and read the results as a controlled intervention on these two products.

\paragraph{Matched runs.}
For each request we run three branches in shuffled order and restore the start for each run. Digests of the state, the calibrated RGB-D input, the first preview and the common 20-step motion that clears the camera match in all 48 triples. The controller always receives the instruction.

\paragraph{From a component to a grasp.}
We project the initial RGB-D frame onto a virtual overhead raster and fill holes within two pixels. For packaged goods we take connected components of at least 100 pixels between 5 and 195\,mm above the table, estimate the height by the 98.7th percentile, and average the lid color over points no more than 6\,mm below it. Local keeps the largest component with the requested name. Joint pools the components called soup or sauce before it merges names. Given two components whose lid scores $R-B$ differ by more than 0.002, it assigns the larger score to soup. Otherwise the labels of the detector stand. Both use the same grasp routine, centered on the central 96\% of lid points. The overhead branch takes one new frame after clearing and reruns the default routine. We hold it fixed throughout.

\begin{table}[!htbp]
\begin{minipage}[t]{0.47\linewidth}\centering
\captionof{table}{\textbf{The two rules share only three rescues.} A 1 denotes native success. The last column names whose failure overhead corrects.}\label{tab:trips}
\small\setlength{\tabcolsep}{2.6pt}
\begin{tabular*}{\linewidth}{@{\extracolsep{\fill}}cccrl@{}}
\toprule
Local & Joint & Overhead & Count & Who benefits?\\\midrule
0 & 1 & 1 & 29 & Local only\\
0 & 0 & 1 & 3 & Both rules\\
1 & 0 & 1 & 1 & Joint only\\
1 & 1 & 1 & 11 & Neither, all succeed\\
0 & 0 & 0 & 4 & Neither, all fail\\\bottomrule
\end{tabular*}
\end{minipage}\hfill
\begin{minipage}[t]{0.49\linewidth}\centering
\captionof{table}{\textbf{An empty match can hide two graspable cans.} Successes by request. The detector calls both cans soup whenever it finds two.}\label{tab:palette}
\small\setlength{\tabcolsep}{2.6pt}
\begin{tabular*}{\linewidth}{@{\extracolsep{\fill}}lrrrrr@{}}
\toprule
Request & Inputs & Local & Joint & Overh. & Green\\\midrule
Soup, two found &22&12&20&22&22\\
Sauce, two found &22&0&20&22&22\\
None found &4&0&0&0&0\\\bottomrule
\end{tabular*}
\end{minipage}
\end{table}

\paragraph{Where the rescues come from.}
The rescue sets of the two rules share three requests and span 33 (\cref{tab:trips}). When the detector finds two cans it calls both soup, so Local finds no match for sauce. That accounts for 22 of its 32 rescues (\cref{tab:palette}). On soup requests overhead rescues ten for Local and two for Joint. The numbers of gains are 32 and four, with three shared and 33 in the union. For nested sets of gains without disruptions, a shared schedule exists at every budget. Here both rules have an exclusive gain, and sharing fails exactly for budgets above three and below 33. The best shared schedule then loses one success in total.

\paragraph{Position.}
\cref{tab:protocol-can} splits the counts by scene and arrangement. For Local, exchanging the cans adds five successes on task 46 and removes five on task 50, so the equal totals of six hide both changes. Moving from Local to Joint changes 32 command streams, gains 29 successes and loses one.

\begin{table}[!htbp]\centering
\caption{\textbf{Successes by arrangement and request.} Each arrangement has six resets per row. The last two columns count requests for which Local finds zero or two components with the requested name.}\label{tab:protocol-can}
\small
\begin{tabular*}{\linewidth}{@{\extracolsep{\fill}}llrrrrrrrr@{}}
\toprule
& & \multicolumn{3}{c}{Original} & \multicolumn{3}{c}{Exchanged} & \multicolumn{2}{c}{Components}\\\cmidrule(lr){3-5}\cmidrule(lr){6-8}\cmidrule(l){9-10}
Scene & Task and product & Local & Joint & Overhead & Local & Joint & Overhead & Zero & Two\\\midrule
1 & 46 Soup  & 0&5&5 &5&4&5 &2&10\\
1 & 49 Sauce & 0&5&5 &0&4&5 &12&0\\
2 & 50 Soup  & 6&6&6 &1&5&6 &0&12\\
2 & 54 Sauce & 0&6&6 &0&5&6 &12&0\\\midrule
& Total &6&22&22 &6&18&22 &26&22\\\bottomrule
\end{tabular*}
\end{table}

\paragraph{Uncertainty.}
We draw six resets with replacement within each scene and keep the four requests and all branches of a reset together. The exact central 95\% intervals for differences in successes out of 48 are $[21,34]$ for Joint minus Local and $[-10,0]$ for Joint minus overhead. They condition on the two scenes.

\paragraph{Green.}
After seeing the crossover we tested a further rule on the first image. Green gives the soup label to the lid with the lower green intensity and falls back to Joint on ties or other component counts. It reproduces all 44 overhead successes, request by request. Its order agrees with eight separate development images, on which the largest soup value is 42.524 and the smallest sauce value 47.163. Of 48 decisions, 44 reuse Joint, two reuse another executed color rule and two required new executions. We chose Green after seeing the outcomes.

\subsection{Changing the contact on a bowl}\label{app:rim57}
\paragraph{Starts and rules.}
We use all ten LIBERO-Spatial instructions, each with four new starts (seeds 572216001 through 572216040). Every controller shares the fitter of the bowl rim, the resolver of the place named in the command, the estimate of the plate and the motion controller. Only the choice of the contact point differs (\cref{tab:rules63}). For a bowl center $x$, a plate center $d$ and an initial wrist $p$, the hand approaches $x+0.046u$ and releases at $d+0.046u$, in meters, where $u$ is the unit direction of the grasp. The limit of 220 steps includes a shared clearing move of at most 20 steps. We froze the starts and sealed the plans of three rules before we collected their overhead outcomes.

\begin{table}[!htbp]\centering
\caption{\textbf{Four ways to choose the contact.} Each rule solves equally many of the 40 starts from the first and from the overhead image. Gains and losses count starts whose outcome the overhead image changes.}\label{tab:rules63}
\small
\begin{tabular}{@{}lp{0.61\linewidth}rrr@{}}
\toprule
Rule & Direction $u$ & Solved & Gains & Losses\\\midrule
Near & Edge that faces the robot & 40 & 0 & 0\\
Reach & Minimize the sum of squared distances from the initial wrist to the two contacts & 37 & 0 & 0\\
Lateral & Side along the table's $y$ axis closer to the midline & 33 & 1 & 1\\
Clear & Of 16 directions, the one farthest from the nearest other bowl, ramekin, box, stove or cabinet, capped at 0.15\,m. Reach breaks ties & 33 & 1 & 1\\\bottomrule
\end{tabular}
\end{table}

\paragraph{Equal totals, different starts.}
Lateral gains on request 7, next to the cookie box, and loses on request 13, at the table center. Clear gains on 15 and loses on 35, both in the top drawer. We then form five blocks of eight requests with four views each and keep only the schedules that preserve the best score of Reach. Reach is indifferent on every request, so all $70^5=1{,}680{,}700{,}000$ schedules qualify. Lateral and Clear each score 32 to 34 on them. They tie on 660,275,000 schedules, and each wins on 510,212,500, on 90,037,500 of them by two. Near wins outright on every one.

\paragraph{Which part of the plan changed the outcome?}\label{app:hybrid57}
We selected all four changes in outcome. Crossing pickup and plate centers and, for Clear, direction gives $2\times4+2\times8=24$ runs. All eight original corners repeat exactly. On request 7, the overhead pickup estimate succeeds with either plate estimate. On 13, only the two overhead estimates together fail. For both drawer starts, direction alone decides the outcome at every pair of centers (\cref{tab:hybrid63,fig:rim57}).

\wideplate{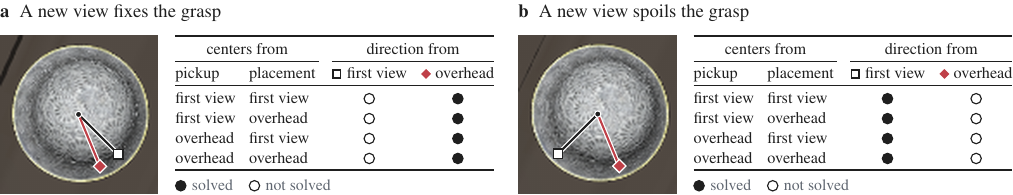}{\textbf{The approach direction decides the grasp.} Lines join the bowl center to contacts proposed from the first (square) and overhead (diamond) views. Changing the direction fixes the grasp in \textbf{a} and breaks it in \textbf{b}. Rows cross the pickup and placement centers from the two views (\cref{tab:hybrid63}).}{fig:rim57}

\begin{table}[!htbp]\centering
\caption{\textbf{Direction decides the two drawer starts.} F and O indicate the first and overhead views. FF through OO specify pickup and plate estimates in that order. Horizontal shifts in mm track the bowl center, plate center, contact relative to the bowl, and contact in world coordinates.}\label{tab:hybrid63}
\small
\begin{tabular*}{\linewidth}{@{\extracolsep{\fill}}llrrrrcc@{}}
\toprule
& & \multicolumn{4}{c}{Horizontal shift (mm)} & First direction & Overhead direction\\
Request & Rule & Bowl & Plate & Offset & Contact & FF, FO, OF, OO & FF, FO, OF, OO\\\midrule
7 & Lateral & 0.71 & 0.71 & 0.00 & 0.71 &\texttt{0011}&same\\
13 & Lateral & 0.66 & 1.14 & 0.00 & 0.66 &\texttt{1110}&same\\
15 & Clear & 1.27 & 0.84 & 17.95 & 18.91 &\texttt{0000}&\texttt{1111}\\
35 & Clear & 1.53 & 0.63 & 51.11 & 50.10 &\texttt{1111}&\texttt{0000}\\\bottomrule
\end{tabular*}
\end{table}

\subsection{Missing depth}\label{app:depth-protocol}
\paragraph{Layouts and masks.}
On generated LIBERO-PRO layouts we hide part of the depth image and keep color and calibration. Sixteen layouts change the support of a distractor bowl. Each of 72 layouts gives two inputs that share the first image, the command and the feasible grasps. They differ in which hidden samples a second fit may use. For a drawer the mask removes the samples in a box around the drawer rim, 145 to 235\,mm above the table. For the other supports it removes heights of 40 to 104\,mm. In three of the four panels one input keeps a narrow band of heights hidden, and its partner hides equally many samples elsewhere in the image.

\paragraph{The refit rule.}
Choose the grasp closest to 50\,mm above the requested support. Refit if the sole feasible grasp misses this height by more than 12\,mm. Request a view if the fit yields no unique plausible grasp. Of 144 masked inputs, 32 have no feasible grasp, six have several and 106 trigger a refit on 53 drawer layouts. All 21 refits with one raw candidate requested a view. All 85 with two skipped it. Counting candidates reproduces the requests and leaves the role of support checks unresolved.

One triggered input lacks an immediate view branch. The remaining 105 enter \cref{tab:refit}. Ten refit executions also serve as selective runs without a view, leaving 305 distinct executions across the three rows.

\begin{table}[!htbp]\centering
\caption{\textbf{Twenty views recover all native gains.} Successes on 105 triggered inputs. Stable requires that the placement holds without interruption while the hand opens and withdraws.}\label{tab:refit}
\small
\begin{tabular*}{0.8\linewidth}{@{\extracolsep{\fill}}lrrr@{}}
\toprule
Rule & Views & Native & Stable\\\midrule
Refit only &0&85&76\\
Overhead at once &105&105&91\\
Refit, then overhead if needed &20&105&92\\\bottomrule
\end{tabular*}
\end{table}
On the 85 inputs without a view, both ways succeed natively. Six placements are stable only after refitting and five only after the direct view. Across all 144 masked inputs the selective rule succeeds on 110 with 21 views. On the 72 unmasked inputs it triggers three refits and uses no overhead views. All 72 succeed, 60 stably. The comparison on masked drawers does not establish a natural need for extra views.

\paragraph{A rule on visible pixels, on held-out layouts.}\label{app:twoviews}
A simpler rule asks for the view when hidden edge pixels exist, at least 75\% of them recover depth, and at most 460 valid points lie 45 to 60\,mm above the support. We chose its threshold on earlier panels and froze it before the last 16 layouts. There we require success on both inputs of a layout. With two views each, the refit rule solves 11 pairs and the pixel rule ten. Stable pairs are ten and nine. One layout explains both differences, and a conservative 95\% interval for the native difference is $-$23.93 to 37.93 points.

\section{Selectors, motion control and choosing from the first image}\label{app:selectors63}
\subsection{Two selectors on 48 starts}\label{app:motion58}
\paragraph{Starts.}
We generate 48 starts with consecutive seeds 582218001--582218048 and one instruction each. Four consecutive requests form a group. The twelve groups cycle through LIBERO-90 cans (tasks 46, 49, 55, 59), LIBERO-90 cartons and packets (52, 53, 56, 57) and LIBERO-Spatial bowls (0, 2, 4, 6 and 1, 3, 5, 8). Depth is native. Grocery groups alternate original and warm light. The layouts are new and the tasks are familiar. \cref{tab:set58} lists the settings. We froze the comparison of trial orders before collecting data. The analysis of transfer in \cref{app:motion58} is exploratory.

\begin{table}[!htbp]\centering
\caption{\textbf{Settings of the study with two selectors.}}\label{tab:set58}
\small
\begin{tabular}{@{}p{0.2\linewidth}p{0.75\linewidth}@{}}
\toprule
Images & First $384\times384$ RGB-D. Overhead $768\times512$ after the same clearing motion\\
Limits & 520 steps on groceries, 220 on bowls. First native success counts\\
Vision & Qwen3-VL-4B-Instruct, four-bit weights, greedy, five tokens. It names the crop that shows the first item of a known pair, or picks the lateral or near contact on a bowl\\
Geometry & The first item of a pair has the larger mean $R-B$ of the lid, by more than 0.002. Lateral grasp on bowls\\
Fallback & Detector label when there are not exactly two candidates\\
Direct tracking & Sends each waypoint to the operational-space controller\\
Feedback correction & Up to six extra steps at lowering and placement while the error exceeds 1\,mm\\
Predictive control & Six-step plan of a second-order model at every step, only its first move executed, at most 5\,cm per axis\\\bottomrule
\end{tabular}
\end{table}

\begin{table}[!htbp]\centering
\caption{\textbf{Every outcome with direct tracking and with predictive control.} Digits give first image / overhead for the four requests of a group. Feedback correction gives the same digits as direct tracking.}\label{tab:blocks58}
\small\setlength{\tabcolsep}{2.4pt}
\begin{tabular*}{\linewidth}{@{\extracolsep{\fill}}lcccclcccc@{}}
\toprule
& \multicolumn{2}{c}{Direct} & \multicolumn{2}{c}{Predictive} & & \multicolumn{2}{c}{Direct} & \multicolumn{2}{c}{Predictive}\\\cmidrule(lr){2-3}\cmidrule(lr){4-5}\cmidrule(lr){7-8}\cmidrule(l){9-10}
Group & Vision & Geometry & Vision & Geometry & Group & Vision & Geometry & Vision & Geometry\\\midrule
01 & \texttt{0011/0011} & \texttt{1111/1011} & \texttt{0011/0011} & \texttt{1111/1011} & 07 & \texttt{0011/0011} & \texttt{1111/1111} & \texttt{0011/0011} & \texttt{1111/1111}\\
02 & \texttt{0100/1100} & \texttt{0111/1011} & \texttt{0100/1100} & \texttt{0111/1011} & 08 & \texttt{0100/1100} & \texttt{0111/1111} & \texttt{0000/1000} & \texttt{0011/1011}\\
03 & \texttt{1111/1111} & \texttt{1100/1100} & \texttt{1111/1111} & \texttt{1100/1100} & 09 & \texttt{1111/1111} & \texttt{1100/1100} & \texttt{1111/1111} & \texttt{1100/1100}\\
04 & \texttt{0011/0011} & \texttt{0000/0010} & \texttt{0011/0011} & \texttt{0000/0010} & 10 & \texttt{0011/0011} & \texttt{0000/0010} & \texttt{0011/0011} & \texttt{0000/0010}\\
05 & \texttt{0010/0111} & \texttt{0000/0111} & \texttt{0010/0111} & \texttt{0000/0111} & 11 & \texttt{0010/0111} & \texttt{0000/0111} & \texttt{0010/0111} & \texttt{0000/0111}\\
06 & \texttt{1111/1111} & \texttt{1111/1111} & \texttt{1111/1111} & \texttt{1111/1111} & 12 & \texttt{1111/1111} & \texttt{1111/1111} & \texttt{1111/1111} & \texttt{1111/1111}\\
\bottomrule
\end{tabular*}
\end{table}

\wideplate{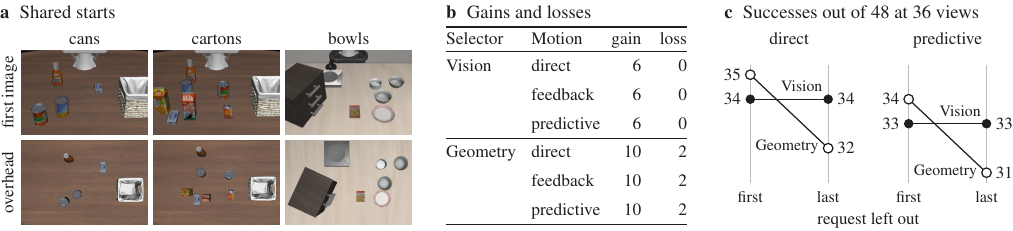}{\textbf{The selector decides which first successes change, across three motion controllers.} \textbf{a}, Shared starts. \textbf{b}, Gains and losses from the overhead image. \textbf{c}, Each group leaves out the first or last of its least useful requests for Vision. With direct or feedback motion Vision keeps 34 and Geometry moves from 35 to 32. Images are cropped and brightened.}{fig:motion58}

\paragraph{Motion.}
Correction changes the action stream on 170 runs and no first success. Prediction loses four first successes, all on one orange juice request, and matches the other 188 outcomes. It lowers some scores and leaves every gain and loss in place (\cref{tab:blocks58}).

\paragraph{What the model adds.}
Vision takes the first crop on all 49 grocery images with two candidates and the near contact on 30 of 32 bowl images. A fixed program with the first crop and the near contact repeats 94 of the 96 action streams. In the other two cases both contacts succeed. The replay reuses the 64 grocery choices and uses the executed near contact on all 32 bowl images. It recovers all 96 first-success flags and the reversal in \cref{app:nine58}. Both differing commands (\texttt{s09}, \texttt{s45}, first image) give success throughout withdrawal for either contact. Four other runs lack full follow-up.

\subsection{What a schedule tuned on Vision costs}\label{app:quota-speed}
\paragraph{A typical best schedule.}\label{app:typical61}
Every group and every cap admits a schedule that is best for both selectors. \cref{tab:caps} shows what happens when we tune on one of them. The shortest best schedules for Vision view six requests and give Geometry 32, four below its best of 36. Two further views can leave Vision unchanged and lower Geometry to 30. For the average we draw uniformly from all schedules that are best for the source with at most $b$ views per group. At three views the expected loss for Geometry is 3.30, and 99.3\% of the schedules lose at least one success. Resampling the four groups of each task family 20,000 times gives 1.86 to 4.56. When Vision must use exactly three views per group, the expected loss is 2.92. All 48 starts under one cap give worst losses of six from Vision to Geometry and four the other way (\cref{app:loss58}).

\begin{table}[!htbp]\centering
\caption{\textbf{Saving views does not avoid the loss.} Successes lost, summed over twelve groups, when each group may use one to four views. Fewest averages the best schedules of the source with the fewest views. Any averages all of them.}\label{tab:caps}
\small
\begin{tabular*}{0.8\linewidth}{@{\extracolsep{\fill}}llrrrr@{}}
\toprule
Transfer & Schedule of the source & 1 & 2 & 3 & 4\\\midrule
Vision to & Fewest & 2.0 & 2.0 & 4.0 & 4.0\\
Geometry & Any & 1.8 & 1.9 & 3.3 & 3.0\\
 & Worst & 3 & 4 & 6 & 6\\\midrule
Geometry to & Fewest & 0.7 & 1.3 & 0 & 0\\
Vision & Any & 0.7 & 1.3 & 0 & 0\\
 & Worst & 2 & 2 & 0 & 0\\\bottomrule
\end{tabular*}
\end{table}

\paragraph{How many views preserve a score and reverse the order?}\label{app:nine58}
With at most three views per group, Vision needs all six gains to reach 34. Geometry shares them and reaches 32. To win against 34 it needs three more gains. Quotas $(0,1,0,1,3,0,0,1,0,1,2,0)$ attain nine. Sort each group by Vision gain, breaking ties in order $(1,2,3,4)$ or $(3,1,2,4)$. Both give Vision 34. Geometry scores 32 and 35.

If we allow quotas that lower the best score of Vision, five views suffice. Only requests 14, 18, 38 and 42 (zero-based) improve Geometry relative to Vision. It needs three to erase its two-success deficit and win. Any three include 18 or 42, each behind two positive Vision gains in its group. Those two gains require two further views. The sets $\{12,16,17,19,36\}$ and $\{14,17,18,19,38\}$ use identical quotas and both maximize Vision at 30. Geometry scores 28 and 31. See \texttt{review-controls/final-contrasts/} for the enumeration.

\paragraph{How often, and on which tasks.}
With exactly three views per group, Vision has 2,359,296 best schedules. It wins on 1,517,568, loses on 239,616 and ties on 602,112. It scores 8 on cans, 10 on cartons and packets and 16 on bowls. Geometry ranges over 7 to 10, 11 to 14 and 12. Without bowls the scores are 18 against 18 to 24, without cans 26 against 23 to 26, and without cartons and packets 24 against 19 to 22. None of the three allows both winners, though each leaves a transfer loss of three to six.

\subsection{What changes after the hand withdraws}\label{app:sustained58}
After success we open the gripper for ten steps, lift for ten and hold for thirty if the budget allows all 50. The six conditions in \cref{tab:blocks58} yield 362 successes in 576 runs. Of the 350 with complete follow-up, 306 succeed throughout and 329 at step 50. An exploratory selector using lower green intensity or the near rim adds 96 runs and 81 successes. Of its 77 complete follow-ups, 70 succeed throughout and 72 at step 50. The archive includes all 672 records in \texttt{review-controls/withdrawal/}.

We score failures as zero and omit incomplete follow-ups from the corresponding paired comparison. Neither feedback correction nor prediction changes the overhead gain at first success. Requiring success throughout changes this agreement. For each controller switch, the gain differs from direct tracking on 8 of 46 requests for Vision and 10 of 48 for Geometry. At step 50 the counts are 4 and 6 of 46 for Vision, and 4 and 5 of 48 for Geometry, respectively.

\subsection{Transferring schedules chosen from the first image}\label{app:camera61}
Here each controller must choose which request to view from the first image alone. We fixed the starts, blocks, ranking rule, analysis and decision criteria before executing any of these starts.

\paragraph{Starts and controllers.}
We use 600 new LIBERO resets from 12 LIBERO-90 grocery tasks and ten LIBERO-Spatial tasks, and 600 official LIBERO-PRO states from the Position and Task variants of the ten Spatial tasks. LIBERO-PRO Object is left out because only seven of its 20 tasks contain both the requested product and its partner. Geometry, Vision and Local share the direct motion controller. For groceries they rank lid color, ask Qwen3-VL-4B about two crops, or take the detector label. For bowls they use a lateral grasp, let the model choose between two contacts, or take the contact farthest from its neighbors. Each start receives both branches of every controller, for 7,200 executions, and 60 starts are executed twice.

The LIBERO-PRO list excludes, per task, the states we found in the records of small development runs and failure reviews. All official states appear in other evaluations in this project. A first list contained 113 states used in development. We replaced it before any execution.

\paragraph{Ranking rule.}
A block holds four requests of one kind from at least two tasks. A controller first views requests for which it has no executable plan, then those without exactly two candidates, then the rest. Within a tier it views the least certain request first. Uncertainty is the gap in lid color for Geometry, the size of the chosen region for Local and the clearance of the grasp for both on bowls. Vision answers a second time with the crops or letters exchanged, and disagreement comes first. Remaining ties follow a random order fixed in advance. Nothing is fitted. The clearance is capped at 0.15\,m, which leaves many ties among bowls to this fixed order. It decided which request to view in 28, 72 and 52 (Geometry, Vision, Local) of the 150 held-out blocks.

\paragraph{Analysis.}
We split tasks into halves of 600 starts and report the held-out half with one view per block. The value of the rule is a controller's success under its own schedule minus its mean over all schedules of equal size, averaged over the three controllers. The transfer loss is a target's success under its own schedule minus its success under another controller's, averaged over the six ordered pairs. Intervals resample whole tasks within each benchmark 10,000 times. We test the transfer loss only if the lower limit of the value is above zero.

\begin{briefresults}{\textbf{When the step only adds a view, schedules from the first image do not separate.} Success (\%) on 600 held-out starts with one view per four requests. Even averages all schedules of that size.}{tab:camera61}
\begin{tabular*}{\linewidth}{@{\extracolsep{\fill}}lrrrrrr@{}}
\toprule
& & & \multicolumn{3}{c}{Schedule of} & \\\cmidrule(lr){4-6}
Policy & Never & Even & Geom. & Vision & Local & Always\\\midrule
Geometry & 74.3 & 74.7 & 75.0 & 75.2 & 75.0 & 75.7\\
Vision & 71.5 & 72.8 & 72.3 & 73.3 & 72.3 & 76.7\\
Local & 60.2 & 64.3 & 64.7 & 64.3 & 64.8 & 76.8\\\bottomrule
\end{tabular*}
\end{briefresults}
Three programs each get one extra view per four requests on 600 held-out starts. The hand clears the view whether or not a view is granted. Ranking by first-image cues gains 0.46 points over a uniform draw ($-0.80$ to 1.71, \cref{tab:camera61b}). These cues hardly tell which grasps a second view rescues.

\cref{tab:camera61} gives the success under each schedule on the held-out starts. \cref{tab:camera61b,tab:camera61c} give the value of the rule and the loss of each exchange. With one view per block and full hindsight, Geometry, Vision and Local would reach 77.0, 75.3 and 70.3\%.

\Cref{fig:Camera77} compares each program's own schedule with a uniform draw and with the schedules of the other two programs.

\sheetplate{AirDive_Charts77}{10}{\textbf{When the step only adds a view, schedules chosen from the first image stay close to a uniform draw.} \textbf{a}, Success of Geometry, Vision and Local on the 600 held-out starts used in all panels. Never and Always give no view and a view on every request. The four rows between them give one view per four requests. Even averages all schedules of that size, and the filled mark is the schedule that the program chose for itself. Vertical lines mark Never. \textbf{b}, The value of the rule is a program's own schedule minus Even. The transfer loss is its own schedule minus the schedule of another program. Each point averages the three programs or the six ordered pairs. The LIBERO and LIBERO-PRO rows split the first setting by benchmark. The last setting counts a success only if it holds for 50 steps. \textbf{c}, The loss for each pair with one view per block. Horizontal lines in \textbf{b} and \textbf{c} are 95\% intervals over tasks. Every interval includes zero, and two of them start at zero.}{fig:Camera77}

\begin{table}[!htbp]\centering
\caption{\textbf{Value of the rule and loss from transfer.} Successes per 100 requests with 95\% intervals over tasks. The first row is the primary analysis. The transfer loss is descriptive.}\label{tab:camera61b}
\small
\begin{tabular*}{\linewidth}{@{\extracolsep{\fill}}lrr@{}}
\toprule
Analysis & Value of the rule & Transfer loss\\\midrule
One view per block & 0.46 [$-$0.80, 1.71] & 0.42 [$-$0.36, 1.21]\\
\quad LIBERO & 0.61 [$-$1.63, 2.64] & 0.78 [$-$0.72, 2.31]\\
\quad LIBERO-PRO & 0.31 [$-$0.71, 1.82] & 0.06 [$-$0.33, 0.45]\\
Two views per block & 1.14 [$-$0.63, 2.84] & 0.94 [$-$0.45, 2.45]\\
One view, success held for 50 steps & 0.46 [$-$0.97, 1.90] & 0.81 [$-$0.25, 1.90]\\
\bottomrule
\end{tabular*}
\end{table}

\begin{table}[!htbp]\centering
\caption{\textbf{Loss for each ordered pair.} One view per block, held-out starts. $D$ is the worst loss of \cref{thm:loss} summed over the calibration blocks. $p$ is adjusted by Holm over the six pairs and two benchmarks and is descriptive.}\label{tab:camera61c}
\small
\begin{tabular*}{\linewidth}{@{\extracolsep{\fill}}llrrr@{}}
\toprule
Schedule of & Used by & Loss & $p$ & $D$\\\midrule
Geometry & Vision & 1.00 [0.00, 2.49] & 0.634 & 15\\
Geometry & Local & 0.17 [$-$1.67, 2.14] & 1.000 & 49\\
Vision & Geometry & $-$0.17 [$-$1.00, 0.67] & 1.000 & 20\\
Vision & Local & 0.50 [$-$1.83, 2.87] & 1.000 & 50\\
Local & Geometry & 0.00 [$-$0.66, 0.67] & 1.000 & 23\\
Local & Vision & 1.00 [0.00, 2.50] & 0.634 & 15\\
\bottomrule
\end{tabular*}
\end{table}
The rank correlation between $D$ and the held-out loss is $-$0.41 over the six pairs, with an interval from $-$0.94 to 0.82. This comparison is exploratory. Of 360 repeated executions, 0 changed their success, steps, commands or trajectory. The first Vision executions reuse the model's answers from the ranking pass. The repeats ask again and get the same answers.

\paragraph{Reading the result.} The interval for value includes zero. Under the prespecified analysis, we therefore report transfer estimates descriptively. Two views per block and success held for 50 steps lead to the same decision. This does not show that the rule is worthless or that its schedules transfer. The standard error of the value is about 0.65 per 100, and only a value near 1.8 would have been found with 80\% probability. The calibration half gave a value of 1.28 [0.32, 2.40] and a transfer loss of 1.64 [0.61, 2.85], and all 1,200 starts together give a value of 0.87 [0.05, 1.72]. These numbers are post hoc. The held-out half does not confirm them, and the fixed test uses only that half. The Position and Task scenes come from the same ten LIBERO-Spatial tasks, so the 21 held-out tasks are fewer than 21 independent scenes and the intervals may be too narrow. The sealed analysis stopped while writing its output file. A short script added afterwards writes the file and changes no number.

Two descriptions were made after the outcomes were known. Always taking the second view adds 8, 31 and 100 successes for Geometry, Vision and Local on the 600 held-out starts, and 15, 11 and 22 on the 600 calibration starts. Among the schedules with at most one view per block that are optimal in hindsight for one controller, the best choice costs another controller zero or one of 600 successes and the worst costs 11 to 56, depending on the pair.

\section{Reversals between tied schedules}\label{app:rankproof}
\paragraph{What do ties change?}\label{sec:ranking}
Five of 34 ordered program pairs admit either winner at fixed quotas (\cref{fig:ranking}). On PRO and Plus, 55 of 130 comparisons have a tie at a positive threshold. Only OFT-S versus SmolVLA with Restart admits either winner. None of the 37 Look ties does (\cref{thm:both,app:ties67}).

\subsection{Four studies, 34 ordered pairs}

\wideplate{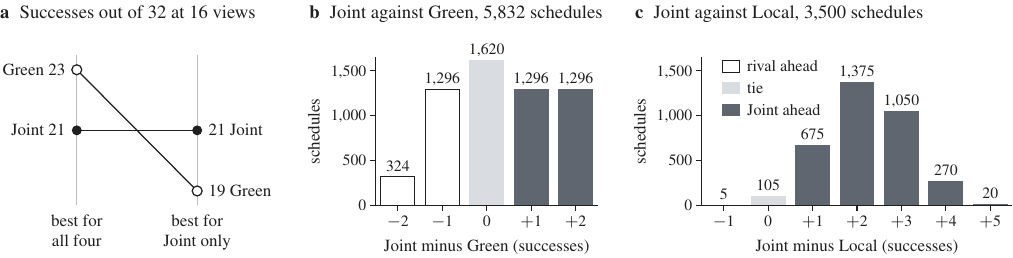}{\textbf{A pair can reverse without a change at the top.} \textbf{a}, The four programs are Local, Joint, Green and Visual. Local is first or tied on both schedules (\cref{tab:wit63}). \textbf{b,c}, Each schedule uses 16 views for both programs and maximizes Joint. The rival is Green ($R$) in development and Local ($N$) on new starts.}{fig:ranking}

\paragraph{Question.}
We take one policy as the reference and keep only the schedules that use the full quota of every block and give the reference its best score. A pair permits a reversal when some of these schedules put the reference strictly ahead of the rival and others put the rival strictly ahead. We ask this for every ordered pair within a study for which such schedules exist (\cref{tab:four63}). A reference that needs fewer views than the quota can have none. On the new resets Green is such a case, because extra views cost it successes. This analysis is exploratory. The pairs share policies and starts, so 34 is not a number of independent trials.

\begin{table}[!htbp]\centering
\caption{\textbf{The four studies.} All use the full horizon and native depth. Conditional applies the color test of Joint only when the two detected labels differ. Visual denotes the image-based selector for these trials.}\label{tab:four63}
\small\setlength{\tabcolsep}{3pt}
\begin{tabular*}{\linewidth}{@{\extracolsep{\fill}}lrllrr@{}}
\toprule
Study & Requests & Blocks and views & Policies & Pairs & Reversals\\\midrule
Development & 32 & 8 of four, two views & Local, Joint, Green, Visual & 12 & 3\\
New tasks & 48 & 12 of four, two views & Local, Joint, Green & 6 & 0\\
New resets & 48 & 12 of four, two views & Local, Conditional, Green & 4 & 0\\
Eight per block & 32 & 4 of eight, four views & Local, Joint, Green, Conditional & 12 & 2\\\midrule
Total & 160 & & & 34 & 5\\\bottomrule
\end{tabular*}
\end{table}

\paragraph{The five pairs.}
In development Joint, as reference, beats Green on 2,592 of its 5,832 best schedules and Visual on 396, and Green beats Visual on 90 of 648. With eight tasks per block Joint beats Local and Conditional on 3,390 of 3,500. The last two have the same margin on every schedule.

\paragraph{Development.}
Four resets cross two instructions with two layouts and two lights. The tasks put milk or juice in a basket (LIBERO-90 tasks 52 and 53) or butter or cream cheese on a tray (56 and 57). \cref{tab:allbits} lists the outcomes at five seconds, used in \cref{fig:pipe}, and at the full horizon, used in \cref{fig:ranking}. The four requests of \cref{fig:pipe} are block 2W at five seconds. The deadline applies to task success. We measure the onset of motion separately. To group requests by layout, the figure uses positions 1, 3, 2 and 4 of the table in that order. \cref{tab:wit63} gives the two schedules of \cref{fig:ranking}.

\begin{table}[!htbp]\centering
\caption{\textbf{Outcomes of the development study.} A cell gives four first outcomes, a slash and four overhead outcomes for the same requests. O and W mark original and warm light. Within a block the lower task number comes first, in the original and then the exchanged layout.}\label{tab:allbits}
\small\setlength{\tabcolsep}{3pt}
\begin{tabular*}{\linewidth}{@{\extracolsep{\fill}}l*{8}{c}@{}}
\toprule
&\multicolumn{4}{c}{Original light (O)}&\multicolumn{4}{c}{Warm light (W)}\\\cmidrule(lr){2-5}\cmidrule(l){6-9}
Reset & Local & Joint & Green & Visual & Local & Joint & Green & Visual\\
\midrule\multicolumn{9}{@{}l}{\emph{Five seconds}}\\
1 & \texttt{0011/1111} & \texttt{0011/1010} & \texttt{0011/0101} & \texttt{0011/0000} & \texttt{0000/0010} & \texttt{0000/0000} & \texttt{0000/0010} & \texttt{0000/0010}\\
2 & \texttt{1111/1111} & \texttt{1111/1111} & \texttt{1111/1111} & \texttt{0101/0000} & \texttt{1011/1111} & \texttt{0001/1111} & \texttt{1001/1111} & \texttt{0001/1111}\\
3 & \texttt{1011/0000} & \texttt{0010/0000} & \texttt{0000/0000} & \texttt{0000/0000} & \texttt{0000/0010} & \texttt{0000/0010} & \texttt{0000/0000} & \texttt{0000/0010}\\
4 & \texttt{1111/1111} & \texttt{1111/1111} & \texttt{1111/1111} & \texttt{0101/0000} & \texttt{1011/1111} & \texttt{0001/1111} & \texttt{1001/1111} & \texttt{0001/1111}\\
\midrule\multicolumn{9}{@{}l}{\emph{Full horizon}}\\
1 & \texttt{0011/1111} & \texttt{0011/1010} & \texttt{0011/0101} & \texttt{0011/1111} & \texttt{0000/0010} & \texttt{0000/0010} & \texttt{0000/0010} & \texttt{0000/0010}\\
2 & \texttt{1111/1111} & \texttt{1111/1111} & \texttt{1111/1111} & \texttt{0101/1111} & \texttt{1011/1111} & \texttt{0001/1111} & \texttt{1001/1111} & \texttt{1001/1111}\\
3 & \texttt{1111/1111} & \texttt{1010/0000} & \texttt{0000/0101} & \texttt{1111/1111} & \texttt{0000/0010} & \texttt{0000/0010} & \texttt{0000/0010} & \texttt{0000/0010}\\
4 & \texttt{1111/1111} & \texttt{1111/1111} & \texttt{1111/1111} & \texttt{0101/1111} & \texttt{1011/1111} & \texttt{0001/1111} & \texttt{1001/1111} & \texttt{1001/1111}\\
\bottomrule
\end{tabular*}
\end{table}

\begin{table}[!htbp]\centering
\caption{\textbf{Two schedules with 16 views and different orders.} Digits name the two requests viewed in each block, in the order of \cref{tab:allbits}. Joint keeps its best score on both.}\label{tab:wit63}
\small
\begin{tabular*}{\linewidth}{@{\extracolsep{\fill}}lcccccccccccc@{}}
\toprule
& \multicolumn{8}{c}{Block} & \multicolumn{4}{c}{Successes of 32}\\\cmidrule(lr){2-9}\cmidrule(l){10-13}
Schedule & 1O & 1W & 2O & 2W & 3O & 3W & 4O & 4W & Local & Joint & Green & Visual\\\midrule
Best for all four &12&13&13&23&24&13&13&23&26&21&23&26\\
Best for Joint only &13&13&13&12&24&13&13&12&25&21&19&23\\\bottomrule
\end{tabular*}
\end{table}

\paragraph{New tasks and new resets.}
On LIBERO-90 tasks 50, 54, 55, 59 and 47, 48, 61, 62, Local, Joint and Green solved 36, 42 and 48 requests from the first image and all 48 from overhead. On six new resets under both lights, Local, Conditional and Green solved 26, 24 and 36 of 48 from the first image and 33, 31 and 35 from overhead. In block \texttt{r5l0} Green scored \texttt{1111/0000}. Spending both views reduces its best score from four to two, excluding it as reference. We verified all 576 outcomes in \texttt{review-controls/inputs/table45.csv} against archived execution tables. Neither study showed a reversal.

\subsection{Eight tasks per block}\label{app:eight56}
We draw 32 new starts with seeds 562213001--562213032, in four blocks of the LIBERO-90 tasks 46, 49, 50, 54, 52, 53, 56 and 57. The first two blocks keep the original light and the last two use warm light. Each block has four views. \cref{tab:eight63} lists the outcomes.

\begin{table}[!htbp]\centering
\caption{\textbf{Outcomes with eight tasks per block.} First image / overhead, in the task order of the text.}\label{tab:eight63}
\small
\begin{tabular*}{\linewidth}{@{\extracolsep{\fill}}lcccc@{}}
\toprule
Block & Local & Joint & Green & Conditional\\\midrule
1 & \texttt{00100111/11111111} & \texttt{11110111/11111111} & \texttt{11110111/11110011} & \texttt{00100111/11111111}\\
2 & \texttt{00001111/11111111} & \texttt{11101111/11111011} & \texttt{11110011/11110011} & \texttt{00001111/11111011}\\
3 & \texttt{00100010/00100111} & \texttt{00000000/00010111} & \texttt{11110010/11110111} & \texttt{00100010/00100111}\\
4 & \texttt{00100011/00100111} & \texttt{00000000/00000111} & \texttt{11110010/11110111} & \texttt{00100011/00100111}\\\bottomrule
\end{tabular*}
\end{table}

The best scores are 24 for Local, 23 for Joint, 27 for Green and 24 for Conditional, and one schedule attains all four. On the 3,500 schedules that are best for Joint, it beats Local on 3,390, ties on 105 and loses on five. In each of the first two blocks Joint needs one particular view and Local needs four. Local wins only if both blocks happen to recover all eight of its gains. Green scores 26 or 27 on all 3,500 and stays ahead of Joint. So a reversal depends on which policy serves as rival.

Holding Joint fixed, we flipped each of Local's 64 binary outcomes separately as a post hoc sensitivity check. Nine first-image and 14 overhead flips removed the reversal. This counts changes to the record and gives no probability of a reversal on a new reset.

\subsection{Certificates from partial records}\label{app:cert63}
We replayed a search for a shared optimum, with both outcomes for Joint and all first-image outcomes known. Each block starts with no rival overhead outcomes. Among the remaining ways to prove a Joint optimum also optimal for all rivals and score it, we choose the one needing the fewest unread outcomes. Only within that list do first-image failures come first. Ties use rival order in \cref{tab:allbits,tab:eight63}, then request number. We update the list after every answer. The archive gives all tie rules and both transcripts in \texttt{review-controls/certificate}.

Concatenating blocks in table order, we first obtained $L(z^+)<M<U(z^-)$ at query 58 with 21 Green outcomes ($20<21<22$) and query 60 with 22 Local outcomes ($18<23<24$). Query 59 in development added Green's 22nd outcome. The full block checks used 62 and 63 of 96 reads, including 22 of 32 for each named rival. Filling unread outcomes with zeros and then ones gave Green ranges $[13,23]$ and $[20,23]$, and Local ranges $[11,24]$ and $[18,24]$. These counts depend on the replay order. A separate hindsight witness uses 15 Green outcomes, three outside the 62 queries.

\subsection{A frozen repeat}\label{app:repeat56}
\paragraph{The exploratory reversal.}
On 16 further starts, two blocks of eight, we had compared all pairs. Among the 525 schedules that are best for Local, Local scores 14. Green finishes alone in first place on 90, shares it on 240 and trails on 195.

\paragraph{The repeat.}
We fixed the pair, quotas, endpoint and starts before running seeds 562215001--562215016 on tasks 47, 51, 55, 59, 52, 53, 56 and 57 per block. Local again reached 14 and Green's best score fell from 15 to 14 (\cref{tab:repeat63}). Local won 260 and tied 90 of its 350 optimal schedules. Across all $70^2=4{,}900$ full-quota schedules, Local led alone on 735 and Green on 2,375.

\begin{table}[!htbp]\centering
\caption{\textbf{Outcomes of the frozen repeat.} First image / overhead.}\label{tab:repeat63}
\small
\begin{tabular*}{\linewidth}{@{\extracolsep{\fill}}lcccc@{}}
\toprule
Light & Local & Joint & Green & Conditional\\\midrule
Original &\texttt{11001111/11110111}&\texttt{11111111/11110011}&\texttt{11110111/11110011}&\texttt{11001111/11110011}\\
Warm &\texttt{11100011/11100111}&\texttt{11000000/11100111}&\texttt{11110010/11110111}&\texttt{11100011/11100111}\\\bottomrule
\end{tabular*}
\end{table}

\subsection{Leaders are steadier than pairs}\label{app:leader56}
\Cref{tab:lead63} includes every full-quota schedule, even those that lower the reference score. In four studies one policy always holds or shares first place. Joint never leads in \cref{fig:ranking}. On its 5,832 development optima, Local wins outright on 5,760 and ties Visual on 72. With eight tasks per block Green wins all 3,500.

\begin{table}[!htbp]\centering
\caption{\textbf{Who can finish first.} Full horizon, every schedule that uses the full quota.}\label{tab:lead63}
\small
\begin{tabular*}{\linewidth}{@{\extracolsep{\fill}}lrrll@{}}
\toprule
Study & Blocks & Schedules & Always among leaders & Alone in first place\\\midrule
Development &8&1,679,616&Local&Local on 1,667,952\\
New tasks &12&2,176,782,336&Green&Green on 2,154,060,864\\
New resets &12&2,176,782,336&Green&Green on all\\
Eight tasks per block &4&24,010,000&Green&Green on all\\
Exploratory 16 starts &2&4,900&None&Green on 2,450\\\bottomrule
\end{tabular*}
\end{table}

\subsection{Do calibration ties change the ranking of learned policies?}\label{app:ties67}
We applied each calibration optimum of a reference policy to both that policy and a rival on test, varying only ties among positive gains. To find the two extreme margins post hoc, fill tied places in increasing or decreasing order of the reference's test gain minus the rival's. Here either policy's test score can vary. In \cref{tab:four63} the reference score is fixed.

\begin{table}[!htbp]\centering
\caption{\textbf{Can either policy win on held-out starts?} Tied counts directed pairs with multiple calibration optima under the positive-gain rule. Reversed requires test margins of both signs. Both Plus studies use two horizons. PRO uses the usual horizon.}\label{tab:ties67}
\small
\begin{tabular*}{\linewidth}{@{\extracolsep{\fill}}lrrr rrr@{}}
\toprule
&\multicolumn{3}{c}{Look}&\multicolumn{3}{c}{Restart}\\
\cmidrule(lr){2-4}\cmidrule(lr){5-7}
Study & Pairs & Tied & Reversed & Pairs & Tied & Reversed\\\midrule
PRO & 2 & 0 & 0 & \na & \na & \na\\
Spatial and Object & 40 & 28 & 0 & 40 & 12 & 0\\
Goal and Long & 24 & 9 & 0 & 24 & 6 & 1\\\midrule
Total & 66 & 37 & 0 & 64 & 18 & 1\\
\bottomrule
\end{tabular*}
\end{table}

Only Restart on Goal and Long at the longer limits changed the winner (\cref{tab:ties67}). OFT-S took six required groups and four of five tied groups. Its five schedules all scored 60.3125 on calibration. Its test margin over SmolVLA ranged from $-$0.25 to 1.50. Allowing zero-gain groups added one reversal on Spatial and Object. The pairs share checkpoints and starts and cannot estimate a population frequency.

\paragraph{Choosing on test outcomes.}
On Goal and Long, six Look schedules maximized $\pi_{0.5}$'s usual-limit test score at 77.00. X-VLA scored 73.75 to 77.50 at the same 100 offers and 98 views per policy. This reversal required hindsight. The unique calibration optimum for $\pi_{0.5}$ gave test scores of 74.00 and 73.25, respectively.

\begingroup
\apxpart{Seven benchmarks}
\section{Seven training-free controller evaluations}\label{app:coverage}
We use the controller and simulator specified for each task. A controller can combine a frozen model with a library of scripted skills. We performed no gradient updates. We developed the libraries using simulator feedback, with prior access to tasks and some of the same starts. These records describe the resulting systems. Our paired policy tests in \cref{app:vla61,app:five62,app:families65} have separate controllers, data splits and estimands.

Each simulator supplies its own success criterion. Refusals and missing verdicts count as failures. Benchmark-specific programs act on calibrated RGB-D. Frozen models rank skills, reword instructions or locate objects. We developed the skills with AI coding agents. On RoboDojo we adapted the PyRUA-RSI programs (\cref{app:covdojo}).

\begin{table}[!htbp]\centering
\caption{\textbf{Seven benchmarks with task-specific controllers.} The top block gives the gap in points to one published system per benchmark. \Cref{tab:frozen72} isolates the effect of a correction. The bottom block covers the 31,170 starts of these columns. P50 and P95 give the 50th and 95th percentiles of time to first motion among starts marked Moved. Early wins are successes with motion before five seconds.}\label{tab:seven71}
{\fontsize{9.0}{10.4}\selectfont\setlength{\tabcolsep}{2.3pt}\setlength{\arrayrulewidth}{.32pt}
\begin{tabular*}{\linewidth}{@{\extracolsep{\fill}}l|cccc|c|c|c@{}}
\specialrule{.82pt}{0pt}{1pt}
 &\multicolumn{4}{c|}{\sffamily\textbf{LIBERO}}&\textsf{\textbf{RoboTwin}}&\textsf{\textbf{RoboCasa365}}&\textsf{\textbf{RoboDojo}}\\
Setting & \makebox[53.3pt]{Base} & \makebox[53.3pt]{PRO} & \makebox[53.3pt]{90} & \makebox[53.3pt]{Plus} & \makebox[53.3pt]{2.0 Rand.} & \makebox[53.3pt]{Atomic} & \makebox[53.3pt]{5 abilities}\\
\hline
Baseline & {\fontsize{8.55}{10}\selectfont\hyperlink{cite.eva26}{\tabbase{EVA}}} & {\fontsize{8.55}{10}\selectfont\hyperlink{cite.coder26}{\tabbase{PyRUA-Coder}}} & {\fontsize{8.55}{10}\selectfont\hyperlink{cite.racap26}{\tabbase{RACaP}}} & {\fontsize{8.55}{10}\selectfont\hyperlink{cite.rally26}{\tabbase{RALLY-Bob}}} & {\fontsize{8.55}{10}\selectfont\hyperlink{cite.si2026lean}{\tabbase{PyRUA-Lean}}} & {\fontsize{8.55}{10}\selectfont\hyperlink{cite.si2026lean}{\tabbase{PyRUA-Lean}}} & {\fontsize{8.55}{10}\selectfont\hyperlink{cite.reportrgbd}{\tabbase{PyRUA-Lean}}}\\
Variant & \tabbase{Stereo} & \tabbase{1.0} & \tabbase{Phase 2} & \tabbase{+ Alice} & \tabbase{No VLA} & \tabbase{No VLA} & \tabbase{RGB-D}\\
Test size & 40$\times$50 & 160$\times$5 & 90$\times$1 & 40 tasks & 50$\times$5 & 18$\times$5 & 42$\times$150\\
\hline
\tabbase{Published (\%)} & 89.75 & 80.625 & 54.44 & 90.50 & 68.80 & 65.60 & 52.91\\
{\sffamily\bfseries\color{tabnew}AirDive (\%)} & \textbf{95.25} & \textbf{80.750} & \textbf{92.22} & \textbf{94.18} & \textbf{75.20} & \textbf{68.89} & \textbf{62.29}\\
\textbf{Gap} & \cellcolor{gainbg}{\boldmath$+5.50$} & \cellcolor{gainbg}{\boldmath$+0.125$} & \cellcolor{gainbg}{\boldmath$+37.78$} & \cellcolor{gainbg}{\boldmath$+3.68$} & \cellcolor{gainbg}{\boldmath$+6.40$} & \cellcolor{gainbg}{\boldmath$+3.29$} & \cellcolor{gainbg}{\boldmath$+9.38$}\\
\hline
{\sffamily\bfseries\color{tabnew}Full run (\%)} & \textbf{95.25} & \textbf{81.04} & \textbf{93.27} & \textbf{94.18} & \textbf{75.20} & \textbf{68.89} & \textbf{62.29}\\
Wins / starts & {\fontsize{8.6}{10}\selectfont 1,905/2,000} & {\fontsize{8.6}{10}\selectfont 6,483/8,000} & {\fontsize{8.6}{10}\selectfont 4,197/4,500} & {\fontsize{8.6}{10}\selectfont 9,446/10,030} & {\fontsize{8.6}{10}\selectfont 188/250} & {\fontsize{8.6}{10}\selectfont 62/90} & {\fontsize{8.6}{10}\selectfont 3,844/6,300}\\
Moved & 2,000 & 7,805 & 4,442 & 10,020 & 229 & 85 & 6,143\\
P50 (s) & 0.049 & 0.056 & 0.121 & 0.167 & 0.605 & 1.082 & 1.549\\
P95 (s) & 0.102 & 0.422 & 0.409 & 1.239 & 4.152 & 54.391 & 17.780\\
Early wins (\%) & 95.25 & 81.04 & 93.27 & 93.25 & 74.00 & 51.11 & 56.06\\
\specialrule{.82pt}{1pt}{0pt}
\end{tabular*}\par}
\smallskip
\parbox{\linewidth}{\fontsize{8.4}{10.0}\selectfont
PRO differs by one win in 800 shared IDs. On 90 we use index 0 and RACaP seed 0. Plus averages tasks and RoboDojo averages five abilities. By start, RoboDojo scores 61.02\% with 56.06\% early wins. Two RoboTwin and 118 RoboDojo missing verdicts count as failures. Sensors and clocks vary (\cref{tab:covsuite,bench71:five,tab:publicbase72,tab:pubrobot72}). Higher published rates exist on all seven, among them 99.90, 93.89, 98.12, 99.4, 96.80, 93.6 and 85.00 in column order (\cref{tab:pubbase,tab:pubpro,tab:pubninety,tab:pubplus,tab:pubtwin,tab:pubcasa,tab:pubshortdojo}).}
\end{table}

\Cref{tab:seven71} measures separate task programs. All 250 RoboTwin starts informed development. Earlier runs covered 4,214 RoboDojo indices. One RoboCasa365 run solves 62 of 90 atomic and 20 of 160 composite starts, where PyRUA-Lean's reported rates give 59 and 32. On RoboDojo, 34 of 54 configurations run unchanged PyRUA-RSI programs. On seed 2, RSI reports 80.73\% with RGB and we obtain 62.60\% with RGB-D (\cref{tab:pubshortdojo,dojo71:seeds}).

\begin{table}[!htbp]
\centering
\caption{\textbf{Public comparisons for the seven controllers in \cref{tab:seven71}.} Inputs and training vary across systems. AirDive uses feedback from these simulators to develop skills without updating model weights.}\label{tab:covsuite}
\small
\begin{tabular*}{\linewidth}{@{\extracolsep{\fill}}lp{0.736\linewidth}@{}}
\toprule
Evaluation & What the reference scores measure\\
\midrule
LIBERO Base & EVA infers depth from stereo \citep{eva26}. RAX explores layouts before testing. We use its row without further adaptation \citep[Table 6]{rax26}.\\
LIBERO-PRO & On the same four axes, PyRUA-Coder solves \href{https://github.com/DAGroup-PKU/PyRUA-Lean/blob/924b4157f7e78f4c54ef61d6fa8e018e58d0052d/src/pyrualean/coder/evaluation/reference/libero_pro.jsonl}{645/800} with five starts per task and axis \citep{coder26}. We count 7,511/8,000 for K9D-v2 before repairs \citep{k9d26}.\\
LIBERO-90 & RACaP solves 49/90 at seed 0 \citep{racap26}. RLinf-GRPO trains OpenVLA-OFT on LIBERO-130, which includes these 90 tasks \citep{rlinf25}.\\
LIBERO-Plus & RALLY-Bob with Alice averages 40 task rates under longer step limits \citep{rally26}. Motubrain 2.0, a distilled policy, scores 9,538 wins on 10,030 variants \citep{motubrain26}.\\
RoboTwin 2.0 & PyRUA-Lean uses guides without a VLA \citep{si2026lean}. ASPIRE with Alice tests 14 tasks with 100 randomized scenes each. The 10,000-action limit gives 80.5\%, and native limits give 79.0\% \citep[Table 15 and Appendices B.1, C.3]{rally26}. AirDive uses 50 tasks with five development starts each.\\
RoboCasa365 & PyRUA-Lean without a VLA and Auriga both use Target50. Their protocol covers 90 atomic and 160 composite starts \citep{si2026lean,auriga26}. Seeds differ for one mug task.\\
RoboDojo & PyRUA-Lean averages three seeds with RGB-D \citep{reportrgbd}. PyRUA-RSI uses RGB on seed 0 \citep{reportrsi}. Our programs adapt PyRUA-RSI.\\
\bottomrule
\end{tabular*}
\end{table}
\begingroup\small
OpenRUA reports 87.0\% on PRO Position and Task over 800 starts \citep{openrua26}, where AirDive solves 3,172 of 4,000 (79.30\%). We also consult two official leaderboards on 28 December 2026. On \href{https://robotwin-platform.github.io/leaderboard}{RoboTwin 2.0} the trained policy Noe-0-Preview reaches 87.44\% in the randomized setting with 100 starts per task. \href{https://robodojo-benchmark.com/LeaderBoard}{RoboDojo} averages agents over four capabilities, without Open. Galbot-RUA reaches 95.65\% there. Our four-way mean is 63.66\%. This reaggregation describes task-specific programs outside the \href{https://robodojo-benchmark.com/leaderboard/agent-rule}{Agent Track}. With a VLA, PyRUA-Lean reports 69.2\% on RoboTwin and 86.7\% and 39.4\% on atomic and composite RoboCasa365 \citep[Tables 2--3]{si2026lean}. We also compare with the corresponding ablations without a VLA (\cref{tab:pubtwin,tab:pubcasa}).\par\endgroup

\wideplate{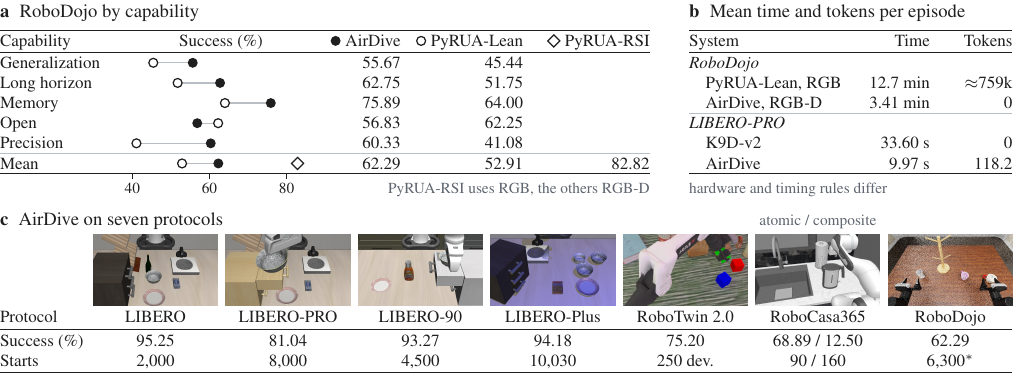}{\textbf{Controller results under seven protocols.} \textbf{a}, RoboDojo capability scores for AirDive and PyRUA-Lean with RGB-D, their unweighted means and PyRUA-RSI's RGB mean on seed 0. Our programs derive from PyRUA-RSI. \textbf{b}, Episode means under different timers and hardware (\cref{app:external-cost}). PyRUA-Lean reports time and tokens for RGB only. On PRO, AirDive includes setup while K9D-v2 excludes reset and includes video recording. \textbf{c}, LIBERO-Plus supplies simulator depth and true camera pose. RoboTwin uses development starts. K9D-v2 scores 93.89\% on PRO (\cref{tab:covsuite}). $^*$RoboDojo averages five capability rates and counts 118 unresolved starts as failures.}{fig:scores62}

\subsection{LIBERO and LIBERO-PRO}\label{app:covpro}
On Base and PRO \citep{liu2023libero,zhou2025pro}, AirDive uses frozen Qwen3.5-4B rankings, calibrated RGB-D, optional overhead views and a 20\,Hz limit. Each suite has 50 starts per task on ten tasks seen in development. We use the same controller in both benchmarks.

\Cref{fig:LiberoRuns77a} shows recorded runs on Spatial and Object.

\sheetplate{AirDive_Runs77}{1}{\textbf{AirDive picks the object that the instruction names.} Each row is one run of AirDive on LIBERO Base, with its instruction above. The six frames are in time order and evenly spaced from the start to the last step. On the right we give the suite, the zero-based task and start indices, the outcome and the last step out of the step limit. A run stops when the success check of LIBERO is met or the program ends. The 14 runs of \cref{fig:LiberoRuns77a,fig:LiberoRuns77b,fig:LiberoRuns77c,fig:LiberoRuns77d} come from a development test with one start for each of the 40 Base tasks, where AirDive solves 37. We show every Base run that we filmed, including two of the three failures. The benchmark runs of \cref{tab:covcells} have the same outcome on all 14 starts. We made the frames by replaying the recorded commands.}{fig:LiberoRuns77a}

\begin{table}[!htbp]
\centering
\caption{\textbf{LIBERO and LIBERO-PRO by suite.} Successful starts, out of 500 per cell. The Object row names a suite. The substitution column changes the objects in every suite. PRO excludes environment changes.}
\label{tab:covcells}
\small
\begin{tabular*}{\linewidth}{@{\extracolsep{\fill}}lrrrrrr@{}}
\toprule
& & \multicolumn{4}{c}{LIBERO-PRO perturbation} & PRO \\
\cmidrule(lr){3-6}
Suite & Base & Language & Substitution & Position & Task & Total\\
\midrule
Spatial &496&486&386&424&483&1,779\\
Object  &496&499&399&436&489&1,823\\
Goal    &475&469&375&358&393&1,595\\
Long    &438&456&241&328&261&1,286\\
\midrule
All &1,905&1,910&1,401&1,546&1,626&6,483\\
\bottomrule
\end{tabular*}
\end{table}

Long accounts for 714 of 1,517 PRO failures. Its success rate drops from 91.2\% under language changes to 48.2\% under substitution, a loss of 215 successes against 294 across the three shorter suites. On Position and Task combined, AirDive solves $2{,}583/3{,}000=86.10\%$ on the shorter suites and $589/1{,}000=58.90\%$ on Long.

\Cref{fig:LiberoRuns77b} shows recorded runs on Goal.

\sheetplate{AirDive_Runs77}{2}{\textbf{AirDive opens a drawer, turns a knob and racks a bottle.} Three runs of AirDive on the Goal suite of LIBERO Base, one per row, in the layout of \cref{fig:LiberoRuns77a}. Frames are in time order. All three runs succeed. The first task has two stages. The top drawer is open by step 99, and the hand then fetches the bowl. In the last frame of the third row the bottle touches the rack, still in the gripper at the upper edge of the picture.}{fig:LiberoRuns77b}

\begin{table}[!htbp]
\centering
\caption{\textbf{Published results on LIBERO.} Success in percent. EVA infers depth from stereo. RAX explores fresh layouts before evaluation. Its row excludes further adaptation to position changes.}
\label{tab:covbase}
\small
\begin{tabular*}{\linewidth}{@{\extracolsep{\fill}}lrrrrr@{}}
\toprule
System & Spatial & Object & Goal & Long & Mean\\
\midrule
EVA \citep{eva26} &93.0&96.2&83.8&86.0&89.75\\
RAX \citep[Table 6]{rax26} &99.2&100.0&98.6&96.2&98.50\\
AirDive &99.2&99.2&95.0&87.6&95.25\\
\bottomrule
\end{tabular*}
\end{table}
AirDive requests a ranking on every start. The controller consults that ranking on 53 LIBERO starts and 857 PRO starts (\cref{bench71:paths,bench71:request}). A single admissible skill can execute as soon as its geometric checks pass. \Cref{tab:covbase} gives published LIBERO results.

\paragraph{The same starts under K9D-v2.}\phantomsection\label{app:covexternal}
K9D-v2 generates plans from first-episode images and executes them without an online language call \citep{k9d26}. We restrict its released log to the four PRO axes in \cref{tab:covcells}. The two systems agree on the suite, perturbation, task index, start index and instruction digest for 8,000 entries. \cref{tab:covk9} counts the outcomes. A shared index need not produce the same settled pose or camera image.

\begin{table}[!htbp]
\centering
\caption{\textbf{AirDive and K9D-v2 on the same indices.} The first three counts partition the union of successes. The last two columns split the signed advantage of K9D-v2 according to whether AirDive issued a task command. Holds and motions to clear a camera do not qualify.}
\label{tab:covk9}
\small
\begin{tabular*}{\linewidth}{@{\extracolsep{\fill}}lrrrrrr@{}}
\toprule
& & & & & \multicolumn{2}{c}{K9D-v2 minus AirDive}\\
\cmidrule(lr){6-7}
Change & Both & AirDive only & K9D-v2 only & Neither & No command & Command\\
\midrule
Language     &1,859&51&83&7&6&26\\
Substitution &1,345&56&462&137&204&202\\
Position     &1,518&28&372&82&14&330\\
Task         &1,591&35&281&93&44&202\\
\midrule
All          &6,313&170&1,198&319&268&760\\
\bottomrule
\end{tabular*}
\end{table}

\begin{table}[!htbp]
\centering
\caption{\textbf{Six conditions common to four systems.} Success (\%) on the short suites. Each column contributes equally to the mean. O, G and S denote Object, Goal and Spatial. EVA uses suite-specific step limits. RoboFoundry can update its programs across trials.}
\label{tab:covsix}
\small
\begin{tabular*}{\linewidth}{@{\extracolsep{\fill}}lrrrrrrr@{}}
\toprule
 &\multicolumn{3}{c}{Position}&\multicolumn{3}{c}{Task}&\\
\cmidrule(lr){2-4}\cmidrule(lr){5-7}
System & O & G & S & O & G & S & Mean \\
\midrule
EVA, Qwen3.5-4B &70.4&32.4&54.4&71.4&33.4&65.2&54.53\\
EVA, Opus 5.5 &91.6&71.4&72.6&98.2&80.0&85.4&83.20\\
RoboFoundry &96.0&88.0&92.0&98.0&86.0&91.5&91.92\\
K9D-v2 &100.0&98.8&96.6&100.0&93.0&97.0&97.57\\
AirDive &87.2&71.6&84.8&97.8&78.6&96.6&86.10\\
\bottomrule
\end{tabular*}
\end{table}

We use EVA's waypoint agents \citep[Table II]{eva26}, RoboFoundry's ordinary vision columns \citep[Tables 4 and 10--12]{liang2026foundry} and the unrepaired K9D-v2 results \citep[Table 3]{k9d26}. We retain printed percentages when the paper gives no exact count. AirDive consults its ranking on 204 of these 3,000 starts, including 96 of its 2,583 successes. On Spatial Task, our ten task scores sum to 966 points and RoboFoundry reports 915. Dropping our best score (100) and their lowest (88) leaves an advantage of $39/9=4.33$ points.

\subsection{LIBERO-90 and LIBERO-Plus}
On LIBERO-90 we use geometric skills for object transfers and fixture manipulation. After ten settling steps, AirDive requests a ranking of four skill families from a frozen Qwen3.5-4B and has 520 control steps to reach native success. We freeze the program for all 50 starts per task. Development included indices 10--14. We kept the initial 180 trials (indices 15 and 16) after they met a predetermined continuation rule.

\begin{table}[!htbp]
\centering
\caption{\textbf{LIBERO-90 by start index and by the model's top-ranked family.} Both partitions cover the same 4,500 runs. Order used counts starts where dispatch consulted the ranking. Zero steps counts starts without a control step.}
\label{tab:covninety}
\small
\begin{tabular*}{\linewidth}{@{\extracolsep{\fill}}lrrrrr@{}}
\toprule
Stratum & Starts & Successes & Rate (\%) & Order used & Zero steps\\
\midrule
Indices 0--9 and 15--49 &4,050&3,776&93.23&3,036&52\\
Development indices 10--14 &450&421&93.56&337&6\\
\midrule
Bowls &650&619&95.23&600&3\\
Compound &1,650&1,553&94.12&873&22\\
Fixtures &1,150&1,068&92.87&1,001&30\\
Groceries &1,050&957&91.14&899&3\\
\midrule
All &4,500&4,197&93.27&3,373&58\\
\bottomrule
\end{tabular*}
\end{table}

The controller consults the ranking on 3,373 starts (\cref{tab:covninety}). Caching the image within each step serves 2,444 overhead requests with 1,939 renders. The hand moves at least 1\,mm on 4,442 starts. Time to that displacement, including inference, has a 95th percentile of 0.409\,s. All 4,197 successes start moving within five seconds (\cref{bench71:ninety}).

\paragraph{All 10,030 LIBERO-Plus variants.}
We run every official variant once with seed 7 and limits of 220, 280, 300 and 520 steps \citep{fei2025plus}. The controller uses one $256\times256$ RGB-D camera. A phrase table maps known paraphrases to commands. A quantized Qwen3-VL-4B rewords the instruction, from text alone, only after every skill has declined. This happens on 265 starts, of which 94 succeed. The controller receives metric depth and the true pose of a displaced camera, and image noise leaves depth unchanged.

\begin{table}[!htbp]
\centering
\caption{\textbf{LIBERO-Plus by perturbation and suite} (successes / variants). The upper four rows leave the geometry and the camera unchanged.}
\label{tab:covplus}
\small
\begin{tabular*}{\linewidth}{@{\extracolsep{\fill}}lrrrrrr@{}}
\toprule
Perturbation & Spatial & Object & Goal & Long & All & Rate (\%)\\\midrule
Background & 258/258 & 248/248 & 281/281 & 289/289 & 1,076/1,076 & 100.00\\
Light & 292/292 & 297/297 & 270/279 & 271/274 & 1,130/1,142 & 98.95\\
Noise & 351/351 & 401/422 & 371/379 & 437/449 & 1,560/1,601 & 97.44\\
Language & 368/390 & 323/354 & 387/410 & 327/383 & 1,405/1,537 & 91.41\\
\midrule
Robot & 343/350 & 397/398 & 391/409 & 371/393 & 1,502/1,550 & 96.90\\
Camera & 373/376 & 368/396 & 390/408 & 311/419 & 1,442/1,599 & 90.18\\
Layout & 368/385 & 371/403 & 317/425 & 275/312 & 1,331/1,525 & 87.28\\
\midrule
All & 2,353/2,402 & 2,405/2,518 & 2,407/2,591 & 2,281/2,519 & 9,446/10,030 & 94.18\\
\bottomrule
\end{tabular*}
\end{table}

\cref{tab:covplus} gives scores by perturbation. On the 6,418 variants outside the matched panel (\cref{bench71:subplus}), AirDive solves 6,023 (93.85\%). Paraphrases covered by the phrase table succeed in 98.4\% of cases, against 57.8\% for the others.

We show a solved and a failed run for each kind of change in \cref{fig:PlusRuns77}. No Background variant fails.

\sheetplate{AirDive_Runs77}{5}{\textbf{AirDive solves the same bowl task under all seven kinds of change.} Each row shows one change, with wins over variants below its name. A pair gives the first and last picture of a run, followed by its instruction, suite, zero-based variant number and steps used out of the limit. Robot changes the initial arm pose. We take the first success and the first failure in the order of LIBERO-Plus. In the failed Language run, the controller reads the vessel as a wine bottle and finds no applicable skill. In total, AirDive solves 9,446 of 10,030 variants.}{fig:PlusRuns77}

\subsection{RoboTwin 2.0}\label{app:twin61}
We use the 250 public starts of the \texttt{demo\_randomized} setting, five per task, with official step limits and the native success check \citep{robotwin2}. The official protocol uses 100 starts per task. \cref{tab:covtwin} lists the wins per task. \Cref{bench71:twin} gives each seed outcome. The controller sees the head camera only. The instruction selects a route, a frozen Qwen2.5-VL-3B proposes object boxes, and depth geometry with inverse kinematics accepts or refuses the motion.

We show two solved and two failed runs in \cref{fig:TwinRuns77}.

\sheetplate{AirDive_Runs77}{6}{\textbf{AirDive carries a block to the middle for a handover and puts bread in a basket.} Four benchmark runs on RoboTwin 2.0, two solved (left) and two failed (right), with the steps used out of the limit. We number the head-camera views stored by the controller. A run can continue after its last view. The four views of the hammer run look alike, and we print three. We take the first success and the first failure with at least three views in tasks 1--17 and 18--34 of the alphabetical list. AirDive solves 188 of 250 starts.}{fig:TwinRuns77}

\begin{table}[!htbp]
\centering
\caption{\textbf{RoboTwin wins per task, out of five.} We group tasks by their number of native successes.}
\label{tab:covtwin}
\small
\begin{tabular}{@{}lp{0.86\linewidth}@{}}
\toprule
Wins & Tasks\\\midrule
5 & adjust bottle, blocks ranking rgb, blocks ranking size, click bell, grab roller, handover mic, move can pot, move stapler pad, open laptop, open microwave, place cans plasticbox, place container plate, place empty cup, place fan, place object stand, press stapler, put bottles dustbin, put object cabinet, scan object, stack blocks three, stack bowls two\\
4 & click alarmclock, dump bin bigbin, lift pot, move pillbottle pad, pick dual bottles, place bread basket, place bread skillet, place burger fries, place can basket, place mouse pad, place shoe, stack blocks two\\
3 & beat block hammer, handover block, move playingcard away, pick diverse bottles, place a2b left, place object basket, place object scale, place phone stand, stamp seal\\
2 & hanging mug, stack bowls three\\
1 & place a2b right, rotate qrcode, shake bottle, shake bottle horizontally\\
0 & place dual shoes, turn switch\\
\bottomrule
\end{tabular}
\end{table}

\paragraph{Development.}
We used these 250 starts to diagnose failures and design the skills. Several constants reflect the public success criteria. These scores measure task coverage on the development set.

\paragraph{Probing and timing.}
Two skills step through a fixed list of positions until the simulator ends the episode, which before the step limit happens only on success. Four wins required this search. Of the 250 starts, 229 move, with a median first motion of 0.61\,s and a 95th percentile of 4.15\,s. Nineteen are refused before any motion and two were interrupted from outside. All 21 count as losses. PyRUA-Lean reports 172 wins in 250 trials without a learned policy \citep{si2026lean}. It also uses randomized scenes. Neither the seed list after initialization retries nor the action budgets are known to match.

\renewcommand{\arraystretch}{1.13}
\setlength{\intextsep}{17pt}
\subsection{RoboCasa365}\label{app:casa61}
Target50 v1.0.1 has 18 atomic and 32 composite tasks, each with five starts in the target kitchens \citep{robocasa365}. Both groups come from one run, and we report them separately. AirDive solves 62 of 90 atomic starts and 20 of 160 composite starts. PyRUA-Lean without a learned policy reports 65.6\% and 20.0\% on the same task and episode counts, or 59 and 32 successes \citep{si2026lean}. AirDive has three more atomic wins and twelve fewer composite wins. The scenes can differ even at equal seeds, so these differences compare aggregate counts. With ten starts per task, OpenRUA reports 61.1\% on atomic tasks, 26.3\% on seen composite tasks and 28.1\% on unseen ones \citep{openrua26}. Auriga reports 92.2\% and 62.5\% on the two groups \citep{auriga26}.

We show six recorded runs on atomic and composite tasks in \cref{fig:CasaRuns77}.

\sheetplate{AirDive_Runs77}{7}{\textbf{AirDive closes a toaster oven and moves a pan and a sponge into the sink.} Six benchmark runs on RoboCasa365, with composite tasks in the two lower rows. The instruction stands above each strip and the control step below each picture. The text gives the task, seed, outcome and steps used out of the limit. In each of three groups (pick-and-place, other atomic and composite tasks) we take the first success and the first failure with at least three pictures from the left camera. The last picture can come before the end of a run, and the egg in the first row is not visible. AirDive solves 62 of 90 atomic and 20 of 160 composite starts. Pictures are cropped.}{fig:CasaRuns77}

\paragraph{Coverage.}
\cref{tab:casatask63} lists the wins per task. The skill library covers 12 of the 32 composite tasks. The program declines the other 100 starts and five atomic ones on closing a blender lid. All 105 count as failures. In total, 101 composite and five atomic starts never move. Among the starts that move, the median first motion is 1.08\,s on atomic and 0.68\,s on composite tasks.

\begin{table}[!htbp]\centering
\caption{\textbf{RoboCasa365 wins per task, out of five.} The library has no skill for the 20 composite tasks marked by a star.}\label{tab:casatask63}
\small
\begin{tabular}{@{}lp{0.88\linewidth}@{}}
\toprule
Wins & Atomic tasks\\\midrule
5 & close fridge, close toaster oven door, open drawer, pick from sink to counter, turn on microwave\\
4 & coffee setup mug, open cabinet, open stand mixer head, pick from counter to stove, turn off stove, turn on sink faucet\\
3 & navigate kitchen, pick from toaster to counter, turn on electric kettle\\
2 & slide dishwasher rack\\
1 & pick from counter to cabinet, pick from drawer to counter\\
0 & close blender lid\\\midrule
 & Composite tasks\\\midrule
4 & cutting tool selection, scrub cutting board\\
3 & categorize condiments, pan transfer\\
2 & pre-soak pan\\
1 & kettle boiling, rinse sink basin, wash lettuce, weigh ingredients\\
0 & arrange bread basket$^\star$, arrange tea$^\star$, bread selection, deliver straw$^\star$, garnish pancake$^\star$, gather tableware$^\star$, get toasted bread$^\star$, heat kebab sandwich$^\star$, load dishwasher$^\star$, make ice lemonade$^\star$, pack identical lunches$^\star$, portion hot dogs$^\star$, prepare coffee, recycle bottles by type$^\star$, searing meat$^\star$, separate freezer rack$^\star$, set up cutting station, stack bowls cabinet$^\star$, steam in microwave$^\star$, stir vegetables$^\star$, store leftovers in bowl$^\star$, waffle reheat$^\star$, wash fruit colander$^\star$\\\bottomrule
\end{tabular}
\end{table}

\paragraph{Development.}
We used per-task feedback from public starts and additional development starts to design the skills. Four wins come from a second attempt at another position within the same episode. The controller reads three onboard RGB-D cameras, their calibration, joint and base state, and the instruction. Some skills also read the pose of the robot's own hand and base from the simulator. No skill reads object poses or the success flag.

\renewcommand{\arraystretch}{1.10}
\subsection{RoboDojo}\label{app:covdojo}
RoboDojo groups 42 tasks into five equally weighted capabilities \citep{chen2026dojo}. Of 6,182 verdicts, 33 used replacement layouts. We use the PyRUA-Lean interface with fixed programs derived from PyRUA-RSI, frozen SAM~3 and the demonstrations required by the tasks \citep{si2026lean,reportrsi}. The published RGB-D comparison uses GPT-6 Astra for online planning \citep{reportrgbd}. Both evaluations span 54 configurations and three seeds. At least 4,214 of 6,300 scheduled slots share suite, configuration, seed and layout index with prior records.

\begin{table}[!htbp]
\centering
\caption{\textbf{RoboDojo by capability.} Unresolved starts count as failures. Separate development trials receive no credit.}
\label{tab:covdojo}
\small
\begin{tabular*}{\linewidth}{@{\extracolsep{\fill}}lrrrrrr@{}}
\toprule
Capability & Starts & Successes & Failures & Unresolved & AirDive (\%) & PyRUA-Lean (\%)\\
\midrule
Generalization &1,800&1,002&789&9&55.67&45.44\\
Long-Horizon &1,200&753&406&41&62.75&51.75\\
Memory &900&683&197&20&75.89&64.00\\
Open &1,200&682&518&0&56.83&62.25\\
Precision &1,200&724&428&48&60.33&41.08\\
\midrule
Equal-weight mean &6,300&3,844&2,338&118&62.29&52.91\\
\bottomrule
\end{tabular*}
\end{table}

\cref{tab:covdojo,tab:dojotask63} give the results by capability and by task. The pooled fraction, $3{,}844/6{,}300=61.02\%$, is lower because Generalization has twice as many starts as Memory and a lower success rate. Seeds 0, 1 and 2 give 62.72\%, 61.57\% and 62.60\%. AirDive leads PyRUA-Lean on 22 tasks, trails on 16 and ties on four. In one sorting task, 33 planned layouts became unstable and were replaced by reserve layouts in a fixed order. All 33 replacements failed.

We show three development runs on Memory tasks in \cref{fig:DojoRuns77}.

\sheetplate{AirDive_Runs77}{8}{\textbf{The arms cover and uncover three blocks and swap two T shapes.} These are development runs on three Memory tasks of RoboDojo, not benchmark runs. For each task we take the first recorded run that uses no language model and whose pictures follow every move. Gray numbers are control steps. The third run stops without a confirmed grasp. With the same task, seed and layout, the benchmark run succeeds in all three cases. In the benchmark, AirDive solves 148, 150 and 140 of 150 starts on these tasks. Pictures are cropped, and the grain comes from the renderer.}{fig:DojoRuns77}

\paragraph{Origin of the programs.}
Of 54 configurations, 34 run their original PyRUA-RSI code, 19 use 13 modified programs and randomized toast uses the original standard toast program \citep{reportrsi}. PyRUA-RSI reports 82.82\% on development seed 0 and 80.73\% on seed 2 with RGB. Our RGB-D system scores 62.72\% and 62.60\%, respectively. For the unchanged bowl-stacking program, the fixed setting yields 42/75 successes and the randomized setting 47/75. The combined count is 89/150.

\begin{table}[!htbp]\centering
\caption{\textbf{RoboDojo successes per task.} Out of 75 for each of the two settings of a Generalization task, fixed / randomized, and out of 150 for every other task. Parentheses count unresolved starts, which are failures.}\label{tab:dojotask63}
\small
\begin{tabular}{@{}lp{0.82\linewidth}@{}}
\toprule
Capability & Tasks\\\midrule
Generalization & arrange largest number 73 / 65, fold clothes 65 / 39, hang mugs 32 / 17, make toast 19 / 2 (3), pack objects into box 10 / 8, pour liquid into cup 49 / 59 (1), push T 66 / 55, sort nesting dolls by size 58 / 39, stack blocks 75 / 71, stack bowls 42 / 47, store laptop and headphones 0 (5) / 0, sweep blocks 69 / 42\\\addlinespace
Long-Horizon & classify objects 76, fill egg holder 10 (41), fill pen holder 32, make kong 149, organize table 98, play stacking toy 134, play tic tac toe 149, put bottles into dustbin 105\\\addlinespace
Memory & cover blocks 148 (2), imitate sorting sequence 2, match and pick from conveyor 119, press by number 124 (18), swap T 150, swap blocks 140\\\addlinespace
Open & align blocks 148, classify objects by language 61, general pickup 121, pick from conveyor by image 32, pour by language 121, solve equation 37, stack blocks by language 150, store tools in toolbox 12\\\addlinespace
Precision & build tower 150, deposit coin 5 (48), fasten screws 106, insert key 0, insert tubes 120, play xylophone 119, plug in charger 137, pour balls into vase 87\\\bottomrule
\end{tabular}
\end{table}

\renewcommand{\arraystretch}{1.13}
\section{Time and language tokens}\label{app:external-cost}
RoboDojo dispatches fixed programs that check feedback locally. On LIBERO-PRO, AirDive scores four next-token labels in one forward pass without decoding a continuation. \Cref{fig:scores62} sums online input and output tokens. Timing includes work outside the model (\cref{tab:time63}).

\begin{table}[!htbp]\centering
\caption{\textbf{Episode means under different timers and hardware.} Calls count online language model requests. Token counts use each model's tokenizer. Dashes indicate unreported values.}\label{tab:time63}
\small
\begin{tabular*}{\linewidth}{@{\extracolsep{\fill}}llrrrrr@{}}
\toprule
Benchmark & System & Episodes & Calls & Input & Output & Time\\\midrule
RoboDojo & PyRUA-Lean RGB & 2,100 & 25.7 & $\sim$750k & $\sim$9k & 12.7 min\\
 & PyRUA-Lean RGB-D & 6,300 & 23.9 & \na & \na & \na\\
 & AirDive RGB-D & 6,182 & 0 & 0 & 0 & 3.41 min\\\midrule
LIBERO-PRO & K9D-v2 & 8,000 & 0 & 0 & 0 & 33.60 s\\
 & AirDive & 8,000 & 1 & 118.2 & 0 & 9.97 s\\\bottomrule
\end{tabular*}
\end{table}

\paragraph{RoboDojo.}
\Citet{si2026lean} report PyRUA-Lean's time and tokens for one RGB seed in Section~4.3, including cached input. We use their three-seed RGB-D results for capability scores (Table~7 and Appendix~I). AirDive's 54 RGB-D configurations took 1,264,394.88 seconds to reset and execute 6,182 timed episodes. Time weights episodes equally and success weights five capabilities equally (\cref{app:covdojo}).

\paragraph{LIBERO-PRO.}
All 8,000 indices and instruction digests match the \href{https://github.com/Aarav-111/Humanoid-Operating-System/blob/ae70e0ae2eb27ea4a0a63231e9b51a1a5e6d145e/Benchmarks/LIBERO-PRO/K9D-v2/results/official_eval.jsonl}{K9D-v2 episode log} (\cref{app:covexternal}). K9D-v2 runs three concurrent episodes on two CPU cores. Its \texttt{secs} starts after reset and includes recording and finalizing video. With its GPU worker running, AirDive measures \texttt{full\_s} from environment creation through ranking and control.

\begin{table}[!htbp]\centering
\caption{\textbf{LIBERO-PRO by change.} Mean seconds per episode for both systems. The last two columns describe AirDive.}\label{tab:protime63}
\small
\begin{tabular*}{\linewidth}{@{\extracolsep{\fill}}lrrrrr@{}}
\toprule
Change & Starts & K9D-v2 (s) & AirDive (s) & Input tokens & Rankings used\\\midrule
Language & 2,000 & 32.50 & 10.69 & 115.98 & 56\\
Substitution & 2,000 & 34.19 & 9.23 & 118.95 & 432\\
Position & 2,000 & 34.46 & 10.09 & 118.95 & 117\\
Task & 2,000 & 33.23 & 9.88 & 118.93 & 252\\\bottomrule
\end{tabular*}
\end{table}
We reconstructed prompts for 160 suite, perturbation and task combinations with 104 distinct instructions (\cref{tab:protime63}). We normalized case, spacing and final periods, restored four skill descriptions, applied the Qwen3.5-4B chat template with thinking off and appended \texttt{Answer: (}. The 111--127 tokens per prompt total 945,600 across 8,000 episodes. Substitution accounts for 432 of 857 dispatches using the ranking.

\begin{samepage}
K9D-v2's \href{https://github.com/Aarav-111/Humanoid-Operating-System/blob/ae70e0ae2eb27ea4a0a63231e9b51a1a5e6d145e/Benchmarks/LIBERO-PRO/K9D-v2/proof/planner_usage.jsonl}{preparation log} records 69 batched calls for 200 tasks and three repaired variants. We exclude these 4,274,577 input and 364,734 output tokens from online costs. RoboFoundry reports success on six short conditions (\cref{tab:covsix}) and only success rates in its PRO tables \citep{liang2026foundry}.
\par\end{samepage}

\endgroup

%% file: AirDive/AirDive_SkillTests71.tex
\section{Which skill gets to act?}\label{app:ablate71}
When several skills can handle the same command, the first to accept determines the approach. We vary their order and the rule for choosing a target. All three conditions use the same skill library, instruction, camera and action limit.

\Cref{fig:Skills77} compares the three conditions on the same starts.

\sheetplate{AirDive_Charts77}{12}{\textbf{Trying the main routines first solved more of these starts, and relaxing the checks solved fewer.} All panels use the same 3,612 LIBERO-Plus starts. \textbf{a}, Failures under each condition, split by whether any skill sent a task command. Relaxed leaves 15 starts without a command instead of 49 but fails on 27 more starts than Early. \textbf{b}, Starts solved by only one of the two conditions named on the left. \textbf{c}, Success of the first condition minus the second in percentage points with 95\% intervals over the 40 tasks. Filled marks have intervals above zero. The interval for Default minus Early includes zero.}{fig:Skills77}

\paragraph{Three conditions on LIBERO-Plus.}
We use the 3,612 trials from the seven perturbations for which we have all three conditions. The \emph{default} order tries specialized geometric recovery after the main task routines. \emph{Early} gives these recovery skills priority. If a skill finds no target that satisfies its tests, it passes the request to the next skill. \emph{Relaxed} keeps the same priority as Early and can override an ambiguity check, take the first candidate, or select the closest available component when no candidate meets the size constraints. It still needs an observed candidate, a feasible waypoint and a command. A request to clear the camera can move the arm even when no skill sends a task command.

\begin{table}[!htbp]\centering\small
\caption{\textbf{Changing one decision at a time.} Each row uses the same 3,612 starts. No command counts starts without a task command. Rewrite counts language model calls. Motion counts a displacement of at least 1\,mm.}\label{tab:order71}
\begin{tabular*}{\linewidth}{@{\extracolsep{\fill}}llrrrrr@{}}
\toprule
Order & On a failed match & No command & Rewrite & Motion & Wins & Success (\%)\\\midrule
Default & Pass & 49 & 77 & 3,612 & 3,423 & 94.77\\
Early & Pass & 49 & 77 & 3,612 & 3,327 & 92.11\\
Early & Relaxed & 15 & 54 & 3,610 & 3,300 & 91.36\\
\bottomrule
\end{tabular*}
\end{table}

\paragraph{Which requests change?}
Prioritizing the recovery skills changes the plan on 2,904 starts. Both orders send a task command on the same number of starts, but the default order solves 121 that Early misses. The reverse occurs 25 times. With the order held fixed, relaxing the checks changes 103 plans. Among these starts both rules succeed on 17 and fail on 43. Early succeeds alone on 35 and Relaxed on eight. Thus Relaxed sends task commands on 34 additional starts in aggregate and has 27 fewer successes.

\begin{table}[!htbp]\centering\small
\caption{\textbf{Paired success differences on all starts.} Each comparison lists cases solved by both conditions, only the first, only the second and neither. The difference is the first success rate minus the second in percentage points. We resample the 40 tasks with replacement 10,000 times, preserving all starts and both conditions of a drawn task.}\label{tab:allorder71}
\begin{tabular*}{\linewidth}{@{\extracolsep{\fill}}lrrrrr@{}}
\toprule
Conditions & Both & First & Second & Neither & Difference [95\%]\\\midrule
Default and Early & 3,302 & 121 & 25 & 164 & 2.66 [$-$0.30, 8.12]\\
Early and Relaxed & 3,292 & 35 & 8 & 277 & 0.75 [0.17, 1.42]\\
Default and Relaxed & 3,268 & 155 & 32 & 157 & 3.41 [0.17, 8.95]\\
\bottomrule
\end{tabular*}
\end{table}

\paragraph{Identical plans.}
For the 3,509 starts on which Early and Relaxed choose the same initial plan, all outcomes agree. On 3,461 of these starts neither branch calls the language model. Their action streams agree as well. The two rules can differ internally and still reach the same plan, for instance if the extra candidate fails a second geometric test. \Cref{bench71:hash} distinguishes plans, actual command sequences and measured position traces.

\paragraph{How we use these trials.}
We specified the Early and Relaxed comparison after inspecting the initial planning decisions and before the simulator runs. The all-start differences in \cref{tab:allorder71} are descriptive. The library design used development replays, including examples from the designated split. The default row contributes 3,423 of the 9,446 successes in \cref{tab:seven71}. The other conditions test decision rules on the same starts. We also tested First, which retains the requirement for an in-range component (\cref{bench71:sparsecheck}).

%% file: AirDive/AirDive_Schedules71.tex
\apxpart{Budgets, partial records and withdrawal}
\section{What an equal view budget allows}\label{arc71:allocation}

In the can experiment, a robot that knows the two product names can choose a better grasp without taking another picture. A different question is whether it needs the requested name to decide \emph{when to look}. We can separate the two decisions because the experiment pairs each initial image with two instructions. We then vary which requests may share a budget. Both restrictions can change the value of a view even when the total number of views stays fixed. These retrospective comparisons use the original endpoints. The program records are under \texttt{review-controls/} in the archive.

\subsection{Which requests can the camera distinguish?}\label{arc71:classes}

Let $\mathcal P$ partition the requests by the information available to the camera selector. A deterministic selector takes a view for every member of a class $C$ or for none. The controller that grasps the object still receives the full instruction. Each request runs separately, so selecting a class spends $|C|$ views. For policy $t$, let $y_{ti}$ and $z_{ti}$ denote the first-image and overhead outcomes, $d_{ti}=z_{ti}-y_{ti}$ and $g_C=\sum_{i\in C}d_{ti}$. Its best attainable score under this restriction is
\begin{equation}
 V_t(B,\mathcal P)=\sum_i y_{ti}+
  \max_{x}\sum_C g_C x_C \quad \text{subject to}\quad \sum_C |C| x_C\le B,\qquad x_C\in\{0,1\} .
 \label{arc71:eqclasses}
\end{equation}
This ceiling uses the recorded outcomes to choose classes in hindsight. A rule that sees only the initial image at test time may fall short of it.

Suppose each class contains two requests and all increments are nonnegative. Let $a$ count pairs with two rescues and $u$ pairs with one. With separate decisions, $2a+u$ views recover all rescues. Tying the decisions costs another $u$ views. To see how the difference varies with the budget, write $k=\lfloor B/2\rfloor$. Each of the first $a$ pairs gives two rescues and each of the next $u$ gives one. The tied and unrestricted gains are therefore
\[
 2\min(k,a)+\min\{(k-a)_+,u\},
 \qquad \text{and}\qquad \min(B,2a+u)
\]
respectively. At equal \emph{marginal probabilities} within each pair and a budget on the expected number of views, replace $k$ by $B/2$. The largest expected gap is $u/2$, attained at $B=2a+u$. This relaxation permits a fractional last pair. A hard limit can leave one view unused. Disruptions change the calculation further. A pair with increments $(1,-1)$ contributes zero under tied decisions at any budget, though selecting its first member alone adds one success.

\begin{table}[!htbp]\centering
\caption{\textbf{How much does the selector need to know about the instruction?} Native successes out of 48 requests on 24 images of the cans. Both rules switch to the same overhead controller. The four central columns allow at most 24 views. The final two give the fewest views needed to attain all 44 overhead successes in hindsight.}\label{arc71:cans}
\small
\begin{tabular*}{\linewidth}{@{\extracolsep{\fill}}lrrrrrrr@{}}
\toprule
 & No & \multicolumn{4}{c}{Successes with up to 24 views} & \multicolumn{2}{c}{Views to reach 44}\\
\cmidrule(lr){3-6}\cmidrule(l){7-8}
Grasp rule & views & Sauce only & Two per reset & Tied by image & Free & Tied & Free\\\midrule
Local &12&34&34&34&36&44&32\\
Joint &40&42&44&44&44&4&4\\
\bottomrule
\end{tabular*}
\end{table}

\paragraph{Two names for one image.}
In \cref{app:can-protocol}, Local benefits twice on ten images, once on twelve and never on two. Joint benefits twice on just two images and never on the remaining 22. Consequently, of the 40 views saved by changing the grasp rule under tied decisions, 28 come from fewer errors and 12 from eliminating the pairs that benefit on only one request. At 24 views, even separate decisions with hindsight leave Local four short of Joint without a view (\cref{arc71:cans}). The reset limit in the table allows any two of the four requests sharing a reset, regardless of which object appears on which side.

\paragraph{A contact can precede a correct grasp.}
The contact records help interpret the rescues. Local stops after the 20 clearing commands on 26 requests, Joint and the overhead controller on four each. Among the remaining 22 Local attempts, ten touch the other can first. One of those ten succeeds, and one of the twelve that touch the requested can first fails. Joint and the overhead controller also succeed on four and three requests, respectively, after first touching the other can. On all 12, 40 and 44 native successes the predicate holds for all 50 follow-up steps. Scoring the identity of the first object touched would change the comparison.

\subsection{A second fit can distinguish two copies of the same preview}\label{arc71:refitting}

For the masked drawer inputs of \cref{app:depth-protocol}, a class consists of the two versions of one layout. Both have the same initial depth samples, color, instruction and feasible plans. The version changes which samples the second fit can read from the stored frame. A selector using the preview alone must choose between immediate overhead and a refit with no new view. A third policy refits first and can still request a view. It performs the second fit even when it ultimately takes a picture.

\begin{table}[!htbp]\centering
\caption{\textbf{Where the gains from another image occur.} Both records means the refit-only and immediate-overhead executions are available on that triggered input. Each outcome column reports native successes / stable placements on that common denominator. The last column counts extra images after refitting.}\label{arc71:depth}
\small
\begin{tabular*}{\linewidth}{@{\extracolsep{\fill}}lrrrrrrrr@{}}
\toprule
 & & Masked & & Both & Refit & Immediate & Selective & Extra\\
Panel & Layouts & inputs & Triggered & records & only & overhead & after refit & images\\\midrule
1 &20&40&32&32&16/13&32/28&32/27&16\\
2 &20&40&32&32&32/28&32/28&32/28&0\\
3 &16&32&24&24&21/19&24/20&24/21&3\\
4 &16&32&18&17&16/16&17/15&17/16&1\\\midrule
All &72&144&106&105&85/76&105/91&105/92&20\\
\bottomrule
\end{tabular*}
\end{table}

\paragraph{The two inputs.}
Panel 1 restores all hidden samples for one fit and leaves the mask in place for the other. Panels 2--4 instead remove the same number of samples per $48\times48$ tile and row and column parity. One mask favors a band 198--213\,mm above the table for drawers in panel 2 and 205--220\,mm in panels 3 and 4. Its partner favors pixels outside that band. The last two panels also match the number removed at RGB edges. We count a pixel as an edge point when a four-neighbor difference reaches 24 in any color channel. No new exposure is needed for either fit.

\paragraph{When can a proposal enter?}
A feasible proposal needs visual evidence for the requested support and a height error of at most 12\,mm. It must beat the next eligible candidate by more than 3\,mm if there is one. To insert it as a distinct grasp, we require no original candidate within 30\,mm in three dimensions and horizontal distance greater than 95\,mm from every original candidate. A failed insertion prompts the extra view. On these records the number of proposals alone reproduces this decision. The ceilings below would also apply if a cheaper test extracted exactly the same information.

\paragraph{Matched views.}
Of 53 triggered layouts, 52 have both executions on both inputs. The remaining layout has them on one input, which gains nothing from immediate overhead. On 20 of the 52 complete pairs, one input gains and its partner does not. Both inputs have zero gain on the other 32 pairs. Thus 20 views tied to the initial preview can add at most ten native successes to the 85 from refitting. Recovering all twenty requires 40 views. Selective acquisition attains all twenty with 20 views. Sixteen of the gains arise in panel 1, where the refit sees either all or none of the missing depth. With matched missing counts, panel 2 contributes no gains and panels 3 and 4 contribute four on the common denominator (\cref{arc71:depth}).

The unmatched input is the band mask on layout 10 of panel 4. The selective policy takes a view after refitting and succeeds stably. The pixel rule uses only the refit and fails. Neither execution supplies an immediate view. Both remain in the comparison of 16 layout pairs in \cref{app:twoviews}. On the unmasked controls, the initial depth has no artificially hidden edges to recover. The edge test then always declines an extra view, even after a trigger. It cannot measure sensitivity to natural occlusion.

\paragraph{What counts as stable here?}
The native score stops at 220 commands. The withdrawal diagnostic checks the predicate at success and throughout 12 opening, ten rising and ten holding steps. The gripper must reach at least 80\% of its opening after release and maintain that threshold from the end of the rise. The hand must rise at least 60\,mm. From the end of the rise, it must avoid contact with every bowl and maintain either 100\,mm vertical clearance or 120\,mm horizontal clearance. The target may drift at most 15\,mm from its first hold position. Under this stricter outcome, changing from refit only to immediate overhead gains 21 placements and loses six. The nonnegative-gain formula applies to the native comparison.

\subsection{Which blocks leave room for a better image ranking?}\label{arc71:ranking}

In the experiment of \cref{app:camera61}, each controller ranks four requests from the initial images. It selects exactly one. If all four increments coincide, choosing the right request cannot change the score. If the increments differ, one choice may rescue a failure while another costs a success.

\begin{table}[!htbp]\centering
\caption{\textbf{How often can ranking help?} Each row covers 600 starts in 150 blocks. All and Chosen give counts of rescues / disruptions under an overhead view on every start or on the one selected per block. Flat counts blocks with equal increments. Best counts blocks containing a rescue. No block forces a loss. Gap gives the successes missed relative to the best one-view choice in each block.}\label{arc71:ranks}
\small
\begin{tabular*}{\linewidth}{@{\extracolsep{\fill}}llrrrrrrr@{}}
\toprule
Split & Controller & First & All & Chosen & Flat & Best & Net gain & Gap\\\midrule
Calibration & Geometry &491&23/8&12/3&124&20&9&11\\
 & Vision &554&17/6&9/2&130&14&7&7\\
 & Local &506&50/28&24/5&100&30&19&11\\\midrule
Held out & Geometry &446&17/9&7/3&127&16&4&12\\
 & Vision &429&37/6&11/0&124&23&11&12\\
 & Local &361&109/9&32/4&94&61&28&33\\
\bottomrule
\end{tabular*}
\end{table}

\paragraph{One choice per block.}
On the held-out starts Geometry makes an optimal choice on 139 of 150 blocks. On 127 it could have chosen any request. Of the 23 that distinguish choices, it gets 12 right. Vision and Local get 14 of 26 and 24 of 56 right. The gap can exceed the number of mistakes because choosing a disruption over a rescue costs two. All three controllers select the same request on 71 blocks. Two distinct requests receive votes on 55 blocks and three on 24.

Averaging uniformly over the four positions would yield $(8+31+100)/4=34.75$ additional successes across the three controllers on test. Their own rankings yield $4+11+28=43$, a difference of 8.25 over 1,800 controller--request combinations. This gives the 0.46 points in \cref{tab:camera61b}. Even a ranking that found the best request in every block could add only $16+23+61=100$ successes at this quota. For Local, 109 rescues concentrate in 61 blocks, so spending one view in each block necessarily misses at least 48 of them. The change from calibration to test in \cref{arc71:ranks} concerns both where gains occur and which of them the ranking selects.

\subsection{Holding the number of views fixed across lighting conditions}\label{arc71:quotas}

The four development resets in \cref{tab:allbits} cross instructions and positions under original and warm light. Each transfer asks for milk or juice on a basket task, or butter or cream cheese on a tray task. All four controllers reapply their own assignment rule to the chosen image. In this study Joint gives the larger red-minus-blue contrast to juice or butter. Green uses the lower green intensity for the same product. Visual uses a model on paired crops. These rules can disagree after acquisition even on the same overhead frame. In the can experiment above, the two rules share a single overhead branch.

\begin{table}[!htbp]\centering
\caption{\textbf{The timing of success changes which views help.} The first column gives native successes on 32 requests. The remaining columns give rescues / disruptions, first by deadline on the same 32 pairs, then by light on 16 pairs each.}\label{arc71:clock}
\small
\begin{tabular*}{\linewidth}{@{\extracolsep{\fill}}lrrrrrr@{}}
\toprule
& First / overhead & \multicolumn{3}{c}{Rescues / disruptions} & \multicolumn{2}{c}{Full horizon by light}\\
\cmidrule(lr){3-5}\cmidrule(l){6-7}
Controller & Full horizon & 5\,s & 10\,s & Full & Original & Warm\\\midrule
Local &20/26&6/3&6/0&6/0&2/0&4/0\\
Joint &14/20&8/2&9/3&9/3&1/3&8/0\\
Green &14/22&6/1&9/1&9/1&3/1&6/0\\
Visual &14/26&8/6&10/2&12/0&6/0&6/0\\
\bottomrule
\end{tabular*}
\end{table}

\paragraph{When the clock stops.}
The clock starts after reset and acquisition of the initial image, immediately before the policy runs. Success by five or ten seconds requires that the simulator has returned a positive task predicate by the cutoff. Opening and withdrawal follow that first hit. The same trajectory can give different binary records at different deadlines. For Visual the median time to the first millimeter of motion is 17.3\,ms across 64 trials. The median time to a millimeter of motion after approach begins is 2.26\,s on the 52 trials with that measurement. Among its 40 native hits the median time to success is 6.36\,s. The clearing move can start well before the program chooses a grasp.

\paragraph{Which quotas can move?}
We use the same full-horizon record three ways. Starting from two views per block of four, we allow four views on each pair of adjacent blocks. In development and on the six new resets this combines both lights of the same reset. On the eight new tasks it combines four can requests with four other products. Finally, we pool the entire study. Each budget allows a view on half the requests.

\begin{table}[!htbp]\centering
\caption{\textbf{A fixed total budget can create or remove a conflict.} Each separate maximum and the shared sum use an upper limit of half the block. The same shared sum is attainable when every block must spend its full quota. Fewest counts views needed to attain the shared sum with the upper limit. Loss is the sum of separate maxima minus the shared sum, in successes.}\label{arc71:groups}
\small
\begin{tabular*}{\linewidth}{@{\extracolsep{\fill}}llrrrrr@{}}
\toprule
Study & Policy order & Block size & Separate maxima & Shared sum & Fewest & Loss\\\midrule
Development & Local, Joint, Green, Visual &4&26, 21, 23, 26&96&14&0\\
 & &8&26, 23, 23, 26&96&14&2\\
 & &32&26, 23, 23, 26&98&16&0\\\midrule
New tasks & Local, Joint, Green &4&48, 48, 48&142&12&2\\
 & &8&48, 48, 48&144&14&0\\
 & &48&48, 48, 48&144&14&0\\\midrule
New resets & Local, Conditional, Green &4&33, 33, 41&105&9&2\\
 & &8&35, 35, 41&109&11&2\\
 & &48&35, 35, 41&109&11&2\\
\bottomrule
\end{tabular*}
\end{table}

\paragraph{How pooling creates a conflict.}
On development resets 2 and 4, number the four original-light requests 1 through 4 and the warm ones 5 through 8. Visual needs $\{1,3,6,7\}$ for a perfect eight. Joint needs $\{5,6,7\}$. Their union requires five views. Allowing views to move across lights increases Joint's individual maximum by one on each reset, while the largest shared sum stays fixed. Pooling across resets as well supplies both missing slots. The loss from sharing thus goes from zero to two and back to zero (\cref{arc71:groups}).

On the new tasks, blocks 5 and 7 require both sauce views for Local and a soup view for Joint. Their neighboring blocks need none. A single extra slot from each neighbor suffices. In the new-reset study, the original light of reset 5 produces a different conflict. Conditional needs the first and third requests to reach its maximum. Green succeeds initially on all four and loses every one it views. Moving unused capacity into that block cannot preserve Green's four successes while rescuing Conditional.

\section{How many paired outcomes determine a score or a ranking?}\label{arc71:audits}

A schedule spends views when a robot acts. An evaluator spends trials to learn what different schedules would achieve. These budgets have different units. For example, in a block of four requests with four controllers, each controller may take only one extra view. Comparing the controllers can still require twelve overhead trials beyond the data for a reference controller.

We study the second budget using the binary records of \cref{app:rankproof,app:motion58,app:rim57}. These are offline comparisons on the original executions. They ask what an evaluator could establish with limited access to the table. The learned-policy studies instead estimate performance on held-out starts using all their recorded branches.

\subsection{When does a partial record suffice?}\label{arc71:stopping}

A block contains $n$ requests, a source and $m$ rivals, with a view cap $1\le b\le n$. The evaluator knows the source's two outcomes on each request and all rivals' first outcomes. This costs $(m+2)n$ trials. A query selects one rival $t$ and request $i$ and reveals its overhead outcome $z_{ti}$. All assignments to the unread entries are possible. We require either a single schedule of at most $b$ views that maximizes every controller's score, with all scores specified, or proof that no such schedule exists. Every completion must justify the answer. We call the two cases \emph{sharing} and \emph{conflict}. The evaluator tests for both before the first query and after every answer.

\paragraph{Two ways to justify a choice.}
For each source optimum $S$, construct a list of outcomes to check. Choose one of the following tests for each rival.
\begin{itemize}
\item[(A)] Read all selected outcomes. On every selected first success, require another success. On every omitted first failure, read the overhead outcome and require another failure.
\item[(B)] When $|S|=b$ and every selected request initially fails for this rival, read just the $b$ selected outcomes and require that all succeed.
\end{itemize}
Both tests determine the rival's score. Test A permits either answer on a selected first failure because it needs the value for scoring. Test B attains the largest possible increment, $b$.

These lists cover every shared optimum. An optimal schedule cannot contain a disruption, since dropping that view would improve the score. An omitted rescue would improve the score by addition or by replacing a neutral view, unless all $b$ selected requests are rescues. This leaves exactly the two tests above. An answer that violates a requirement rules out its list. A surviving list always has a satisfying completion because the other entries are free. If no list survives, sharing is impossible. A surviving list with every required entry read settles the schedule and scores. Conversely, a fixed schedule with a known score for every completion must have every selected entry known. Whether all $b$ are rescues is then known for each rival. If they are not, every omitted first failure must have a known zero. Thus the list test stops at the first prefix that determines an answer.

\paragraph{What a numerical score costs.}
Let $P_t$ be the set of rescues for controller $t$, $F_t$ its first failures, and $U$ the rivals with $|P_t|<b$. We say a controller saturates when it has at least $b$ rescues. On a completed record that permits sharing, the shortest proof for a particular common optimum $S$ has length
\begin{equation}
 C(S)=\sum_{t\in U}|F_t|+(m-|U|)b+\sum_{i\in S}w_i,
 \qquad w_i=\sum_{t\in U}y_{ti}.
 \label{arc71:cost}
\end{equation}
A rival in $U$ needs all its first failures checked and its selected first successes checked for preservation. Otherwise an unseen rescue could improve the schedule or an unseen selected outcome could change its score. A saturated rival needs only the $b$ selected rescues. Each term is necessary, and together they pass A or B for every rival. The first two terms alone suffice for the separate optimal scores, if we drop the requirement of one shared schedule.

\paragraph{Minimizing the proof after observing the record.}
Every controller below saturation requires all its rescues and forbids all its disruptions. A saturated controller permits only its rescues and requires $b$ selections. Intersect the allowed sets, include the union of required requests and check capacity. If any controller saturates, fill the remaining places with allowed requests in order of increasing $w_i$. Otherwise keep only the required requests. This minimizes \cref{arc71:cost} by exchanging any costlier optional choice for a cheaper one. The prices are integers from zero to $m$, so grouping requests by price gives a linear scan of the outcome table. Write $C_\star$ for the shortest proof. On a conflict, we instead define $C_\star$ as the smallest subset of measured entries ruling out every shared schedule. For the four-request blocks we find it by checking every subset of the hidden entries at their recorded values.

\subsection{Choosing the next trial}\label{arc71:orders}

\paragraph{Updated and frozen lists.}
Updated chooses a surviving list with the fewest unread entries, then prefers the larger schedule, the lexicographically earlier tuple of request indices and finally the earlier sequence of tests, with A before B in rival order. Within that list, it reads a first failure before a first success. Remaining ties follow rival order, then request number. Frozen ranks lists and their entries in exactly this way once, concatenates the lists and drops duplicate queries after their first occurrence. It can still stop early. Both use the same visible evidence and exact stopping test. We use the controller order of each table, omitting the source.

\paragraph{When does the search itself cost nothing extra?}
Suppose sharing is possible and no controller saturates. Write $R=\bigcup_t P_t$, including the source. Checking all rival first failures identifies $R$. Every common optimum contains $R$, which already fits the cap and incurs no disruption. Checking the remaining rival outcomes in those columns suffices. By \cref{arc71:cost} these checks are necessary.

Updated makes exactly these checks. While a first failure remains unread, any list using A throughout includes at least one such entry. A surviving list using B also has one, since a completed B test would show saturation. Updated therefore reads failures until it knows every rescue. Only A tests can now survive. Every remaining list includes the preservation checks on $R$, and the list for $R$ itself survives. A shortest list can require nothing extra.

More generally, if some controller saturates, a scored common optimum must use $b$ views and reveal at least $mb$ entries. Reading even all $mn$ entries gives a ratio of at most $n/b$ to $C_\star$ on records that permit sharing. The bound is sharp for a deterministic search. Take a source indifferent to every view and rivals that initially fail everywhere. For each request answer one until the last rival query. On that last query, answer zero for the first $n-b$ requests completed, then one for the remaining $b$. At every prefix the answers can extend to a record with $b$ all-one columns. These columns alone give every rival $b$ rescues. The evaluator must finish all $b$ to return a schedule with scores. It therefore reads $mn$ entries, although the $mb$ entries in those $b$ columns would suffice as a proof. Determinism makes the resulting responses a single fixed record.

\paragraph{Can a single query rule out every schedule?}
If all surviving lists require the same value at an unread entry, the opposite answer proves a conflict. Conversely, if a list omits that entry or accepts either value, it survives both answers. We call a common requirement \emph{unanimous}. A variant called Priority tests unanimous entries first, preferring first successes and then the usual rival and request order. When none are unanimous it follows Updated.

On a record that permits sharing, a unanimous check removes no list and shortens each surviving list by one. It preserves all relative lengths and tie decisions. To compare Priority with Updated, cache the answers that Priority reads early. Each cached entry remains necessary in every list that Updated still considers after the same other answers. Omitting these cached entries shortens all those lists equally. Both procedures therefore agree on the next uncached check, and every cached entry is eventually required for the returned proof. They read the same set on a compatible record. On a conflict the order can help or hurt, as the two new panels below illustrate.

\paragraph{Optimized comparisons.}
We also optimize query orders under a common prior that assigns equal probability to zero and one independently at every hidden entry. The prior chooses the next query. The stopping decision still has to be right on every completion. Let $E$ record the observed entries and let $\mathcal Q(E)$ contain the allowed next queries. An optimal adaptive tree minimizes expected remaining cost, with $T(E)=0$ at a decisive prefix and otherwise
\begin{equation}
 T(E)=1+\min_{e\in\mathcal Q(E)}
 \frac{T(E\cup\{e=0\})+T(E\cup\{e=1\})}{2}.
 \label{arc71:tree}
\end{equation}
The unrestricted tree may query any unread entry. The two-stage tree can interleave rivals freely but initially queries only first failures. It may query first successes once each rival has either shown $b$ rescues or exhausted its first failures. Both trees break ties by rival and request. They are optimal for their respective information and action constraints under the prior. The unrestricted optimum can spend more on a particular measured record.

For a fixed order, let $p(A)$ be the fraction of assignments to a subset $A$ of entries that leave the block unresolved. The expected number of queries is the sum of $p(A)$ over the proper prefixes. We minimize this sum by subset recursion, adding one unread entry to $A$ at a time, with the same tie order. The prior-optimal fixed order, like Frozen, stops at the first conclusive prefix.

\paragraph{Independent stopping check.}
A four-request block with three rivals has $3^{12}$ partial records, counting each entry as unread, zero or one. For each rival separately we enumerate all completions of its four outcomes. The union of its optimizing schedules contains those still possible for this rival. Their intersection, restricted to schedules with every selected outcome known, contains the guaranteed scored choices. Intersect each set across rivals and with the source optima. An empty possible set proves conflict, and a nonempty guaranteed set proves sharing. The first test uses the freedom to combine completions of different rivals. We use these sets for the tree recursions and to verify the first decisive prefix of the list orders.

\subsection{Matched comparisons on the program records}\label{arc71:matched}

\begin{table}[!htbp]\centering
\caption{\textbf{Updating helps most when only one view is available.} Each row combines eight development blocks and four choices of source. Entries are queries to resolution / blocks resolved by six queries, with 32 comparisons per row before totals. A conflict counts as resolved. Minimum uses the actual answers in hindsight. The fixed order and trees optimize under the independent fair prior.}\label{arc71:development}
\small
\begin{tabular*}{\linewidth}{@{\extracolsep{\fill}}rlrrrrrr@{}}
\toprule
Views & Endpoint & Minimum & Frozen & Updated & Fixed order & Two-stage tree & Free tree\\\midrule
1 & 5\,s &126/28&171/21&134/28&187/20&134/28&134/28\\
  & 10\,s &97/32&119/32&103/32&144/32&103/32&103/32\\
  & Full &99/32&114/32&103/32&145/32&103/32&103/32\\
  & Total &322/92&404/85&340/92&476/84&340/92&340/92\\\midrule
2 & 5\,s &216/20&222/20&216/20&244/12&218/18&218/18\\
  & 10\,s &231/24&239/23&233/23&245/17&231/24&231/24\\
  & Full &240/24&242/23&242/23&248/17&240/24&240/24\\
  & Total &687/68&703/66&691/66&737/46&689/66&689/66\\
\bottomrule
\end{tabular*}
\end{table}

\paragraph{Development.}
Each replay starts from the same 20 observed outcomes per block, with twelve rival overhead outcomes hidden. It may spend up to six queries for the early decision in \cref{arc71:development}. We separately continue to resolution. The two caps, three deadlines and four sources reuse the same 256 executions on four resets. Across the 96 one-view comparisons, twelve end in conflict. Relative to Frozen, Updated saves queries on 32 comparisons and ties on 64. All seven additional decisions at six queries come from the warm-light blocks of resets 1 and 3 at five seconds.

With two views, every comparison permits sharing. The shortest proofs for the individual maxima cost 582 queries. Verifying preservation under a common schedule requires another 105, giving 687. Updated spends 691. It misses the minimum twice, both times on reset 3 in original light with Joint as the source. At ten seconds and at the full horizon it uses eight queries instead of six. On the 40 comparisons without saturation it spends exactly the minimum of 351 queries in total. Frozen needs 363 on these and ties Updated at 340 on the other 56. These sums charge each replay afresh.

\paragraph{What do the counts buy in execution time?}
With Local as source across all eight blocks, 160 known trials account for 530.9 of the 944.1 recorded policy seconds. At the full horizon and cap one, Frozen queries 29 more outcomes with 143.6 recorded seconds and Updated queries 26 with 116.8 seconds. At cap two they each query 60 with 240.7 seconds. We sum the measured durations through policy return of the branches each order selects in \texttt{trace-checks/development\_times.csv}. The clock excludes reset, acquisition of the initial image, follow-up and the evaluator's choice of queries. The sums describe the same stored executions. They do not measure elapsed time for a new serial run.

\begin{table}[!htbp]\centering
\caption{\textbf{The same information and stops on two further panels.} Local supplies both outcomes. Each panel has 12 blocks of four and a cap of two views per block. Each row starts with 192 known outcomes and may query 96. The last five columns give additional queries through resolution.}\label{arc71:further}
\small
\begin{tabular*}{0.98\linewidth}{@{\extracolsep{\fill}}lrrrrrrr@{}}
\toprule
Panel & Shared & Conflicts & Minimum & Frozen & Updated & Priority & Free tree\\\midrule
New tasks &10&2&18&18&18&25&18\\
New resets &11&1&40&41&41&40&40\\
\bottomrule
\end{tabular*}
\end{table}

\paragraph{Why the priority can reverse.}
The new tasks alternate can and other grocery blocks. Each request has a different reset. All six blocks without cans require no queries. The controllers have already succeeded everywhere, and the empty schedule certifies those scores. In four can blocks, Local requires the two sauce views. Checking both views for Joint and Green costs four queries per block. In blocks 5 and 7 a single Joint rescue on the omitted basket soup proves conflict. Its first outcomes are \texttt{0111} and \texttt{0110}, respectively. It cannot fill two slots with rescues on the two sauce requests. Updated reads the omitted failure first. Priority instead verifies preservation on four and three first successes before checking that failure, spending seven more queries (\cref{arc71:further}).

The new resets cross positions and light on six physical resets. In the original light of reset 5 the source has \texttt{1111/1110}, Conditional \texttt{0101/1010} and Green \texttt{1111/0000}. Once the first Conditional rescue is known, Green must preserve its success at that position. Priority checks this immediately and proves conflict in two queries. Updated looks for a second Conditional rescue first and uses three. The orders tie in every other block of this panel. Both panels use only the full-horizon strings of \texttt{inputs/table45.csv}.

\begin{table}[!htbp]\centering
\caption{\textbf{Finding and proving a schedule on eight requests.} Local is the source on the grocery blocks and Reach on the bowls. Each block has 40 known outcomes, 24 hidden entries and a cap of four views. The digits name one shortest common schedule by position within each grocery block. All blocks permit sharing.}\label{arc71:large}
\small
\begin{tabular*}{0.93\linewidth}{@{\extracolsep{\fill}}llrrrr@{}}
\toprule
Grocery block & Selected & Known & Minimum & Frozen & Updated\\\midrule
Original light 1 & 1, 2, 4, 5 &40&12&12&12\\
Original light 2 & 1, 2, 3, 4 &40&14&14&14\\
Warm light 1 & 4, 6, 7, 8 &40&16&24&20\\
Warm light 2 & 6, 7, 8 &40&19&24&19\\\midrule
All groceries & 32 requests &160&61&74&65\\
All bowls & 40 requests &200&16&17&16\\
\bottomrule
\end{tabular*}
\end{table}

\paragraph{Two studies with eight requests per block.}
On the eight-task grocery blocks of \cref{tab:eight63}, only the fourth block admits more than one common optimum. The three selected requests there can be joined by any one of the other five positions. Updated needs 225 outcomes of 256 including those given, compared with 221 for a shortest proof (\cref{arc71:large}).

On the bowls of \cref{app:rim57}, Reach supplies both branches. In order, the rivals are Lateral, Near and Clear. Lateral and Clear each have seven first failures, Near none. No controller saturates. Requests 7 and 15 are the only rescues and both Lateral and Clear fail initially on each of them. Thus the required checks consist of fourteen first failures and the two Near successes on those same requests. Updated needs $(5,3,2,3,3)$ queries over the five blocks. This is 216 trials including the 200 already visible, out of 320.

\paragraph{When one execution can answer several queries.}
The counts above charge one trial for each rival outcome. If two planners demonstrably produce the same feedback program on the same request, a different accounting applies. Reuse requires the same start, clearing prefix, image, action and feedback rules, step limit and deterministic dynamics. Under these conditions the states agree after each action by induction, so the two programs yield the same native result. Equal success bits alone do not justify reuse. Timing thresholds can also invalidate it.

Suppose these program classes are known in advance, are confined to one request each and have otherwise unrestricted binary outcomes. In \cref{arc71:cost}, take the union of all selected rival entries and all first failures of rivals in $U$. Remove classes already known from the source and count each remaining class only once. Revealing those classes still supplies all the required outcomes. Conversely, changing an unseen class with a selected entry changes a score. Changing a class with an omitted first failure of an unsaturated rival can increase its optimum. The same union therefore gives the exact cost in additional executions for that schedule. Comparing counts obtained under these two information sets requires reporting which programs the evaluator can identify before execution.

\subsection{Which tied schedules would an evaluator actually choose?}\label{arc71:ties}

For ranking we return to the convention of \cref{app:rankproof}. Every block must spend its full quota while attaining the source's maximum under the cap. The eligible schedules for a source may therefore be empty even on a block that permits sharing. We keep the same schedule for source and rival. Here we ask whether the choice among ties can change the winner without using any rival overhead outcomes.

\begin{table}[!htbp]\centering
\caption{\textbf{Breaking Joint's ties using only the visible trials.} Entries are Joint minus rival in successes at the full horizon. Joint ranks its own increments first. A secondary key favors earlier or later positions, more or fewer first failures among the four controllers, or more pairs of controllers with different first outcomes. Residual ties follow the original order.}\label{arc71:priorities}
\small
\begin{tabular*}{\linewidth}{@{\extracolsep{\fill}}llrrrrr@{}}
\toprule
 & & \multicolumn{2}{c}{Position} & \multicolumn{2}{c}{First failures} & Pairwise\\
\cmidrule(lr){3-4}\cmidrule(lr){5-6}
Study & Rival & Earlier & Later & Most & Fewest & disagreement\\\midrule
Development & Green &0&0&$-2$&$+2$&0\\
Eight per block & Local &0&$+5$&$-1$&$+5$&$-1$\\
Eight per block & Green &$-4$&$-3$&$-4$&$-3$&$-4$\\
\bottomrule
\end{tabular*}
\end{table}

\paragraph{One order applied to every block.}
Let $f$ count first failures on a request. The disagreement key in \cref{arc71:priorities} is $f(4-f)$. For the two pairs that reverse, the margins under the most and fewest failures remain unchanged under every fixed permutation used to break residual ties. Thus information already available to the evaluator can support opposite rankings. We tested these keys retrospectively.

We can also omit all secondary information and vary only the order of positions. Of the $4!=24$ orders reused across the eight development blocks, four favor Green, twelve tie and eight favor Joint. Of the $8!=40{,}320$ orders on the four larger blocks, 180 favor Local, 2,376 tie and 37,764 favor Joint. Green beats Joint on every one. A fixed order couples the choices across blocks. Counting each eligible allocation once, as in \cref{fig:ranking}, instead allows different choices in different blocks.

\paragraph{Where does the reversal come from?}
The development margin of Joint over Green has generating function
\[
 324(1+x^2)(2+x^{-1})^2 .
\]
The exponent gives the margin, so negative powers count Green wins. Original light on reset 1 gives the first factor in parentheses. Warm light on resets 2 and 4 gives the two remaining factors. All other blocks contribute zero margin with a combined multiplicity of 324. Thus the counts at margins $-2,-1,0,1,2$ are $324,1{,}296,1{,}620,1{,}296,1{,}296$. Dropping reset 1 eliminates every Joint win. Dropping resets 2, 3 or 4 in turn gives $162/324$, $864/1{,}944$ and $162/324$ Joint wins. These are changes in the set of eligible schedules on the remaining resets.

If we allow unused views, 154,880 of 209,088 Joint optima favor Joint. The nine shortest Joint optima all favor it. They use seven views, and Green scores between 18 and 20. Only the full-quota comparison fixes expenditure at 16 views on every schedule.

\subsection{How much evidence settles a reversal?}\label{arc71:reversals}

\Cref{thm:both} tells us when \emph{every} completion permits both winners. To decide whether \emph{any} completion does, the same unknown result must take the same value on both candidate schedules. Testing the two margins on different completions would give the rival two chances to choose that value.

Let $S,T$ be eligible schedules across all blocks. Write $M$ for the source score, $\ell$ for the rival score on $S$ when unread outcomes equal zero and $h$ for its score on $T$ when they equal one. Let $r$ count unread entries used by both schedules. To put the rival below $M$ on $S$ and above $M$ on $T$, set unknowns unique to $S$ to zero and those unique to $T$ to one. If $j$ shared unknowns equal one, the scores are $\ell+j$ and $h-r+j$. An integer $0\le j\le r$ satisfying both strict inequalities exists exactly when
\begin{equation}
 \ell\le M-1,\qquad h\ge M+1,\qquad h-\ell-r\ge2.
 \label{arc71:possible}
\end{equation}
For example, if a single eligible schedule has one known success and two unread entries, its score ranges from one to three. For $M=2$ the two extreme scores straddle the source, but $r=2$ prevents a reversal on any one completion.

Within each block enumerate pairs of eligible schedules and record $(\ell,h,r)$. Add the triples across blocks, retaining only the smallest $r$ at each $(\ell,h)$. A larger overlap cannot help in \cref{arc71:possible}. If no resulting triple passes the test, the partial record already rules out a reversal.

\paragraph{After checking the common score.}
For each eligible reference in \cref{tab:four63} we first run Updated to a decision on each block. We retain every result it read, including on blocks where it proved conflict. These partial records establish five reversals, exclude 22 and leave seven open. The number of source wins is already exact in twelve of the 34 directed comparisons. Several pairs use the same queried outcomes, so these 34 decisions share evidence.

\begin{table}[!htbp]\centering
\caption{\textbf{Seven open comparisons all resolve against a reversal.} Relevant entries are still unread and occur on at least one eligible schedule. Counts are additional rival outcomes after the common-score search. Fixed uses block then request order. Adaptive uses conditional counts. Minimum uses the completed record. Each row pays separately.}\label{arc71:remaining}
\small
\begin{tabular*}{\linewidth}{@{\extracolsep{\fill}}lllrrrr@{}}
\toprule
Study & Source & Rival & Relevant & Fixed & Adaptive & Minimum\\\midrule
Development & Joint & Local &7&5&5&5\\
 & Green & Local &5&3&3&3\\
New resets & Local & Green &27&19&19&18\\
 & Conditional & Green &25&17&17&16\\
Eight per block & Local & Green &7&5&4&4\\
 & Joint & Green &10&4&2&2\\
 & Conditional & Green &7&5&4&4\\\midrule
Total &&&88&58&54&52\\
\bottomrule
\end{tabular*}
\end{table}

\paragraph{Which rival outcome to read next.}
For an unread entry $e$, let $N_e(v)$ count assignments of the other unknowns that permit a reversal given $e=v$. Choose the entry maximizing $|N_e(1)-N_e(0)|$, breaking ties by block and request. To compute these counts, enumerate assignments within each block and tabulate how often each interval of attainable rival score extrema occurs. Add endpoints across blocks and multiply multiplicities. Sum the counts on intervals strictly straddling $M$. The two orders in \cref{arc71:remaining} stop on the same tests, \cref{thm:both,arc71:possible}. All four queries saved by the adaptive order occur on the larger blocks.

For the minimum, enumerate subsets of each block's unknowns revealed at their actual values. Each subset leaves a set of possible intervals, one per remaining assignment. For ruling out a reversal we can discard an interval contained in another. If the narrower interval straddles $M$ after adding the contribution of other blocks, the wider one does too. Add interval endpoints across blocks, remove contained intervals again and retain the cheapest path to each resulting set. The least cost among sets with no straddling interval gives the final column.

\paragraph{A sign can cost less than an exact count.}
After the 62 queries of \cref{app:cert63}, filling all unread Green entries with zeros gives 5,544 Joint wins. Filling them with ones gives 1,296. Both records permit a reversal. To fix the exact count of 2,592, each of 27 Green overhead entries matters. Each occurs in an eligible schedule and flipping it alone changes the count on the measured record. The other five occur in none. Twenty of the 27 have already been read, so seven more are necessary and sufficient. Starting from scratch, just 15 Green answers in the right positions can establish both signs. Those positions depend on the completed record. The mask in \texttt{certificate/witness.csv} describes that smaller proof.

\section{What changes when success must survive withdrawal?}\label{arc71:withdrawal}

The first-hit comparison of \cref{app:motion58} gives a particularly simple answer to the transfer question. At a fixed visual selector, switching among three motion controllers leaves the view increment unchanged on every request. Any schedule optimal for one motion controller therefore remains optimal for the others. Requiring the predicate to hold after release changes this conclusion. We trace the change from individual contacts to four-controller comparisons, then ask how the endpoint affects the number of outcomes an evaluator needs.

\subsection{The limits of a successful contact}\label{arc71:rim}

The bowl study in \cref{app:rim57} varies contact direction at a fixed motion controller. The two cameras can change the centers of the pickup and destination, the angle of the hand or both. For a grasp of radius $r=46$\,mm, the displacement between contacts is $(d+ru)-(x+ru)=d-x$. The offset cancels in the displacement but shifts the entire path. Under the Reach criterion, the squared distances from the initial wrist $p$ to both contacts sum to
\[
 \|x+ru-p\|^2+\|d+ru-p\|^2
 = \|x-p\|^2+\|d-p\|^2+2r^2+
   4r\,u^\top\!\left(\frac{x+d}{2}-p\right).
\]
The minimizing unit vector points toward $p$ from the midpoint. A zero vector defaults to the near edge. The Clear rule instead evaluates its 16 directions at $x+86u$ in millimeters, excluding detected centers within 40\,mm of $x$ and using the Reach criterion to break clearance ties.

\begin{table}[!htbp]\centering
\caption{\textbf{A grip that always reaches the task predicate can still lose the placement.} Each grip has 40 paired requests. The first column of counts gives first-image / overhead hits. The remaining counts use only camera pairs with both 50-step outcomes known. Both and Neither count agreements on uninterrupted success. Only first and Only overhead count the changes.}\label{arc71:rimhold}
\small
\begin{tabular*}{\linewidth}{@{\extracolsep{\fill}}lrrrrrr@{}}
\toprule
Grip & Hits & Pairs scored & Both & Neither & Only first & Only overhead\\\midrule
Near &40/40&35&25&1&4&5\\
Reach &37/37&35&24&3&6&2\\
Lateral &33/33&37&21&9&4&3\\
Clear &33/33&36&26&7&0&3\\
\bottomrule
\end{tabular*}
\end{table}

\paragraph{Following the first hit.}
We score each grasp from the 50 predicates after its first hit (\texttt{examples/bowls/panel.csv}). A native failure scores zero. A hit after step 170 of 220 lacks a complete window and has unknown persistence. Near satisfies the native predicate with both images on all 40 starts, yet on nine of the 35 complete pairs only one image gives uninterrupted success. Reach preserves every first-hit result across views, but the placement survives only with the first image on six pairs and only with overhead on two (\cref{arc71:rimhold}). The grips have different missing windows. The paired counts measure changes within a grip.

\paragraph{Where the 24 interventions end.}
The four selected cases of \cref{tab:hybrid63} distinguish what the hand does from how long the evaluator watches. On request 7, the first pickup estimate ends the trial during approach at step 46. The overhead estimate reaches release at step 161 with either destination. Both hits survive all 50 steps. On request 13 the three successful combinations reach release at step 136 and retain the placement. Using both overhead centers ends in retraction at step 206 without a hit.

On drawer request 15, all four trials with the original direction stop during grasp at step 118. Changing the direction produces hits at steps 171--173. On request 35 the original direction succeeds at step 173 or 186. The new direction stops during approach at step 46 with every pair of centers. The eight drawer hits leave fewer than 50 steps. The direction experiment identifies the cause of the first-hit changes on those starts, while their persistence remains unknown.

\subsection{Holding the visual choice fixed as motion changes}\label{arc71:motion}

We now use the separate 48 starts of \cref{app:motion58}. Within a camera condition the direct, corrected and predictive controllers for a given selector share its visual choice. Direct sends the desired waypoint to the operational-space controller. Correction allows up to six extra commands during lowering and again during placement while the position error exceeds 1\,mm. It offsets the waypoint along the residual by the smaller of 6\,mm and the residual norm. The extra commands count against the task limit.

After clearing, the predictive controller estimates velocity from the last two positions, starting at zero. For a waypoint $p$ it uses the surrogate dynamics and objective
\begin{align*}
 v_{j+1}&=0.35v_j+0.30u_j, \qquad x_{j+1}=x_j+v_{j+1},\\
 \min_{u_0,\ldots,u_5}\quad
 &\sum_{j=0}^{5}\left(\|x_{j+1}-p\|^2+0.14\|u_j\|^2+0.07\|u_j-u_{j-1}\|^2\right).
\end{align*}
Only the first displacement is sent, clipped at 5\,cm per axis. The next solve uses the new measured position and the previous clipped command. Orientation, gripper targets and the inner servo stay fixed. We use $V,G$ locally for Vision and Geometry with direct motion, and subscripts $c,p$ for correction and prediction. The analytic alternative uses lower green intensity to assign the first grocery class and the near edge on bowls.

\begin{table}[!htbp]\centering
\caption{\textbf{Paired effects of overhead by endpoint.} Each score entry gives first image / overhead. Each change entry gives rescues / disruptions. First hits use all 48 pairs per row. Both later endpoints use the indicated number of complete pairs, counting native failures as zero. A hit with a truncated follow-up has an unknown later score.}\label{arc71:motionhold}
\small
\begin{tabular*}{\linewidth}{@{\extracolsep{\fill}}lrrrrrrr@{}}
\toprule
& \multicolumn{2}{c}{First hit} & Later & \multicolumn{2}{c}{All 50 steps} & \multicolumn{2}{c}{Step 50}\\
\cmidrule(lr){2-3}\cmidrule(lr){5-6}\cmidrule(l){7-8}
Controller & Scores & $+/-$ & pairs & Scores & $+/-$ & Scores & $+/-$\\\midrule
$V$ &28/34&6/0&46&25/26&6/5&25/28&6/3\\
$V_c$ &28/34&6/0&46&20/32&12/0&23/32&9/0\\
$V_p$ &27/33&6/0&46&22/27&8/3&25/28&6/3\\\midrule
$G$ &26/34&10/2&48&23/27&11/7&25/30&9/4\\
$G_c$ &26/34&10/2&48&20/32&15/3&23/34&13/2\\
$G_p$ &25/33&10/2&48&22/30&13/5&25/31&10/4\\\midrule
Analytic &40/41&4/3&46&37/33&4/8&37/35&4/6\\
\bottomrule
\end{tabular*}
\end{table}

\paragraph{Same counts, different requests.}
Among the 46 complete Vision pairs, correction increases the net gain from an overhead view from one uninterrupted placement to twelve. The difference comes from five fewer initial placements and six more overhead placements. Counting only the last step gives another distinction. Direct and predictive Vision both gain six and lose three at step 50. The actual increments still disagree on six requests (\cref{app:sustained58,arc71:motionhold}). Even if every incomplete outcome favored agreement, the disagreements on observed requests would preclude transfer of every optimum in both directions at every cap by \cref{thm:loss}.

\paragraph{A strong rival can settle first place.}
The analytic alternative reaches 40 first hits from the initial image and has three disruptions. Under any choice of views it therefore scores at least 37. The upper bound for any of $V,G,V_p$ is 36. We can find a tighter bound by requiring both policies to use the same schedule. With $a$ denoting the analytic controller, its smallest lead over rival $t$ across all schedules, allowing any number of views, is
\[
 \min_S \bigl(H_a(S)-H_t(S)\bigr)=
 \sum_i (y_{ai}-y_{ti})+\sum_i\min(0,d_{ai}-d_{ti}).
\]
Include each request where the view helps the rival more. The resulting minima against $V,G,V_p$ are seven, seven and eight. The reversal between $V$ and $G$ persists in this larger comparison, but neither can finish first. We added the analytic selector after collection began. Its first-hit bound does not carry over to uninterrupted success, where it loses eight placements to a change of view on the 46 scorable pairs.

\subsection{Which four-controller comparisons still admit a shared optimum?}\label{arc71:completions}

We compare two panels of four controllers each. The correction panel uses $(V,G,V_c,G_c)$ and the prediction panel uses $(V,G,V_p,G_p)$. They share all 192 direct executions. Each has eight first hits without the full 50-step window, all in blocks 3 and 9. The two missing camera pairs for direct Vision are the same in both panels. Within each panel we enumerate all $2^8$ ways to fill its missing outcomes, using each assignment consistently across schedules. This gives bounds conditional on the observed entries. The counts of assignments carry no probability weights.

\begin{table}[!htbp]\centering
\caption{\textbf{Withdrawal eliminates common optima under every completion.} Shared counts blocks out of twelve where all four policies attain their separate maxima on one schedule. Loss is the sum of those maxima minus the largest common total, in successes. $D$ is the largest loss to direct Geometry on a direct Vision optimum, summed over blocks. For each column group we recompute the separate maxima using that group's budget rule.}\label{arc71:survival}
\small
\begin{tabular*}{\linewidth}{@{\extracolsep{\fill}}llrrrrrr@{}}
\toprule
& & \multicolumn{3}{c}{Up to three views} & \multicolumn{3}{c}{Exactly three views}\\
\cmidrule(lr){3-5}\cmidrule(l){6-8}
Motion panel & Endpoint & Shared & Loss & $D$ & Shared & Loss & $D$\\\midrule
Correction & First hit &12&0&6&12&0&6\\
Prediction & First hit &12&0&6&12&0&6\\
Correction & All 50 steps &7--8&8--10&9&7&6--8&7\\
Prediction & All 50 steps &8--9&3--5&9&7--8&5--7&7\\
\bottomrule
\end{tabular*}
\end{table}

\paragraph{A conflict with no missing entry.}
In block 1 the sustained outcomes of direct Vision are \texttt{0011/0000}. Its corrected counterpart gives \texttt{0000/0011}. The overhead view loses the third and fourth placements for one and recovers both for the other. No allocation of up to three views can make both optimal. In block 4, direct Vision yields \texttt{0011/0001}, while both modified Geometry controllers give \texttt{0000/0010}. The third request alone creates opposing preferences. This conflict affects both panels.

Across all completions, moving from first hit to uninterrupted placement raises the worst loss to Geometry under a Vision optimum from six to nine with a cap of three. Requiring exactly three views reduces that worst loss to seven (\cref{arc71:survival}). A smaller transfer loss under a compulsory quota need not improve the score. The quota can lower the recipient's own maximum as well.

\subsection{The endpoint can change which search costs less}\label{arc71:querychange}

\begin{table}[!htbp]\centering
\caption{\textbf{Query cost at first hit.} Each row rotates the source over four controllers in twelve blocks, for 48 replays of the same starts. Each replay gives 20 outcomes and hides twelve. Minimum counts the shortest proofs in hindsight. Fixed is the best fixed order under the fair prior. The last two columns count decisions within six queries.}\label{arc71:rotations}
\small\setlength{\tabcolsep}{3pt}
\begin{tabular*}{\linewidth}{@{\extracolsep{\fill}}lrrrrrrrrr@{}}
\toprule
 & View & \multicolumn{6}{c}{Queries through resolution} & \multicolumn{2}{c}{By six}\\
\cmidrule(lr){3-8}\cmidrule(l){9-10}
Panel & cap & Minimum & Frozen & Updated & Fixed & Two-stage tree & Free tree & Updated & Free tree\\\midrule
Correction &1&144&168&152&186&152&152&40&40\\
 &2&228&232&228&290&232&242&36&32\\
 &3&264&272&268&318&268&278&28&28\\\midrule
Prediction &1&144&168&152&187&152&152&40&40\\
 &2&234&243&234&294&238&248&35&31\\
 &3&270&278&274&327&274&285&27&27\\\midrule
Analytic &1&132&158&144&174&144&144&40&40\\
 &2&201&219&201&274&211&217&36&28\\
 &3&243&257&249&303&249&264&28&28\\
\bottomrule
\end{tabular*}
\end{table}

\paragraph{Which trials these counts share.}
The analytic panel uses $(V,G,a,V_p)$ in that order. It adds 96 executions to the correction and prediction panels. The three panels together use 672 distinct trials on 48 starts. Every first-hit comparison in \cref{arc71:rotations} permits sharing, so Priority and Updated require identical sets of outcomes. At cap two, Updated attains the shortest proof on every comparison in all three panels. The two trees minimize expected cost on independent fair outcomes. Their higher costs here illustrate the effect of an outcome distribution different from the prior.

\paragraph{The designated comparison.}
With direct Vision as source, the correction panel and one view per block, Updated and both trees use 38 additional queries. Frozen uses 44, the prior-optimal fixed order 48 and the minimum is 34. The twelve blocks start with 240 outcomes, giving 278 of 384 with Updated. It uses $(2,3,4,7,3,0)$ queries on the first six blocks and the same counts on the last six. Only blocks 4 and 10 require more than six. In both, the source is indifferent, direct Geometry and corrected Geometry initially fail on every request and gain on the third. Updated tries the first two requests for direct Geometry before finding the rescue, accounting for both extra queries in each block.

\begin{table}[!htbp]\centering
\caption{\textbf{Uninterrupted success on the ten blocks with complete follow-up.} The source is direct Vision. Both panels allow up to three views per block and start with 200 known outcomes. Entries give additional queries / decisions by six queries. We exclude blocks 3 and 9 for every order.}\label{arc71:complete}
\small
\begin{tabular*}{\linewidth}{@{\extracolsep{\fill}}lrrrrrrr@{}}
\toprule
Panel & Minimum & Frozen & Updated & Priority & Fixed & Two-stage tree & Free tree\\\midrule
Correction &54/7&72/6&68/6&62/6&68/5&57/7&58/7\\
Prediction &58/6&75/5&72/5&71/5&80/5&65/6&66/6\\
\bottomrule
\end{tabular*}
\end{table}

\paragraph{Why looking for failures first can help.}
At the longer endpoint, the two-stage tree uses five fewer queries than Priority on the correction panel and six fewer on the prediction panel (\cref{arc71:complete}). Block 4 explains both differences. Direct Vision loses the third placement with overhead. On that request both Geometry controllers initially fail. The two-stage tree checks the third request for direct Geometry, then the first and third for modified Geometry. The first modified attempt stays a failure, and the third becomes a success. Since only two other requests could still improve for modified Geometry, no three-view optimum for that controller can omit request 3. The source must omit it. The proof takes three queries. Priority reads eight outcomes with correction and nine with prediction before establishing the same conflict.

The endpoint changes the resource comparison in two ways. It changes which requests benefit from another image, and it changes which successes the evaluator must verify to establish sharing. The same first-hit response to a new image can therefore justify exchanging schedules at that endpoint and leave a conflict once the hand withdraws.

%% file: AirDive/AirDive_DoJoTiming71.tex
\apxpart{RoboDojo, shared lists and skills}
\section{RoboDojo from scheduled layouts to measured movement}\label{dojo71:results}

On Make Kong the controller succeeds on 149 of 150 trials, yet it takes at least five seconds to move on every trial. On Insert key, all 148 measured first movements occur within five seconds and the controller fails on all 150 trials. We trace the gap between starting to move and finishing a task using the records behind \cref{app:covdojo}. The cache experiment varies how the controller computes masks and features.

\subsection{Which layouts contribute to each seed?}\label{dojo71:records}

The unit of the schedule is a configuration, seed and layout index. A Generalization task has two configurations, each with layout indices 0 through 24 per seed. Each of the other 30 tasks has one configuration with indices 0 through 49 per seed. A native verdict gives a binary success and a score on a scale from 0 to 100. Successful trials score 100. A failure can receive partial credit. For instance, Insert key averages 13.20 despite zero successes.

\begin{table}[!htbp]\centering
\caption{\textbf{Generalization at the original step limits.} F and R denote fixed and randomized settings. Each seed column gives successes / verdicts out of 25 planned. Score averages native points over verdicts. The final columns pool seeds within a setting. P95 is in seconds to first measured movement. Late counts responses at or after five seconds. Absent counts verdicts without a movement time. Fast wins require movement before five seconds and eventual success.}\label{dojo71:general}
\small\setlength{\tabcolsep}{2pt}
\begin{tabular*}{\linewidth}{@{\extracolsep{\fill}}llrrrrrrrrr@{}}
\toprule
 & & & \multicolumn{3}{c}{Seed} & & \multicolumn{4}{c}{Movement and outcome}\\
\cmidrule(lr){4-6}\cmidrule(l){8-11}
Task & Set & Steps & 0 & 1 & 2 & Score & P95 & Late & Absent & Fast wins\\\midrule
Arrange largest number & F & 1050 & 25/25 & 24/25 & 24/25 & 98.27 & 0.969 & 0 & 0 & 73\\
Arrange largest number & R & 1050 & 20/25 & 22/25 & 23/25 & 89.47 & 1.073 & 0 & 0 & 65\\
Fold clothes & F & 500 & 22/25 & 24/25 & 19/25 & 89.33 & 2.756 & 0 & 0 & 65\\
Fold clothes & R & 500 & 13/25 & 12/25 & 14/25 & 57.33 & 3.039 & 0 & 12 & 39\\
Hang mugs & F & 800 & 10/25 & 10/25 & 12/25 & 62.40 & 5.141 & 6 & 0 & 28\\
Hang mugs & R & 800 & 5/25 & 3/25 & 9/25 & 38.93 & 8.641 & 48 & 0 & 6\\\addlinespace
Make toast & F & 1400 & 7/25 & 7/25 & 5/25 & 33.33 & 1.385 & 0 & 0 & 19\\
Make toast & R & 1400 & 1/25 & 1/25 & 0/22 & 7.64 & 1.455 & 0 & 0 & 2\\
Pack objects in box & F & 1300 & 4/25 & 4/25 & 2/25 & 37.80 & 2.334 & 0 & 0 & 10\\
Pack objects in box & R & 1300 & 5/25 & 2/25 & 1/25 & 32.73 & 2.350 & 0 & 0 & 8\\
Pour liquid into cup & F & 400 & 15/25 & 15/25 & 19/25 & 65.33 & 2.143 & 0 & 0 & 49\\
Pour liquid into cup & R & 400 & 17/25 & 22/24 & 20/25 & 79.73 & 1.742 & 0 & 4 & 59\\\addlinespace
Push T & F & 600 & 21/25 & 21/25 & 24/25 & 88.00 & 2.377 & 0 & 0 & 66\\
Push T & R & 600 & 18/25 & 19/25 & 18/25 & 73.33 & 3.476 & 0 & 0 & 55\\
Sort nesting dolls & F & 1050 & 22/25 & 17/25 & 19/25 & 77.33 & 0.896 & 0 & 0 & 58\\
Sort nesting dolls & R & 1050 & 15/25 & 11/25 & 13/25 & 52.00 & 0.973 & 0 & 0 & 39\\
Stack blocks & F & 550 & 25/25 & 25/25 & 25/25 & 100.00 & 1.649 & 0 & 0 & 75\\
Stack blocks & R & 550 & 24/25 & 24/25 & 23/25 & 95.47 & 1.806 & 0 & 0 & 71\\\addlinespace
Stack bowls & F & 800 & 12/25 & 14/25 & 16/25 & 60.20 & 1.925 & 0 & 0 & 42\\
Stack bowls & R & 800 & 13/25 & 18/25 & 16/25 & 66.87 & 2.094 & 0 & 0 & 47\\
Laptop and headphones & F & 800 & 0/25 & 0/25 & 0/20 & 14.86 & 0.808 & 0 & 0 & 0\\
Laptop and headphones & R & 800 & 0/25 & 0/25 & 0/25 & 11.73 & 0.942 & 0 & 0 & 0\\
Sweep blocks & F & 1000 & 22/25 & 24/25 & 23/25 & 92.00 & 4.761 & 1 & 0 & 69\\
Sweep blocks & R & 1000 & 16/25 & 14/25 & 12/25 & 56.00 & 4.458 & 1 & 0 & 41\\
\bottomrule
\end{tabular*}
\end{table}

\paragraph{The effect of missing verdicts on the layout comparison.}
The fixed settings yield 558 successes with five verdicts missing. The randomized settings yield 444 with four missing. Each has 900 slots. Assigning every unresolved trial the outcome most favorable to the randomized setting leaves a gap of $558-(444+4)=110$ successes. The opposite assignment gives 119. Fixed layouts lead under every assignment in nine tasks. Randomized layouts always lead in pouring liquid and stacking bowls. The laptop task can tie or favor the fixed setting. These are comparisons of the two collections of layouts. Their indices do not define matched physical states.

\begin{table}[!htbp]\centering
\caption{\textbf{The other 30 configurations.} L, M, O and P denote Long-Horizon, Memory, Open and Precision. Each seed contributes 50 scheduled slots. A cell such as 3/27 for Fill egg holder means three wins and 24 losses with 23 missing verdicts. A missing movement time instead belongs to an episode with a verdict. Column definitions follow \cref{dojo71:general}.}\label{dojo71:other}
\small\setlength{\tabcolsep}{2pt}
\begin{tabular*}{\linewidth}{@{\extracolsep{\fill}}llrrrrrrrrr@{}}
\toprule
 & & & \multicolumn{3}{c}{Seed} & & \multicolumn{4}{c}{Movement and outcome}\\
\cmidrule(lr){4-6}\cmidrule(l){8-11}
 & Task & Steps & 0 & 1 & 2 & Score & P95 & Late & Absent & Fast wins\\\midrule
L & Classify objects & 1100 & 30/50 & 23/50 & 23/50 & 68.73 & 0.831 & 0 & 0 & 76\\
L & Fill egg holder & 700 & 3/41 & 4/41 & 3/27 & 34.68 & 1.033 & 0 & 0 & 10\\
L & Fill pen holder & 1100 & 13/50 & 7/50 & 12/50 & 48.77 & 1.549 & 0 & 0 & 32\\
L & Make Kong & 600 & 49/50 & 50/50 & 50/50 & 99.33 & 34.837 & 150 & 0 & 0\\
L & Organize table & 1000 & 30/50 & 37/50 & 31/50 & 89.17 & 2.165 & 0 & 0 & 98\\
L & Play stacking toy & 1200 & 43/50 & 45/50 & 46/50 & 95.40 & 2.515 & 0 & 0 & 134\\
L & Play tic tac toe & 1100 & 49/50 & 50/50 & 50/50 & 99.83 & 0.901 & 0 & 0 & 149\\
L & Bottles into dustbin & 700 & 31/50 & 37/50 & 37/50 & 82.00 & 2.800 & 0 & 0 & 105\\\midrule
M & Cover blocks & 800 & 48/48 & 50/50 & 50/50 & 100.00 & 1.990 & 0 & 0 & 148\\
M & Imitate sorting & 1600 & 0/50 & 0/50 & 2/50 & 3.37 & 1.801 & 0 & 0 & 2\\
M & Match on conveyor & 700 & 43/50 & 39/50 & 37/50 & 79.33 & 96.053 & 150 & 0 & 0\\
M & Press by number & 700 & 44/45 & 35/38 & 45/49 & 93.94 & 1.057 & 0 & 0 & 124\\
M & Swap T & 400 & 50/50 & 50/50 & 50/50 & 100.00 & 2.937 & 0 & 0 & 150\\
M & Swap blocks & 700 & 46/50 & 46/50 & 48/50 & 93.33 & 0.770 & 0 & 0 & 140\\\midrule
O & Align blocks & 200 & 49/50 & 50/50 & 49/50 & 98.67 & 0.953 & 0 & 0 & 148\\
O & Classify by language & 1100 & 21/50 & 18/50 & 22/50 & 53.87 & 0.838 & 0 & 0 & 61\\
O & General pickup & 200 & 44/50 & 37/50 & 40/50 & 80.67 & 5.242 & 10 & 0 & 112\\
O & Conveyor by image & 700 & 14/50 & 12/50 & 6/50 & 21.33 & 17.763 & 49 & 0 & 18\\
O & Pour by language & 800 & 39/50 & 41/50 & 41/50 & 80.67 & 2.427 & 0 & 0 & 121\\
O & Solve equation & 300 & 13/50 & 10/50 & 14/50 & 24.67 & 0.869 & 0 & 0 & 37\\
O & Stack by language & 400 & 50/50 & 50/50 & 50/50 & 100.00 & 3.890 & 2 & 0 & 148\\
O & Store tools & 900 & 4/50 & 5/50 & 3/50 & 50.00 & 7.938 & 44 & 0 & 9\\\midrule
P & Build tower & 1050 & 50/50 & 50/50 & 50/50 & 100.00 & 1.668 & 0 & 0 & 150\\
P & Deposit coin & 300 & 0/31 & 2/39 & 3/32 & 6.86 & 1.321 & 0 & 0 & 5\\
P & Fasten screws & 1900 & 37/50 & 41/50 & 28/50 & 84.60 & 0.635 & 0 & 0 & 106\\
P & Insert key & 300 & 0/50 & 0/50 & 0/50 & 13.20 & 1.281 & 0 & 2 & 0\\
P & Insert tubes & 500 & 42/50 & 36/50 & 42/50 & 86.53 & 0.670 & 0 & 0 & 120\\
P & Play xylophone & 500 & 42/50 & 37/50 & 40/50 & 79.33 & 0.968 & 0 & 0 & 119\\
P & Plug in charger & 400 & 46/50 & 46/50 & 45/50 & 91.33 & 1.663 & 0 & 0 & 137\\
P & Pour balls into vase & 600 & 26/50 & 28/50 & 33/50 & 58.00 & 1.149 & 0 & 21 & 87\\
\bottomrule
\end{tabular*}
\end{table}

\paragraph{Missing scores.}
Seven configurations account for all 13 incomplete cells among the 162 in \cref{dojo71:general,dojo71:other}. For capability $c$ let $n_c$ count scheduled slots, $w_c$ native successes and $u_c$ missing verdicts. If no additional information is available, the full range of the five-capability mean, in percent, is bounded by
\[
  20\sum_c\frac{w_c}{n_c}
   \quad\text{and}\quad
  20\sum_c\frac{w_c+u_c}{n_c}.
\]
The reported score uses the lower endpoint. The upper endpoint describes a hypothetical assignment of all missing verdicts to success. A missing Memory verdict can change the mean twice as much as one in Generalization. In \cref{dojo71:seeds}, the ordering by the lower endpoints can change if the missing verdicts differ across seeds. These ranges describe missing outcomes and carry no sampling probabilities.

\begin{table}[!htbp]\centering
\caption{\textbf{Score bounds at fixed denominators.} Pooled divides wins by scheduled slots. The final columns weight the five capabilities equally. Rates are percentages.}\label{dojo71:seeds}
\small
\begin{tabular*}{\linewidth}{@{\extracolsep{\fill}}lrrrrrrr@{}}
\toprule
Seed & Scheduled & Verdicts & Wins & Missing & Pooled & Lower & Upper\\\midrule
0 & 2100 & 2065 & 1288 & 35 & 61.33 & 62.72 & 64.58\\
1 & 2100 & 2067 & 1269 & 33 & 60.43 & 61.57 & 63.40\\
2 & 2100 & 2050 & 1287 & 50 & 61.29 & 62.60 & 64.98\\\midrule
All & 6300 & 6182 & 3844 & 118 & 61.02 & 62.29 & 64.32\\
\bottomrule
\end{tabular*}
\end{table}

\subsection{Which starts have we seen before?}\label{dojo71:exposure}

We compare the scheduled identifiers with earlier execution records. An exact match uses the suite, configuration, seed and layout index. If that fails, we check for the same configuration and layout index with a different seed. A missing match means only that the earlier records we inspected lack such a key. Among the exact matches, 33 slots lack a verdict and 13 yield a verdict on a replacement layout. This leaves 4,168 with a verdict on the originally scheduled identifier. The first camera image can still differ, as the cache experiment below shows.

\begin{table}[!htbp]\centering
\caption{\textbf{Exposure by capability.} Each slot belongs to the first applicable category from left to right. Original counts verdicts on the scheduled layout, excluding all substitutions. The three Original columns sum to 6,149.}\label{dojo71:history}
\small
\begin{tabular*}{\linewidth}{@{\extracolsep{\fill}}lrrrrrr@{}}
\toprule
 & \multicolumn{2}{c}{Exact key} & \multicolumn{2}{c}{Other seed only} & \multicolumn{2}{c}{No match}\\
\cmidrule(lr){2-3}\cmidrule(lr){4-5}\cmidrule(l){6-7}
Capability & Scheduled & Original & Scheduled & Original & Scheduled & Original\\\midrule
Generalization & 1740 & 1735 & 21 & 20 & 39 & 36\\
Long-Horizon & 590 & 589 & 82 & 68 & 528 & 502\\
Memory & 597 & 564 & 24 & 22 & 279 & 261\\
Open & 693 & 693 & 90 & 90 & 417 & 417\\
Precision & 594 & 587 & 87 & 70 & 519 & 495\\\midrule
All & 4214 & 4168 & 304 & 270 & 1782 & 1711\\
\bottomrule
\end{tabular*}
\end{table}

\paragraph{When a replacement counts.}
A simulator exclusion during control can activate a reserve. The original protocol requires a positive action count, an explicit native instability flag and a final command that the simulator consumed without returning an observation. The resulting record has neither a success bit nor a movement time for scoring. Only a reserve within the same task and seed can take its place. A reset rejection before the first action or a controller error does not pass this test.

All 33 original exclusions occurred on Imitate sorting. The list for each seed contains indices 50 through 64. The evaluator processes the original slots in order and advances the reserve list once per exclusion, including an exclusion on a reserve. Two reserves themselves became unstable. This gives $33+2=35$ exclusions and 33 scored replacements. An earlier snapshot already had two successes among 112 verdicts on this task before any reserve contributed. The final count of two in 150 shows that none of the replacements added a win.

\begin{table}[!htbp]\centering
\caption{\textbf{Reconstructing every substitution.} Layout indices start at zero. Pair the original list with the increasing reserve sequence after removing the skipped index, if any. For instance, seed 0 assigns reserve 55 to layout 30 after reserve 54 becomes unstable.}\label{dojo71:reserves}
\small\setlength{\tabcolsep}{3pt}
\begin{tabular*}{\linewidth}{@{\extracolsep{\fill}}llrrr@{}}
\toprule
Seed & Original exclusions & Reserves tried & Skipped & Scored\\\midrule
0 & 4, 8, 17, 23, 30, 32, 36, 42, 48 & 50--59 & 54 & 9\\
1 & 3, 4, 6, 7, 13, 18, 20, 27, 33, 34, 36, 37, 43, 44, 47 & 50--64 & -- & 15\\
2 & 8, 13, 16, 24, 32, 38, 40, 43, 48 & 50--59 & 57 & 9\\
\bottomrule
\end{tabular*}
\end{table}

\paragraph{Can earlier exposure explain the score?}
The configuration and seed totals alone cannot tell us whether the controller succeeds more often on previously recorded identifiers. Let $n_j$ be the number of original verdicts in cell $j$, $w_j$ its wins and $g_j$ the number of those verdicts in a particular exposure category. The substitution check above lets us use all $w_j$ wins because none came from a reserve. The wins $x_j$ in this category must satisfy
\[
  \max(0,w_j-n_j+g_j)\ \leq\ x_j\ \leq\ \min(w_j,g_j).
\]
At most $n_j-g_j$ wins can occur outside the category. Allocating wins there first attains the lower bound. Reversing the order attains the upper bound.

\begin{table}[!htbp]\centering
\caption{\textbf{Possible wins on original layouts given only the cell totals and category sizes.} Each interval sums the cell bounds within a capability. The denominators are the Original columns of \cref{dojo71:history}.}\label{dojo71:bounds}
\small
\begin{tabular*}{\linewidth}{@{\extracolsep{\fill}}lrrr@{}}
\toprule
Capability & Exact key & Other seed only & No match\\\midrule
Generalization & 953--1001 & 1--18 & 0--31\\
Long-Horizon & 263--486 & 22--68 & 218--441\\
Memory & 453--496 & 2--17 & 172--215\\
Open & 331--504 & 42--88 & 125--298\\
Precision & 274--460 & 9--58 & 210--395\\\midrule
All & 2274--2947 & 76--249 & 725--1380\\
\bottomrule
\end{tabular*}
\end{table}

Ordering the categories from left to right in \cref{dojo71:bounds} simultaneously maximizes wins on exact matches and minimizes them on unmatched identifiers. The reverse order gives the opposite extreme. The difference in pooled success rates can therefore range from $2{,}274/4{,}168 - 1{,}380/1{,}711$ to $2{,}947/4{,}168 - 725/1{,}711$, or $-26.10$ to $+28.33$ percentage points. These assignments use only counts. Neither the direction of the difference nor performance on unseen physical states follows from the number of matching keys.

\paragraph{Missing outcomes.}
The scoring table keeps every scheduled start. Forty-one five-start batches were incomplete. Sixteen exhausted three attempts each, accounting for 30 missing verdicts. The remaining 88 belonged to batches with attempts left. Across all 118 slots, 41 have a recorded reset error, seven an error in the action log and 70 lack their own error record. None contributes a win.

\subsection{What happened before the first movement?}\label{dojo71:timers}

\paragraph{Three events on the same clock.}
The session clock starts after reset, before the controller starts making tool calls. Dispatch records the first joint command, which can repeat a hold. A changed target requires at least 0.001 radians of commanded arm displacement from reset on any joint, or 0.01 in normalized gripper position. Response records the first returned observation in which the command and measured displacement both cross the threshold on the same joint or gripper. For the gripper the command is compared with the reset target and the measurement with the initial encoder reading. Holding the reset position cannot qualify. Preparatory motion can.

\begin{table}[!htbp]\centering
\caption{\textbf{Elapsed times in seconds on the scored runs.} The first three events share a session origin. The last two durations time separate parts of the episode. Missing counts refer to 6,182 verdicts. The percentiles are from the archived distribution summaries.}\label{dojo71:clock}
\small
\begin{tabular*}{\linewidth}{@{\extracolsep{\fill}}lrrrrr@{}}
\toprule
Event or interval & Measured & Missing & Median & P95 & Maximum\\\midrule
First dispatch & 6143 & 39 & 0.761 & 3.213 & 10.883\\
First changed target & 6143 & 39 & 1.303 & 17.505 & 119.007\\
First actuator response & 6143 & 39 & 1.549 & 17.776 & 119.312\\
Reset and setup & 6182 & 0 & 29.025 & 78.665 & 284.970\\
Program execution & 6182 & 0 & 153.898 & 365.141 & 520.700\\
\bottomrule
\end{tabular*}
\end{table}

Reset includes environment setup. The program timer starts before loading the fixed program and extends through execution. Averaging their sum over verdicts gives the episode mean in \cref{tab:time63}. Quantiles of the two intervals need not add to the quantile of their sum. For any clock with $n$ measurements, the evaluator interpolates the sorted times at zero-based position $0.95(n-1)$. The 6,143 recorded first responses, rounded to 0.1\,ms, reproduce the pooled P95 of 17.776\,s. The two surrounding times are 17,743.0 and 17,779.7\,ms. The nearest-rank estimate used across benchmarks in \cref{tab:seven71} takes the latter. For the other clocks in \cref{dojo71:clock} we use the archived summaries.

\paragraph{Where the five seconds went.}
Each of the 461 late responses crosses five seconds in one of three successive intervals. Dispatch is already late in 92. Another 348 have a timely dispatch but no changed target before the cutoff. Only 21 have a timely changed command and miss the cutoff on feedback. The 39 missing movement times lack even a recorded dispatch. All 39 have a negative native verdict. Even if every missing time and every unresolved slot produced movement before five seconds, at most $6{,}300-461=5{,}839$ of 6,300 slots could meet the deadline. The 95th percentile would still be at least five seconds.

\begin{table}[!htbp]\centering
\caption{\textbf{The first event at or beyond five seconds.} Each late episode contributes to exactly one of the first three columns. \emph{Wins} counts eventual successes among the late episodes. All other configurations have no measured late responses. The two conveyor tasks use different instructions.}\label{dojo71:late}
\small
\begin{tabular*}{\linewidth}{@{\extracolsep{\fill}}lrrrrr@{}}
\toprule
Task & Dispatch & Changed target & Feedback & Late & Wins\\\midrule
Make Kong & 0 & 150 & 0 & 150 & 149\\
Match on conveyor & 0 & 150 & 0 & 150 & 119\\
Conveyor by image & 0 & 47 & 2 & 49 & 14\\
Hang mugs, random & 42 & 0 & 6 & 48 & 11\\
Store tools & 40 & 0 & 4 & 44 & 3\\
General pickup & 7 & 0 & 3 & 10 & 9\\
Hang mugs & 2 & 0 & 4 & 6 & 4\\
Stack by language & 1 & 0 & 1 & 2 & 2\\
Sweep blocks & 0 & 1 & 0 & 1 & 0\\
Sweep blocks, random & 0 & 0 & 1 & 1 & 1\\\midrule
Total & 92 & 348 & 21 & 461 & 312\\
\bottomrule
\end{tabular*}
\end{table}

Make Kong and matching an object on the conveyor account for 300 of the late episodes and 268 of the 312 late successes. These two programs issue commands while waiting for visual evidence. Of 5,682 trials with movement before five seconds, 3,532 eventually succeed. Relative to the scheduled slots, the fraction with both events is 56.06\%. Applying the five capability weights to that joint endpoint gives 56.52\%. The deadline applies only to the onset of motion.

\subsection{Does reusing visual computation explain the delay?}\label{dojo71:ablation}

A cache experiment independently varies mask and feature reuse. The mask cache reuses the result of an identical segmentation request, including image bytes, dimensions, text or point prompt, and score threshold. The feature cache reuses an image encoding across prompts when mode, size and image bytes agree. All four settings keep the same geometry code. Each run starts a fresh process. Each of the 54 configurations contributes one identifier from the original schedule. Its four runs execute in sequence on the same device. The orders ABDC and CDBA occur in fourteen blocks each, BCAD and DACB in thirteen each.

\begin{table}[!htbp]\centering
\caption{\textbf{Four settings on the same list of 54 identifiers.} Each setting received 54 native verdicts. Fast uses the strict five-second movement threshold. \emph{Both} counts the fast episodes that also win. Score is the mean native grade. The last two columns give P95 in seconds.}\label{dojo71:cache}
\small
\begin{tabular*}{\linewidth}{@{\extracolsep{\fill}}llrrrrrr@{}}
\toprule
Arm & Caches on & Wins & Fast & Both & Score & Changed target & Response\\\midrule
A & Both & 34 & 52 & 32 & 68.98 & 4.165 & 4.475\\
B & Masks & 35 & 52 & 33 & 70.37 & 4.080 & 4.338\\
C & Neither & 35 & 52 & 33 & 70.09 & 4.350 & 4.607\\
D & Features & 35 & 52 & 33 & 70.83 & 4.369 & 4.677\\
\bottomrule
\end{tabular*}
\end{table}

\paragraph{Which comparisons are paired?}
The task, seed, layout index and scene identifier match within every block. A strict pair also requires identical recorded inputs and an identical state record before action. All 324 within-block pairs differ on the reset RGB image, the controller's initial head image and both wrist images. Depth differs in 37 pairs across seven blocks. Left and right arm joint readings differ in four and ten pairs respectively. The strict criterion admits 0 of 54 blocks and 0 of 324 pairs. All four settings succeed in 28 blocks and fail in fourteen. The remaining twelve contain both outcomes. The counts in \cref{dojo71:cache} cannot isolate a cache effect.

\begin{table}[!htbp]\centering
\caption{\textbf{Which work could the caches skip?} Each row totals 54 trials. A mask hit skips a backend request. Feature reuse skips encoding an image during a backend request. The last two columns restrict the counters to events before the first measured response.}\label{dojo71:operations}
\small
\begin{tabular*}{\linewidth}{@{\extracolsep{\fill}}lrrrrrrr@{}}
\toprule
 & \multicolumn{3}{c}{Mask requests} & \multicolumn{2}{c}{Image features} & \multicolumn{2}{c}{Before response}\\
\cmidrule(lr){2-4}\cmidrule(lr){5-6}\cmidrule(l){7-8}
Arm & Total & Hits & Backend & Encoded & Reused & Mask hits & Features reused\\\midrule
A & 3360 & 374 & 2986 & 687 & 335 & 23 & 7\\
B & 2842 & 266 & 2576 & 959 & 0 & 23 & 0\\
C & 3462 & 0 & 3462 & 1179 & 0 & 0 & 0\\
D & 3079 & 0 & 3079 & 680 & 468 & 0 & 15\\
\bottomrule
\end{tabular*}
\end{table}

For example, A avoids 374 backend calls on its 3,360 requests. B avoids 266 on 2,842. Their request sequences differ, so subtracting their backend totals would mix changes in demand with changes in reuse. Neither switch yields a hit before motion on any of the eight late trials. Make Kong sends no segmentation request before moving at step 121. Conveyor matching sends 49 requests to the backend, with nine image encodings, before moving at step 193.

\begin{table}[!htbp]\centering
\caption{\textbf{The two slowest episodes in each cache setting.} Times in seconds from session start. After the first changed command the measured response follows in 244--261\,ms on all eight episodes.}\label{dojo71:slow}
\small
\begin{tabular*}{\linewidth}{@{\extracolsep{\fill}}lrrrr@{}}
\toprule
 & \multicolumn{2}{c}{Make Kong} & \multicolumn{2}{c}{Match on conveyor}\\
\cmidrule(lr){2-3}\cmidrule(l){4-5}
Arm & Changed target & Response & Changed target & Response\\\midrule
A & 34.572 & 34.825 & 53.439 & 53.692\\
B & 34.191 & 34.438 & 54.274 & 54.533\\
C & 33.627 & 33.881 & 52.108 & 52.352\\
D & 34.218 & 34.465 & 53.877 & 54.138\\
\bottomrule
\end{tabular*}
\end{table}

The same two tasks exceed five seconds in every setting, yet all four P95 estimates are below five seconds. With 54 measurements, P95 puts weights 0.65 and 0.35 on the 51st and 52nd ordered times. The 52nd is Sweep blocks in all four settings. The two trials in \cref{dojo71:slow} occupy positions 53 and 54. Their actual delays therefore have no effect on these percentiles while they remain the two largest.

\paragraph{Reproduction.}
The configuration, seed, timing and cache tables can be reconstructed with \texttt{coverage/dojo-audit/check.py} in the archive.

%% file: AirDive/AirDive_Lists71.tex
\section{How many groups must the policies cover together?}\label{deep71:lists}

Two policies with seven task slots each can cover as many as fourteen distinct tasks. A benchmark that publishes seven eligible tasks for everyone narrows this choice even if each policy may decline any offer. We measure how much the distinction matters in the three Look studies. All analyses here are retrospective. We use the same calibration and held-out starts as in \cref{tab:who}.

\subsection{A sharp bound on the number of PRO tasks}\label{deep71:certificate}

On PRO, the two schedules fitted separately on calibration cover twelve tasks. They deliver 184 net successes over Direct on the test starts. \Cref{deep71:prices} shows that twelve is the \emph{smallest} union that can deliver this gain on these records. Even a scheduler with the complete test results can reach only 183 with eleven tasks. This one-success gap concerns a finite table. The gap at seven tasks is 39 successes, or 4.01 points.

\paragraph{Units and choices.}
Write $n_i$ for the number of test starts in group $i$ and $r=\max_i n_i$. For policy $t$, let $R_{ti}$ and $D_{ti}$ count the Direct failures rescued and the Direct successes disrupted by Look. We use the group totals
\[
 g_{ti}=\frac{r}{n_i}(R_{ti}-D_{ti}).
\]
The net gain of schedules $S_t$ in points is $100\sum_t\sum_{i\in S_t}g_{ti}/(mnr)$ for $m$ policies and $n$ groups. Every PRO group has 18 test starts, so one unit is one success in 972 policy--start cases. In the first run the two policies match on indices and instructions and use different resets. We compute each change within a policy.

Each policy may choose at most $b$ groups. The union of the choices may contain at most $u$ groups. Both constraints hold on every draw, and each choice applies to every start in its group. On a known record the maximum for a common pool of $b$ groups with unrestricted omissions is $h_b(\sum_t [g_t]_+)$. Each policy takes the eligible groups with positive gain. This lets the evaluator choose a different subset for each policy, while keeping the same decision for all starts in a group.

\paragraph{An upper bound from prices.}
Give policy $t$ a price $\lambda_t\geq 0$ per group. For any feasible lists,
\begin{equation}\label{eq:union71}
 \sum_{t=1}^m\sum_{i\in S_t} g_{ti}
 \ \leq\ b\sum_{t=1}^m\lambda_t +
 h_u\!\left(\sum_{t=1}^m [g_t-\lambda_t]_+\right).
\end{equation}
Each selected entry is worth at most its price plus its positive excess over that price. There are at most $b$ prices per policy. All excesses come from at most $u$ groups. Summing the $u$ largest totals bounds this contribution. To prove a bound sharp, it suffices to exhibit feasible lists with the same gain. A price of zero for every policy yields the common pool bound when $u=b$.

\begin{table}[!htbp]\centering
\caption{\textbf{Sharp bounds and attaining schedules on PRO.} The price pair follows the order $\pi_{0.5}$, OFT-R. $H$ is the sum of the $u$ largest positive adjusted gains in \cref{eq:union71}. Adding seven times the sum of the two prices gives the last column. The middle columns complete the fixed lists below. Each witness uses seven slots per policy. Some include groups with zero gain.}\label{deep71:prices}
\small\setlength{\tabcolsep}{3.5pt}
\begin{tabular*}{\linewidth}{@{\extracolsep{\fill}}rrrllrrr@{}}
\toprule
$u$ & Prices & $H$ & Add for $\pi_{0.5}$ & Add for OFT-R & $\pi_{0.5}$ & OFT-R & Total\\
\midrule
7 & $(0,0)$ & 145 & S5, O0 & S3, S8, O2 & 82 & 63 & 145\\
8 & $(0,0)$ & 157 & S4, S5 & S3, S8, O2 & 94 & 63 & 157\\
9 & $(0,0)$ & 168 & S4, S5 & S1, S3, S8 & 94 & 74 & 168\\
10 & $(0,2)$ & 163 & S4, S5 & S1, S6, S8 & 94 & 83 & 177\\
11 & $(1,2)$ & 162 & S4, O7 & S1, S6, O7 & 99 & 84 & 183\\
12 & $(4,3)$ & 136 & S4, S7 & S1, S6, B7 & 99 & 86 & 185\\
\bottomrule
\end{tabular*}
\end{table}

S and O denote the Spatial and Object variants with a changed target. A and B denote the corresponding Position variants. Indices start at zero. In every row, $\pi_{0.5}$ starts with S0, S2, S3, S8 and O2. OFT-R starts with S0, S2, S5 and O0. The remaining groups appear in the table. The actual calibration lists add S4 and O7 for $\pi_{0.5}$ and S1, S6 and A8 for OFT-R. They yield 99 and 85 net successes. The table gives other schedules, constructed from test outcomes to establish attainability.

\paragraph{Independent check by dynamic programming.}
With $u=11$, the prices in \cref{deep71:prices} give the following upper bound on the total gain,
\[
 7(1+2)+\underbrace{29+24+17+16+14+14+13+11+9+9+6}_{\text{eleven largest adjusted totals}}=183.
\]
For a separate calculation, keep the best gain after each task for every triple $(a,c,v)$. The first two counts track slots used by each policy and the third tracks distinct tasks used. Start with value zero at $(0,0,0)$ and all other states unreachable. On task $i$, choose $x,y\in\{0,1\}$, add $xg_{1i}+yg_{2i}$ and advance to
\[
 (a+x,\ c+y,\ v+\max\{x,y\}).
\]
Discard counts above $(7,7,u)$. Each pair of schedules gives a path and each path gives such a pair. Taking the largest reachable value gives the exact ceiling. Saving the choices on an optimal path gives the two lists. Mixing paths cannot raise the ceiling.

\paragraph{Changing the sample.}
The first row of \cref{deep71:subsets} uses all 486 test indices. The second row keeps the fitted schedules and requires matching first RGB images between Direct and Look within each policy, for both policies. The last two rows remove indices shared with the camera study, using the mapping in \cref{app:proindex67}. We refit on the remaining calibration starts, first ranking by net counts and then by rates. Each calculation gives all 27 test tasks equal weight, including those with only two remaining starts. We recompute the ceiling on the same retained starts.

\begin{table}[!htbp]\centering
\caption{\textbf{How much of the PRO gap remains?} Cal. and Test count indices per policy. Two lists and Ceiling give net points over Direct. The ceiling allows each policy to skip any of seven eligible tasks. Minimum is the smallest union cap that can match or exceed the fitted gain with at most seven tasks per policy.}\label{deep71:subsets}
\small\setlength{\tabcolsep}{3pt}
\begin{tabular*}{\linewidth}{@{\extracolsep{\fill}}lrrrrrr@{}}
\toprule
Sample and fit & Cal. & Test & Two lists & Ceiling & Gap & Minimum\\
\midrule
Full sample & 324 & 486 & 18.93 & 14.92 & 4.01 & 12\\
Matched images & 324 & 401 & 19.24 & 14.72 & 4.52 & 12\\
After exclusion, counts & 159 & 246 & 13.65 & 13.45 & 0.20 & 8\\
After exclusion, rates & 159 & 246 & 15.48 & 13.45 & 2.03 & 9\\
\bottomrule
\end{tabular*}
\end{table}

After exclusion, OFT-R has four groups tied for its last slot under each ranking. We score the uniform draw. The margin above the seven-task ceiling falls to 0.20 points with the count ranking. The twelve-task requirement therefore depends on the sample. As a separate check, we kept the full calibration schedules and removed each of the 27 test tasks in turn. With seven slots per policy and a common pool of seven, the fitted lists still gained 27 to 39 successes over the ceiling recomputed on the remaining tasks.

We also varied the common pool size and the per-policy cap together on the full sample. At each cap we refitted both lists using calibration counts. Their expected test gain exceeds the common pool ceiling at every cap from one through thirteen. At thirteen the gap is two successes. At fourteen the pool can reach 203 against 201 for the fitted lists. Larger caps leave both fitted lists unchanged.

\subsection{Which policies should share a schedule?}\label{deep71:grouping}

We allow $k$ nonempty classes of policies, each with its own list. The evaluator has the paired calibration outcomes for all policies. On test, only policy identity and the group label determine which offers apply. Every choice of $k$, from Shared to Own, uses this same information and the same per-policy cap. Policies in one class receive exactly the same offers, including a common draw at a tie. Two classes may choose overlapping lists. The class membership stays fixed across tasks.

Let $c_t$ contain calibration counts of rescues minus disruptions for policy $t$. Each group has the same number of calibration starts within a study. For a partition $\mathcal P$, the largest total calibration gain is
\[
 F(\mathcal P)=\sum_{C\in\mathcal P} h_b\!\left(\sum_{t\in C}c_t\right).
\]
We optimize one list per class and enumerate every partition of each size to maximize $F$. A class with fewer than $b$ positive totals leaves the other slots unused. We average uniformly over maximizing partitions. If $q$ groups tie for $j$ remaining slots within a class, we draw $j$ of the $q$ uniformly without replacement. Each realized comparison therefore uses at most $k$ distinct lists. We evaluate every $k$ on all held-out groups. We report all choices of $k$ without selecting one on test results.

\begin{table}[!htbp]\centering
\caption{\textbf{One list, separate lists and the choices in between.} P, R, S, X and M denote $\pi_{0.5}$, OFT-R, OFT-S, X-VLA and SmolVLA. Slashes separate classes. Fits gives the number of candidate partitions. Cal. is $F$ for the selected partition. Offers and views are expected test totals across policies. The last column gives points over one list with paired 95\% task intervals.}\label{deep71:fits}
\small\setlength{\tabcolsep}{2pt}
\begin{tabular*}{\linewidth}{@{\extracolsep{\fill}}lrrlrrrrr@{}}
\toprule
Study & $k$ & Fits & Classes & Cal. & Offers & Views & Score (\%) & Gain over Shared\\
\midrule
PRO & 1 & 1 & PR & 96 & 252 & 252 & 53.29 & \textemdash\\
 & 2 & 1 & P/R & 129 & 252 & 252 & 57.92 & $4.63\ [0.21, 9.88]$\\
\midrule
S/O & 1 & 1 & PRSXM & 173 & 500 & \textemdash & 79.25 & \textemdash\\
 & 2 & 15 & PRSM/X & 185 & 500 & \textemdash & 79.10 & $-0.15\ [-0.95, 0.75]$\\
 & 3 & 25 & P/RSM/X & 190 & 500 & \textemdash & 78.85 & $-0.40\ [-1.45, 0.73]$\\
 & 4 & 10 & P/RS/X/M & 194 & 500 & \textemdash & 78.55 & $-0.70\ [-2.38, 1.11]$\\
 & 5 & 1 & P/R/S/X/M & 196 & 500 & \textemdash & 78.38 & $-0.88\ [-2.46, 0.68]$\\
\midrule
G/L & 1 & 1 & PSXM & 94 & 400 & 392 & 68.69 & \textemdash\\
 & 2 & 7 & PSX/M & 117 & 390 & 383 & 69.66 & $0.97\ [-0.56, 2.50]$\\
 & 3 & 6 & PS/X/M or P/SX/M & 128 & 390 & 384 & 69.76 & $1.07\ [-0.54, 2.75]$\\
 & 4 & 1 & P/S/X/M & 139 & 390 & 384 & 69.93 & $1.24\ [-0.54, 3.11]$\\
\bottomrule
\end{tabular*}
\end{table}

Spatial and Object (S/O) use 330 and 420 commands. Goal and Long (G/L) use 300 and 520. Both panels have 40 groups and a cap of ten. Views count actual extra images on a selected branch where recorded. The S/O files lack this count. We resample tasks 10,000 times with both perturbations, all policies and both branches together. These intervals hold the fitted schedules fixed.

Splitting a class cannot lower the optimal calibration gain. Its two parts can always do at least as well in total as they did with the common list. Test scores follow different patterns. On S/O the selected partition at each $k>1$ scores below Shared. On G/L the largest increase comes from moving to two classes. Giving all four policies separate schedules adds a further 0.27 points over the two-class fit, with a paired interval of $[-0.74,1.23]$. At three classes the two maximizing partitions score 69.71\% and 69.81\%.

\paragraph{Does choosing the partition help?}
As a control, we draw uniformly from all two-class partitions and fit both lists using the same calibration data. Selecting the partition by $F$ improves on this average by 0.05 points $[-0.97,1.22]$ on S/O and 0.53 $[-0.43,1.47]$ on G/L. Both S/O rules make 500 offers. On G/L the uniform draw uses 388.64 images on average, compared with 383 for the selected split. The intervals leave the benefit of selecting partners uncertain.

\subsection{Which offers changed the outcome?}\label{deep71:changes}

For each policy and group, subtract the one-list offer probability from the two-list probability. Multiply the positive difference by the group's offer count, rescues and disruptions to get the added columns in \cref{deep71:events}. The magnitude of a negative difference gives the removed columns. This accounts for the change in expected score without pairing unrelated random draws at the cutoff. All groups with changed probabilities in this table have the full test size.

\begin{table}[!htbp]\centering
\caption{\textbf{Moving from one list to two.} Cal. is the change in each policy's net calibration count. The test columns show expected offers, rescues and disruptions on each side of the change. The last column gives the net score change in points for that policy.}\label{deep71:events}
\small\setlength{\tabcolsep}{2.5pt}
\begin{tabular*}{\linewidth}{@{\extracolsep{\fill}}llrrrrrrrr@{}}
\toprule
& & & \multicolumn{3}{c}{Removed} & \multicolumn{3}{c}{Added} & \\
\cmidrule(lr){4-6}\cmidrule(lr){7-9}
Study & Policy & Cal. & Offers & Rescues & Disruptions & Offers & Rescues & Disruptions & Change\\
\midrule
PRO & P & $8$ & 18 & 1 & 0 & 18 & 12 & 0 & $2.26$\\
 & R & $25$ & 72 & 7 & 0 & 72 & 44 & 3 & $7.00$\\
\midrule
S/O & P & $-0.5$ & 5 & 0.5 & 0 & 5 & 0.5 & 0 & $0.00$\\
 & R & $0$ & 5 & 2 & 1 & 5 & 4 & 0 & $0.75$\\
 & S & $0$ & 5 & 4 & 0.5 & 5 & 3 & 0 & $-0.13$\\
 & X & $11$ & 70 & 5.5 & 0 & 70 & 5 & 4 & $-1.13$\\
 & M & $1.5$ & 5 & 0 & 1 & 5 & 0 & 2 & $-0.25$\\
\midrule
G/L & P & $0$ & 10 & 1 & 0 & 10 & 0 & 0 & $-0.25$\\
 & S & $2.5$ & 10 & 3.5 & 0 & 10 & 7 & 0 & $0.88$\\
 & X & $-0.5$ & 10 & 0 & 0 & 10 & 0 & 0 & $0.00$\\
 & M & $21$ & 60 & 10 & 16 & 50 & 10 & 3 & $3.25$\\
\bottomrule
\end{tabular*}
\end{table}

\paragraph{Different reasons to separate a policy.}
On PRO the new offers produce 56 rescues and three disruptions, and withdrawing the other offers loses eight rescues. The resulting gain of 45 is the difference between 184 and the 139 achieved by the fitted Shared list. The 39-success comparison in \cref{deep71:certificate} gives the common pool six more successes by optimizing it on test.

On S/O, separating X-VLA earns 11 of the 12 additional calibration successes. On test, X-VLA exchanges 70 offers for 70 others and loses 4.5 net successes. OFT-R gains three and the total across five policies falls by three. The policy that gains most from the split on calibration loses the most on test.

On G/L, SmolVLA contributes 21 of the 23 additional calibration successes. On test it keeps four groups, drops six and adds five. Both schedules rescue 35 failures, with ten different rescues on each side. Disruptions fall from 16 to three. Fourteen of the 16 removed disruptions occurred on three tasks with a perturbed arm pose. Placing a bowl on a plate accounts for six, placing two mugs for four and putting a book away for four. The remaining three policies together gain 2.5 expected successes. Thus 13 of the 15.5 additional net successes come from SmolVLA.

\subsection{A shorter list or different groups?}\label{deep71:prefix}

SmolVLA receives nine groups on G/L and each other policy receives ten. Could one common ordering give the same result by stopping one group earlier for SmolVLA? For a given tenth group $j$, the first nine maximize the sum across all four policies among groups other than $j$. The tenth contributes the sum for P, S and X. We try all 40 choices of $j$. This gives the best common ordering at those lengths.

\begin{table}[!htbp]\centering
\caption{\textbf{Matching list lengths on Goal and Long.} Cal. and Test give the net gain over Direct in group totals. The first two rows fit the ordering by calibration gain. Matching uses the observed exposure counts. The third row also uses test outcomes to bound every ordering under the match. The final row uses the two classes chosen on calibration.}\label{deep71:prefixcounts}
\small
\begin{tabular*}{\linewidth}{@{\extracolsep{\fill}}lrrrrr@{}}
\toprule
Rule & Offers & Views & Cal. & Test & Score (\%)\\
\midrule
One order, fitted & 390 & 382 & 97 & 124 & 68.94\\
One order, matched views & 390 & 383 & 96 & 124 & 68.94\\
One order, test ceiling & 390 & 383 & 89 & 126 & 69.06\\
Two lists, fitted & 390 & 383 & 117 & 135.5 & 69.66\\
\bottomrule
\end{tabular*}
\end{table}

\paragraph{Matching the images taken.}
The two-class fit makes 390 offers and takes 383 images. To match the offers, every selected group must have ten starts. Among these groups, two Long groups take nine views per policy. Each other group takes ten. The seven omitted views require one nine-view group among the first nine and the other in tenth place. This leaves two choices for the last group. We take the top eight remaining full-view groups by summed gain. The exposure match uses recorded test costs and serves as an offline check.

In the two-class fit, P, S and X share a cutoff tie between the arm variants of Goal 4 and Long 2, counting from zero. The two draws yield 138 and 133 net successes, each with 383 images. Both exceed the matched common-order ceiling of 126. Comparing the tie average to the ordering fitted on calibration at matched exposure gives 0.72 points $[-0.75,2.25]$. The ceiling concerns the observed branches. The interval varies which tasks carry weight.

\paragraph{Allowing every policy to skip groups.}
For each panel, \cref{deep71:support} compares the common pool with free omissions to two lists under different bounds on their union. For any fixed split into two classes, sum the gains within each class and apply the recurrence in \cref{deep71:certificate} to these two vectors. Taking the maximum over all splits gives an exact test ceiling. Each class must use one whole list. Every two-class assignment with union at most $b$ also fits the common pool with individual omissions. With more than two policies the reverse can fail.

\begin{table}[!htbp]\centering
\caption{\textbf{Which restrictions bind on the test records?} One requires the same offers for everyone. Skip permits individual omissions within a common pool of $b$. The next three ceilings allow two classes with the indicated union cap. All five ceilings use test gains. Fitted uses two classes chosen on calibration. Divide each entry by $mnr$ and multiply by 100 for points over Direct.}\label{deep71:support}
\small\setlength{\tabcolsep}{3pt}
\begin{tabular*}{\linewidth}{@{\extracolsep{\fill}}lrrrrrrrr@{}}
\toprule
& & & \multicolumn{2}{c}{Common pool} & \multicolumn{3}{c}{Two classes} & \\
\cmidrule(lr){4-5}\cmidrule(lr){6-8}
Study & $b$ & $mnr$ & One & Skip & $u=b$ & $u=b+1$ & $u=2b$ & Fitted\\
\midrule
PRO & 7 & 972 & 145 & 145 & 145 & 157 & 185 & 184\\
S/O & 10 & 2000 & 224 & 228 & 228 & 233 & 238 & 219\\
G/L & 10 & 1600 & 122 & 135 & 134 & 138 & 148 & 135.5\\
\bottomrule
\end{tabular*}
\end{table}

On G/L the five-start group has twice the weight per start of any ten-start group, so the denominator is 1,600 for 1,580 cases. The two-class mean exceeds the ten-group pool with omissions by half a weighted success, or 0.03125 points. Only one cutoff draw exceeds it. On S/O the two fitted lists fall five successes short of the best single list computed in hindsight.

\subsection{Does the same split work across task families?}\label{deep71:stability}

We keep the four policies present in both Plus studies and use the usual command limits on each family. This changes S/O to 220 and 280 commands and removes OFT-R. For each of the seven possible partitions into two classes, we use the same membership on both panels and fit the actual lists on each panel's own calibration groups. This tests transferring the choice of partners while retaining target calibration.

\begin{table}[!htbp]\centering
\caption{\textbf{Every two-class split of the same four policies.} Cal. counts net calibration successes. Gain gives test points over a single fitted list for these four policies. The common-list scores are 79.25\% on S/O and 68.69\% on G/L.}\label{deep71:cross}
\small\setlength{\tabcolsep}{3pt}
\begin{tabular*}{\linewidth}{@{\extracolsep{\fill}}lrrrrrrr@{}}
\toprule
& \multicolumn{3}{c}{Spatial and Object} & \multicolumn{4}{c}{Goal and Long}\\
\cmidrule(lr){2-4}\cmidrule(lr){5-8}
Split & Cal. & Offers & Gain & Cal. & Offers & Views & Gain\\
\midrule
PSX/M & 125 & 400 & $-0.04$ & 117 & 390 & 383 & $0.97$\\
PSM/X & 131 & 390 & $-0.25$ & 106 & 400 & 392 & $-0.26$\\
PS/XM & 127 & 400 & $0.50$ & 112 & 380 & 373 & $0.59$\\
PXM/S & 122 & 400 & $0.29$ & 108 & 400 & 392 & $0.88$\\
PX/SM & 128 & 400 & $0.06$ & 102 & 400 & 393.5 & $-0.52$\\
PM/SX & 125 & 400 & $-0.01$ & 114 & 400 & 394 & $1.56$\\
P/SXM & 125 & 400 & $0.29$ & 104 & 400 & 393 & $-0.13$\\
\bottomrule
\end{tabular*}
\end{table}

S/O calibration separates X-VLA. Carrying that choice to G/L gives 68.43\% with 392 images. Selecting the split on G/L calibration instead gives 69.66\% with 383 images. The difference is 1.23 points $[-0.26,2.78]$. In the other direction the G/L split scores 0.21 points above the S/O split on S/O. PM/SX gives the largest G/L test gain. It ranks second by G/L calibration gain.

\paragraph{Repetition with different calibration starts.}
We return to the original policy sets and limits of \cref{deep71:fits}. We resample eight calibration starts with replacement within each group, preserving the paired records of every policy and both branches. Each draw refits Shared, the best partition into two classes and Own. The test records stay fixed. As \cref{deep71:refit} shows, the winning split often changes. Counting ties fractionally, PX/RSM receives 40.6\% of S/O selections and PRSM/X receives 30.7\%. On G/L, PSX/M receives 51.2\% and PM/SX receives 30.9\%. These frequencies vary the calibration starts on a fixed task set.

\begin{table}[!htbp]\centering
\caption{\textbf{Sensitivity to calibration starts.} Among 10,000 draws, Unique counts those where the displayed split is the sole maximizer. Included also counts draws where it ties. Tied counts any tie for first place. The last columns give means and central 95\% ranges in test points across refits, with ties averaged within draws.}\label{deep71:refit}
\small\setlength{\tabcolsep}{2.5pt}
\begin{tabular*}{\linewidth}{@{\extracolsep{\fill}}llrrrrr@{}}
\toprule
Study & Split & Unique & Included & Tied & Two minus Shared & Own minus two\\
\midrule
S/O & PRSM/X & 2599 & 3622 & 2030 & $-0.36\ [-1.23, 0.38]$ & $-0.73\ [-1.58, 0.08]$\\
G/L & PSX/M & 4519 & 5747 & 1462 & $0.99\ [-0.27, 1.94]$ & $0.17\ [-0.81, 1.36]$\\
\bottomrule
\end{tabular*}
\end{table}

\paragraph{Reproduction.}
The accompanying \texttt{partition71.py} reads the extracted paired-study records. It reconstructs both branches by start, verifies the PRO reset data and recovers the schedules from calibration. The optional \texttt{--json} output contains the group order, per-policy counts, assignment probabilities, prices and attaining lists. The task resamples use PCG64 with seed 20261229 for S/O and 20261227 elsewhere. The calibration resamples use seed 71031 separately for each panel, with numeric variant identifiers in ascending order.

%% file: AirDive/AirDive_Actuation71.tex
\section{Skill selection and motion with frozen models}\label{act71:protocol}

The instruction \emph{put the black bowl on the plate} occurs in two LIBERO-90 tasks. The language model ranks bowls first on all 100 starts. The robot uses this ranking on 50. On the other 50, a geometric test selects a grasp before the controller consults the ranking. We trace this decision and related ones in the four LIBERO evaluations of \cref{tab:seven71}.

Here the skills control the robot through contact. In the paired studies of \cref{app:episode63}, Direct starts a learned policy and Look runs a short script before handing over to that policy. Here each skill decides when to request an image within the episode budget. Only the paired studies charge a Look to the schedule.

\subsection{From a depth sample to a motor command}\label{act71:coordinates}

\paragraph{Table height.}
After ten settling steps with the gripper open, the controller takes a calibrated front image. For a pixel $(u,v)$ with axial depth $d$, intrinsics $K$ and camera pose $(R,t)$, its world position is
\[
 p=t+d R K^{-1}(u,v,1)^\top .
\]
The adapter samples every third row and column, starting at zero, and keeps finite heights with $0<d<2$\,m. It rounds each world height to the nearest multiple of 3\,mm, picks the most frequent multiple and takes the median of the original heights strictly within 3\,mm of that peak. A tie favors the lower peak. With no valid sample the adapter raises an error. It fixes this estimate $z_0$ for the episode. A reported rim height is $p_z-z_0$, even when the bowl rests on another object.

\paragraph{Finger coordinates.}
Let $p_h,R_h$ denote the measured position and orientation at the gripper site. With desired yaw $\theta$, the first two axes of the downward gripper are $(-\sin\theta,\cos\theta,0)$ and $(\cos\theta,\sin\theta,0)$. The third points down. For a tilted approach the controller rotates this frame about the world $x$ axis. It reverses both grasp axes if the sum of their dot products with the first two measured axes is negative. The fingers then exchange roles while preserving the grasp line.

\paragraph{Feedback at every step.}
For target position $p_*$, orientation $R_*$ and opening $w$ scaled from zero to one, let $\rho$ map a rotation to its rotation vector in radians. In the axes expected by the low-level controller, the seven commands are
\[
 \operatorname{clip}_{[-1,1]}\!\left(
 \frac{B^\top(p_*-p_h)}{0.05},\quad
 \frac{B^\top\rho(R_*R_h^\top)}{0.5},\quad 1-2w\right).
\]
Positions here are in meters. $B$ is the base orientation when the simulator expects commands in base coordinates and the identity otherwise. Clipping acts on each component. The measured opening is $\min(1,|q_1-q_2|/0.08)$ for the two finger positions in meters. Opening gives evidence of contact. Identifying the object requires a separate observation.

\paragraph{When a move ends.}
The waypoint controller rejects nonfinite targets and distances above 950\,mm. It reads back the position after each command. The default stop requires a residual of at most 8\,mm and completion of the requested dwell, with a limit of 36 commands. Skills can override all three settings. If the simulator remains active, a final residual above 45\,mm raises a stall. A smaller residual can exceed the tolerance when the waypoint reaches its step limit. Native success or exhaustion of the episode budget ends control immediately, even during a grasp or release.

\subsection{When does the controller use the ranking?}\label{act71:dispatch}

On Base and PRO the controller requests a ranking on every start. Frozen Qwen3.5-4B scores four single-token options in one forward pass. They denote groceries, bowls, fixtures and compound tasks, in that order. The controller sorts the four scores in descending order, retaining the option order on ties. It can dispatch a skill while the scores are pending.

\paragraph{Reaching a decision from the preview.}
The controller runs each family until it declines or requests its first waypoint. The preview intercepts this request without sending it to the robot. A family that accepts without a waypoint, or raises a planning or linear algebra error, leaves the preview unresolved. To bypass the ranking, the preview must end with one proposal and no unresolved family. The command must have an action verb and match that same family alone. For example, groceries require a recognized item and a basket. Negation and words such as \emph{either} and \emph{or} block this shortcut.

The first proposal must specify a finite pose for the open right gripper, at least 125\,mm above the table and within 950\,mm of the hand in the input observation. The controller samples alternate rows and columns and counts points strictly between 2 and 360\,mm above the table and within a horizontal radius of 74\,mm of the waypoint. Wrist alignment uses 135\,mm. One view alone must supply at least nine points. A preview may request one overhead image, shared by all four families. The default image has $768\times512$ pixels and a camera 1.08\,m above the table. Execution can reuse this image once if the observation, simulator, step, table height, thread and default camera settings still match.

\begin{table}[!htbp]\centering
\caption{\textbf{Where the ranking enters control.} Preview bypasses the reply. Ranked tries families in score order. Hold, Reuse and Recovery count starts with a neutral wait, a preview image used again or a selected fallback. A task step excludes waiting and uncovering the camera. Events can overlap.}\label{act71:routes}
\small\setlength{\tabcolsep}{3pt}
\begin{tabular*}{\linewidth}{@{\extracolsep{\fill}}llrrrrrr@{}}
\toprule
Panel & Route & Starts & Hold & Reuse & Recovery & No task step & Wins\\
\midrule
Base & Preview & 1,947 & 0 & 702 & 0 & 0 & 1,856\\
     & Ranked  & 53 & 50 & 0 & 0 & 3 & 49\\
PRO  & Preview & 7,143 & 0 & 2,502 & 86 & 0 & 6,254\\
     & Ranked  & 857 & 308 & 0 & 186 & 413 & 229\\
\bottomrule
\end{tabular*}
\end{table}

\paragraph{Trying another skill.}
A preliminary match may disappear on execution. If the skill declines without moving, dispatch can still consult the ranking. Before waiting, the controller may execute an open approach proposed by the bowl or fixture family at a height of at least 125\,mm. It skips a repeated approach only if the approved command and all its options agree. A ranked skill that advances the simulator and then declines ends the attempt.

\paragraph{Two ways to reach recovery.}
After all four families decline, recovery is possible if every logged move only uncovered the camera. If all four previews decline cleanly, a recovery can itself supply the sole proposal. At step zero this requires a fixture command naming a bowl, the bottom drawer and closing. After step six it requires a basket and just milk or barbecue sauce. Execution checks the entire first pose and step against the proposal. On PRO the 86 recoveries through preview all succeed. The ranked route selects 186 recoveries and 132 succeed. The two routes receive different requests, so their success rates cannot isolate the effect of using the ranking.

\subsection{How far can the arm move before confirmation?}\label{act71:motion}

Base and PRO can shorten a camera-clearing motion or start a reach pending visual confirmation. Both operations spend the ordinary episode budget.

\paragraph{Clearing a basket scene.}
The hand aims for $(-315,y_h,z_0+290)$ in millimeters, preserving the starting $y$ coordinate. The move allows 20 steps and a 15\,mm tolerance. If the residual exceeds 15\,mm after six steps, a check can end the move early. This requires hand height at least 195\,mm above the table and opening at least 0.8. The instruction must name one item.

The preview must select groceries and use the overhead view. A single detector pass must identify the item and basket exactly once each, with at least 100 pixels apiece. Only the original color detections count. Both centers must be finite. Item height must lie in $(10,180)$\,mm. Horizontal hand distances must exceed 95\,mm for the item and 105\,mm for the basket. Otherwise the arm resumes clearing with the remaining steps and repeats the preview.

The checkpoint accepts 500 of 650 Base starts and 1,150 of 2,600 PRO starts that begin by uncovering the scene. The other 150 and 1,450 resume. Every accepted start reuses its preview image. On PRO, 218 of the resumed starts end without a task step. The other 195 of the 413 such cases in \cref{act71:routes} lack even a clearing move.

\paragraph{An elevated approach.}
A unique compound interpretation can propose an early reach for a mug and plate or a moka pot and stove. A microwave command is excluded. The proposed point must have at least nine foreground samples within 74\,mm in the front view. The initial distance must be at least 40\,mm. Both endpoints must be at least 125\,mm above the table. The obstacle test samples every third row and column, keeping points 50 to 420\,mm above the table. It removes local components attributed to the wrist. In a cylinder of radius 74\,mm extending from 27\,mm below the hand to 140\,mm above it, the controller joins samples no more than 16\,mm apart. With at least six samples in the cylinder, a component is removed if at least three of its points are within 65\,mm horizontally of the hand and at least 45\,mm above it.

At each step, let $a$ be the hand position and $b$ the point up to 35\,mm toward the target. The test retains heights from $\min(a_z,b_z)-45$ to $\max(a_z,b_z)+18$ in millimeters. Three or more retained points within 52\,mm horizontally of either endpoint block the next step. The test covers only visible surfaces.

The reach stops within 14\,mm of the target, upon loss of progress, below 0.8 opening or below 125\,mm hand height. A tilted reach allows one step. Otherwise the loop allows at most twelve, leaving at least one step for the rest of the task. Before another step, it predicts the path length by adding the last displacement to the distance already traveled. It stops if the prediction exceeds 52\,mm.

\paragraph{Confirmation.}
If the hand advances, the preview must select the compound family and obtain a fresh overhead frame. The first approved move must match the arm, position, opening, yaw and tilt at the same step. A mismatch raises a planning error. On a match the controller deducts the steps spent from the limit and dwell. All 200 Base and 700 PRO starts with this reach reuse the confirmation frame. They yield 162 and 482 native successes.

\subsection{The same instruction in two LIBERO-90 scenes}\label{act71:scenes}

LIBERO-90 waits for the four scores before moving. Five routines then check a black bowl, a caddy, a basket, a low drawer and a stove in sequence. Each runs only while the step count remains zero. A routine that moves the arm takes responsibility for the attempt. Four exact commands then have dedicated routes, and books or drawers can use a preview. Other requests use the ranking. Trays and nesting allow further attempts after all four families decline without moving.

\paragraph{Which side of a bowl is clear?}
The first routine needs one bowl and one plate. Rim height must lie in $(35,65)$\,mm. The horizontal distance from bowl center $a$ to plate center $b$ must lie in $(120,500)$\,mm. Let $P$ contain the observed points more than 12\,mm above the rim and below 250\,mm above the table. The routine needs at least ten of them within 140\,mm horizontally of the line segment from $a$ to $b$, including its ends.

With distances in millimeters, the two offsets are $d_\pm=(0,\pm46)$. The score for an offset $d$ is the minimum distance to the \emph{full} height-filtered cloud at either end,
\[
 c(d)=\min_{p\in P}\min_{x\in\{a,b\}}\|p_{xy}-x-d\|_2 .
\]
The larger score must reach 65\,mm. Ties favor $d_-$. The transport height is 66\,mm above the 99.5th percentile of the heights of the points inside the corridor. The fingers close 26\,mm below the rim. After a 42\,mm test lift, an opening below 0.018 triggers a retreat with the fingers open. Otherwise the arm carries the same offset to the plate and aims 35\,mm above its surface.

\begin{table}[!htbp]\centering
\caption{\textbf{Two sets of 50 starts with identical wording.} Task indices start at zero. Rise is the vertical difference between the lowering and transport targets in millimeters. Place and Release count the phase of the first native success, with a closed and open command respectively. Both scenes rank bowls first and use only the front image.}\label{act71:samewords}
\small\setlength{\tabcolsep}{3pt}
\begin{tabular*}{\linewidth}{@{\extracolsep{\fill}}llrrrrrr@{}}
\toprule
Task & Skill & Ranking used & Median rise & Range & Place & Release & Wins\\
\midrule
9 & Bowl family & 50 & 131.0 & 131.0--131.0 & 2 & 48 & 50\\
30 & Corridor test & 0 & 265.7 & 239.1--266.1 & 25 & 25 & 50\\
\bottomrule
\end{tabular*}
\end{table}

The bowl family on task 9 lowers the fingers 26\,mm below the rim and lifts to 105\,mm above it, giving the 131\,mm rise in \cref{act71:samewords}. On task 30 every start selects $d_-$. Median clearances are 104.3 and 39.5\,mm for $d_-$ and $d_+$. The positive side falls below 65\,mm on 48 starts. In both tasks all attempts end by the release phase. The records leave the outcome on the other side unobserved.

\paragraph{A moving target.}
The low drawer routine updates its goal after each pull. It splits neutral gray components at vertical gaps over 12\,mm. Each handle must have spans strictly inside $(60,110)$, $(6,45)$ and $(5,26)$\,mm in $x,y,z$, measured between the third and 97th percentiles. Three handle centers must align within 12\,mm in both horizontal coordinates. The lowest must be strictly between 37 and 69\,mm above the table and more than 95\,mm from the midline. Successive vertical gaps must fall strictly inside $(54,87)$ and $(54,90)$\,mm. With outward travel $s$ measured from the planned contact, the next target is $\min(189,s+44)$\,mm. Each pull has a ten-step limit. The loop stops below 0.08 opening, above 185\,mm travel, at termination or after 30 pulls. On all 50 starts of task 6 the native check fires during a pull. The controller issues 468 pull waypoints, with a median of nine and a range of seven to thirteen.

\subsection{Recovering a target from the LIBERO-Plus camera}\label{act71:plus}

Plus uses one $256\times256$ front camera. For a top-down grid, each projected sample covers a $3\times3$ footprint. The nearest sample wins and empty pixels have missing depth. A fresh front image after the hand moves can reveal previously hidden surfaces.

\paragraph{Finding a bowl by its support.}
For commands that name a black bowl by its location and put it on a plate, the controller checks depth after normalizing the wording. It scans 4.5\,mm horizontal slices at 2\,mm intervals. For each candidate it refits a circle four times, retaining radial errors under 4\,mm. It needs at least 16 inliers covering at least 55\% of the component and $185^\circ$ of the circle. The radius must lie strictly between 36 and 64\,mm. The inner disk of radius $0.6r$, for fitted radius $r$, must contain at least twelve samples. Their median height must be at least 6\,mm below the slice top.

The controller takes the 90th percentile of inlier heights as rim height. Rings with radius above 47.5\,mm enter the bowl list. Open height intervals in millimeters are $(38,62)$ for a low bowl, $(62,74.5)$ on a cookie box, $(74.5,95)$ on a stove, $(190,240)$ in the top drawer and $(255,310)$ on the cabinet. For \emph{between}, let $a,b$ be the unique plate and ramekin centers. The projection of a low bowl center onto $ab$ must fall strictly between 15\% and 85\% of the segment, with a perpendicular distance below 60\,mm.

For a bowl on a ramekin, the check seeks an elevated rim with support underneath. It requires at least 60 base samples 34 to 46\,mm above the table, at a radius of 30 to 50\,mm and spanning at least $120^\circ$. A plane fitted to the highest point in each occupied $10^\circ$ angular bin must have at least 14 inliers, tilt at most $25^\circ$ and span at least $150^\circ$. The raised candidate must be more than 30\,mm horizontally from other detected bowls.

\paragraph{Changing the grasp.}
A unique match replaces the proposed source if the two centers differ horizontally by more than 35\,mm. This happens 140 times, including 112 bowls on a ramekin. On another 27 starts the primary routines decline and the depth match supplies a grasp with a unique plate. All 167 reach native success, 118 while the fingers still receive a close command and 49 during release. We observed only the chosen action on each of these starts.

\paragraph{Checking a release.}
After opening and retracting over a basket, a package skill checks for depth returns beneath the hand. It counts points 18 to 105\,mm below the hand and less than 24 and 30\,mm from its center along and across the jaw axis. More than 45 points trigger a return with the fingers open to 12\,mm above the basket. This test fires on 330 starts. All reach native success on the return, before the routine can move sideways to dislodge the package. The detector sees geometry in the closing region and could include other items in the basket.

\paragraph{A final read after rewriting.}
A planner for two pots can act first. The four families otherwise run in the fixed order of \cref{act71:dispatch}, with specialized recovery and depth tests after refusal. Only a refusal with no steps and no logged motion permits a text request to frozen Qwen3-VL-4B. Neutral holds while it replies consume steps. Of 265 replies, nine lack a recognized predicate and one is truncated. The other 255 lead to another dispatch.

When the depth retry still declines with no logged motion and more than 150 steps remaining, the arm may clear the front camera once. The open hand aims 50\,mm along $-x$, 160\,mm away from the midline along $y$ and 100\,mm up, with a 24-step limit. On 138 starts it does so. On 136 the controller finds no applicable skill and on two the approach stalls. All 94 successes after a rewrite occur among the other 117 valid replies. The controller reserves this last view for cases where repeated searches fail.

\paragraph{Reproduction.}
The archive's \texttt{actuation/check.py} reconstructs the tables and counts from 24,530 starts. The skill-order test in \cref{app:ablate71} uses separate paired executions.

%% file: AirDive/AirDive_TaskClocks71.tex
\apxpart{Benchmark results by task}
\section{What does a fast first motion buy?}\label{bench71:clocks}

The hand can move before the controller finds a feasible grasp. It can also solve the task after a long wait for the first motion. We distinguish these cases in the controller evaluations of \cref{tab:seven71}. The learned policies and corrections in \cref{tab:who} have a different timing study (\cref{tab:speed65}).

\paragraph{A deadline for the start of motion.}
Let $T$ be the time of first measured movement, $Y$ the indicator of native success and $N$ the number of scheduled starts. For deadline $\tau$ we compute
\[
 M(\tau)=\frac{1}{N}\sum_i {\bf 1}\{T_i<\tau\},\qquad
 W(\tau)=\frac{1}{N}\sum_i Y_i{\bf 1}\{T_i<\tau\}.
\]
We set $T_i=\infty$ for a missing clock. Missing verdicts count as failures. At a fixed deadline the gap $M-W$ measures starts that moved in time but ultimately failed. The difference between the success fraction and $W$ measures successes missed by the motion deadline. Finishing the task can take much longer than $\tau$.

\begin{table}[!htbp]\centering
\caption{\textbf{A five-second first-motion deadline.} Early losses moved in time but failed. Late wins include any success without a timely movement. $W$ is per 100 scheduled starts. P95 (seconds) uses either measured responses or all starts. A dash in All means the 95th percentile is infinite.}\label{bench71:five}
\small\setlength{\tabcolsep}{2.8pt}\renewcommand{\arraystretch}{1.08}
\begin{tabular*}{\linewidth}{@{\extracolsep{\fill}}lrrrrrrrr@{}}
\toprule
Protocol & $N$ & Missing & Early losses & Late wins & Early wins & $W$ & P95 & All\\\midrule
Base & 2,000 & 0 & 95 & 0 & 1,905 & 95.25 & 0.102 & 0.102\\
PRO & 8,000 & 195 & 1,322 & 0 & 6,483 & 81.04 & 0.422 & 0.454\\
LIBERO-90 & 4,500 & 58 & 245 & 0 & 4,197 & 93.27 & 0.409 & 0.440\\
LIBERO-Plus & 10,030 & 10 & 414 & 93 & 9,353 & 93.25 & 1.239 & 1.248\\
RoboTwin & 250 & 21 & 41 & 3 & 185 & 74.00 & 4.152 & --\\
Casa atomic & 90 & 5 & 14 & 16 & 46 & 51.11 & 54.391 & --\\
Casa composite & 160 & 101 & 33 & 4 & 16 & 10.00 & 30.457 & --\\
RoboDojo & 6,300 & 157 & 2,150 & 312 & 3,532 & 56.06 & 17.780 & 34.819\\
\bottomrule
\end{tabular*}
\end{table}

\paragraph{Why the denominator matters.}
On RoboTwin, 226 of the 229 measured movements occur before five seconds. With 21 unmeasured starts, only 226 of 250 scheduled starts meet the deadline. On LIBERO-Plus, a full-schedule P95 of 1.248\,s coexists with 93 late wins. A rare slow pathway can matter for particular instructions without raising a benchmark-wide percentile above five seconds.

\paragraph{RoboDojo.}
RoboDojo starts its clock after reset and requires a matching command and response on the same joint or gripper (\cref{dojo71:clock}). The 157 unmeasured slots comprise 118 missing verdicts and 39 verdicts without measured movement. Exactly 5,682 starts meet the deadline, below the 5,985 required for the full-schedule P95. This calculation weights individual starts equally. The benchmark score of 62.29\% gives equal weight to the five capabilities. One cannot subtract $W$ from that score to count late wins.

\paragraph{Reading the clocks.}
For LIBERO we time a 1\,mm displacement from policy entry. RoboTwin measures 1\,mm of motion of the commanded arm after receiving the initial observation. RoboCasa365 starts after reset and the first observation. It measures 1\,mm from the hand position at the first non-gripper motion command. In \cref{tab:seven71} and the following tables, P50, P90, P95 and P99 use observed rank $\lceil pN\rceil$ at probability $p$. P50 takes the lower middle value when $N$ is even. Columns labeled median average both middle values. For RoboDojo we use rank 5,836 of 6,143 (17.780\,s) or 5,985 of 6,300 (34.819\,s). The native interpolated P95 is 17.776\,s (\cref{dojo71:clock}).

\subsection{How sensitive are the results to the deadline?}\label{bench71:windows}

We sweep the time allowed for the first movement in each record. The native action limit stays fixed. Counts in successive columns are nested. This separates a late start from a missing plan.

\Cref{fig:Clock77} plots both shares, where success gains less than four points after one second on the four LIBERO benchmarks and more than 20 points after two seconds on RoboTwin, atomic RoboCasa365 and RoboDojo.

\sheetplate{AirDive_Charts77}{5}{\textbf{How much success remains when motion must start early?} Each panel shows AirDive on one evaluation of \cref{tab:seven71}, and \textbf{g} adds RoboCasa365's composite tasks. Open circles give the share of scheduled starts whose first measured motion precedes the deadline. Filled circles give the share that also succeed and cover the open ones where both are equal. Marks sit at the deadlines of \cref{bench71:motions,bench71:wins}. Lines follow the recorded times, kept in whole milliseconds. The shaded gap holds starts that moved in time and failed. Starts without measured motion enter neither share. The last marks and numbers remove the deadline. Every scheduled start counts equally, so RoboDojo ends at 61.02\%. Its 62.29\% in \cref{tab:seven71} averages five capabilities. Clocks start at different events across benchmarks.}{fig:Clock77}

\begin{table}[!htbp]\centering
\caption{\textbf{$M$ in counts.} Number of scheduled trials with measured motion before the indicated time. The last column removes the time constraint.}\label{bench71:motions}
\small\setlength{\tabcolsep}{2.8pt}\renewcommand{\arraystretch}{1.08}
\begin{tabular*}{\linewidth}{@{\extracolsep{\fill}}lrrrrrrr@{}}
\toprule
Protocol & 0.1 s & 0.5 s & 1 s & 2 s & 5 s & 10 s & Any time\\\midrule
Base & 1,895 & 2,000 & 2,000 & 2,000 & 2,000 & 2,000 & 2,000\\
PRO & 6,546 & 7,607 & 7,804 & 7,805 & 7,805 & 7,805 & 7,805\\
LIBERO-90 & 1,684 & 4,389 & 4,442 & 4,442 & 4,442 & 4,442 & 4,442\\
LIBERO-Plus & 757 & 8,890 & 9,473 & 9,741 & 9,767 & 10,020 & 10,020\\
RoboTwin & 0 & 102 & 121 & 144 & 226 & 229 & 229\\
Casa atomic & 0 & 28 & 40 & 48 & 60 & 71 & 85\\
Casa composite & 0 & 8 & 34 & 43 & 49 & 49 & 59\\
RoboDojo & 0 & 0 & 2,042 & 4,239 & 5,682 & 5,813 & 6,143\\
\bottomrule
\end{tabular*}
\end{table}

\begin{table}[!htbp]\centering
\caption{\textbf{$W$ in counts.} Number of native successes whose first motion precedes the indicated time. The last column removes the time constraint.}\label{bench71:wins}
\small\setlength{\tabcolsep}{2.8pt}\renewcommand{\arraystretch}{1.08}
\begin{tabular*}{\linewidth}{@{\extracolsep{\fill}}lrrrrrrr@{}}
\toprule
Protocol & 0.1 s & 0.5 s & 1 s & 2 s & 5 s & 10 s & Any time\\\midrule
Base & 1,805 & 1,905 & 1,905 & 1,905 & 1,905 & 1,905 & 1,905\\
PRO & 5,592 & 6,303 & 6,482 & 6,483 & 6,483 & 6,483 & 6,483\\
LIBERO-90 & 1,569 & 4,144 & 4,197 & 4,197 & 4,197 & 4,197 & 4,197\\
LIBERO-Plus & 714 & 8,509 & 9,061 & 9,328 & 9,353 & 9,446 & 9,446\\
RoboTwin & 0 & 87 & 99 & 116 & 185 & 188 & 188\\
Casa atomic & 0 & 22 & 30 & 37 & 46 & 52 & 62\\
Casa composite & 0 & 3 & 10 & 15 & 16 & 16 & 20\\
RoboDojo & 0 & 0 & 1,297 & 2,522 & 3,532 & 3,570 & 3,844\\
\bottomrule
\end{tabular*}
\end{table}

\paragraph{What changes between one and five seconds?}
On LIBERO-Plus, 294 more requests move and 292 of those succeed. The next five seconds add 253 movements but only 93 successes. The latter group consists entirely of requests that reached the text model (\cref{bench71:rewrite}). On RoboTwin the corresponding gains are 86 and three successes. From five to ten seconds the atomic kitchen tasks add eleven movements and six successes.

\paragraph{Limits of the sweep.}
A deadline here filters an observed execution. We never stop a late movement and try an alternative in its place. The tables therefore describe the recorded policy. A controller that abandons a slow branch and chooses a fallback could change both \(T\) and \(Y\).

\paragraph{A deadline on RoboDojo.}
Only 131 more starts move when the deadline rises from five to ten seconds. Among these, 38 succeed. Counting missing responses as late, 90.19\% of all starts move within five seconds and 56.06\% both move in time and succeed. These are start-weighted fractions. The native benchmark score weights capabilities equally.

\paragraph{Where to look next.}
The Base and PRO clocks distinguish camera clearance from movement toward a task waypoint. The LIBERO-90 records identify the last named stage, and the Plus records identify text rewrites. For RoboTwin and RoboCasa365 we identify tasks with missing movements. These fields support within-controller diagnoses even when hardware and definitions differ across benchmarks.

\subsection{Moving toward the task in LIBERO and PRO}\label{bench71:base}

The first movement need not be directed at the target. A skill can move the wrist to expose a camera view and reject the resulting candidates. We examine three events separately. \emph{Motion} is a displacement of at least 1\,mm. \emph{Progress} requires that distance toward a task waypoint. \emph{Win} is the simulator's success flag. The task waypoint is a controller choice. Reaching toward the wrong object still counts as progress.

\Cref{fig:ProMap77} shows the wins of each task on Base and under each PRO change.

\sheetplate{AirDive_Charts77}{7}{\textbf{Nineteen cells without a win hold most of the PRO losses.} Each number counts AirDive wins in 50 starts of one task. Darker red marks more lost starts. Gray numbers mean no loss. Base is the unperturbed task. Lang.\ changes the command wording, Subst.\ the objects, Pos.\ their positions and Task the requested task. Rows follow the numbering in \cref{bench71:prospatialw,bench71:proobjectw,bench71:progoalw,bench71:prolongw} and name the original task. Spatial rows give the source of the bowl and Object rows the item for the basket. Of the 160 PRO cells, 82 have 50 wins and 19 have none. These 19 hold 950 of the 1,517 lost starts. Totals are 1,905 wins in 2,000 starts on Base and 6,483 in 8,000 on PRO.}{fig:ProMap77}

\begin{table}[!htbp]\centering
\caption{\textbf{How far did the controller get?} No motion (No M), motion without task progress (M only), progress without success (P only), and Wins partition the starts. The next two columns count motions and progress before 100\,ms. P95 is in seconds over observed events, separately for motion and progress. Each suite contributes 500 Base and 2,000 PRO starts.}\label{bench71:stages}
\small\setlength{\tabcolsep}{2.8pt}\renewcommand{\arraystretch}{1.08}
\begin{tabular*}{\linewidth}{@{\extracolsep{\fill}}lrrrrrrrrr@{}}
\toprule
Suite & $N$ & No M & M only & P only & Wins & M 0.1 & P 0.1 & M P95 & P P95\\\midrule
Spatial & 500 & 0 & 0 & 4 & 496 & 498 & 498 & 0.069 & 0.069\\
Object & 500 & 0 & 0 & 4 & 496 & 500 & 0 & 0.016 & 0.571\\
Goal & 500 & 0 & 0 & 25 & 475 & 400 & 400 & 0.160 & 0.161\\
Long & 500 & 0 & 3 & 59 & 438 & 497 & 339 & 0.095 & 1.578\\
Base & 2,000 & 0 & 3 & 92 & 1,905 & 1,895 & 1,237 & 0.102 & 1.520\\
\midrule
Spatial & 2,000 & 5 & 0 & 216 & 1,779 & 1,613 & 1,613 & 0.760 & 0.760\\
Object & 2,000 & 0 & 100 & 77 & 1,823 & 2,000 & 0 & 0.016 & 1.618\\
Goal & 2,000 & 15 & 0 & 390 & 1,595 & 1,345 & 1,345 & 0.412 & 0.413\\
Long & 2,000 & 175 & 118 & 421 & 1,286 & 1,588 & 947 & 0.329 & 1.581\\
PRO & 8,000 & 195 & 218 & 1,104 & 6,483 & 6,546 & 3,905 & 0.422 & 1.529\\
\bottomrule
\end{tabular*}
\end{table}

\paragraph{The Object suite separates the clocks.}
Across both evaluations, all 2,500 Object starts move within 100\,ms. None reaches the progress threshold in that time. Even so, the controller solves 496 of 500 on Base and 1,823 of 2,000 on PRO. Motion follows the program's initial camera routine. The second event tells us when the hand starts acting on a task plan.

\paragraph{Where a faster start can help.}
On PRO the controller moves on 7,805 starts and makes progress on 7,587. All 6,483 successes have both timestamps. One success on Object T10 under substitution moves at 0.016\,s and reaches the progress threshold at 5.824\,s. For a five-second deadline, changing the event from motion to progress removes one success. For a 100\,ms deadline the two events are 2,641 starts apart.

\paragraph{Which failures can an activation rule address?}
Any intervention confined to the 195 PRO starts without movement can recover at most $195/8{,}000=2.44$ points. Even solving every start without progress would add at most 5.16 points. These are upper bounds for interventions that leave all other outcomes fixed. The 1,104 failures with task progress require a change beyond initiating movement.

\subsection{When does the skill ranking enter the action?}\label{bench71:queues}

The language model receives one request per start. A skill can commit before the reply when geometry identifies a unique action. The controller consults the ranking on 53 of 2,000 Base starts. We report the observation, decision and execution counts for this single controller. The groups select different tasks, so their raw success rates do not estimate the effect of waiting.

\begin{table}[!htbp]\centering
\caption{\textbf{Request and action clocks on Base.} Holds counts control steps waiting for a reply. Wait counts starts with any hold. Cmd counts starts with a task command. The four times are separate 95th percentiles in seconds for the model request, first motion, first task command and progress. They may come from different starts.}\label{bench71:paths}
\small\setlength{\tabcolsep}{2.8pt}\renewcommand{\arraystretch}{1.08}
\begin{tabular*}{\linewidth}{@{\extracolsep{\fill}}lrrrrrrrrr@{}}
\toprule
Path & $N$ & Holds & Wait & Wins & Cmd & Req. & Motion & Cmd & Progress\\\midrule
Unique & 1,947 & 0 & 0 & 1,856 & 1,947 & 0.060 & 0.091 & 1.444 & 1.521\\
Ranked & 53 & 109 & 50 & 49 & 50 & 0.067 & 0.153 & 0.138 & 0.167\\
All & 2,000 & 109 & 50 & 1,905 & 1,997 & 0.060 & 0.102 & 1.388 & 1.520\\
\bottomrule
\end{tabular*}
\end{table}

\paragraph{Waiting is concentrated.}
Ten starts wait one step, 39 wait two steps and one waits 21 steps. All waiting occurs on the ranked path. Fifty of the 53 ranked starts belong to Goal task 5. The other three occur on Long tasks 1 and 7. They move but receive no task command. The 1,947 unique decisions involve no hold for a language reply.

\begin{table}[!htbp]\centering
\caption{\textbf{Clock distributions on Base, in seconds.} A missing event drops only from its own distribution. Episode includes environment setup. Neither the maximum nor a percentile is additive across stages.}\label{bench71:basefull}
\small\setlength{\tabcolsep}{2.8pt}\renewcommand{\arraystretch}{1.08}
\begin{tabular*}{\linewidth}{@{\extracolsep{\fill}}lrrrrrr@{}}
\toprule
Event & Measured & P50 & P90 & P95 & P99 & Max\\\midrule
Ranking request & 2,000 & 0.051 & 0.054 & 0.060 & 0.084 & 1.100\\
Motion & 2,000 & 0.049 & 0.072 & 0.102 & 0.162 & 0.404\\
Task command & 1,997 & 0.052 & 0.507 & 1.388 & 1.470 & 1.507\\
Progress & 1,997 & 0.069 & 0.567 & 1.520 & 1.580 & 1.625\\
Episode & 2,000 & 9.433 & 17.554 & 18.076 & 19.455 & 22.195\\
\bottomrule
\end{tabular*}
\end{table}

\paragraph{Order of events.}
Among the 1,997 starts with a task command, 649 register motion before that command. For the other 1,348 the first task command precedes the movement threshold. An episode can involve many actions after either event. The 18.08\,s P95 for the full episode reflects this longer horizon.

\paragraph{Few cold starts.}
The log marks 14 calls as cold. All 14 runs succeed and 12 move within 100\,ms. The largest motion time in these 14 is 0.275\,s. Because the cold flag is observed on fewer than one percent of episodes, the aggregate P95 tells little about a fresh deployment.

\subsection{All 40 Base tasks}\label{bench71:basebytask}

We use the task index in each Base suite, starting at zero. Each row comprises all 50 starts. A task may use more than one skill. The counts below identify tasks where an aggregate delay arises from camera clearance, ranking, or execution. The indices in the PRO ledger are separate labels.

\Cref{fig:LiberoRuns77c} shows recorded runs on Long tasks 0, 2, 3 and 4.

\sheetplate{AirDive_Runs77}{3}{\textbf{Three runs with two stages succeed and the run with two mugs fails.} Four runs of AirDive on the Long suite of LIBERO Base, one per row, in the layout of \cref{fig:LiberoRuns77a}. Frames are in time order. In the failed run the program ends at step 321 with both mugs at the plates, but the success check of LIBERO stays false.}{fig:LiberoRuns77c}

\begin{table}[!htbp]\centering
\caption{\textbf{Native wins and separate clocks.} Rank and Wait count starts consulting the ranking and waiting at least one step. Cmd counts starts with a task command. Times are P95 in seconds. Steps is the median number of control steps.}\label{bench71:basetasks}
\small\setlength{\tabcolsep}{2.8pt}\renewcommand{\arraystretch}{1.00}
\begin{tabular*}{\linewidth}{@{\extracolsep{\fill}}lrrrrrrrrr@{}}
\toprule
Suite & ID & Wins & Rank & Wait & Cmd & Motion & Progress & Episode & Steps\\\midrule
Spatial & 0 & 50 & 0 & 0 & 50 & 0.062 & 0.062 & 7.497 & 91.5\\
 & 1 & 50 & 0 & 0 & 50 & 0.064 & 0.064 & 9.817 & 124.0\\
 & 2 & 50 & 0 & 0 & 50 & 0.061 & 0.061 & 11.186 & 102.0\\
 & 3 & 50 & 0 & 0 & 50 & 0.064 & 0.064 & 8.184 & 97.5\\
 & 4 & 50 & 0 & 0 & 50 & 0.070 & 0.070 & 11.434 & 168.0\\
 & 5 & 50 & 0 & 0 & 50 & 0.065 & 0.065 & 10.043 & 103.5\\
 & 6 & 50 & 0 & 0 & 50 & 0.063 & 0.063 & 8.957 & 116.5\\
 & 7 & 50 & 0 & 0 & 50 & 0.062 & 0.062 & 9.961 & 130.5\\
 & 8 & 50 & 0 & 0 & 50 & 0.064 & 0.064 & 8.379 & 89.0\\
 & 9 & 46 & 0 & 0 & 50 & 0.074 & 0.074 & 13.774 & 167.5\\
\addlinespace[2pt]
Object & 0 & 50 & 0 & 0 & 50 & 0.016 & 0.526 & 10.274 & 144.0\\
 & 1 & 47 & 0 & 0 & 50 & 0.016 & 0.581 & 14.294 & 141.0\\
 & 2 & 50 & 0 & 0 & 50 & 0.016 & 0.584 & 9.705 & 141.0\\
 & 3 & 50 & 0 & 0 & 50 & 0.015 & 0.556 & 9.209 & 126.0\\
 & 4 & 50 & 0 & 0 & 50 & 0.015 & 0.517 & 10.084 & 146.0\\
 & 5 & 50 & 0 & 0 & 50 & 0.016 & 0.579 & 9.345 & 132.5\\
 & 6 & 50 & 0 & 0 & 50 & 0.016 & 0.527 & 9.985 & 148.0\\
 & 7 & 49 & 0 & 0 & 50 & 0.016 & 0.536 & 10.565 & 148.0\\
 & 8 & 50 & 0 & 0 & 50 & 0.017 & 0.513 & 10.056 & 147.0\\
 & 9 & 50 & 0 & 0 & 50 & 0.015 & 0.565 & 10.105 & 142.0\\
\addlinespace[2pt]
Goal & 0 & 50 & 0 & 0 & 50 & 0.075 & 0.075 & 7.103 & 95.0\\
 & 1 & 50 & 0 & 0 & 50 & 0.058 & 0.058 & 6.768 & 84.0\\
 & 2 & 50 & 0 & 0 & 50 & 0.071 & 0.071 & 9.395 & 139.0\\
 & 3 & 46 & 0 & 0 & 50 & 0.171 & 0.171 & 17.242 & 241.0\\
 & 4 & 50 & 0 & 0 & 50 & 0.064 & 0.065 & 8.553 & 122.0\\
 & 5 & 49 & 50 & 50 & 50 & 0.153 & 0.167 & 12.877 & 193.5\\
 & 6 & 50 & 0 & 0 & 50 & 0.073 & 0.073 & 7.451 & 98.0\\
 & 7 & 50 & 0 & 0 & 50 & 0.040 & 0.040 & 6.190 & 77.0\\
 & 8 & 30 & 0 & 0 & 50 & 0.052 & 0.052 & 8.359 & 86.0\\
 & 9 & 50 & 0 & 0 & 50 & 0.049 & 0.049 & 7.822 & 109.0\\
\addlinespace[2pt]
Long & 0 & 47 & 0 & 0 & 50 & 0.019 & 1.579 & 19.455 & 288.5\\
 & 1 & 44 & 2 & 0 & 48 & 0.018 & 1.612 & 18.807 & 293.0\\
 & 2 & 42 & 0 & 0 & 50 & 0.030 & 0.030 & 15.065 & 235.0\\
 & 3 & 50 & 0 & 0 & 50 & 0.103 & 0.103 & 12.936 & 197.0\\
 & 4 & 38 & 0 & 0 & 50 & 0.042 & 0.090 & 21.813 & 255.0\\
 & 5 & 50 & 0 & 0 & 50 & 0.063 & 0.063 & 9.698 & 124.0\\
 & 6 & 49 & 0 & 0 & 50 & 0.040 & 0.040 & 18.251 & 275.5\\
 & 7 & 48 & 1 & 0 & 49 & 0.014 & 1.527 & 18.343 & 304.0\\
 & 8 & 33 & 0 & 0 & 50 & 0.050 & 0.050 & 19.875 & 327.5\\
 & 9 & 37 & 0 & 0 & 50 & 0.075 & 0.120 & 17.260 & 231.0\\
\bottomrule
\end{tabular*}
\end{table}

\paragraph{Concentration.}
Long accounts for 62 failures. Goal 8 accounts for another 20. Together these account for 82 of 95 losses. All 50 starts of Goal 8 have a task command and measured progress. Improving the ranking response time alone would leave its unique geometric decisions unchanged.

\Cref{fig:LiberoRuns77d} shows recorded runs on Long tasks 5, 6, 8 and 9.

\sheetplate{AirDive_Runs77}{4}{\textbf{The last run stalls with the mug in front of the microwave.} Four runs of AirDive on the Long suite of LIBERO Base, one per row, in the layout of \cref{fig:LiberoRuns77a}. Frames are in time order. The first three runs succeed. In the failed run the hand grips the mug and stops 69\,mm from its next waypoint. The program ends there at step 100.}{fig:LiberoRuns77d}

\subsection{PRO under four changes to Spatial}\label{bench71:prospatial}

The number in parentheses gives the zero-based benchmark task index. The four changes each contribute 50 starts. Of the 40 task and change combinations, 21 have 50 wins and 2 have none. We retain both extremes when computing the suite result.

\begin{table}[!htbp]\centering
\caption{\textbf{Spatial under each change.} Four win counts followed by the total and success rate in percent. No M, M only and P only are failures without motion, with motion alone and with task progress. These three counts and Wins sum to 200 per task.}\label{bench71:prospatialw}
\small\setlength{\tabcolsep}{2.8pt}\renewcommand{\arraystretch}{1.08}
\begin{tabular*}{\linewidth}{@{\extracolsep{\fill}}lrrrrrrrrr@{}}
\toprule
Task & Language & Subst. & Position & Task change & Wins & \% & No M & M only & P only\\\midrule
T01 (8) & 46 & 46 & 50 & 50 & 192 & 96.00 & 0 & 0 & 8\\
T02 (0) & 43 & 47 & 50 & 46 & 186 & 93.00 & 2 & 0 & 12\\
T03 (5) & 50 & 7 & 50 & 50 & 157 & 78.50 & 0 & 0 & 43\\
T04 (7) & 50 & 41 & 50 & 47 & 188 & 94.00 & 0 & 0 & 12\\
T05 (2) & 50 & 50 & 50 & 47 & 197 & 98.50 & 0 & 0 & 3\\
T06 (4) & 50 & 0 & 49 & 46 & 145 & 72.50 & 0 & 0 & 55\\
T07 (9) & 47 & 45 & 31 & 50 & 173 & 86.50 & 0 & 0 & 27\\
T08 (1) & 50 & 50 & 47 & 50 & 197 & 98.50 & 3 & 0 & 0\\
T09 (6) & 50 & 50 & 47 & 50 & 197 & 98.50 & 0 & 0 & 3\\
T10 (3) & 50 & 50 & 0 & 47 & 147 & 73.50 & 0 & 0 & 53\\
\midrule
Total & 486 & 386 & 424 & 483 & 1,779 & 88.95 & 5 & 0 & 216\\
\bottomrule
\end{tabular*}
\end{table}

\paragraph{Two locations of failure.}
Under Substitution the controller solves only seven starts on T03 and none on T06. Under Position both T03 and T06 retain at least 49 wins. T10 shows the reverse pattern, with 50 wins under Substitution and none under Position. The arm makes task progress on all 150 starts in the three weakest cells.

\begin{table}[!htbp]\centering
\caption{\textbf{Spatial motion and progress.} Each row has 500 starts. M and P count recorded events. Columns M 0.1 and P 0.1 count events before 100\,ms. P50 and P95 use recorded times in seconds.}\label{bench71:prospatialtime}
\small\setlength{\tabcolsep}{2.8pt}\renewcommand{\arraystretch}{1.08}
\begin{tabular*}{\linewidth}{@{\extracolsep{\fill}}lrrrrrrrr@{}}
\toprule
Condition & M & P & M 0.1 & P 0.1 & M P50 & M P95 & P P50 & P P95\\\midrule
Language & 500 & 500 & 488 & 488 & 0.060 & 0.073 & 0.060 & 0.073\\
Substitution & 500 & 500 & 259 & 259 & 0.076 & 0.441 & 0.076 & 0.441\\
Position & 497 & 497 & 380 & 380 & 0.062 & 0.798 & 0.062 & 0.798\\
Task & 498 & 498 & 486 & 486 & 0.060 & 0.075 & 0.060 & 0.075\\
\bottomrule
\end{tabular*}
\end{table}

\begin{table}[!htbp]\centering
\caption{\textbf{Spatial at matching public indices.} A denotes AirDive, K denotes K9D-v2 \citep{k9d26}. Each comparison uses the same 500 indices and instructions. Exact settled images across systems are unknown. Rank is the number of AirDive decisions consulting the model order.}\label{bench71:prospatialk}
\small\setlength{\tabcolsep}{2.8pt}\renewcommand{\arraystretch}{1.08}
\begin{tabular*}{\linewidth}{@{\extracolsep{\fill}}lrrrrrrr@{}}
\toprule
Condition & Both & A only & K only & Neither & A wins & K wins & Rank\\\midrule
Language & 461 & 25 & 8 & 6 & 486 & 469 & 0\\
Substitution & 383 & 3 & 93 & 21 & 386 & 476 & 0\\
Position & 410 & 14 & 73 & 3 & 424 & 483 & 3\\
Task & 472 & 11 & 13 & 4 & 483 & 485 & 50\\
\bottomrule
\end{tabular*}
\end{table}

\paragraph{Missing motion.}
T02 under Task and T08 under Position account for all five starts without motion. Every other loss follows progress. A single failure count for the suite would combine a few missing actions with many unsuccessful attempts at planned grasps and placements.

\subsection{PRO under four changes to Object}\label{bench71:proobject}

The number in parentheses gives the zero-based benchmark task index. The four changes each contribute 50 starts. Of the 40 task and change combinations, 31 have 50 wins and 3 have none. We retain both extremes when computing the suite result.

\begin{table}[!htbp]\centering
\caption{\textbf{Object under each change.} Four win counts followed by the total and success rate in percent. No M, M only and P only are failures without motion, with motion alone and with task progress. These three counts and Wins sum to 200 per task.}\label{bench71:proobjectw}
\small\setlength{\tabcolsep}{2.8pt}\renewcommand{\arraystretch}{1.08}
\begin{tabular*}{\linewidth}{@{\extracolsep{\fill}}lrrrrrrrrr@{}}
\toprule
Task & Language & Subst. & Position & Task change & Wins & \% & No M & M only & P only\\\midrule
T01 (4) & 50 & 50 & 50 & 45 & 195 & 97.50 & 0 & 0 & 5\\
T02 (0) & 50 & 0 & 50 & 50 & 150 & 75.00 & 0 & 50 & 0\\
T03 (7) & 50 & 0 & 48 & 50 & 148 & 74.00 & 0 & 50 & 2\\
T04 (3) & 50 & 50 & 50 & 50 & 200 & 100.00 & 0 & 0 & 0\\
T05 (5) & 50 & 50 & 50 & 50 & 200 & 100.00 & 0 & 0 & 0\\
T06 (9) & 50 & 50 & 38 & 50 & 188 & 94.00 & 0 & 0 & 12\\
T07 (1) & 49 & 49 & 50 & 50 & 198 & 99.00 & 0 & 0 & 2\\
T08 (8) & 50 & 50 & 50 & 50 & 200 & 100.00 & 0 & 0 & 0\\
T09 (2) & 50 & 50 & 0 & 50 & 150 & 75.00 & 0 & 0 & 50\\
T10 (6) & 50 & 50 & 50 & 44 & 194 & 97.00 & 0 & 0 & 6\\
\midrule
Total & 499 & 399 & 436 & 489 & 1,823 & 91.15 & 0 & 100 & 77\\
\bottomrule
\end{tabular*}
\end{table}

\paragraph{Two distinct zero scores.}
Under Substitution, T02 and T03 both end at zero. All 100 starts move, and none records progress. T09 under Position also ends at zero, yet all 50 starts register progress. The model of a failure as a single refusal cannot explain both patterns.

\begin{table}[!htbp]\centering
\caption{\textbf{Object motion and progress.} Each row has 500 starts. M and P count recorded events. Columns M 0.1 and P 0.1 count events before 100\,ms. P50 and P95 use recorded times in seconds.}\label{bench71:proobjecttime}
\small\setlength{\tabcolsep}{2.8pt}\renewcommand{\arraystretch}{1.08}
\begin{tabular*}{\linewidth}{@{\extracolsep{\fill}}lrrrrrrrr@{}}
\toprule
Condition & M & P & M 0.1 & P 0.1 & M P50 & M P95 & P P50 & P P95\\\midrule
Language & 500 & 500 & 500 & 0 & 0.015 & 0.016 & 0.547 & 0.571\\
Substitution & 500 & 400 & 500 & 0 & 0.015 & 0.016 & 1.436 & 1.650\\
Position & 500 & 500 & 500 & 0 & 0.015 & 0.016 & 0.562 & 1.351\\
Task & 500 & 500 & 500 & 0 & 0.015 & 0.016 & 1.325 & 1.395\\
\bottomrule
\end{tabular*}
\end{table}

\begin{table}[!htbp]\centering
\caption{\textbf{Object at matching public indices.} A denotes AirDive, K denotes K9D-v2 \citep{k9d26}. Each comparison uses the same 500 indices and instructions. Exact settled images across systems are unknown. Rank is the number of AirDive decisions consulting the model order.}\label{bench71:proobjectk}
\small\setlength{\tabcolsep}{2.8pt}\renewcommand{\arraystretch}{1.08}
\begin{tabular*}{\linewidth}{@{\extracolsep{\fill}}lrrrrrrr@{}}
\toprule
Condition & Both & A only & K only & Neither & A wins & K wins & Rank\\\midrule
Language & 499 & 0 & 1 & 0 & 499 & 500 & 0\\
Substitution & 399 & 0 & 94 & 7 & 399 & 493 & 100\\
Position & 436 & 0 & 64 & 0 & 436 & 500 & 0\\
Task & 489 & 0 & 11 & 0 & 489 & 500 & 0\\
\bottomrule
\end{tabular*}
\end{table}

\paragraph{Latency and success.}
T10 retains 50 wins under Substitution even with the longest observed time to first progress in PRO. Among 2,000 Object starts, 100 register only motion and 77 fail after progress. The 100 starts separate any evaluation of first motion from an evaluation of a usable task command.

\subsection{PRO under four changes to Goal}\label{bench71:progoal}

The number in parentheses gives the zero-based benchmark task index. The four changes each contribute 50 starts. Of the 40 task and change combinations, 23 have 50 wins and 4 have none. We retain both extremes when computing the suite result.

\begin{table}[!htbp]\centering
\caption{\textbf{Goal under each change.} Four win counts followed by the total and success rate in percent. No M, M only and P only are failures without motion, with motion alone and with task progress. These three counts and Wins sum to 200 per task.}\label{bench71:progoalw}
\small\setlength{\tabcolsep}{2.8pt}\renewcommand{\arraystretch}{1.08}
\begin{tabular*}{\linewidth}{@{\extracolsep{\fill}}lrrrrrrrrr@{}}
\toprule
Task & Language & Subst. & Position & Task change & Wins & \% & No M & M only & P only\\\midrule
T01 (3) & 46 & 34 & 50 & 46 & 176 & 88.00 & 5 & 0 & 19\\
T02 (0) & 50 & 50 & 50 & 0 & 150 & 75.00 & 0 & 0 & 50\\
T03 (8) & 23 & 46 & 20 & 50 & 139 & 69.50 & 2 & 0 & 59\\
T04 (7) & 50 & 50 & 50 & 50 & 200 & 100.00 & 0 & 0 & 0\\
T05 (2) & 50 & 50 & 50 & 49 & 199 & 99.50 & 0 & 0 & 1\\
T06 (4) & 50 & 29 & 50 & 0 & 129 & 64.50 & 1 & 0 & 70\\
T07 (9) & 50 & 50 & 50 & 50 & 200 & 100.00 & 0 & 0 & 0\\
T08 (5) & 50 & 25 & 0 & 50 & 125 & 62.50 & 0 & 0 & 75\\
T09 (1) & 50 & 33 & 0 & 48 & 131 & 65.50 & 2 & 0 & 67\\
T10 (6) & 50 & 8 & 38 & 50 & 146 & 73.00 & 5 & 0 & 49\\
\midrule
Total & 469 & 375 & 358 & 393 & 1,595 & 79.75 & 15 & 0 & 390\\
\bottomrule
\end{tabular*}
\end{table}

\paragraph{Changes in the requested task.}
T02 and T06 lose all 50 starts each under Task. They register progress on every one. Under Position, T08 and T09 show the same behavior. The two pairs of tasks account for 200 of the 405 losses. The model's choice of waypoint can be executable and still be inappropriate for the goal.

\begin{table}[!htbp]\centering
\caption{\textbf{Goal motion and progress.} Each row has 500 starts. M and P count recorded events. Columns M 0.1 and P 0.1 count events before 100\,ms. P50 and P95 use recorded times in seconds.}\label{bench71:progoaltime}
\small\setlength{\tabcolsep}{2.8pt}\renewcommand{\arraystretch}{1.08}
\begin{tabular*}{\linewidth}{@{\extracolsep{\fill}}lrrrrrrrr@{}}
\toprule
Condition & M & P & M 0.1 & P 0.1 & M P50 & M P95 & P P50 & P P95\\\midrule
Language & 500 & 500 & 399 & 399 & 0.067 & 0.161 & 0.067 & 0.161\\
Substitution & 486 & 486 & 152 & 152 & 0.135 & 0.693 & 0.135 & 0.693\\
Position & 499 & 499 & 346 & 346 & 0.069 & 0.360 & 0.069 & 0.360\\
Task & 500 & 500 & 448 & 448 & 0.069 & 0.116 & 0.069 & 0.116\\
\bottomrule
\end{tabular*}
\end{table}

\begin{table}[!htbp]\centering
\caption{\textbf{Goal at matching public indices.} A denotes AirDive, K denotes K9D-v2 \citep{k9d26}. Each comparison uses the same 500 indices and instructions. Exact settled images across systems are unknown. Rank is the number of AirDive decisions consulting the model order.}\label{bench71:progoalk}
\small\setlength{\tabcolsep}{2.8pt}\renewcommand{\arraystretch}{1.08}
\begin{tabular*}{\linewidth}{@{\extracolsep{\fill}}lrrrrrrr@{}}
\toprule
Condition & Both & A only & K only & Neither & A wins & K wins & Rank\\\midrule
Language & 466 & 3 & 31 & 0 & 469 & 497 & 50\\
Substitution & 348 & 27 & 105 & 20 & 375 & 453 & 160\\
Position & 357 & 1 & 137 & 5 & 358 & 494 & 51\\
Task & 381 & 12 & 84 & 23 & 393 & 465 & 100\\
\bottomrule
\end{tabular*}
\end{table}

\paragraph{A different effect under substitution.}
Substitution yields 14 of the 15 starts without motion in the suite. T10 is the most affected by the change in success, with eight wins under Substitution and 50 under Language. Every Goal start that moves also records task progress.

\subsection{PRO under four changes to Long}\label{bench71:prolong}

The number in parentheses gives the zero-based benchmark task index. The four changes each contribute 50 starts. Of the 40 task and change combinations, 7 have 50 wins and 10 have none. We retain both extremes when computing the suite result.

\begin{table}[!htbp]\centering
\caption{\textbf{Long under each change.} Four win counts followed by the total and success rate in percent. No M, M only and P only are failures without motion, with motion alone and with task progress. These three counts and Wins sum to 200 per task.}\label{bench71:prolongw}
\small\setlength{\tabcolsep}{2.8pt}\renewcommand{\arraystretch}{1.08}
\begin{tabular*}{\linewidth}{@{\extracolsep{\fill}}lrrrrrrrrr@{}}
\toprule
Task & Language & Subst. & Position & Task change & Wins & \% & No M & M only & P only\\\midrule
T01 (3) & 50 & 49 & 35 & 0 & 134 & 67.00 & 8 & 0 & 58\\
T02 (1) & 45 & 44 & 48 & 50 & 187 & 93.50 & 0 & 11 & 2\\
T03 (6) & 44 & 0 & 49 & 47 & 140 & 70.00 & 0 & 0 & 60\\
T04 (2) & 46 & 46 & 50 & 16 & 158 & 79.00 & 0 & 0 & 42\\
T05 (7) & 49 & 0 & 49 & 0 & 98 & 49.00 & 0 & 51 & 51\\
T06 (8) & 37 & 39 & 0 & 0 & 76 & 38.00 & 0 & 0 & 124\\
T07 (5) & 50 & 0 & 50 & 50 & 150 & 75.00 & 50 & 0 & 0\\
T08 (4) & 46 & 46 & 29 & 50 & 171 & 85.50 & 0 & 0 & 29\\
T09 (0) & 46 & 0 & 18 & 48 & 112 & 56.00 & 0 & 56 & 32\\
T10 (9) & 43 & 17 & 0 & 0 & 60 & 30.00 & 117 & 0 & 23\\
\midrule
Total & 456 & 241 & 328 & 261 & 1,286 & 64.30 & 175 & 118 & 421\\
\bottomrule
\end{tabular*}
\end{table}

\paragraph{Complete failures have three signatures.}
Substitution on T07 and both Position and Task on T10 yield no movement. Substitution on T05 and T09 yields motion but no progress. Five other cells yield zero wins despite progress on every start. The 117 missing movements on T10 alone account for 60\% of the 195 missing movements on PRO.

\begin{table}[!htbp]\centering
\caption{\textbf{Long motion and progress.} Each row has 500 starts. M and P count recorded events. Columns M 0.1 and P 0.1 count events before 100\,ms. P50 and P95 use recorded times in seconds.}\label{bench71:prolongtime}
\small\setlength{\tabcolsep}{2.8pt}\renewcommand{\arraystretch}{1.08}
\begin{tabular*}{\linewidth}{@{\extracolsep{\fill}}lrrrrrrrr@{}}
\toprule
Condition & M & P & M 0.1 & P 0.1 & M P50 & M P95 & P P50 & P P95\\\midrule
Language & 500 & 494 & 494 & 344 & 0.038 & 0.094 & 0.073 & 1.578\\
Substitution & 432 & 328 & 353 & 203 & 0.037 & 0.264 & 0.088 & 1.868\\
Position & 443 & 437 & 400 & 250 & 0.037 & 0.158 & 0.087 & 1.535\\
Task & 450 & 448 & 341 & 150 & 0.038 & 0.432 & 0.335 & 1.582\\
\bottomrule
\end{tabular*}
\end{table}

\begin{table}[!htbp]\centering
\caption{\textbf{Long at matching public indices.} A denotes AirDive, K denotes K9D-v2 \citep{k9d26}. Each comparison uses the same 500 indices and instructions. Exact settled images across systems are unknown. Rank is the number of AirDive decisions consulting the model order.}\label{bench71:prolongk}
\small\setlength{\tabcolsep}{2.8pt}\renewcommand{\arraystretch}{1.08}
\begin{tabular*}{\linewidth}{@{\extracolsep{\fill}}lrrrrrrr@{}}
\toprule
Condition & Both & A only & K only & Neither & A wins & K wins & Rank\\\midrule
Language & 433 & 23 & 43 & 1 & 456 & 476 & 6\\
Substitution & 215 & 26 & 170 & 89 & 241 & 385 & 172\\
Position & 315 & 13 & 98 & 74 & 328 & 413 & 63\\
Task & 249 & 12 & 173 & 66 & 261 & 422 & 102\\
\bottomrule
\end{tabular*}
\end{table}

\paragraph{Composition.}
T05 and T06 each have two zero cells. T05 under Substitution stops before progress while T05 under Task makes progress. T06 makes progress on all 200 starts. This distinction is invisible in the aggregate difference between Language and Substitution.

\subsection{What accounts for the gap to K9D-v2?}\label{bench71:k9profile}

\paragraph{Across all four suites.}
Of 160 cells, 82 have 50 wins. Of the 19 cells with zero wins, three never move, four always move but never reach a task waypoint threshold, and twelve reach that threshold on every start. These 19 cells account for 950 of 1,517 failures. The 59 cells with intermediate success contribute the remaining 567.

\begin{table}[!htbp]\centering
\caption{\textbf{Success on corresponding PRO starts.} Cells contain 50 starts and are grouped by AirDive's observed success count. This descriptive partition uses outcomes. A denotes AirDive and K denotes K9D-v2. Gap is K wins minus A wins. The disaggregation uses the unrepaired entries from the authors' public log (\cref{app:covexternal}).}\label{bench71:cellk}
\small\setlength{\tabcolsep}{2.8pt}\renewcommand{\arraystretch}{1.08}
\begin{tabular*}{\linewidth}{@{\extracolsep{\fill}}lrrrrrrr@{}}
\toprule
AirDive & Cells & Starts & A wins & K wins & A only & K only & Gap\\\midrule
No wins & 19 & 950 & 0 & 710 & 0 & 710 & 710\\
Some wins & 59 & 2,950 & 2,383 & 2,759 & 112 & 488 & 376\\
All wins & 82 & 4,100 & 4,100 & 4,042 & 58 & 0 & -58\\
\bottomrule
\end{tabular*}
\end{table}

\paragraph{How much of the difference is concentrated?}
Of the net difference of 1,028 successes, 710 arise in the 19 cells that AirDive never solves. Three of the 19 have no K9D-v2 wins either. Across all 160 cells, AirDive has more wins in 23, the two systems tie in 76, and K9D-v2 has more wins in 61. The public log provides a direct point of comparison on corresponding indices. It does not give a way to exchange the two policies on the same RGB-D frame.

\begin{table}[!htbp]\centering
\caption{\textbf{Partitioning the gap by whether AirDive sends a task command.} For absent commands we give the number of starts and K wins. AirDive has no wins there. For present commands we give the number of starts, both win counts and their difference. The final column combines the two cases.}\label{bench71:cmdk}
\small\setlength{\tabcolsep}{2.8pt}\renewcommand{\arraystretch}{1.08}
\begin{tabular*}{\linewidth}{@{\extracolsep{\fill}}lrrrrrrr@{}}
\toprule
Suite & Absent & K wins & Present & A wins & K wins & Gap if present & Total gap\\\midrule
Spatial & 5 & 2 & 1,995 & 1,779 & 1,911 & 132 & 134\\
Object & 100 & 93 & 1,900 & 1,823 & 1,900 & 77 & 170\\
Goal & 15 & 10 & 1,985 & 1,595 & 1,899 & 304 & 314\\
Long & 293 & 163 & 1,707 & 1,286 & 1,533 & 247 & 410\\
All & 413 & 268 & 7,587 & 6,483 & 7,243 & 760 & 1028\\
\bottomrule
\end{tabular*}
\end{table}

\paragraph{Issuing a command is only part of the problem.}
There are 413 starts with no task command. On 268 of them the external policy succeeds. Among starts with a task command the net difference is 760. Particularly on Spatial and Goal, where the controller almost always issues a command, the difference remains large. This suggests measuring target identity and placement after a command as well as time to first movement.

\paragraph{Scope.}
These calculations use the four designated changes and all starts, including policy errors and timeouts. We matched suite, perturbation, task index, start index and instruction digest (\cref{tab:covk9}). The 8,000 entries are not eight thousand independent tasks. We give counts without an independent-trial test.

\subsection{Ranking requests, waits and computation on PRO}\label{bench71:procalls}

The scoring call, time waiting for an answer, and impact on the executed plan are distinct. We trace all 8,000 requests. Each scores four labels in one forward pass using a frozen model. The reconstructed input lengths account for 945,600 tokens and the model generates no text (\cref{tab:protime63}). A request still consumes compute when its reply arrives after a geometric choice.

\begin{table}[!htbp]\centering
\caption{\textbf{Where the language order is consulted.} Inputs counts reconstructed tokens. Used counts starts at which the controller consults the ranking. Wait counts starts with at least one holding step. Holds counts such steps. The last columns split wins by use of the ranking.}\label{bench71:request}
\small\setlength{\tabcolsep}{2.8pt}\renewcommand{\arraystretch}{1.08}
\begin{tabular*}{\linewidth}{@{\extracolsep{\fill}}lrrrrrrr@{}}
\toprule
Change & Calls & Inputs & Used & Wait & Holds & Used wins & Other wins\\\midrule
Language & 2,000 & 231,950 & 56 & 50 & 109 & 50 & 1860\\
Substitution & 2,000 & 237,900 & 432 & 153 & 304 & 83 & 1318\\
Position & 2,000 & 237,900 & 117 & 3 & 3 & 0 & 1546\\
Task & 2,000 & 237,850 & 252 & 102 & 205 & 96 & 1530\\
All & 8,000 & 945,600 & 857 & 308 & 621 & 229 & 6254\\
\bottomrule
\end{tabular*}
\end{table}

\paragraph{The controller can move before the model returns.}
Of 8,000 requests, 857 contribute to the decision. Only 308 starts record a holding step. In seven cold runs, a ranking request took more than 40 seconds. All seven used the geometric choice. They issued a task command within 1.40\,s and six succeeded. These seven examples show why request duration cannot substitute for measured motion time.

\begin{table}[!htbp]\centering
\caption{\textbf{Latency under different clocks, in seconds.} Req. is the duration of a ranking request. Motion and Progress are 95th percentiles over observed events. Episode includes setup and ends after both the control and ranking paths finish. Cold follows the execution log flag.}\label{bench71:prowall}
\small\setlength{\tabcolsep}{2.8pt}\renewcommand{\arraystretch}{1.08}
\begin{tabular*}{\linewidth}{@{\extracolsep{\fill}}lrrrrrrr@{}}
\toprule
Subset & Starts & Req. P50 & Req. P95 & Motion & Progress & Ep. P50 & Ep. P95\\\midrule
Language & 2,000 & 0.052 & 0.061 & 0.108 & 1.516 & 9.550 & 18.170\\
Substitution & 2,000 & 0.052 & 0.060 & 0.464 & 1.634 & 8.583 & 17.857\\
Position & 2,000 & 0.052 & 0.062 & 0.766 & 1.441 & 9.447 & 19.272\\
Task & 2,000 & 0.052 & 0.061 & 0.332 & 1.517 & 9.653 & 18.033\\
All & 8,000 & 0.052 & 0.061 & 0.422 & 1.529 & 9.459 & 18.253\\
\midrule
Cold & 14 & 1.073 & 41.332 & 1.155 & 1.543 & 20.698 & 56.997\\
Other & 7,986 & 0.052 & 0.061 & 0.422 & 1.529 & 9.456 & 18.225\\
Consulted & 857 & 0.052 & 0.060 & 0.151 & 0.197 & 4.734 & 12.480\\
Geometric & 7,143 & 0.052 & 0.061 & 0.426 & 1.532 & 9.578 & 18.368\\
\bottomrule
\end{tabular*}
\end{table}

\paragraph{Costs that are part of the measurement.}
There are 14 cold flags. Of these, 13 follow the geometric path and one consults the ranking. We include all 14 in the episode statistics. A model that has no effect on some actions can still determine when a worker becomes available. The external episode clock in \cref{app:external-cost} has different boundaries and includes video work. We report each clock in its own units without inferring a hardware-normalized speedup.

\section{LIBERO-90 from instruction to final stage}\label{bench71:ninety}

All 90 tasks use 50 starts each, giving the same weight to every task. The 90 task identifiers correspond to 74 distinct instruction strings. Twelve strings recur in different scenes. We keep these tasks separate. The three blocks below follow the public task indices. The short labels identify commands and the data files contain the full instructions.

\Cref{fig:Ninety77} sorts the 90 tasks by wins within each scene family.

\sheetplate{AirDive_Charts77}{9}{\textbf{AirDive wins all 50 starts on 53 of the 90 tasks.} Each dot gives the wins of one task. The bar above it shows the lost starts. Gray marks starts that fail after at least one control step. White marks the 58 starts that end with no control step. The scene families follow the LIBERO task names. We name every task with at most 40 wins. The vertical axis starts at 10. The total is 4,197 wins in 4,500 starts.}{fig:Ninety77}

\begin{table}[!htbp]\centering
\caption{\textbf{LIBERO-90 tasks 0--29.} Type is Bowls, Compound, Fixtures or Groceries. Zero counts starts with no control step. Rank counts consulted rankings. Calls request an overhead view and Views counts actual renders. P95 is first motion in seconds. Steps is the median over all starts.}\label{bench71:n0}
\small\setlength{\tabcolsep}{2.8pt}\renewcommand{\arraystretch}{1.05}
\begin{tabular*}{\linewidth}{@{\extracolsep{\fill}}rlcrrrrrrr@{}}
\toprule
ID & Instruction & Type & Wins & Zero & Rank & Calls & Views & P95 & Steps\\\midrule
0 & Close top drawer & F & 50 & 0 & 50 & 0 & 0 & 0.150 & 83.0\\
1 & Close drawer, bowl on cabinet & B & 50 & 0 & 50 & 0 & 0 & 0.181 & 232.5\\
2 & Bowl in top drawer & F & 47 & 0 & 50 & 0 & 0 & 0.222 & 102.0\\
3 & Rear butter in drawer, close & F & 50 & 0 & 50 & 50 & 50 & 0.366 & 254.5\\
4 & Front butter in drawer, close & F & 50 & 0 & 50 & 50 & 50 & 0.368 & 263.0\\
5 & Pudding in drawer, close & F & 32 & 0 & 50 & 50 & 50 & 0.377 & 220.0\\
6 & Open lower drawer & F & 50 & 0 & 0 & 0 & 0 & 0.088 & 212.5\\
7 & Open top drawer & F & 50 & 0 & 50 & 0 & 0 & 0.107 & 78.0\\
8 & Open drawer, put bowl inside & F & 25 & 0 & 50 & 0 & 0 & 0.105 & 245.0\\
9 & Black bowl on plate & B & 50 & 0 & 50 & 0 & 0 & 0.137 & 94.0\\
10 & Black bowl on cabinet & B & 50 & 0 & 50 & 0 & 0 & 0.119 & 120.0\\
11 & Open top drawer & F & 50 & 0 & 50 & 0 & 0 & 0.122 & 77.0\\
12 & Rear black bowl on plate & B & 48 & 2 & 50 & 3 & 3 & 0.120 & 85.0\\
13 & Front black bowl on plate & B & 35 & 0 & 50 & 0 & 0 & 0.104 & 114.0\\
14 & Middle black bowl on plate & B & 50 & 0 & 50 & 2 & 2 & 0.138 & 87.0\\
15 & Middle black bowl on cabinet & B & 49 & 1 & 50 & 3 & 3 & 0.136 & 150.0\\
16 & Stack front bowl on middle & G & 16 & 1 & 50 & 4 & 4 & 0.335 & 116.0\\
17 & Stack middle bowl on rear & G & 48 & 2 & 50 & 6 & 6 & 0.335 & 98.0\\
18 & Pan on stove & C & 45 & 0 & 0 & 50 & 50 & 0.408 & 153.0\\
19 & Moka pot on stove & C & 45 & 0 & 50 & 50 & 50 & 0.315 & 135.0\\
20 & Turn on stove & F & 50 & 0 & 50 & 0 & 0 & 0.089 & 60.0\\
21 & Turn on stove, pan on stove & F & 46 & 0 & 0 & 50 & 50 & 0.430 & 247.5\\
22 & Close bottom drawer & F & 50 & 0 & 50 & 0 & 0 & 0.109 & 83.0\\
23 & Close bottom, open top & F & 50 & 0 & 50 & 0 & 0 & 0.177 & 196.0\\
24 & Black bowl in bottom drawer & B & 38 & 0 & 50 & 0 & 0 & 0.122 & 117.0\\
25 & Black bowl on cabinet & B & 50 & 0 & 50 & 150 & 50 & 0.487 & 134.0\\
26 & Wine bottle in bottom drawer & F & 43 & 7 & 50 & 50 & 50 & 0.319 & 89.0\\
27 & Wine bottle on rack & F & 48 & 2 & 50 & 0 & 0 & 0.096 & 101.5\\
28 & Close top drawer & F & 50 & 0 & 50 & 0 & 0 & 0.157 & 84.0\\
29 & Black bowl in top drawer & F & 48 & 0 & 50 & 0 & 0 & 0.219 & 125.0\\
\midrule
 & Block &  & 1,363 & 15 & 1,350 & 518 & 418 & 0.405 & 118.5\\
\bottomrule
\end{tabular*}
\end{table}

\paragraph{Stacking direction.}
The largest shortfall occurs on task 16. One start ends before movement. Of the 49 that move, 16 succeed and 33 end during transport. On task 17 all 48 starts with motion succeed. A plan can be well specified by its targets and still fail during transport. The two directions use different objects and poses, so the contrast cannot isolate the effect of reversing the order.

\subsection{From bowls and fixtures to packaged goods}\label{bench71:nblock1}

The middle block includes plates, a microwave, a stove and two grocery destinations. For packaging tasks that request a view several times, we count every call and each distinct render. A render can serve multiple calls in a single control step.

\begin{table}[!htbp]\centering
\caption{\textbf{LIBERO-90 tasks 30--59.} Type is Bowls, Compound, Fixtures or Groceries. Zero counts starts with no control step. Rank counts consulted rankings. Calls request an overhead view and Views counts actual renders. P95 is first motion in seconds. Steps is the median over all starts.}\label{bench71:n1}
\small\setlength{\tabcolsep}{2.8pt}\renewcommand{\arraystretch}{1.05}
\begin{tabular*}{\linewidth}{@{\extracolsep{\fill}}rlcrrrrrrr@{}}
\toprule
ID & Instruction & Type & Wins & Zero & Rank & Calls & Views & P95 & Steps\\\midrule
30 & Black bowl on plate & B & 50 & 0 & 0 & 0 & 0 & 0.107 & 135.5\\
31 & Black bowl on cabinet & B & 49 & 0 & 50 & 150 & 50 & 0.485 & 135.5\\
32 & Ketchup in top drawer & F & 50 & 0 & 50 & 50 & 50 & 0.314 & 224.0\\
33 & Close microwave & F & 44 & 6 & 50 & 50 & 50 & 0.237 & 188.0\\
34 & Two-tone mug before white mug & C & 25 & 0 & 50 & 50 & 50 & 0.255 & 118.0\\
35 & Open microwave & F & 50 & 0 & 50 & 50 & 50 & 0.245 & 297.5\\
36 & White bowl on plate & B & 50 & 0 & 50 & 150 & 50 & 0.415 & 115.5\\
37 & White bowl right of plate & C & 50 & 0 & 50 & 150 & 50 & 0.406 & 117.5\\
38 & Right moka pot on stove & C & 50 & 0 & 50 & 50 & 50 & 0.297 & 148.0\\
39 & Turn off stove & F & 35 & 15 & 50 & 0 & 0 & 0.108 & 93.0\\
40 & Pan on cabinet shelf & C & 50 & 0 & 50 & 0 & 0 & 0.146 & 148.5\\
41 & Pan on cabinet & C & 50 & 0 & 50 & 0 & 0 & 0.176 & 186.5\\
42 & Pan under cabinet shelf & C & 50 & 0 & 50 & 0 & 0 & 0.164 & 140.5\\
43 & White bowl on cabinet & B & 50 & 0 & 50 & 150 & 50 & 0.577 & 125.0\\
44 & Turn on stove & F & 50 & 0 & 50 & 0 & 0 & 0.096 & 66.5\\
45 & Turn on stove, pan on stove & F & 50 & 0 & 1 & 51 & 50 & 0.467 & 247.5\\
46 & Soup in basket & G & 48 & 0 & 50 & 51 & 50 & 0.073 & 160.0\\
47 & Cream cheese in basket & G & 50 & 0 & 50 & 50 & 50 & 0.076 & 144.0\\
48 & Ketchup in basket & G & 50 & 0 & 0 & 50 & 50 & 0.338 & 117.0\\
49 & Tomato sauce in basket & G & 46 & 0 & 49 & 52 & 49 & 0.078 & 173.0\\
50 & Soup in basket & G & 50 & 0 & 50 & 50 & 50 & 0.077 & 155.0\\
51 & Butter in basket & G & 50 & 0 & 50 & 50 & 50 & 0.078 & 148.5\\
52 & Milk in basket & G & 37 & 0 & 0 & 50 & 50 & 0.076 & 163.0\\
53 & Orange juice in basket & G & 45 & 0 & 0 & 50 & 50 & 0.081 & 171.0\\
54 & Tomato sauce in basket & G & 50 & 0 & 50 & 50 & 50 & 0.080 & 143.0\\
55 & Soup in tray & G & 42 & 0 & 50 & 0 & 0 & 0.074 & 155.0\\
56 & Butter in tray & G & 50 & 0 & 50 & 0 & 0 & 0.080 & 151.0\\
57 & Cream cheese in tray & G & 50 & 0 & 50 & 0 & 0 & 0.083 & 173.0\\
58 & Ketchup in tray & G & 50 & 0 & 50 & 21 & 21 & 0.079 & 126.0\\
59 & Tomato sauce in tray & G & 50 & 0 & 50 & 50 & 50 & 0.078 & 143.0\\
\midrule
 & Block &  & 1,421 & 21 & 1,250 & 1,425 & 1,020 & 0.464 & 149.0\\
\bottomrule
\end{tabular*}
\end{table}

\paragraph{Identical instructions in other scenes.}
Tasks 9 and 30 ask for a black bowl on the plate and both have 50 wins. Tasks 21 and 45 each ask for a pan on the lit stove, with 46 and 50 wins. Task 39 has 15 starts without motion but all 35 moving starts succeed. Under task 34 all 50 starts move and 25 fail at retraction. The suite average combines both sources of failure.

\subsection{Multi-object placement and repeated destinations}\label{bench71:nblock2}

The last block includes tray transfers, caddy compartments and cabinet shelves. We report the initial route category alongside the use of the language ranking. The category records the program's grouping. A task named for a bowl can be grouped with grocery transfers.

\begin{table}[!htbp]\centering
\caption{\textbf{LIBERO-90 tasks 60--89.} Type is Bowls, Compound, Fixtures or Groceries. Zero counts starts with no control step. Rank counts consulted rankings. Calls request an overhead view and Views counts actual renders. P95 is first motion in seconds. Steps is the median over all starts.}\label{bench71:n2}
\small\setlength{\tabcolsep}{2.8pt}\renewcommand{\arraystretch}{1.05}
\begin{tabular*}{\linewidth}{@{\extracolsep{\fill}}rlcrrrrrrr@{}}
\toprule
ID & Instruction & Type & Wins & Zero & Rank & Calls & Views & P95 & Steps\\\midrule
60 & Left black bowl in tray & G & 46 & 0 & 50 & 0 & 0 & 0.095 & 153.0\\
61 & Chocolate pudding in tray & G & 50 & 0 & 50 & 0 & 0 & 0.090 & 170.0\\
62 & Salad dressing in tray & G & 46 & 0 & 50 & 3 & 3 & 0.080 & 141.0\\
63 & Stack left on right, then tray & G & 40 & 0 & 50 & 50 & 50 & 0.081 & 302.5\\
64 & Stack right on left, then tray & G & 43 & 0 & 50 & 50 & 50 & 0.090 & 313.0\\
65 & Red mug on left plate & C & 48 & 2 & 50 & 48 & 48 & 0.292 & 133.0\\
66 & Red mug on right plate & C & 50 & 0 & 50 & 50 & 50 & 0.293 & 135.0\\
67 & White mug on left plate & C & 48 & 0 & 50 & 50 & 50 & 0.262 & 107.0\\
68 & Two-tone mug on right plate & C & 43 & 0 & 50 & 50 & 50 & 0.291 & 107.0\\
69 & Pudding left of plate & C & 50 & 0 & 0 & 50 & 50 & 0.093 & 142.0\\
70 & Pudding right of plate & C & 50 & 0 & 0 & 50 & 50 & 0.080 & 141.0\\
71 & Red mug on plate & C & 50 & 0 & 50 & 50 & 50 & 0.301 & 128.5\\
72 & White mug on plate & C & 50 & 0 & 50 & 50 & 50 & 0.294 & 118.0\\
73 & Book in front slot & C & 50 & 0 & 0 & 0 & 0 & 0.162 & 122.0\\
74 & Book in left slot & C & 50 & 0 & 0 & 0 & 0 & 0.160 & 129.0\\
75 & Book in right slot & C & 50 & 0 & 0 & 0 & 0 & 0.172 & 120.0\\
76 & Two-tone mug right of caddy & C & 50 & 0 & 0 & 0 & 0 & 0.100 & 116.0\\
77 & Book in rear slot & C & 50 & 0 & 0 & 0 & 0 & 0.155 & 105.0\\
78 & Book in front slot & C & 50 & 0 & 0 & 0 & 0 & 0.155 & 102.0\\
79 & Book in left slot & C & 50 & 0 & 0 & 0 & 0 & 0.154 & 101.0\\
80 & Book in right slot & C & 50 & 0 & 0 & 0 & 0 & 0.154 & 105.0\\
81 & Book in front slot & C & 43 & 7 & 7 & 0 & 0 & 0.160 & 112.5\\
82 & Book in left slot & C & 42 & 8 & 8 & 0 & 0 & 0.173 & 115.5\\
83 & Book in right slot & C & 45 & 5 & 5 & 0 & 0 & 0.175 & 122.0\\
84 & Red mug right of caddy & C & 30 & 0 & 0 & 0 & 0 & 0.102 & 172.5\\
85 & White mug right of caddy & C & 40 & 0 & 3 & 0 & 0 & 0.117 & 111.5\\
86 & Middle book on cabinet shelf & C & 49 & 0 & 50 & 0 & 0 & 0.129 & 188.0\\
87 & Left book on top of shelf & C & 50 & 0 & 50 & 0 & 0 & 0.119 & 141.0\\
88 & Right book on cabinet shelf & C & 50 & 0 & 50 & 0 & 0 & 0.122 & 267.0\\
89 & Right book under shelf & C & 50 & 0 & 50 & 0 & 0 & 0.123 & 149.0\\
\midrule
 & Block &  & 1,413 & 22 & 773 & 501 & 501 & 0.274 & 127.0\\
\bottomrule
\end{tabular*}
\end{table}

\paragraph{Slots and stacks.}
Tasks 73--75, 78--80 and 81--83 use the same three book destinations. All first 300 starts succeed. The last 150 give 130 successes and 20 starts without motion. In contrast, transferring a stack of two bowls on tasks 63 and 64 gives 83 successes. All 100 starts move and all 17 failures end during camera clearance.

\subsection{Where does an episode end?}\label{bench71:stage90}

All 303 failures have a recorded control-step count. In 58 the controller takes no step. The other 245 record a movement but never meet the success predicate. We associate each with the final recorded stage, preserving blank labels. This is a temporal location. Errors in an earlier stage can first become apparent during retraction.

\begin{table}[!htbp]\centering
\caption{\textbf{Final stage in failures.} Tasks counts distinct IDs. Views counts renders. Min and Max give the range of episode lengths in steps. The last column lists up to three task IDs with their counts at this stage. We break ties by the smaller ID.}\label{bench71:last90}
\small\setlength{\tabcolsep}{2.8pt}\renewcommand{\arraystretch}{1.08}
\begin{tabular*}{\linewidth}{@{\extracolsep{\fill}}lrrrrrl@{}}
\toprule
Last label & Failures & Tasks & Views & Min & Max & Most frequent IDs\\\midrule
Retract & 75 & 12 & 50 & 128 & 263 & 34 (25), 52 (10), 85 (10)\\
Transport & 67 & 3 & 0 & 104 & 188 & 16 (33), 84 (20), 13 (14)\\
No step & 58 & 12 & 19 & 0 & 0 & 39 (15), 82 (8), 26 (7)\\
Uncover & 28 & 6 & 27 & 20 & 372 & 63 (10), 64 (7), 49 (4)\\
Release bowl & 25 & 1 & 0 & 241 & 279 & 8 (25)\\
Descend & 18 & 1 & 18 & 54 & 57 & 5 (18)\\
Place & 12 & 1 & 0 & 119 & 131 & 24 (12)\\
Verify & 8 & 2 & 8 & 148 & 250 & 18 (5), 21 (3)\\
Lower & 6 & 4 & 2 & 47 & 180 & 2 (3), 21 (1), 31 (1)\\
Recover view & 4 & 2 & 4 & 155 & 283 & 62 (3), 52 (1)\\
Grasp & 1 & 1 & 1 & 96 & 96 & 46 (1)\\
Level & 1 & 1 & 0 & 250 & 250 & 86 (1)\\
\bottomrule
\end{tabular*}
\end{table}

\paragraph{Which errors could a longer horizon address?}
The longest failed run takes 372 of 520 available steps. None of these failures ends by exhausting the global limit. Increasing that limit in isolation would leave the program's explicit stops in place. In particular, the 18 failures on task 5 occur at 54--57 steps. The 25 failures on task 8 reach the release of the bowl, between steps 241 and 279.

\begin{table}[!htbp]\centering
\caption{\textbf{Results by use of the start indices.} Indices 10--14 were available for development. Indices 15 and 16 determined continuation. The last row pools indices 0--9 and 15--49 without repeating a start. All rows use the same task definitions.}\label{bench71:naccess}
\small\setlength{\tabcolsep}{2.8pt}\renewcommand{\arraystretch}{1.08}
\begin{tabular*}{\linewidth}{@{\extracolsep{\fill}}lrrrrrrr@{}}
\toprule
Indices & Starts & Wins & \% & Motion & Rank & Views & P95 (s)\\\midrule
Development indices & 450 & 421 & 93.56 & 444 & 337 & 190 & 0.409\\
Continuation check & 180 & 166 & 92.22 & 177 & 135 & 80 & 0.439\\
Other indices & 3,870 & 3,610 & 93.28 & 3,821 & 2,901 & 1,669 & 0.407\\
Outside 10--14 & 4,050 & 3,776 & 93.23 & 3,998 & 3,036 & 1,749 & 0.409\\
\bottomrule
\end{tabular*}
\end{table}

\paragraph{Reusing a task.}
Setting aside both the development indices and the continuation check leaves 43 starts for each task. The controller solves 3,610 of 3,870. This measures variation across initial states within tasks. The instruction and action routines were available during development.

\subsection{Repeated requests for the same observation}\label{bench71:cache90}

A physical view and an invocation of the camera interface have different costs. The LIBERO-90 controller can reuse the image within a step. In 2,561 starts it requests no overhead view. In every other start one rendered image suffices for all recorded requests.

\begin{table}[!htbp]\centering
\caption{\textbf{Calls per start and total renders.} Loop is the P95 of the control-loop duration, distinct from the motion time. Both times are in seconds. There are at most three requests per start.}\label{bench71:ndup}
\small\setlength{\tabcolsep}{2.8pt}\renewcommand{\arraystretch}{1.08}
\begin{tabular*}{\linewidth}{@{\extracolsep{\fill}}lrrrrrrr@{}}
\toprule
Per start & Starts & Calls & Views & Wins & Motion & P95 & Loop\\\midrule
0 & 2,561 & 0 & 0 & 2,387 & 2,522 & 0.175 & 3.762\\
1 & 1,684 & 1,684 & 1,684 & 1,560 & 1,665 & 0.398 & 5.755\\
2 & 5 & 10 & 5 & 1 & 5 & 0.493 & 3.404\\
3 & 250 & 750 & 250 & 249 & 250 & 0.561 & 3.056\\
\bottomrule
\end{tabular*}
\end{table}

\paragraph{What is reused?}
Five starts request the same view twice and 250 request it three times. Consequently 2,444 calls produce 1,939 renders. The 505 calls served from an existing image account for 20.66\% of all requests. This fraction measures avoided renders. We did not disable caching on the same starts to measure a wall-clock effect.

\begin{table}[!htbp]\centering
\caption{\textbf{Observed skill paths.} The route is the label recorded by the controller during execution. A missing label stays unassigned, even if the arm has already moved. IDs counts distinct tasks in the row and P95 uses first motion in seconds.}\label{bench71:nroute}
\small\setlength{\tabcolsep}{2.8pt}\renewcommand{\arraystretch}{1.02}
\begin{tabular*}{\linewidth}{@{\extracolsep{\fill}}lrrrrrrrr@{}}
\toprule
Route & Starts & Wins & Motion & Rank & Calls & Views & P95 & IDs\\\midrule
Compound & 882 & 865 & 882 & 402 & 400 & 399 & 0.293 & 20\\
Fixtures & 668 & 641 & 668 & 668 & 0 & 0 & 0.206 & 14\\
Tray & 396 & 384 & 396 & 396 & 71 & 71 & 0.081 & 8\\
Drawer & 357 & 357 & 357 & 357 & 319 & 319 & 0.355 & 8\\
Shelf & 349 & 349 & 349 & 349 & 0 & 0 & 0.141 & 7\\
Bowls & 347 & 346 & 347 & 347 & 12 & 12 & 0.136 & 8\\
Table & 299 & 274 & 299 & 299 & 797 & 299 & 0.560 & 6\\
Groceries & 294 & 294 & 294 & 294 & 294 & 294 & 0.078 & 6\\
Unassigned & 202 & 0 & 144 & 166 & 84 & 78 & 0.385 & 29\\
Stove & 140 & 140 & 140 & 0 & 140 & 140 & 0.451 & 3\\
Caddy & 127 & 120 & 127 & 0 & 0 & 0 & 0.103 & 3\\
Plate & 100 & 100 & 100 & 0 & 100 & 100 & 0.080 & 2\\
Basket & 94 & 82 & 94 & 0 & 94 & 94 & 0.078 & 2\\
Nest & 83 & 83 & 83 & 83 & 83 & 83 & 0.079 & 2\\
Basket transfer & 50 & 50 & 50 & 0 & 50 & 50 & 0.338 & 1\\
Black bowl & 50 & 50 & 50 & 0 & 0 & 0 & 0.107 & 1\\
Lower drawer & 50 & 50 & 50 & 0 & 0 & 0 & 0.088 & 1\\
Dial & 12 & 12 & 12 & 12 & 0 & 0 & 0.120 & 1\\
\bottomrule
\end{tabular*}
\end{table}

\paragraph{Concentration.}
The table route accounts for 498 of the 505 calls served by reuse. Among 202 starts with no route label, 144 still move. None succeeds. These are a mixture of early stops and failures after motion, so the route column alone cannot identify an inability to start.

\section{Which LIBERO-Plus variants are difficult?}\label{bench71:plus}

The public schedule contains 10,030 variants of 40 tasks. A variant changes one of seven properties. The number of variants ranges from 4 to 50 per task and property. The benchmark-wide rate in \cref{tab:seven71} weights each executed variant equally. We give other weightings here so that changes in the task mix can be separated from differences in control.

\Cref{fig:PlusMap77} shows the success rate of every task under each of the seven changes.

\sheetplate{AirDive_Charts77}{8}{\textbf{The weakest cells come from camera and layout changes.} Each number is AirDive's success rate in percent on one task under one change, rounded to an integer. Darker red marks a larger share of lost starts. Gray numbers mean no loss. Cells with fewer than ten variants show wins over variants. The others have 10 to 50. Bg denotes the background, Cam.\ the camera, Text the instruction wording and Arm the initial robot pose. The last row of each block pools the starts of its ten tasks. Of the 280 cells, 175 have no failure and four are below 50\%. Two of these four change the camera and two the layout. The total is 9,446 wins in 10,030 starts.}{fig:PlusMap77}

\begin{table}[!htbp]\centering
\caption{\textbf{Success under four weightings.} Variant counts all starts. Task averages over the base tasks. Change averages over seven perturbations. Cell averages the task-by-change entries. The last two columns count perfect cells and cells below 50\%. The All row recomputes each mean across the full set.}\label{bench71:plusmix}
\small\setlength{\tabcolsep}{2.8pt}\renewcommand{\arraystretch}{1.08}
\begin{tabular*}{\linewidth}{@{\extracolsep{\fill}}lrrrrrrrr@{}}
\toprule
Suite & Starts & Wins & Variant & Task & Change & Cell & Perfect & $<50\%$\\\midrule
Spatial & 2,402 & 2,353 & 97.96 & 97.82 & 98.16 & 98.20 & 49 & 0\\
Object & 2,518 & 2,405 & 95.51 & 95.28 & 95.86 & 95.67 & 42 & 0\\
Goal & 2,591 & 2,407 & 92.90 & 92.72 & 93.55 & 93.34 & 44 & 1\\
Long & 2,519 & 2,281 & 90.55 & 90.89 & 91.20 & 91.65 & 40 & 3\\
All & 10,030 & 9,446 & 94.18 & 94.18 & 94.59 & 94.72 & 175 & 4\\
\bottomrule
\end{tabular*}
\end{table}

\paragraph{The same score at two levels.}
The exact variant and task means both round to 94.18\%. That agreement is specific to the observed task frequencies. Equal weighting of the 280 cells gives 94.72\%. The four cells below 50\% involve either a changed layout or a displaced camera. There is no cell with zero successes.

\begin{table}[!htbp]\centering
\caption{\textbf{Coverage of the matched skill experiment.} The left four columns use variants that also appear in the three-condition analysis. The right four use all remaining variants. Text counts calls to reword an instruction. The columns contain different starts.}\label{bench71:subplus}
\small\setlength{\tabcolsep}{2.8pt}\renewcommand{\arraystretch}{1.08}
\begin{tabular*}{\linewidth}{@{\extracolsep{\fill}}lrrrrrrrr@{}}
\toprule
Change & $N_\mathrm{in}$ & Wins & \% & Text & $N_\mathrm{out}$ & Wins & \% & Text\\\midrule
Background & 517 & 517 & 100.00 & 0 & 559 & 559 & 100.00 & 0\\
Light & 516 & 511 & 99.03 & 0 & 626 & 619 & 98.88 & 0\\
Noise & 515 & 500 & 97.09 & 1 & 1,086 & 1,060 & 97.61 & 1\\
Camera & 516 & 466 & 90.31 & 16 & 1,083 & 976 & 90.12 & 40\\
Language & 516 & 484 & 93.80 & 53 & 1,021 & 921 & 90.21 & 136\\
Arm pose & 517 & 500 & 96.71 & 0 & 1,033 & 1,002 & 97.00 & 0\\
Layout & 515 & 445 & 86.41 & 7 & 1,010 & 886 & 87.72 & 11\\
All & 3,612 & 3,423 & 94.77 & 77 & 6,418 & 6,023 & 93.85 & 188\\
\bottomrule
\end{tabular*}
\end{table}

\paragraph{Scope of the matched analysis.}
The 3,612 matched variants cover all 280 task-by-change cells. The remaining 6,418 cover 279. The order experiment draws on tasks used to design the skill library. Neither column tests transfer to an unseen task family. The data for the two columns together form one execution per official variant.

\subsection{Spatial. Selecting a bowl by relation}\label{bench71:plusSpatial}

Each instruction specifies a black bowl and a plate. The place target stays fixed while the relation selects a different bowl. We use short descriptions for the source. Row labels follow the alphabetic order of the archived task strings within each suite.

\begin{table}[!htbp]\centering
\caption{\textbf{Spatial successes / variants.} Bg denotes background. Arm changes the initial robot pose. Layout rearranges the scene. Every entry uses the same native step limit within the suite.}\label{bench71:plusSpatialw}
\small\setlength{\tabcolsep}{1.8pt}\renewcommand{\arraystretch}{1.09}
\begin{tabular*}{\linewidth}{@{\extracolsep{\fill}}lrrrrrrr@{}}
\toprule
Task & Bg & Light & Noise & Camera & Text & Arm & Layout\\\midrule
Between plate and ramekin & 29/29 & 42/42 & 32/32 & 6/6 & 43/46 & 32/32 & 42/44\\
Table center & 46/46 & 50/50 & 35/35 & 35/35 & 27/28 & 35/35 & 37/38\\
Inside top drawer & 26/26 & 44/44 & 40/40 & 48/48 & 36/37 & 35/40 & 41/45\\
Beside cookie box & 20/20 & 31/31 & 34/34 & 42/42 & 46/46 & 26/27 & 30/32\\
Beside plate & 6/6 & 4/4 & 28/28 & 33/33 & 34/45 & 37/37 & 25/27\\
Beside ramekin & 10/10 & 10/10 & 34/34 & 36/37 & 31/32 & 38/38 & 35/37\\
On cookie box & 31/31 & 24/24 & 31/31 & 49/49 & 42/42 & 24/24 & 44/45\\
On ramekin & 35/35 & 34/34 & 37/37 & 45/46 & 29/32 & 32/32 & 40/40\\
On stove & 41/41 & 32/32 & 41/41 & 43/43 & 33/35 & 43/43 & 34/34\\
On cabinet & 14/14 & 21/21 & 39/39 & 36/37 & 47/47 & 41/42 & 40/43\\
\bottomrule
\end{tabular*}
\end{table}

\paragraph{Which changes matter?}
All 901 starts with a change in background, lighting or noise succeed. There are three failures in 376 camera perturbations. Language and layout contribute 39 of the 49 failures. In particular, 11 of the 13 failures on the bowl beside the plate come from paraphrases. The robot moves on all 2,402 starts.

\begin{table}[!htbp]\centering
\caption{\textbf{Action and timing on Spatial.} Each row pools the seven perturbations. Calls gives the number of attempted rewrites. Absent counts unmeasured movements. P95 is measured in seconds. Fast counts eventual wins with motion before five seconds. Steps is the median over all starts.}\label{bench71:plusSpatialt}
\small\setlength{\tabcolsep}{2.8pt}\renewcommand{\arraystretch}{1.08}
\begin{tabular*}{\linewidth}{@{\extracolsep{\fill}}lrrrrrrrr@{}}
\toprule
Task & $N$ & Wins & \% & Calls & Absent & P95 & Fast & Steps\\\midrule
Between plate and ramekin & 231 & 226 & 97.84 & 5 & 0 & 0.959 & 224 & 88.0\\
Table center & 267 & 265 & 99.25 & 2 & 0 & 0.727 & 265 & 93.0\\
Inside top drawer & 280 & 270 & 96.43 & 2 & 0 & 0.576 & 270 & 139.0\\
Beside cookie box & 232 & 229 & 98.71 & 0 & 0 & 0.732 & 229 & 118.0\\
Beside plate & 180 & 167 & 92.78 & 12 & 0 & 6.186 & 166 & 86.0\\
Beside ramekin & 198 & 194 & 97.98 & 0 & 0 & 0.697 & 194 & 134.0\\
On cookie box & 246 & 245 & 99.59 & 0 & 0 & 0.666 & 245 & 96.0\\
On ramekin & 256 & 252 & 98.44 & 1 & 0 & 0.790 & 252 & 102.0\\
On stove & 269 & 267 & 99.26 & 0 & 0 & 0.529 & 267 & 135.0\\
On cabinet & 243 & 238 & 97.94 & 0 & 0 & 0.731 & 238 & 167.0\\
\bottomrule
\end{tabular*}
\end{table}

\paragraph{Timing and execution.}
The controller rewrites 19 of 390 language variants and three of 385 layout variants. All three successes after a rewrite come from the language column. Even without a missing movement, all three successes miss the five-second deadline.

\subsection{Object. Identifying grocery items}\label{bench71:plusObject}

All ten instructions ask for an item in a basket. The reference object changes across rows. The camera, robot pose and arrangement of products vary across columns. Background and lighting leave the physical arrangement unchanged.

\begin{table}[!htbp]\centering
\caption{\textbf{Object successes / variants.} Bg denotes background. Arm changes the initial robot pose. Layout rearranges the scene. Every entry uses the same native step limit within the suite.}\label{bench71:plusObjectw}
\small\setlength{\tabcolsep}{1.8pt}\renewcommand{\arraystretch}{1.09}
\begin{tabular*}{\linewidth}{@{\extracolsep{\fill}}lrrrrrrr@{}}
\toprule
Task & Bg & Light & Noise & Camera & Text & Arm & Layout\\\midrule
Alphabet soup & 32/32 & 41/41 & 31/42 & 21/21 & 22/23 & 42/42 & 40/41\\
BBQ sauce & 47/47 & 49/49 & 41/41 & 47/47 & 26/26 & 38/38 & 41/44\\
Butter & 21/21 & 45/45 & 44/44 & 49/49 & 25/28 & 42/42 & 41/44\\
Chocolate pudding & 22/22 & 31/31 & 42/42 & 31/41 & 44/49 & 34/34 & 27/38\\
Cream cheese & 5/5 & 4/4 & 44/44 & 17/20 & 31/34 & 39/39 & 20/27\\
Ketchup & 11/11 & 13/13 & 36/43 & 39/47 & 37/37 & 38/38 & 24/25\\
Milk & 32/32 & 26/26 & 38/39 & 46/48 & 37/42 & 39/40 & 44/45\\
Orange juice & 40/40 & 34/34 & 41/41 & 21/26 & 39/43 & 47/47 & 48/49\\
Salad dressing & 25/25 & 32/32 & 40/42 & 47/47 & 33/36 & 40/40 & 41/42\\
Tomato sauce & 13/13 & 22/22 & 44/44 & 50/50 & 29/36 & 38/38 & 45/48\\
\bottomrule
\end{tabular*}
\end{table}

\paragraph{Which changes matter?}
Chocolate pudding accounts for 26 of 113 failures, including eleven under layout changes and ten under camera changes. Camera and layout together account for 60 failures across objects. There is one failure among the 398 starts with a changed arm pose.

\begin{table}[!htbp]\centering
\caption{\textbf{Action and timing on Object.} Each row pools the seven perturbations. Calls gives the number of attempted rewrites. Absent counts unmeasured movements. P95 is measured in seconds. Fast counts eventual wins with motion before five seconds. Steps is the median over all starts.}\label{bench71:plusObjectt}
\small\setlength{\tabcolsep}{2.8pt}\renewcommand{\arraystretch}{1.08}
\begin{tabular*}{\linewidth}{@{\extracolsep{\fill}}lrrrrrrrr@{}}
\toprule
Task & $N$ & Wins & \% & Calls & Absent & P95 & Fast & Steps\\\midrule
Alphabet soup & 242 & 229 & 94.63 & 5 & 0 & 1.239 & 225 & 155.0\\
BBQ sauce & 292 & 289 & 98.97 & 2 & 0 & 0.382 & 287 & 142.0\\
Butter & 273 & 267 & 97.80 & 4 & 2 & 0.402 & 266 & 161.0\\
Chocolate pudding & 257 & 231 & 89.88 & 6 & 0 & 1.210 & 228 & 155.0\\
Cream cheese & 173 & 160 & 92.49 & 3 & 0 & 1.237 & 160 & 160.0\\
Ketchup & 214 & 198 & 92.52 & 5 & 0 & 1.212 & 193 & 158.0\\
Milk & 272 & 262 & 96.32 & 8 & 3 & 0.709 & 259 & 145.0\\
Orange juice & 280 & 270 & 96.43 & 5 & 1 & 0.548 & 269 & 172.0\\
Salad dressing & 264 & 258 & 97.73 & 7 & 0 & 1.199 & 254 & 160.0\\
Tomato sauce & 251 & 241 & 96.02 & 8 & 0 & 1.268 & 240 & 150.0\\
\bottomrule
\end{tabular*}
\end{table}

\paragraph{Timing and execution.}
All 53 rewrite requests on Object are language changes. Six have no recorded motion. Among the remaining 47 requests, 24 succeed. Their contribution disappears under the five-second motion deadline even though the overall motion P95 for Object is below a second.

\subsection{Goal. Changing a placement or a fixture}\label{bench71:plusGoal}

The same task can combine an object decision and a spatial constraint. Goal also includes opening a drawer, pushing a plate and turning on the stove. The mixed tasks make it useful to separate physical layout changes from changes in wording.

\begin{table}[!htbp]\centering
\caption{\textbf{Goal successes / variants.} Bg denotes background. Arm changes the initial robot pose. Layout rearranges the scene. Every entry uses the same native step limit within the suite.}\label{bench71:plusGoalw}
\small\setlength{\tabcolsep}{1.8pt}\renewcommand{\arraystretch}{1.09}
\begin{tabular*}{\linewidth}{@{\extracolsep{\fill}}lrrrrrrr@{}}
\toprule
Task & Bg & Light & Noise & Camera & Text & Arm & Layout\\\midrule
Open middle drawer & 30/30 & 42/42 & 42/42 & 21/21 & 40/46 & 43/43 & 40/44\\
Open drawer, insert bowl & 45/45 & 41/50 & 39/41 & 48/48 & 48/50 & 45/45 & 27/45\\
Push plate in front of stove & 27/27 & 36/36 & 31/33 & 40/49 & 30/39 & 22/40 & 29/46\\
Bowl on plate & 30/30 & 26/26 & 32/32 & 28/31 & 34/35 & 37/37 & 28/44\\
Bowl on stove & 6/6 & 4/4 & 29/29 & 30/32 & 17/19 & 38/38 & 13/28\\
Bowl on cabinet & 13/13 & 13/13 & 46/46 & 50/50 & 43/44 & 43/43 & 17/34\\
Cream cheese in bowl & 32/32 & 25/25 & 47/47 & 48/49 & 48/48 & 47/47 & 25/43\\
Wine bottle on rack & 46/46 & 34/34 & 42/42 & 39/42 & 50/50 & 39/39 & 47/49\\
Wine bottle on cabinet & 41/41 & 28/28 & 38/38 & 40/40 & 37/39 & 40/40 & 43/44\\
Turn on stove & 11/11 & 21/21 & 25/29 & 46/46 & 40/40 & 37/37 & 48/48\\
\bottomrule
\end{tabular*}
\end{table}

\paragraph{Which changes matter?}
Layout accounts for 108 of 184 failures. Placing a bowl on the stove succeeds on 13 of 28 layout changes. Putting cream cheese in a bowl and opening a drawer to insert a bowl each lose 18 starts in that column. All 425 layout starts have a measured movement.

\begin{table}[!htbp]\centering
\caption{\textbf{Action and timing on Goal.} Each row pools the seven perturbations. Calls gives the number of attempted rewrites. Absent counts unmeasured movements. P95 is measured in seconds. Fast counts eventual wins with motion before five seconds. Steps is the median over all starts.}\label{bench71:plusGoalt}
\small\setlength{\tabcolsep}{2.8pt}\renewcommand{\arraystretch}{1.08}
\begin{tabular*}{\linewidth}{@{\extracolsep{\fill}}lrrrrrrrr@{}}
\toprule
Task & $N$ & Wins & \% & Calls & Absent & P95 & Fast & Steps\\\midrule
Open middle drawer & 268 & 258 & 96.27 & 6 & 0 & 1.253 & 258 & 94.0\\
Open drawer, insert bowl & 324 & 293 & 90.43 & 2 & 0 & 0.570 & 293 & 237.0\\
Push plate in front of stove & 270 & 215 & 79.63 & 25 & 3 & 6.198 & 210 & 197.0\\
Bowl on plate & 235 & 215 & 91.49 & 7 & 0 & 1.280 & 213 & 86.0\\
Bowl on stove & 156 & 137 & 87.82 & 5 & 0 & 1.522 & 133 & 83.0\\
Bowl on cabinet & 243 & 225 & 92.59 & 7 & 0 & 1.275 & 218 & 123.0\\
Cream cheese in bowl & 291 & 272 & 93.47 & 11 & 0 & 1.318 & 263 & 86.0\\
Wine bottle on rack & 302 & 297 & 98.34 & 10 & 0 & 1.279 & 291 & 110.0\\
Wine bottle on cabinet & 270 & 267 & 98.89 & 1 & 0 & 0.424 & 266 & 139.0\\
Turn on stove & 232 & 228 & 98.28 & 6 & 0 & 1.562 & 223 & 79.0\\
\bottomrule
\end{tabular*}
\end{table}

\paragraph{Timing and execution.}
Of 80 rewrite requests, 57 are language variants, 15 are camera variants and eight are layout variants. The two requests with motion before five seconds both come from the language column of this suite. One succeeds. The difference between the unconditioned and timely win counts is 39.

\subsection{Long. Coordinating several objects}\label{bench71:plusLong}

Long contains cabinet, stove, living room and study tasks. The text labels identify their intended outcomes. In particular the first stove task requires switching on the stove and placing one pot. The fourth row involves two pots.

\begin{table}[!htbp]\centering
\caption{\textbf{Long successes / variants.} Bg denotes background. Arm changes the initial robot pose. Layout rearranges the scene. Every entry uses the same native step limit within the suite.}\label{bench71:plusLongw}
\small\setlength{\tabcolsep}{1.8pt}\renewcommand{\arraystretch}{1.09}
\begin{tabular*}{\linewidth}{@{\extracolsep{\fill}}lrrrrrrr@{}}
\toprule
Task & Bg & Light & Noise & Camera & Text & Arm & Layout\\\midrule
Light stove, place moka pot & 33/33 & 42/42 & 38/48 & 47/47 & 31/41 & 44/44 & 24/26\\
Put bowl away, close drawer & 45/45 & 49/49 & 48/48 & 20/48 & 46/47 & 44/44 & 23/23\\
Mug in microwave, close it & 28/28 & 38/38 & 47/49 & 34/40 & 32/42 & 38/42 & 36/39\\
Two pots on stove & 31/31 & 24/24 & 46/46 & 34/43 & 30/30 & 33/34 & 22/25\\
Soup and cheese in basket & 8/8 & 4/4 & 39/39 & 50/50 & 35/41 & 39/39 & 12/13\\
Soup and sauce in basket & 13/13 & 13/13 & 46/46 & 20/20 & 36/45 & 33/41 & 34/34\\
Cheese and butter in basket & 35/35 & 18/18 & 35/35 & 19/32 & 19/21 & 35/35 & 33/34\\
Two mugs on separate plates & 44/44 & 33/33 & 48/48 & 14/47 & 35/42 & 29/38 & 35/35\\
Mug on plate, pudding beside & 39/39 & 28/31 & 44/44 & 42/46 & 37/46 & 42/42 & 15/35\\
Book in rear caddy slot & 13/13 & 22/22 & 46/46 & 31/46 & 26/28 & 34/34 & 41/48\\
\bottomrule
\end{tabular*}
\end{table}

\paragraph{Which changes matter?}
The controller solves 311 of 419 camera starts. Placing the two mugs on separate plates accounts for 33 of the 108 camera failures. Closing the drawer after putting away the bowl accounts for another 28. In the layout column, the largest loss is 20 on the mug and pudding task.

\begin{table}[!htbp]\centering
\caption{\textbf{Action and timing on Long.} Each row pools the seven perturbations. Calls gives the number of attempted rewrites. Absent counts unmeasured movements. P95 is measured in seconds. Fast counts eventual wins with motion before five seconds. Steps is the median over all starts.}\label{bench71:plusLongt}
\small\setlength{\tabcolsep}{2.8pt}\renewcommand{\arraystretch}{1.08}
\begin{tabular*}{\linewidth}{@{\extracolsep{\fill}}lrrrrrrrr@{}}
\toprule
Task & $N$ & Wins & \% & Calls & Absent & P95 & Fast & Steps\\\midrule
Light stove, place moka pot & 281 & 259 & 92.17 & 3 & 0 & 0.840 & 258 & 221.0\\
Put bowl away, close drawer & 304 & 275 & 90.46 & 7 & 0 & 1.188 & 275 & 199.0\\
Mug in microwave, close it & 278 & 253 & 91.01 & 18 & 0 & 5.869 & 253 & 294.0\\
Two pots on stove & 233 & 220 & 94.42 & 16 & 0 & 5.922 & 216 & 329.0\\
Soup and cheese in basket & 194 & 187 & 96.39 & 12 & 1 & 6.044 & 180 & 303.0\\
Soup and sauce in basket & 212 & 195 & 91.98 & 16 & 0 & 5.936 & 187 & 295.0\\
Cheese and butter in basket & 210 & 194 & 92.38 & 1 & 0 & 0.528 & 193 & 286.0\\
Two mugs on separate plates & 287 & 238 & 82.93 & 23 & 0 & 7.653 & 236 & 318.0\\
Mug on plate, pudding beside & 283 & 247 & 87.28 & 9 & 0 & 1.293 & 243 & 274.0\\
Book in rear caddy slot & 237 & 213 & 89.87 & 5 & 0 & 1.202 & 213 & 115.0\\
\bottomrule
\end{tabular*}
\end{table}

\paragraph{Timing and execution.}
The effect of changing skill order concentrates on the first stove task (\cref{bench71:orderimpact}). Its overall score here is 259 of 281. We use all variants to characterize task coverage and the matched subset to study individual decisions.

\subsection{What happens after a request reaches the text model?}\label{bench71:rewrite}

A language rewrite occurs after the skill library declines a request. The 265 calls come from more than just the language variants. We cross the source of the perturbation with this controller decision. This is a selection made during execution and the following counts do not estimate the causal effect of invoking a model.

\begin{table}[!htbp]\centering
\caption{\textbf{Timing of selected requests.} Motion and Wins count measured movements and successes. Early and Fast apply the five-second first-motion deadline to these columns. The two timing columns use observed movements in seconds.}\label{bench71:textspeed}
\small\setlength{\tabcolsep}{2.8pt}\renewcommand{\arraystretch}{1.08}
\begin{tabular*}{\linewidth}{@{\extracolsep{\fill}}lrrrrrrr@{}}
\toprule
Change & Starts & Motion & Wins & Early & Fast & P50 & P95\\\midrule
Language & 189 & 179 & 94 & 2 & 1 & 6.072 & 7.691\\
Camera & 56 & 56 & 0 & 0 & 0 & 6.888 & 8.444\\
Layout & 18 & 18 & 0 & 0 & 0 & 6.352 & 7.519\\
Noise & 2 & 2 & 0 & 0 & 0 & 7.007 & 7.947\\
\midrule
All rewrites & 265 & 255 & 94 & 2 & 1 & 6.199 & 7.998\\
No rewrite & 9,765 & 9,765 & 9,352 & 9,765 & 9,352 & 0.164 & 0.669\\
\bottomrule
\end{tabular*}
\end{table}

\paragraph{Where does a second interpretation work?}
The model receives text alone. In the 189 language variants that reach it, 94 ultimately succeed. In the remaining 76 calls the instruction has its usual wording and another part of the input has changed. All 76 move but none succeeds. There are also 1,348 language variants that the controller handles without invoking the model. They contribute 1,311 wins.

\begin{table}[!htbp]\centering
\caption{\textbf{Rewriting paraphrases.} Calls covers all invocations and Other counts those outside the language perturbation. For changed language we give separate counts for requests sent to the model and those handled without it.}\label{bench71:textroute}
\small\setlength{\tabcolsep}{2.8pt}\renewcommand{\arraystretch}{1.08}
\begin{tabular*}{\linewidth}{@{\extracolsep{\fill}}lrrrrrrr@{}}
\toprule
Suite & Calls & Other & Rewritten & Moved & Won & No rewrite & Won\\\midrule
Spatial & 22 & 3 & 19 & 19 & 3 & 371 & 365\\
Object & 53 & 0 & 53 & 47 & 24 & 301 & 299\\
Goal & 80 & 23 & 57 & 54 & 40 & 353 & 347\\
Long & 110 & 50 & 60 & 59 & 27 & 323 & 300\\
\bottomrule
\end{tabular*}
\end{table}

\paragraph{Why the tail matters.}
The 9,765 starts without a rewrite all move before five seconds. Of the 265 remaining starts, 253 move late and ten lack a measured motion. Only two move in time. A five-second service target evaluated over all starts can hide this tail. Reporting counts conditional on the actual path reveals the delay without attributing every second of it to inference.

\paragraph{An upper bound.}
Eliminating every delay on the 93 late successes could at most raise the timely win fraction by $93/10{,}030$, or 0.93 points, at unchanged outcomes. The 76 unsuccessful rewrites on other perturbations require a change in the selected action or its execution to improve native success.

\subsection{Changing the order of the same skills}\label{bench71:orderimpact}

For each of the 3,612 matched variants, we check the settled-state digest and the image digest across the three executions of \cref{app:ablate71}. Both match on every triple. The variants represent 1,069 distinct state digests and 2,934 distinct image digests. Repeated states with different imagery or commands remain separate requests. We group related requests by base task when estimating uncertainty.

\begin{table}[!htbp]\centering
\caption{\textbf{Success counts on matched starts.} D denotes Default, E denotes Early and R denotes Relaxed. D only and E only compare order at fixed checks. E only and R only compare the checks at fixed order. These two comparisons can involve the same starts.}\label{bench71:switch}
\small\setlength{\tabcolsep}{2.8pt}\renewcommand{\arraystretch}{1.08}
\begin{tabular*}{\linewidth}{@{\extracolsep{\fill}}lrrrrrrrr@{}}
\toprule
Group & $N$ & D & E & R & D$\setminus$E & E$\setminus$D & E$\setminus$R & R$\setminus$E\\\midrule
Spatial & 910 & 900 & 893 & 877 & 8 & 1 & 17 & 1\\
Object & 903 & 867 & 873 & 868 & 6 & 12 & 9 & 4\\
Goal & 901 & 838 & 841 & 840 & 6 & 9 & 3 & 2\\
Long & 898 & 818 & 720 & 715 & 101 & 3 & 6 & 1\\
\midrule
Background & 517 & 517 & 504 & 504 & 13 & 0 & 0 & 0\\
Light & 516 & 511 & 496 & 496 & 19 & 4 & 0 & 0\\
Noise & 515 & 500 & 500 & 501 & 8 & 8 & 0 & 1\\
Camera & 516 & 466 & 449 & 434 & 25 & 8 & 19 & 4\\
Language & 516 & 484 & 469 & 466 & 15 & 0 & 3 & 0\\
Arm pose & 517 & 500 & 482 & 482 & 18 & 0 & 0 & 0\\
Layout & 515 & 445 & 427 & 417 & 23 & 5 & 13 & 3\\
\midrule
Total & 3612 & 3423 & 3327 & 3300 & 121 & 25 & 35 & 8\\
\bottomrule
\end{tabular*}
\end{table}

\paragraph{One task dominates the effect of order.}
On the 103 starts that ask the robot to turn on the stove and put a moka pot on it, Default solves 95 and Early solves one. Default's one shared win and 94 exclusive wins account for almost the entire difference. Across the remaining 3,509 starts, Default wins 27 alone and Early wins 25 alone. This concentration explains why the task bootstrap interval for their difference includes zero.

\paragraph{The decision to pass has a different pattern.}
Holding order fixed, switching from Early to Relaxed changes 43 outcomes across multiple tasks. Among the 35 lost successes, 19 involve a displaced camera and 13 involve a changed layout. Of the eight gains, four occur with camera changes and three with layout changes. The last gain involves noise.

\paragraph{Separating the two questions.}
The order comparison determines which skill sees the request first. The acceptance comparison determines whether the skill yields when the observation fails its checks. Both are measured in the same task distribution. The two effects need not track one another, even within a suite.

\subsection{Separating a changed plan from a changed outcome}\label{bench71:choices}

The frozen first-frame replay records a digest of the planned motion list. We remove the observation count from this list before hashing. The simulator separately records all seven action coordinates and the three end-effector position coordinates at each step. These digests allow two ongoing executions to agree on an initial plan yet differ in their subsequent commands.

\begin{table}[!htbp]\centering
\caption{\textbf{Preview versus execution.} Cmd and Trace count identical command sequences and identical command-position streams. Both, First, Second and Neither partition native outcomes. The row order determines the first and second conditions. D, E and R are as in \cref{bench71:switch}.}\label{bench71:hash}
\small\setlength{\tabcolsep}{2.8pt}\renewcommand{\arraystretch}{1.08}
\begin{tabular*}{\linewidth}{@{\extracolsep{\fill}}llrrrrrrr@{}}
\toprule
Pair & Preview & Starts & Cmd & Trace & Both & First & Second & Neither\\\midrule
D, E & Same & 708 & 668 & 668 & 606 & 0 & 0 & 102\\
D, E & Different & 2,904 & 4 & 4 & 2,696 & 121 & 25 & 62\\
E, R & Same & 3,509 & 3,470 & 3,470 & 3,275 & 0 & 0 & 234\\
E, R & Different & 103 & 1 & 1 & 17 & 35 & 8 & 43\\
\bottomrule
\end{tabular*}
\end{table}

\paragraph{Identical preview.}
All 3,509 Early and Relaxed pairs with the same preview have identical outcomes. Among them, 3,470 also have identical streams. All 39 differences arise among the 48 pairs that call the language model. A call can change how many control ticks the robot waits. The remaining 3,461 pairs give a direct check on execution when no call occurs.

\begin{table}[!htbp]\centering
\caption{\textbf{Does a task command follow?} The first two columns indicate whether the controller issues a task command under Early (E) and Relaxed (R) on the 103 starts with different previews. Camera clearance alone is excluded.}\label{bench71:taskactions}
\small\setlength{\tabcolsep}{2.8pt}\renewcommand{\arraystretch}{1.08}
\begin{tabular*}{\linewidth}{@{\extracolsep{\fill}}llrrrrr@{}}
\toprule
E command & R command & Starts & Both & E only & R only & Neither\\\midrule
No & No & 2 & 0 & 0 & 0 & 2\\
No & Yes & 34 & 0 & 0 & 5 & 29\\
Yes & No & 0 & 0 & 0 & 0 & 0\\
Yes & Yes & 67 & 17 & 35 & 3 & 12\\
\bottomrule
\end{tabular*}
\end{table}

\paragraph{Two kinds of disagreement.}
Of the 34 starts that gain a task command under Relaxed, five succeed. On 67 starts both conditions issue a task command. Early wins 35 of these alone while Relaxed wins three alone. This yields a total change of $5+3-35=-27$. The loss comes from replacing actions that could already be executed. A policy that acts more often can still finish fewer tasks.

\subsection{Which acceptance check changes the action?}\label{bench71:sparse}

The Relaxed condition bundles several ways to proceed. To separate them, we also test the effect of accepting an ambiguous first choice without adding an out-of-range component. The detector can still decline if there is no matched candidate. We call this condition \emph{First}. We test First in both skill orders and Relaxed in the default order. All three share the same visual input, simulator state and action limit with their references.

\begin{table}[!htbp]\centering
\caption{\textbf{Three targeted controls, executed samples only.} The reference uses the indicated order and retains all checks. Diff. runs include all requests whose planned motion differs. Check uses a common sample of 500 other starts. Trace counts exact matches in positions and commands. Each row lists outcomes on the two executions.}\label{bench71:sparsecheck}
\small\setlength{\tabcolsep}{2.8pt}\renewcommand{\arraystretch}{1.08}
\begin{tabular*}{\linewidth}{@{\extracolsep{\fill}}llrrrrrr@{}}
\toprule
Condition & Set & $N$ & Both & Ref. only & Test only & Neither & Trace\\\midrule
Default + First & Diff. & 3 & 0 & 0 & 1 & 2 & 0\\
 & Check & 500 & 478 & 0 & 0 & 22 & 496\\
Default + Relaxed & Diff. & 57 & 1 & 19 & 5 & 32 & 0\\
 & Check & 500 & 478 & 0 & 0 & 22 & 496\\
Early + First & Diff. & 18 & 6 & 7 & 2 & 3 & 0\\
 & Check & 500 & 465 & 0 & 0 & 35 & 497\\
\bottomrule
\end{tabular*}
\end{table}

\paragraph{Sampling and stopping.}
Before executing the controls, we took the union of requests with a preview change in any of the three comparisons. It contains 72 starts. We sampled the same 500 controls without replacement from outside this union, with seed 20261225. The rule required completing an arm if a checked outcome differed without a model call. No outcome differed in any check. The table reports 1,578 measured control executions and leaves all other starts unfilled.

\paragraph{What can these checks separate?}
At default priority, First changes just three previews and gains one success. Relaxing the geometric match as well changes 57 previews, gains five and loses 19. With early priority, First changes 18 previews, gains two and loses seven. Thus the 27 net losses under early priority with the full relaxation cannot be attributed to the removal of an ambiguity check alone.

\paragraph{A closer look at the 103 differences.}
The execution log records a nearest-component fallback in 91 cases. Early wins 32 of these alone and Relaxed wins six alone. Nine use the first bowl in the ordered list. Three of these lose success and none gains it. Two override only a veto, and both gain success. One of the 91 nearest-component cases also overrides a veto. Both rules fail there. The remaining case has no recorded override and both executions succeed. These counts describe the executed decisions. They do not randomize the type of fallback.

\paragraph{Three meanings of a match.}
The state and initial image agree within every measured pair. A shared preview tests whether the same action is planned. An identical trace further requires agreement through execution. Five of the 500 checked starts request a rewrite in each condition. The outcome check uses the native flag even when the traces differ.

\section{RoboTwin 2.0 on randomized starts}\label{bench71:twin}

RoboTwin combines different task skills, step limits and admissible random seeds. Each row below contains five public starts. We sort by the actual seed within task. This record covers the development subset of \cref{app:twin61}. A repeated seed number across tasks does not denote a shared scene.

\begin{table}[!htbp]\centering
\caption{\textbf{RoboTwin, tasks 1--25 in alphabetical order.} Limit is in control steps. W is a win and F a failure with timely motion. Lowercase indicates motion at or after five seconds. N indicates no measured movement and I an interruption. Fast counts wins beginning in time. P50 and Max use measured motion times in seconds. Steps is the largest native step count.}\label{bench71:twin0}
\small\setlength{\tabcolsep}{2.8pt}\renewcommand{\arraystretch}{1.12}
\begin{tabular*}{\linewidth}{@{\extracolsep{\fill}}lrcrrrrrr@{}}
\toprule
Task & Limit & Result & Wins & Move & Fast & P50 & Max & Steps\\\midrule
Adjust bottle & 400 & \texttt{WWWWW} & 5 & 5 & 5 & 0.394 & 0.396 & 11\\
Beat block hammer & 400 & \texttt{WWFFW} & 3 & 5 & 3 & 0.498 & 2.593 & 400\\
Blocks ranking rgb & 1200 & \texttt{WWWWW} & 5 & 5 & 5 & 0.291 & 0.374 & 51\\
Blocks ranking size & 1200 & \texttt{WWWWW} & 5 & 5 & 5 & 0.271 & 0.304 & 43\\
Click alarmclock & 400 & \texttt{WWWWF} & 4 & 5 & 4 & 0.208 & 0.253 & 14\\
Click bell & 400 & \texttt{WWWWW} & 5 & 5 & 5 & 0.202 & 0.248 & 5\\
Dump bin bigbin & 600 & \texttt{WWWWF} & 4 & 5 & 4 & 1.070 & 1.686 & 31\\
Grab roller & 400 & \texttt{WWWWW} & 5 & 5 & 5 & 2.718 & 3.384 & 13\\
Handover block & 800 & \texttt{WWWFF} & 3 & 5 & 3 & 3.630 & 3.937 & 49\\
Handover mic & 600 & \texttt{WWWWW} & 5 & 5 & 5 & 3.588 & 4.221 & 48\\
Hanging mug & 900 & \texttt{FWFFW} & 2 & 5 & 2 & 2.625 & 3.244 & 48\\
Lift pot & 400 & \texttt{WWWWN} & 4 & 4 & 4 & 2.675 & 3.776 & 11\\
Move can pot & 400 & \texttt{WWWWW} & 5 & 5 & 5 & 0.454 & 1.149 & 12\\
Move pillbottle pad & 400 & \texttt{WWWNW} & 4 & 4 & 4 & 3.237 & 3.942 & 11\\
Move playingcard away & 400 & \texttt{wWWFI} & 3 & 4 & 2 & 3.463 & 5.196 & 13\\
Move stapler pad & 400 & \texttt{WWWWW} & 5 & 5 & 5 & 0.214 & 0.347 & 16\\
Open laptop & 700 & \texttt{WWWWW} & 5 & 5 & 5 & 1.826 & 3.720 & 14\\
Open microwave & 1500 & \texttt{WWWWW} & 5 & 5 & 5 & 2.709 & 3.543 & 17\\
Pick diverse bottles & 400 & \texttt{FNWWW} & 3 & 4 & 3 & 1.111 & 2.744 & 35\\
Pick dual bottles & 400 & \texttt{WWWWF} & 4 & 5 & 4 & 1.152 & 4.212 & 34\\
Place a2b left & 400 & \texttt{WWWNN} & 3 & 3 & 3 & 4.145 & 4.478 & 11\\
Place a2b right & 400 & \texttt{FWNNN} & 1 & 2 & 1 & 3.493 & 4.038 & 11\\
Place bread basket & 700 & \texttt{WFWWW} & 4 & 5 & 4 & 3.292 & 4.196 & 30\\
Place bread skillet & 500 & \texttt{WWWFW} & 4 & 5 & 4 & 2.890 & 3.696 & 26\\
Place burger fries & 500 & \texttt{wwFWW} & 4 & 5 & 2 & 5.000 & 5.374 & 14\\
\bottomrule
\end{tabular*}
\end{table}

\paragraph{The three slow movements.}
Moving the playing card away on seed 100000 succeeds after a first movement at 5.196\,s. Placing the burger and fries on seeds 100000 and 100001 succeeds with times of 5.168 and 5.374\,s. These starts account for the difference between 188 native wins and 185 wins that start within five seconds.

\paragraph{Incomplete execution.}
The playing-card task also has an interruption at seed 100004. The second interruption occurs on stacking two blocks at seed 100000. Each stays in its original slot and each contributes zero to the success count. We do not assign either a step count or a first-motion time.

\subsection{Placement, rotation and tool use}\label{bench71:twinb}

The remaining 25 tasks span placement, shaking and stacking. In this half the hand moves on 113 of 125 starts. All 113 measured motions meet the five-second threshold. Eighty-eight of these starts succeed. The records distinguish failure after motion from absence of motion.

\begin{table}[!htbp]\centering
\caption{\textbf{RoboTwin, tasks 26--50 in alphabetical order.} Limit is in control steps. W is a win and F a failure with timely motion. Lowercase indicates motion at or after five seconds. N indicates no measured movement and I an interruption. Fast counts wins beginning in time. P50 and Max use measured motion times in seconds. Steps is the largest native step count.}\label{bench71:twin1}
\small\setlength{\tabcolsep}{2.8pt}\renewcommand{\arraystretch}{1.12}
\begin{tabular*}{\linewidth}{@{\extracolsep{\fill}}lrcrrrrrr@{}}
\toprule
Task & Limit & Result & Wins & Move & Fast & P50 & Max & Steps\\\midrule
Place can basket & 700 & \texttt{WWWWF} & 4 & 5 & 4 & 0.244 & 0.336 & 38\\
Place cans plasticbox & 800 & \texttt{WWWWW} & 5 & 5 & 5 & 3.400 & 3.860 & 28\\
Place container plate & 400 & \texttt{WWWWW} & 5 & 5 & 5 & 0.250 & 0.399 & 16\\
Place dual shoes & 600 & \texttt{FFFFF} & 0 & 5 & 0 & 0.630 & 1.645 & 69\\
Place empty cup & 500 & \texttt{WWWWW} & 5 & 5 & 5 & 0.227 & 0.251 & 12\\
Place fan & 400 & \texttt{WWWWW} & 5 & 5 & 5 & 0.563 & 0.605 & 18\\
Place mouse pad & 400 & \texttt{WWWFW} & 4 & 5 & 4 & 2.831 & 3.489 & 12\\
Place object basket & 700 & \texttt{WWFFW} & 3 & 5 & 3 & 2.879 & 3.690 & 41\\
Place object scale & 400 & \texttt{WWFWF} & 3 & 5 & 3 & 0.211 & 0.231 & 37\\
Place object stand & 400 & \texttt{WWWWW} & 5 & 5 & 5 & 0.205 & 3.278 & 16\\
Place phone stand & 400 & \texttt{WWWFF} & 3 & 5 & 3 & 0.200 & 0.216 & 48\\
Place shoe & 500 & \texttt{FWWWW} & 4 & 5 & 4 & 0.228 & 0.425 & 30\\
Press stapler & 400 & \texttt{WWWWW} & 5 & 5 & 5 & 0.228 & 0.265 & 19\\
Put bottles dustbin & 1700 & \texttt{WWWWW} & 5 & 5 & 5 & 0.508 & 0.659 & 79\\
Put object cabinet & 700 & \texttt{WWWWW} & 5 & 5 & 5 & 3.000 & 4.346 & 34\\
Rotate qrcode & 400 & \texttt{FWFFF} & 1 & 5 & 1 & 2.072 & 2.564 & 26\\
Scan object & 500 & \texttt{WWWWW} & 5 & 5 & 5 & 0.402 & 3.360 & 35\\
Shake bottle & 700 & \texttt{WNNNN} & 1 & 1 & 1 & 3.319 & 3.319 & 7\\
Shake bottle horizontally & 700 & \texttt{WNNNN} & 1 & 1 & 1 & 3.517 & 3.517 & 7\\
Stack blocks three & 1200 & \texttt{WWWWW} & 5 & 5 & 5 & 0.332 & 0.374 & 95\\
Stack blocks two & 800 & \texttt{IWWWW} & 4 & 4 & 4 & 0.201 & 0.381 & 30\\
Stack bowls three & 1200 & \texttt{FFFWW} & 2 & 5 & 2 & 0.541 & 0.686 & 33\\
Stack bowls two & 900 & \texttt{WWWWW} & 5 & 5 & 5 & 0.476 & 0.590 & 15\\
Stamp seal & 400 & \texttt{NNWWW} & 3 & 3 & 3 & 1.764 & 1.779 & 10\\
Turn switch & 400 & \texttt{FFFFN} & 0 & 4 & 0 & 0.213 & 0.219 & 22\\
\bottomrule
\end{tabular*}
\end{table}

\paragraph{Two ways to get one win.}
Both shaking tasks give a single motion and that motion succeeds. Rotating the QR code also gives one win, but the controller moves on all five starts. For the two tasks with no wins, placing both shoes has five movements while turning the switch has four. A skill that merely enables one more motion cannot address the nine failures with motion on these two tasks.

\paragraph{How to use the results.}
We report the five outcomes because one start changes an individual task rate by twenty points. They describe behavior on these scenes. Estimating performance over the official 100 starts per task would require the corresponding evaluation.

\subsection{How many tasks reach the action stage?}\label{bench71:twinlimits}

Every task produces at least one movement. Thirty-nine produce all five. The two interrupted starts and the nineteen starts refused before motion account for all missing movements. There are 41 failures after motion. Only one reaches its control-step limit.

\begin{table}[!htbp]\centering
\caption{\textbf{Coverage grouped by observed success count.} The first column counts wins per task. Cut, No M, Failed and Wins partition all starts into interruption, no motion with verdict, failure with motion and success. Fast is a subset of Wins.}\label{bench71:twincoverage}
\small\setlength{\tabcolsep}{2.8pt}\renewcommand{\arraystretch}{1.08}
\begin{tabular*}{\linewidth}{@{\extracolsep{\fill}}lrrrrrrr@{}}
\toprule
Wins per task & Tasks & Starts & Cut & No M & Failed & Wins & Fast\\\midrule
0 & 2 & 10 & 0 & 1 & 9 & 0 & 0\\
1 & 4 & 20 & 0 & 11 & 5 & 4 & 4\\
2 & 2 & 10 & 0 & 0 & 6 & 4 & 4\\
3 & 9 & 45 & 1 & 5 & 12 & 27 & 26\\
4 & 12 & 60 & 1 & 2 & 9 & 48 & 46\\
5 & 21 & 105 & 0 & 0 & 0 & 105 & 105\\
\midrule
All & 50 & 250 & 2 & 19 & 41 & 188 & 185\\
\bottomrule
\end{tabular*}
\end{table}

\begin{table}[!htbp]\centering
\caption{\textbf{Action limits across RoboTwin tasks.} Budget is the task limit. Starts includes interruptions. Steps includes native executions only. A limit hit uses the full episode budget. Every limit hit was a failure.}\label{bench71:twinlimit}
\small\setlength{\tabcolsep}{2.8pt}\renewcommand{\arraystretch}{1.08}
\begin{tabular*}{\linewidth}{@{\extracolsep{\fill}}lrrrrrrrr@{}}
\toprule
Budget & Tasks & Starts & Move & Wins & Fast & Med. steps & Max steps & Hits\\\midrule
400 & 24 & 120 & 108 & 88 & 87 & 11.0 & 400 & 1\\
500 & 5 & 25 & 25 & 22 & 20 & 14.0 & 35 & 0\\
600 & 3 & 15 & 15 & 9 & 9 & 30.0 & 69 & 0\\
700 & 7 & 35 & 27 & 23 & 23 & 28.0 & 41 & 0\\
800 & 3 & 15 & 14 & 12 & 12 & 28.0 & 49 & 0\\
900 & 2 & 10 & 10 & 7 & 7 & 27.0 & 48 & 0\\
1200 & 4 & 20 & 20 & 17 & 17 & 42.0 & 95 & 0\\
1500 & 1 & 5 & 5 & 5 & 5 & 15.0 & 17 & 0\\
1700 & 1 & 5 & 5 & 5 & 5 & 70.0 & 79 & 0\\
\bottomrule
\end{tabular*}
\end{table}

\paragraph{Execution horizon.}
Beat block with a hammer accounts for the sole limit hit. On the other 40 failures with movement, the controller stops below its allotted steps. In this evaluation early stopping and route coverage are more frequent endpoints than budget exhaustion. The program can also search a list of positions within an episode, as specified in \cref{app:twin61}.

\paragraph{Margins on these starts.}
The two missing verdicts introduce a range of two wins if both interrupted executions were allowed arbitrary outcomes, from 188 to 190 in 250. This range concerns missing data alone. It does not measure uncertainty on new scenes.

\section{RoboCasa365 at the task and execution levels}\label{bench71:casa}

Target50 contains 18 atomic and 32 composite tasks. We separate these groups throughout. Each row represents five starts. A task without a route still occupies all five slots. \Cref{tab:seven71} reports the atomic rate. \Cref{tab:casatask63} also covers the composite tasks.

\begin{table}[!htbp]\centering
\caption{\textbf{Atomic tasks, 62 wins in 90 starts.} W and F denote a win or failure with motion before five seconds. Lowercase indicates later motion. D marks a declined route and N another start with no measured motion. Fast counts timely wins. Views counts camera reads, P50 and Max use motion times in seconds, and Steps is the maximum number of control steps.}\label{bench71:atom}
\small\setlength{\tabcolsep}{2.1pt}\renewcommand{\arraystretch}{1.13}
\begin{tabular*}{\linewidth}{@{\extracolsep{\fill}}lrcrrrrrr@{}}
\toprule
Task & Limit & Result & Wins & Fast & Views & P50 & Max & Steps\\\midrule
Close Blender Lid & 900 & \texttt{DDDDD} & 0 & 0 & 5 & -- & -- & 0\\
Close Fridge & 900 & \texttt{WWWWW} & 5 & 5 & 5 & 0.421 & 0.434 & 352\\
Close Toaster Oven Door & 450 & \texttt{Wwwww} & 5 & 1 & 41 & 8.650 & 16.333 & 272\\
Coffee Setup Mug & 600 & \texttt{wwwwf} & 4 & 0 & 5 & 54.645 & 56.970 & 304\\
Navigate Kitchen & 450 & \texttt{WFWWF} & 3 & 3 & 142 & 0.597 & 0.663 & 450\\
Open Cabinet & 1050 & \texttt{WWFWW} & 4 & 4 & 52 & 0.491 & 0.550 & 918\\
Open Drawer & 750 & \texttt{WWWWW} & 5 & 5 & 21 & 0.727 & 1.058 & 157\\
Open Stand Mixer Head & 450 & \texttt{FWWWW} & 4 & 4 & 14 & 0.376 & 0.419 & 441\\
Pick Place Counter To Cabinet & 750 & \texttt{WfFfF} & 1 & 1 & 94 & 4.200 & 23.512 & 664\\
Pick Place Counter To Stove & 600 & \texttt{WwWfW} & 4 & 3 & 62 & 2.460 & 5.861 & 600\\
Pick Place Drawer To Counter & 750 & \texttt{wFFFf} & 1 & 0 & 120 & 4.011 & 66.038 & 750\\
Pick Place Sink To Counter & 900 & \texttt{WWWwW} & 5 & 4 & 61 & 2.558 & 9.388 & 647\\
Pick Place Toaster To Counter & 600 & \texttt{Wwffw} & 3 & 1 & 58 & 10.866 & 47.228 & 600\\
Slide Dishwasher Rack & 450 & \texttt{WFFFW} & 2 & 2 & 23 & 0.432 & 0.511 & 395\\
Turn Off Stove & 750 & \texttt{WFWWW} & 4 & 4 & 34 & 2.184 & 2.759 & 750\\
Turn On Electric Kettle & 450 & \texttt{fwwwf} & 3 & 0 & 21 & 8.626 & 10.121 & 77\\
Turn On Microwave & 450 & \texttt{WWWWW} & 5 & 5 & 15 & 0.406 & 0.416 & 147\\
Turn On Sink Faucet & 600 & \texttt{WWWFW} & 4 & 4 & 33 & 0.390 & 0.464 & 396\\
\bottomrule
\end{tabular*}
\end{table}

\paragraph{Scheduled layouts.}
Results follow increasing seed number within each task. Coffee Setup Mug uses seeds 1, 2, 3, 5 and 6. Every other task uses 1 through 5. The five coffee starts take between 53.86 and 56.98 seconds to make the first movement and account for four of the 16 late atomic wins. Closing the toaster oven door contributes another four.

\paragraph{Does the controller start?}
Close Blender Lid accounts for all five atomic starts with a declined route. The program moves on all starts in the other 17 tasks. Of these, five tasks succeed five times each. Retrieving an item from the drawer and placing one in the cabinet each succeed once. Across all atomic tasks the difference between the motion count and the success count is 23.

\paragraph{Reading the maximum.}
The maximum in each five-start row equals the nearest-rank P95 over measured motions in that row. The atomic P95 pools 85 measured times and uses rank 81. An average of per-task maxima would weight the data differently.

\subsection{Composite tasks with and without programs}\label{bench71:composite}

Twelve tasks have a program. Twenty have none. AirDive solves 20 of 160 starts across all 32 tasks. A second denominator of 60 is useful only for asking what the programs themselves accomplish. The 100 starts without code contribute zero to the composite score.

\begin{table}[!htbp]\centering
\caption{\textbf{The 12 composite tasks with an applicable program.} W and F denote a win or failure with motion before five seconds. Lowercase indicates later motion. D marks a declined route and N another start with no measured motion. Fast counts timely wins. Views counts camera reads, P50 and Max use motion times in seconds, and Steps is the maximum number of control steps.}\label{bench71:comp}
\small\setlength{\tabcolsep}{2.1pt}\renewcommand{\arraystretch}{1.13}
\begin{tabular*}{\linewidth}{@{\extracolsep{\fill}}lrcrrrrrr@{}}
\toprule
Task & Limit & Result & Wins & Fast & Views & P50 & Max & Steps\\\midrule
Bread Selection & 1950 & \texttt{Fffff} & 0 & 0 & 151 & 15.126 & 60.923 & 1127\\
Categorize Condiments & 1650 & \texttt{wfwwF} & 3 & 0 & 139 & 13.865 & 30.457 & 1464\\
Cutting Tool Selection & 1200 & \texttt{wWWWF} & 4 & 3 & 86 & 1.573 & 29.053 & 719\\
Kettle Boiling & 1500 & \texttt{FFFFW} & 1 & 1 & 160 & 0.554 & 0.607 & 1500\\
Pan Transfer & 1800 & \texttt{FFWWW} & 3 & 3 & 48 & 0.566 & 0.590 & 569\\
Pre Soak Pan & 2400 & \texttt{WFFFW} & 2 & 2 & 106 & 0.626 & 0.731 & 1123\\
Prepare Coffee & 1800 & \texttt{FFFFF} & 0 & 0 & 61 & 0.649 & 0.680 & 686\\
Rinse Sink Basin & 1350 & \texttt{WFFFF} & 1 & 1 & 23 & 0.391 & 0.409 & 695\\
Scrub Cutting Board & 1200 & \texttt{NWWWW} & 4 & 4 & 7 & 0.478 & 1.602 & 386\\
Set Up Cutting Station & 2400 & \texttt{fFFFF} & 0 & 0 & 249 & 1.006 & 39.554 & 2400\\
Wash Lettuce & 1650 & \texttt{WFFFF} & 1 & 1 & 99 & 0.647 & 0.717 & 898\\
Weigh Ingredients & 3000 & \texttt{WFFFF} & 1 & 1 & 74 & 2.078 & 2.141 & 951\\
\bottomrule
\end{tabular*}
\end{table}

\paragraph{An action is not guaranteed.}
The first seed of Scrub Cutting Board has a program but no control step. Its four other starts succeed. All other programmed composite starts record motion. Bread Selection, Prepare Coffee and Set Up Cutting Station give no wins in 15 attempts despite a movement on every one.

\begin{table}[!htbp]\centering
\caption{\textbf{The 20 remaining tasks.} Each has five scheduled starts, one initial camera read per start, no task command and no wins. The action limit is retained for each task.}\label{bench71:noroute}
\small\setlength{\tabcolsep}{2.8pt}\renewcommand{\arraystretch}{1.08}
\begin{tabular*}{\linewidth}{@{\extracolsep{\fill}}lrlr@{}}
\toprule
Task & Limit & Task & Limit\\\midrule
Arrange Bread Basket & 4350 & Portion Hot Dogs & 2250\\
Arrange Tea & 2250 & Recycle Bottles By Type & 2850\\
Deliver Straw & 2550 & Searing Meat & 4350\\
Garnish Pancake & 2700 & Separate Freezer Rack & 2400\\
Gather Tableware & 2250 & Stack Bowls Cabinet & 2100\\
Get Toasted Bread & 3000 & Steam In Microwave & 2100\\
Heat Kebab Sandwich & 2700 & Stir Vegetables & 2400\\
Load Dishwasher & 1800 & Store Leftovers In Bowl & 2550\\
Make Ice Lemonade & 3000 & Waffle Reheat & 4050\\
Pack Identical Lunches & 3900 & Wash Fruit Colander & 3150\\
\bottomrule
\end{tabular*}
\end{table}

\paragraph{Coverage ceiling.}
Under this fixed set of twelve programs, even perfect execution on all covered starts would yield at most $60/160=37.50\%$ on the composite portion. Holding the measured program outcomes fixed and adding programs for the other tasks is a separate intervention. Neither number estimates performance on a new kitchen.

\subsection{Where kitchen time is spent}\label{bench71:kcost}

Camera calls, measured start time and steps tell different parts of the story. We give totals by whether motion begins in time and whether the task succeeds. These partitions use realized outcomes. Longer episodes give a program more opportunities to request images.

\begin{table}[!htbp]\centering
\caption{\textbf{Computer and simulator activity.} Early uses first motion before five seconds. Views and Steps are totals. Hit counts starts reaching their action limit. Elapsed is the median reported controller time in seconds. A start can incur sensing time even if no step follows.}\label{bench71:ctime}
\small\setlength{\tabcolsep}{2.8pt}\renewcommand{\arraystretch}{1.08}
\begin{tabular*}{\linewidth}{@{\extracolsep{\fill}}llrrrrrrr@{}}
\toprule
Set & Motion & $N$ & Wins & Losses & Views & Steps & Hit & Elapsed\\\midrule
Atomic & No motion & 5 & 0 & 5 & 5 & 0 & 0 & 0.3\\
 & Early & 60 & 46 & 14 & 591 & 22,050 & 4 & 21.5\\
 & Late & 25 & 16 & 9 & 210 & 7,008 & 3 & 43.4\\
\midrule
Composite & No motion & 101 & 0 & 101 & 101 & 0 & 0 & 0.3\\
 & Early & 49 & 16 & 33 & 902 & 30,884 & 3 & 59.3\\
 & Late & 10 & 4 & 6 & 300 & 8,452 & 1 & 91.1\\
\bottomrule
\end{tabular*}
\end{table}

\paragraph{Delayed motion.}
All ten late composite movements occur after ten seconds. Of these, four are successful. Three of the ten take at least 30 seconds to begin. The largest measured delay occurs on Bread Selection. On atomic tasks, eight of 85 first motions take at least 30 seconds. Five of those eight are followed by success.

\begin{table}[!htbp]\centering
\caption{\textbf{Work by outcome.} Total steps and reported views across all starts. Per start gives mean views. Elapsed and Wall give the median reported controller and wall-clock times in seconds. These clocks measure the episode rather than its first movement.}\label{bench71:ceffort}
\small\setlength{\tabcolsep}{2.8pt}\renewcommand{\arraystretch}{1.08}
\begin{tabular*}{\linewidth}{@{\extracolsep{\fill}}lrrrrrrr@{}}
\toprule
Subset & $N$ & Wins & Steps & Views & Per start & Elapsed & Wall\\\midrule
Atomic wins & 62 & 62 & 18,301 & 412 & 6.6 & 21.4 & 43.2\\
Losses with motion & 23 & 0 & 10,757 & 389 & 16.9 & 67.1 & 86.5\\
No motion & 5 & 0 & 0 & 5 & 1.0 & 0.3 & 28.5\\
All atomic & 90 & 62 & 29,058 & 806 & 9.0 & 22.6 & 43.5\\
\midrule
Composite wins & 20 & 20 & 10,955 & 260 & 13.0 & 52.9 & 76.5\\
Losses with motion & 39 & 0 & 28,381 & 942 & 24.2 & 80.3 & 107.6\\
No motion & 101 & 0 & 0 & 101 & 1.0 & 0.3 & 23.0\\
All composite & 160 & 20 & 39,336 & 1,303 & 8.1 & 0.4 & 28.0\\
\bottomrule
\end{tabular*}
\end{table}

\paragraph{Action budgets.}
Seven atomic failures and four composite failures reach the step limit. Drawer-to-counter transfers account for three atomic limit hits and Kettle Boiling accounts for three composite hits. All other failures stop below the limit. The 100 composite starts without a route leave their entire step budget unused.

\paragraph{What these traces permit.}
The task counters identify whether action coverage, early sensing or execution length limits a given score. A different skill could change all three. Testing it would require running the controller under the same scene and action limits. We avoid treating the observed timing strata as alternative policies.

%% file: AirDive/AirDive_Coverage72.tex
\subsection{How concentrated are the failures?}\label{app:cov72a}

\begin{figure}[!htbp]
\centering
\includegraphics[width=\linewidth]{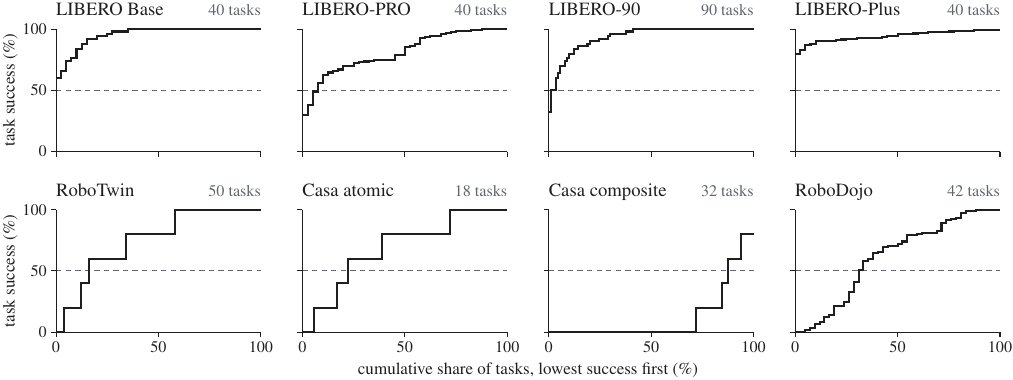}
\caption{\textbf{Success across tasks.} Each task occupies equal width, ordered by success per scheduled start. The dashed line marks 50\%. RoboCasa365 is split by task type.}
\label{fig:cov72a}
\end{figure}

On LIBERO Base, the controller solves 26 of 40 tasks on every start. Five tasks account for 70 of the 95 failures. On LIBERO-Plus no task is perfect, but the lowest success rate is higher (Figure~\ref{fig:cov72a}). The number of starts per task varies on Plus, so ranking tasks by failure count or failure rate can give different orders (Table~\ref{tab:cov72a}).

\begin{table}[!htbp]
\centering
\caption{\textbf{The lower tail by protocol.} Min and median are percentages. The next three columns count tasks. Top five gives failures on the five tasks with the most failures divided by all failures. We pool PRO changes and RoboDojo Generalization settings within each task.}
\label{tab:cov72a}
\small\setlength{\tabcolsep}{2pt}
\begin{tabular*}{\linewidth}{@{\extracolsep{\fill}}lrrrrrrrr@{}}
\toprule
Protocol & Tasks & Starts/task & Min & Median & $<50\%$ & Zero & Perfect & Top five\\\midrule
LIBERO Base & 40 & 50 & 60.00 & 100.00 & 0 & 0 & 26 & 70/95\\
LIBERO-PRO & 40 & 200 & 30.00 & 82.25 & 3 & 0 & 5 & 529/1,517\\
LIBERO-90 & 90 & 50 & 32.00 & 100.00 & 1 & 0 & 53 & 122/303\\
LIBERO-Plus & 40 & 156--324 & 79.63 & 95.32 & 0 & 0 & 0 & 200/584\\
RoboTwin & 50 & 5 & 0.00 & 80.00 & 8 & 2 & 21 & 22/62\\
Casa atomic & 18 & 5 & 0.00 & 80.00 & 4 & 1 & 5 & 18/28\\
Casa composite & 32 & 5 & 0.00 & 0.00 & 28 & 23 & 0 & 25/140\\
RoboDojo & 42 & 150 & 0.00 & 71.33 & 13 & 2 & 3 & 733/2,456\\
\bottomrule
\end{tabular*}
\end{table}

\subsection{First motion and eventual success}\label{app:cov72b}

\begin{figure}[!htbp]
\centering
\includegraphics[width=\linewidth]{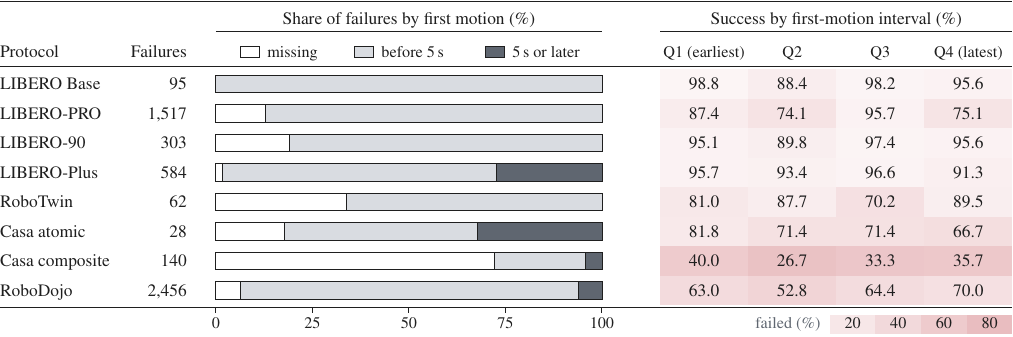}
\caption{\textbf{First motion and outcome.} Left, failures by first motion (missing time, $<5$\,s or $\geq5$\,s). Right, eventual success by interval, darker where more fail. All successes have a motion time.}
\label{fig:cov72b}
\end{figure}

For first motion at or after five seconds, LIBERO-Plus succeeds on 93 of 253 starts and RoboDojo on 312 of 461. Figure~\ref{fig:cov72b} uses each protocol's own clock and time intervals (Table~\ref{tab:cov72b}). Tasks and controller paths vary across intervals, so the comparison cannot isolate the effect of waiting.

\begin{table}[!htbp]
\centering
\caption{\textbf{Time intervals.} Among $M$ measured times, boundaries use ranks $\lceil kM/4\rceil$ for $k=1,2,3$. Ties stay in the earlier interval. We round to 0.1\,ms after grouping. Each fraction gives native successes over measured starts.}
\label{tab:cov72b}
\small\setlength{\tabcolsep}{2pt}
\begin{tabular*}{\linewidth}{@{\extracolsep{\fill}}lrrrrrrr@{}}
\toprule
& \multicolumn{3}{c}{First motion (ms)} & \multicolumn{4}{c}{Successes / starts}\\
\cmidrule(lr){2-4}\cmidrule(l){5-8}
Protocol & P25 & P50 & P75 & Q1 & Q2 & Q3 & Q4\\\midrule
LIBERO Base & 15.5 & 49.3 & 61.9 & 494/500 & 442/500 & 491/500 & 478/500\\
LIBERO-PRO & 15.7 & 56.2 & 69.8 & 1706/1952 & 1445/1951 & 1867/1951 & 1465/1951\\
LIBERO-90 & 83.9 & 120.6 & 239.3 & 1057/1111 & 997/1110 & 1082/1111 & 1061/1110\\
LIBERO-Plus & 118.2 & 166.6 & 325.9 & 2398/2505 & 2340/2505 & 2421/2505 & 2287/2505\\
RoboTwin & 265.4 & 605.1 & 2830.6 & 47/58 & 50/57 & 40/57 & 51/57\\
Casa atomic & 431.8 & 1081.8 & 6893.5 & 18/22 & 15/21 & 15/21 & 14/21\\
Casa composite & 565.7 & 680.0 & 2078.0 & 6/15 & 4/15 & 5/15 & 5/14\\
RoboDojo & 899.1 & 1548.6 & 2347.0 & 969/1537 & 811/1535 & 989/1536 & 1075/1535\\
\bottomrule
\end{tabular*}
\end{table}

\subsection{Which RoboDojo tasks change under randomization?}\label{app:cov72c}

\begin{figure}[!htbp]
\centering
\includegraphics[width=\linewidth]{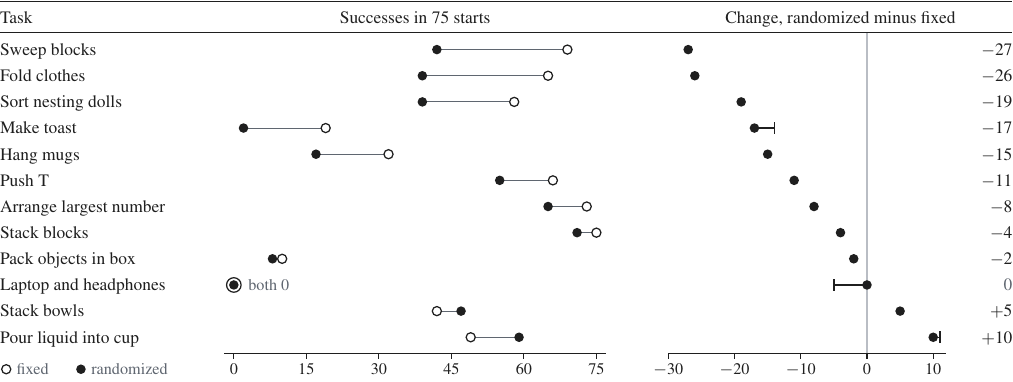}
\caption{\textbf{RoboDojo Generalization.} Each setting has 25 slots per seed for three seeds. Points give missing verdicts zero credit. Whiskers span all assignments of those verdicts and carry no sampling probabilities.}
\label{fig:cov72c}
\end{figure}

The 12 Generalization tasks give 558 successes in 900 fixed slots and 444 in 900 randomized slots. Across all assignments to the nine missing verdicts, the randomized setting has 110 to 119 fewer successes (Figure~\ref{fig:cov72c}). Nine tasks lose and two gain. Laptop and headphones can tie or lose up to five. The settings share tasks but need not share layouts.

\begin{table}[!htbp]
\centering
\caption{\textbf{RoboDojo outcomes.} The six rightmost columns partition each schedule. Gap means no verdict, Absent a verdict without motion time. Late starts at five seconds. The $<50\%$ column counts tasks.}
\label{tab:cov72c}
\small\setlength{\tabcolsep}{2pt}
\begin{tabular*}{\linewidth}{@{\extracolsep{\fill}}lrrrrrrrrr@{}}
\toprule
 & & & & \multicolumn{2}{c}{No time} & \multicolumn{2}{c}{Failures with time} & \multicolumn{2}{c}{Successes}\\
\cmidrule(lr){5-6}\cmidrule(lr){7-8}\cmidrule(l){9-10}
Capability & Tasks & $<50\%$ & Starts & Gap & Absent & Early & Late & Early & Late\\\midrule
Generalization & 12 & 4 & 1,800 & 9 & 16 & 733 & 40 & 986 & 16\\
Long-Horizon & 8 & 2 & 1,200 & 41 & 0 & 405 & 1 & 604 & 149\\
Memory & 6 & 1 & 900 & 20 & 0 & 166 & 31 & 564 & 119\\
Open & 8 & 4 & 1,200 & 0 & 0 & 441 & 77 & 654 & 28\\
Precision & 8 & 2 & 1,200 & 48 & 23 & 405 & 0 & 724 & 0\\
\bottomrule
\end{tabular*}
\end{table}

\emph{Make Kong} and \emph{Match and pick from conveyor} account for 149 and 119 of the 312 late successes. Table~\ref{tab:cov72c} weights starts equally. The RoboDojo score weights the five capabilities equally.

\subsection{Five starts per task on RoboTwin and RoboCasa365}\label{app:cov72d}

\begin{figure}[!htbp]
\centering
\includegraphics[width=\linewidth]{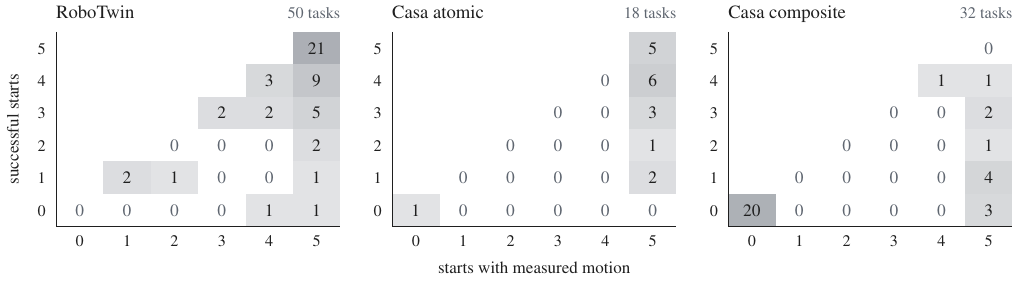}
\caption{\textbf{Motion and success across five starts.} Cells count tasks, darker for more. All successes have a measured motion, so we omit cells above the diagonal.}
\label{fig:cov72d}
\end{figure}

The controller declines all five starts on 20 of the 32 composite kitchen tasks. On another three it moves on all five and never succeeds. On RoboTwin, placing both shoes also yields five measured movements and no successes (Figure~\ref{fig:cov72d}).

\begin{table}[!htbp]
\centering
\caption{\textbf{Outcomes by coverage.} $M$ counts measured starts per task. The last five columns partition starts. Cut denotes interruption, Declined a controller refusal, and Absent any other start without a motion time.}
\label{tab:cov72d}
\small\setlength{\tabcolsep}{2pt}
\begin{tabular*}{\linewidth}{@{\extracolsep{\fill}}lrrrrrrrr@{}}
\toprule
Protocol & $M$ & Tasks & Starts & Cut & Declined & Absent & Failed & Succeeded\\\midrule
RoboTwin & 1--4 & 11 & 55 & 2 & 0 & 19 & 7 & 27\\
RoboTwin & 5 & 39 & 195 & 0 & 0 & 0 & 34 & 161\\
Casa atomic & 0 & 1 & 5 & 0 & 5 & 0 & 0 & 0\\
Casa atomic & 5 & 17 & 85 & 0 & 0 & 0 & 23 & 62\\
Casa composite & 0 & 20 & 100 & 0 & 100 & 0 & 0 & 0\\
Casa composite & 1--4 & 1 & 5 & 0 & 0 & 1 & 0 & 4\\
Casa composite & 5 & 11 & 55 & 0 & 0 & 0 & 39 & 16\\
\bottomrule
\end{tabular*}
\end{table}

The three composite tasks with five movements and no successes differ in when the hand starts moving. The hand moves before five seconds on all five starts for preparing coffee, four for setting up the cutting station, and one for selecting bread. Together they account for 15 of the 39 failures after motion on composite tasks (Table~\ref{tab:cov72d}). A five-second deadline for first motion would flag none of the five coffee failures.

%% file: AirDive/AirDive_Motion72.tex
\apxpart{Returning home and choosing whom to recalibrate}
\section{An equal number of commands for two destinations}\label{app:neutral71}
The result in \cref{sec:neutral71} concerns where to spend the time after clearing the camera. The robot could use it to approach an object or to return toward a familiar pose. We repeat the test on every Goal and Long start with both destinations. The first comparison uses a new overhead view. The second uses the initial view. These starts had already contributed to the original test. We knew the results for Front and Look when designing this control. On PRO and the new tasks the reach wins (\cref{app:second76}).

\paragraph{Paired motion.}
For each of the four checkpoints on each start, Target first moves the open hand aside for at most 20 commands. It aims for a point 10\,cm above the estimated object, or tries to return to its initial pose if there is no estimate. We store the clearing commands and the number $m$ of subsequent scripted commands. We then reset the scene and the policy, repeat the clearing commands and give Neutral exactly $m$ commands. Neutral aims at the nominal Panda pose given by forward kinematics. It receives no object position, detection flag or success outcome. At a position error below 5\,mm and rotation error below 0.03 radians, it sends zero motion with the gripper open for the unused commands. We measure arrival again at handoff. A target that is hard to reach may itself change $m$. The experiment therefore conditions on a duration that an online control would not know. Return in \cref{app:second76} needs no such duration.

\paragraph{Observations.}
In each run the intervention takes a $384{\times}384$ front RGB-D measurement. Look can take a $768{\times}512$ overhead measurement after clearing. Front projects the initial frame onto that grid instead. Neutral takes its own measurements. To isolate numerical differences in rendering, we run a second copy of the detector with Target's calibrated arrays on the Neutral branch. Its answer cannot change the control. After the script, each checkpoint takes its own current simulator observations. Both views give 1,580 paired resets with matching states, instructions, clearing actions and detector inputs. The largest observed difference along the clearing trajectory is zero for the sampled hand position, orientation and finger positions. The native images rendered independently can still differ (\cref{tab:checksN71}).

\paragraph{How the two contrasts differ.}
Let $w_{tg}$ be the chance that policy $t$'s original Look schedule offers a correction to group $g$. Write $\bar w_{-t,g}$ for the mean of the other three schedules. Let $a_{tg}$ be first-hit success under Target and $h_{tg}$ the same rate under Neutral. We use all 40 groups with equal weight, including the one with five test starts. The contribution of changing destination to the borrowing gap, in points, is
\[
  \frac{100}{4\cdot40}\sum_{t,g}(w_{tg}-\bar w_{-t,g})(a_{tg}-h_{tg}) .
\]
The two terms in the first difference come from the original calibration runs. Neither depends on the new controls. The historical Direct rate cancels. The unconditional group mean includes every group, even those that neither schedule selects. An equal improvement in every group cancels when averaged over the twelve directed exchanges. All paired intervals here resample the 20 tasks together with their variants, policies and branches in 10,000 draws with PCG64 seed 20261227.

\begin{table}[!htbp]\centering
\caption{\textbf{Control checks on 1,580 pairs per row.} Card, RGB and RGB-D count exact matches in device, both policy images at reset, and actual intervention measurements. Clear and Found count clearances and target estimates. Home requires the final hand position and orientation to be within tolerance. Near checks position only at 25\,mm. Last, the median and 95th percentile of distance to home in mm.}\label{tab:checksN71}
\small\setlength{\tabcolsep}{3pt}
\begin{tabular*}{\linewidth}{@{\extracolsep{\fill}}lrrrrrrrrr@{}}
\toprule
Camera & Card & RGB & RGB-D & Clear & Found & Home & Near & Median & P95\\
\midrule
Look & 1,562 & 834 & 678 & 1,572 & 1,432 & 132 & 1,572 & 21.3 & 22.5\\
Front & 1,577 & 797 & 1,001 & 1,572 & 1,496 & 68 & 1,572 & 21.4 & 22.4\\
\bottomrule
\end{tabular*}
\end{table}

\paragraph{An executed move toward home.} The script spends no more than the available steps returning toward home. We observed a median handoff distance from home of 21.3\,mm with Look and 21.4\,mm with Front. The hand can drift after the servo reaches its tolerance. The control tests the direction and trajectory of a return, including any time spent issuing zero displacements. We retain short moves, missed detections and early arrivals. The two branches use the same number of simulator commands. Distance, final pose, contacts and wall time may differ. Target runs first, so latency differences can also reflect the order and shared inference queue.

\begin{table}[!htbp]\centering
\caption{\textbf{Does the move change every group equally?} Gains and losses count flips on all 1,580 cases in a row. All weights groups equally. Own and Borrowed restrict the change to the original offer probabilities for that schedule. The final column subtracts the latter from the former. Target repeat compares two executions of the identical script on the same starts. The hold check requires a hit by the usual limit and uninterrupted success for the next 20 commands.}\label{tab:flipsN71}
\small\setlength{\tabcolsep}{2.2pt}
\begin{tabular*}{\linewidth}{@{\extracolsep{\fill}}llrrrrrr@{}}
\toprule
Camera & Comparison & Gains & Losses & All & Own & Borrowed & Difference [95\%]\\
\midrule
Look & Target vs. Direct & 237 & 309 & $-$4.44 & 8.65 & 2.28 & 6.37 [3.95, 8.81]\\
Look & Neutral vs. Direct & 320 & 83 & 14.63 & 8.88 & 5.95 & 2.93 [0.90, 4.88]\\
Look & Target vs. Neutral & 60 & 369 & $-$19.06 & $-$0.23 & $-$3.67 & 3.45 [1.47, 5.60]\\
Look & Target repeat & 33 & 22 & 0.69 & $-$0.09 & 0.15 & $-$0.23 [$-$0.87, 0.27]\\
Look & After 20 holds & 110 & 342 & $-$14.19 & $-$0.14 & $-$2.31 & 2.18 [0.54, 3.94]\\
\midrule
Front & Target vs. Direct & 233 & 371 & $-$8.94 & 7.51 & 1.60 & 5.91 [3.42, 8.40]\\
Front & Neutral vs. Direct & 322 & 88 & 14.38 & 8.90 & 5.80 & 3.10 [1.04, 5.10]\\
Front & Target vs. Neutral & 55 & 427 & $-$23.31 & $-$1.39 & $-$4.20 & 2.82 [0.85, 5.06]\\
Front & Target repeat & 28 & 19 & 0.56 & 0.25 & 0.25 & 0.00 [$-$0.42, 0.46]\\
Front & After 20 holds & 96 & 395 & $-$18.69 & $-$1.73 & $-$2.18 & 0.46 [$-$1.29, 2.32]\\
\bottomrule
\end{tabular*}
\end{table}

\paragraph{Duration and persistence.}
We score Goal at steps 300 and 450, Long at 520 and 780. At the first hit we separately test 20 commands with no change to the requested pose and the last gripper command held. They cannot turn a failure into a success. They test persistence without a release. The longer limits use the same original schedules.

\begin{table}[!htbp]\centering
\caption{\textbf{Target minus Neutral by family, perturbation and policy.} Pairs, gains and losses are counts at the usual limit. The final two pairs of columns give group-weighted differences in success and in the borrowing gap at the usual and longer limits. Each case contributes once per breakdown.}\label{tab:slicesN71}
\small\setlength{\tabcolsep}{3pt}
\begin{tabular*}{\linewidth}{@{\extracolsep{\fill}}llrrrrrrr@{}}
\toprule
Camera & Subset & Pairs & Gains & Losses & Usual & Gap & Longer & Gap\\
\midrule
Look & Goal & 800 & 27 & 128 & $-$12.63 & 3.54 & $-$12.13 & 3.62\\
Look & Long & 780 & 33 & 241 & $-$25.50 & 3.35 & $-$25.38 & 3.16\\
Look & Arm & 800 & 16 & 197 & $-$22.63 & 4.92 & $-$22.75 & 5.02\\
Look & Layout & 780 & 44 & 172 & $-$15.50 & 1.97 & $-$14.75 & 1.77\\
Look & $\pi_{0.5}$ & 395 & 15 & 76 & $-$15.00 & 0.17 & $-$14.50 & $-$0.22\\
Look & OFT-S & 395 & 19 & 123 & $-$25.25 & 6.32 & $-$25.75 & 6.57\\
Look & X-VLA & 395 & 11 & 61 & $-$12.50 & 2.93 & $-$10.75 & 2.52\\
Look & SmolVLA & 395 & 15 & 109 & $-$23.50 & 4.37 & $-$24.00 & 4.70\\
\midrule
Front & Goal & 800 & 24 & 186 & $-$20.25 & 3.37 & $-$19.88 & 4.08\\
Front & Long & 780 & 31 & 241 & $-$26.38 & 2.26 & $-$25.87 & 2.27\\
Front & Arm & 800 & 15 & 229 & $-$26.75 & 3.64 & $-$25.88 & 4.12\\
Front & Layout & 780 & 40 & 198 & $-$19.88 & 1.99 & $-$19.88 & 2.23\\
Front & $\pi_{0.5}$ & 395 & 13 & 102 & $-$22.50 & $-$0.05 & $-$21.50 & 0.47\\
Front & OFT-S & 395 & 15 & 121 & $-$26.50 & 4.77 & $-$27.50 & 5.18\\
Front & X-VLA & 395 & 11 & 74 & $-$15.75 & 2.12 & $-$14.50 & 2.05\\
Front & SmolVLA & 395 & 16 & 130 & $-$28.50 & 4.43 & $-$28.00 & 5.00\\
\bottomrule
\end{tabular*}
\end{table}

\begin{table}[!htbp]\centering
\caption{\textbf{One policy and one reset define a pair.} Every row contains 1,580 paired outcomes. T and N denote Target and Neutral. The last column gives the raw change in success per 100 pairs, with a 95\% interval over tasks. Each reset counts once per policy here. The schedule calculation gives equal weight to each group.}\label{tab:exact72}
\small\setlength{\tabcolsep}{2.6pt}
\begin{tabular*}{\linewidth}{@{\extracolsep{\fill}}llrrrrrrr@{}}
\toprule
View & Limit & Both & T only & N only & Neither & T & N & T $-$ N [95\%]\\
\midrule
Look & Usual & 836 & 60 & 369 & 315 & 896 & 1,205 & $-$19.56 [$-$30.06, $-$9.62]\\
Look & Longer & 876 & 56 & 359 & 289 & 932 & 1,235 & $-$19.18 [$-$29.18, $-$9.69]\\
\midrule
Front & Usual & 775 & 55 & 427 & 323 & 830 & 1,202 & $-$23.54 [$-$35.00, $-$13.08]\\
Front & Longer & 812 & 53 & 417 & 298 & 865 & 1,229 & $-$23.04 [$-$33.80, $-$13.08]\\
\bottomrule
\end{tabular*}
\end{table}

\paragraph{How the four branches line up.}
Look and Front have equal command counts within each Target--Neutral pair. The commanded durations differ across the two cameras on 336 of 1,580 policy--start cases. The paired difference between cameras in the contribution of the destination to the borrowing gap is $+0.63$ points ($-0.38$ to $1.56$) at the usual limit and $+0.22$ ($-1.13$ to $1.32$) at the longer one. These changes include the effect of different trajectories. We use the same Direct reference in both comparisons, so it cancels exactly.

\paragraph{Which successes persist?}
For Look, 673 Target and 905 Neutral runs both succeed by the usual deadline and retain the predicate through all 20 hold commands. For Front the counts are 610 and 909. Each uses all 1,580 assignments as the denominator. In the reference panel Direct reached the native goal 968 times by the usual limit and 994 times by the longer one. Direct was already recorded when we designed this experiment.

\begin{table}[!htbp]\centering
\caption{\textbf{Equal motion budgets leave different workloads for the policy.} The first four quantities are means through the full rollout. RGB-D counts physical script observations. RGB counts the two policy images per request. Wait sums round trips in seconds. The last three columns are the 95th percentiles in seconds to handoff, first policy motion and the end of the usual episode.}\label{tab:motionClock72}
\small\setlength{\tabcolsep}{2.1pt}
\begin{tabular*}{\linewidth}{@{\extracolsep{\fill}}llrrrrrrr@{}}
\toprule
Input & Motion & RGB-D & RGB & Calls & Wait & Handoff & Move & End\\
\midrule
Look & Target & 1.995 & 80.19 & 40.10 & 14.46 & 1.755 & 2.204 & 42.22\\
Look & Neutral & 1.995 & 63.20 & 31.60 & 11.63 & 1.806 & 2.220 & 39.46\\
\midrule
Front & Target & 1.000 & 83.22 & 41.61 & 15.53 & 1.373 & 1.837 & 43.64\\
Front & Neutral & 1.000 & 63.22 & 31.61 & 11.70 & 1.437 & 1.862 & 38.99\\
\bottomrule
\end{tabular*}
\end{table}

\paragraph{Timing.}
The clock starts at the settled observation and excludes simulator creation and reading the stored prefix. Move requires the hand to travel at least 1\,mm from the handoff position under policy control. Each condition has 1,580 observed policy motions. In Look, both branches record a front frame and 1,572 of each also record one overhead frame. The shadow detector uses a copy of the Target arrays. Only Target steers with its answer. Policy images come from each branch's own live cameras. Wait includes computation, service overhead and queueing. Runs stop at their first hit or their step limit. The two branches can therefore make different numbers of policy requests even when their initial scripts take equally many commands. We measure the replay cost of the prefix separately from the uncached control experiment in \cref{tab:speed65}.

\subsection{Where the two schedules differ}\label{app:destination71}

\begin{table}[!htbp]\centering
\caption{\textbf{First hits at the usual limit.} T and N count Target and Neutral hits in 200 Goal or 195 Long trials. Own and Borrowed give T minus N in points at fixed offers, averaged over 20 groups per row.}\label{tab:destHits71}
\small\setlength{\tabcolsep}{2pt}
\begin{tabular*}{\linewidth}{@{\extracolsep{\fill}}llrrrrrrrr@{}}
\toprule
 &  & \multicolumn{4}{c}{Look} & \multicolumn{4}{c}{Front} \\
\cmidrule(lr){3-6}\cmidrule(lr){7-10}
Policy & Family & T & N & Own & Borrowed & T & N & Own & Borrowed \\
\midrule
$\pi_{0.5}$ & Goal & 145 & 162 & $-1.00$ & $-1.50$ & 126 & 164 & $-1.00$ & $-2.67$ \\
 & Long & 103 & 147 & $-2.00$ & $-1.83$ & 96 & 147 & $-5.50$ & $-3.73$ \\
OFT-S & Goal & 108 & 144 & $+1.00$ & $-6.17$ & 96 & 144 & $+0.50$ & $-6.00$ \\
 & Long & 97 & 165 & $0.00$ & $-5.47$ & 105 & 163 & $-2.00$ & $-5.03$ \\
X-VLA & Goal & 135 & 157 & $+0.50$ & $-3.50$ & 124 & 155 & $+0.50$ & $-3.83$ \\
 & Long & 132 & 160 & $+1.70$ & $-0.17$ & 127 & 159 & $-2.10$ & $-2.00$ \\
SmolVLA & Goal & 118 & 144 & $-0.50$ & $-3.00$ & 98 & 143 & $-1.50$ & $-2.50$ \\
 & Long & 58 & 126 & $-1.50$ & $-7.73$ & 58 & 127 & $0.00$ & $-7.87$ \\
\bottomrule
\end{tabular*}
\end{table}

Neutral has more hits in all 16 comparisons (Table~\ref{tab:destHits71}). With Look on Goal, OFT-S records 36 fewer hits under Target. The scheduled change is $+1.00$ point under Own and $-6.17$ points under Borrowed.

\begin{table}[!htbp]\centering
\caption{\textbf{Change in the borrowing gap.} With $q=w_{tg}-\bar w_{-t,g}$, each row gives hit rates (\%) weighted by $|q|$ and its contribution $100\sum q(a_{tg}-h_{tg})/160$ in points. Each side has weight 24.4. The other 68 cells tie.}\label{tab:destWeight71}
\small\setlength{\tabcolsep}{2pt}
\begin{tabular*}{\linewidth}{@{\extracolsep{\fill}}lrrrrrrr@{}}
\toprule
 &  & \multicolumn{3}{c}{Look} & \multicolumn{3}{c}{Front} \\
\cmidrule(lr){3-5}\cmidrule(lr){6-8}
Higher offer & Cells & Target & Neutral & Contribution & Target & Neutral & Contribution \\
\midrule
Own & 40 & 83.91 & 83.99 & $-0.0125$ & 79.73 & 84.97 & $-0.8000$ \\
Borrowed & 52 & 56.31 & 78.99 & $+3.4583$ & 55.14 & 78.85 & $+3.6167$ \\
\bottomrule
\end{tabular*}
\end{table}

The gap grows by 3.45 points for Look and 2.82 for Front. Both increases come from cells where Borrowed offers the move more often. There, Target trails Neutral by over 22 points on average (Table~\ref{tab:destWeight71}).

\smallskip\noindent\textbf{At handoff.} After clearing, both views use a median of 33 commands. In 1,456 and 1,508 Neutral runs (Look and Front), the hand reached tolerance early. Over a median of 20 zero-motion commands, median position errors rose from 2.4 and 2.2\,mm at servo stop to 21.3 and 21.6\,mm at handoff. Only 32 and 24 of these runs still met both tolerances. Across all pairs, median handoff separation was 193.0 and 201.8\,mm. The records lack contact labels.

\begin{table}[!htbp]\centering
\caption{\textbf{Pairing checks.} Each row adds one condition. We report pairs retained, cells covered out of 160 and raw hit-rate differences (points). Gap ranges bound the full change in points, allowing each omitted pair any difference in $[-1,1]$ at fixed denominators and weights.}\label{tab:destBounds71}
\small\setlength{\tabcolsep}{2pt}
\begin{tabular*}{\linewidth}{@{\extracolsep{\fill}}lrrrrrrrr@{}}
\toprule
 & \multicolumn{4}{c}{Look} & \multicolumn{4}{c}{Front} \\
\cmidrule(lr){2-5}\cmidrule(lr){6-9}
Retain & Pairs & Cells & T$-$N & Gap range & Pairs & Cells & T$-$N & Gap range \\
\midrule
Same card & 1562 & 160 & $-19.53$ & $[+3.12, +3.62]$ & 1577 & 160 & $-23.65$ & $[+2.78, +2.90]$ \\
+ first attempt & 1539 & 160 & $-19.56$ & $[+2.55, +4.12]$ & 1569 & 160 & $-23.71$ & $[+2.63, +3.00]$ \\
+ reset RGB & 805 & 149 & $-23.73$ & $[-12.55, +16.46]$ & 790 & 139 & $-26.96$ & $[-13.39, +16.20]$ \\
+ sensor match & 616 & 77 & $-27.92$ & $[-17.55, +20.70]$ & 689 & 97 & $-29.03$ & $[-15.85, +18.24]$ \\
\bottomrule
\end{tabular*}
\end{table}

The gap stays positive even if all retries and device switches count against it. Requiring identical scene and wrist images at reset leaves about half the pairs and the bounds cross zero (Table~\ref{tab:destBounds71}). At the 95th percentile, 3 scene and 5 wrist pixels differ out of 65,536 each. The last row also requires matching front RGB-D and, for Look, any overhead measurement.

\subsection{Does knowing the perturbation suffice?}\label{app:placement72}
We designed this comparison after inspecting the motion results. A schedule may appear to know which grasp needs help because it spends more of its budget when the initial arm pose changes. We keep this preference intact and vary only the tasks that receive the offers.

\paragraph{Exchangeable groups.}
Within each policy, separate arm changes from layout changes. Within each category, two groups are eligible to exchange assignments if they also have the same number of starts and completed clearances. Average the original offer probabilities over each resulting set $S$,
\[
 \widetilde w_{tg}=\frac{1}{|S|}\sum_{j\in S}w_{tj},\qquad g\in S .
\]
The score is linear in $w$. Replacing it by $\widetilde w$ gives the exact mean score under all permutations of the offers within each set. Singletons keep their original probability. Apply this operation separately to Own and Borrowed. No success label enters the partition. Since the number of successful clearances comes from the rollouts, we use this operation only for analysis.

\begin{table}[!htbp]\centering
\caption{\textbf{Move the offers among comparable tasks.} Original and Shuffled are expected successes per 100. The last column subtracts Shuffled from Original. Both allocate 39 group slots across four policies, 390 expected interventions and 384 expected extra views with Look or zero with Front. These are the new paired trajectories with the original Direct reference.}\label{tab:placement72}
\small\setlength{\tabcolsep}{2.5pt}
\begin{tabular*}{\linewidth}{@{\extracolsep{\fill}}lllrrr@{}}
\toprule
View & Schedule & Motion & Original & Shuffled & Placement effect [95\%]\\
\midrule
Look & Own & Target & 69.84 & 63.19 & 6.64 [4.23, 9.02]\\
Look & Own & Neutral & 70.06 & 68.13 & 1.93 [$-$1.06, 5.07]\\
Look & Borrowed & Target & 63.47 & 62.12 & 1.34 [$-$0.86, 3.73]\\
Look & Borrowed & Neutral & 67.14 & 66.90 & 0.24 [$-$1.70, 2.19]\\
\midrule
Front & Own & Target & 68.70 & 62.06 & 6.64 [4.20, 9.08]\\
Front & Own & Neutral & 70.09 & 68.09 & 2.00 [$-$0.93, 5.06]\\
Front & Borrowed & Target & 62.79 & 60.83 & 1.96 [$-$0.59, 4.69]\\
Front & Borrowed & Neutral & 66.99 & 66.79 & 0.20 [$-$1.75, 2.16]\\
\bottomrule
\end{tabular*}
\end{table}
\paragraph{A move toward the object is more sensitive to placement.}
Under Own with Look, preserving the task assignment adds 6.64 points for Target and 1.93 for Neutral. The paired difference is $4.71$ points ($2.47$ to $7.15$). With Front this difference is $4.64$ ($2.16$ to $7.49$). Under Borrowed it is $1.11$ ($-0.95$ to $3.62$) and $1.75$ ($-0.80$ to $4.89$), respectively. Task identity matters even after we have accounted for how often each policy corrects each type of perturbation. These intervals hold the observed sets and their mean offer probabilities fixed while drawing the same tasks for both destinations.

\begin{table}[!htbp]\centering
\caption{\textbf{Which part of the change in the borrowing gap comes from individual tasks?} Totals, Kind and Task sum to Total up to rounding. Matched gives the task component when we additionally fix the number of starts and clearances. It replaces Task as a sensitivity check. All effects are in percentage points.}\label{tab:placementTerms72}
\small\setlength{\tabcolsep}{2.2pt}
\begin{tabular*}{\linewidth}{@{\extracolsep{\fill}}llrrrrr@{}}
\toprule
View & Limit & Totals & Kind & Task [95\%] & Matched [95\%] & Total\\
\midrule
Look & Usual & 0.037 & $-$0.306 & 3.71 [1.80, 5.82] & 3.60 [1.69, 5.67] & 3.45\\
Look & Longer & 0.044 & $-$0.334 & 3.68 [1.80, 5.70] & 3.58 [1.72, 5.58] & 3.39\\
\midrule
Front & Usual & 0.043 & $-$0.044 & 2.82 [0.95, 4.95] & 2.89 [0.99, 4.99] & 2.82\\
Front & Longer & 0.043 & $-$0.179 & 3.31 [1.28, 5.69] & 3.41 [1.35, 5.74] & 3.18\\
\bottomrule
\end{tabular*}
\end{table}
\paragraph{Which constraint matters?}
Let $q_{tg}=w_{tg}-\bar w_{-t,g}$, let $q_t$ be its policy mean, and let $q_{tk}$ be the mean within policy and perturbation type $k$. Substitute
\[
 q_{tg}=q_t+(q_{tk}-q_t)+(q_{tg}-q_{tk})
\]
into the expression in \cref{app:neutral71}. The terms correspond to the total number of offers per policy, how these are split between perturbations, and how they are placed within a perturbation. The last term allows unequal group sizes, giving 387.70 expected offers and 384.72 overheads with Look after reassignment. Matched restores the exact exposure totals in \cref{tab:placement72}.

%% file: AirDive/AirDive_Neutral72.tex
\subsection{Which resets change the result?}
\par\noindent\begin{minipage}{\linewidth}\centering\captionsetup{type=table,hypcap=false}\caption{\textbf{Matched motion on 395 starts per policy.} Hold requires 20 successful checks after a hit. Scores average 40 groups. Scheduled changes compare Target to Neutral in points. Each $\Delta$ subtracts left from right within its block.}
\label{tab:neuj72}
\fontsize{9.1}{10.5}\selectfont\setlength{\tabcolsep}{3.4pt}\setlength{\arrayrulewidth}{.35pt}
\begin{tabular*}{\linewidth}{@{\extracolsep{\fill}}ll|rrr|rrr|rrr@{}}
\specialrule{.8pt}{0pt}{1pt}
& &\multicolumn{3}{c|}{Hit (\%)} &\multicolumn{3}{c|}{Hold (\%)} &\multicolumn{3}{c}{Scheduled change}\\
View & Policy & \tabbase{Neutral} & \tabalt{Target} & $\Delta$ & \tabbase{Neutral} & \tabalt{Target} & $\Delta$ & \tabbase{Borrowed} & \tabalt{Own} & $\Delta$\\
\hline
\textbf{Look} & $\pi_{0.5}$ & 78.00 & 63.00 & \cellcolor{gainbg}$-15.00$ & 62.50 & 49.50 & \cellcolor{gainbg}$-13.00$ & $-$1.67 & $-$1.50 & \cellcolor{gainbg}$+0.17$\\
 & OFT-S & 77.75 & 52.50 & \cellcolor{gainbg}$-25.25$ & 55.50 & 40.75 & \cellcolor{gainbg}$-14.75$ & $-$5.82 & 0.50 & \cellcolor{gainbg}$+6.32$\\
 & X-VLA & 79.75 & 67.25 & \cellcolor{gainbg}$-12.50$ & 59.00 & 49.75 & \cellcolor{gainbg}$-9.25$ & $-$1.83 & 1.10 & \cellcolor{gainbg}$+2.93$\\
 & SmolVLA & 67.75 & 44.25 & \cellcolor{gainbg}$-23.50$ & 51.00 & 31.25 & \cellcolor{gainbg}$-19.75$ & $-$5.37 & $-$1.00 & \cellcolor{gainbg}$+4.37$\\
\hline
\textbf{Front} & $\pi_{0.5}$ & 78.50 & 56.00 & \cellcolor{gainbg}$-22.50$ & 62.75 & 42.00 & \cellcolor{gainbg}$-20.75$ & $-$3.20 & $-$3.25 & \cellcolor{gainbg}$-0.05$\\
 & OFT-S & 77.25 & 50.75 & \cellcolor{gainbg}$-26.50$ & 55.25 & 38.25 & \cellcolor{gainbg}$-17.00$ & $-$5.52 & $-$0.75 & \cellcolor{gainbg}$+4.77$\\
 & X-VLA & 78.75 & 63.00 & \cellcolor{gainbg}$-15.75$ & 57.75 & 45.50 & \cellcolor{gainbg}$-12.25$ & $-$2.92 & $-$0.80 & \cellcolor{gainbg}$+2.12$\\
 & SmolVLA & 67.75 & 39.25 & \cellcolor{gainbg}$-28.50$ & 53.00 & 28.25 & \cellcolor{gainbg}$-24.75$ & $-$5.18 & $-$0.75 & \cellcolor{gainbg}$+4.43$\\
\specialrule{.8pt}{1pt}{0pt}
\end{tabular*}
\end{minipage}\par

\clearpage
Comparing Look with Front under Target, the middle drawer accounts for 38 additional hits, the top drawer for 27 and the other 18 tasks for one in total. When only Front returns an estimate, Look falls back and takes 13 commands after clearing versus 48 for Front (medians, Figure~\ref{fig:nu72a}). The split mixes sensing, fallback and duration. Figure~\ref{fig:nu72b} shows the resulting motion.

\par\noindent\begin{minipage}{\linewidth}\captionsetup{type=figure,hypcap=false}
\centering
\includegraphics[width=\linewidth]{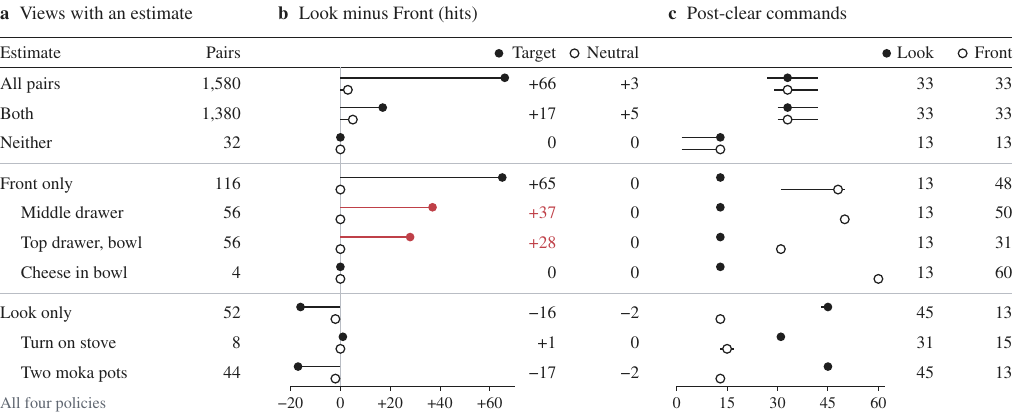}
\caption{\textbf{Two drawer tasks (red) account for 65 of the 66 extra Target hits with Look.} Each of 395 resets contributes four policies. Indented rows split cases with one estimate. Panel b gives net hits for Target and Neutral. Panel c gives medians and quartiles for Look and Front.}
\label{fig:nu72a}
\end{minipage}\par\medskip

\par\noindent\begin{minipage}{\linewidth}\captionsetup{type=figure,hypcap=false}
\centering
\includegraphics[width=\linewidth]{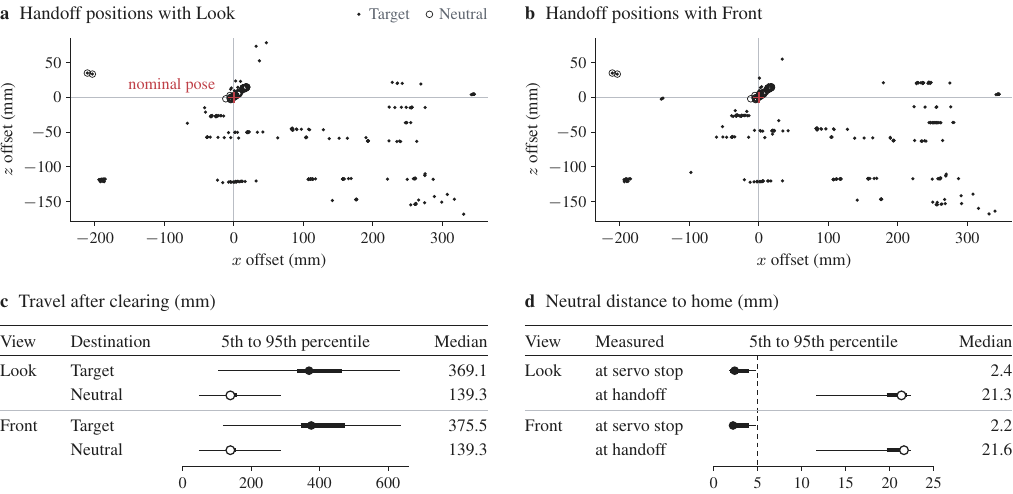}
\caption{\textbf{Target travels farther in 1,448 Look pairs and 1,488 Front pairs.} Panels a--c show handoff positions and 3D path lengths after clearing for all 1,580 pairs per view. Panel d follows 1,456 Look and 1,508 Front controls with zero-motion padding after early arrival. Dashes mark 5\,mm. Marks, thick bars and thin lines give medians, quartiles and the 5th and 95th percentiles.}
\label{fig:nu72b}
\end{minipage}\par\medskip

\clearpage
\par\noindent\begin{minipage}{\linewidth}\captionsetup{type=table,hypcap=false}\centering
\caption{\textbf{What the matched intervention costs.} Expected counts summed over 1,580 policy--start pairs per row. Clear and Reach count commands before and after the camera clears. The two destinations have the same Total for each input. Neutral divides Reach into motion toward home (Servo) and commands with zero requested displacement (Wait).}\label{tab:cmd72}
\small\setlength{\tabcolsep}{2.45pt}
\begin{tabular*}{\linewidth}{@{\extracolsep{\fill}}llrrrrrrr@{}}
\toprule
View & Schedule & Offers & Views & Clear & Reach & Total & Servo & Wait\\
\midrule
Look & Always & 1,580 & 1,572 & 19,016 & 52,700 & 71,716 & 23,368 & 29,332\\
 & Borrowed & 390 & 384 & 5,084.2 & 12,634 & 17,718.2 & 6,155 & 6,479\\
 & Own & 390 & 384 & 5,084.2 & 12,634 & 17,718.2 & 6,155 & 6,479\\
\midrule
Front & Always & 1,580 & 0 & 19,016 & 54,276 & 73,292 & 23,364 & 30,912\\
 & Borrowed & 390 & 0 & 5,084.2 & 12,305.2 & 17,389.4 & 6,152 & 6,153.2\\
 & Own & 390 & 0 & 5,084.2 & 12,305.2 & 17,389.4 & 6,152 & 6,153.2\\
\bottomrule
\end{tabular*}
\end{minipage}\par\medskip

\paragraph{Equal budgets and different commands.}
Under Look, both Own and Borrowed spend an expected 17,718.2 commands on corrections. The equality holds after summing across policies. Individual recipients can gain or lose offers (\cref{tab:cross72}). Within each of the 3,160 Target--Neutral pairs the command counts match exactly, even when Neutral reaches home early. Matching counts does not fix travel distance (\cref{fig:nu72b}).

Moving home on every Look request gives the highest rate in \cref{tab:neutral72}, 75.81\%. This comparison uses 1,572 overhead images and 71,716 intervention commands. Own uses 384 images and fewer than a quarter as many commands. Neutral also needs the duration measured by running Target first. It serves as a control for the choice of destination. A return that stops on arrival needs no earlier run (\cref{app:second76}).

\noindent\textbf{Offer placement.} The 41 cells with a positive offer probability give Target six wins, 24 ties and 11 losses per view (Figure~\ref{fig:nu72c}). Shuffling keeps 390 expected offers and 384 extra views for Look or zero for Front (Figure~\ref{fig:nu72d}).

\par\noindent\begin{minipage}{\linewidth}\captionsetup{type=figure,hypcap=false}
\centering
\includegraphics[width=\linewidth]{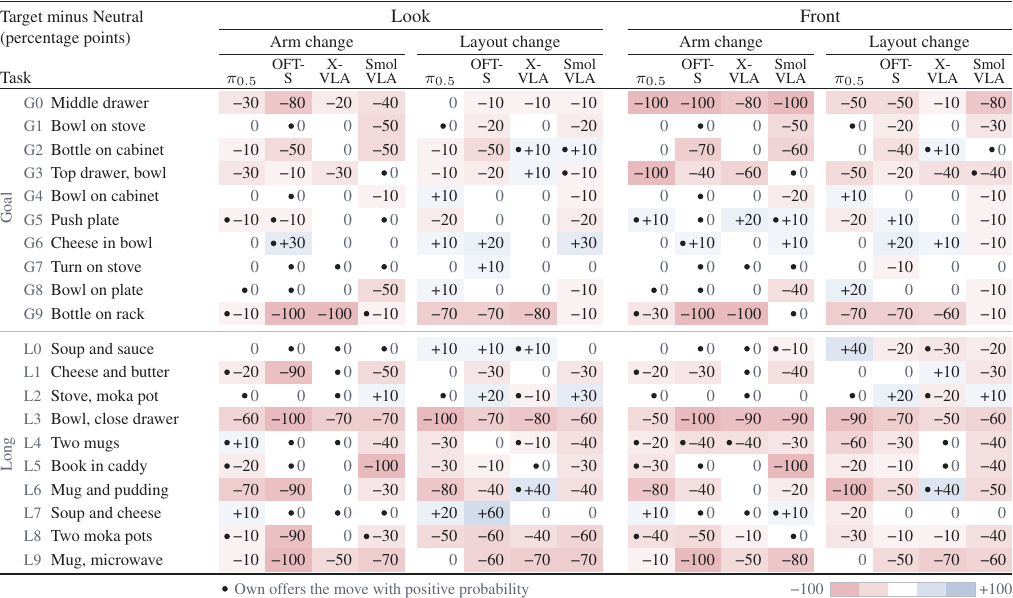}
\caption{\textbf{All losses of at least 50 points fall outside the Own schedule.} There are 35 such cells for Look and 39 for Front. Each entry gives Target minus Neutral first-hit rates in percentage points for ten starts, or five for L7 layout. Red marks a loss, blue a gain and a dot a positive offer probability.}
\label{fig:nu72c}
\end{minipage}\par\medskip

\clearpage
\par\noindent\begin{minipage}{\linewidth}\captionsetup{type=figure,hypcap=false}
\centering
\includegraphics[width=\linewidth]{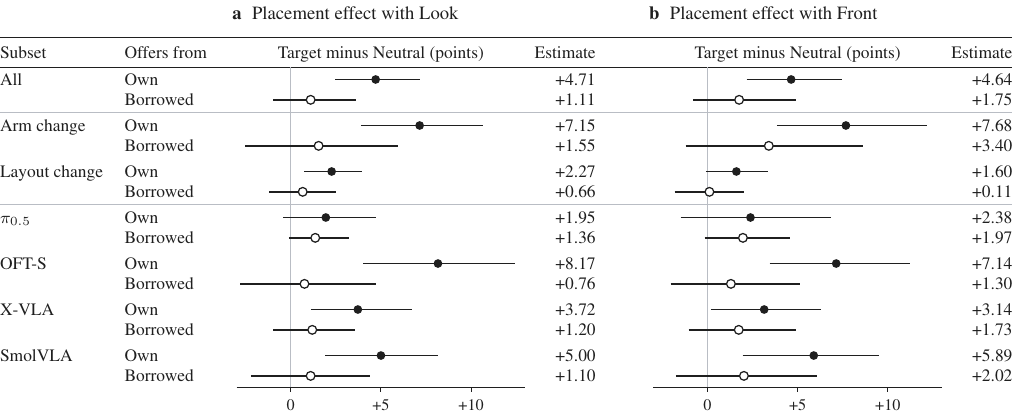}
\caption{\textbf{By policy, OFT-S has the largest Own estimate in both views.} We show Target minus Neutral as originally assigned less its mean after shuffling within policy, perturbation type, start count and clearance count. Bars give paired 95\% intervals over 10,000 resamples of 20 tasks at fixed offer probabilities.}
\label{fig:nu72d}
\end{minipage}\par\medskip

\par\noindent\begin{minipage}{\linewidth}\captionsetup{type=table,hypcap=false}\centering
\caption{\textbf{How does the budget move between policies?} Expected costs and success rates for 395 starts per policy. Views count overhead images. Commands include clearance and the subsequent approach or return. The paired difference is Target minus Neutral in percentage points at the usual deadline. Its interval varies tasks while holding assignments fixed.}\label{tab:recipientcmd72}
\small\setlength{\tabcolsep}{1.65pt}
\begin{tabular*}{\linewidth}{@{\extracolsep{\fill}}lllrrrrrr@{}}
\toprule
View & Policy & Schedule & Offers & Views & Commands & Neutral & Target & $\Delta$ [95\%]\\
\midrule
Look & $\pi_{0.5}$ & Own & 100.0 & 99.0 & 4576.0 & 75.25 & 73.75 & $-$1.50 [$-$3.25, 0.00]\\
 &  & Borrowed & 96.7 & 95.0 & 4380.7 & 73.42 & 71.75 & $-$1.67 [$-$3.38, $-$0.17]\\
 & OFT-S & Own & 100.0 & 98.0 & 4593.0 & 66.25 & 66.75 & 0.50 [$-$0.75, 2.25]\\
 &  & Borrowed & 96.7 & 95.3 & 4375.1 & 58.25 & 52.43 & $-$5.82 [$-$10.90, $-$1.47]\\
 & X-VLA & Own & 100.0 & 98.0 & 4709.2 & 77.50 & 78.60 & 1.10 [$-$0.55, 3.50]\\
 &  & Borrowed & 96.7 & 95.3 & 4336.3 & 77.83 & 76.00 & $-$1.83 [$-$5.33, 0.08]\\
 & SmolVLA & Own & 90.0 & 89.0 & 3840.0 & 61.25 & 60.25 & $-$1.00 [$-$2.75, 0.50]\\
 &  & Borrowed & 100.0 & 98.3 & 4626.1 & 59.05 & 53.68 & $-$5.37 [$-$10.28, $-$1.17]\\
\midrule
Front & $\pi_{0.5}$ & Own & 100.0 & 0.0 & 4324.0 & 75.00 & 71.75 & $-$3.25 [$-$6.25, $-$0.50]\\
 &  & Borrowed & 96.7 & 0.0 & 4355.1 & 73.17 & 69.97 & $-$3.20 [$-$6.87, $-$0.12]\\
 & OFT-S & Own & 100.0 & 0.0 & 4555.0 & 66.75 & 66.00 & $-$0.75 [$-$3.00, 0.75]\\
 &  & Borrowed & 96.7 & 0.0 & 4278.1 & 57.98 & 52.47 & $-$5.52 [$-$9.82, $-$1.98]\\
 & X-VLA & Own & 100.0 & 0.0 & 4665.4 & 77.60 & 76.80 & $-$0.80 [$-$4.05, 2.45]\\
 &  & Borrowed & 96.7 & 0.0 & 4241.3 & 77.83 & 74.92 & $-$2.92 [$-$7.08, 0.42]\\
 & SmolVLA & Own & 90.0 & 0.0 & 3845.0 & 61.00 & 60.25 & $-$0.75 [$-$3.25, 1.00]\\
 &  & Borrowed & 100.0 & 0.0 & 4514.8 & 58.98 & 53.80 & $-$5.18 [$-$9.80, $-$1.35]\\
\bottomrule
\end{tabular*}
\end{minipage}\par

\paragraph{Who receives the extra commands?}
For SmolVLA, borrowing raises the number of expected overhead images from 89.0 to 98.3. It also raises the cost of moving the hand by 786 commands. Yet Target drops from 60.25\% to 53.68\%. For OFT-S, borrowing reduces the expected image count by 2.7, while Target drops from 66.75\% to 52.43\%. The losses occur on opposite sides of the change in exposure. The shuffle in \cref{tab:placement72} fixes this quantity separately for each policy.

%% file: AirDive/AirDive_Second76.tex
\clearpage
\subsection{A second run on the same test starts}\label{app:second76}
\begin{figure}[!htbp]\centering\includegraphics[width=\linewidth]{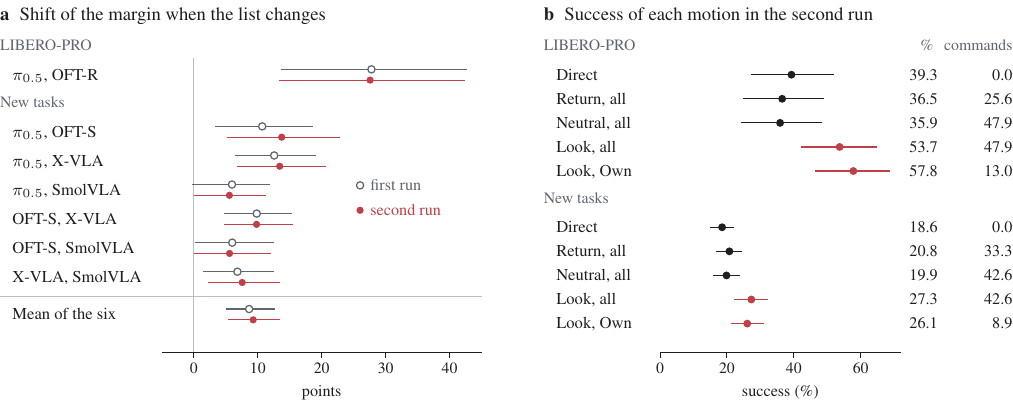}\caption{\textbf{The second run repeats the shift.} \textbf{a}, change of the lead when both policies move from the second policy's list to the first policy's. The PRO row uses the full lists and the others equal offers. \textbf{b}, success by motion, averaged over two policies on PRO and four on the new tasks. All covers every start, and Own uses the lists fitted in the first run. Commands are scripted commands per start. Lines give 95\% intervals from resampling tasks. On the new tasks both runs resample all 20 instructions together, so the lines of the first run differ slightly from \cref{tab:pcbalance72}.}\label{fig:second77}\end{figure}

We ran every test start of PRO and of Provision and Clear again. We planned this run after the first results were known. The starts, lists, limits and estimates were fixed before its first counted rollout. The test indices are the same 486 and 400 as in \cref{tab:cross72}, so the run shows whether the first results recur. It adds no unseen task. All 10,288 planned rollouts finished, 3,888 on PRO and 6,400 on the new tasks. \Cref{fig:second77} shows the main results.

\paragraph{Four arms.}
At each start a policy runs Direct, Look, Neutral and Return from one restored state with one policy seed. The seeds are new. Direct and Look are those of \cref{sec:experiments}. Neutral replays Look's clearing commands and spends the rest of Look's commands moving toward home (\cref{app:neutral71}). It must know how long Look took. Return needs no other run. It clears the camera, moves toward the same nominal pose and hands over once it is within 5\,mm and 0.03 radians, or after 60 commands. It takes no overhead image and calls no detector. It reads the front depth once for the height of the table. If the clearing move stalls, Look hands over at once and Return still moves home. We keep the lists fitted in the first run and apply them to all three motions.

\paragraph{What differs from the first run.}
On PRO the two policies now share every start. Both begin from the states recorded for $\pi_{0.5}$, which we restored on all 486 indices. OFT-R had its own resets in the first run, so its scores here reflect new states as well as new seeds. On the new tasks all four policies return to their earlier states. Two of them, X-VLA and SmolVLA, first ran on A800 SXM cards with the CUDA 13.0 build of PyTorch. They now run on A800 PCIe cards with the CUDA 12.6 build of the same version. On PRO, $\pi_{0.5}$ first ran both branches of 457 starts on SXM cards and now runs on PCIe cards. OFT-S draws no random numbers, so a new seed leaves it unchanged. Its three pairs mainly test the other policy. As an addition to the plan, we also average the three pairs without it.

\paragraph{Does the list move the lead again?}
From shared starts $\pi_{0.5}$ leads OFT-R by 53.70 points when both use its list and by 26.13 when both use OFT-R's. The list moves the lead by 27.57 points (13.37 to 42.39), against 27.78 in the first run. The shift does not need different resets.
On the new tasks, swapping equal-length lists moves the margin by 9.28 points on average (5.41 to 13.53), against 8.65. Without OFT-S the mean is 8.85, against 8.45.
OFT-S against X-VLA and X-VLA against SmolVLA change order in both runs. Borrowing a peer's list costs 13.79 points on PRO and 5.71 on the new tasks, against 13.89 and 5.35 (\cref{tab:pro76,tab:new76}). On PRO under Own, $\pi_{0.5}$ gains 100 starts and loses one, against 99 and none in the first run. OFT-R gains 81 and loses none.

\paragraph{Reach or return home?}
On PRO and the new tasks the reach wins. At equal command counts, moving home on every start (Neutral) scores 17.80 points below the reach (Look) on PRO (7.00 to 28.81) and 7.44 below it on the new tasks (3.31 to 11.63). On Goal and Long it scored 19.06 points above. Under Own the reach leads by 19.44 and 6.72 points. Under Borrowed it leads by 5.14 and 2.04, and on PRO that interval includes zero. Which motion helps depends on the tasks.

\paragraph{A return that stops on arrival.}
Return needs neither a target nor the length of another run. On every start it scores 36.52\% on PRO and 20.75\% on the new tasks. That is 2.78 points below Direct on PRO and 2.19 above it on the new tasks, and both intervals leave out zero. It stays 21.30 and 5.34 points below Look under Own. On these tasks most of Look's gain comes from reaching toward the detected target. Clearing the view and moving home does not supply it.
Return spends 25.59 commands per start on PRO and 33.30 on the new tasks. Look on every start spends 47.95 and 42.60 and takes 1.00 and 0.94 overhead images. Look under Own spends 13.00 and 8.92.

\par\smallskip\noindent\begin{minipage}{\linewidth}\centering\captionsetup{type=table,hypcap=false}
\caption{\textbf{PRO, second run from shared starts.} Success (\%) on the 486 test indices of \cref{tab:vla}. Both policies start from the states recorded for $\pi_{0.5}$. The upper block gives the lead of $\pi_{0.5}$ over OFT-R in points when both use one list. Loss is the mean cost of borrowing the peer's list. Below, All covers every start, and Own and Borrowed use the lists fitted in the first run. Commands and Views count scripted commands and overhead images per start. Neutral renders its image for equal cost and never uses it. First repeats the means of \cref{tab:cross72}. The last rows give the percentage of starts whose outcome differs between the runs. No OFT-R start has the state of its first run. Brackets give 95\% intervals from resampling the 27 tasks.}\label{tab:pro76}
\fontsize{8.6}{10.5}\selectfont\setlength{\tabcolsep}{2.6pt}\setlength{\arrayrulewidth}{.32pt}
\begin{tabular*}{\linewidth}{@{\extracolsep{\fill}}l|rr|r|r@{}}
\specialrule{.8pt}{0pt}{1pt}
Run & List of $\pi_{0.5}$ & List of OFT-R & Shift [95\%] & Loss [95\%]\\
\hline
\tabbase{First, own resets} & 51.23 [34.57, 66.87] & 23.46 [9.47, 38.27] & 27.78 [13.58, 42.80] & 13.89 [6.79, 21.40]\\
\tabalt{Second, shared starts} & 53.70 [36.63, 69.55] & 26.13 [12.55, 40.95] & \cellcolor{gainbg}27.57 [13.37, 42.39] & \cellcolor{gainbg}13.79 [6.69, 21.19]\\
\end{tabular*}
\begin{tabular*}{\linewidth}{@{\extracolsep{\fill}}ll|rr|r|r|rr@{}}
\specialrule{.8pt}{0pt}{1pt}
Motion & Starts & $\pi_{0.5}$ & OFT-R & Mean [95\%] & \tabbase{First} & Commands & Views\\
\hline
\tabbase{Direct} & \na & 59.05 & 19.55 & 39.30 [27.16, 51.95] & 38.99 & 0.00 & 0.00\\
\hline
\tabalt{Look} & All & 72.84 & 34.57 & 53.70 [42.08, 64.81] & 53.81 & 47.95 & 1.00\\
 & Own & 79.42 & 36.21 & 57.82 [46.40, 68.72] & 57.92 & 13.00 & 0.26\\
 & Borrowed & 62.35 & 25.72 & 44.03 [32.10, 56.48] & 44.03 & 13.00 & 0.26\\
\hline
\tabalt{Neutral} & All & 54.94 & 16.87 & 35.91 [24.18, 48.46] & \na & 47.95 & 1.00\\
 & Own & 58.02 & 18.72 & 38.37 [26.23, 51.13] & \na & 13.00 & 0.26\\
 & Borrowed & 58.23 & 19.55 & 38.89 [26.65, 51.55] & \na & 13.00 & 0.26\\
\hline
\tabalt{Return} & All & 55.35 & 17.70 & 36.52 [24.69, 49.07] & \na & 25.59 & 0.00\\
 & Own & 57.61 & 18.52 & 38.07 [25.82, 50.93] & \na & 6.52 & 0.00\\
 & Borrowed & 58.02 & 19.55 & 38.79 [26.54, 51.44] & \na & 6.52 & 0.00\\
\hline
\multicolumn{2}{@{}l|}{Neutral $-$ Look, All} & $-$17.90 & $-$17.70 & $-$17.80 [$-$28.81, $-$7.00] & \multicolumn{3}{r@{}}{}\\
\multicolumn{2}{@{}l|}{Neutral $-$ Look, Own} & $-$21.40 & $-$17.49 & $-$19.44 [$-$29.12, $-$10.39] & \multicolumn{3}{r@{}}{}\\
\multicolumn{2}{@{}l|}{Neutral $-$ Look, Borrowed} & $-$4.12 & $-$6.17 & $-$5.14 [$-$14.20, 2.06] & \multicolumn{3}{r@{}}{}\\
\multicolumn{2}{@{}l|}{Neutral, All $-$ Look, Own} & $-$24.49 & $-$19.34 & $-$21.91 [$-$31.38, $-$12.96] & \multicolumn{3}{r@{}}{}\\
\multicolumn{2}{@{}l|}{Return, All $-$ Direct} & $-$3.70 & $-$1.85 & $-$2.78 [$-$5.04, $-$0.72] & \multicolumn{3}{r@{}}{}\\
\multicolumn{2}{@{}l|}{Return, All $-$ Look, All} & $-$17.49 & $-$16.87 & $-$17.18 [$-$28.60, $-$6.07] & \multicolumn{3}{r@{}}{}\\
\multicolumn{2}{@{}l|}{Return, All $-$ Look, Own} & $-$24.07 & $-$18.52 & $-$21.30 [$-$31.18, $-$11.93] & \multicolumn{3}{r@{}}{}\\
\hline
\multicolumn{2}{@{}l|}{Direct, changed (\%)} & 7.00 & \na & & \multicolumn{3}{r@{}}{}\\
\multicolumn{2}{@{}l|}{Look, changed (\%)} & 16.26 & \na & & \multicolumn{3}{r@{}}{}\\
\specialrule{.8pt}{1pt}{0pt}
\end{tabular*}
\end{minipage}\par\smallskip

\paragraph{How often does one start change its outcome?}
On the new tasks Direct ends differently in the two runs on 5.50\% of the 1,600 policy--start cases and Look on 4.94\%. OFT-S draws no random numbers and repeats every outcome. $\pi_{0.5}$ changes most, on 16.75\% and 11.50\%. For X-VLA and SmolVLA the shares mix new seeds with another card type and CUDA build, and we cannot separate the two. On PRO only $\pi_{0.5}$ repeats its own states. Its shares are 7.00\% for Direct and 16.26\% for Look, on 486 starts that mostly changed card type.
Single starts flip, yet the shift from exchanging lists keeps its sign on both panels.

\par\smallskip\noindent\begin{minipage}{\linewidth}\centering\captionsetup{type=table,hypcap=false}
\caption{\textbf{Provision and Clear, second run.} Success (\%) at 300 commands on the 400 starts of \cref{tab:cross72}. The upper block gives the lead of A over B in points at equal offers, with the first run from \cref{tab:pcbalance72}. The other columns follow \cref{tab:pro76}. The changed outcomes of X-VLA and SmolVLA mix new seeds with another card type and CUDA build. Brackets give 95\% intervals from resampling the 20 instructions without fixing the mix of the two families.}\label{tab:new76}
\fontsize{8.6}{10.5}\selectfont\setlength{\tabcolsep}{2.2pt}\setlength{\arrayrulewidth}{.32pt}
\begin{tabular*}{\linewidth}{@{\extracolsep{\fill}}ll|r|rr|rr|r@{}}
\specialrule{.8pt}{0pt}{1pt}
& & & \multicolumn{2}{c|}{\tabbase{First run}} & \multicolumn{2}{c|}{\tabalt{Second run}} & \\
A & B & Offers & A's list & B's list & A's list & B's list & Shift in the second run [95\%]\\
\hline
$\pi_{0.5}$ & OFT-S & 90 & 59.95 & 49.25 & 62.49 & 48.75 & 13.74 [5.15, 22.88]\\
$\pi_{0.5}$ & X-VLA & 80 & 59.57 & 47.00 & 61.42 & 48.00 & 13.42 [6.72, 20.74]\\
$\pi_{0.5}$ & SmolVLA & 60 & 58.46 & 52.50 & 60.31 & 54.75 & 5.56 [0.09, 11.30]\\
OFT-S & X-VLA & 80 & \textbf{6.83} & \textbf{$-$3.00} & \textbf{6.06} & \textbf{$-$3.75} & 9.81 [4.75, 15.56]\\
OFT-S & SmolVLA & 60 & 7.75 & 1.75 & 7.33 & 1.75 & 5.58 [0.00, 12.00]\\
X-VLA & SmolVLA & 60 & \textbf{6.31} & \textbf{$-$0.50} & \textbf{6.56} & \textbf{$-$1.00} & 7.56 [2.19, 13.44]\\
\hline
\multicolumn{3}{@{}l|}{Mean shift of all six pairs} & \multicolumn{2}{c|}{8.65} & \multicolumn{2}{c|}{} & \cellcolor{gainbg}9.28 [5.41, 13.53]\\
\multicolumn{3}{@{}l|}{Mean shift without OFT-S} & \multicolumn{2}{c|}{8.45} & \multicolumn{2}{c|}{} & 8.85 [4.34, 13.40]\\
\end{tabular*}
\begin{tabular*}{\linewidth}{@{\extracolsep{\fill}}ll|rrrr|r|r|rr@{}}
\specialrule{.8pt}{0pt}{1pt}
Motion & Starts & $\pi_{0.5}$ & OFT-S & X-VLA & SmolVLA & Mean [95\%] & \tabbase{First} & Commands & Views\\
\hline
\tabbase{Direct} & \na & 58.00 & 6.25 & 5.75 & 4.25 & 18.56 [15.00, 22.06] & 17.56 & 0.00 & 0.00\\
\hline
\tabalt{Look} & All & 76.00 & 14.50 & 11.00 & 7.75 & 27.31 [22.13, 32.31] & 28.25 & 42.60 & 0.94\\
 & Own & 70.36 & 14.75 & 12.25 & 7.00 & 26.09 [21.11, 31.04] & 25.26 & 8.92 & 0.20\\
 & Borrowed & 61.83 & 7.98 & 6.88 & 4.81 & 20.38 [16.50, 24.18] & 19.91 & 8.92 & 0.20\\
\hline
\tabalt{Neutral} & All & 62.75 & 6.00 & 6.75 & 4.00 & 19.88 [15.81, 24.00] & \na & 42.60 & 0.94\\
 & Own & 61.46 & 6.25 & 5.75 & 4.00 & 19.37 [15.54, 23.06] & \na & 8.92 & 0.20\\
 & Borrowed & 57.67 & 5.95 & 5.57 & 4.17 & 18.34 [14.72, 22.03] & \na & 8.92 & 0.20\\
\hline
\tabalt{Return} & All & 66.00 & 5.25 & 7.75 & 4.00 & 20.75 [16.69, 24.56] & \na & 33.30 & 0.00\\
 & Own & 62.36 & 5.25 & 6.00 & 4.25 & 19.46 [15.64, 23.08] & \na & 6.32 & 0.00\\
 & Borrowed & 58.58 & 5.73 & 5.99 & 4.17 & 18.62 [14.93, 22.21] & \na & 6.32 & 0.00\\
\hline
\multicolumn{2}{@{}l|}{Neutral $-$ Look, All} & $-$13.25 & $-$8.50 & $-$4.25 & $-$3.75 & $-$7.44 [$-$11.63, $-$3.31] & \multicolumn{3}{r@{}}{}\\
\multicolumn{2}{@{}l|}{Neutral $-$ Look, Own} & $-$8.89 & $-$8.50 & $-$6.50 & $-$3.00 & $-$6.72 [$-$10.16, $-$3.74] & \multicolumn{3}{r@{}}{}\\
\multicolumn{2}{@{}l|}{Neutral $-$ Look, Borrowed} & $-$4.17 & $-$2.02 & $-$1.31 & $-$0.64 & $-$2.04 [$-$3.46, $-$0.76] & \multicolumn{3}{r@{}}{}\\
\multicolumn{2}{@{}l|}{Neutral, All $-$ Look, Own} & $-$7.61 & $-$8.75 & $-$5.50 & $-$3.00 & $-$6.21 [$-$9.90, $-$2.79] & \multicolumn{3}{r@{}}{}\\
\multicolumn{2}{@{}l|}{Return, All $-$ Direct} & 8.00 & $-$1.00 & 2.00 & $-$0.25 & 2.19 [0.63, 3.88] & \multicolumn{3}{r@{}}{}\\
\multicolumn{2}{@{}l|}{Return, All $-$ Look, All} & $-$10.00 & $-$9.25 & $-$3.25 & $-$3.75 & $-$6.56 [$-$10.63, $-$2.75] & \multicolumn{3}{r@{}}{}\\
\multicolumn{2}{@{}l|}{Return, All $-$ Look, Own} & $-$4.36 & $-$9.50 & $-$4.50 & $-$3.00 & $-$5.34 [$-$8.91, $-$2.25] & \multicolumn{3}{r@{}}{}\\
\hline
\multicolumn{2}{@{}l|}{Direct, changed (\%)} & 16.75 & 0.00 & 4.00 & 1.25 & 5.50 [4.12, 7.13] & \multicolumn{3}{r@{}}{}\\
\multicolumn{2}{@{}l|}{Look, changed (\%)} & 11.50 & 0.00 & 4.00 & 4.25 & 4.94 [3.06, 6.81] & \multicolumn{3}{r@{}}{}\\
\specialrule{.8pt}{1pt}{0pt}
\end{tabular*}
\end{minipage}\par\smallskip

%% file: AirDive/AirDive_Prospect72.tex
\section{Choosing a policy to recalibrate before evaluating new tasks}\label{app:future71}
\begin{figure}[p]
\centering\includegraphics[width=\linewidth]{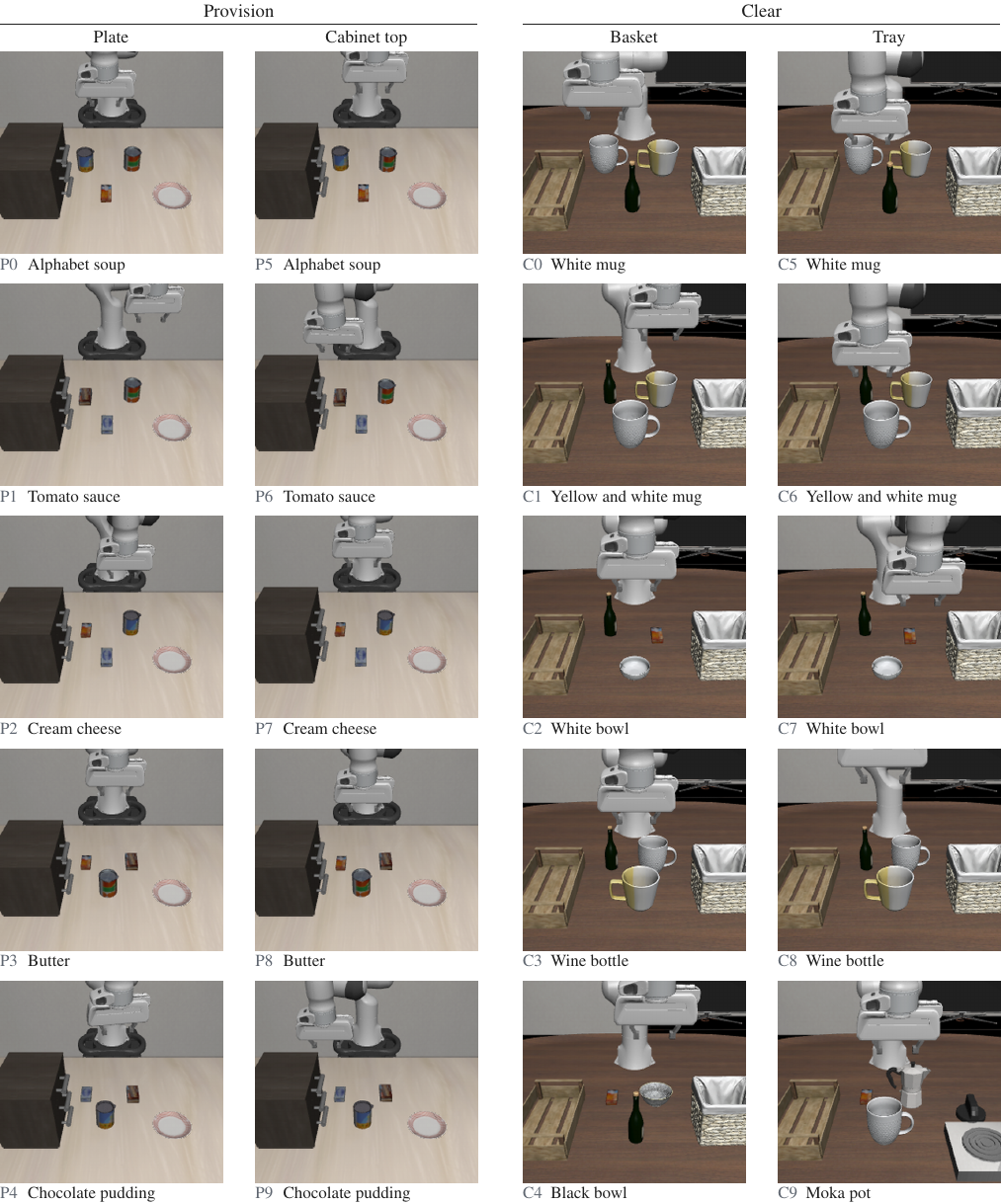}
\caption{\textbf{The twenty new tasks.} Each column has one destination. The images show the first arm variant before any policy action, rendered upright after ten settling commands with the CPU simulator during task construction, then cropped and brightened. P and C identify commands in this section.}\label{fig:families71}
\end{figure}

\subsection{Task construction and screening}
\paragraph{New object and destination pairs.}
Provision crosses alphabet soup, tomato sauce, cream cheese, butter and chocolate pudding with a plate and the top of the cabinet. Clear crosses two mugs, a white bowl and a wine bottle with a basket and a tray, then adds a black bowl for the basket and a moka pot for the tray. Each scene has three movable items. We use the existing LIBERO-Plus simulator and native predicates. We select the Goal action statistics for Provision and Long statistics for Clear when a checkpoint requires a suite label. All four policies have used the LIBERO domain.

We compared the instructions and goal predicates with 17,374 local task files, including variants. After removing instance numbers, none specified the same target relation or had an identical normalized command. These are narrow checks. One example in the PRO sources uses a very similar instruction about putting soup on a cabinet. It points to a drawer region. Our command names the cabinet top and uses the top surface. The checks say nothing about pretraining overlap.

\paragraph{Starts.}
For each instruction we vary either the initial arm or the object layout (\cref{fig:families71}). Arm changes use a permutation of 500 existing pose identifiers without reuse. Layout changes keep the nominal pose and cyclically shift all three objects, alternating between the two shifts, then add independent uniform position jitter within 14\,mm along each horizontal axis. We retain the first 18 physically eligible starts of each type. We reserve the first eight for calibration and the other ten for testing. Each group has a fixed camera and a common task seed.

Each proposal must start within joint limits, keep every movable object on the table, avoid robot contact and leave the task unsolved through ten settling steps. We allow at most 8\,mm of horizontal drift and 2\,mm of positional span in the final three samples. A changed arm must end more than 5\,mm from its nominal position. The input check accepted 720 of 729 proposals. All nine exclusions were arm variants. Seven had early contacts, five had robot contacts and three exceeded the drift limit. These categories overlap. We did not filter on visibility, detector output or outcomes.

\paragraph{Predicate checks.}
For each of the 20 nominal tasks we placed the target just above its destination and let it settle. The target had to contact the receiving surface, satisfy the native predicate and avoid robot contact on the last ten of 20 steps. All 20 passed. No such placement enters the evaluation. Plate and cabinet tasks require contact. The native container test checks whether the object's origin lies in a site volume. We require contact for the construction check and keep the original predicate for scoring. A momentary hit can occur before release.

\subsection{What is known at each decision?}
\paragraph{Before new policy runs.}
The history contains the four shared checkpoints at their usual command limits. From Spatial and Object we forecast no purchases. The first retrospective test on Goal and Long missed the gain of OFT-S (\cref{app:price70}). We then used Goal and Long as the source, kept the same five-point price, and fixed OFT-S as the only purchase before evaluating Provision or Clear. The decision is a new use of a rule designed with the two earlier panels in hand. The archive preserves the source calculation, the physical screen, the two input lists and their digests. Local file hashes provide a consistency check without independent timestamps.

\paragraph{After calibration.}
Each possible recipient sees all eight paired calibration starts from each of its three peers. The recipient gets only its first four pairs per group if selected. Pool ranks by summed peer gains. The purchased schedule ranks by that recipient's own gains. At most ten groups with strictly positive gains receive an offer. We split the last slots uniformly over ties. We compute these offer probabilities before running on the other 400 starts. The four recipient comparisons use overlapping records. An evaluator collecting the entire panel from scratch would need $320\times4\times2=2{,}560$ calibration runs. The price comparison assumes an existing archive of 1,920 executions per recipient. Those records are also useful for testing counterfactual choices.

\paragraph{After evaluation.}
Every held-out start receives both Direct and Look for all four policies. The assigned order alternates by rank within each policy and group. Each test group has five starts in each order. Each episode ends on the first native hit or after 450 commands. Success by 300 is primary. We keep the same fitted assignments for all secondary endpoints. With offer probability $w$, we score $y+w(z-y)$ from the two measured outcomes. A mixture of offers uses no additional simulator executions.

\Cref{fig:PolicyPairs77a} shows a test start that two policies solve only with Look.

\sheetplate{AirDive_Runs77}{9}{\textbf{After Look, OFT-S and $\pi_{0.5}$ put the soup on the plate.} Two policies on the same test start of the new tasks (command P0, layout start 8, counted from zero). With Direct the policy controls every step. With Look a script takes an overhead view and moves the hand above the named object before the policy takes over. The word under each frame of Look says which of the two moves the arm. Frames are in time order, evenly spaced from the start to the first success or the limit of 300 steps, then cropped at the bottom and brightened. Alone, OFT-S puts the can down short of the plate and tips it over, and $\pi_{0.5}$ hovers about 10\,cm to the side of the can. After both successes the goal holds through all hold and release steps. For each policy we show the first test start that only Look solves (\cref{fig:PolicyPairs77a,fig:PolicyPairs77b}), and over all policies the first two that only Direct solves (\cref{fig:PolicyPairs77c}). We made the frames of these figures by replaying the recorded commands.}{fig:PolicyPairs77a}

\subsection{The calibration inputs}
The two branches start from the same settled state in all 1,280 calibration pairs. We observed small differences in rendering. The two RGB inputs agree byte for byte in 1,249 pairs and the assigned device changes within 44. Calibration required 2,669 starts of the execution program. Eleven stopped during scene loading and 98 were interrupted. Each trajectory contributes once.

\paragraph{Three unavailable inputs in the original run.}
The simulator lacked two asset dependencies for the tray and white bowl. Three $\pi_{0.5}$ runs reached the original limit of three loading failures before the policy received an observation. We kept the first completed trajectory and recorded a technical amendment before collecting the rest. Restoring the original assets allowed one separate completion of each missing branch. We retained their original starts and policy seeds. Both branches needed this repair on the first layout change for moving the white bowl into the tray (C7). On the first arm change for moving the wine bottle into the basket (C3), only Direct needed it. On the latter start, Look therefore finished first. Every other calibration pair followed its assigned order.

\paragraph{How much does a schedule depend on the inputs?}
The main fit includes all three recovered observations. The recipient never contributes to its own peer pool. With eight pairs from each of three peers, every pool fills all ten slots. With four pairs from the recipient, $\pi_{0.5}$ fills ten slots, OFT-S eight, X-VLA nine and SmolVLA five. The forecast from Goal and Long replaces only the OFT-S schedule. Its 38 group slots imply 380 expected offers on the test starts. Random also averages 380. Using Pool for every policy gives 400, and using four pairs from each recipient gives 320.

\sheetplate{AirDive_Plots77}{12}{\textbf{A zero net gain can hide two changes of outcome.} Counts combine the eight arm and eight layout starts for each calibration command. For example, when moving sauce onto the plate (P1), $\pi_{0.5}$ succeeds 14 times with either branch. One failure becomes a success and one success becomes a failure. P denotes Provision and C denotes Clear.}{fig:calpairs72}

\sheetplate{AirDive_Plots77}{13}{\textbf{What is available at the time of fitting?} Each number gives rescues minus disruptions on all eight calibration pairs in a group. The two bars show the probabilities of offering Look from a fit to all three peers (upper) or just the first four pairs of the recipient (lower). No bar means probability zero. For C2 with an arm perturbation, OFT-S records three more disruptions than rescues, while $\pi_{0.5}$ records three more rescues.}{fig:calmap72}

\begin{table}[!htbp]\centering
\caption{\textbf{What changes when the robot takes a look?} Direct and Look are two executions from each start. Both and neither count agreement. Rescue and disruption count successes unique to Look and Direct, respectively. Net is rescues minus disruptions. The full calibration panel includes the three repaired entries. The 300-command limit applies to both branches.}\label{tab:branch72}
\small\setlength{\tabcolsep}{2.65pt}
\begin{tabular*}{\linewidth}{@{\extracolsep{\fill}}llrrrrrrrr@{}}
\toprule
Split & Policy & Pairs & Direct & Look & Both & Rescue & Disrupt & Neither & Net\\
\midrule
Calibration & $\pi_{0.5}$ & 320 & 175 & 245 & 160 & 85 & 15 & 60 & 70\\
 & OFT-S & 320 & 20 & 47 & 14 & 33 & 6 & 267 & 27\\
 & X-VLA & 320 & 21 & 37 & 6 & 31 & 15 & 268 & 16\\
 & SmolVLA & 320 & 16 & 25 & 10 & 15 & 6 & 289 & 9\\
\midrule
Test & $\pi_{0.5}$ & 400 & 223 & 310 & 197 & 113 & 26 & 64 & 87\\
 & OFT-S & 400 & 25 & 58 & 17 & 41 & 8 & 334 & 33\\
 & X-VLA & 400 & 19 & 50 & 8 & 42 & 11 & 339 & 31\\
 & SmolVLA & 400 & 14 & 34 & 9 & 25 & 5 & 361 & 20\\
\bottomrule
\end{tabular*}
\end{table}

\paragraph{Leave the three inputs unknown.}
We refit the same schedules for each of the eight binary assignments to the unavailable calibration outcomes. We then leave both outcomes on each affected start unknown, giving 16 assignments. Each calculation uses exactly the same observed test outcomes and the same choice of recipient. The extrema answer a missing-data question at fixed test inputs. The bootstrap intervals instead vary the mix of instructions at the measured fit.
\begin{table}[!htbp]\centering
\caption{\textbf{Sensitivity to the original loading limit.} Net changes in successes per 100, including the stated cost of additional trials. Minimum and maximum range over all assignments. Measured uses the supplementary completions. The random policy costs the same as the specified choice.}\label{tab:loader72}
\small\setlength{\tabcolsep}{3pt}
\begin{tabular*}{\linewidth}{@{\extracolsep{\fill}}lrlrrr@{}}
\toprule
Unknown & Fits & Comparison & Minimum & Measured & Maximum\\
\midrule
Three branches & 8 & OFT-S vs. Pool & $-$0.500 & $-$0.500 & $-$0.500\\
 & 8 & OFT-S vs. random & $-$0.261 & $-$0.257 & $-$0.257\\
 & 8 & All four vs. Pool & $-$0.974 & $-$0.974 & $-$0.955\\
\midrule
Two pairs & 16 & OFT-S vs. Pool & $-$0.500 & $-$0.500 & $-$0.500\\
 & 16 & OFT-S vs. random & $-$0.261 & $-$0.257 & $-$0.257\\
 & 16 & All four vs. Pool & $-$0.974 & $-$0.974 & $-$0.955\\
\bottomrule
\end{tabular*}
\end{table}

\paragraph{Do the two branches start in the same state?}
For each of 720 distinct simulator starts, all eight executions restore the specified state and agree on the settled simulator state. The paired runs use the same policy seed. Task construction uses a separate CPU simulation. Its input bytes agree for all 720 starts, but its state after settling matches the execution digest on 0 starts. The largest difference in end-effector position is $9.04\times10^{-16}$\,m. We do not have the complete settled coordinates from construction to bound deviations of other objects.

We compare the 20 CPU previews in \cref{fig:families71} with the corresponding $\pi_{0.5}$ Direct scenes. The mean absolute channel difference is 1.14 on a 0--255 scale, with a maximum of 111. Each policy sees its own rendering. Initial RGB from both cameras matches across all eight branches on 301 of 320 calibration starts and 376 of 400 test starts.

\begin{table}[!htbp]\centering
\caption{\textbf{Differences between the first images in Direct and Look.} Changed counts policy--start pairs with any pixel difference. The last two columns give the maximum number of different pixels in any one image pair and the largest absolute channel difference. Both images are captured before the first command.}\label{tab:rgb72}
\small\setlength{\tabcolsep}{3pt}
\begin{tabular*}{\linewidth}{@{\extracolsep{\fill}}llrrrr@{}}
\toprule
Split & Camera & Pairs & Changed & Pixels & Channel\\
\midrule
Calibration & Scene & 1,280 & 31 & 2 & 1\\
 & Wrist & 1,280 & 5 & 5 & 1\\
Test & Scene & 1,600 & 41 & 2 & 1\\
 & Wrist & 1,600 & 5 & 1 & 1\\
\bottomrule
\end{tabular*}
\end{table}

\paragraph{Interrupted executions.}
We recorded 3,264 test attempts for 3,200 completed executions. In 56 cases the execution used more than one attempt. We used each completed outcome once.

As a post hoc check we allow either branch of a flagged test pair to take either binary value. For pair $i$, let $w_i$ be the difference between the offer probabilities under two schedules. Its contribution to the observed contrast is $100w_i(z_i-y_i)/1600$. Replacing that contribution by $\pm100|w_i|/1600$ gives the two extremes. We keep the fitted schedules and price fixed. These are finite-sample bounds on sensitivity to replacing outcomes (\cref{tab:interrupt72}).
\begin{table}[!htbp]\centering
\caption{\textbf{Could the flagged pairs change either comparison?} Each row allows arbitrary outcomes on the indicated test pairs. Each comparison counts pairs with different offer probabilities (Active) and gives lower and upper bounds on net return in points at the stated price. The same pair can have several flags.}\label{tab:interrupt72}
\small\setlength{\tabcolsep}{2.45pt}
\begin{tabular*}{\linewidth}{@{\extracolsep{\fill}}lrrrrrrr@{}}
\toprule
Flag & Pairs & Active & Pool min & Pool max & Active & Random min & Random max\\
\midrule
Resumed pair & 56 & 10 & $-$1.13 & 0.13 & 25 & $-$0.86 & 0.37\\
Different initial RGB & 43 & 0 & $-$0.50 & $-$0.50 & 0 & $-$0.26 & $-$0.26\\
Different device & 25 & 4 & $-$0.75 & $-$0.25 & 11 & $-$0.52 & 0.00\\
\midrule
Any of the three & 97 & 10 & $-$1.13 & 0.13 & 25 & $-$0.86 & 0.37\\
\bottomrule
\end{tabular*}
\end{table}

\paragraph{The choice and the schedule.}
The forecast decides whether to collect new data for a recipient. Forming a schedule in this experiment always uses data on the new tasks. The other three policies supply eight pairs per group. For a recipient selected by the forecast, we replace the pooled schedule with one computed on its first four pairs per group. In contrast, Own in the last panel of \cref{tab:cross72} uses all eight recipient pairs.

The four individual gains over Pool average +4.03 points on the new tasks. The OFT-S gain does not exceed the five-point charge. Among the other three policies, $\pi_{0.5}$ and X-VLA exceed five points. We use the same 1,600 pairs for all of these comparisons. The four decisions about collecting data share this one test set.

\paragraph{Aggregation and uncertainty.}
Each score averages ten test starts per group, two perturbations per instruction, ten instructions per family and the four recipients. We charge five points for one purchase when reporting a single recipient. For the mean over four recipients the same purchase costs 1.25 points. If the measured gain of OFT-S is $g$ points and the mean of the four gains is $\bar g$, the fixed choice beats buying nothing by $(g-5)/4$ and beats one uniform purchase by $(g-\bar g)/4$. These are two different questions.

We draw ten whole instructions with replacement within each family using PCG64 seed 20261228. We keep the two perturbations, four policies and both branches together. We report the 2.5th and 97.5th percentiles of 10,000 paired differences. The intervals vary the instructions within two fixed families. They do not measure variation across new families or new checkpoints. In a separate calculation, we sample the five or six object identities per family with replacement and retain all commands for each sampled object, renormalizing within that family. All sensitivity analyses are descriptive.

\begin{table}[!htbp]\centering
\caption{\textbf{Reset agreement.} Pairs compare the two branches within one policy. All eight requires agreement of every policy and branch at that start. Device index records the worker's card number, which can recur on different hosts. State, scene and images are checked separately.}\label{tab:pairF71}
\small\setlength{\tabcolsep}{3pt}
\begin{tabular*}{\linewidth}{@{\extracolsep{\fill}}llrrrr@{}}
\toprule
Split & Field & Identical & Pairs & All eight & Starts\\
\midrule
Calibration & Settled state & 1,280 & 1,280 & 320 & 320\\
Calibration & Scene & 1,280 & 1,280 & 320 & 320\\
Calibration & Scene RGB & 1,249 & 1,280 & 304 & 320\\
Calibration & Wrist RGB & 1,275 & 1,280 & 314 & 320\\
Calibration & Both RGB & 1,249 & 1,280 & 301 & 320\\
Calibration & Device index & 1,236 & 1,280 & 0 & 320\\
\midrule
Test & Settled state & 1,600 & 1,600 & 400 & 400\\
Test & Scene & 1,600 & 1,600 & 400 & 400\\
Test & Scene RGB & 1,559 & 1,600 & 380 & 400\\
Test & Wrist RGB & 1,595 & 1,600 & 392 & 400\\
Test & Both RGB & 1,557 & 1,600 & 376 & 400\\
Test & Device index & 1,575 & 1,600 & 0 & 400\\
\bottomrule
\end{tabular*}
\end{table}

\begin{table}[!htbp]\centering
\caption{\textbf{Success and view use on 400 test starts per policy.} Offers and views sum over 1,600 cases. Always spends outside the ten-group budget. Borrowed averages the schedules of the three peers. Pool fits after combining the same records. Shared fits on all four, including the recipient. Old perturbation uses no outcomes from these tasks.}\label{tab:scoresF71}
\small\setlength{\tabcolsep}{3pt}
\begin{tabular*}{\linewidth}{@{\extracolsep{\fill}}lrrrrrrr@{}}
\toprule
Schedule & $\pi_{0.5}$ & OFT-S & X-VLA & SmolVLA & Mean & Offers & Views\\
\midrule
Direct & 55.75 & 6.25 & 4.75 & 3.50 & 17.56 & 0.0 & 0.0\\
Always & 77.50 & 14.50 & 12.50 & 8.50 & 28.25 & 1600.0 & 1508.0\\
Uniform & 61.19 & 8.31 & 6.69 & 4.75 & 20.23 & 400.0 & 377.0\\
Old perturbation & 61.88 & 8.88 & 4.75 & 3.50 & 19.75 & 200.0 & 177.0\\
Borrowed & 60.67 & 7.98 & 6.61 & 4.39 & 19.91 & 330.0 & 321.0\\
Pool & 60.58 & 11.00 & 7.13 & 5.25 & 20.99 & 400.0 & 385.7\\
One at random & 62.02 & 11.75 & 8.41 & 5.81 & 22.00 & 380.0 & 367.1\\
OFT-S & 60.58 & 14.00 & 7.13 & 5.25 & 21.74 & 380.0 & 365.7\\
Own (four pairs) & 66.31 & 14.00 & 12.25 & 7.50 & 25.02 & 320.0 & 311.3\\
Own (eight pairs) & 67.79 & 14.75 & 11.50 & 7.00 & 25.26 & 330.0 & 321.0\\
Shared & 65.88 & 13.00 & 8.88 & 5.38 & 23.28 & 400.0 & 386.0\\
\bottomrule
\end{tabular*}
\end{table}

\paragraph{A schedule without target data.}
On Goal and Long, all four policies favor arm perturbations over layout changes. Only $\pi_{0.5}$ and OFT-S have positive mean calibration gains on the arm groups. The source rule offers Look with probability one half on those arm groups for these two policies. It makes no other offers on Provision and Clear. This rule requires the group label and no policy runs on the new tasks. It changes the score by +2.19 (1.06 to 3.47) relative to Direct and +0.31 ($-$0.25 to 0.94) relative to a uniform allocation of the same expected size. Both rules offer 200 interventions in expectation, split equally between these two policies. The uniform rule here gives each of their groups probability one quarter. Giving one quarter to all four policies would cost 400 offers.

\begin{table}[!htbp]\centering
\caption{\textbf{Payoffs by recipient.} The first forecasts use Spatial and Object (S/O), then Goal and Long (G/L). The next five columns are the measured changes over pooling, before cost, on all new tasks and on each subset. Net charges five points. The two older forecasts each average 70 overlapping fits. The new score uses one fixed fit.}\label{tab:recvF71}
\small\setlength{\tabcolsep}{2.0pt}
\begin{tabular*}{\linewidth}{@{\extracolsep{\fill}}lrrrrrrrr@{}}
\toprule
Recipient & S/O & G/L & All & Provision & Clear & Arm & Layout & Net [95\%]\\
\midrule
$\pi_{0.5}$ & $-$1.46 & $-$1.95 & 5.73 & 8.50 & 2.96 & 6.46 & 5.00 & 0.73 [$-$5.40, 6.44]\\
OFT-S & 1.82 & 8.44 & 3.00 & 1.50 & 4.50 & 0.00 & 6.00 & $-$2.00 [$-$5.00, 1.50]\\
X-VLA & $-$1.41 & 2.36 & 5.13 & 7.75 & 2.50 & $-$0.75 & 11.00 & 0.13 [$-$3.50, 3.88]\\
SmolVLA & $-$2.10 & 4.88 & 2.25 & 4.50 & 0.00 & 2.50 & 2.00 & $-$2.75 [$-$5.00, 0.75]\\
\bottomrule
\end{tabular*}
\end{table}

\begin{table}[!htbp]\centering
\caption{\textbf{Net returns under changes in fitting and exposure.} Chosen pays for OFT-S, random pays for one uniformly chosen policy. Arm only calibrates the same recipient on the 20 arm groups at half the price. Fixed ties uses manifest order. Objects resamples source objects. The last columns thin offers to a common expected number of test views per recipient and report the total and the paired net return.}\label{tab:matchF71}
\small\setlength{\tabcolsep}{2.0pt}
\begin{tabular*}{\linewidth}{@{\extracolsep{\fill}}lrrrr@{}}
\toprule
Comparison & Net [95\%] & Objects & Views & Matched [95\%]\\
\midrule
Chosen vs. Pool & $-$0.50 [$-$1.25, 0.38] & [$-$1.17, 0.24] & 365.7 & $-$0.26 [$-$1.13, 0.83]\\
Chosen vs. random & $-$0.26 [$-$1.01, 0.62] & [$-$0.98, 0.69] & 351.6 & $-$0.09 [$-$1.02, 1.02]\\
All four vs. Pool & $-$0.97 [$-$2.91, 0.90] & [$-$3.09, 0.57] & 309.3 & $-$0.51 [$-$2.27, 1.23]\\
Arm only vs. Pool & $-$0.63 [$-$0.81, $-$0.44] & [$-$0.81, $-$0.44] & 315.7 & 0.23 [$-$0.64, 1.52]\\
70 fits vs. Pool & $-$0.42 [$-$1.17, 0.46] & [$-$1.08, 0.29] & 361.5 & $-$0.12 [$-$1.03, 0.99]\\
Fixed ties vs. Pool & $-$0.50 [$-$1.25, 0.38] & [$-$1.17, 0.24] & 368.0 & $-$0.26 [$-$1.13, 0.83]\\
\bottomrule
\end{tabular*}
\end{table}

\paragraph{How to read sensitivity checks.}
The primary fit uses calibration ranks 0 through 3 for a purchase. Taking every four of eight common ranks puts the net return over Pool between $-$0.94 and $-$0.31 points. It exceeds zero for 0 of the 70 fits. They share test cases and many calibration starts. The first fit remains the stated decision. Matching uses the observed test view counts and so is an offline check. It multiplies the offer probabilities on the heavier side by the ratio of the two expected counts. It cannot equalize every realized draw or its path length.

The primary comparison changes an expected 14.0 outcomes from failure to success and 2.0 from success to failure across 1,600 cases. We use the same uniform variate to realize both offers in each group. This convention fixes the gross counts. Other couplings can give the same difference with different counts.

\Cref{fig:PolicyPairs77c} shows the first two test starts that succeed only with Direct.

\sheetplate{AirDive_Runs77}{11}{\textbf{Look can disrupt a run that the policy solves alone.} Two test starts with OFT-S, drawn as in \cref{fig:PolicyPairs77a}, command P0 from layout start 10 and command P1 from layout start 11. Frames are in time order. Direct succeeds at steps 90 and 89, and the goal holds through all hold and release steps. With Look the script moves the hand above the named can, but the can still stands on the table at step 300. Neither run with Look succeeds by step 450. Among its 400 test starts, OFT-S has eight that succeed only with Direct and 41 that succeed only with Look (\cref{tab:branch72}).}{fig:PolicyPairs77c}

\subsection{Keeping the earlier records after buying}
The primary comparison uses only the recipient's four pairs per group after purchase. An evaluator can keep the peer records. We fixed three ways to combine the new pairs and the peers' 24 pairs before seeing the test outcomes. Weighting each pair equally gives the recipient weight $1/7$. Weighting each policy equally gives $1/4$. Giving the purchase and the entire archive equal weight gives $1/2$. We rank the combined gains, applying the same threshold and tie rule (\cref{tab:mixF71}). Each method selects the same recipient and pays the same price.

\begin{table}[!htbp]\centering
\caption{\textbf{Combining a purchase with the same archive.} Score and expected test views use the specified recipient weight. Net compares with pooling at no additional charge. The last column compares with a random purchase at the same weight and price.}\label{tab:mixF71}
\small\setlength{\tabcolsep}{3pt}
\begin{tabular*}{\linewidth}{@{\extracolsep{\fill}}lrrrr@{}}
\toprule
Weight & Score & Views & Net [95\%] & Chosen vs. random [95\%]\\
\midrule
$1/7$ & 20.99 & 385.7 & $-$1.25 [$-$1.25, $-$1.25] & $-$0.14 [$-$0.31, 0.01]\\
$1/4$ & 21.22 & 385.7 & $-$1.02 [$-$1.31, $-$0.50] & $-$0.25 [$-$0.73, 0.29]\\
$1/2$ & 21.74 & 385.7 & $-$0.50 [$-$1.25, 0.38] & $-$0.13 [$-$0.71, 0.57]\\
1 & 21.74 & 365.7 & $-$0.50 [$-$1.25, 0.38] & $-$0.26 [$-$1.01, 0.62]\\
\bottomrule
\end{tabular*}
\end{table}

\paragraph{What happens if all checkpoints have records?} We separately fit each policy to eight pairs per group. \Cref{tab:marginF71} exchanges these schedules. The policy at the left of each row is the first in the margin. 3 of 12 ordered exchanges have multiple optimal choices at positive calibration ties. The test margin takes both strict signs in 0 exchanges. These extrema use held-out outcomes only to measure sensitivity.

\begin{table}[!htbp]\centering
\caption{\textbf{All exchanges on new instructions.} The first two scores use A's schedule for both policies, the next two use B's. The shift is A's lead under A's schedule minus A's lead under B's. The last columns count distinct positive-gain calibration optima for each policy.}\label{tab:marginF71}
\small\setlength{\tabcolsep}{1.75pt}
\begin{tabular*}{\linewidth}{@{\extracolsep{\fill}}llrrrrrrr@{}}
\toprule
A & B & A on A & B on A & A on B & B on B & Shift [95\%] & $n_A$ & $n_B$\\
\midrule
$\pi_{0.5}$ & OFT-S & 67.79 & 6.68 & 64.00 & 14.75 & 11.86 [4.28, 19.61] & 7 & 1\\
$\pi_{0.5}$ & X-VLA & 67.79 & 6.07 & 58.50 & 11.50 & 14.71 [8.18, 21.25] & 7 & 1\\
$\pi_{0.5}$ & SmolVLA & 67.79 & 5.18 & 59.50 & 7.00 & 10.11 [2.96, 17.00] & 7 & 1\\
OFT-S & X-VLA & 14.75 & 7.25 & 8.50 & 11.50 & 10.50 [5.00, 16.50] & 1 & 1\\
OFT-S & SmolVLA & 14.75 & 4.50 & 8.75 & 7.00 & 8.50 [2.25, 16.01] & 1 & 1\\
X-VLA & SmolVLA & 11.50 & 3.50 & 6.50 & 7.00 & 8.50 [3.00, 14.50] & 1 & 1\\
\bottomrule
\end{tabular*}
\end{table}

\subsection{First hit, hold and release}
The simulator returns success as soon as the predicate holds. We then command no pose change for 20 steps with the final gripper command. We command the hand to open for the next 50 steps, adding an upward command on steps 11 through 30 of those 50. We record the predicate at every step and compare it with a separate call to the success checker. We measure the actual vertical displacement and final finger spread. An upward command need not produce the intended rise. Neither this motion nor success at the end establishes physical separation.

\Cref{fig:PolicyPairs77b} shows two runs that reach the goal and then lose it for some steps.

\sheetplate{AirDive_Runs77}{10}{\textbf{A goal reached once can be lost again.} Two more test starts, drawn as in \cref{fig:PolicyPairs77a}, with SmolVLA on command P6 (layout start 10) and X-VLA on command P0 (layout start 10). Frames are in time order. Alone, SmolVLA hovers about 15\,cm in front of the sauce can and X-VLA moves to the plate without the soup can. After Look both reach the goal, at steps 116 and 126. In the 20 hold steps that follow, the goal holds on one step for SmolVLA and on 14 for X-VLA. In the 50 release steps it holds on 46 and 12. At the last release step it holds for SmolVLA but not for X-VLA.}{fig:PolicyPairs77b}

\begin{table}[!htbp]\centering
\caption{\textbf{After the first hit.} Each branch has 1,600 held-out cases per horizon. We give the number of hits, complete probes and uninterrupted successes during the indicated interval. End uses just the last predicate. Rise since the hold and final finger gap are medians in mm over complete probes.}\label{tab:afterF71}
\small\setlength{\tabcolsep}{2pt}
\begin{tabular*}{\linewidth}{@{\extracolsep{\fill}}lrrrrrrrrrr@{}}
\toprule
Branch & Limit & Hit & Probed & Hold & Open & Last 20 & End & All 70 & Rise & Gap\\
\midrule
Direct & 300 & 281 & 281 & 232 & 233 & 274 & 275 & 225 & 24.5 & 79.7\\
Look & 300 & 452 & 452 & 348 & 351 & 442 & 442 & 335 & 24.4 & 79.6\\
Direct & 450 & 315 & 315 & 262 & 260 & 304 & 305 & 251 & 24.5 & 79.7\\
Look & 450 & 472 & 472 & 359 & 362 & 458 & 458 & 345 & 24.4 & 79.6\\
\bottomrule
\end{tabular*}
\end{table}

\begin{table}[!htbp]\centering
\caption{\textbf{Do scheduled successes persist?} The denominator includes failures. Each persistence endpoint requires a hit by 300. Missing counts unavailable checks across both branches, scored as failures here. The final column subtracts Pool and the price of a single purchase from Chosen. All choices use the original 300-step fits.}\label{tab:persistF71}
\small\setlength{\tabcolsep}{2.25pt}
\begin{tabular*}{\linewidth}{@{\extracolsep{\fill}}lrrrrrr@{}}
\toprule
Endpoint & Pool & Chosen & Random & All four & Missing & Net [95\%]\\
\midrule
Hit by 300 & 20.99 & 21.74 & 22.00 & 25.02 & 0 & $-$0.50 [$-$1.25, 0.38]\\
All 20 holds & 16.79 & 17.48 & 17.42 & 19.30 & 0 & $-$0.56 [$-$1.25, 0.31]\\
All 50 release steps & 17.04 & 17.73 & 17.71 & 19.73 & 0 & $-$0.56 [$-$1.25, 0.31]\\
Last 20 release steps & 20.51 & 21.20 & 21.46 & 24.29 & 0 & $-$0.56 [$-$1.25, 0.31]\\
Final sample & 20.57 & 21.26 & 21.51 & 24.32 & 0 & $-$0.56 [$-$1.25, 0.31]\\
All 70 steps & 16.35 & 17.04 & 16.97 & 18.82 & 0 & $-$0.56 [$-$1.25, 0.31]\\
Hit by 450 & 22.84 & 23.59 & 23.82 & 26.74 & 0 & $-$0.50 [$-$1.25, 0.38]\\
\bottomrule
\end{tabular*}
\end{table}

\subsection{Measuring the cost of a correction}
We start the clock after the scene settles and we have recorded the common initial observation. The clock includes the script, its camera requests, the policy, server waiting and the simulator's reply. Startup, loading weights, restoring the scene, writing results and checking persistence are outside this clock. Motion means a translation of at least 1\,mm. We record displacement from the start and separately from handoff. A scripted movement counts only toward the former. The reply clock measures arrival of the first policy output. The step clock measures the simulator's return on its first command.

We count a pair of RGB images offered on each request to the policy process. Its own preprocessing determines what it consumes. Front and overhead intervention measurements are counted separately. A policy call can return several commands. Time costs sum over executions, so parallelism can make the elapsed duration of an evaluation shorter than this sum. We weight actual traces by the schedules. These estimates retain the recorded queue delays and cannot predict the queue under a different mix of calls.

\begin{table}[!htbp]\centering
\caption{\textbf{Resources through the first hit or 300 steps.} First two rows count the 320 additional calibration executions. The others count 1,600 test cases. Views are overhead measurements. Images count all RGB inputs offered, including the scripts' images. Setup, active duration and the queue component of active duration are total minutes. Random averages over four purchases.}\label{tab:budgetF71}
\small\setlength{\tabcolsep}{2pt}
\begin{tabular*}{\linewidth}{@{\extracolsep{\fill}}lrrrrrrr@{}}
\toprule
Workload & Cases & Views & Calls & Images & Setup & Active & Queue\\
\midrule
OFT-S purchase & 320 & 154 & 10,673 & 21,660 & 14.7 & 106.1 & 60.7\\
Random purchase & 320 & 154 & 8307.50 & 16,929 & 16.8 & 129.6 & 77.8\\
Direct & 1,600 & 0 & 47,013 & 94,026 & 77.0 & 713.7 & 438.7\\
Look & 1,600 & 1,508 & 36,339 & 75,786 & 77.3 & 584.4 & 340.2\\
Pool & 1,600 & 385.67 & 44,273 & 89331.67 & 77.7 & 680.1 & 413.0\\
Chosen & 1,600 & 365.67 & 44,124 & 88993.67 & 77.6 & 677.9 & 411.7\\
Random & 1,600 & 367.06 & 44021.73 & 88790.52 & 77.5 & 676.5 & 411.0\\
All four & 1,600 & 311.25 & 43267.92 & 87167.08 & 77.0 & 665.5 & 405.3\\
\bottomrule
\end{tabular*}
\end{table}

\begin{table}[!htbp]\centering
\caption{\textbf{Observed delays after the simulator is ready.} The first three columns after the schedule give 95th percentiles for any motion, reply and first policy step. The next four summarize policy movement, including the percentage of all cases moving by five seconds and the expected number without movement by the limit. Missing times are infinite. End is the 95th percentile to first hit or timeout, including failures. Times in seconds.}\label{tab:clockF71}
\small\setlength{\tabcolsep}{2pt}
\begin{tabular*}{\linewidth}{@{\extracolsep{\fill}}lrrrrrrrr@{}}
\toprule
Schedule & Move & Reply & Step & P50 & P95 & By 5\,s (\%) & Absent & End\\
\midrule
Direct & 1.56 & 1.53 & 1.55 & 0.69 & 1.56 & 99.9 & 0.0 & 58.08\\
Look & 0.03 & 2.65 & 2.67 & 1.66 & 2.67 & 99.9 & 0.0 & 50.19\\
Pool & 1.52 & 2.12 & 2.14 & 0.88 & 2.15 & 99.9 & 0.0 & 56.93\\
Chosen & 1.53 & 2.13 & 2.15 & 0.86 & 2.15 & 99.9 & 0.0 & 56.93\\
Random & 1.52 & 2.12 & 2.14 & 0.87 & 2.14 & 99.9 & 0.0 & 56.93\\
All four & 1.52 & 2.06 & 2.07 & 0.83 & 2.09 & 99.9 & 0.0 & 56.93\\
\bottomrule
\end{tabular*}
\end{table}

\sheetplate{AirDive_Plots77}{14}{\textbf{When does the policy move the hand?} Each curve shows the percentage of each policy's 400 test starts reaching 1\,mm by a given time. The scripted clearance counts toward any movement with Look. Policy motion starts from the pose at handoff. Circles and the times above them give the 95th percentile for Direct and Look under policy control, including the wait for handoff. Missing events remain in the denominator.}{fig:newclock72}

\paragraph{Reproducing the counts.}
The archive's \texttt{prospect} directory separates the source-only forecast, the calibration fit and the evaluation. It includes the order of both branches, model identifiers, command and continuation outcomes, assignment probabilities and the pairing checks. Run \verb|python3 -B check.py --only prospect| from the archive root to reconstruct the schedules and check the execution records. The \texttt{runtime} check compares the clocks, starts and paired command prefixes. We independently restored the first arm calibration start of task 0 in each family with a CPU renderer. These CPU replays matched their CPU construction records for the settled state, scene and paired RGB images. This checks the initial states and interface. Executing a learned policy additionally requires its own weights, dependencies and licensed simulator assets.

\subsection{From the calibration panel to test outcomes}
The first two figures display the same frozen schedule weights on each split (\cref{fig:calmap72,fig:testmap72}). The sign of a number comes from the paired outcomes. The bars come solely from calibration. A positive weight can therefore accompany a negative test gain. The opposite case represents an opportunity the schedule passed up.

\sheetplate{AirDive_Plots77}{15}{\textbf{Hold the schedule fixed and change the starts.} Numbers give rescues minus disruptions on ten test pairs. The bars repeat the Pool and Own decisions from \cref{fig:calmap72}. The rule assessed in the primary comparison uses the lower bar for OFT-S and the upper bar for the other three.}{fig:testmap72}

\clearpage
\sheetplate{AirDive_Plots77}{16}{\textbf{Which commands gain and which lose?} For each policy, Direct successes plus rescues minus disruptions equal Look successes. The 20 starts of each task split evenly between arm and layout changes. All 1,600 pairs remain in the display, including those for which neither branch succeeds.}{fig:testpairs72}

\begin{table}[!htbp]\centering
\caption{\textbf{A later first move and a shorter episode.} Each policy runs both branches on the same 400 starts. Both clocks start after settling and include queueing. Motion ends at the first 1\,mm displacement from the handover pose under policy control. The episode ends at success or step 300. Times are in seconds. Saving is the decrease in median episode time with Look.}\label{tab:pcclock72}
\small\setlength{\tabcolsep}{2.8pt}\renewcommand{\arraystretch}{1.08}
\begin{tabular*}{\linewidth}{@{\extracolsep{\fill}}ll|rrr|rr|r@{}}
\specialrule{.8pt}{0pt}{1pt}
& & \multicolumn{3}{c|}{\textsf{\textbf{Policy motion}}} & \multicolumn{2}{c|}{\textsf{\textbf{Episode}}} & \\
Policy & Branch & P50 & P95 & $<5$\,s & P50 & P95 & Saving\\
\hline
$\pi_{0.5}$ & \tabbase{Direct} & 0.657 & 1.103 & 400/400 & 31.88 & 74.96 & ---\\
 & \tabalt{Look} & 1.507 & 2.131 & 400/400 & 19.46 & 57.69 & \cellcolor{gainbg}\textbf{12.42}\\
\hline
OFT-S & \tabbase{Direct} & 0.399 & 0.710 & 399/400 & 20.42 & 29.66 & ---\\
 & \tabalt{Look} & 1.342 & 1.759 & 399/400 & 16.91 & 26.72 & \cellcolor{gainbg}\textbf{3.51}\\
\hline
X-VLA & \tabbase{Direct} & 0.929 & 1.734 & 400/400 & 16.34 & 20.42 & ---\\
 & \tabalt{Look} & 2.092 & 2.854 & 400/400 & 14.58 & 19.19 & \cellcolor{gainbg}\textbf{1.76}\\
\hline
SmolVLA & \tabbase{Direct} & 0.945 & 1.604 & 400/400 & 30.51 & 58.34 & ---\\
 & \tabalt{Look} & 1.977 & 2.725 & 400/400 & 27.63 & 52.26 & \cellcolor{gainbg}\textbf{2.88}\\
\specialrule{.8pt}{1pt}{0pt}
\end{tabular*}
\end{table}

\smallskip\noindent\textbf{What the two clocks measure.}
The scripted clearance moves the hand within 0.03\,s at the 95th percentile for all four policies. \Cref{tab:pcclock72} waits for motion under policy control. The two starts above five seconds take 5.04 and 5.38\,s, both with OFT-S. Across 3,200 runs, dispatch and queueing account for 14.60 of 24.34\,s on average. We retain this time for both branches. The duration reflects the shared workers as well as the number of commands.

\clearpage
\sheetplate{AirDive_Plots77}{17}{\textbf{Outcomes by family and perturbation.} Each row contains 100 test pairs. The bars count hits specific to each branch. Direct and Look give observed counts. Pool and Own give expected hits under the two fitted schedules, with four recipient pairs per group for Own. All four policies were evaluated on the same starts.}{fig:effects72}

\begin{table}[!htbp]\centering
\caption{\textbf{Two policies, two lists, the same number of interventions.} This post hoc comparison uses every test start in Provision and Clear. Gaps are A's success rate minus B's in points at 300 steps. Both policies receive the same list. The left block fixes offers. Shift is the gap under A's list minus that under B's, with a pointwise 95\% interval over instructions. The right block fixes acquired overhead images. Brackets there span all subsets. A single number denotes a fixed gap.}\label{tab:pcbalance72}
\fontsize{8.5}{10.5}\selectfont\setlength{\tabcolsep}{1.2pt}\renewcommand{\arraystretch}{1.09}
\begin{tabular*}{\linewidth}{@{\extracolsep{\fill}}ll|rrrr|rrr@{}}
\specialrule{.8pt}{0pt}{1pt}
\multicolumn{2}{c|}{\textsf{\textbf{Policies}}}&\multicolumn{4}{c|}{\textsf{\textbf{Equal offers}}}&\multicolumn{3}{c}{\textsf{\textbf{Equal images}}}\\
A & B & Offers & A's list & B's list & Shift [95\% CI] & Views & A's list & B's list\\
\hline
$\pi_{0.5}$ & OFT-S & 90 & 59.95 & 49.25 & \cellcolor{gainbg}10.70 [3.21,\,18.35] & 85 & [57.25,\,62.00] & 48.75\\
$\pi_{0.5}$ & X-VLA & 80 & 59.57 & 47.00 & \cellcolor{gainbg}12.57 [6.67,\,18.64] & 79 & [57.00,\,61.50] & 47.00\\
$\pi_{0.5}$ & SmolVLA & 60 & 58.46 & 52.50 & \cellcolor{gainbg}5.96 [0.16,\,11.26] & 57 & [55.25,\,61.25] & 51.75\\
\hline
OFT-S & X-VLA & 80 & 6.83 & $-$3.00 & \cellcolor{gainbg}9.83 [4.78,\,15.39] & 75, 77, 78 & [4.75,\,7.00] & [$-$4.00,\,$-$1.25]\\
OFT-S & SmolVLA & 60 & 7.75 & 1.75 & \cellcolor{gainbg}6.00 [0.75,\,11.75] & 55, 57 & [4.75,\,9.00] & [0.50,\,1.50]\\
\hline
X-VLA & SmolVLA & 60 & 6.31 & $-$0.50 & \cellcolor{gainbg}6.81 [2.25,\,11.50] & 57 & [3.75,\,8.75] & $-$0.50\\
\specialrule{.8pt}{1pt}{0pt}
\end{tabular*}
\end{table}

\paragraph{Same number of offers.}
We start from the two lists in \cref{tab:marginF71} and draw a uniform subset of the longer one to match the shorter. We average over ties and subsets. The mean absolute change in the gap is 8.65 points (5.34 to 12.12). The observed order changes for OFT-S versus X-VLA and X-VLA versus SmolVLA. A second run moves the gap by 9.28 points on average and changes the same two orders (\cref{app:second76}). In the first run both changes persist at 450 steps. Only the first persists through all 50 release steps. Resampling whole instructions within each family gives zero to three order changes in the central 95\% of draws at 300 steps.

\paragraph{Same number of images.}
All four policies capture a view on the same 377 of 400 starts. We assign Direct to the other 23. This changes 15 of 92 outcomes relative to Look. For each pair of lists, retain the smaller number of acquisitions on each side, using Direct everywhere else. These offline assignments use observed acquisition flags. Each retained start adds $(100/400)(d_{Ai}-d_{Bi})$ points to the Direct gap. Summing the smallest or largest such differences gives the extremes. Both observed reversals survive every subset on these starts (\cref{tab:pcbalance72}).

%% file: AirDive/AirDive_Comparisons72.tex
\clearpage\begingroup\setlength{\parskip}{3pt}\setlength{\parindent}{0pt}
\apxpart{Gains and published comparisons}
\section*{Which policies benefit from a correction?}\phantomsection\addcontentsline{toc}{section}{Which policies benefit from a correction?}\label{app:paired72}
We evaluate 4,552 test pairs. AirDive offers Look on the groups with the largest net gain on calibration starts, with the same command limit as Direct.
\sheetplate{AirDive_Plots77}{18}{\textbf{Where success improves.} \textbf{a}, Each line follows one checkpoint. \textbf{b}, Gain over Direct with a paired 95\% task interval. We use 40 groups on each Plus panel and 27 tasks on PRO.}{fig:pairedgains72}
\par\smallskip\noindent\begin{minipage}{\linewidth}
\captionsetup{type=table,hypcap=false,singlelinecheck=false}
\caption{\textbf{Direct control and AirDive.} Scores, rescues and disruptions per 100 starts, averaged over groups. Gain equals rescues minus disruptions before rounding. The mean gives policies equal weight.}\label{tab:direct72}
\centering\fontsize{9.0}{10.8}\selectfont\renewcommand{\arraystretch}{1.0}\setlength{\arrayrulewidth}{.32pt}
\def\airRows{\begin{tabular}{l|ccccc|c}\specialrule{.83pt}{0pt}{1.4pt}
Rule & $\pi_{0.5}$ & OFT-R & OFT-S & X-VLA & SmolVLA & \textbf{Mean}\\
\specialrule{.44pt}{1.4pt}{1.4pt}\multicolumn{7}{c}{\rule{0pt}{2.05ex}{\sffamily\bfseries LIBERO-PRO \enspace$\cdot$\enspace 972 test pairs}\rule[-.45ex]{0pt}{0pt}}\\
\tabbase{Baseline} & 57.82 & 20.16 & -- & -- & -- & 38.99\\
{\sffamily\bfseries\color{tabnew}+ AirDive} & \textbf{78.19} & \textbf{37.65} & -- & -- & -- & \textbf{57.92}\\
\textbf{Gain} & \cellcolor{gainbg}$+20.37$ & \cellcolor{gainbg}$+17.49$ & -- & -- & -- & \cellcolor{gainbg}{\boldmath$+18.93$}\\
Rescues & 20.37 & 18.11 & -- & -- & -- & 19.24\\
Disruptions & 0.00 & 0.62 & -- & -- & -- & 0.31\\
\specialrule{.44pt}{1.4pt}{1.4pt}\multicolumn{7}{c}{\rule{0pt}{2.05ex}{\sffamily\bfseries LIBERO-Plus, Spatial and Object \enspace$\cdot$\enspace 2,000 test pairs}\rule[-.45ex]{0pt}{0pt}}\\
\tabbase{Baseline} & 78.25 & 51.00 & 54.00 & 81.75 & 66.75 & 66.35\\
{\sffamily\bfseries\color{tabnew}+ AirDive} & \textbf{87.15} & \textbf{69.83} & \textbf{74.75} & \textbf{82.50} & \textbf{70.50} & \textbf{76.95}\\
\textbf{Gain} & \cellcolor{gainbg}$+8.90$ & \cellcolor{gainbg}$+18.83$ & \cellcolor{gainbg}$+20.75$ & \cellcolor{gainbg}$+0.75$ & \cellcolor{gainbg}$+3.75$ & \cellcolor{gainbg}{\boldmath$+10.60$}\\
Rescues & 9.15 & 19.33 & 20.88 & 1.75 & 6.25 & 11.47\\
Disruptions & 0.25 & 0.50 & 0.13 & 1.00 & 2.50 & 0.88\\
\specialrule{.44pt}{1.4pt}{1.4pt}\multicolumn{7}{c}{\rule{0pt}{2.05ex}{\sffamily\bfseries LIBERO-Plus, Goal and Long \enspace$\cdot$\enspace 1,580 test pairs}\rule[-.45ex]{0pt}{0pt}}\\
\tabbase{Baseline} & 69.25 & -- & 48.00 & 75.00 & 52.50 & 61.19\\
{\sffamily\bfseries\color{tabnew}+ AirDive} & \textbf{74.00} & -- & \textbf{66.75} & \textbf{78.45} & \textbf{60.50} & \textbf{69.93}\\
\textbf{Gain} & \cellcolor{gainbg}$+4.75$ & -- & \cellcolor{gainbg}$+18.75$ & \cellcolor{gainbg}$+3.45$ & \cellcolor{gainbg}$+8.00$ & \cellcolor{gainbg}{\boldmath$+8.74$}\\
Rescues & 6.25 & -- & 18.75 & 3.95 & 8.75 & 9.43\\
Disruptions & 1.50 & -- & 0.00 & 0.50 & 0.75 & 0.69\\
\specialrule{.83pt}{1.4pt}{0pt}\end{tabular}}
\setlength{\tabcolsep}{0pt}\sbox0{\airRows}\setlength{\tabcolsep}{\dimexpr(\linewidth-\wd0)/14\relax}\airRows\par\end{minipage}\par\smallskip
On PRO, OFT-R rescues 88 starts and loses three. \Cref{tab:stratified72} gives paired intervals.
\endgroup
\clearpage\begingroup\setlength{\parskip}{3.25pt}\setlength{\parindent}{0pt}
\section*{Can a single task account for the gain?}\phantomsection\addcontentsline{toc}{section}{Can a single task account for the gain?}\label{app:influence72}
AirDive assigns a correction to at least one start group in 101 of the 234 policy--task combinations of \cref{tab:frozen72}. On test starts, 84 improve, 13 tie and four decline. The other 133 keep Direct throughout.

\sheetplate{AirDive_Plots77}{19}{\textbf{Which tasks gain?} Cells show gains in points, rounded to integers. Columns use zero-based task indices within each suite. A dot marks no intervention. A zero marks a selected task with no net gain.}{fig:influence72}

\begin{minipage}{\linewidth}
\captionsetup{type=table,hypcap=false,singlelinecheck=false}
\caption{\textbf{Removing one test task at a time.} Active counts tasks with a positive chance of receiving the correction. We show the gain over Direct on all tasks, its range after one deletion and two resampling bands. Schedules stay fixed.}\label{tab:influence72}
\centering\fontsize{8.95}{10.85}\selectfont\setlength{\tabcolsep}{2.45pt}\setlength{\arrayrulewidth}{.32pt}
\begin{tabular*}{\linewidth}{@{\extracolsep{\fill}}ll|rrrr|rr|rr@{}}
\specialrule{.8pt}{0pt}{1pt}
& &\multicolumn{4}{c|}{Tasks} &\multicolumn{2}{c|}{Gain over Direct} &\multicolumn{2}{c}{Resampling bands}\\
Suite & Policy & Active & Up & Tie & Down & \tabalt{All} & \tabbase{Range} & \tabbase{Pointwise} & \tabalt{Across 11}\\\hline
PRO & $\pi_{0.5}$ & 7/27 & 7 & 0 & 0 & \cellcolor{gainbg}{\boldmath$+20.37$} & [17.31,\,21.15] & [7.61,\,34.77] & [3.29,\,41.77]\\
 & OFT-R & 7/27 & 7 & 0 & 0 & \cellcolor{gainbg}{\boldmath$+17.49$} & [14.32,\,18.16] & [6.17,\,30.25] & [2.47,\,36.63]\\
\hline
Spatial & $\pi_{0.5}$ & 13/20 & 12 & 1 & 0 & \cellcolor{gainbg}{\boldmath$+8.90$} & [7.79,\,9.37] & [4.70,\,13.65] & [3.20,\,15.90]\\
and Object & OFT-R & 10/20 & 10 & 0 & 0 & \cellcolor{gainbg}{\boldmath$+18.83$} & [16.49,\,19.82] & [9.58,\,28.75] & [6.00,\,33.25]\\
 & OFT-S & 12/20 & 12 & 0 & 0 & \cellcolor{gainbg}{\boldmath$+20.75$} & [19.21,\,21.84] & [12.25,\,29.50] & [8.75,\,33.38]\\
 & X-VLA & 6/20 & 3 & 2 & 1 & \cellcolor{gainbg}{\boldmath$+0.75$} & [$-$0.26,\,1.58] & [$-$1.75,\,3.50] & [$-$2.75,\,4.75]\\
 & SmolVLA & 10/20 & 5 & 4 & 1 & \cellcolor{gainbg}{\boldmath$+3.75$} & [0.79,\,5.00] & [$-$1.38,\,10.88] & [$-$3.00,\,14.88]\\
\hline
Goal & $\pi_{0.5}$ & 9/20 & 6 & 2 & 1 & \cellcolor{gainbg}{\boldmath$+4.75$} & [3.16,\,5.26] & [1.00,\,9.25] & [0.00,\,11.75]\\
and Long & OFT-S & 10/20 & 10 & 0 & 0 & \cellcolor{gainbg}{\boldmath$+18.75$} & [17.37,\,19.74] & [10.50,\,27.25] & [7.00,\,31.00]\\
 & X-VLA & 9/20 & 5 & 4 & 0 & \cellcolor{gainbg}{\boldmath$+3.45$} & [2.05,\,3.63] & [0.60,\,7.30] & [0.00,\,9.30]\\
 & SmolVLA & 8/20 & 7 & 0 & 1 & \cellcolor{gainbg}{\boldmath$+8.00$} & [6.58,\,8.68] & [2.75,\,14.00] & [0.75,\,17.00]\\
\specialrule{.8pt}{1.1pt}{0pt}
\end{tabular*}
\end{minipage}

\textbf{One influential task.} Ten of the eleven gains stay positive after removing any single test task. For X-VLA on Spatial and Object, the gain changes from $+0.75$ to $-0.26$ without Spatial task 7. It rescues four of ten arm starts on that task. On Spatial task 4 it loses three of ten layout starts. Removing that task instead gives $+1.58$.

\textbf{How we compute the bands.} We resample $m$ tasks with replacement, keeping the two Plus variants together. Write $g_i$ for each task gain. We compute the exact empirical distribution of the mean by $m$-fold convolution of the distribution of $g_i/m$. Nine lower bounds exceed zero at $0.025$ per tail and seven at $0.025/11$ (Bonferroni). This post hoc check varies the test mix. \Cref{app:resample69} also varies calibration starts.
\endgroup
\clearpage\begingroup\setlength{\parskip}{3pt}\setlength{\parindent}{0pt}
\section*{Do the hardest tasks benefit most?}\phantomsection\addcontentsline{toc}{section}{Do the hardest tasks benefit most?}\label{app:difficulty72}
\textbf{A pair of equally difficult tasks.} With the initial arm pose perturbed, X-VLA succeeds on four of eight calibration starts for each instruction below. Each has a budget of 520 commands. The response to the same correction separates them.

\par\smallskip\noindent\begin{minipage}{\linewidth}
\captionsetup{type=table,hypcap=false,singlelinecheck=false}
\caption{\textbf{Packing the basket and closing the microwave.} Calibration gives the decision. The last two columns show the outcomes on fresh starts. Entries count successes.}\label{tab:pubexample}
\centering\fontsize{9.1}{10.92}\selectfont\renewcommand{\arraystretch}{1.05}\setlength{\arrayrulewidth}{.32pt}
\def\airRows{\begin{tabular}{l|cc|cc}\specialrule{.83pt}{0pt}{1.4pt}
Rule & Basket, calibration & Microwave, calibration & Basket, test & Microwave, test\\
\hline
\tabbase{Direct} & 4/8 & 4/8 & 4/10 & 7/10\\
\tabbase{Always Look} & 8/8 & 0/8 & 10/10 & 0/10\\
{\sffamily\bfseries\color{tabnew}AirDive} & 8/8 & 4/8 & \textbf{10/10} & \textbf{7/10}\\
\textbf{Gain over Direct} & \cellcolor{gainbg}$+4$ & \cellcolor{gainbg}0 & \cellcolor{gainbg}$+6$ & \cellcolor{gainbg}0\\
\specialrule{.83pt}{1.4pt}{0pt}\end{tabular}}
\setlength{\tabcolsep}{0pt}\sbox0{\airRows}\setlength{\tabcolsep}{\dimexpr(\linewidth-\wd0)/10\relax}\airRows\par\end{minipage}\par\smallskip
\textbf{Instructions.} Basket asks for both the alphabet soup and the cream cheese box. Microwave asks the robot to put the yellow and white mug inside and close the door. AirDive offers Look on the first and leaves the second to the policy.
\par\smallskip\noindent\begin{minipage}{\linewidth}
\captionsetup{type=table,hypcap=false,singlelinecheck=false}
\caption{\textbf{Choosing where to intervene.} We give each rule the number of group slots AirDive uses. Uniform draws groups at random. Hard ranks groups by Direct failures on calibration starts. The matched versions also preserve the number of slots per perturbation type and group size. Scores are percentages. The gap compares AirDive with matched Hard.}\label{tab:pubhard}
\centering\fontsize{9.25}{11.1}\selectfont\renewcommand{\arraystretch}{1.06}\setlength{\arrayrulewidth}{.32pt}
\def\airRows{\begin{tabular}{l|ccccc|c}\specialrule{.83pt}{0pt}{1.4pt}
Schedule & $\pi_{0.5}$ & OFT-R & OFT-S & X-VLA & SmolVLA & \textbf{Mean}\\
\specialrule{.44pt}{1.4pt}{1.4pt}\multicolumn{7}{c}{\rule{0pt}{2.05ex}{\sffamily\bfseries LIBERO-PRO \enspace$\cdot$\enspace 252 test offers}\rule[-.45ex]{0pt}{0pt}}\\
\tabbase{Uniform} & 61.34 & 24.33 & -- & -- & -- & 42.83\\
\tabbase{Hard} & 71.32 & 25.79 & -- & -- & -- & 48.56\\
\tabbase{Matched Uniform} & 67.59 & 26.17 & -- & -- & -- & 46.88\\
\tabbase{Matched Hard} & 78.19 & 29.35 & -- & -- & -- & 53.77\\
{\sffamily\bfseries\color{tabnew}AirDive} & \textbf{78.19} & \textbf{37.65} & -- & -- & -- & \textbf{57.92}\\
\textbf{Gap} & \cellcolor{gainbg}$0.00$ & \cellcolor{gainbg}$+8.31$ & -- & -- & -- & \cellcolor{gainbg}{\boldmath$+4.15$}\\
\specialrule{.44pt}{1.4pt}{1.4pt}\multicolumn{7}{c}{\rule{0pt}{2.05ex}{\sffamily\bfseries LIBERO-Plus, Spatial and Object \enspace$\cdot$\enspace 490 test offers}\rule[-.45ex]{0pt}{0pt}}\\
\tabbase{Uniform} & 79.75 & 55.06 & 57.19 & 80.40 & 63.00 & 67.08\\
\tabbase{Hard} & 83.75 & 65.82 & 68.14 & 80.11 & 63.18 & 72.20\\
\tabbase{Matched Uniform} & 84.38 & 60.75 & 65.50 & 80.46 & 64.00 & 71.02\\
\tabbase{Matched Hard} & 83.88 & 65.95 & 68.14 & 81.89 & 63.21 & 72.61\\
{\sffamily\bfseries\color{tabnew}AirDive} & \textbf{87.15} & \textbf{69.83} & \textbf{74.75} & \textbf{82.50} & \textbf{70.50} & \textbf{76.95}\\
\textbf{Gap} & \cellcolor{gainbg}$+3.28$ & \cellcolor{gainbg}$+3.88$ & \cellcolor{gainbg}$+6.61$ & \cellcolor{gainbg}$+0.61$ & \cellcolor{gainbg}$+7.29$ & \cellcolor{gainbg}{\boldmath$+4.33$}\\
\specialrule{.44pt}{1.4pt}{1.4pt}\multicolumn{7}{c}{\rule{0pt}{2.05ex}{\sffamily\bfseries LIBERO-Plus, Goal and Long \enspace$\cdot$\enspace 390 test offers}\rule[-.45ex]{0pt}{0pt}}\\
\tabbase{Uniform} & 67.44 & -- & 49.00 & 72.88 & 50.53 & 59.96\\
\tabbase{Hard} & 70.10 & -- & 58.50 & 75.69 & 50.00 & 63.57\\
\tabbase{Matched Uniform} & 69.79 & -- & 55.38 & 72.61 & 51.95 & 62.43\\
\tabbase{Matched Hard} & 71.92 & -- & 60.56 & 75.34 & 50.81 & 64.66\\
{\sffamily\bfseries\color{tabnew}AirDive} & \textbf{74.00} & -- & \textbf{66.75} & \textbf{78.45} & \textbf{60.50} & \textbf{69.93}\\
\textbf{Gap} & \cellcolor{gainbg}$+2.08$ & -- & \cellcolor{gainbg}$+6.19$ & \cellcolor{gainbg}$+3.12$ & \cellcolor{gainbg}$+9.69$ & \cellcolor{gainbg}{\boldmath$+5.27$}\\
\specialrule{.83pt}{1.4pt}{0pt}\end{tabular}}
\setlength{\tabcolsep}{0pt}\sbox0{\airRows}\setlength{\tabcolsep}{\dimexpr(\linewidth-\wd0)/14\relax}\airRows\par\end{minipage}\par\smallskip
\textbf{What does matching control?} On PRO we keep the number of position and instruction changes. On Plus we keep the number of arm and layout changes. One Long layout group has five starts instead of ten. Matching its quota fixes all 390 offers on Goal and Long in aggregate. AirDive uses 384 extra views in expectation and matched Hard uses 385.2. Their image counts differ when the hand stops before exposure.

\textbf{The score difference.} On PRO both rules choose the same seven tasks for $\pi_{0.5}$. OFT-R accounts for the entire gain of 4.15 points. On the two Plus panels the gains are 4.33 and 5.27 points. This retrospective comparison fixes the measured outcomes and averages over all cutoff ties.
\endgroup
\clearpage\begingroup\setlength{\parskip}{3pt}\setlength{\parindent}{0pt}
\section*{How large are the gains at a fixed budget?}\phantomsection\addcontentsline{toc}{section}{How large are the gains at a fixed budget?}\label{app:fixed72}
\textbf{Holding the number of slots fixed.} Hard ranks all groups together by the number of calibration failures. Matched Hard takes the number of slots per type and group size from AirDive. It asks how much of the gain remains when each rule makes the same number of offers in each stratum. All rules see only calibration outcomes when choosing groups.
\par\smallskip\noindent\begin{minipage}{\linewidth}
\captionsetup{type=table,hypcap=false,singlelinecheck=false}
\caption{\textbf{Paired gains in percentage points.} The first comparison gives the effect of adding the full intervention to Direct. The next two fix the intervention and vary its allocation. We draw 10,000 task bootstrap samples, preserving all policies, both arms and the perturbations of each task. We hold the fitted schedules fixed. Each interval has nominal 95\% coverage on its own.}\label{tab:stratified72}
\centering\fontsize{8.5}{10.2}\selectfont\renewcommand{\arraystretch}{1.14}\setlength{\arrayrulewidth}{.32pt}
\def\airRows{\begin{tabular}{l c|cc|cc|cc}\specialrule{.83pt}{0pt}{1.4pt}
Policy & Slots & Over Direct & 95\% interval & Over Hard & 95\% interval & Over matched Hard & 95\% interval\\
\specialrule{.44pt}{1.4pt}{1.4pt}\multicolumn{8}{c}{\rule{0pt}{2.05ex}{\sffamily\bfseries LIBERO-PRO}\rule[-.45ex]{0pt}{0pt}}\\
$\pi_{0.5}$ & 7 & $+20.37$ & $[7.61, 34.98]$ & $+6.87$ & $[1.49, 15.53]$ & $0.00$ & $[0.00, 0.00]$\\
OFT-R & 7 & $+17.49$ & $[6.17, 30.25]$ & $+11.87$ & $[3.43, 21.54]$ & $+8.31$ & $[1.87, 16.35]$\\
\textbf{Mean} & -- & \cellcolor{gainbg}{\boldmath$+18.93$} & $[9.88, 28.91]$ & \cellcolor{gainbg}{\boldmath$+9.37$} & $[4.24, 15.17]$ & \cellcolor{gainbg}{\boldmath$+4.15$} & $[0.94, 8.17]$\\
\specialrule{.44pt}{1.4pt}{1.4pt}\multicolumn{8}{c}{\rule{0pt}{2.05ex}{\sffamily\bfseries LIBERO-Plus, Spatial and Object}\rule[-.45ex]{0pt}{0pt}}\\
$\pi_{0.5}$ & 10 & $+8.90$ & $[4.65, 13.65]$ & $+3.40$ & $[0.90, 6.70]$ & $+3.28$ & $[0.80, 6.53]$\\
OFT-R & 10 & $+18.83$ & $[9.58, 28.75]$ & $+4.01$ & $[0.64, 8.25]$ & $+3.88$ & $[0.59, 7.74]$\\
OFT-S & 10 & $+20.75$ & $[12.13, 29.50]$ & $+6.61$ & $[1.09, 11.89]$ & $+6.61$ & $[1.09, 11.89]$\\
X-VLA & 9 & $+0.75$ & $[-1.75, 3.50]$ & $+2.39$ & $[-0.79, 6.11]$ & $+0.61$ & $[-1.61, 3.29]$\\
SmolVLA & 10 & $+3.75$ & $[-1.38, 10.75]$ & $+7.32$ & $[1.39, 14.02]$ & $+7.29$ & $[1.29, 14.25]$\\
\textbf{Mean} & -- & \cellcolor{gainbg}{\boldmath$+10.60$} & $[5.95, 15.45]$ & \cellcolor{gainbg}{\boldmath$+4.75$} & $[2.92, 6.72]$ & \cellcolor{gainbg}{\boldmath$+4.33$} & $[2.62, 6.23]$\\
\specialrule{.44pt}{1.4pt}{1.4pt}\multicolumn{8}{c}{\rule{0pt}{2.05ex}{\sffamily\bfseries LIBERO-Plus, Goal and Long}\rule[-.45ex]{0pt}{0pt}}\\
$\pi_{0.5}$ & 10 & $+4.75$ & $[1.00, 9.25]$ & $+3.90$ & $[0.65, 8.25]$ & $+2.08$ & $[-0.58, 5.50]$\\
OFT-S & 10 & $+18.75$ & $[10.25, 27.25]$ & $+8.25$ & $[2.50, 15.25]$ & $+6.19$ & $[1.06, 12.06]$\\
X-VLA & 10 & $+3.45$ & $[0.60, 7.25]$ & $+2.76$ & $[-0.51, 7.07]$ & $+3.12$ & $[-0.20, 7.65]$\\
SmolVLA & 9 & $+8.00$ & $[2.75, 14.00]$ & $+10.50$ & $[4.50, 17.21]$ & $+9.69$ & $[3.75, 16.38]$\\
\textbf{Mean} & -- & \cellcolor{gainbg}{\boldmath$+8.74$} & $[5.19, 12.50]$ & \cellcolor{gainbg}{\boldmath$+6.35$} & $[3.47, 9.46]$ & \cellcolor{gainbg}{\boldmath$+5.27$} & $[2.64, 7.96]$\\
\specialrule{.83pt}{1.4pt}{0pt}\end{tabular}}
\setlength{\tabcolsep}{0pt}\sbox0{\airRows}\setlength{\tabcolsep}{\dimexpr(\linewidth-\wd0)/16\relax}\airRows\par\end{minipage}\par\smallskip
\textbf{Ties and small groups.} AirDive selects groups with positive calibration gain. A tie at the cutoff gives equal probability to every filling of the remaining slots. For each draw, the matched rule receives the resulting counts by perturbation type and test group size. We rank by the number of Direct failures within that stratum and integrate over all ties. The group size is available before execution.
\par\smallskip\noindent\begin{minipage}{\linewidth}
\captionsetup{type=table,hypcap=false,singlelinecheck=false}
\caption{\textbf{Where are the offers made?} Mean success (\%) across policies. Each block gives a comparison to AirDive under progressively finer control of the test mix. All methods use the same intervention. A slot covers one group. Offers count selected test starts in expectation.}\label{tab:pubquota}
\centering\fontsize{9.25}{11.1}\selectfont\renewcommand{\arraystretch}{1.05}\setlength{\arrayrulewidth}{.32pt}
\def\airRows{\begin{tabular}{l|cc|cc|cc}\specialrule{.83pt}{0pt}{1.4pt}
Rule & PRO & Offers & Spatial and Object & Offers & Goal and Long & Offers\\
\specialrule{.44pt}{1.4pt}{1.4pt}\multicolumn{7}{c}{\rule{0pt}{2.05ex}{\sffamily\bfseries The same number of groups per policy}\rule[-.45ex]{0pt}{0pt}}\\
\tabbase{Uniform} & 42.83 & 252 & 67.08 & 490 & 59.96 & 385.125\\
\tabbase{Hard} & 48.56 & 252 & 72.20 & 490 & 63.57 & 380.625\\
\specialrule{.44pt}{1.4pt}{1.4pt}\multicolumn{7}{c}{\rule{0pt}{2.05ex}{\sffamily\bfseries Also match perturbation type}\rule[-.45ex]{0pt}{0pt}}\\
\tabbase{Uniform} & 46.88 & 252 & 71.02 & 490 & 62.50 & 387.7\\
\tabbase{Hard} & 53.77 & 252 & 72.61 & 490 & 65.07 & 383.167\\
\specialrule{.44pt}{1.4pt}{1.4pt}\multicolumn{7}{c}{\rule{0pt}{2.05ex}{\sffamily\bfseries Also match perturbation type and group size}\rule[-.45ex]{0pt}{0pt}}\\
\tabbase{Uniform} & 46.88 & 252 & 71.02 & 490 & 62.43 & 390\\
\tabbase{Hard} & 53.77 & 252 & 72.61 & 490 & 64.66 & 390\\
{\sffamily\bfseries\color{tabnew}AirDive} & \textbf{57.92} & 252 & \textbf{76.95} & 490 & \textbf{69.93} & 390\\
\textbf{Gain over Hard} & \cellcolor{gainbg}$+4.15$ & -- & \cellcolor{gainbg}$+4.33$ & -- & \cellcolor{gainbg}$+5.27$ & --\\
\specialrule{.83pt}{1.4pt}{0pt}\end{tabular}}
\setlength{\tabcolsep}{0pt}\sbox0{\airRows}\setlength{\tabcolsep}{\dimexpr(\linewidth-\wd0)/14\relax}\airRows\par\end{minipage}\par\smallskip
\textbf{Which starts receive an offer?} On Goal and Long, the five-start group changes the number of expected offers at a fixed slot count. Matching its assignment constrains the last comparison. The other panels have a common group size. The controls use the slot counts selected by AirDive, so this analysis isolates placement at that allocation.
\endgroup
\clearpage\begingroup\setlength{\parskip}{3pt}\setlength{\parindent}{0pt}
\section*{Does the extra move save time?}\phantomsection\addcontentsline{toc}{section}{Does the extra move save time?}\label{app:time72}
\textbf{An earlier finish despite a later handoff.} AirDive spends 11.07 scripted commands per start and saves 27.45 learned commands. Mean duration falls by 2.74 seconds. The price is 0.71 seconds at the 95th percentile of time to the first millimeter under policy control.
\par\smallskip\noindent\begin{minipage}{\linewidth}
\captionsetup{type=table,hypcap=false,singlelinecheck=false}
\caption{\textbf{Goal and Long at 300 and 520 commands.} P95 times the first 1\,mm of translation from the handoff pose. End measures seconds from settling to success or timeout. Timely requires movement in under five seconds. Joint also requires success by the command limit. Setup adds initialization to the movement clock. Commands include both the script and the policy. Gaps subtract Direct before rounding.}\label{tab:pubtime}
\centering\fontsize{9.2}{11.04}\selectfont\renewcommand{\arraystretch}{1.09}\setlength{\arrayrulewidth}{.32pt}
\def\airRows{\begin{tabular}{l|cc|ccc|ccc}\specialrule{.83pt}{0pt}{1.4pt}
 & \multicolumn{2}{c|}{Episode} & \multicolumn{3}{c|}{Settled, rates in \%} & \multicolumn{3}{c}{With setup, rates in \%}\\
Schedule & Commands & End (s) & P95 (s) & Timely & Joint & P95 (s) & Timely & Joint\\
\specialrule{.44pt}{1.4pt}{1.4pt}\multicolumn{9}{c}{\rule{0pt}{2.05ex}{\sffamily\bfseries $\pi_{0.5}$}\rule[-.45ex]{0pt}{0pt}}\\
\tabbase{Direct} & 264.11 & 45.09 & 1.212 & 100.00 & 69.25 & 8.686 & 49.25 & 33.25\\
{\sffamily\bfseries\color{tabnew}AirDive} & 258.20 & 42.00 & 2.096 & 100.00 & 74.00 & 8.686 & 44.00 & 32.00\\
\textbf{Gap} & \cellcolor{gainbg}$-5.90$ & \cellcolor{gainbg}$-3.10$ & \cellcolor{gainbg}$+0.884$ & \cellcolor{gainbg}$0.00$ & \cellcolor{gainbg}$+4.75$ & \cellcolor{gainbg}$0.000$ & \cellcolor{gainbg}$-5.25$ & \cellcolor{gainbg}$-1.25$\\
\specialrule{.44pt}{1.4pt}{1.4pt}\multicolumn{9}{c}{\rule{0pt}{2.05ex}{\sffamily\bfseries OFT-S}\rule[-.45ex]{0pt}{0pt}}\\
\tabbase{Direct} & 301.49 & 18.61 & 0.569 & 100.00 & 48.00 & 8.394 & 62.25 & 25.00\\
{\sffamily\bfseries\color{tabnew}AirDive} & 258.63 & 14.91 & 1.587 & 100.00 & 66.75 & 8.394 & 54.50 & 33.25\\
\textbf{Gap} & \cellcolor{gainbg}$-42.86$ & \cellcolor{gainbg}$-3.70$ & \cellcolor{gainbg}$+1.018$ & \cellcolor{gainbg}$0.00$ & \cellcolor{gainbg}$+18.75$ & \cellcolor{gainbg}$0.000$ & \cellcolor{gainbg}$-7.75$ & \cellcolor{gainbg}$+8.25$\\
\specialrule{.44pt}{1.4pt}{1.4pt}\multicolumn{9}{c}{\rule{0pt}{2.05ex}{\sffamily\bfseries X-VLA}\rule[-.45ex]{0pt}{0pt}}\\
\tabbase{Direct} & 240.99 & 9.79 & 1.171 & 100.00 & 75.00 & 9.051 & 43.25 & 31.50\\
{\sffamily\bfseries\color{tabnew}AirDive} & 236.04 & 8.93 & 2.041 & 100.00 & 78.45 & 9.115 & 38.85 & 28.15\\
\textbf{Gap} & \cellcolor{gainbg}$-4.95$ & \cellcolor{gainbg}$-0.86$ & \cellcolor{gainbg}$+0.870$ & \cellcolor{gainbg}$0.00$ & \cellcolor{gainbg}$+3.45$ & \cellcolor{gainbg}$+0.063$ & \cellcolor{gainbg}$-4.40$ & \cellcolor{gainbg}$-3.35$\\
\specialrule{.44pt}{1.4pt}{1.4pt}\multicolumn{9}{c}{\rule{0pt}{2.05ex}{\sffamily\bfseries SmolVLA}\rule[-.45ex]{0pt}{0pt}}\\
\tabbase{Direct} & 294.88 & 32.57 & 1.485 & 100.00 & 52.50 & 9.016 & 44.50 & 19.25\\
{\sffamily\bfseries\color{tabnew}AirDive} & 283.08 & 29.25 & 2.029 & 100.00 & 60.50 & 9.016 & 42.00 & 21.75\\
\textbf{Gap} & \cellcolor{gainbg}$-11.80$ & \cellcolor{gainbg}$-3.32$ & \cellcolor{gainbg}$+0.543$ & \cellcolor{gainbg}$0.00$ & \cellcolor{gainbg}$+8.00$ & \cellcolor{gainbg}$0.000$ & \cellcolor{gainbg}$-2.50$ & \cellcolor{gainbg}$+2.50$\\
\specialrule{.44pt}{1.4pt}{1.4pt}\multicolumn{9}{c}{\rule{0pt}{2.05ex}{\sffamily\bfseries All four policies}\rule[-.45ex]{0pt}{0pt}}\\
\tabbase{Direct} & 275.36 & 26.51 & 1.271 & 100.00 & 61.19 & 8.890 & 49.81 & 27.25\\
{\sffamily\bfseries\color{tabnew}AirDive} & 258.99 & 23.77 & 1.977 & 100.00 & 69.93 & 8.918 & 44.84 & 28.79\\
\textbf{Gap} & \cellcolor{gainbg}$-16.38$ & \cellcolor{gainbg}$-2.74$ & \cellcolor{gainbg}$+0.706$ & \cellcolor{gainbg}$0.00$ & \cellcolor{gainbg}$+8.74$ & \cellcolor{gainbg}$+0.028$ & \cellcolor{gainbg}$-4.98$ & \cellcolor{gainbg}$+1.54$\\
\specialrule{.83pt}{1.4pt}{0pt}\end{tabular}}
\setlength{\tabcolsep}{0pt}\sbox0{\airRows}\setlength{\tabcolsep}{\dimexpr(\linewidth-\wd0)/18\relax}\airRows\par\end{minipage}\par\smallskip
\textbf{Two measured branches.} Each policy has 395 test starts. We weight branch times by the schedule, giving each group equal weight. P95 is the first time at which cumulative weight reaches 95\%. The per-branch times in \cref{tab:dispatch65} give starts equal weight and use interpolation. Running the schedule live could change the queue.
\par\smallskip\noindent\begin{minipage}{\linewidth}
\captionsetup{type=table,hypcap=false,singlelinecheck=false}
\caption{\textbf{Changes in duration and timely success.} Paired 95\% task intervals. End is in seconds. Joint includes setup and is in percentage points. Each policy has a shorter mean episode.}\label{tab:pubclockinterval}
\centering\fontsize{9.0}{10.8}\selectfont\renewcommand{\arraystretch}{1.07}\setlength{\arrayrulewidth}{.32pt}
\def\airRows{\begin{tabular}{l|cc|cc|cc}\specialrule{.83pt}{0pt}{1.4pt}
Policy & Commands & 95\% interval & End & 95\% interval & Joint & 95\% interval\\
\hline
$\pi_{0.5}$ & $-5.90$ & $[-15.49, 4.22]$ & $-3.10$ & $[-5.76, -0.79]$ & $-1.25$ & $[-5.50, 3.00]$\\
OFT-S & $-42.86$ & $[-64.87, -22.27]$ & $-3.70$ & $[-5.52, -1.95]$ & $+8.25$ & $[2.25, 14.75]$\\
X-VLA & $-4.95$ & $[-14.45, 3.43]$ & $-0.86$ & $[-1.54, -0.29]$ & $-3.35$ & $[-6.35, -0.50]$\\
SmolVLA & $-11.80$ & $[-23.29, -2.11]$ & $-3.32$ & $[-5.51, -1.40]$ & $+2.50$ & $[-1.25, 7.00]$\\
\textbf{All four} & \cellcolor{gainbg}$-16.38$ & $[-25.43, -7.98]$ & \cellcolor{gainbg}$-2.74$ & $[-3.87, -1.68]$ & \cellcolor{gainbg}$+1.54$ & $[-1.41, 4.63]$\\
\specialrule{.83pt}{1.4pt}{0pt}\end{tabular}}
\setlength{\tabcolsep}{0pt}\sbox0{\airRows}\setlength{\tabcolsep}{\dimexpr(\linewidth-\wd0)/14\relax}\airRows\par\end{minipage}\par\smallskip
\textbf{Startup.} In 3,160 runs every policy moves 1\,mm after handoff within five seconds of settling. Including setup changes which requests meet the deadline. OFT-S gains 8.25 points in joint success. X-VLA gives up 3.35 points. Initial arm clearance precedes handoff and cannot satisfy the movement test.
\endgroup
\clearpage\begingroup\setlength{\parskip}{3pt}\setlength{\parindent}{0pt}
\section*{Where do the controller gains come from?}\phantomsection\addcontentsline{toc}{section}{Where do the controller gains come from?}\label{app:reuse72}
In \cref{tab:frozen72} the base system is a complete action policy. In \cref{tab:seven71} each controller instead calls a library of skills. We test the decisions made by those programs separately. The published results in \cref{tab:pubbase,tab:pubtwin,tab:pubdojo} provide context for the final scores.

\par\smallskip\noindent\begin{minipage}{\linewidth}
\captionsetup{type=table,hypcap=false}
\caption{\textbf{What is fixed in the seven controller evaluations?} All learned weights stay fixed. The object detector, language model or skill library can change between benchmarks.}\label{tab:pubsource}
\centering\fontsize{9.0}{10.8}\selectfont\setlength{\tabcolsep}{2.45pt}\renewcommand{\arraystretch}{1.1}
\begin{tabular*}{\linewidth}{@{\extracolsep{\fill}}lll@{}}\toprule
Benchmark & Fixed component & What decides the action\\
\midrule
Base and PRO & Qwen3.5-4B, text & Skill previews, ranking and recovery\\
LIBERO-90 & Qwen3.5-4B, text & Ranked skills and terminal handlers\\
LIBERO-Plus & Qwen3-VL-4B, Q4, text & Skill order, then instruction rewriting\\
RoboTwin 2.0 & Qwen2.5-VL-3B, RGB and text & Instruction, boxes, depth and kinematics\\
RoboCasa365 & Three calibrated RGB-D cameras & Kitchen routines with geometric checks\\
RoboDojo & SAM 3 and PyRUA-RSI programs & Task-specific code with local feedback\\
\bottomrule\end{tabular*}
\end{minipage}\par\smallskip

\par\smallskip\noindent\begin{minipage}{\linewidth}
\captionsetup{type=table,hypcap=false,singlelinecheck=false}
\caption{\textbf{Continuing after a skill declines.} We end each recorded trial at the recovery decision, leaving all other paths intact. Any alternative that continues from the same decision can still succeed. The gap therefore bounds the gain over another continuation from above.}\label{tab:pubstop}
\centering\fontsize{9.45}{11.34}\selectfont\renewcommand{\arraystretch}{1.07}\setlength{\arrayrulewidth}{.32pt}
\def\airRows{\begin{tabular}{l|cccc}\specialrule{.83pt}{0pt}{1.4pt}
Recorded decision & Base & PRO & 90 & Plus\\
\hline
Starts & 2,000 & 8,000 & 4,500 & 10,030\\
\tabbase{Stop wins} & 1,905 & 6,265 & 3,205 & 9,352\\
{\sffamily\bfseries\color{tabnew}AirDive wins} & \textbf{1,905} & \textbf{6,483} & \textbf{4,197} & \textbf{9,446}\\
\textbf{Added wins} & \cellcolor{gainbg}$0$ & \cellcolor{gainbg}$+218$ & \cellcolor{gainbg}$+992$ & \cellcolor{gainbg}$+94$\\
Percentage points & \cellcolor{gainbg}$0.00$ & \cellcolor{gainbg}$+2.73$ & \cellcolor{gainbg}$+22.04$ & \cellcolor{gainbg}$+0.94$\\
\specialrule{.83pt}{1.4pt}{0pt}\end{tabular}}
\setlength{\tabcolsep}{0pt}\sbox0{\airRows}\setlength{\tabcolsep}{\dimexpr(\linewidth-\wd0)/10\relax}\airRows\par\end{minipage}\par\smallskip
\textbf{Which decision?} On Base and PRO we stop at the selected recovery, on 90 before the final drawer, shelf, table or dial routine, and on Plus before a text rewrite. PRO gains 86 wins after preview and 132 after ranked dispatch. The rewrite succeeds on 94 of 265 requests.
\par\smallskip\noindent\begin{minipage}{\linewidth}
\captionsetup{type=table,hypcap=false,singlelinecheck=false}
\caption{\textbf{Editing the upstream programs on RoboDojo.} We count wins on complete development pairs at the same layout, seed and command limit. Each pair has two simulator verdicts. The 109 planned IDs are disjoint from the main starts. The columns identify two program edits, two switches of the toast routine and four changes to the sensing tools.}\label{tab:pubrsi}
\centering\fontsize{8.9}{10.68}\selectfont\renewcommand{\arraystretch}{1.09}\setlength{\arrayrulewidth}{.32pt}
\def\airRows{\begin{tabular}{l|cc|cc|cccc}\specialrule{.83pt}{0pt}{1.4pt}
Change & \shortstack[c]{Pour\\balls} & \shortstack[c]{Pick by\\image} & \shortstack[c]{Standard\\toast} & \shortstack[c]{Random\\toast} & \shortstack[c]{Classify\\objects} & \shortstack[c]{Classify\\by text} & \shortstack[c]{Deposit\\coin} & \shortstack[c]{Store\\tools}\\
\hline
Plan & 15 & 15 & 15 & 15 & 15 & 15 & 4 & 15\\
Pairs & 15 & 15 & 14 & 13 & 15 & 15 & 3 & 15\\
\tabbase{Reference} & 9 & 0 & 1 & 0 & 11 & 10 & 0 & 4\\
{\sffamily\bfseries\color{tabnew}AirDive} & \textbf{10} & \textbf{3} & \textbf{3} & \textbf{0} & \textbf{11} & \textbf{8} & \textbf{0} & \textbf{2}\\
\textbf{Win gap} & \cellcolor{gainbg}$+1$ & \cellcolor{gainbg}$+3$ & \cellcolor{gainbg}$+2$ & \cellcolor{gainbg}$0$ & \cellcolor{gainbg}$0$ & \cellcolor{gainbg}$-2$ & \cellcolor{gainbg}$0$ & \cellcolor{gainbg}$-2$\\
Rescues & 3 & 3 & 3 & 0 & 1 & 1 & 0 & 1\\
Disruptions & 2 & 0 & 1 & 0 & 1 & 3 & 0 & 3\\
\specialrule{.83pt}{1.4pt}{0pt}\end{tabular}}
\setlength{\tabcolsep}{0pt}\sbox0{\airRows}\setlength{\tabcolsep}{\dimexpr(\linewidth-\wd0)/18\relax}\airRows\par\end{minipage}\par\smallskip
\textbf{Program changes.} We chose these tasks after observing failures in development. The two edits raise success from 9/30 to 13/30, with six rescues and two disruptions. Both toast columns compare the upstream random-layout routine with the standard one. Three reference outcomes are missing.

\textbf{Sensing.} With unchanged programs, replacing the RGB tools with calibrated RGB-D tools shifts the result from 25 to 21 wins in 48 pairs. One coin layout fails to reset in both arms. Layout files match. Image equality was not recorded.
\endgroup
\clearpage\begingroup\setlength{\parskip}{3pt}\setlength{\parindent}{0pt}
\section*{How the four LIBERO results compare}\phantomsection\addcontentsline{toc}{section}{How the four LIBERO results compare}\label{app:libpairs72}
We match the number of starts per task on Base, PRO and 90. On Plus we match the 40-task aggregation. Each block lists the published baseline above our controller. Gaps in success rates are percentage points. \Cref{tab:pubbase,tab:pubpro,tab:pubninety,tab:pubplus} give the full comparisons.
\par\smallskip\noindent\begin{minipage}{\linewidth}
\captionsetup{type=table,hypcap=false,singlelinecheck=false}
\caption{\textbf{Base.} Each suite has 500 starts. EVA estimates depth from a stereo pair. AirDive uses simulator depth. The largest score difference is on Goal.}\label{tab:publicbase72}
\centering\fontsize{9.5}{11.4}\selectfont\renewcommand{\arraystretch}{1.08}\setlength{\arrayrulewidth}{.32pt}
\def\airRows{\begin{tabular}{l|cccc|c}\specialrule{.83pt}{0pt}{1.4pt}
System & Spatial & Object & Goal & Long & Mean\\
\hline
\hyperlink{cite.eva26}{\tabbase{EVA}} & 93.00 & 96.20 & 83.80 & 86.00 & 89.75\\
{\sffamily\bfseries\color{tabnew}AirDive} & \textbf{99.20} & \textbf{99.20} & \textbf{95.00} & \textbf{87.60} & \textbf{95.25}\\
\textbf{Gap} & \cellcolor{gainbg}$+6.20$ & \cellcolor{gainbg}$+3.00$ & \cellcolor{gainbg}$+11.20$ & \cellcolor{gainbg}$+1.60$ & \cellcolor{gainbg}$+5.50$\\
AirDive wins & 496 & 496 & 475 & 438 & 1,905\\
\specialrule{.83pt}{1.4pt}{0pt}\end{tabular}}
\setlength{\tabcolsep}{0pt}\sbox0{\airRows}\setlength{\tabcolsep}{\dimexpr(\linewidth-\wd0)/12\relax}\airRows\par\end{minipage}\par\smallskip
\par\smallskip\noindent\begin{minipage}{\linewidth}
\captionsetup{type=table,hypcap=false,singlelinecheck=false}
\caption{\textbf{PRO.} Five common indices in each of 160 conditions. Both methods score the first goal hit. The systems share index names. Different simulators, repairs and sensors can change the observations.}\label{tab:publicpro72}
\centering\fontsize{9.4}{11.28}\selectfont\renewcommand{\arraystretch}{1.06}\setlength{\arrayrulewidth}{.32pt}
\def\airRows{\begin{tabular}{l|cccc|c}\specialrule{.83pt}{0pt}{1.4pt}
System & Language & Object & Position & Task & Overall\\
\specialrule{.44pt}{1.4pt}{1.4pt}\multicolumn{6}{c}{\rule{0pt}{2.05ex}{\sffamily\bfseries Successful starts}\rule[-.45ex]{0pt}{0pt}}\\
\hyperlink{cite.coder26}{\tabbase{PyRUA-Coder}} & 176 & 148 & 158 & 163 & 645\\
{\sffamily\bfseries\color{tabnew}AirDive} & \textbf{195} & \textbf{138} & \textbf{152} & \textbf{161} & \textbf{646}\\
\textbf{Gap} & \cellcolor{gainbg}$+19$ & \cellcolor{gainbg}$-10$ & \cellcolor{gainbg}$-6$ & \cellcolor{gainbg}$-2$ & \cellcolor{gainbg}$+1$\\
\specialrule{.44pt}{1.4pt}{1.4pt}\multicolumn{6}{c}{\rule{0pt}{2.05ex}{\sffamily\bfseries Success rate (\%)}\rule[-.45ex]{0pt}{0pt}}\\
\hyperlink{cite.coder26}{\tabbase{PyRUA-Coder}} & 88.000 & 74.000 & 79.000 & 81.500 & 80.625\\
{\sffamily\bfseries\color{tabnew}AirDive} & \textbf{97.500} & \textbf{69.000} & \textbf{76.000} & \textbf{80.500} & \textbf{80.750}\\
\textbf{Gap} & \cellcolor{gainbg}$+9.500$ & \cellcolor{gainbg}$-5.000$ & \cellcolor{gainbg}$-3.000$ & \cellcolor{gainbg}$-1.000$ & \cellcolor{gainbg}$+0.125$\\
\specialrule{.83pt}{1.4pt}{0pt}\end{tabular}}
\setlength{\tabcolsep}{0pt}\sbox0{\airRows}\setlength{\tabcolsep}{\dimexpr(\linewidth-\wd0)/12\relax}\airRows\par\end{minipage}\par\smallskip
\textbf{One extra success overall.} AirDive gains 19 wins on Language and gives up 18 on the other three axes. Expanding from five to fifty starts per condition gives 6,483 wins in 8,000 starts (81.04\%).
\par\smallskip\noindent\begin{minipage}{\linewidth}
\captionsetup{type=table,hypcap=false,singlelinecheck=false}
\caption{\textbf{LIBERO-90.} One start per task. RACaP uses seed 0 with a search budget of 8,000 steps. AirDive uses initial index 0 and 520 steps. The two simulations can start in different states.}\label{tab:public9072}
\centering\fontsize{9.3}{11.16}\selectfont\renewcommand{\arraystretch}{1.06}\setlength{\arrayrulewidth}{.32pt}
\def\airRows{\begin{tabular}{l|cccc|c}\specialrule{.83pt}{0pt}{1.4pt}
System & Tasks & Starts & Wins & Failures & Success (\%)\\
\hline
\hyperlink{cite.racap26}{\tabbase{RACaP, Phase 2}} & 90 & 90 & 49 & 41 & 54.44\\
{\sffamily\bfseries\color{tabnew}AirDive} & 90 & 90 & \textbf{83} & 7 & \textbf{92.22}\\
\textbf{Gap} & -- & -- & \cellcolor{gainbg}$+34$ & \cellcolor{gainbg}$-34$ & \cellcolor{gainbg}$+37.78$\\
\hline
{\sffamily\bfseries\color{tabnew}AirDive, all starts} & 90 & 4,500 & 4,197 & 303 & 93.27\\
\specialrule{.83pt}{1.4pt}{0pt}\end{tabular}}
\setlength{\tabcolsep}{0pt}\sbox0{\airRows}\setlength{\tabcolsep}{\dimexpr(\linewidth-\wd0)/12\relax}\airRows\par\end{minipage}\par\smallskip
\par\smallskip\noindent\begin{minipage}{\linewidth}
\captionsetup{type=table,hypcap=false,singlelinecheck=false}
\caption{\textbf{Plus.} Each column first averages variants within a task, then gives each task equal weight. The last column applies the same procedure to all 10,030 variants. RALLY-Bob uses Alice refinement. BG denotes background.}\label{tab:publicplus72}
\centering\fontsize{9}{10.8}\selectfont\renewcommand{\arraystretch}{1.07}\setlength{\arrayrulewidth}{.32pt}
\def\airRows{\begin{tabular}{l|ccccccc|c}\specialrule{.83pt}{0pt}{1.4pt}
System & Camera & Robot & Language & Light & BG & Noise & Layout & Overall\\
\hline
\hyperlink{cite.rally26}{\tabbase{RALLY-Bob$^{+}$}} & 93.80 & 81.20 & 100.00 & 100.00 & 98.60 & 80.10 & 86.00 & 90.50\\
{\sffamily\bfseries\color{tabnew}AirDive} & \textbf{90.57} & \textbf{96.96} & \textbf{91.57} & \textbf{99.31} & \textbf{100.00} & \textbf{97.51} & \textbf{87.10} & \textbf{94.18}\\
\textbf{Gap} & \cellcolor{gainbg}$-3.23$ & \cellcolor{gainbg}$+15.76$ & \cellcolor{gainbg}$-8.43$ & \cellcolor{gainbg}$-0.69$ & \cellcolor{gainbg}$+1.40$ & \cellcolor{gainbg}$+17.41$ & \cellcolor{gainbg}$+1.10$ & \cellcolor{gainbg}$+3.68$\\
AirDive wins & 1,442 & 1,502 & 1,405 & 1,130 & 1,076 & 1,560 & 1,331 & 9,446\\
Starts & 1,599 & 1,550 & 1,537 & 1,142 & 1,076 & 1,601 & 1,525 & 10,030\\
\specialrule{.83pt}{1.4pt}{0pt}\end{tabular}}
\setlength{\tabcolsep}{0pt}\sbox0{\airRows}\setlength{\tabcolsep}{\dimexpr(\linewidth-\wd0)/18\relax}\airRows\par\end{minipage}\par\smallskip
\textbf{The aggregate hides a reversal.} The largest gains on Plus are on Noise and arm initialization. The language and viewpoint changes favor RALLY. The two systems also differ in step limits (\cref{tab:covsuite}).
\endgroup
\clearpage\begingroup\setlength{\parskip}{3pt}\setlength{\parindent}{0pt}
\section*{Which suite accounts for the PRO difference?}\phantomsection\addcontentsline{toc}{section}{Which suite accounts for the PRO difference?}\label{app:prodetail72}
\textbf{The aggregate changes by one win.} Keeping the same 800 index names, the two systems solve different sets of requests. We use the five starts numbered 0 through 4 from the public PyRUA-Coder records linked in \cref{tab:pubcoder}.
\par\smallskip\noindent\begin{minipage}{\linewidth}
\captionsetup{type=table,hypcap=false,singlelinecheck=false}
\caption{\textbf{Suite by perturbation.} Successes out of 50 per cell and 200 per suite. Each cell contains ten task variants with five starts apiece. A disagreement is an index at which exactly one record indicates success. The gap counts additional successful indices for AirDive.}\label{tab:pubbyaxis}
\centering\fontsize{9.6}{11.52}\selectfont\renewcommand{\arraystretch}{1.14}\setlength{\arrayrulewidth}{.32pt}
\def\airRows{\begin{tabular}{l|cccc|c}\specialrule{.83pt}{0pt}{1.4pt}
System & Language & Object & Position & Task & \textbf{All four}\\
\specialrule{.44pt}{1.4pt}{1.4pt}\multicolumn{6}{c}{\rule{0pt}{2.05ex}{\sffamily\bfseries Spatial}\rule[-.45ex]{0pt}{0pt}}\\
\hyperlink{cite.coder26}{\tabbase{PyRUA-Coder}} & 43 & 44 & 34 & 49 & 170\\
{\sffamily\bfseries\color{tabnew}AirDive} & \textbf{49} & \textbf{38} & \textbf{41} & \textbf{48} & \textbf{176}\\
\textbf{Gap} & \cellcolor{gainbg}$+6$ & \cellcolor{gainbg}$-6$ & \cellcolor{gainbg}$+7$ & \cellcolor{gainbg}$-1$ & \cellcolor{gainbg}$+6$\\
Both solve & 42 & 37 & 29 & 47 & 155\\
PyRUA-Coder only & 1 & 7 & 5 & 2 & 15\\
AirDive only & 7 & 1 & 12 & 1 & 21\\
Neither solves & 0 & 5 & 4 & 0 & 9\\
\specialrule{.44pt}{1.4pt}{1.4pt}\multicolumn{6}{c}{\rule{0pt}{2.05ex}{\sffamily\bfseries Object}\rule[-.45ex]{0pt}{0pt}}\\
\hyperlink{cite.coder26}{\tabbase{PyRUA-Coder}} & 49 & 40 & 49 & 50 & 188\\
{\sffamily\bfseries\color{tabnew}AirDive} & \textbf{50} & \textbf{39} & \textbf{42} & \textbf{47} & \textbf{178}\\
\textbf{Gap} & \cellcolor{gainbg}$+1$ & \cellcolor{gainbg}$-1$ & \cellcolor{gainbg}$-7$ & \cellcolor{gainbg}$-3$ & \cellcolor{gainbg}$-10$\\
Both solve & 49 & 34 & 41 & 47 & 171\\
PyRUA-Coder only & 0 & 6 & 8 & 3 & 17\\
AirDive only & 1 & 5 & 1 & 0 & 7\\
Neither solves & 0 & 5 & 0 & 0 & 5\\
\specialrule{.44pt}{1.4pt}{1.4pt}\multicolumn{6}{c}{\rule{0pt}{2.05ex}{\sffamily\bfseries Goal}\rule[-.45ex]{0pt}{0pt}}\\
\hyperlink{cite.coder26}{\tabbase{PyRUA-Coder}} & 42 & 37 & 41 & 38 & 158\\
{\sffamily\bfseries\color{tabnew}AirDive} & \textbf{48} & \textbf{38} & \textbf{35} & \textbf{38} & \textbf{159}\\
\textbf{Gap} & \cellcolor{gainbg}$+6$ & \cellcolor{gainbg}$+1$ & \cellcolor{gainbg}$-6$ & \cellcolor{gainbg}$0$ & \cellcolor{gainbg}$+1$\\
Both solve & 40 & 30 & 34 & 32 & 136\\
PyRUA-Coder only & 2 & 7 & 7 & 6 & 22\\
AirDive only & 8 & 8 & 1 & 6 & 23\\
Neither solves & 0 & 5 & 8 & 6 & 19\\
\specialrule{.44pt}{1.4pt}{1.4pt}\multicolumn{6}{c}{\rule{0pt}{2.05ex}{\sffamily\bfseries Long}\rule[-.45ex]{0pt}{0pt}}\\
\hyperlink{cite.coder26}{\tabbase{PyRUA-Coder}} & 42 & 27 & 34 & 26 & 129\\
{\sffamily\bfseries\color{tabnew}AirDive} & \textbf{48} & \textbf{23} & \textbf{34} & \textbf{28} & \textbf{133}\\
\textbf{Gap} & \cellcolor{gainbg}$+6$ & \cellcolor{gainbg}$-4$ & \cellcolor{gainbg}$0$ & \cellcolor{gainbg}$+2$ & \cellcolor{gainbg}$+4$\\
Both solve & 40 & 16 & 29 & 21 & 106\\
PyRUA-Coder only & 2 & 11 & 5 & 5 & 23\\
AirDive only & 8 & 7 & 5 & 7 & 27\\
Neither solves & 0 & 16 & 11 & 17 & 44\\
\specialrule{.83pt}{1.4pt}{0pt}\end{tabular}}
\setlength{\tabcolsep}{0pt}\sbox0{\airRows}\setlength{\tabcolsep}{\dimexpr(\linewidth-\wd0)/12\relax}\airRows\par\end{minipage}\par\smallskip
\textbf{Where the gap changes sign.} Spatial gives AirDive its largest advantage, 6 more wins. On Object, PyRUA-Coder wins 10 more. The two agree on 568 successes and 77 failures across all suites.
\textbf{Effect of asset repairs.} Four variants have known file changes. Excluding their 20 entries from this check leaves PyRUA-Coder at 628/780 and AirDive at 629/780. The primary comparison retains every index.  The within-checkpoint interventions in \cref{tab:frozen72} use a separate experiment.
\endgroup
\clearpage\begingroup\setlength{\parskip}{3pt}\setlength{\parindent}{0pt}
\section*{RoboTwin, RoboCasa365 and RoboDojo}\phantomsection\addcontentsline{toc}{section}{RoboTwin, RoboCasa365 and RoboDojo}\label{app:arm72}
\textbf{Which comparisons favor AirDive?} Across the 250 randomized RoboTwin starts, AirDive solves 188. On RoboCasa365 it solves 62 of 90 atomic starts. The largest gap over the RGB-D agent on RoboDojo is in Precision. Open tasks favor the agent.
\par\smallskip\noindent\begin{minipage}{\linewidth}
\captionsetup{type=table,hypcap=false,singlelinecheck=false}
\caption{\textbf{RoboTwin 2.0 and RoboCasa365.} The reference is PyRUA-Lean without a VLA \citep[Table 3]{si2026lean}. We retain its reported precision. Seen and Unseen split the composite tasks. Dashes indicate unavailable splits.}\label{tab:pubrobot72}
\centering\fontsize{9.6}{11.52}\selectfont\renewcommand{\arraystretch}{1.1}\setlength{\arrayrulewidth}{.32pt}
\def\airRows{\begin{tabular}{l|c|c|ccc}\specialrule{.83pt}{0pt}{1.4pt}
System & Twin random & Casa atomic & Seen & Unseen & All composite\\
\specialrule{.44pt}{1.4pt}{1.4pt}\multicolumn{6}{c}{\rule{0pt}{2.05ex}{\sffamily\bfseries Success (\%)}\rule[-.45ex]{0pt}{0pt}}\\
\hyperlink{cite.si2026lean}{\tabbase{Lean, no VLA}} & 68.8 & 65.6 & -- & -- & 20.0\\
{\sffamily\bfseries\color{tabnew}AirDive} & \textbf{75.20} & \textbf{68.89} & \textbf{11.25} & \textbf{13.75} & \textbf{12.50}\\
\textbf{Gap} & \cellcolor{gainbg}$+6.40$ & \cellcolor{gainbg}$+3.29$ & -- & -- & \cellcolor{gainbg}$-7.50$\\
\specialrule{.44pt}{1.4pt}{1.4pt}\multicolumn{6}{c}{\rule{0pt}{2.05ex}{\sffamily\bfseries Evidence behind the rates}\rule[-.45ex]{0pt}{0pt}}\\
Scheduled & 250 & 90 & 80 & 80 & 160\\
\tabbase{Implied Lean wins} & 172 & 59 & -- & -- & 32\\
{\sffamily\bfseries\color{tabnew}AirDive wins} & 188 & 62 & 9 & 11 & 20\\
Starts with motion & 229 & 85 & 34 & 25 & 59\\
\specialrule{.83pt}{1.4pt}{0pt}\end{tabular}}
\setlength{\tabcolsep}{0pt}\sbox0{\airRows}\setlength{\tabcolsep}{\dimexpr(\linewidth-\wd0)/12\relax}\airRows\par\end{minipage}\par\smallskip
\textbf{Rounded scores.} Each reported rate and denominator admit a unique integer count. The reference counts are reconstructions. On atomic tasks, the three additional successes give 3.33 points from counts and 3.29 from the displayed percentages. The AirDive totals count both interrupted RoboTwin starts as failures.
\par\smallskip\noindent\begin{minipage}{\linewidth}
\captionsetup{type=table,hypcap=false,singlelinecheck=false}
\caption{\textbf{RoboDojo by capability.} The RGB-D agent and the fixed RGB programs are two distinct systems. We compare each with AirDive on the corresponding seeds. We compute the five-capability mean from unrounded rates. The task-level results follow in \cref{tab:robotsA,tab:robotsB}.}\label{tab:pubabilities72}
\centering\fontsize{9.25}{11.1}\selectfont\renewcommand{\arraystretch}{1.08}\setlength{\arrayrulewidth}{.32pt}
\def\airRows{\begin{tabular}{l|ccccc|c}\specialrule{.83pt}{0pt}{1.4pt}
System & General. & Long & Memory & Open & Precision & Mean\\
\specialrule{.44pt}{1.4pt}{1.4pt}\multicolumn{7}{c}{\rule{0pt}{2.05ex}{\sffamily\bfseries All three seeds}\rule[-.45ex]{0pt}{0pt}}\\
\hyperlink{cite.reportrgbd}{\tabbase{Lean RGB-D}} & 45.44 & 51.75 & 64.00 & 62.25 & 41.08 & 52.91\\
{\sffamily\bfseries\color{tabnew}AirDive} & \textbf{55.67} & \textbf{62.75} & \textbf{75.89} & \textbf{56.83} & \textbf{60.33} & \textbf{62.29}\\
\textbf{Gap} & \cellcolor{gainbg}$+10.22$ & \cellcolor{gainbg}$+11.00$ & \cellcolor{gainbg}$+11.89$ & \cellcolor{gainbg}$-5.42$ & \cellcolor{gainbg}$+19.25$ & \cellcolor{gainbg}$+9.39$\\
Scheduled & 1800 & 1200 & 900 & 1200 & 1200 & --\\
Unresolved & 9 & 41 & 20 & 0 & 48 & --\\
\tabbase{Lean RGB-D wins} & 818 & 621 & 576 & 747 & 493 & --\\
{\sffamily\bfseries\color{tabnew}AirDive wins} & 1002 & 753 & 683 & 682 & 724 & --\\
\textbf{Win gap} & \cellcolor{gainbg}$+184$ & \cellcolor{gainbg}$+132$ & \cellcolor{gainbg}$+107$ & \cellcolor{gainbg}$-65$ & \cellcolor{gainbg}$+231$ & --\\
\specialrule{.44pt}{1.4pt}{1.4pt}\multicolumn{7}{c}{\rule{0pt}{2.05ex}{\sffamily\bfseries Seed 0, program development}\rule[-.45ex]{0pt}{0pt}}\\
\hyperlink{cite.reportrsi}{\tabbase{PyRUA-RSI}} & 72.33 & 80.00 & 95.00 & 83.25 & 83.50 & 82.82\\
{\sffamily\bfseries\color{tabnew}AirDive} & \textbf{55.33} & \textbf{62.00} & \textbf{77.00} & \textbf{58.50} & \textbf{60.75} & \textbf{62.72}\\
\textbf{Gap} & \cellcolor{gainbg}$-17.00$ & \cellcolor{gainbg}$-18.00$ & \cellcolor{gainbg}$-18.00$ & \cellcolor{gainbg}$-24.75$ & \cellcolor{gainbg}$-22.75$ & \cellcolor{gainbg}$-20.10$\\
Scheduled & 600 & 400 & 300 & 400 & 400 & --\\
Unresolved & 0 & 9 & 7 & 0 & 19 & --\\
\tabbase{PyRUA-RSI wins} & 434 & 320 & 285 & 333 & 334 & --\\
{\sffamily\bfseries\color{tabnew}AirDive wins} & 332 & 248 & 231 & 234 & 243 & --\\
\textbf{Win gap} & \cellcolor{gainbg}$-102$ & \cellcolor{gainbg}$-72$ & \cellcolor{gainbg}$-54$ & \cellcolor{gainbg}$-99$ & \cellcolor{gainbg}$-91$ & --\\
\specialrule{.83pt}{1.4pt}{0pt}\end{tabular}}
\setlength{\tabcolsep}{0pt}\sbox0{\airRows}\setlength{\tabcolsep}{\dimexpr(\linewidth-\wd0)/14\relax}\airRows\par\end{minipage}\par\smallskip
\textbf{From the RGB-D agent to the program library.} AirDive leads the agent on 22 tasks, ties on four and trails on 16. The exact mean gap rounds to 9.39 points. Subtracting 52.91 from 62.29 gives the 9.38 in \cref{tab:seven71}. The 118 unresolved starts earn zero.
\textbf{Program source.} The original PyRUA-RSI programs score 80.73\% on seed 2 and AirDive scores 62.60\% there. The authors give only the mean on this seed. We isolate the effect of editing individual programs on separate development starts (\cref{tab:pubrsi}).
\endgroup
\clearpage\begingroup\setlength{\parskip}{3pt}\setlength{\parindent}{0pt}
\section*{RoboDojo task comparisons on generalization and long horizons}\phantomsection\addcontentsline{toc}{section}{RoboDojo task comparisons on generalization and long horizons}\label{app:taskA72}

\Cref{fig:DojoTasks77} compares AirDive with PyRUA-Lean RGB-D on all 42 tasks.

\sheetplate{AirDive_Charts77}{6}{\textbf{AirDive leads PyRUA-Lean on 22 of 42 RoboDojo tasks, trails on 16 and ties on four.} Open circles give the successes of PyRUA-Lean with RGB-D and filled circles those of AirDive. Each task has 150 scheduled starts per system over three seeds. The number on the right is AirDive minus PyRUA-Lean, and rows are sorted by it within each capability. The headings give both success rates. AirDive has 118 missing verdicts, and all of them count as failures. The grey bar extends its count by the missing verdicts of that task. Bars of one or two verdicts hide behind the marks. \Cref{tab:robotsA,tab:robotsA1,tab:robotsA2,tab:robotsB,tab:robotsB1,tab:robotsB2} print the counts.}{fig:DojoTasks77}

\textbf{Pouring and sorting.} On pouring into a cup, AirDive solves 84 more starts than the RGB-D agent. On sorting nesting dolls it solves 17 fewer. Against the original fixed programs at seed 0, AirDive trails by 16 and two wins respectively. The rows below keep the all-seed comparison separate from seed 0.
\par\smallskip\noindent\begin{minipage}{\linewidth}
\captionsetup{type=table,hypcap=false,singlelinecheck=false}
\caption{\textbf{Generalization, tasks 1--6.} All rows count successes except Unresolved. Gap subtracts the reference win count from ours.}\label{tab:robotsA}
\centering\fontsize{9.1}{10.92}\selectfont\renewcommand{\arraystretch}{1.07}\setlength{\arrayrulewidth}{.32pt}
\def\airRows{\begin{tabular}{l|cccccc}\specialrule{.83pt}{0pt}{1.4pt}
System & \shortstack[c]{Arrange\\numbers} & \shortstack[c]{Fold\\clothes} & \shortstack[c]{Hang\\mugs} & \shortstack[c]{Make\\toast} & \shortstack[c]{Pack a\\box} & \shortstack[c]{Pour into\\a cup}\\
\specialrule{.44pt}{1.4pt}{1.4pt}\multicolumn{7}{c}{\rule{0pt}{2.05ex}{\sffamily\bfseries RGB-D agent, three seeds \enspace$\cdot$\enspace 150 starts per task}\rule[-.45ex]{0pt}{0pt}}\\
\hyperlink{cite.reportrgbd}{\tabbase{Lean RGB-D}} & 115 & 73 & 21 & 28 & 26 & 24\\
{\sffamily\bfseries\color{tabnew}AirDive} & \textbf{138} & \textbf{104} & \textbf{49} & \textbf{21} & \textbf{18} & \textbf{108}\\
\textbf{Win gap} & \cellcolor{gainbg}$+23$ & \cellcolor{gainbg}$+31$ & \cellcolor{gainbg}$+28$ & \cellcolor{gainbg}$-7$ & \cellcolor{gainbg}$-8$ & \cellcolor{gainbg}$+84$\\
Unresolved & 0 & 0 & 0 & 3 & 0 & 1\\
\specialrule{.44pt}{1.4pt}{1.4pt}\multicolumn{7}{c}{\rule{0pt}{2.05ex}{\sffamily\bfseries Fixed programs, seed 0 \enspace$\cdot$\enspace 50 starts per task}\rule[-.45ex]{0pt}{0pt}}\\
\hyperlink{cite.reportrsi}{\tabbase{PyRUA-RSI}} & 47 & 45 & 15 & 20 & 23 & 48\\
{\sffamily\bfseries\color{tabnew}AirDive} & \textbf{45} & \textbf{35} & \textbf{15} & \textbf{8} & \textbf{9} & \textbf{32}\\
\textbf{Win gap} & \cellcolor{gainbg}$-2$ & \cellcolor{gainbg}$-10$ & \cellcolor{gainbg}$0$ & \cellcolor{gainbg}$-12$ & \cellcolor{gainbg}$-14$ & \cellcolor{gainbg}$-16$\\
Unresolved & 0 & 0 & 0 & 0 & 0 & 0\\
\specialrule{.83pt}{1.4pt}{0pt}\end{tabular}}
\setlength{\tabcolsep}{0pt}\sbox0{\airRows}\setlength{\tabcolsep}{\dimexpr(\linewidth-\wd0)/14\relax}\airRows\par\end{minipage}\par\smallskip
\par\smallskip\noindent\begin{minipage}{\linewidth}
\captionsetup{type=table,hypcap=false,singlelinecheck=false}
\caption{\textbf{Generalization, tasks 7--12.} The two sets of AirDive rows use all three seeds and seed 0 alone.}\label{tab:robotsA1}
\centering\fontsize{9.1}{10.92}\selectfont\renewcommand{\arraystretch}{1.07}\setlength{\arrayrulewidth}{.32pt}
\def\airRows{\begin{tabular}{l|cccccc}\specialrule{.83pt}{0pt}{1.4pt}
System & \shortstack[c]{Push T} & \shortstack[c]{Sort\\dolls} & \shortstack[c]{Stack\\blocks} & \shortstack[c]{Stack\\bowls} & \shortstack[c]{Stow\\laptop} & \shortstack[c]{Sweep\\blocks}\\
\specialrule{.44pt}{1.4pt}{1.4pt}\multicolumn{7}{c}{\rule{0pt}{2.05ex}{\sffamily\bfseries RGB-D agent, three seeds \enspace$\cdot$\enspace 150 starts per task}\rule[-.45ex]{0pt}{0pt}}\\
\hyperlink{cite.reportrgbd}{\tabbase{Lean RGB-D}} & 117 & 114 & 150 & 113 & 0 & 37\\
{\sffamily\bfseries\color{tabnew}AirDive} & \textbf{121} & \textbf{97} & \textbf{146} & \textbf{89} & \textbf{0} & \textbf{111}\\
\textbf{Win gap} & \cellcolor{gainbg}$+4$ & \cellcolor{gainbg}$-17$ & \cellcolor{gainbg}$-4$ & \cellcolor{gainbg}$-24$ & \cellcolor{gainbg}$0$ & \cellcolor{gainbg}$+74$\\
Unresolved & 0 & 0 & 0 & 0 & 5 & 0\\
\specialrule{.44pt}{1.4pt}{1.4pt}\multicolumn{7}{c}{\rule{0pt}{2.05ex}{\sffamily\bfseries Fixed programs, seed 0 \enspace$\cdot$\enspace 50 starts per task}\rule[-.45ex]{0pt}{0pt}}\\
\hyperlink{cite.reportrsi}{\tabbase{PyRUA-RSI}} & 50 & 43 & 49 & 45 & 1 & 48\\
{\sffamily\bfseries\color{tabnew}AirDive} & \textbf{39} & \textbf{37} & \textbf{49} & \textbf{25} & \textbf{0} & \textbf{38}\\
\textbf{Win gap} & \cellcolor{gainbg}$-11$ & \cellcolor{gainbg}$-6$ & \cellcolor{gainbg}$0$ & \cellcolor{gainbg}$-20$ & \cellcolor{gainbg}$-1$ & \cellcolor{gainbg}$-10$\\
Unresolved & 0 & 0 & 0 & 0 & 0 & 0\\
\specialrule{.83pt}{1.4pt}{0pt}\end{tabular}}
\setlength{\tabcolsep}{0pt}\sbox0{\airRows}\setlength{\tabcolsep}{\dimexpr(\linewidth-\wd0)/14\relax}\airRows\par\end{minipage}\par\smallskip
\par\smallskip\noindent\begin{minipage}{\linewidth}
\captionsetup{type=table,hypcap=false,singlelinecheck=false}
\caption{\textbf{Long horizon.} The original RSI programs were developed on seed 0. The two references use different observations.}\label{tab:robotsA2}
\centering\fontsize{9.1}{10.92}\selectfont\renewcommand{\arraystretch}{1.07}\setlength{\arrayrulewidth}{.32pt}
\def\airRows{\begin{tabular}{l|cccccccc}\specialrule{.83pt}{0pt}{1.4pt}
System & \shortstack[c]{Classify} & \shortstack[c]{Fill egg\\holder} & \shortstack[c]{Fill pen\\holder} & \shortstack[c]{Make\\kong} & \shortstack[c]{Organize\\table} & \shortstack[c]{Stack\\toy} & \shortstack[c]{Tic tac\\toe} & \shortstack[c]{Discard\\bottles}\\
\specialrule{.44pt}{1.4pt}{1.4pt}\multicolumn{9}{c}{\rule{0pt}{2.05ex}{\sffamily\bfseries RGB-D agent, three seeds \enspace$\cdot$\enspace 150 starts per task}\rule[-.45ex]{0pt}{0pt}}\\
\hyperlink{cite.reportrgbd}{\tabbase{Lean RGB-D}} & 149 & 3 & 25 & 0 & 59 & 101 & 142 & 142\\
{\sffamily\bfseries\color{tabnew}AirDive} & \textbf{76} & \textbf{10} & \textbf{32} & \textbf{149} & \textbf{98} & \textbf{134} & \textbf{149} & \textbf{105}\\
\textbf{Win gap} & \cellcolor{gainbg}$-73$ & \cellcolor{gainbg}$+7$ & \cellcolor{gainbg}$+7$ & \cellcolor{gainbg}$+149$ & \cellcolor{gainbg}$+39$ & \cellcolor{gainbg}$+33$ & \cellcolor{gainbg}$+7$ & \cellcolor{gainbg}$-37$\\
Unresolved & 0 & 41 & 0 & 0 & 0 & 0 & 0 & 0\\
\specialrule{.44pt}{1.4pt}{1.4pt}\multicolumn{9}{c}{\rule{0pt}{2.05ex}{\sffamily\bfseries Fixed programs, seed 0 \enspace$\cdot$\enspace 50 starts per task}\rule[-.45ex]{0pt}{0pt}}\\
\hyperlink{cite.reportrsi}{\tabbase{PyRUA-RSI}} & 46 & 22 & 17 & 50 & 38 & 48 & 50 & 49\\
{\sffamily\bfseries\color{tabnew}AirDive} & \textbf{30} & \textbf{3} & \textbf{13} & \textbf{49} & \textbf{30} & \textbf{43} & \textbf{49} & \textbf{31}\\
\textbf{Win gap} & \cellcolor{gainbg}$-16$ & \cellcolor{gainbg}$-19$ & \cellcolor{gainbg}$-4$ & \cellcolor{gainbg}$-1$ & \cellcolor{gainbg}$-8$ & \cellcolor{gainbg}$-5$ & \cellcolor{gainbg}$-1$ & \cellcolor{gainbg}$-18$\\
Unresolved & 0 & 9 & 0 & 0 & 0 & 0 & 0 & 0\\
\specialrule{.83pt}{1.4pt}{0pt}\end{tabular}}
\setlength{\tabcolsep}{0pt}\sbox0{\airRows}\setlength{\tabcolsep}{\dimexpr(\linewidth-\wd0)/18\relax}\airRows\par\end{minipage}\par\smallskip
\textbf{Two configurations per generalization task.} Each seed contributes 25 starts per configuration. Long-horizon tasks contribute 50 starts per seed from a single configuration. The full task names follow in \cref{tab:pubtaskdojo}.
\endgroup
\clearpage\begingroup\setlength{\parskip}{3pt}\setlength{\parindent}{0pt}
\section*{RoboDojo task comparisons on memory, open tasks and precision}\phantomsection\addcontentsline{toc}{section}{RoboDojo task comparisons on memory, open tasks and precision}\label{app:taskB72}
\textbf{Which memory tasks change hands?} The RGB-D agent solves 146 of 150 sorting sequences and none of the block exchanges. AirDive solves two sorting sequences and 140 block exchanges. The aggregate memory score conceals changes of both signs.
\par\smallskip\noindent\begin{minipage}{\linewidth}
\captionsetup{type=table,hypcap=false,singlelinecheck=false}
\caption{\textbf{Memory.} All rows count successes except Unresolved. Gap subtracts the reference win count from ours.}\label{tab:robotsB}
\centering\fontsize{9.1}{10.92}\selectfont\renewcommand{\arraystretch}{1.07}\setlength{\arrayrulewidth}{.32pt}
\def\airRows{\begin{tabular}{l|cccccc}\specialrule{.83pt}{0pt}{1.4pt}
System & \shortstack[c]{Cover\\blocks} & \shortstack[c]{Imitate\\sorting} & \shortstack[c]{Conveyor\\match} & \shortstack[c]{Press by\\number} & \shortstack[c]{Swap T} & \shortstack[c]{Swap\\blocks}\\
\specialrule{.44pt}{1.4pt}{1.4pt}\multicolumn{7}{c}{\rule{0pt}{2.05ex}{\sffamily\bfseries RGB-D agent, three seeds \enspace$\cdot$\enspace 150 starts per task}\rule[-.45ex]{0pt}{0pt}}\\
\hyperlink{cite.reportrgbd}{\tabbase{Lean RGB-D}} & 150 & 146 & 130 & 0 & 150 & 0\\
{\sffamily\bfseries\color{tabnew}AirDive} & \textbf{148} & \textbf{2} & \textbf{119} & \textbf{124} & \textbf{150} & \textbf{140}\\
\textbf{Win gap} & \cellcolor{gainbg}$-2$ & \cellcolor{gainbg}$-144$ & \cellcolor{gainbg}$-11$ & \cellcolor{gainbg}$+124$ & \cellcolor{gainbg}$0$ & \cellcolor{gainbg}$+140$\\
Unresolved & 2 & 0 & 0 & 18 & 0 & 0\\
\specialrule{.44pt}{1.4pt}{1.4pt}\multicolumn{7}{c}{\rule{0pt}{2.05ex}{\sffamily\bfseries Fixed programs, seed 0 \enspace$\cdot$\enspace 50 starts per task}\rule[-.45ex]{0pt}{0pt}}\\
\hyperlink{cite.reportrsi}{\tabbase{PyRUA-RSI}} & 50 & 46 & 44 & 50 & 50 & 45\\
{\sffamily\bfseries\color{tabnew}AirDive} & \textbf{48} & \textbf{0} & \textbf{43} & \textbf{44} & \textbf{50} & \textbf{46}\\
\textbf{Win gap} & \cellcolor{gainbg}$-2$ & \cellcolor{gainbg}$-46$ & \cellcolor{gainbg}$-1$ & \cellcolor{gainbg}$-6$ & \cellcolor{gainbg}$0$ & \cellcolor{gainbg}$+1$\\
Unresolved & 2 & 0 & 0 & 5 & 0 & 0\\
\specialrule{.83pt}{1.4pt}{0pt}\end{tabular}}
\setlength{\tabcolsep}{0pt}\sbox0{\airRows}\setlength{\tabcolsep}{\dimexpr(\linewidth-\wd0)/14\relax}\airRows\par\end{minipage}\par\smallskip
\par\smallskip\noindent\begin{minipage}{\linewidth}
\captionsetup{type=table,hypcap=false,singlelinecheck=false}
\caption{\textbf{Open tasks.} The two sets of AirDive rows use all three seeds and seed 0 alone.}\label{tab:robotsB1}
\centering\fontsize{9.1}{10.92}\selectfont\renewcommand{\arraystretch}{1.07}\setlength{\arrayrulewidth}{.32pt}
\def\airRows{\begin{tabular}{l|cccccccc}\specialrule{.83pt}{0pt}{1.4pt}
System & \shortstack[c]{Align\\blocks} & \shortstack[c]{Classify\\by text} & \shortstack[c]{General\\pickup} & \shortstack[c]{Pick by\\image} & \shortstack[c]{Pour by\\text} & \shortstack[c]{Solve\\equation} & \shortstack[c]{Stack by\\text} & \shortstack[c]{Store\\tools}\\
\specialrule{.44pt}{1.4pt}{1.4pt}\multicolumn{9}{c}{\rule{0pt}{2.05ex}{\sffamily\bfseries RGB-D agent, three seeds \enspace$\cdot$\enspace 150 starts per task}\rule[-.45ex]{0pt}{0pt}}\\
\hyperlink{cite.reportrgbd}{\tabbase{Lean RGB-D}} & 107 & 136 & 140 & 43 & 41 & 130 & 150 & 0\\
{\sffamily\bfseries\color{tabnew}AirDive} & \textbf{148} & \textbf{61} & \textbf{121} & \textbf{32} & \textbf{121} & \textbf{37} & \textbf{150} & \textbf{12}\\
\textbf{Win gap} & \cellcolor{gainbg}$+41$ & \cellcolor{gainbg}$-75$ & \cellcolor{gainbg}$-19$ & \cellcolor{gainbg}$-11$ & \cellcolor{gainbg}$+80$ & \cellcolor{gainbg}$-93$ & \cellcolor{gainbg}$0$ & \cellcolor{gainbg}$+12$\\
Unresolved & 0 & 0 & 0 & 0 & 0 & 0 & 0 & 0\\
\specialrule{.44pt}{1.4pt}{1.4pt}\multicolumn{9}{c}{\rule{0pt}{2.05ex}{\sffamily\bfseries Fixed programs, seed 0 \enspace$\cdot$\enspace 50 starts per task}\rule[-.45ex]{0pt}{0pt}}\\
\hyperlink{cite.reportrsi}{\tabbase{PyRUA-RSI}} & 49 & 39 & 49 & 22 & 49 & 49 & 50 & 26\\
{\sffamily\bfseries\color{tabnew}AirDive} & \textbf{49} & \textbf{21} & \textbf{44} & \textbf{14} & \textbf{39} & \textbf{13} & \textbf{50} & \textbf{4}\\
\textbf{Win gap} & \cellcolor{gainbg}$0$ & \cellcolor{gainbg}$-18$ & \cellcolor{gainbg}$-5$ & \cellcolor{gainbg}$-8$ & \cellcolor{gainbg}$-10$ & \cellcolor{gainbg}$-36$ & \cellcolor{gainbg}$0$ & \cellcolor{gainbg}$-22$\\
Unresolved & 0 & 0 & 0 & 0 & 0 & 0 & 0 & 0\\
\specialrule{.83pt}{1.4pt}{0pt}\end{tabular}}
\setlength{\tabcolsep}{0pt}\sbox0{\airRows}\setlength{\tabcolsep}{\dimexpr(\linewidth-\wd0)/18\relax}\airRows\par\end{minipage}\par\smallskip
\par\smallskip\noindent\begin{minipage}{\linewidth}
\captionsetup{type=table,hypcap=false,singlelinecheck=false}
\caption{\textbf{Precision.} The original RSI programs were developed on seed 0. The two references use different observations.}\label{tab:robotsB2}
\centering\fontsize{9.1}{10.92}\selectfont\renewcommand{\arraystretch}{1.07}\setlength{\arrayrulewidth}{.32pt}
\def\airRows{\begin{tabular}{l|cccccccc}\specialrule{.83pt}{0pt}{1.4pt}
System & \shortstack[c]{Build\\tower} & \shortstack[c]{Deposit\\coin} & \shortstack[c]{Fasten\\screws} & \shortstack[c]{Insert\\key} & \shortstack[c]{Insert\\tubes} & \shortstack[c]{Play\\xylophone} & \shortstack[c]{Plug in\\charger} & \shortstack[c]{Pour\\balls}\\
\specialrule{.44pt}{1.4pt}{1.4pt}\multicolumn{9}{c}{\rule{0pt}{2.05ex}{\sffamily\bfseries RGB-D agent, three seeds \enspace$\cdot$\enspace 150 starts per task}\rule[-.45ex]{0pt}{0pt}}\\
\hyperlink{cite.reportrgbd}{\tabbase{Lean RGB-D}} & 6 & 51 & 104 & 0 & 106 & 101 & 21 & 104\\
{\sffamily\bfseries\color{tabnew}AirDive} & \textbf{150} & \textbf{5} & \textbf{106} & \textbf{0} & \textbf{120} & \textbf{119} & \textbf{137} & \textbf{87}\\
\textbf{Win gap} & \cellcolor{gainbg}$+144$ & \cellcolor{gainbg}$-46$ & \cellcolor{gainbg}$+2$ & \cellcolor{gainbg}$0$ & \cellcolor{gainbg}$+14$ & \cellcolor{gainbg}$+18$ & \cellcolor{gainbg}$+116$ & \cellcolor{gainbg}$-17$\\
Unresolved & 0 & 48 & 0 & 0 & 0 & 0 & 0 & 0\\
\specialrule{.44pt}{1.4pt}{1.4pt}\multicolumn{9}{c}{\rule{0pt}{2.05ex}{\sffamily\bfseries Fixed programs, seed 0 \enspace$\cdot$\enspace 50 starts per task}\rule[-.45ex]{0pt}{0pt}}\\
\hyperlink{cite.reportrsi}{\tabbase{PyRUA-RSI}} & 50 & 39 & 48 & 0 & 50 & 49 & 49 & 49\\
{\sffamily\bfseries\color{tabnew}AirDive} & \textbf{50} & \textbf{0} & \textbf{37} & \textbf{0} & \textbf{42} & \textbf{42} & \textbf{46} & \textbf{26}\\
\textbf{Win gap} & \cellcolor{gainbg}$0$ & \cellcolor{gainbg}$-39$ & \cellcolor{gainbg}$-11$ & \cellcolor{gainbg}$0$ & \cellcolor{gainbg}$-8$ & \cellcolor{gainbg}$-7$ & \cellcolor{gainbg}$-3$ & \cellcolor{gainbg}$-23$\\
Unresolved & 0 & 19 & 0 & 0 & 0 & 0 & 0 & 0\\
\specialrule{.83pt}{1.4pt}{0pt}\end{tabular}}
\setlength{\tabcolsep}{0pt}\sbox0{\airRows}\setlength{\tabcolsep}{\dimexpr(\linewidth-\wd0)/18\relax}\airRows\par\end{minipage}\par\smallskip
\textbf{Where trials ended early.} All 48 unresolved Precision starts are in coin deposit. They remain in the denominator. On seed 0 the only task where AirDive exceeds the original fixed programs is swapping blocks, 46 versus 45 successes. The full task names appear in \cref{tab:pubtaskdojo}.
\endgroup
\clearpage
\begingroup
\setlength{\parskip}{3pt}
\setlength{\parindent}{0pt}
\makeatletter
\newcommand{\pubstrip}{\rlap{\smash{\textcolor{primarybg}{\rule[-\dp\@arstrutbox]{\linewidth}{\dimexpr\ht\@arstrutbox+\dp\@arstrutbox\relax}}}}}
\makeatother
\section*{Comparisons with published systems}\phantomsection\addcontentsline{toc}{section}{Comparisons with published systems}\label{pub:base}
We compare each controller in \cref{tab:seven71} with systems that solve the same tasks under several protocols. Blue method names link to reports or release files. Shading marks our runs. Sizes give tasks or task conditions, then starts and, where available, separate runs. All scores are percentages. We use the authors' rates unless we specify a recount.

\Cref{fig:Published77} places AirDive among the published rows of this section on each benchmark.

\sheetplate{AirDive_Charts77}{4}{\textbf{AirDive among published systems on seven benchmarks.} Open marks are published rows of \cref{tab:pubbase,tab:pubpro,tab:pubninety,tab:pubplus,tab:pubtwin,tab:pubtwfull,tab:pubcasa,tab:pubdojo,tab:pubshortdojo,tab:pubfourdojo}. Squares train a model or run a learned policy. Circles are agents, programs and rows without stated training. Heavy marks are named on the right, the highest score on the full benchmark first and the baseline of \cref{tab:seven71} last. Small grey marks cover part of a benchmark and are not counted on the right. Height carries no value. Filled marks and vertical lines use all AirDive starts. At the baseline's size AirDive scores 80.750 on LIBERO-PRO and 92.22 on LIBERO-90. Starts per task vary by row.}{fig:Published77}

\par\smallskip\noindent\begin{minipage}{\linewidth}
\captionsetup{type=table,hypcap=false}
\caption{\textbf{LIBERO Base.} The four suites contribute ten tasks each. AirDive uses geometric skills and a frozen ranker. RAX explores up to 20 episodes per task. EVA estimates depth from stereo. Dashes denote missing breakdowns.}\label{tab:pubbase}
\centering\fontsize{9}{10.8}\selectfont\setlength{\tabcolsep}{1.4pt}\renewcommand{\arraystretch}{1.14}
\begin{tabular*}{\linewidth}{@{\extracolsep{\fill}}llrrrrrr@{}}\toprule
Method & Training or resources & Size & Spatial & Object & Goal & Long & Mean\\
\midrule
\href{https://arxiv.org/html/2604.28192v3\#S3.T1}{\textcolor{airnavy}{LaST-R1}} & One demo per task + RL & 40$\times$50 & 99.80 & 100.00 & 100.00 & 99.80 & 99.90\\
\href{https://arxiv.org/html/2601.16163v1\#S5.T2.fig1}{\textcolor{airnavy}{Cosmos Policy}} & Demo fine-tuning & 40$\times$50$\times$3 & 98.10 & 100.00 & 98.20 & 97.60 & 98.50\\
\href{https://arxiv.org/html/2610.22496v1\#S5.T6}{\textcolor{airnavy}{RAX}} & Code search & 40$\times$50 & 99.20 & 100.00 & 98.60 & 96.20 & 98.50\\
\href{https://arxiv.org/html/2609.03715v1\#S5.T1}{\textcolor{airnavy}{MINERVA-10M}} & Task ID & 40$\times$50 & 98.40 & 99.00 & 98.40 & 94.00 & 97.45\\
\href{https://arxiv.org/html/2502.19645v2\#S5.T1}{\textcolor{airnavy}{OpenVLA-OFT}} & Demo fine-tuning & 40$\times$50 & 97.60 & 98.40 & 97.90 & 94.50 & 97.10\\
\href{https://github.com/Physical-Intelligence/openpi/blob/2d70d966582e711128ad8358d8dbf23d2cc3d658/examples/libero/README.md\#results}{\textcolor{airnavy}{$\pi_{0.5}$}} & Demo fine-tuning & 40 tasks & 98.80 & 98.20 & 98.00 & 92.40 & 96.85\\
\href{https://arxiv.org/html/2502.19645v2\#A1.T14}{\textcolor{airnavy}{OpenVLA-OFT (joint)}} & Demo fine-tuning & 40 tasks & 97.70 & 98.00 & 96.10 & 95.30 & 96.80\\
\href{https://arxiv.org/html/2606.23420v1\#S3.T2}{\textcolor{airnavy}{LAFM}} & Joint imitation & 40$\times$50$\times$3 & 97.20 & 99.20 & 97.20 & 92.30 & 96.50\\
\href{https://arxiv.org/html/2612.09399v1\#S4.SS1}{\textcolor{airnavy}{EVA}} & Frozen VLM + skills & 2,000 & 93.00 & 96.20 & 83.80 & 86.00 & 89.75\\
\href{https://arxiv.org/html/2612.17172v1\#S4.F5}{\textcolor{airnavy}{PyRUA-Coder 1.0}} & Simulation SFT + RL & 40$\times$5 & \na & \na & \na & \na & 88.50\\
\href{https://arxiv.org/html/2611.18562v2\#A2.T2}{\textcolor{airnavy}{GPT-6 Astra (PEAR)}} & Frozen VLM & 40$\times$50 & 82.60 & 82.20 & 80.20 & 77.40 & 80.60\\
\href{https://arxiv.org/html/2611.18562v2\#A2.T2}{\textcolor{airnavy}{PEAR}} & RL without demos & 40$\times$50 & 85.80 & 97.00 & 61.40 & 53.20 & 74.40\\
\pubstrip{}{\sffamily\bfseries\color{tabink}AirDive} & Fixed weights & 40$\times$50 & 99.20 & 99.20 & 95.00 & 87.60 & \textbf{95.25}\\
\bottomrule\end{tabular*}
\end{minipage}\par\smallskip
\textbf{Long sequences account for most misses.} AirDive solves 992 of 1,000 Spatial and Object starts. Long alone accounts for 62 of its 95 failures. The difference from EVA is 5.50 points overall. RAX reaches 98.50 with task exploration.

\par\smallskip\noindent\begin{minipage}{\linewidth}
\captionsetup{type=table,hypcap=false}
\caption{\textbf{LIBERO-90.} The upper block includes policies trained on these tasks and programs developed for them. The lower block tests checkpoints transferred from other tasks. Model names link to the study behind each run.}\label{tab:pubninety}
\centering\fontsize{9.0}{10.8}\selectfont\setlength{\tabcolsep}{2.45pt}\renewcommand{\arraystretch}{1.018}
\begin{tabular*}{\linewidth}{@{\extracolsep{\fill}}llrr@{}}\toprule
Method & Training or resources & Test size & Success\\
\midrule
\href{https://www.roboticsproceedings.org/rss22/p089.pdf\#page=6}{\textcolor{airnavy}{RLinf-GRPO (130)}} & OFT + GRPO on 130 & 90$\times$50$\times$3 & 98.12\\
\href{https://arxiv.org/html/2612.06459v1\#A3.T7}{\textcolor{airnavy}{COIN (ResNet-50)}} & Demo-conditioned, from scratch & 90$\times$20$\times$3 & 96.60\\
\href{https://huggingface.co/RLinf/RLinf-OpenVLAOFT-GRPO-LIBERO-90/blob/4e0e33ea25bbaca02e27f555c58e59f29a08d524/README.md\#L78-L93}{\textcolor{airnavy}{RLinf-GRPO (90)}} & OFT + GRPO on 90 & 90$\times$50$\times$2 & 96.44\\
\href{https://arxiv.org/html/2612.36421v1\#S4.T2}{\textcolor{airnavy}{SLOVA}} & BC + alignment & 90$\times$50$\times$3 & 95.70\\
\href{https://arxiv.org/html/2606.23420v1\#S3.T3}{\textcolor{airnavy}{LAFM}} & BC, 3959 demos & 90$\times$50$\times$3 & 93.00\\
\href{https://arxiv.org/html/2606.23420v1\#S3.T3}{\textcolor{airnavy}{$\pi_0$ (LAFM study)}} & Pretrained + BC & 90$\times$50$\times$3 & 92.10\\
\href{https://arxiv.org/html/2505.08243v2\#A1.T1}{\textcolor{airnavy}{Full ECoT}} & BC + reasoning & 90$\times$50 & 90.80\\
\href{https://arxiv.org/html/2505.08243v2\#A1.T1}{\textcolor{airnavy}{ECoT-Lite (dropout)}} & BC + reasoning & 90$\times$50 & 89.40\\
\href{https://papers.nips.cc/paper_files/paper/2024/file/ff887781480973bd3cb6026feb378d1e-Paper-Conference.pdf\#page=26}{\textcolor{airnavy}{BAKU (Table 10)}} & Multi-task BC & 90$\times$10$\times$3 & 89.00\\
\href{https://arxiv.org/html/2612.36421v1\#S4.T2}{\textcolor{airnavy}{QueST (SLOVA study)}} & BC from scratch & 90$\times$50$\times$3 & 88.70\\
\href{https://arxiv.org/html/2612.36421v1\#S4.T2}{\textcolor{airnavy}{BAKU (SLOVA study)}} & BC from scratch & 90$\times$50$\times$3 & 88.50\\
\href{https://arxiv.org/html/2606.23420v1\#S3.T3}{\textcolor{airnavy}{ACT (LAFM study)}} & BC from scratch & 90$\times$50$\times$3 & 86.20\\
\href{https://arxiv.org/html/2611.24789v1\#S4.T1}{\textcolor{airnavy}{HINT-WAM}} & Post-training on 90 & 90$\times$50 & 85.18\\
\pubstrip{}{\sffamily\bfseries\color{tabink}AirDive} & Task programs and frozen ranking & 90$\times$50 & \textbf{93.27}\\
\midrule\multicolumn{4}{@{}l}{\rule{0pt}{2.35ex}{\sffamily\bfseries\color{tabink}One start per task}\rule[-.58ex]{0pt}{0pt}}\\
\href{https://arxiv.org/html/2609.29394v1\#S4.F4}{\textcolor{airnavy}{RACaP}} & Seed 0, 49/90 (reported 54.40\%) & 90$\times$1 & 54.44\\
\pubstrip{}{\sffamily\bfseries\color{tabink}AirDive} & Initial index 0, 83/90 & 90$\times$1 & \textbf{92.22}\\
\midrule\multicolumn{4}{@{}l}{\rule{0pt}{2.35ex}{\sffamily\bfseries\color{tabink}Transfer from Base or Long without training on the 90 tasks}\rule[-.58ex]{0pt}{0pt}}\\
\href{https://arxiv.org/html/2611.41235v2\#S6}{\textcolor{airnavy}{$\pi_{0.5}$ (Venture, 165/900)}} & Base checkpoint & 90$\times$10 & 18.33\\
\href{https://arxiv.org/html/2611.41235v2\#S6}{\textcolor{airnavy}{GR00T N1.7 (Venture, 143/900)}} & Long checkpoint & 90$\times$10 & 15.89\\
\href{https://arxiv.org/html/2611.24789v1\#S4.T1}{\textcolor{airnavy}{Fast-WAM (HINT study)}} & Base checkpoint & 90$\times$50 & 15.56\\
\bottomrule\end{tabular*}
\end{minipage}\par\smallskip
\textbf{One start or fifty?} RACaP uses an 8,000-step limit on development seed 0. The two one-start protocols can differ in scene. Over 4,500 starts AirDive solves 4,197, leading LAFM by 0.27 points and trailing COIN by 3.33.

\clearpage\subsection*{LIBERO-PRO across perturbations and start indices}\phantomsection\addcontentsline{toc}{subsection}{LIBERO-PRO across perturbations and start indices}\label{pub:pro}
For 40 tasks, Language rephrases instructions, Object substitutes an object, Position swaps locations and Task changes the objective.

\par\smallskip\noindent\begin{minipage}{\linewidth}
\captionsetup{type=table,hypcap=false}
\caption{\textbf{Which perturbations enter the average?} $160\times50$ denotes four axes on 40 tasks. K9D-v2 uses logs before repairs. MFM calibrates on indices 0--4. RageVLA and the official rows average 16 rounded cells without Environment.}\label{tab:pubpro}
\centering\fontsize{8.85}{10.6}\selectfont\setlength{\tabcolsep}{2.45pt}\renewcommand{\arraystretch}{0.984}
\begin{tabular*}{\linewidth}{@{\extracolsep{\fill}}llrr@{}}\toprule
Method & Setting & Size & Success\\
\midrule
\href{https://github.com/Aarav-111/Humanoid-Operating-System/blob/ae70e0ae2eb27ea4a0a63231e9b51a1a5e6d145e/Benchmarks/LIBERO-PRO/K9D-v2/results/official_eval.jsonl}{\textcolor{airnavy}{K9D-v2}} & Precomputed plans & 160$\times$50 & 93.89\\
\href{https://arxiv.org/html/2611.31452v1\#S5.T1}{\textcolor{airnavy}{MFM-VLA + Code Policy}} & VLA tuning + routing & 160$\times$50 & 84.40\\
\href{https://arxiv.org/html/2611.31452v1\#S5.T1}{\textcolor{airnavy}{MFM-VLA}} & VLA tuning + routing & 160$\times$50 & 69.80\\
\href{https://arxiv.org/html/2611.23517v1\#S5.T3}{\textcolor{airnavy}{RageVLA n1}} & Augmented Base demos & 160$\times$50 & 68.88\\
\href{https://arxiv.org/html/2611.18562v2\#A3.T3}{\textcolor{airnavy}{PEAR}} & Base RL, no demos & 160$\times$50 & 62.10\\
\href{https://arxiv.org/html/2611.31452v1\#S5.T1}{\textcolor{airnavy}{$\pi_{0.5}$ (MFM study)}} & Base checkpoint & 160$\times$50 & 54.90\\
\pubstrip{}{\sffamily\bfseries\color{tabink}AirDive} & Frozen ranker and skills & 160$\times$50 & \textbf{81.04}\\
\midrule\multicolumn{4}{@{}l}{\rule{0pt}{2.35ex}{\sffamily\bfseries\color{tabink}Four axes with different samples or averaging}\rule[-.58ex]{0pt}{0pt}}\\
\href{https://arxiv.org/html/2611.31452v1\#S5.T1}{\textcolor{airnavy}{MFM-VLA + Code Policy}} & VLA tuning + routing & 160$\times$45 & 83.70\\
\href{https://arxiv.org/html/2612.09399v1\#S4.T1}{\textcolor{airnavy}{EVA}} & Frozen VLM + skills & 4,000 & 77.01\\
\href{https://arxiv.org/html/2611.31452v1\#S5.T1}{\textcolor{airnavy}{MFM-VLA}} & VLA tuning + routing & 160$\times$45 & 69.30\\
\href{https://arxiv.org/html/2611.37676v1\#A2.T35}{\textcolor{airnavy}{RALLY-Bob + Alice}} & Adversarial code search & 40 tasks$\times$4 axes & 66.00\\
\href{https://arxiv.org/html/2611.37676v1\#A2.T35}{\textcolor{airnavy}{ASPIRE + Alice}} & Adversarial code search & 40 tasks$\times$4 axes & 64.10\\
\href{https://arxiv.org/html/2609.23863v2\#S4.T2}{\textcolor{airnavy}{GAM}} & Base demo training & 4 suites$\times$4 axes & 61.00\\
\href{https://arxiv.org/html/2611.37676v1\#A2.T35}{\textcolor{airnavy}{RALLY-Bob}} & Code search & 40 tasks$\times$4 axes & 58.10\\
\href{https://arxiv.org/html/2611.37676v1\#A2.T35}{\textcolor{airnavy}{ASPIRE}} & Code search & 40 tasks$\times$4 axes & 54.10\\
\href{https://github.com/Zxy-MLlab/LIBERO-PRO/blob/eafdb809426b13153aa1e4c42d6601844217dfec/README.md\#L378-L601}{\textcolor{airnavy}{$\pi_{0.5}$ (official)}} & Base checkpoint & 4 suites$\times$4 axes & 53.31\\
\href{https://github.com/Zxy-MLlab/LIBERO-PRO/blob/eafdb809426b13153aa1e4c42d6601844217dfec/README.md\#L378-L601}{\textcolor{airnavy}{OpenVLA (official)}} & Base checkpoint & 4 suites$\times$4 axes & 47.56\\
\href{https://github.com/Zxy-MLlab/LIBERO-PRO/blob/eafdb809426b13153aa1e4c42d6601844217dfec/README.md\#L378-L601}{\textcolor{airnavy}{$\pi_0$ (official)}} & Base checkpoint & 4 suites$\times$4 axes & 45.25\\
\midrule\multicolumn{4}{@{}l}{\rule{0pt}{2.35ex}{\sffamily\bfseries\color{tabink}Indices 0--4 on four axes, recounted in \cref{tab:pubcoder}}\rule[-.58ex]{0pt}{0pt}}\\
\href{https://arxiv.org/html/2612.17172v1\#S4.F5}{\textcolor{airnavy}{PyRUA-Coder 1.0}} & 645/800 (reported 80.60\%) & 160$\times$5 & 80.625\\
\pubstrip{}{\sffamily\bfseries\color{tabink}AirDive} & 646/800 & 160$\times$5 & \textbf{80.750}\\
\midrule\multicolumn{4}{@{}l}{\rule{0pt}{2.35ex}{\sffamily\bfseries\color{tabink}Position and Task only}\rule[-.58ex]{0pt}{0pt}}\\
\href{https://arxiv.org/html/2607.00272v2\#A5.T13}{\textcolor{airnavy}{ASPIRE + Evo}} & Per-variant code search & 80$\times$50 & 98.80\\
\href{https://arxiv.org/html/2611.37676v1\#A2.T20}{\textcolor{airnavy}{RALLY-Bob}} & Per-variant code search & 80$\times$50 & 98.30\\
\href{https://github.com/Aarav-111/Humanoid-Operating-System/blob/ae70e0ae2eb27ea4a0a63231e9b51a1a5e6d145e/Benchmarks/LIBERO-PRO/K9D-v2/results/official_eval.jsonl}{\textcolor{airnavy}{K9D-v2}} & Precomputed plans & 80$\times$50 & 94.05\\
\href{https://arxiv.org/html/2610.02459v1\#S4.T1}{\textcolor{airnavy}{OpenRUA}} & Frozen LLM & 80$\times$10 & 87.00\\
\href{https://arxiv.org/html/2611.32016v1\#S4.T2}{\textcolor{airnavy}{RoboHarness-RL}} & Teacher SFT + RL & 80$\times$10 & 73.30\\
\pubstrip{}{\sffamily\bfseries\color{tabink}AirDive} & Frozen ranker and skills & 80$\times$50 & \textbf{79.30}\\
\midrule\multicolumn{4}{@{}l}{\rule{0pt}{2.35ex}{\sffamily\bfseries\color{tabink}Position only}\rule[-.58ex]{0pt}{0pt}}\\
\href{https://arxiv.org/html/2610.22496v1\#S5.T6}{\textcolor{airnavy}{RAX (adapted)}} & Code search + adaptation & 40$\times$50 & 84.40\\
\href{https://arxiv.org/html/2610.22496v1\#S5.T6}{\textcolor{airnavy}{RAX}} & Code search, fixed LLM & 40$\times$50 & 76.00\\
\pubstrip{}{\sffamily\bfseries\color{tabink}AirDive} & Frozen ranker and skills & 40$\times$50 & \textbf{77.30}\\
\bottomrule\end{tabular*}
\end{minipage}\par\smallskip
\par\smallskip\noindent\begin{minipage}{\linewidth}
\captionsetup{type=table,hypcap=false}
\caption{\textbf{Public indices 0--4 for each condition.} C denotes \href{https://github.com/DAGroup-PKU/PyRUA-Lean/blob/924b4157f7e78f4c54ef61d6fa8e018e58d0052d/src/pyrualean/coder/evaluation/reference/libero_pro.jsonl}{\textcolor{airnavy}{PyRUA-Coder}}, A denotes AirDive. We match suite, axis, task number and initial index. C counts native success within budget, including 18 runs without a successful finish action. File repairs in C prevent an assumption of identical scenes.}\label{tab:pubcoder}
\centering\fontsize{9.25}{11.1}\selectfont\setlength{\tabcolsep}{2.45pt}\renewcommand{\arraystretch}{1.09}
\begin{tabular*}{\linewidth}{@{\extracolsep{\fill}}lrrrrrrrr@{}}\toprule
Axis & Indices & Both & A only & C only & Neither & A wins & C wins & $A-C$\\
\midrule
Language & 200 & 171 & 24 & 5 & 0 & 195 & 176 & $+19$\\
Object & 200 & 117 & 21 & 31 & 31 & 138 & 148 & $-10$\\
Position & 200 & 133 & 19 & 25 & 23 & 152 & 158 & $-6$\\
Task & 200 & 147 & 14 & 16 & 23 & 161 & 163 & $-2$\\
\pubstrip{}{\sffamily\bfseries\color{tabink}All} & 800 & 568 & 78 & 77 & 77 & 646 & 645 & \textbf{$+1$}\\
\bottomrule\end{tabular*}
\end{minipage}\par\smallskip
\textbf{A one-win margin hides 155 different verdicts.} AirDive gains 19 wins on Language and gives up 18 on the other axes combined. Removing 20 records affected by \href{https://github.com/DAGroup-PKU/PyRUA-Lean/blob/924b4157f7e78f4c54ef61d6fa8e018e58d0052d/install/coder/libero.sh\#L65-L72}{\textcolor{airnavy}{file repairs}} leaves 629 against 628. Across all 800, K9D-v2 solves 751.

\clearpage\subsection*{LIBERO-Plus across seven perturbations}\phantomsection\addcontentsline{toc}{subsection}{LIBERO-Plus across seven perturbations}\label{pub:plus}
AirDive solves 9,446 of 10,030 variants. It reaches 100\% when only the background changes. Camera and Layout account for 351 of 584 errors. These two categories probe viewpoint and object arrangement, respectively.

\par\smallskip\noindent\begin{minipage}{\linewidth}
\captionsetup{type=table,hypcap=false}
\caption{\textbf{Sensitivity to the start, instruction and image.} Robot changes the initial arm pose. BG changes the background. Teal marks the highest score within a block, including ties. The three blocks use different supervision and observation protocols.}\label{tab:pubplus}
\centering\fontsize{9.1}{10.9}\selectfont\setlength{\tabcolsep}{1.75pt}\renewcommand{\arraystretch}{1.072}
\begin{tabular*}{\linewidth}{@{\extracolsep{\fill}}lrrrrrrrr@{}}\toprule
Method & Camera & Robot & Language & Light & BG & Noise & Layout & Overall\\
\midrule
\midrule\multicolumn{9}{@{}l}{\rule{0pt}{2.35ex}{\sffamily\bfseries\color{tabink}\href{https://arxiv.org/html/2611.37676v1\#A2.T36}{\textcolor{airnavy}{RALLY, Table 36}}. Programs with and without adversarial refinement}\rule[-.58ex]{0pt}{0pt}}\\
ASPIRE & 79.9 & 70.1 & 90.0 & 87.7 & 83.5 & 30.0 & 79.1 & 72.9\\
ASPIRE + Alice & \textcolor{airteal}{\textbf{94.7}} & 85.2 & \textcolor{airteal}{\textbf{100.0}} & \textcolor{airteal}{\textbf{100.0}} & 96.5 & 78.0 & 85.0 & 90.5\\
RHO & 52.7 & 69.2 & 77.5 & 73.0 & 68.7 & 15.0 & 54.8 & 57.7\\
RHO + Alice & 73.2 & 75.0 & 87.5 & 86.9 & 82.8 & 35.4 & 67.0 & 71.5\\
GaP & 54.1 & 65.8 & 71.5 & 72.9 & 66.7 & 14.3 & 58.5 & 56.1\\
GaP + Alice & 70.0 & 76.5 & 80.3 & 77.8 & 78.4 & 46.2 & 63.4 & 69.8\\
RALLY-Bob & 83.2 & 72.1 & 97.5 & 94.2 & 95.5 & 30.8 & 81.5 & 77.2\\
RALLY-Bob + Alice & 93.8 & 81.2 & \textcolor{airteal}{\textbf{100.0}} & \textcolor{airteal}{\textbf{100.0}} & 98.6 & 80.1 & 86.0 & 90.5\\
\pubstrip{}{\sffamily\bfseries\color{tabink}AirDive (equal tasks)} & 90.57 & \textcolor{airteal}{\textbf{96.96}} & 91.57 & 99.31 & \textcolor{airteal}{\textbf{100.00}} & \textcolor{airteal}{\textbf{97.51}} & \textcolor{airteal}{\textbf{87.10}} & \textbf{\textcolor{airteal}{\textbf{94.18}}}\\
\midrule\multicolumn{9}{@{}l}{\rule{0pt}{2.35ex}{\sffamily\bfseries\color{tabink}\href{https://github.com/shengshu-ai/Motubrain-2.0/blob/main/docs/benchmarks/evaluation.md}{\textcolor{airnavy}{Motubrain 2.0}}. Learned policies in the release comparison}\rule[-.58ex]{0pt}{0pt}}\\
$\pi_0$ & 13.8 & 6.0 & 58.8 & 85.0 & 81.4 & 79.0 & 68.9 & 53.6\\
OpenVLA-OFT & 56.4 & 31.9 & 79.5 & 88.7 & 93.3 & 75.8 & 74.2 & 69.6\\
X-VLA & 23.4 & 89.7 & 75.7 & 88.2 & 96.0 & 62.7 & 71.8 & 71.4\\
$\pi_{0.5}$ & 78.4 & 73.6 & 80.8 & 96.2 & 94.1 & 89.0 & 84.5 & 84.4\\
InternVLA-A1.5 & 83.1 & 55.1 & 86.9 & 96.4 & 98.2 & 95.6 & 85.2 & 84.8\\
Qwen-RobotManip & 89.9 & 83.9 & 86.5 & 98.6 & 99.9 & \textcolor{airteal}{\textbf{97.9}} & 87.5 & 91.4\\
OpenWAM-$\alpha$ & 33.8 & 76.1 & 88.0 & 97.0 & 87.1 & 39.8 & 77.5 & 69.2\\
LaWAM & 33.8 & 96.5 & 85.2 & 93.6 & 94.0 & 68.3 & 83.5 & 77.7\\
LingBot-VA & 62.9 & 93.9 & 84.1 & 92.3 & 80.1 & 75.6 & 79.3 & 80.7\\
ABot-M0.5 & 70.5 & 87.4 & 88.6 & 94.0 & 89.7 & 75.5 & 85.2 & 83.4\\
InternW0-$\Delta$ & 90.6 & 91.1 & 92.9 & 95.8 & 99.4 & 94.0 & 88.4 & 92.8\\
PICA-WAM & 86.7 & 91.7 & \textcolor{airteal}{\textbf{95.3}} & 98.0 & 99.3 & 96.6 & 88.4 & 93.3\\
Motubrain 2.0 & \textcolor{airteal}{\textbf{94.5}} & 94.2 & 93.4 & \textcolor{airteal}{\textbf{99.8}} & 98.3 & 97.3 & \textcolor{airteal}{\textbf{90.2}} & \textcolor{airteal}{\textbf{95.1}}\\
\pubstrip{}{\sffamily\bfseries\color{tabink}AirDive (equal variants)} & 90.18 & \textcolor{airteal}{\textbf{96.90}} & 91.41 & 98.95 & \textcolor{airteal}{\textbf{100.00}} & 97.44 & 87.28 & \textbf{94.18}\\
\midrule\multicolumn{9}{@{}l}{\rule{0pt}{2.35ex}{\sffamily\bfseries\color{tabink}\href{https://arxiv.org/html/2611.22584v1\#S3.T1}{\textcolor{airnavy}{InteractVLA, Table 1}} and \href{https://arxiv.org/html/2611.22584v1\#S3.T3}{\textcolor{airnavy}{Table 3}}. Standalone and assisted MR-0}\rule[-.58ex]{0pt}{0pt}}\\
MR-0 & 85.1 & 64.0 & 90.4 & 95.8 & 99.8 & 90.3 & 96.9 & 88.5\\
InteractVLA, train data & 93.2 & 64.0 & 97.2 & 99.8 & 99.8 & 95.2 & 97.9 & 91.3\\
InteractVLA, offline Sol & 95.9 & 81.0 & 94.3 & \textcolor{airteal}{\textbf{100.0}} & 99.9 & 94.4 & 98.2 & 94.5\\
GPT-6.1 Sol + MR-0 & 87.6 & 94.3 & 91.6 & 94.7 & \textcolor{airteal}{\textbf{100.0}} & 96.3 & 89.5 & 93.1\\
InteractVLA, online Sol & 98.4 & 96.2 & \textcolor{airteal}{\textbf{100.0}} & \textcolor{airteal}{\textbf{100.0}} & 99.9 & 95.9 & 98.4 & 98.3\\
InteractVLA + RSI & \textcolor{airteal}{\textbf{99.5}} & \textcolor{airteal}{\textbf{98.9}} & 99.9 & \textcolor{airteal}{\textbf{100.0}} & \textcolor{airteal}{\textbf{100.0}} & \textcolor{airteal}{\textbf{98.4}} & \textcolor{airteal}{\textbf{99.2}} & \textcolor{airteal}{\textbf{99.4}}\\
\midrule\multicolumn{9}{@{}l}{\rule{0pt}{2.35ex}{\sffamily\bfseries\color{tabink}AirDive denominators}\rule[-.58ex]{0pt}{0pt}}\\
Successes & 1,442 & 1,502 & 1,405 & 1,130 & 1,076 & 1,560 & 1,331 & 9,446\\
Variants & 1,599 & 1,550 & 1,537 & 1,142 & 1,076 & 1,601 & 1,525 & 10,030\\
\bottomrule\end{tabular*}
\end{minipage}\par\smallskip
\textbf{The difference depends on the perturbation.} With equal task weights, AirDive leads RALLY-Bob with Alice by 17.4 points on Noise and 15.8 on Robot. It trails by 8.4 on Language and 3.2 on Camera. We average within each task first, then across the 40 tasks. The overall entry pools categories within a task before averaging.

\textbf{What the robot sees.} AirDive receives simulator depth and calibrated poses and uses 220 to 520 control steps. RALLY allows 1,000 steps or 4,000 on Long. Motubrain uses RGB histories and distillation from demonstrations \citep{rally26,motubrain26}. Its 9,538 wins put it 92 ahead on the variant count. We retain reported totals. The X-VLA, ABot and first three MR-0 rows do not reproduce those totals under our variant counts. RSI allows repeated attempts.

\clearpage\subsection*{RoboTwin 2.0 under randomized scenes}\phantomsection\addcontentsline{toc}{subsection}{RoboTwin 2.0 under randomized scenes}\label{pub:twin}
AirDive solves 188 of 250 starts on 50 tasks. At five starts per task, its 75.20\% is the highest rate in the first block below. We used these scenes to develop our programs. The official board uses twenty times as many starts per task.

\par\smallskip\noindent\begin{minipage}{\linewidth}
\captionsetup{type=table,hypcap=false}
\caption{\textbf{Agents and policies at different evaluation scales.} The first block matches the numbers of tasks and starts. Memory, scene construction, action budgets and access to skill libraries vary. We use the row without a VLA from PyRUA-Lean for the program comparison in \cref{tab:seven71}.}\label{tab:pubtwin}
\centering\fontsize{9.0}{10.8}\selectfont\setlength{\tabcolsep}{1.85pt}\renewcommand{\arraystretch}{1.14}
\begin{tabular*}{\linewidth}{@{\extracolsep{\fill}}lllrr@{}}\toprule
Method & Controller or protocol & Training & Size & Success\\
\midrule
\href{https://freemty.github.io/ora/appendix/}{\textcolor{airnavy}{ORA}} & DeepSeek V4.1 Flash & No robot training & 50$\times$5 & 69.20\\
\href{https://arxiv.org/pdf/2610.01939v2\#page=6}{\textcolor{airnavy}{PyRUA-Lean}} & Astra + LingBot & Frozen VLA & 50$\times$5 & 69.20\\
\href{https://arxiv.org/pdf/2610.01939v2\#page=8}{\textcolor{airnavy}{PyRUA-Lean (no VLA)}} & Astra + guides & No VLA fit & 50$\times$5 & 68.80\\
\href{https://arxiv.org/pdf/2612.05148v1\#page=8}{\textcolor{airnavy}{CARE-VLA}} & Codex + retrieval & Frozen VLA & 50$\times$5 & 61.60\\
\href{https://arxiv.org/pdf/2610.01939v2\#page=6}{\textcolor{airnavy}{RPent}} & Astra + LingBot & Frozen VLA & 50$\times$5 & 60.00\\
\href{https://arxiv.org/pdf/2607.08448v5\#page=10}{\textcolor{airnavy}{Harness VLA}} & Claude Code & Frozen VLA & 50$\times$5 & 58.40\\
\href{https://arxiv.org/pdf/2611.32016v1\#page=6}{\textcolor{airnavy}{RoboHarness-RL}} & Qwen3.5-9B & Clean SFT + RL & 50$\times$5 & 38.00\\
\href{https://arxiv.org/pdf/2611.32016v1\#page=6}{\textcolor{airnavy}{LiteHarness}} & Qwen3.5-27B & No robot training & 50$\times$5 & 29.60\\
\pubstrip{}{\sffamily\bfseries\color{tabink}AirDive} & Development scenes & Fixed weights & 50$\times$5 & \textbf{75.20}\\
\midrule\multicolumn{5}{@{}l}{\rule{0pt}{2.35ex}{\sffamily\bfseries\color{tabink}Different trials per task, unspecified counts or a task subset}\rule[-.58ex]{0pt}{0pt}}\\
\href{https://hexafuture.ai/blog/hexashell-universal/assets/HexaShell-Universal-20261104.pdf\#page=24}{\textcolor{airnavy}{HexaShell}} & Astra + task skills & Skill search & 50$\times$15 & 96.80\\
\href{https://arxiv.org/pdf/2609.22966v1\#page=7}{\textcolor{airnavy}{RoboDawn (one-shot)}} & Astra + one demo & In-context & 50 tasks & 73.60\\
\href{https://arxiv.org/pdf/2609.22966v1\#page=7}{\textcolor{airnavy}{RoboDawn}} & Astra zero-shot & No task training & 50 tasks & 53.20\\
\href{https://arxiv.org/pdf/2611.24789v1\#page=6}{\textcolor{airnavy}{HINT-WAM}} & Hard subset & Post-trained & 25$\times$50 & 83.68\\
\bottomrule\end{tabular*}
\end{minipage}\par\smallskip
\par\smallskip\noindent\begin{minipage}{\linewidth}
\captionsetup{type=table,hypcap=false}
\caption{\textbf{The \href{https://github.com/RoboTwin-Platform/RoboTwin-Platform.github.io/blob/293893a47090320f7b29d1b58ca4f466b29ff75c/data/robotwin_leaderboard.json}{\textcolor{airnavy}{official RoboTwin board}} on 2 December 2026.} All rows use one jointly trained policy and 100 trials per task for each scene type. We show the six highest randomized scores and two widely used policies. Depth denotes measured depth or derived point clouds. HumanWAM uses generated goal images.}\label{tab:pubtwfull}
\centering\fontsize{9.1}{10.9}\selectfont\setlength{\tabcolsep}{2.45pt}\renewcommand{\arraystretch}{1.12}
\begin{tabular*}{\linewidth}{@{\extracolsep{\fill}}lcrrr@{}}\toprule
Policy & Depth & Clean & Randomized & Change\\
\midrule
Noe-0-Preview & No & 94.30 & 87.44 & $-6.86$\\
HumanWAM-Goal & No & 92.66 & 86.50 & $-6.16$\\
Awomo-0.6 & No & 88.16 & 84.78 & $-3.38$\\
Motubrain 2.0 & Yes & 91.42 & 83.16 & $-8.26$\\
CloudRobo-WM & No & 95.28 & 82.68 & $-12.60$\\
GO-3 Nano Preview & No & 88.54 & 81.48 & $-7.06$\\
$\pi_{0.5}$ & No & 70.66 & 46.00 & $-24.66$\\
X-VLA & No & 67.96 & 20.95 & $-47.01$\\
\bottomrule\end{tabular*}
\end{minipage}\par\smallskip
\par\smallskip\noindent\begin{minipage}{\linewidth}
\captionsetup{type=table,hypcap=false}
\caption{\textbf{Do the same tasks defeat other policies?} We group tasks by AirDive wins after the fact. Columns show average randomized success for the four highest scoring joint policies with complete task results and for all 33 with that breakdown. We join by task name.}\label{tab:pubtwinskill}
\centering\fontsize{9.1}{10.9}\selectfont\setlength{\tabcolsep}{2.45pt}\renewcommand{\arraystretch}{1.16}
\begin{tabular*}{\linewidth}{@{\extracolsep{\fill}}lrrrrrr@{}}\toprule
Wins out of 5 & Tasks & Noe & Awomo & Motubrain & CloudRobo & All 33\\
\midrule
0 & 2 & 75.00 & 79.00 & 78.00 & 75.50 & 38.53\\
1 & 4 & 86.50 & 87.25 & 85.25 & 82.75 & 58.62\\
2 & 2 & 68.50 & 71.00 & 60.00 & 69.50 & 36.48\\
3 & 9 & 88.22 & 76.89 & 80.89 & 82.67 & 43.63\\
4 & 12 & 92.25 & 91.67 & 86.75 & 86.42 & 53.71\\
5 & 21 & 87.52 & 85.62 & 84.38 & 82.48 & 49.82\\
\bottomrule\end{tabular*}
\end{minipage}\par\smallskip
\textbf{Where the skills break.} AirDive succeeds on all five starts for 21 tasks and on none for two. On these two tasks, placing both shoes and turning a switch, Noe-0-Preview reports 97\% and 53\%. Four AirDive wins use a bounded search over positions (\cref{app:twin61}).

\clearpage\subsection*{RoboCasa365 from atomic actions to composite tasks}\phantomsection\addcontentsline{toc}{subsection}{RoboCasa365 from atomic actions to composite tasks}\label{pub:casa}
AirDive solves 62 of 90 atomic, nine of 80 seen composite and eleven of 80 unseen composite instances. All 100 starts without a corresponding composite skill count as failures (\cref{tab:casatask63}).

\par\smallskip\noindent\begin{minipage}{\linewidth}
\captionsetup{type=table,hypcap=false}
\caption{\textbf{Success by task type.} Seen and Unseen refer to the composite splits. We use target kitchens in the first two blocks. The last two follow \href{https://arxiv.org/pdf/2611.01112v1\#page=20}{\textcolor{airnavy}{Auriga, Table 5}} and \href{https://arxiv.org/html/2611.22584v1\#S3.T5}{\textcolor{airnavy}{InteractVLA, Table 5}}.}\label{tab:pubcasa}
\centering\fontsize{9.0}{10.8}\selectfont\setlength{\tabcolsep}{2.45pt}\renewcommand{\arraystretch}{1.02}
\begin{tabular*}{\linewidth}{@{\extracolsep{\fill}}llrrrr@{}}\toprule
System & Protocol & Atomic & Seen & Unseen & Composite\\
\midrule
\href{https://arxiv.org/pdf/2611.01112v1\#page=20}{\textcolor{airnavy}{Auriga}} & Agent & 92.2 & 67.5 & 57.5 & 62.5\\
\href{https://arxiv.org/pdf/2611.01112v1\#page=20}{\textcolor{airnavy}{RPent (Astra)}} & Agent and VLA & 87.8 & 43.8 & 42.5 & 43.1\\
\href{https://arxiv.org/pdf/2610.01939v2\#page=8}{\textcolor{airnavy}{PyRUA-Lean}} & Agent and VLA & 86.7 & \na & \na & 39.4\\
\href{https://arxiv.org/pdf/2610.01939v2\#page=8}{\textcolor{airnavy}{PyRUA-Lean}} & No VLA & 65.6 & \na & \na & 20.0\\
\href{https://arxiv.org/pdf/2611.01112v1\#page=20}{\textcolor{airnavy}{RLDX-1}} & VLA & 60.0 & 21.3 & 5.0 & 13.1\\
\pubstrip{}{\sffamily\bfseries\color{tabink}AirDive} & Program library & 68.89 & 11.25 & 13.75 & \textbf{12.50}\\
\midrule\multicolumn{6}{@{}l}{\rule{0pt}{2.35ex}{\sffamily\bfseries\color{tabink}More atomic starts in target kitchens}\rule[-.58ex]{0pt}{0pt}}\\
\href{https://github.com/RLinf/RPent/blob/902ac6beef674559787d77ec130ed5e6834fc61b/robots/robocasa/eval/target50_codex_results.md}{\textcolor{airnavy}{RPent (GPT-5.5)}} & 10 atomic, 5 composite & 90.56 & 61.25 & 15.00 & 38.13\\
\href{https://arxiv.org/html/2610.02459v1\#S4.T4}{\textcolor{airnavy}{OpenRUA}} & 10 per task & 61.1 & 26.3 & 28.1 & \na\\
\midrule\multicolumn{6}{@{}l}{\rule{0pt}{2.35ex}{\sffamily\bfseries\color{tabink}Learned policies in pretraining kitchens}\rule[-.58ex]{0pt}{0pt}}\\
\href{https://arxiv.org/pdf/2611.01112v1\#page=20}{\textcolor{airnavy}{WorldDreamer}} & WAM & 66.3 & 26.7 & 9.0 & 17.9\\
\href{https://arxiv.org/pdf/2611.01112v1\#page=20}{\textcolor{airnavy}{$\pi_{0.5}$}} & VLA & 39.6 & 7.1 & 1.2 & 4.2\\
\href{https://arxiv.org/pdf/2611.01112v1\#page=20}{\textcolor{airnavy}{$\pi_0$}} & VLA & 34.6 & 6.1 & 1.1 & 3.6\\
\midrule\multicolumn{6}{@{}l}{\rule{0pt}{2.35ex}{\sffamily\bfseries\color{tabink}Agent refinement or task memory}\rule[-.58ex]{0pt}{0pt}}\\
\href{https://arxiv.org/html/2611.22584v1\#S3.T5}{\textcolor{airnavy}{InteractVLA + RSI}} & GPT-6 Astra & 93.6 & 89.2 & 84.8 & \na\\
\href{https://arxiv.org/html/2611.22584v1\#S3.T5}{\textcolor{airnavy}{HexaShell 1.5}} & Pretraining, memory & 91.1 & 85.0 & 80.0 & \na\\
\bottomrule\end{tabular*}
\end{minipage}\par\smallskip
\par\smallskip\noindent\begin{minipage}{\linewidth}
\captionsetup{type=table,hypcap=false}
\caption{\textbf{Target50, successes per scheduled start.} Au denotes \href{https://arxiv.org/pdf/2611.01112v1\#page=41}{\textcolor{airnavy}{Auriga (Fig. 19)}}, RP denotes \href{https://github.com/RLinf/RPent/blob/902ac6beef674559787d77ec130ed5e6834fc61b/robots/robocasa/eval/target50_codex_results.md}{\textcolor{airnavy}{RPent with Codex}} and Air denotes AirDive. RP uses ten starts on atomic tasks. Teal marks gains over Au.}\label{tab:pubcasacells}
\centering\fontsize{8.6}{10.3}\selectfont\setlength{\tabcolsep}{1.75pt}\renewcommand{\arraystretch}{0.958}
\begin{tabular*}{\linewidth}{@{\extracolsep{\fill}}lrrrclrrr@{}}\toprule
Task & \tabbase{Au} & \tabbase{RP} & \tabalt{Air} &  & Task & \tabbase{Au} & \tabbase{RP} & \tabalt{Air}\\
\midrule
\multicolumn{9}{c}{{\sffamily\bfseries\color{tabink}Atomic}}\\
close blender lid & 4/5 & 5/10 & 0/5 & \hspace{8pt} & counter to stove & 5/5 & 10/10 & 4/5\\
close fridge & 5/5 & 8/10 & 5/5 & \hspace{8pt} & drawer to counter & 5/5 & 9/10 & 1/5\\
close toaster oven door & 5/5 & 9/10 & 5/5 & \hspace{8pt} & sink to counter & 5/5 & 10/10 & 5/5\\
coffee setup mug & 4/5 & 9/10 & 4/5 & \hspace{8pt} & toaster to counter & 5/5 & 8/10 & 3/5\\
navigate kitchen & 5/5 & 9/10 & 3/5 & \hspace{8pt} & slide dishwasher rack & 5/5 & 9/10 & 2/5\\
open cabinet & 5/5 & 10/10 & 4/5 & \hspace{8pt} & turn off stove & 5/5 & 10/10 & 4/5\\
open drawer & 5/5 & 9/10 & 5/5 & \hspace{8pt} & turn on electric kettle & 5/5 & 10/10 & 3/5\\
open stand mixer head & 4/5 & 10/10 & 4/5 & \hspace{8pt} & turn on microwave & 5/5 & 9/10 & 5/5\\
counter to cabinet & 3/5 & 9/10 & 1/5 & \hspace{8pt} & turn on sink faucet & 3/5 & 10/10 & \textcolor{airteal}{\textbf{4/5}}\\
\hline
\multicolumn{9}{c}{{\sffamily\bfseries\color{tabink}Composite, seen}}\\
scrub cutting board & 5/5 & 5/5 & 4/5 & \hspace{8pt} & set up cutting station & 4/5 & 1/5 & 0/5\\
stack bowls cabinet & 3/5 & 5/5 & 0/5 & \hspace{8pt} & get toasted bread & 5/5 & 1/5 & 0/5\\
wash lettuce & 5/5 & 4/5 & 1/5 & \hspace{8pt} & deliver straw & 5/5 & 0/5 & 0/5\\
rinse sink basin & 5/5 & 5/5 & 1/5 & \hspace{8pt} & kettle boiling & 4/5 & 3/5 & 1/5\\
pre soak pan & 5/5 & 2/5 & 2/5 & \hspace{8pt} & prepare coffee & 4/5 & 5/5 & 0/5\\
stir vegetables & 2/5 & 2/5 & 0/5 & \hspace{8pt} & store leftovers in bowl & 0/5 & 4/5 & 0/5\\
load dishwasher & 3/5 & 2/5 & 0/5 & \hspace{8pt} & searing meat & 3/5 & 4/5 & 0/5\\
steam in microwave & 1/5 & 3/5 & 0/5 & \hspace{8pt} & pack identical lunches & 0/5 & 3/5 & 0/5\\
\hline
\multicolumn{9}{c}{{\sffamily\bfseries\color{tabink}Composite, unseen}}\\
arrange bread basket & 4/5 & 1/5 & 0/5 & \hspace{8pt} & make ice lemonade & 0/5 & 1/5 & 0/5\\
arrange tea & 5/5 & 1/5 & 0/5 & \hspace{8pt} & pan transfer & 4/5 & 0/5 & 3/5\\
bread selection & 4/5 & 1/5 & 0/5 & \hspace{8pt} & portion hot dogs & 5/5 & 1/5 & 0/5\\
categorize condiments & 2/5 & 2/5 & \textcolor{airteal}{\textbf{3/5}} & \hspace{8pt} & sort bottles by type & 3/5 & 1/5 & 0/5\\
cutting tool selection & 5/5 & 1/5 & 4/5 & \hspace{8pt} & separate freezer rack & 0/5 & 0/5 & 0/5\\
garnish pancake & 1/5 & 0/5 & 0/5 & \hspace{8pt} & waffle reheat & 2/5 & 1/5 & 0/5\\
gather tableware & 3/5 & 1/5 & 0/5 & \hspace{8pt} & wash fruit colander & 2/5 & 1/5 & 0/5\\
heat kebab sandwich & 2/5 & 0/5 & 0/5 & \hspace{8pt} & weigh ingredients & 4/5 & 0/5 & 1/5\\
\bottomrule\end{tabular*}
\end{minipage}\par\smallskip
\small \textbf{Mug seeds.} Auriga uses 1--5. AirDive and PyRUA-Lean replace 4 with 6. RP solves 61 of 160 composite starts.

\clearpage\subsection*{RoboDojo under five and four capability averages}\phantomsection\addcontentsline{toc}{subsection}{RoboDojo under five and four capability averages}\label{pub:dojo}
AirDive averages 62.29\% across five capabilities and 61.02\% across all 6,300 starts. Both rates count 118 unresolved starts as failures. Generalization has twice as many starts as Memory.

\par\smallskip\noindent\begin{minipage}{\linewidth}
\captionsetup{type=table,hypcap=false}
\caption{\textbf{Five capabilities and 6,300 scheduled starts.} SCAR restarts selected failures after refinement. The lower block shows the six highest success rates of 67 policies in the \href{https://robodojo-benchmark.com/data/leaderboard.generated.json}{\textcolor{airnavy}{27 December 2026 snapshot}} and two reference policies. Teal marks the maximum among the systems shown. PyRUA-RSI and other systems with fewer starts are in \cref{tab:pubshortdojo}.}\label{tab:pubdojo}
\centering\fontsize{9.0}{10.8}\selectfont\setlength{\tabcolsep}{1.8pt}\renewcommand{\arraystretch}{1.0}
\begin{tabular*}{\linewidth}{@{\extracolsep{\fill}}lrrrrrr@{}}\toprule
System & General. & Long & Memory & Open & Precision & Mean\\
\midrule
\href{https://arxiv.org/pdf/2611.01112v1\#page=18}{\textcolor{airnavy}{Auriga}} & 48.89 & 45.24 & \textcolor{airteal}{\textbf{92.99}} & \textcolor{airteal}{\textbf{63.08}} & 38.50 & 57.74\\
\href{https://github.com/DAGroup-PKU/PyRUA-Lean/blob/ef8fe6c570445f99156707b451555f14b755f1d0/integrations/xpolicylab/evaluation/robodojo_summary_rgbd.md}{\textcolor{airnavy}{PyRUA-Lean RGB-D}} & 45.44 & 51.75 & 64.00 & 62.25 & 41.08 & 52.91\\
\href{https://arxiv.org/html/2612.01225v1\#S3.T2}{\textcolor{airnavy}{SCAR, after restart}} & 21.67 & 36.42 & 56.00 & 30.67 & 35.83 & 36.12\\
\href{https://arxiv.org/html/2612.01225v1\#S3.T2}{\textcolor{airnavy}{SCAR, before restart}} & 19.67 & 34.67 & 54.11 & 29.42 & 34.00 & 34.37\\
\pubstrip{}{\sffamily\bfseries\color{tabink}AirDive} & \textcolor{airteal}{\textbf{55.67}} & \textcolor{airteal}{\textbf{62.75}} & 75.89 & 56.83 & \textcolor{airteal}{\textbf{60.33}} & \textbf{\textcolor{airteal}{\textbf{62.29}}}\\
\midrule\multicolumn{7}{@{}l}{\rule{0pt}{2.35ex}{\sffamily\bfseries\color{tabink}Published simulation policies}\rule[-.58ex]{0pt}{0pt}}\\
\href{https://robodojo-benchmark.com/data/leaderboard.generated.json}{\textcolor{airnavy}{PhysBrain-1.5-VLA-3B}} & 47.39 & 44.92 & 64.00 & 27.83 & 44.75 & 45.78\\
\href{https://robodojo-benchmark.com/data/leaderboard.generated.json}{\textcolor{airnavy}{GigaBrain-0.8-WAM-Preview}} & 46.28 & 39.42 & 55.11 & 23.08 & 33.25 & 39.43\\
\href{https://robodojo-benchmark.com/data/leaderboard.generated.json}{\textcolor{airnavy}{Era0}} & 41.67 & 39.67 & 56.33 & 19.17 & 36.08 & 38.58\\
\href{https://robodojo-benchmark.com/data/leaderboard.generated.json}{\textcolor{airnavy}{WALL-WM-2.0-Preview}} & 38.06 & 42.25 & 69.33 & 4.75 & 38.17 & 38.51\\
\href{https://robodojo-benchmark.com/data/leaderboard.generated.json}{\textcolor{airnavy}{WorldScape Policy 2.5-Preview}} & 36.44 & 27.83 & 62.22 & 17.75 & 36.00 & 36.05\\
\href{https://robodojo-benchmark.com/data/leaderboard.generated.json}{\textcolor{airnavy}{Motubrain 2.0}} & 39.17 & 35.75 & 52.89 & 5.92 & 35.83 & 33.91\\
\href{https://robodojo-benchmark.com/data/leaderboard.generated.json}{\textcolor{airnavy}{$\pi_{0.5}$}} & 8.17 & 14.67 & 4.67 & 1.67 & 5.50 & 6.93\\
\href{https://robodojo-benchmark.com/data/leaderboard.generated.json}{\textcolor{airnavy}{X-VLA}} & 6.78 & 9.75 & 3.56 & 0.50 & 12.00 & 6.52\\
\bottomrule\end{tabular*}
\end{minipage}\par\smallskip
\textbf{Three capabilities drive the lead over Auriga.} Among the systems in this panel AirDive scores highest on Generalization, Long, Precision and the mean. PyRUA-RSI, the source of most of our programs, scores 82.82 on seed 0 and 80.73 on seed 2, against 62.72 and 62.60 for AirDive (\cref{tab:pubshortdojo,dojo71:seeds}). AirDive gains 17.51 points on Long and 21.83 on Precision over Auriga, which leads on Memory and Open. Inputs, program development and rules vary.

\par\smallskip\noindent\begin{minipage}{\linewidth}
\captionsetup{type=table,hypcap=false}
\caption{\textbf{Five capabilities with different sampling.} WorldRUA splits 2,100 starts across seeds. HexaShell uses 30 starts per task and shares its Open result across the two skill settings.}\label{tab:pubshortdojo}
\centering\fontsize{8.9}{10.7}\selectfont\setlength{\tabcolsep}{2.45pt}\renewcommand{\arraystretch}{1.0}
\begin{tabular*}{\linewidth}{@{\extracolsep{\fill}}llrr@{}}\toprule
System & Condition & Size & Success\\
\midrule
\href{https://github.com/DAGroup-PKU/PyRUA-Lean/blob/924b4157f7e78f4c54ef61d6fa8e018e58d0052d/integrations/xpolicylab/evaluation/robodojo_summary_rsi.md}{\textcolor{airnavy}{PyRUA-RSI}} & Held-out seed 2 & 42$\times$50 & 80.73\\
\href{https://github.com/DAGroup-PKU/PyRUA-Lean/blob/924b4157f7e78f4c54ef61d6fa8e018e58d0052d/integrations/xpolicylab/evaluation/robodojo_summary_rsi.md}{\textcolor{airnavy}{PyRUA-RSI (dev)}} & Development seed 0 & 42$\times$50 & 82.82\\
\href{https://arxiv.org/pdf/2612.29099v1\#page=7}{\textcolor{airnavy}{WorldRUA (hints)}} & Criterion + hints & 2100 total & 74.44\\
\href{https://arxiv.org/pdf/2612.29099v1\#page=7}{\textcolor{airnavy}{WorldRUA}} & Criterion only & 2100 total & 71.74\\
\href{https://github.com/DAGroup-PKU/PyRUA-Lean/blob/924b4157f7e78f4c54ef61d6fa8e018e58d0052d/integrations/xpolicylab/evaluation/robodojo_summary_official.md}{\textcolor{airnavy}{PyRUA-Lean RGB}} & Official RGB & 42$\times$50 & 50.35\\
\href{https://arxiv.org/pdf/2610.01939v2\#page=12}{\textcolor{airnavy}{PyRUA-Lean RGB (local)}} & Author RGB & 42$\times$50 & 51.62\\
\href{https://web.eecs.umich.edu/~stellayu/publication/doc/2026harnessCoRLL.pdf\#page=2}{\textcolor{airnavy}{The Harness}} & Simate-beta + LM & 42$\times$50 & 33.54\\
\href{https://hexafuture.ai/blog/hexashell-universal/assets/HexaShell-Universal-20261104.pdf\#page=7}{\textcolor{airnavy}{HexaShell (skills)}} & Task skills & 42$\times$30 & 85.00\\
\href{https://hexafuture.ai/blog/hexashell-universal/assets/HexaShell-Universal-20261104.pdf\#page=7}{\textcolor{airnavy}{HexaShell}} & No task skills & 42$\times$30 & 69.92\\
\href{https://arxiv.org/pdf/2609.22966v1\#page=9}{\textcolor{airnavy}{RoboDawn (one-shot)}} & Astra + one demo & 42 tasks & 47.17\\
\href{https://arxiv.org/pdf/2609.22966v1\#page=9}{\textcolor{airnavy}{RoboDawn}} & Astra zero-shot & 42 tasks & 35.67\\
\href{https://arxiv.org/html/2611.22584v1\#S3.T4}{\textcolor{airnavy}{InteractVLA + RSI}} & GPT-6 Astra & 42 tasks & 48.62\\
\bottomrule\end{tabular*}
\end{minipage}\par\smallskip
\par\smallskip\noindent\begin{minipage}{\linewidth}
\captionsetup{type=table,hypcap=false}
\caption{\textbf{The \href{https://robodojo-benchmark.com/leaderboard/agent-rule}{\textcolor{airnavy}{Agent Track}} omits Open.} This track uses 34 tasks and one seed. Our task programs fall outside the track. Their four-way mean over three seeds is 63.66\%.}\label{tab:pubfourdojo}
\centering\fontsize{8.95}{10.7}\selectfont\setlength{\tabcolsep}{2.45pt}\renewcommand{\arraystretch}{1.0}
\begin{tabular*}{\linewidth}{@{\extracolsep{\fill}}lrrrrr@{}}\toprule
Ranked agent & Generalization & Long & Memory & Precision & Mean\\
\midrule
\href{https://robodojo-benchmark.com/data/leaderboard.generated.json}{\textcolor{airnavy}{Galbot-RUA}} & 93.83 & 92.25 & 99.00 & 97.50 & 95.65\\
\href{https://robodojo-benchmark.com/data/leaderboard.generated.json}{\textcolor{airnavy}{KnowinAgent-Uni Lite}} & 79.33 & 83.75 & 90.67 & 81.00 & 83.69\\
\href{https://robodojo-benchmark.com/data/leaderboard.generated.json}{\textcolor{airnavy}{HERON-WorldRUA}} & 73.50 & 80.50 & 98.00 & 79.25 & 82.81\\
\href{https://robodojo-benchmark.com/data/leaderboard.generated.json}{\textcolor{airnavy}{SOLVE-Base}} & 63.67 & 62.75 & 92.67 & 59.00 & 69.52\\
\href{https://robodojo-benchmark.com/data/leaderboard.generated.json}{\textcolor{airnavy}{Riemann-RUA}} & 40.67 & 44.50 & 64.67 & 67.50 & 54.34\\
\href{https://robodojo-benchmark.com/data/leaderboard.generated.json}{\textcolor{airnavy}{ActBridge v1.0}} & 25.00 & 10.75 & 66.33 & 14.75 & 29.21\\
\href{https://robodojo-benchmark.com/data/leaderboard.generated.json}{\textcolor{airnavy}{GPT-6-Astra}} & 30.50 & 8.25 & 38.67 & 4.00 & 20.36\\
\href{https://robodojo-benchmark.com/data/leaderboard.generated.json}{\textcolor{airnavy}{DeepSeek-Flash}} & 1.67 & 0.00 & 1.67 & 0.00 & 0.84\\
\href{https://robodojo-benchmark.com/data/leaderboard.generated.json}{\textcolor{airnavy}{GPT-5.5}} & 0.00 & 0.00 & 1.67 & 0.00 & 0.42\\
\bottomrule\end{tabular*}
\end{minipage}\par\smallskip
\clearpage\subsection*{RoboDojo across 42 tasks}\phantomsection\addcontentsline{toc}{subsection}{RoboDojo across 42 tasks}\label{pub:detailed}
Among the four systems in \cref{tab:pubtaskdojo}, AirDive has the most successes on 17 tasks and ties for the most on three. It gains 96 successes over the next of the four on the charger task. On imitating a sorting sequence, AirDive succeeds twice and PyRUA-Lean 146 times.

\par\smallskip\noindent\begin{minipage}{\linewidth}
\captionsetup{type=table,hypcap=false}
\caption{\textbf{Successes in 150 scheduled starts per task.} G, L, M, O and P follow the column order in \cref{tab:pubdojo}. We pool the two Generalization layouts and sum wins in \href{https://arxiv.org/html/2612.01225v1\#A8.T8}{\textcolor{airnavy}{SCAR, Table 8}}, the three seeds of \href{https://github.com/DAGroup-PKU/PyRUA-Lean/blob/ef8fe6c570445f99156707b451555f14b755f1d0/integrations/xpolicylab/evaluation/robodojo_summary_rgbd.md}{\textcolor{airnavy}{PyRUA-Lean RGB-D}} and the \href{https://auriga.stelledge.com/assets/demos/results-2ed1449b498f.js}{\textcolor{airnavy}{Auriga task release}}. Missing gives unresolved AirDive starts. Bold marks the largest of the four counts, including ties. $\Delta$ gives the gap to the largest of SCAR, Lean and Auriga.}\label{tab:pubtaskdojo}
\centering\fontsize{8.75}{10.5}\selectfont\setlength{\tabcolsep}{2.0pt}\renewcommand{\arraystretch}{1.025}
\begin{tabular*}{\linewidth}{@{\extracolsep{\fill}}lrrrrrr@{}}\toprule
Task & SCAR & Lean & Auriga & AirDive & $\Delta$ & Missing\\
\midrule
\makebox[14pt][l]{{\sffamily\bfseries\color{tabink}G}}arrange largest number & 39 & 115 & 132 & \cellcolor{primarybg}\textbf{138} & \textcolor{airteal}{\textbf{$+6$}} & \textcolor{tabold}{0}\\
\makebox[14pt][l]{{\sffamily\bfseries\color{tabink}}}fold clothes & 48 & 73 & \textbf{104} & \cellcolor{primarybg}\textbf{104} & 0 & \textcolor{tabold}{0}\\
\makebox[14pt][l]{{\sffamily\bfseries\color{tabink}}}hang mugs & 0 & 21 & 6 & \cellcolor{primarybg}\textbf{49} & \textcolor{airteal}{\textbf{$+28$}} & \textcolor{tabold}{0}\\
\makebox[14pt][l]{{\sffamily\bfseries\color{tabink}}}make toast & 3 & 28 & \textbf{39} & \cellcolor{primarybg}21 & $-18$ & 3\\
\makebox[14pt][l]{{\sffamily\bfseries\color{tabink}}}pack objects into box & 7 & \textbf{26} & 22 & \cellcolor{primarybg}18 & $-8$ & \textcolor{tabold}{0}\\
\makebox[14pt][l]{{\sffamily\bfseries\color{tabink}}}pour liquid into cup & \textbf{123} & 24 & 11 & \cellcolor{primarybg}108 & $-15$ & 1\\
\makebox[14pt][l]{{\sffamily\bfseries\color{tabink}}}push T & 48 & 117 & \textbf{129} & \cellcolor{primarybg}121 & $-8$ & \textcolor{tabold}{0}\\
\makebox[14pt][l]{{\sffamily\bfseries\color{tabink}}}sort nesting dolls by size & 36 & \textbf{114} & 92 & \cellcolor{primarybg}97 & $-17$ & \textcolor{tabold}{0}\\
\makebox[14pt][l]{{\sffamily\bfseries\color{tabink}}}stack blocks & 36 & \textbf{150} & 147 & \cellcolor{primarybg}146 & $-4$ & \textcolor{tabold}{0}\\
\makebox[14pt][l]{{\sffamily\bfseries\color{tabink}}}stack bowls & 39 & 113 & \textbf{137} & \cellcolor{primarybg}89 & $-48$ & \textcolor{tabold}{0}\\
\makebox[14pt][l]{{\sffamily\bfseries\color{tabink}}}store laptop and headphones & \textbf{8} & 0 & 0 & \cellcolor{primarybg}0 & $-8$ & 5\\
\makebox[14pt][l]{{\sffamily\bfseries\color{tabink}}}sweep blocks & 3 & 37 & 61 & \cellcolor{primarybg}\textbf{111} & \textcolor{airteal}{\textbf{$+50$}} & \textcolor{tabold}{0}\\
\addlinespace[2pt]
\makebox[14pt][l]{{\sffamily\bfseries\color{tabink}L}}classify objects & 71 & \textbf{149} & 145 & \cellcolor{primarybg}76 & $-73$ & \textcolor{tabold}{0}\\
\makebox[14pt][l]{{\sffamily\bfseries\color{tabink}}}fill egg holder & 3 & 3 & 1 & \cellcolor{primarybg}\textbf{10} & \textcolor{airteal}{\textbf{$+7$}} & 41\\
\makebox[14pt][l]{{\sffamily\bfseries\color{tabink}}}fill pen holder & 5 & 25 & 23 & \cellcolor{primarybg}\textbf{32} & \textcolor{airteal}{\textbf{$+7$}} & \textcolor{tabold}{0}\\
\makebox[14pt][l]{{\sffamily\bfseries\color{tabink}}}make kong & 111 & 0 & 41 & \cellcolor{primarybg}\textbf{149} & \textcolor{airteal}{\textbf{$+38$}} & \textcolor{tabold}{0}\\
\makebox[14pt][l]{{\sffamily\bfseries\color{tabink}}}organize table & 13 & 59 & 29 & \cellcolor{primarybg}\textbf{98} & \textcolor{airteal}{\textbf{$+39$}} & \textcolor{tabold}{0}\\
\makebox[14pt][l]{{\sffamily\bfseries\color{tabink}}}play stacking toy & 0 & 101 & 54 & \cellcolor{primarybg}\textbf{134} & \textcolor{airteal}{\textbf{$+33$}} & \textcolor{tabold}{0}\\
\makebox[14pt][l]{{\sffamily\bfseries\color{tabink}}}play tic tac toe & 133 & 142 & 125 & \cellcolor{primarybg}\textbf{149} & \textcolor{airteal}{\textbf{$+7$}} & \textcolor{tabold}{0}\\
\makebox[14pt][l]{{\sffamily\bfseries\color{tabink}}}put bottles into dustbin & 101 & \textbf{142} & 124 & \cellcolor{primarybg}105 & $-37$ & \textcolor{tabold}{0}\\
\addlinespace[2pt]
\makebox[14pt][l]{{\sffamily\bfseries\color{tabink}M}}cover blocks & 137 & \textbf{150} & 125 & \cellcolor{primarybg}148 & $-2$ & 2\\
\makebox[14pt][l]{{\sffamily\bfseries\color{tabink}}}imitate sorting sequence & 0 & \textbf{146} & 141 & \cellcolor{primarybg}2 & $-144$ & \textcolor{tabold}{0}\\
\makebox[14pt][l]{{\sffamily\bfseries\color{tabink}}}match and pick from conveyor & 94 & 130 & \textbf{145} & \cellcolor{primarybg}119 & $-26$ & \textcolor{tabold}{0}\\
\makebox[14pt][l]{{\sffamily\bfseries\color{tabink}}}press by number & \textbf{149} & 0 & 142 & \cellcolor{primarybg}124 & $-25$ & 18\\
\makebox[14pt][l]{{\sffamily\bfseries\color{tabink}}}swap T & 124 & \textbf{150} & 137 & \cellcolor{primarybg}\textbf{150} & 0 & \textcolor{tabold}{0}\\
\makebox[14pt][l]{{\sffamily\bfseries\color{tabink}}}swap blocks & 0 & 0 & \textbf{145} & \cellcolor{primarybg}140 & $-5$ & \textcolor{tabold}{0}\\
\addlinespace[2pt]
\makebox[14pt][l]{{\sffamily\bfseries\color{tabink}O}}align blocks & 140 & 107 & 136 & \cellcolor{primarybg}\textbf{148} & \textcolor{airteal}{\textbf{$+8$}} & \textcolor{tabold}{0}\\
\makebox[14pt][l]{{\sffamily\bfseries\color{tabink}}}classify objects by language & 36 & \textbf{136} & 133 & \cellcolor{primarybg}61 & $-75$ & \textcolor{tabold}{0}\\
\makebox[14pt][l]{{\sffamily\bfseries\color{tabink}}}general pickup & 108 & \textbf{140} & \textbf{140} & \cellcolor{primarybg}121 & $-19$ & \textcolor{tabold}{0}\\
\makebox[14pt][l]{{\sffamily\bfseries\color{tabink}}}pick from conveyor by image & 1 & 43 & \textbf{67} & \cellcolor{primarybg}32 & $-35$ & \textcolor{tabold}{0}\\
\makebox[14pt][l]{{\sffamily\bfseries\color{tabink}}}pour by language & 5 & 41 & 6 & \cellcolor{primarybg}\textbf{121} & \textcolor{airteal}{\textbf{$+80$}} & \textcolor{tabold}{0}\\
\makebox[14pt][l]{{\sffamily\bfseries\color{tabink}}}solve equation & 69 & 130 & \textbf{131} & \cellcolor{primarybg}37 & $-94$ & \textcolor{tabold}{0}\\
\makebox[14pt][l]{{\sffamily\bfseries\color{tabink}}}stack blocks by language & 9 & \textbf{150} & 144 & \cellcolor{primarybg}\textbf{150} & 0 & \textcolor{tabold}{0}\\
\makebox[14pt][l]{{\sffamily\bfseries\color{tabink}}}store tools in toolbox & 0 & 0 & 0 & \cellcolor{primarybg}\textbf{12} & \textcolor{airteal}{\textbf{$+12$}} & \textcolor{tabold}{0}\\
\addlinespace[2pt]
\makebox[14pt][l]{{\sffamily\bfseries\color{tabink}P}}build tower & 70 & 6 & 37 & \cellcolor{primarybg}\textbf{150} & \textcolor{airteal}{\textbf{$+80$}} & \textcolor{tabold}{0}\\
\makebox[14pt][l]{{\sffamily\bfseries\color{tabink}}}deposit coin & \textbf{94} & 51 & 48 & \cellcolor{primarybg}5 & $-89$ & 48\\
\makebox[14pt][l]{{\sffamily\bfseries\color{tabink}}}fasten screws & 3 & 104 & 104 & \cellcolor{primarybg}\textbf{106} & \textcolor{airteal}{\textbf{$+2$}} & \textcolor{tabold}{0}\\
\makebox[14pt][l]{{\sffamily\bfseries\color{tabink}}}insert key & \textbf{44} & 0 & 0 & \cellcolor{primarybg}0 & $-44$ & \textcolor{tabold}{0}\\
\makebox[14pt][l]{{\sffamily\bfseries\color{tabink}}}insert tubes & 108 & 106 & 69 & \cellcolor{primarybg}\textbf{120} & \textcolor{airteal}{\textbf{$+12$}} & \textcolor{tabold}{0}\\
\makebox[14pt][l]{{\sffamily\bfseries\color{tabink}}}play xylophone & 3 & 101 & 116 & \cellcolor{primarybg}\textbf{119} & \textcolor{airteal}{\textbf{$+3$}} & \textcolor{tabold}{0}\\
\makebox[14pt][l]{{\sffamily\bfseries\color{tabink}}}plug in charger & 41 & 21 & 31 & \cellcolor{primarybg}\textbf{137} & \textcolor{airteal}{\textbf{$+96$}} & \textcolor{tabold}{0}\\
\makebox[14pt][l]{{\sffamily\bfseries\color{tabink}}}pour balls into vase & 67 & \textbf{104} & 57 & \cellcolor{primarybg}87 & $-17$ & \textcolor{tabold}{0}\\
\midrule
\pubstrip{}{\sffamily\bfseries\color{tabink}All starts} & 2,129 & 3,255 & 3,476 & 3,844 & \na & \textbf{118}\\
\bottomrule\end{tabular*}
\end{minipage}\par\smallskip
\textbf{Successes on common tasks.} AirDive leads PyRUA-Lean on 22 tasks and trails on 16, with four ties. Against Auriga the split is 23, 16 and three. Against SCAR it is 36, six and zero. Each comparison covers all 42 tasks.

\small \textbf{Auriga data.} Its released task file gives a five-way mean of 57.68\%. The \href{https://arxiv.org/pdf/2611.01112v1\#page=18}{\textcolor{airnavy}{paper}} reports 57.74\%, which we keep in \cref{tab:pubdojo}. The two differ on pressing by number and tic-tac-toe. We compare task counts across separate runs.

\endgroup

%% file: AirDive/AirDive_Public78.tex
\subsection{Published scores under another model's help}\label{app:public78}
\begin{figure}[!htbp]\centering\includegraphics[width=\linewidth]{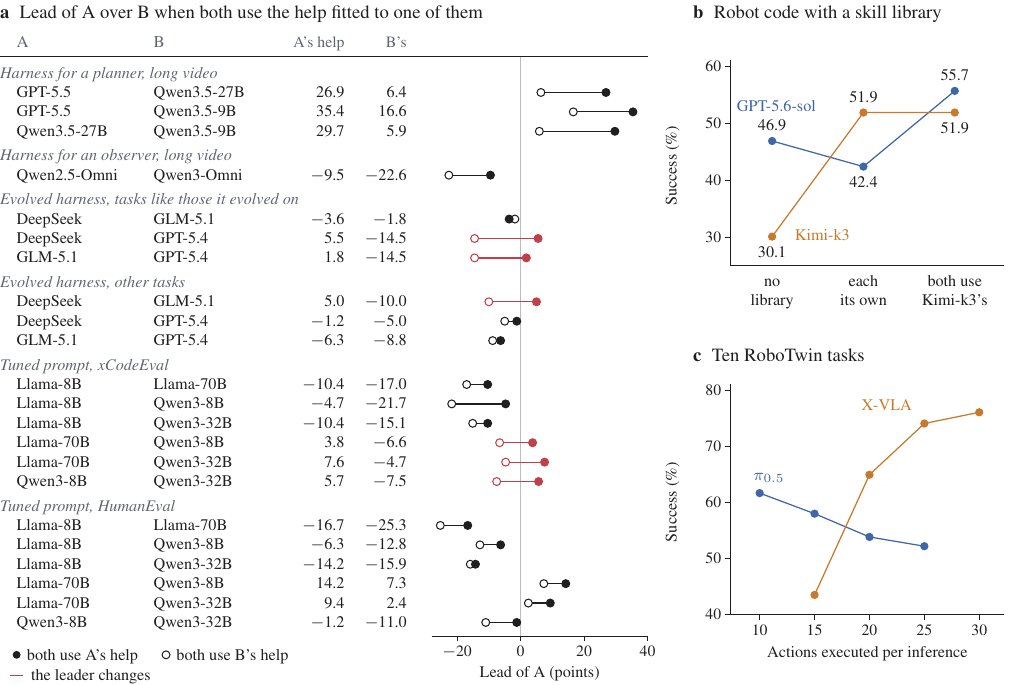}\caption{\textbf{Whose help do both models use?} Margins computed from published scores. \textbf{a}, lead of A over B in 22 comparisons of 13 model pairs from three studies \citep{moha26,seagym26,promptbridge25}, in points of accuracy or success. Filled dots give both models the help fitted to A, and open dots the help fitted to B. Red marks a change of leader. \textbf{b}, two language models that write robot code on 105 RoboLab tasks \citep{sear26}. Kimi-k3 keeps its own score in the last column. \textbf{c}, two robot policies at fixed execution lengths, averaged over ten tasks with 300 rollouts each \citep{chunk26}.}\label{fig:public78}\end{figure}

Several groups have run two models with help fitted to one of them, such as a skill library, an agent harness or a tuned prompt. Two others ran robot policies at the same settings, and we pick the setting that suits each. The help is given on every task. Where both directions were run, we compute the margin twice, once with the help fitted to each model. All margins here are our subtractions from printed scores (\cref{fig:public78}).

\paragraph{Harnesses and prompts.}
MoHA adapts the harness of a video agent to one model and runs it with others \citep{moha26}. SEAGym does the same for harnesses that an agent rewrites from its own runs \citep{seagym26}, and PromptBridge for tuned prompts \citep{promptbridge25}. In each table every listed model runs with the help fitted to each of the others. In 21 of 22 comparisons the margin moves toward the model that shaped the help, by 10.75 points on average over all 22. The leader changes in six. As in \cref{eq:margin71}, each shift is the sum of what the two models gain from their own help over the other's. The comparisons cover 13 model pairs, nine of them on two test sets. SEAGym runs each task once, and one of its 55 in-domain tasks is worth 1.8 points. PromptBridge tunes each prompt on 50 questions and does not say whether the scored set leaves them out.

\paragraph{Robot agents with a skill library.}
In SEAR, language models write robot code and save skills for later tasks \citep{sear26}. On RoboLab, GPT-5.6-sol leads Kimi-k3 by 16.8 points without a library and trails it by 9.5 when each uses its own. With Kimi-k3's library GPT-5.6-sol rises to 55.7\%. Kimi-k3's own three runs reach 55.7\%, 53.6\% and 46.4\%, and the second supplied this library. In EmbodiedEvo, GPT-6-Astra leads GPT-5.6-sol on RoboDojo by 5.33 points of success without stored experience, by 27.67 when each uses its own and by 18.14 when both use GPT-6-Astra's, over five scenes per task \citep{evo26}.

\paragraph{Settings of a robot policy.}
A study of action chunking runs $\pi_{0.5}$ and X-VLA on ten RoboTwin tasks \citep{chunk26} (\cref{tab:chunk78}). Both ran at 15, 20 and 25 actions per inference. Among these $\pi_{0.5}$ does best at 15, where it leads by 14.5 points. X-VLA does best at 25, where it leads by 21.9. We split the printed counts into random halves, choose the length on one half and score it on the other. The shift is then 36.34 points (95\% interval 5.60 to 53.00 when we resample tasks and choose the lengths again), and the leader changes in 86\% of these draws. The checkpoints were trained differently, one per task for $\pi_{0.5}$ and one for all tasks for X-VLA, and the authors do not compare the two policies.
Backtrack rewinds the arm when a monitor predicts failure \citep{backtrack26}. Three policies ran at the same four trigger thresholds on LIBERO-Long, with 2,500 rollouts per setting (\cref{tab:back78}). Among these four, SmolVLA does best at 0.95 and $\pi_{0.5}$ at 0.99. Moving both from 0.95 to 0.99 widens the lead of $\pi_{0.5}$ from 26.56 to 30.00 points. The other two pairs shift by 2.24 and 0 points. At 0.95 $\pi_{0.5}$ scores 93.00\%, against 94.72\% with no rewinding, and the printed interval of this drop includes zero ($-3.92$ to 0.48). Each policy does better at the setting the authors chose for it, SmolVLA with 68.40\% at 0.97 and $\pi_{0.5}$ with 96.32\% at 0.99 and a fixed rewind of 50 steps. Here the threshold is chosen and scored on the same rollouts, so a shift cannot be negative.

\par\smallskip\noindent\begin{minipage}{\linewidth}\centering\captionsetup{type=table,hypcap=false}
\caption{\textbf{Ten RoboTwin tasks at three shared execution lengths.} Success (\%) over 300 rollouts, copied from \citet{chunk26}. The last two columns subtract X-VLA from $\pi_{0.5}$ at the length that suits each policy on average.}\label{tab:chunk78}
\fontsize{8.6}{10.5}\selectfont\setlength{\tabcolsep}{3pt}\setlength{\arrayrulewidth}{.32pt}
\begin{tabular*}{\linewidth}{@{\extracolsep{\fill}}l|rrr|rrr|rr@{}}
\specialrule{.8pt}{0pt}{1pt}
& \multicolumn{3}{c|}{$\pi_{0.5}$} & \multicolumn{3}{c|}{X-VLA} & \multicolumn{2}{c}{Lead of $\pi_{0.5}$}\\
Task & 15 & 20 & 25 & 15 & 20 & 25 & At 15 & At 25\\
\hline
Blocks rank rgb & 62.0 & 52.7 & 43.3 & 33.0 & 84.0 & 85.7 & $+$29.0 & $-$42.4\\
Put bottles dustbin & 90.0 & 84.7 & 82.7 & 46.0 & 72.7 & 80.0 & $+$44.0 & $+$2.7\\
Stack blocks three & 43.3 & 28.7 & 36.7 & 22.0 & 52.7 & 58.0 & $+$21.3 & $-$21.3\\
Stack blocks two & 85.0 & 82.0 & 77.3 & 32.0 & 94.0 & 90.0 & $+$53.0 & $-$12.7\\
Hand over block & 27.0 & 29.0 & 25.3 & 80.3 & 61.7 & 80.3 & $-$53.3 & $-$55.0\\
Place dual shoes & 37.0 & 37.0 & 38.7 & 72.0 & 70.0 & 76.0 & $-$35.0 & $-$37.3\\
Place bread basket & 54.7 & 55.7 & 55.0 & 50.7 & 67.3 & 64.3 & $+$4.0 & $-$9.3\\
Move can pot & 87.0 & 73.0 & 68.3 & 32.7 & 61.0 & 82.0 & $+$54.3 & $-$13.7\\
Place fan & 42.7 & 37.3 & 39.0 & 26.0 & 40.7 & 72.3 & $+$16.7 & $-$33.3\\
Place phone stand & 51.0 & 58.0 & 55.3 & 40.0 & 45.0 & 52.0 & $+$11.0 & $+$3.3\\
\hline
Mean & 58.0 & 53.8 & 52.2 & 43.5 & 64.9 & 74.1 & $+$14.5 & $-$21.9\\
\specialrule{.8pt}{1pt}{0pt}
\end{tabular*}
\end{minipage}\par\medskip

\par\smallskip\noindent\begin{minipage}{\linewidth}\centering\captionsetup{type=table,hypcap=false}
\caption{\textbf{One retry threshold for three policies.} Success (\%) on LIBERO-Long over 2,500 rollouts per entry, copied from \citet{backtrack26}. The threshold columns share one adaptive rewinding of 50 to 150 steps, and each policy keeps the monitor trained on its own rollouts. Bold marks the highest entry among the four thresholds.}\label{tab:back78}
\fontsize{8.6}{10.5}\selectfont\setlength{\tabcolsep}{3pt}\setlength{\arrayrulewidth}{.32pt}
\begin{tabular*}{\linewidth}{@{\extracolsep{\fill}}l|r|rrrr@{}}
\specialrule{.8pt}{0pt}{1pt}
Policy & No rewinding & 0.90 & 0.95 & 0.99 & 0.995\\
\hline
SmolVLA & 61.00 & 65.76 & \textbf{66.44} & 65.60 & 65.00\\
$\pi_{0.5}$ & 94.72 & 92.80 & 93.00 & \textbf{95.60} & 95.32\\
$\pi_0$-FAST & 85.32 & 86.08 & 88.32 & \textbf{89.72} & 88.92\\
\specialrule{.8pt}{1pt}{0pt}
\end{tabular*}
\end{minipage}\par\medskip

\paragraph{Lists drawn from printed task scores.}
Some papers print every task with and without help. On these we can apply our own rule. Each model's list holds its largest gains on a random half of the trials, and the other half scores both models under both lists. \Cref{tab:public78} gives the result. The mean shift is positive in all four tables. On single pairs, one interval in 24 leaves out zero. It belongs to Codex and PaLM, where the list moves the lead by 3.75 points (0.24 to 8.05). Six or ten tasks are too few to settle one pair. Our panels use 20 or 27.

\par\smallskip\noindent\begin{minipage}{\linewidth}\centering\captionsetup{type=table,hypcap=false}
\caption{\textbf{Our rule on published task scores.} Shift is the change in a pair's lead, in points, when both models move from the second model's list to the first's. List caps the tasks that get help. We average 2,000 random halves and resample tasks 10,000 times for the intervals. The last column counts pairs whose 95\% interval lies above zero. The SIMPLER scores use the best of six reranking settings for each policy, chosen by their authors. We fixed the rule before computing a shift and added RoboTwin after seeing its averages. A fourth table on our list prints no trial numbers \citep{cot25}, so we could not split it.}\label{tab:public78}
\fontsize{8.6}{10.5}\selectfont\setlength{\tabcolsep}{3pt}\setlength{\arrayrulewidth}{.32pt}
\begin{tabular*}{\linewidth}{@{\extracolsep{\fill}}ll|rrr|rrr@{}}
\specialrule{.8pt}{0pt}{1pt}
Tasks & Help & Tasks & List & Pairs & Mean shift & Range over pairs & Above zero\\
\hline
BIG-Bench Hard \citep{bbh23} & Chain of thought & 23 & 6 & 3 & 2.49 & 1.59 to 3.75 & 1\\
SIMPLER \citep{vgps24} & Reranking with Cal-QL & 6 & 2 & 10 & 2.20 & $-1.44$ to 8.72 & 0\\
SIMPLER \citep{vgps24} & Reranking with IQL & 6 & 2 & 10 & 3.54 & $-0.75$ to 9.35 & 0\\
RoboTwin \citep{chunk26} & 15 actions instead of 25 & 10 & 2 & 1 & 13.44 & 13.44 & 0\\
\specialrule{.8pt}{1pt}{0pt}
\end{tabular*}
\end{minipage}\par\medskip

%% file: AirDive/AirDive_Exchange72.tex
\clearpage
\apxpart{Rankings, budgets and equal-length lists}
\section*{What information decides the schedule?}\phantomsection\addcontentsline{toc}{section}{What information decides the schedule?}\label{app:additional72}
For each policy we compare ranking rules at the same number of offers. Let $b_{t,h}$ be the number of groups selected by Own for recipient $t$ in stratum $h$. For each possible tied list we allocate exactly $b_{t,h}$ positions to the highest scoring groups in that stratum, resolving a new boundary tie uniformly. We then average the resulting assignments across the original lists. This post hoc check changes the order while keeping the allocation across strata. The quotas themselves use both branches, so the check cannot establish the savings of running only one branch.

\par\smallskip\noindent\begin{minipage}{\linewidth}
\captionsetup{type=table,hypcap=false,singlelinecheck=false}
\caption{\textbf{What do the paired runs add?} Rates in percent. For PRO we match the two kinds of change. Elsewhere we match perturbation type and group size. The last row also matches task family. The final columns subtract the indicated rule from Own in points with paired 95\% task intervals.}\label{tab:quality72}
\centering\fontsize{8.7}{11}\selectfont\renewcommand{\arraystretch}{1.09}\setlength{\arrayrulewidth}{.32pt}
\setlength{\tabcolsep}{1.6pt}
\begin{tabular*}{\linewidth}{@{\extracolsep{\fill}}l|r|rrrr|cc@{}}
\specialrule{.83pt}{0pt}{1.4pt}
Panel & Offers & Uniform & Misses & Hits & Own & Own $-$ Misses & Own $-$ Hits\\
\hline
PRO & 252 & 46.88 & 53.77 & 48.86 & \textbf{57.92} & 4.15 [0.94,\,8.17] & 9.07 [2.76,\,16.69]\\
Spatial/Object & 490 & 71.02 & 72.61 & 76.20 & \textbf{76.95} & 4.33 [2.62,\,6.23] & 0.75 [$-$0.74,\,2.70]\\
Goal/Long & 390 & 62.43 & 64.66 & 68.21 & \textbf{69.93} & 5.27 [2.64,\,7.96] & 1.71 [0.23,\,3.47]\\
Provision/Clear & 330 & 20.04 & 20.15 & 23.41 & \textbf{25.26} & 5.11 [2.73,\,7.62] & 1.85 [0.63,\,3.19]\\
+ family & 330 & 20.60 & 21.56 & 24.26 & \textbf{25.26} & 3.70 [1.33,\,6.59] & 0.99 [$-$0.14,\,2.12]\\
\specialrule{.83pt}{1.4pt}{0pt}
\end{tabular*}\end{minipage}\par\smallskip
\textbf{Do pooled outcomes work as well?}
Misses rank groups by the number of Direct failures. Hits use Look successes. On the new tasks a fourth ranking uses the net gain across three peers, still matching family, change and size. It scores 21.87\%, compared with 25.26\% for Own, a difference of 3.39 points (2.01 to 4.80). The same comparison using 50 uninterrupted release steps gives 17.63\% and 20.32\%, respectively (difference 2.69, 1.53 to 3.92).
\par\smallskip\noindent\begin{minipage}{\linewidth}
\captionsetup{type=table,hypcap=false,singlelinecheck=false}
\caption{\textbf{Giving every policy the same list.} Shared ranks by the summed gains across all policies. The gains in the last columns compare Own with Borrow and Shared. $J_b$ measures the cost of a common fit on calibration. Offers are totals across recipients. The first two panels use the usual 220/280 commands.}\label{tab:joint72}
\centering\fontsize{8.8}{11}\selectfont\renewcommand{\arraystretch}{1.09}\setlength{\arrayrulewidth}{.32pt}
\setlength{\tabcolsep}{1.75pt}
\begin{tabular*}{\linewidth}{@{\extracolsep{\fill}}l|rr|r|cc|ccc@{}}
\specialrule{.83pt}{0pt}{1.4pt}
Panel & Own & Shared & $J_b$ & Own $-$ Borrow & Own $-$ Shared & W & T & L\\
\hline
PRO & 252 & 252 & 5.09 & 13.89 [6.79,\,21.40] & 4.63 [0.21,\,9.88] & 5 & 18 & 4\\
Spatial/Object & 490 & 500 & 1.63 & 2.65 [0.89,\,4.39] & $-$1.05 [$-$2.83,\,0.61] & 6 & 4 & 10\\
Goal/Long & 390 & 400 & 3.52 & 6.60 [4.06,\,9.12] & 1.24 [$-$0.54,\,3.11] & 9 & 5 & 6\\
Provision/Clear & 330 & 400 & 3.13 & 5.35 [3.47,\,7.38] & 1.98 [$-$0.12,\,3.94] & 10 & 5 & 5\\
\specialrule{.83pt}{1.4pt}{0pt}
\end{tabular*}\end{minipage}\par\smallskip
\textbf{How to use a common fit.}
W, T and L count tasks on which Own scores above, level with or below Shared after averaging the policies and changes for that task. The penalty for sharing is largest on PRO. On Spatial and Object the shared fit wins ten tasks and loses six. Sharing the calibration data can be useful even where copying an arbitrary peer is costly.
\par\smallskip\noindent\begin{minipage}{\linewidth}
\captionsetup{type=table,hypcap=false,singlelinecheck=false}
\caption{\textbf{Can ranking by failures and moving home suffice?} The same 390 expected offers on Goal and Long go to the original groups (Own), to the groups with most Direct failures among altered arm poses (Arm), or to the best Look hit counts among those poses (Hit). Intervals compare Neutral with Look--Target under Own.}\label{tab:arm72}
\centering\fontsize{9.2}{11}\selectfont\renewcommand{\arraystretch}{1.09}\setlength{\arrayrulewidth}{.32pt}
\setlength{\tabcolsep}{2.0pt}
\begin{tabular*}{\linewidth}{@{\extracolsep{\fill}}ll|rr|rr|cc@{}}
\specialrule{.83pt}{0pt}{1.4pt}
View & Order & Images & Commands & Neutral & Target & Neutral $-$ reference & 95\% interval\\
\hline
Look & Own & 384.00 & 17,718.2 & 70.06 & 69.84 & $+$0.23 & [$-$0.78,\,1.19]\\
 & Arm & 384.75 & 17,516.9 & 70.11 & 65.04 & $+$0.27 & [$-$2.46,\,3.09]\\
 & Hit & 386.32 & 17,930.1 & 69.47 & 69.00 & $-$0.37 & [$-$2.05,\,1.03]\\
\hline
Front & Own & 0.00 & 17,389.4 & 70.09 & 68.70 & $+$0.25 & [$-$0.69,\,1.25]\\
 & Arm & 0.00 & 17,437.0 & 70.01 & 63.31 & $+$0.17 & [$-$2.63,\,3.05]\\
 & Hit & 0.00 & 18,078.4 & 69.45 & 68.64 & $-$0.39 & [$-$2.03,\,0.91]\\
\specialrule{.83pt}{1.4pt}{0pt}
\end{tabular*}\end{minipage}\par\smallskip
\textbf{What is matched?}
Each rule uses 10, 10, 10 and 9 slots in checkpoint order. Unselected requests retain Direct. Commands count the scripted clearance and the subsequent move, including any wait. Target and Neutral have identical counts within a row. Front needs no overhead image. Neutral uses Target's realized command count on each reset, so neither neutral comparison measures a stand-alone home controller. Return in \cref{app:second76} is one, run on PRO and the new tasks. The Look--Target reference is 69.84\% on the repeat, versus 69.93\% on the original executions.
\clearpage
\section*{Which task mixtures change the winner?}\phantomsection\addcontentsline{toc}{section}{Which task mixtures change the winner?}\label{app:mix72}
Let $M_P(S)$ and $M_C(S)$ be A's lead under list $S$ on Provision and Clear (ten instructions each). Giving Provision weight $w$ yields $wM_P(S)+(1-w)M_C(S)$. The winner changes when the two lists give opposite signs.
\par\smallskip\noindent\begin{minipage}{\linewidth}
\centering\includegraphics[width=\linewidth]{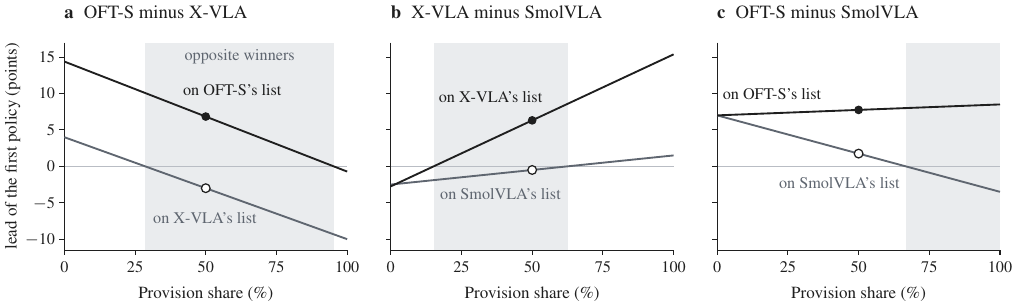}\par
\captionsetup{type=figure,hypcap=false,singlelinecheck=false}
\caption{\textbf{A change of order can appear or disappear in the average.} Lines show the first policy's lead in points. Shading marks opposite winners. At equal weights (markers) the first two pairs reverse. Only the third reverses on Provision alone.}\label{fig:selectionmix72}
\end{minipage}\par\smallskip
\par\smallskip\noindent\begin{minipage}{\linewidth}
\captionsetup{type=table,hypcap=false,singlelinecheck=false}
\caption{\textbf{From the observed mix to its components.} First match the two list lengths across families. Then score each fixed list within a family, A's on the left and B's on the right. Entries are A's lead over B in points. The last column counts the omissions of a single instruction that preserve opposite signs, out of 20.}\label{tab:mixture72}
\centering\fontsize{8.95}{11}\selectfont\renewcommand{\arraystretch}{1.09}\setlength{\arrayrulewidth}{.32pt}
\setlength{\tabcolsep}{1.72pt}
\begin{tabular*}{\linewidth}{@{\extracolsep{\fill}}ll|r|rr|rr|rr|r@{}}
\specialrule{.83pt}{0pt}{1.4pt}
& & & \multicolumn{2}{c|}{Provision} & \multicolumn{2}{c|}{Clear} & \multicolumn{2}{c|}{Equal mix} & Keep\\
A & B & Offers & A & B & A & B & A & B & switch\\\hline
\multicolumn{10}{l}{\textit{Equal total offers}}\\
OFT-S & X-VLA & 80 & $-$0.72 & $-$10.00 & 14.39 & 4.00 & \cellcolor{gainbg}6.83 & \cellcolor{gainbg}$-$3.00 & 20/20\\
X-VLA & SmolVLA & 60 & 15.38 & 1.50 & $-$2.75 & $-$2.50 & \cellcolor{gainbg}6.31 & \cellcolor{gainbg}$-$0.50 & 16/20\\
\hline
\multicolumn{10}{l}{\textit{Equal offers per family}}\\
OFT-S & X-VLA & 60 & $-$0.50 & $-$7.50 & 9.50 & 4.00 & \cellcolor{gainbg}4.50 & \cellcolor{gainbg}$-$1.75 & 19/20\\
X-VLA & SmolVLA & 60 & 14.33 & 1.50 & $-$2.50 & $-$2.50 & \cellcolor{gainbg}5.92 & \cellcolor{gainbg}$-$0.50 & 16/20\\
\hline
\multicolumn{10}{l}{\textit{Equal offers per family and change}}\\
OFT-S & X-VLA & 50 & $-$0.50 & $-$5.50 & 9.67 & 4.00 & \cellcolor{gainbg}4.58 & \cellcolor{gainbg}$-$0.75 & 16/20\\
X-VLA & SmolVLA & 50 & 14.00 & 4.00 & $-$2.50 & $-$2.50 & 5.75 & 0.75 & 1/20\\
\specialrule{.83pt}{1.4pt}{0pt}
\end{tabular*}\end{minipage}\par\smallskip
\textbf{Equalizing opportunities.}
We match the lower offer count in each stratum by averaging subsets of the longer list after resolving ties. In the first block of \cref{tab:mixture72}, both pairs reverse exactly when $2/7<w<5/8$. At $w=1/2$ both reversals survive matching by family. Matching arm and layout within family leaves one. A third pair, OFT-S and SmolVLA, reverses only for $w>2/3$. On Provision alone the two margins are $+8.50$ and $-3.50$ with 60 offers each. No pair reverses on Clear alone.
\textbf{Persistence.}
Both reversals persist at 450 commands. At 300, only OFT-S against X-VLA still reverses after 50 release commands ($+6.92$, $-0.75$). Matching image counts also lets the second margin vary from $-1.75$ to $+0.75$ across subsets.
\par\smallskip\noindent\begin{minipage}{\linewidth}
\captionsetup{type=table,hypcap=false,singlelinecheck=false}
\caption{\textbf{How far do scores move?} Signed change in A's lead from B's list to A's list, averaged over all six pairs at equal total offers. The family columns use the original lists. Intervals show the central 95\% of 10,000 draws.}\label{tab:refit72}
\centering\fontsize{8.7}{11}\selectfont\renewcommand{\arraystretch}{1.09}\setlength{\arrayrulewidth}{.32pt}
\setlength{\tabcolsep}{1.75pt}
\begin{tabular*}{\linewidth}{@{\extracolsep{\fill}}l|rrr|ccc@{}}
\specialrule{.83pt}{0pt}{1.4pt}
Endpoint & All & Provision & Clear & Instructions & Refit & Refit + test\\
\hline
Hit by 300 & 8.65 & 13.06 & 4.23 & [5.31,\,12.09] & [6.06,\,8.95] & [5.48,\,9.76]\\
Hit by 450 & 8.93 & 12.88 & 4.98 & [5.48,\,12.55] & [6.11,\,9.18] & [5.52,\,10.01]\\
Release 50 & 6.35 & 7.83 & 4.87 & [3.26,\,10.04] & [4.05,\,6.71] & [3.50,\,7.40]\\
\specialrule{.83pt}{1.4pt}{0pt}
\end{tabular*}\end{minipage}\par\smallskip
\textbf{Three sources of variation.}
We first resample instructions within family at fixed schedules. For Refit, we keep all 20 instructions, resample eight calibration starts per group and rematch offers. The last column also resamples ten test starts per group. We align draws across policies and branches. Signed and absolute means agree in the observed sample (\cref{tab:pcbalance72}) but can differ in resamples.
\clearpage
\section*{How to inspect a paired result}\phantomsection\addcontentsline{toc}{section}{How to inspect a paired result}\label{app:sample72}
The 1,600 pairs in \cref{tab:pcclock72} match on initial state, scene and seed. All policies share the same 400 resets. The branches issue different first commands. We retain 43 pairs with small differences in the initial images.
\par\smallskip\noindent\begin{minipage}{\linewidth}
\centering\includegraphics[width=\linewidth]{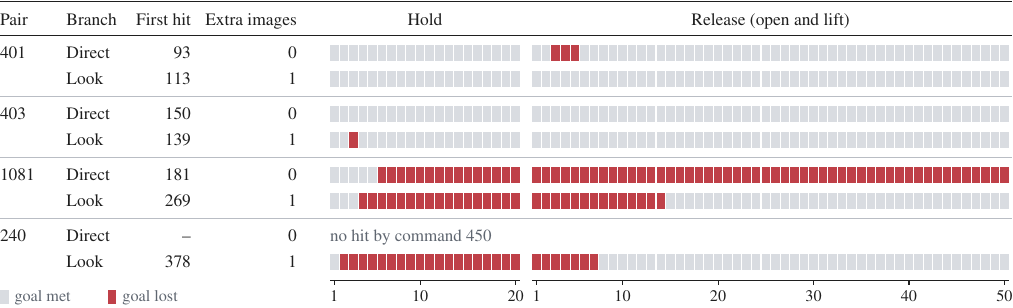}\par
\captionsetup{type=figure,hypcap=false,singlelinecheck=false}
\caption{\textbf{A first hit need not persist.} First hit gives the first successful command. Each cell tests the goal after that hit. Red marks a lost goal. The hold and release clocks start at one.}\label{fig:traces72}
\end{minipage}\par\smallskip
\textbf{From a hit to a stable placement.}
Direct loses the goal on release steps 3--5 in pair 401. Look fails briefly during the hold in 403. In 1081 neither branch passes all 50 checks, though Look finishes successfully. In 240, Look finds no target. It first succeeds at 378, past the 300-command limit.
    
\textbf{Which trajectories can we examine?}
We retain all 3,200 outcomes and 787 post-hit records. For ten outcome and view categories per policy we take the first example in a fixed order. The 40 slots yield 32 pairs on 21 starts from 13 tasks, covering 19,702 task commands, 2,170 post-hit commands and 2,054 policy requests. These examples illustrate failure modes.

\textbf{Recomputing the results.}
Run \verb|python3 -B verify.py| in the supplement. For pair 401 run \verb|python3 -B robot_samples/check.py --pair 401|. Numerical records include commands, poses, goal checks, clocks and camera digests. Images, simulator assets and checkpoints are separate.
\par\smallskip\noindent\begin{minipage}{\linewidth}
\captionsetup{type=table,hypcap=false,singlelinecheck=false}
\caption{\textbf{What does each check cover?} In the first run on PRO the policies share start identifiers but differ in state. For Goal/Long we compare the clearance commands and hand trajectory.}\label{tab:record72}
\centering\fontsize{9.05}{11}\selectfont\renewcommand{\arraystretch}{1.09}\setlength{\arrayrulewidth}{.32pt}
\setlength{\tabcolsep}{1.25pt}
\begin{tabular*}{\linewidth}{@{\extracolsep{\fill}}l|r|lll@{}}
\specialrule{.83pt}{0pt}{1.4pt}
Comparison & Pairs & Reset check & Command check & Score\\
\hline
PRO, within policy & 1,620 & State digest & Planned instruction & Direct and Look\\
PRO, across policies & 810 & No state match & Planned instruction & Same task list\\
PRO, second run & 486 & State, scene, seed & Clearance commands & Four arms\\
Goal/Long & 3,160 & State, scene & Clearance prefix & Two destinations\\
Provision/Clear & 1,600 & State, scene, seed & First divergence & Hit and release\\
\specialrule{.83pt}{1.4pt}{0pt}
\end{tabular*}\end{minipage}\par\smallskip
\textbf{A separate use of selection.}
On 3,612 Plus starts, deferring recovery adds 96 successes, including 94 on one stove task. Relaxing the early recovery rule saves 23 calls but loses 27 successes (\cref{tab:veto71,bench71:taskactions}).

\par\smallskip\noindent\begin{minipage}{\linewidth}\captionsetup{type=table,hypcap=false,singlelinecheck=false}\caption{\textbf{One skill library, three decision rules.} Early tries recovery first. Relaxed accepts uncertain matches. Pass defers on a miss. Idle counts starts without a command. AirDive tries recovery last on 3,612 Plus starts.}\label{tab:veto71}\centering
\fontsize{9.4}{11.7}\selectfont\setlength{\tabcolsep}{2.5pt}\setlength{\arrayrulewidth}{.32pt}
\begin{tabular*}{\linewidth}{@{\extracolsep{\fill}}ll|rr|rr@{}}
\specialrule{.78pt}{0pt}{1pt}
Order & Match & Idle & Calls & Wins & Rate (\%)\\\hline
\tabbase{Early} & Relaxed & 15 & 54 & 3,300 & 91.36\\
\tabbase{Early} & Pass & 49 & 77 & 3,327 & 92.11\\
\textsf{\bfseries\color{tabnew}AirDive} & Pass & 49 & 77 & \textbf{3,423} & \textbf{94.77}\\\hline
\multicolumn{2}{l|}{Gain over Early, Pass} & 0 & 0 & $+96$ & \cellcolor{gainbg}$+2.66$\\
\specialrule{.78pt}{1pt}{0pt}
\end{tabular*}
\end{minipage}

\clearpage
\section*{Which computation is worth keeping?}\phantomsection\addcontentsline{toc}{section}{Which computation is worth keeping?}\label{app:budget72}
\begin{briefresults}{\textbf{Which outcomes matter?} Success (\%) at 320 runs per policy (324 on PRO). By type uses 160 (168 on PRO). We fill ten slots (seven on PRO) even at a loss. Time varies. Bold marks each column's highest printed rate. Last row subtracts Look hits from Paired.}{tab:order72}
\fontsize{8.55}{10.50}\selectfont\renewcommand{\arraystretch}{1.05}\setlength{\tabcolsep}{1.45pt}\setlength{\arrayrulewidth}{.32pt}
\begin{tabular*}{\linewidth}{@{\extracolsep{\fill}}l|rrrr@{}}
\specialrule{.78pt}{0pt}{1pt}
Rank by & PRO & S/O & G/L & New\\\hline
\tabbase{Direct misses} & {48.56} & {72.18} & {63.63} & {20.63}\\
\tabbase{Look hits} & {48.01} & {74.50} & {68.06} & {23.92}\\
\tabbase{Look by type} & 49.60 & \textbf{76.84} & 69.15 & 21.99\\
\tabbase{Disjoint gain} & \textbf{57.39} & {76.15} & {69.03} & {24.72}\\
\textsf{\bfseries\color{tabnew}Paired gain} & \textbf{57.39} & 76.30 & \textbf{69.25} & \textbf{24.81}\\
\textbf{vs. Look hits} & \cellcolor{gainbg}$+$9.38 & \cellcolor{gainbg}$+$1.81 & \cellcolor{gainbg}$+$1.19 & \cellcolor{gainbg}$+$0.89\\
\specialrule{.78pt}{1pt}{0pt}
\end{tabular*}
\end{briefresults}

\textbf{Buying one outcome or two.}
A group has $m=12$ calibration starts on PRO and $m=8$ elsewhere. Spend $m$ executions on each group. Miss uses Direct on all starts. Hit uses Look on all starts. The other rules draw $m/2$ starts without replacement for Look. Paired runs Direct on the same half. Disjoint runs Direct on the complement. Each ranks by Look hits minus Direct hits. We draw independently across groups and split ties uniformly. This retrospective comparison uses the original test outcomes at the primary limits.

\Cref{fig:Outcomes77} compares the ranking rules on each panel.

\sheetplate{AirDive_Charts77}{3}{\textbf{Ranking by paired gain beats ranking by Look hits on all four panels.} \textbf{a}, Success averaged over policies when each rule fills seven groups on PRO and ten elsewhere (\cref{tab:order72}). The four axes share a scale but start at different values. Gray lines mark paired gain. Bold marks the highest printed rate on each panel. \textbf{b}, Paired gain minus each other rule. Ticks give the difference and lines the 95\% task interval (\cref{tab:calibruns72}, and \cref{tab:tag72} for Look by type). Intervals are black above zero, red below it and gray across it. The intervals for Disjoint gain span less than half a point, so the tick hides them. Look by type ranks by Look hits, but only among the groups with a new target on PRO or a new arm pose elsewhere. It uses 168 calibration runs per policy on PRO and 160 elsewhere. The other rules in \textbf{a} use 324 and 320. All pairs is Full in \cref{tab:calibruns72}. It ranks by the gain on every calibration pair and uses 648 and 640 runs. New tasks are Provision and Clear.}{fig:Outcomes77}

\par\smallskip\noindent\begin{minipage}{\linewidth}
\captionsetup{type=table,hypcap=false,singlelinecheck=false}
\caption{\textbf{At equal calibration cost, which outcomes should we measure?} Paired minus each alternative in points, with 95\% task intervals. Groups receive equal weight. Full uses all $m$ pairs and twice the runs. We fill the same seven or ten slots for each method, even when the last selected score is nonpositive.}\label{tab:calibruns72}
\centering\fontsize{8.75}{11}\selectfont\renewcommand{\arraystretch}{1.09}\setlength{\arrayrulewidth}{.32pt}
\setlength{\tabcolsep}{1.4pt}
\begin{tabular*}{\linewidth}{@{\extracolsep{\fill}}l|r|cccc@{}}
\specialrule{.83pt}{0pt}{1.4pt}
Panel & Paired & vs. Miss & vs. Hit & vs. Disjoint & vs. Full\\
\hline
PRO & 57.39 & $+$8.84 [3.94,\,14.55] & $+$9.38 [3.61,\,16.19] & $+$0.01 [$-$0.01,\,0.03] & $-$0.53 [$-$1.68,\,0.36]\\
Spatial/Object & 76.30 & $+$4.13 [2.51,\,5.83] & $+$1.81 [0.32,\,3.61] & $+$0.15 [$-$0.02,\,0.32] & $-$0.66 [$-$1.34,\,0.03]\\
Goal/Long & 69.25 & $+$5.62 [3.06,\,8.34] & $+$1.19 [0.09,\,2.52] & $+$0.22 [$-$0.01,\,0.48] & $-$0.76 [$-$1.40,\,$-$0.13]\\
Provision/Clear & 24.81 & $+$4.18 [2.03,\,6.63] & $+$0.89 [0.07,\,1.82] & $+$0.09 [$-$0.02,\,0.19] & $-$0.52 [$-$1.07,\,0.04]\\
\specialrule{.83pt}{1.4pt}{0pt}
\end{tabular*}\end{minipage}\par\smallskip
\textbf{Averaging the possible halves.}
There are 924 halves per group on PRO and 70 elsewhere. For a group with score $s$, draw a tie priority $u$ uniformly from zero to one. A rival $j$ with random score $S_j$ outranks it with probability
$p_j=\Pr(S_j>s)+u\Pr(S_j=s)$.
For $g$ groups, the chance of selection at cap $b$ is the sum of the first $b$ coefficients of
$\prod_{j}(1-p_j+p_j x)$ over the $g-1$ rivals, averaged over $u$ and $s$. We integrate the degree-$(g-1)$ polynomial in $u$ with $\lceil g/2\rceil$ Gauss--Legendre nodes. An independent integer recursion counts rivals above and tied at each $s$.

\textbf{Why measure Direct?}
A high Look rate can reward cases the policy already solves. Comparing rates on different starts removes much of this effect. All four intervals against Disjoint include zero. Pairing still identifies individual rescues and disruptions. The intervals integrate the possible halves of the archived starts and resample tasks with each policy and perturbation together. They do not cover new calibration populations.
\par\smallskip\noindent\begin{minipage}{\linewidth}
\captionsetup{type=table,hypcap=false,singlelinecheck=false}
\caption{\textbf{Allowing each rule to stop at zero.} Each method uses its own calibration scores to decide how many slots to fill. Entries give expected slots and success in percent per policy. Full uses twice the runs. These schedules differ from the within-stratum ranking controls in \cref{tab:quality72}.}\label{tab:skipgroups72}
\centering\fontsize{8.9}{11}\selectfont\renewcommand{\arraystretch}{1.09}\setlength{\arrayrulewidth}{.32pt}
\setlength{\tabcolsep}{1.55pt}
\begin{tabular*}{\linewidth}{@{\extracolsep{\fill}}l|rr|rr|rr|rr|rr@{}}
\specialrule{.83pt}{0pt}{1.4pt}
& \multicolumn{2}{c|}{Miss} & \multicolumn{2}{c|}{Hit} & \multicolumn{2}{c|}{Disjoint} & \multicolumn{2}{c|}{Paired} & \multicolumn{2}{c}{Full}\\
Panel & Slots & Score & Slots & Score & Slots & Score & Slots & Score & Slots & Score\\
\hline
PRO & 7.00 & 48.56 & 7.00 & 48.01 & 7.00 & 57.39 & 7.00 & 57.39 & 7.00 & 57.92\\
Spatial/Object & 10.00 & 72.18 & 10.00 & 74.50 & 9.73 & 76.14 & 9.22 & 76.26 & 9.80 & 76.95\\
Goal/Long & 10.00 & 63.63 & 10.00 & 68.06 & 9.68 & 69.04 & 9.37 & 69.25 & 9.75 & 69.93\\
Provision/Clear & 10.00 & 20.63 & 9.50 & 23.92 & 7.28 & 24.58 & 7.29 & 24.65 & 8.25 & 25.26\\
\specialrule{.83pt}{1.4pt}{0pt}
\end{tabular*}\end{minipage}\par\smallskip
\textbf{Can Neutral hand over control sooner?}
In \cref{tab:neutral72} Neutral waits until it has used Target's command count. Consider instead handing over as soon as the hand is within 5\,mm and 0.03 radians of home, up to 60 post-clearance commands. Both procedures hand over if clearance fails. Under identical execution up to handoff we can reuse a run only when the command sequences match. We assign all other offered starts zero or one to bound success, keeping Direct on skipped starts. Stopping on arrival changes most handoffs (\cref{tab:earlyhome72}). Return in \cref{app:second76} runs a close variant of this rule on PRO and the new tasks.
\par\smallskip\noindent\begin{minipage}{\linewidth}
\captionsetup{type=table,hypcap=false,singlelinecheck=false}
\caption{\textbf{What the recorded commands tell us about an earlier handoff.} Wait and Cut count runs with extra waits and premature stops. Same includes failed clearances. Ranges bound the script length and gain over Direct (61.19\%) under the proposed stopping rule. Each range includes all missing outcomes.}\label{tab:earlyhome72}
\centering\fontsize{8.7}{11}\selectfont\renewcommand{\arraystretch}{1.09}\setlength{\arrayrulewidth}{.32pt}
\setlength{\tabcolsep}{1.4pt}
\begin{tabular*}{\linewidth}{@{\extracolsep{\fill}}ll|rrrr|r|r|c@{}}
\specialrule{.83pt}{0pt}{1.4pt}
View & List & Offers & Wait & Cut & Same & Recorded & Earlier commands & Gain range\\
\hline
Front & All & 1,580 & 1,508 & 20 & 52 & 73,292.0 & 42,400.0--43,108.0 & [$-$59.44, $+$37.31]\\
 & Own & 390 & 368 & 13 & 9 & 17,389.4 & 11,249.2--11,686.2 & [$-$12.21, $+$11.60]\\
\hline
Look & All & 1,580 & 1,456 & 16 & 108 & 71,716.0 & 42,400.0--42,920.0 & [$-$57.06, $+$36.19]\\
 & Own & 390 & 365 & 10 & 15 & 17,718.2 & 11,249.2--11,545.2 & [$-$11.96, $+$11.48]\\
\specialrule{.83pt}{1.4pt}{0pt}
\end{tabular*}\end{minipage}\par\smallskip
\textbf{A timing limit.}
Under Own only 9 Front and 15 Look offers match, including six failed clearances in each view. Even removing one wait can change the observation at handoff. Counting fewer script commands alone does not determine success or total latency.
\clearpage
\section*{Can the evaluator set the budget before seeing either list?}\phantomsection\addcontentsline{toc}{section}{Can the evaluator set the budget before seeing either list?}\label{app:capall72}
In \cref{tab:matched72} both policies see the same 400 starts and receive the same offers under a given list. To compare lists of different lengths, we first keep the shorter one and average over uniform subsets of the longer one. This rule gives OFT-S and X-VLA eight groups. The budget can then depend on which policies we compare.

\par\smallskip\noindent\begin{minipage}{\linewidth}
\captionsetup{type=table,hypcap=false,singlelinecheck=false}
\caption{\textbf{One cap for all six pairs on Provision and Clear.} A and B get the same list in each column. Numbers give the lead of A in points at 300 commands. Left, shorten to the smaller list. Center, fit six groups afresh for each policy. Right, keep that six-group assignment and require 50 uninterrupted release checks. Bold pairs change order.}\label{tab:capall72}
\centering\fontsize{9.05}{11}\selectfont\renewcommand{\arraystretch}{1.09}\setlength{\arrayrulewidth}{.32pt}
\setlength{\tabcolsep}{2.6pt}
\begin{tabular*}{\linewidth}{@{\extracolsep{\fill}}ll|r|rr|rr|rr@{}}
\specialrule{.83pt}{0pt}{1.4pt}
& & &\multicolumn{2}{c|}{Matched, hit}&\multicolumn{2}{c|}{60 offers, hit}&\multicolumn{2}{c}{60 offers, release}\\
A & B & Matched & \tabbase{List A} & \tabalt{List B} & \tabbase{List A} & \tabalt{List B} & \tabbase{List A} & \tabalt{List B}\\
\hline
$\pi_{0.5}$ & OFT-S & 90 & $+$59.95 & $+$49.25 & $+$57.54 & $+$45.75 & $+$45.93 & $+$35.38\\
$\pi_{0.5}$ & X-VLA & 80 & $+$59.57 & $+$47.00 & $+$58.57 & $+$48.50 & $+$47.89 & $+$42.00\\
$\pi_{0.5}$ & SmolVLA & 60 & $+$58.46 & $+$52.50 & $+$59.04 & $+$52.50 & $+$48.93 & $+$43.75\\
OFT-S & X-VLA & 80 & \cellcolor{gainbg}\textbf{$+$6.83} & \cellcolor{gainbg}\textbf{$-$3.00} & \cellcolor{gainbg}\textbf{$+$7.50} & \cellcolor{gainbg}\textbf{$-$1.25} & $+$7.25 & $+$1.25\\
OFT-S & SmolVLA & 60 & $+$7.75 & $+$1.75 & $+$9.50 & $+$1.75 & $+$9.50 & $+$5.00\\
X-VLA & SmolVLA & 60 & \cellcolor{gainbg}\textbf{$+$6.31} & \cellcolor{gainbg}\textbf{$-$0.50} & \cellcolor{gainbg}\textbf{$+$6.00} & \cellcolor{gainbg}\textbf{$-$0.50} & $+$4.00 & $+$1.75\\
\specialrule{.83pt}{1.4pt}{0pt}
\end{tabular*}\end{minipage}\par\smallskip
\textbf{One budget across opponents.}
With eight calibration pairs per group, the four policies have 26, 9, 8 and 6 groups with positive gain. We use six as a retrospective common cap. Uniformly drawing six groups from each list moves the mean margin by 7.12 points at 300 commands and 5.08 after release. Taking the six largest gains instead gives 8.57 and 5.73. On the X-VLA list after release, OFT-S goes from a tie to a 1.25-point lead. The top lists of $\pi_{0.5}$, OFT-S, X-VLA and SmolVLA yield 60, 56, 59 and 57 overhead images per policy. The OFT-S and X-VLA lists spend 2,756 and 2,593 scripted commands per policy. At 450 commands both switches persist and the mean shift is 8.65 points.
\par\smallskip\noindent\begin{minipage}{\linewidth}
\centering\includegraphics[width=\linewidth]{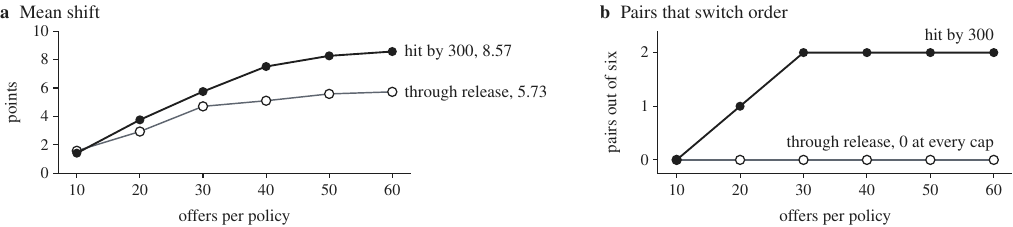}\par
\captionsetup{type=figure,hypcap=false,singlelinecheck=false}
\caption{\textbf{A large shift need not change the winner.} Rank all groups again at each cap. For each pair, score A minus B under both fitted lists and subtract the second margin from the first. Average the six signed shifts. Ties count as no change. The four policies use the same starts at every cap.}\label{fig:cap72}
\end{minipage}\par\smallskip
\par\smallskip\noindent\begin{minipage}{\linewidth}
\captionsetup{type=table,hypcap=false,singlelinecheck=false}
\caption{\textbf{What happens on all starts?} Each cell counts trials over four policies and 100 starts in that row. D and L indicate Direct and Look hits by 300. A rescue ($+$) and a disruption ($-$) require different outcomes in the pair. Subscript 50 requires all 50 release steps to remain successful after the 20 hold steps.}\label{tab:hits72}
\centering\fontsize{9.15}{11}\selectfont\renewcommand{\arraystretch}{1.09}\setlength{\arrayrulewidth}{.32pt}
\setlength{\tabcolsep}{2.6pt}
\begin{tabular*}{\linewidth}{@{\extracolsep{\fill}}ll|rr|rr|rr@{}}
\specialrule{.83pt}{0pt}{1.4pt}
Family & Change & \tabbase{D} & \tabalt{L} & $+$ & $-$ & \tabbase{D}$_{50}$ & \tabalt{L}$_{50}$\\\hline
Provision & Arm & 71 & 133 & 66 & 4 & 55 & 95\\
 & Layout & 82 & 132 & 61 & 11 & 65 & 89\\
\hline
Clear & Arm & 54 & 83 & 46 & 17 & 48 & 69\\
 & Layout & 74 & 104 & 48 & 18 & 65 & 98\\
\hline
\multicolumn{2}{l|}{\textbf{All pairs}} & 281 & 452 & \cellcolor{gainbg}\textbf{221} & \cellcolor{gainbg}\textbf{50} & 233 & 351\\
\specialrule{.83pt}{1.4pt}{0pt}
\end{tabular*}\end{minipage}\par\smallskip
\textbf{Why the endpoint matters.}
Always intervening raises first hits by 171 and raises sustained successes by 118. Requiring the preceding 20 hold checks as well changes the totals to 225 and 335. A first hit and a sustained success answer different questions even when the command budget is identical.
\clearpage
\section*{How much can we infer from a task label?}\phantomsection\addcontentsline{toc}{section}{How much can we infer from a task label?}\label{app:stress72}
\textbf{Restrict first, then rank.}
Consider the 14 PRO tasks that change the target object or, on the other panels, the 20 groups that change the initial arm pose. Rank only those groups by Look hits and fill seven slots on PRO or ten elsewhere, averaging ties. This uses 168 or 160 calibration runs per policy. It knows the perturbation class in advance. We chose the restriction after inspecting the tasks. Unlike \cref{tab:quality72}, it needs no quota from a paired schedule.
\par\smallskip\noindent\begin{minipage}{\linewidth}
\captionsetup{type=table,hypcap=false,singlelinecheck=false}
\caption{\textbf{Using the task label to spend fewer runs.} Compare Look by type with Paired from \cref{tab:order72}. Rates average policies within each panel. The last column gives Paired minus the simpler rule and a pointwise 95\% task interval. Image counts average across policies. The archived Spatial and Object runs lack view counts.}\label{tab:tag72}
\centering\fontsize{8.9}{11}\selectfont\renewcommand{\arraystretch}{1.09}\setlength{\arrayrulewidth}{.32pt}
\setlength{\tabcolsep}{1.5pt}
\begin{tabular*}{\linewidth}{@{\extracolsep{\fill}}l|rrr|rrr|r@{}}
\specialrule{.83pt}{0pt}{1.4pt}
&\multicolumn{3}{c|}{\tabbase{Look by type}}&\multicolumn{3}{c|}{\tabalt{Paired}}&\\
Panel & Runs & Views & Score & Runs & Views & Score & Difference\\
\hline
PRO & 168 & 126.0 & 49.60 & 324 & 126.0 & 57.39 & $+$7.79 [2.07,\,14.68]\\
Spatial/Object & 160 & --- & 76.84 & 320 & --- & 76.30 & $-$0.54 [$-$2.22,\,1.51]\\
Goal/Long & 160 & 99.1 & 69.15 & 320 & 98.2 & 69.25 & $+$0.10 [$-$0.95,\,1.44]\\
Provision/Clear & 160 & 90.6 & 21.99 & 320 & 95.9 & 24.81 & $+$2.82 [1.79,\,3.86]\\
\specialrule{.83pt}{1.4pt}{0pt}
\end{tabular*}\end{minipage}\par\smallskip
Ranking only altered arm poses by Look hits scores within 0.54 points of Paired on Plus. On PRO the target-change rule saves 156 runs but trails Paired by 7.79 points (\cref{tab:tag72}).

\textbf{Do the sizes of positive gains matter?}
Return to the full calibration data and the original cap of seven or ten. Sign draws uniformly from groups with positive calibration gains. Rank takes the largest gains first. When all positive groups fit, the two choices agree. We keep the number of groups fixed. On Goal and Long, groups can have different sizes, so the number of offered starts can change.
\par\smallskip\noindent\begin{minipage}{\linewidth}
\captionsetup{type=table,hypcap=false,singlelinecheck=false}
\caption{\textbf{Screening and ordering.} Positive counts groups with more rescues than disruptions. Slots counts selected groups. Deltas are Rank minus Sign in points. Intervals keep the fitted probabilities fixed, resample tasks with all arms together and stratify by family on Provision and Clear.}\label{tab:screen72}
\centering\fontsize{8.95}{11}\selectfont\renewcommand{\arraystretch}{1.065}\setlength{\arrayrulewidth}{.32pt}
\setlength{\tabcolsep}{1.75pt}
\begin{tabular*}{\linewidth}{@{\extracolsep{\fill}}ll|rr|rr|r|c@{}}
\specialrule{.83pt}{0pt}{1.4pt}
Panel & Policy & Positive & Slots & \tabbase{Sign} & \tabalt{Rank} & $\Delta$ & 95\% interval\\
\hline
PRO & $\pi_{0.5}$ & 10 & 7 & 73.23 & 78.19 & $+$4.96 & [0.39,\,9.69]\\
 & OFT-R & 13 & 7 & 30.58 & 37.65 & $+$7.08 & [1.46,\,13.33]\\
 & \textbf{Mean} & 11.50 & 7.00 & 51.90 & 57.92 & \cellcolor{gainbg}\textbf{$+$6.02} & [2.29,\,10.03]\\
\hline
Spatial/Object & $\pi_{0.5}$ & 17 & 10 & 86.34 & 87.15 & $+$0.81 & [$-$1.92,\,3.64]\\
 & OFT-R & 19 & 10 & 64.55 & 69.83 & $+$5.28 & [$-$0.32,\,10.94]\\
 & OFT-S & 16 & 10 & 70.56 & 74.75 & $+$4.19 & [$-$0.34,\,8.50]\\
 & X-VLA & 9 & 9 & 82.50 & 82.50 & 0.00 & [0.00,\,0.00]\\
 & SmolVLA & 13 & 10 & 70.40 & 70.50 & $+$0.10 & [$-$1.42,\,1.96]\\
 & \textbf{Mean} & 14.80 & 9.80 & 74.87 & 76.95 & \cellcolor{gainbg}\textbf{$+$2.08} & [$-$0.03,\,4.21]\\
\hline
Goal/Long & $\pi_{0.5}$ & 14 & 10 & 73.71 & 74.00 & $+$0.29 & [$-$1.50,\,2.07]\\
 & OFT-S & 14 & 10 & 61.93 & 66.75 & $+$4.82 & [2.07,\,7.57]\\
 & X-VLA & 12 & 10 & 78.13 & 78.45 & $+$0.33 & [$-$0.24,\,1.02]\\
 & SmolVLA & 9 & 9 & 60.50 & 60.50 & 0.00 & [0.00,\,0.00]\\
 & \textbf{Mean} & 12.25 & 9.75 & 68.57 & 69.93 & \cellcolor{gainbg}\textbf{$+$1.36} & [0.40,\,2.26]\\
\hline
Provision/Clear & $\pi_{0.5}$ & 26 & 10 & 64.69 & 67.79 & $+$3.09 & [$-$0.60,\,6.72]\\
 & OFT-S & 9 & 9 & 14.75 & 14.75 & 0.00 & [0.00,\,0.00]\\
 & X-VLA & 8 & 8 & 11.50 & 11.50 & 0.00 & [0.00,\,0.00]\\
 & SmolVLA & 6 & 6 & 7.00 & 7.00 & 0.00 & [0.00,\,0.00]\\
 & \textbf{Mean} & 12.25 & 8.25 & 24.49 & 25.26 & \cellcolor{gainbg}\textbf{$+$0.77} & [$-$0.15,\,1.68]\\
\specialrule{.83pt}{1.4pt}{0pt}
\end{tabular*}\end{minipage}\par\smallskip
\textbf{Which operation changes the ordering of policies?}
On the new tasks, only $\pi_{0.5}$ has more than ten positive groups. Drawing uniformly among positives removes about three points from its score. It leaves all three comparisons among the other policies unchanged. With uniform shortening to a common length in each pair, the mean shift drops from 8.65 to 7.04 points. Both reversals persist because the three policies involved already use every positive group. Which groups pass the screen matters more here than how we rank them.

\textbf{Close means, different winners.}\phantomsection\label{app:closemeans75}
Fill ten groups as in \cref{tab:order72}. Paired and Disjoint differ by 0.09 points on the new tasks. With Paired, X-VLA leads SmolVLA by 6.86 points on its own list and 0.30 on SmolVLA's. With Disjoint the gaps are $+6.69$ and $-0.16$. Only the second rule changes the winner. Both margins on SmolVLA's list are near zero.
\clearpage
\section*{How much can a common list move the lead?}\phantomsection\addcontentsline{toc}{section}{How much can a common list move the lead?}\label{app:range72}
Write $b$ for the number of groups that get the correction. Use the smaller of the two fitted lengths. If $u_i$ denotes the difference of held-out gains for group $i$ in percentage points, the margin under a common list $S$ is the Direct margin plus $\sum_{i\in S} u_i/n$ over $n$ groups. The $b$ smallest and largest differences give the range. These extrema use outcomes from the test split and describe the recorded sample.
\par\smallskip\noindent\begin{minipage}{\linewidth}
\captionsetup{type=table,hypcap=false,singlelinecheck=false}
\caption{\textbf{All common lists of a fixed length.} Min and Max bound the lead of A over B in points. Random gives the mean absolute change between two independent uniform lists. Opposite gives the percentage of such pairs that yield opposite signs. Fitted compares the two lists chosen on calibration, shortening the longer uniformly. Bold marks a strict reversal for the fitted lists.}\label{tab:listspace72}
\centering\fontsize{8.8}{11}\selectfont\renewcommand{\arraystretch}{1.035}\setlength{\arrayrulewidth}{.32pt}
\setlength{\tabcolsep}{1.55pt}
\begin{tabular*}{\linewidth}{@{\extracolsep{\fill}}lll|r|rr|rr|r@{}}
\specialrule{.83pt}{0pt}{1.4pt}
Panel & A & B & $b$ & Min & Max & Random & Opposite & Fitted\\
\hline
PRO & $\pi_{0.5}$ & OFT-R & 7 & 16.87 & 55.97 & 5.59 & 0.00 & 27.78\\
\hline
Spatial/Object & $\pi_{0.5}$ & OFT-R & 10 & 14.25 & 35.75 & 2.64 & 0.00 & 4.15\\
 & $\pi_{0.5}$ & OFT-S & 10 & 11.25 & 34.25 & 2.80 & 0.00 & 5.75\\
 & $\pi_{0.5}$ & X-VLA & 9 & $-$8.25 & 9.25 & 2.31 & 40.80 & 1.62\\
 & $\pi_{0.5}$ & SmolVLA & 10 & 8.50 & 25.00 & 2.00 & 0.00 & 5.45\\
 & OFT-R & OFT-S & 10 & $-$11.25 & 8.00 & 2.47 & 25.05 & 2.13\\
 & OFT-R & X-VLA & 9 & $-$38.50 & $-$12.50 & 3.21 & 0.00 & 5.55\\
 & OFT-R & SmolVLA & 10 & $-$19.50 & 4.25 & 2.89 & 0.11 & 3.25\\
 & OFT-S & X-VLA & 9 & $-$36.25 & $-$8.00 & 3.63 & 0.00 & 11.49\\
 & OFT-S & SmolVLA & 10 & $-$18.25 & 7.00 & 3.12 & 2.56 & \cellcolor{gainbg}\textbf{6.00}\\
 & X-VLA & SmolVLA & 9 & 7.25 & 28.25 & 2.69 & 0.00 & 3.03\\
\hline
Goal/Long & $\pi_{0.5}$ & OFT-S & 10 & 4.50 & 31.50 & 3.24 & 0.00 & 13.00\\
 & $\pi_{0.5}$ & X-VLA & 10 & $-$17.00 & 6.25 & 3.03 & 3.38 & \cellcolor{gainbg}\textbf{11.85}\\
 & $\pi_{0.5}$ & SmolVLA & 9 & 8.25 & 27.75 & 2.45 & 0.00 & 6.68\\
 & OFT-S & X-VLA & 10 & $-$36.00 & $-$10.50 & 3.10 & 0.00 & 15.15\\
 & OFT-S & SmolVLA & 9 & $-$16.00 & 14.50 & 3.85 & 40.60 & \cellcolor{gainbg}\textbf{19.40}\\
 & X-VLA & SmolVLA & 9 & 10.75 & 33.00 & 2.92 & 0.00 & 10.88\\
\hline
Provision/Clear & $\pi_{0.5}$ & OFT-S & 9 & 41.75 & 61.75 & 2.61 & 0.00 & 10.70\\
 & $\pi_{0.5}$ & X-VLA & 8 & 42.75 & 62.75 & 2.65 & 0.00 & 12.57\\
 & $\pi_{0.5}$ & SmolVLA & 6 & 48.00 & 61.50 & 1.94 & 0.00 & 5.96\\
 & OFT-S & X-VLA & 8 & $-$4.75 & 9.00 & 1.88 & 23.78 & \cellcolor{gainbg}\textbf{9.83}\\
 & OFT-S & SmolVLA & 6 & $-$2.00 & 10.00 & 1.64 & 0.74 & 6.00\\
 & X-VLA & SmolVLA & 6 & $-$4.75 & 9.00 & 1.80 & 21.41 & \cellcolor{gainbg}\textbf{6.81}\\
\specialrule{.83pt}{1.4pt}{0pt}
\end{tabular*}\end{minipage}\par\smallskip
\textbf{Counting without sampling.}
Scale $u_i$ to integers $v_i$ by a common denominator. Let $C_j(k,s)$ count lists of length $k$ among the first $j$ groups with sum $s$. Start with $C_0(0,0)=1$ and zero elsewhere. The next group is either skipped or selected,
\[
 C_j(k,s)=C_{j-1}(k,s)+C_{j-1}(k-1,s-v_j).
\]
The counts at $k=b$ sum to $\binom{n}{b}$. Divide by this count, restore the original scale and add the Direct margin to obtain a mass function $p(x)$. The mean absolute change is $\sum_{x,y}p(x)p(y)|x-y|$. Opposite signs have probability $2\Pr(x>0)\Pr(x<0)$. Ties never count as switches.

\textbf{A stable winner can have an unstable lead.}
On PRO, $\pi_{0.5}$ beats OFT-R for all 888,030 common lists of seven tasks. Its lead ranges from 16.87 to 55.97 points. The fitted lists move the margin by 27.78 points, about five times the 5.59-point average of arbitrary lists. This comparison answers how much leverage the schedule has on these trials. A list drawn from the same tasks gives no new information about another laboratory or task family.

\Cref{fig:PairShift77} places the two fitted lists of every pair inside the range of \cref{tab:listspace72}.

\sheetplate{AirDive_Charts77}{1}{\textbf{Changing the list moves all 23 margins and reverses five.} Each row gives the lead of A over B in points when both policies follow A's list (filled) and when both follow B's list (open). The two lists in a row cover the same number of groups because we shorten the longer one uniformly. Shift subtracts the second margin from the first. The filled mark lies to the right in every row. Thin lines span all common lists of that length (\cref{tab:listspace72}). Red marks a sign change. The limits are 220 commands on Spatial, 280 on Object, 300 on Goal, 520 on Long and 300 on the new tasks (Provision and Clear). Each policy has 486 test starts on PRO, 400 on Spatial and Object, 395 on Goal and Long and 400 on the new tasks. Seven margins differ from \cref{tab:primary72}, which keeps every list at its full length.}{fig:PairShift77}

\par\smallskip\noindent\begin{minipage}{\linewidth}
\centering\includegraphics[width=\linewidth]{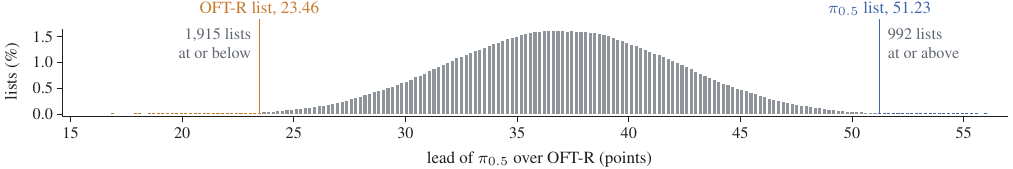}\par
\captionsetup{type=figure,hypcap=false,singlelinecheck=false}
\caption{\textbf{Where do the two fitted lists fall?} Of 888,030 lists, 1,915 give a lead at or below the one on the OFT-R list and 992 at or above the one on the $\pi_{0.5}$ list. Each bar represents one attainable margin on the 486 test starts per policy.}\label{fig:prostress72}
\end{minipage}\par\smallskip
\clearpage
\section*{Comparisons at the usual action limits}\phantomsection\addcontentsline{toc}{section}{Comparisons at the usual action limits}\label{app:primary72}
The first three panels of \cref{tab:cross72} use the benchmark command limits. The longer Spatial and Object experiment in \cref{tab:shared67} allows 330 and 420 commands for the Restart analysis. Here we recompute all comparisons at 220 and 280 commands, respectively. Goal and Long retain 300 and 520. Within a column, both policies get the same list. Switching columns can also change the number of groups.
\par\smallskip\noindent\begin{minipage}{\linewidth}
\captionsetup{type=table,hypcap=false,singlelinecheck=false}
\caption{\textbf{The 17 comparisons at the primary horizons.} Each margin gives the lead of A over B in points. Shift subtracts the second margin from the first. Entries use the full length of each calibration list. Intervals resample tasks with lists held fixed. Colored cells flag sign changes.}\label{tab:primary72}
\centering\fontsize{8.65}{11}\selectfont\renewcommand{\arraystretch}{1.12}\setlength{\arrayrulewidth}{.32pt}
\setlength{\tabcolsep}{1.23pt}
\begin{tabular*}{\linewidth}{@{\extracolsep{\fill}}lll|cc|c@{}}
\specialrule{.83pt}{0pt}{1.4pt}
Panel & A & B & \tabbase{A selects} & \tabalt{B selects} & Shift\\
\hline
PRO & $\pi_{0.5}$ & OFT-R & $+$51.23 [34.57,\,66.87] & $+$23.46 [9.47,\,38.27] & $+$27.78 [13.58,\,42.80]\\
\hline
SO & $\pi_{0.5}$ & OFT-R & $+$21.90 [15.20,\,29.20] & $+$17.75 [11.17,\,25.00] & $+$4.15 [$-$2.45,\,11.08]\\
 & $\pi_{0.5}$ & OFT-S & $+$18.50 [12.20,\,25.25] & $+$12.75 [8.63,\,17.38] & $+$5.75 [0.70,\,11.53]\\
 & $\pi_{0.5}$ & X-VLA & $+$3.30 [$-$4.65,\,11.05] & $+$1.00 [$-$6.50,\,8.50] & $+$2.30 [$-$2.45,\,7.25]\\
 & $\pi_{0.5}$ & SmolVLA & $+$20.70 [10.35,\,31.10] & $+$15.25 [7.38,\,22.88] & $+$5.45 [0.40,\,11.05]\\
 & OFT-R & OFT-S & $-$2.75 [$-$8.42,\,3.00] & $-$4.88 [$-$10.25,\,0.25] & $+$2.13 [$-$0.25,\,4.96]\\
 & OFT-R & X-VLA & $-$13.75 [$-$24.25,\,$-$4.08] & $-$21.00 [$-$29.25,\,$-$11.50] & $+$7.25 [$-$2.42,\,16.75]\\
 & OFT-R & SmolVLA & $-$2.25 [$-$10.25,\,5.58] & $-$5.50 [$-$13.25,\,2.13] & $+$3.25 [$-$5.33,\,10.88]\\
 & OFT-S & X-VLA & $-$8.88 [$-$19.38,\,1.13] & $-$22.25 [$-$31.00,\,$-$12.00] & $+$13.38 [5.00,\,21.38]\\
 & OFT-S & SmolVLA & \cellcolor{gainbg}\textbf{$+$3.13} [$-$6.75,\,12.50] & \cellcolor{gainbg}\textbf{$-$2.88} [$-$12.63,\,6.63] & $+$6.00 [$-$1.00,\,13.50]\\
 & X-VLA & SmolVLA & $+$16.00 [7.50,\,25.50] & $+$12.75 [6.50,\,19.88] & $+$3.25 [$-$3.00,\,11.00]\\
\hline
GL & $\pi_{0.5}$ & OFT-S & $+$20.25 [8.25,\,31.50] & $+$7.25 [$-$1.75,\,16.00] & $+$13.00 [5.00,\,21.75]\\
 & $\pi_{0.5}$ & X-VLA & \cellcolor{gainbg}\textbf{$+$0.75} [$-$8.25,\,10.00] & \cellcolor{gainbg}\textbf{$-$11.10} [$-$20.35,\,$-$1.75] & $+$11.85 [4.00,\,20.85]\\
 & $\pi_{0.5}$ & SmolVLA & $+$20.00 [7.49,\,31.75] & $+$13.00 [2.50,\,22.75] & $+$7.00 [0.75,\,13.25]\\
 & OFT-S & X-VLA & $-$11.25 [$-$21.50,\,$-$1.50] & $-$26.40 [$-$37.60,\,$-$14.65] & $+$15.15 [7.10,\,23.85]\\
 & OFT-S & SmolVLA & \cellcolor{gainbg}\textbf{$+$11.50} [$-$0.76,\,23.25] & \cellcolor{gainbg}\textbf{$-$9.50} [$-$20.50,\,1.50] & $+$21.00 [10.50,\,32.50]\\
 & X-VLA & SmolVLA & $+$26.25 [15.85,\,37.10] & $+$15.00 [6.25,\,22.75] & $+$11.25 [3.35,\,20.25]\\
\specialrule{.83pt}{1.4pt}{0pt}
\end{tabular*}\end{minipage}\par\smallskip
\textbf{Intervals for the margin and for its change.}
On Goal and Long, $\pi_{0.5}$ leads X-VLA by 0.75 points on its own list. Its interval covers zero. X-VLA's list gives X-VLA a lead of 11.10 points, with an interval from 1.75 to 20.35. We compute the shift within each joint resample. Overlap between the two intervals cannot settle that paired comparison. On Spatial and Object, OFT-S versus SmolVLA gives $+3.125$ and $-2.875$ at the usual limits. With the longer limits the margins are $+1.75$ and $-2.79$.

\textbf{When the benchmark changes the starting state.}
On PRO, Direct and Look share the same restored state within each policy. In the first run the two policies use different states at the same indices. In contrast, the 20 new tasks share all 400 states across the four policies. We analyze the two sets of shifts separately. A second run on PRO gives both policies the same states, and the lead then moves by 27.57 points (\cref{app:second76}).
\par\smallskip\noindent\begin{minipage}{\linewidth}
\captionsetup{type=table,hypcap=false,singlelinecheck=false}
\caption{\textbf{How much can refitting move the mean?} Signed mean across all six policy pairs on Provision and Clear. Within each draw, both policies use the same starts. Fixed reweights the instructions. Joint also resamples calibration and test starts and rematches list sizes. Intervals show the middle 95\% of 10,000 draws. Flips counts the pairs whose observed order changes with the list.}\label{tab:jointdraw72}
\centering\fontsize{8.8}{11}\selectfont\renewcommand{\arraystretch}{1.09}\setlength{\arrayrulewidth}{.32pt}
\setlength{\tabcolsep}{1.7pt}
\begin{tabular*}{\linewidth}{@{\extracolsep{\fill}}l|rc|rc|rc|r@{}}
\specialrule{.83pt}{0pt}{1.4pt}
Outcome & Observed & Flips & Fixed & Interval & Joint & Interval & Joint $>0$\\
\hline
Hit by 300 & 8.65 & 2 of 6 & 8.60 & [5.31,\,12.09] & 7.07 & [2.66,\,12.14] & 9,999\\
Hit by 450 & 8.93 & 2 of 6 & 8.88 & [5.48,\,12.55] & 7.16 & [2.57,\,12.42] & 9,999\\
Through release & 6.35 & 1 of 6 & 6.30 & [3.26,\,10.04] & 5.07 & [1.12,\,9.69] & 9,964\\
\specialrule{.83pt}{1.4pt}{0pt}
\end{tabular*}\end{minipage}\par\smallskip
\par\smallskip\noindent\begin{minipage}{\linewidth}
\centering\includegraphics[width=\linewidth]{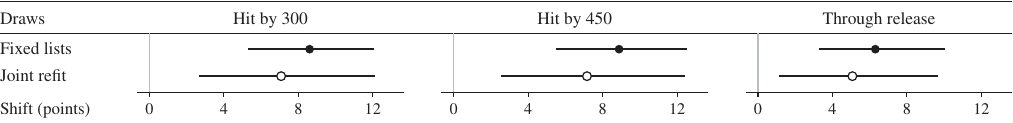}\par
\captionsetup{type=figure,hypcap=false,singlelinecheck=false}
\caption{\textbf{How sensitive is the mean shift to refitting?} Points and bars give the mean and central 95\% of the draws in \cref{tab:jointdraw72}, in percentage points. Joint refits lower the mean and widen all three intervals.}\label{fig:refitshift72}
\end{minipage}\par\smallskip
\clearpage
\section*{Refitting and matching in each draw}\phantomsection\addcontentsline{toc}{section}{Refitting and matching in each draw}\label{app:jointdraw72}
On Provision and Clear, both lists have the same number of offers in each observed comparison. Reweighting instructions while holding those lists fixed gives unequal expected offer counts in 58,926 of the 60,000 resampled comparisons in \cref{tab:jointdraw72}. This changes the question. To keep the budget equal in every comparison, we fit both lists again.

\textbf{Joint draws.}
Draw ten instructions with replacement in each family. For each original group, sample eight calibration starts and ten test starts with replacement. Keep the sampled indices together across policies and arms. A repeated instruction occupies another position in the ranking and reuses its within-group draw. Fit the positive groups with a cap of ten. Average over boundary ties, then uniformly shorten the longer list for each pair. Include empty lists. The mean of the six signed shifts is positive in 9,999 draws at 300 steps. Both observed reversals recur together in 2,504 draws. In 1,381 of these no other pair reverses.
\par\smallskip\noindent\begin{minipage}{\linewidth}
\captionsetup{type=table,hypcap=false,singlelinecheck=false}
\caption{\textbf{Which pairs are sensitive?} Margins at 300 commands under each list and the signed change in points. The last column counts strict changes in order as a percentage of joint draws. Resampling reuses these two task families.}\label{tab:jointpairs72}
\centering\fontsize{8.6}{11}\selectfont\renewcommand{\arraystretch}{1.15}\setlength{\arrayrulewidth}{.32pt}
\setlength{\tabcolsep}{1.35pt}
\begin{tabular*}{\linewidth}{@{\extracolsep{\fill}}ll|cc|c|r@{}}
\specialrule{.83pt}{0pt}{1.4pt}
A & B & \tabbase{A selects} & \tabalt{B selects} & Shift & Switch\\
\hline
$\pi_{0.5}$ & OFT-S & $+$59.95 [46.93,\,67.78] & $+$49.25 [35.75,\,59.75] & $+$10.70 [0.17,\,20.50] & 0.00\\
$\pi_{0.5}$ & X-VLA & $+$59.57 [48.47,\,69.38] & $+$47.00 [37.00,\,57.93] & $+$12.57 [3.00,\,21.00] & 0.00\\
$\pi_{0.5}$ & SmolVLA & $+$58.46 [46.07,\,67.63] & $+$52.50 [42.00,\,62.75] & $+$5.96 [$-$0.75,\,13.26] & 0.00\\
OFT-S & X-VLA & $+$6.83 [$-$2.25,\,14.50] & $-$3.00 [$-$8.75,\,5.35] & $+$9.83 [1.25,\,15.32] & 59.72\\
OFT-S & SmolVLA & $+$7.75 [0.50,\,14.95] & $+$1.75 [$-$4.33,\,10.25] & $+$6.00 [$-$1.10,\,12.55] & 26.49\\
X-VLA & SmolVLA & $+$6.31 [$-$2.00,\,11.69] & $-$0.50 [$-$7.00,\,6.25] & $+$6.81 [0.00,\,12.00] & 43.81\\
\specialrule{.83pt}{1.4pt}{0pt}
\end{tabular*}\end{minipage}\par\smallskip
\textbf{Where does the shift come from?}
On start $i$, the contribution to a pair's shift in points is $100(w_{Ai}-w_{Bi})(d_{Ai}-d_{Bi})/400$, where $w$ denotes the matched assignment probability. Grouping starts by the outcome of the script accounts for every contribution. The four policies agree on the image and proposal flags. Those flags come after assignment. A grasp proposal does not establish which object the policy picked.
\par\smallskip\noindent\begin{minipage}{\linewidth}
\captionsetup{type=table,hypcap=false,singlelinecheck=false}
\caption{\textbf{From the camera to the measured shift.} The first three rows partition all 400 starts. Counts combine the four policies, and the last two columns average across six pairs with the original denominator. Release requires a hit by step 300 and all 50 release checks.}\label{tab:where72}
\centering\fontsize{9.05}{11}\selectfont\renewcommand{\arraystretch}{1.09}\setlength{\arrayrulewidth}{.32pt}
\setlength{\tabcolsep}{2.6pt}
\begin{tabular*}{\linewidth}{@{\extracolsep{\fill}}l|rr|rr|rr@{}}
\specialrule{.83pt}{0pt}{1.4pt}
Look result & Starts & Pairs & Rescues & Disruptions & Shift & Release\\
\hline
Proposed a grasp & 313 & 1,252 & 191 & 39 & 8.230 & 5.755\\
Image, no proposal & 64 & 256 & 17 & 9 & 0.556 & 0.587\\
No extra image & 23 & 92 & 13 & 2 & $-$0.139 & 0.005\\
\hline
\textbf{Total} & 400 & 1,600 & 221 & 50 & \cellcolor{gainbg}\textbf{8.646} & \cellcolor{gainbg}\textbf{6.347}\\
\specialrule{.83pt}{1.4pt}{0pt}
\end{tabular*}\end{minipage}\par\smallskip
\textbf{What if the first image differs?}
The 43 pairs with any pixel difference occur on 19 starts of a single Clear instruction. All four original lists skip both affected groups. Changing any of these Direct outcomes moves both margins by the same amount and leaves each shift intact. The identity of the winner is more sensitive. Under X-VLA's list the OFT-S margin can range from $-4.25$ to $+0.50$ if the affected hits vary freely. Under SmolVLA's list the X-VLA margin ranges from $-3.25$ to $+0.75$. The number of strict reversals can drop to zero only with two exact ties among these comparisons.

\textbf{Reuse.}
Run \texttt{python3 -B verify.py} in the numerical supplement. The \texttt{scorer/} directory checks all 5,760 branches and scores new pairs. The \texttt{recipe/} directory supplies tasks and converts paired outcomes to this format. The \texttt{repeat/} directory recomputes \cref{tab:pro76,tab:new76}.
\par\smallskip\noindent\begin{minipage}{\linewidth}
\centering\includegraphics[width=\linewidth]{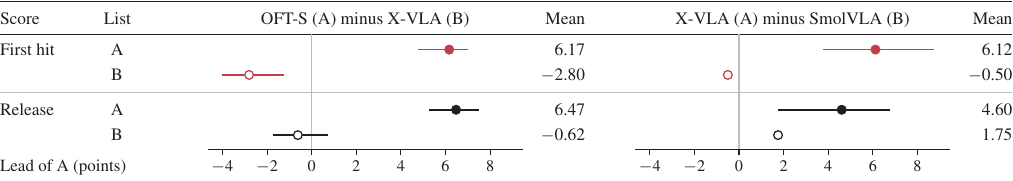}\par
\captionsetup{type=figure,hypcap=false,singlelinecheck=false}
\caption{\textbf{Equal numbers of acquired views.} Filled marks give the mean on list A, open marks on list B. Bars span all ways to retain the same image count in \cref{tab:pcbalance72}. Both first-hit comparisons (red) switch sign for every such choice. Neither release comparison has that guarantee.}\label{fig:frameequal72}
\end{minipage}\par\smallskip